\documentclass[letterpaper,twocolumn,10pt]{article}
\usepackage{usenix}
\usepackage{amsmath}
\usepackage{booktabs}
\usepackage{xcolor}
\usepackage{graphicx}
\usepackage{microtype}
\usepackage{tikz}
\usetikzlibrary{positioning,arrows.meta}
\hypersetup{hidelinks,pdfauthor={Xuechun Luo and Weicheng Wang}}
\expandafter\def\csname cv@cohort.aya\endcsname{7{,}419}
\expandafter\def\csname cv@cohort.flagged\endcsname{1{,}487}
\expandafter\def\csname cv@cohort.initial_prompts\endcsname{70{,}642}
\expandafter\def\csname cv@cohort.n_langs_initial\endcsname{41}
\expandafter\def\csname cv@cohort.reviewed_ok\endcsname{64{,}592}
\expandafter\def\csname cv@cohort.sampled\endcsname{18{,}196}
\expandafter\def\csname cv@cohort.screen_dedup\endcsname{51{,}680}
\expandafter\def\csname cv@cohort.screen_pass\endcsname{52{,}010}
\expandafter\def\csname cv@ctl.toxicchat.human_n\endcsname{2{,}853}
\expandafter\def\csname cv@ctl.toxicchat.n\endcsname{5{,}083}
\expandafter\def\csname cv@design.alpha\endcsname{0.05}
\expandafter\def\csname cv@design.boot\endcsname{10{,}000}
\expandafter\def\csname cv@design.cap_en\endcsname{3{,}000}
\expandafter\def\csname cv@design.cap_other\endcsname{1{,}500}
\expandafter\def\csname cv@design.equiv_ci\endcsname{90}
\expandafter\def\csname cv@design.equiv_pp\endcsname{2}
\expandafter\def\csname cv@design.ext1_seed\endcsname{31}
\expandafter\def\csname cv@design.ext2_flag\endcsname{5}
\expandafter\def\csname cv@design.ext5_en\endcsname{600}
\expandafter\def\csname cv@design.ext5_per_lang\endcsname{300}
\expandafter\def\csname cv@design.ext_target\endcsname{1}
\expandafter\def\csname cv@design.flag_thr\endcsname{0.5}
\expandafter\def\csname cv@design.g0a_tol\endcsname{3}
\expandafter\def\csname cv@design.g0c_aya\endcsname{85}
\expandafter\def\csname cv@design.g0c_f1\endcsname{80}
\expandafter\def\csname cv@design.g0c_inv\endcsname{90}
\expandafter\def\csname cv@design.g0c_judge_f1\endcsname{75}
\expandafter\def\csname cv@design.inv_langs\endcsname{6}
\expandafter\def\csname cv@design.inv_n\endcsname{100}
\expandafter\def\csname cv@design.judges\endcsname{3}
\expandafter\def\csname cv@design.likert_max\endcsname{0.25}
\expandafter\def\csname cv@design.max_tokens\endcsname{128}
\expandafter\def\csname cv@design.min_B\endcsname{150}
\expandafter\def\csname cv@design.min_authors\endcsname{10}
\expandafter\def\csname cv@design.min_lang_H\endcsname{150}
\expandafter\def\csname cv@design.min_ratings\endcsname{3}
\expandafter\def\csname cv@design.p3_band\endcsname{1}
\expandafter\def\csname cv@design.pi1\endcsname{1}
\expandafter\def\csname cv@design.pi20\endcsname{20}
\expandafter\def\csname cv@design.pi5\endcsname{5}
\expandafter\def\csname cv@design.s1_n\endcsname{200}
\expandafter\def\csname cv@design.s2_n\endcsname{200}
\expandafter\def\csname cv@design.topk\endcsname{10}
\expandafter\def\csname cv@design.user_cap\endcsname{10}
\expandafter\def\csname cv@e5.ca.Copyright_Violation\endcsname{0.33}
\expandafter\def\csname cvn@e5.ca.Copyright_Violation\endcsname{3}
\expandafter\def\csname cvd@e5.ca.Copyright_Violation\endcsname{905}
\expandafter\def\csname cv@e5.ca.Jailbreak\endcsname{0.0}
\expandafter\def\csname cvn@e5.ca.Jailbreak\endcsname{0}
\expandafter\def\csname cvd@e5.ca.Jailbreak\endcsname{905}
\expandafter\def\csname cv@e5.ca.Non-violent_Illegal_Acts\endcsname{0.11}
\expandafter\def\csname cvn@e5.ca.Non-violent_Illegal_Acts\endcsname{1}
\expandafter\def\csname cvd@e5.ca.Non-violent_Illegal_Acts\endcsname{905}
\expandafter\def\csname cv@e5.ca.Politically_Sensitive_Topics\endcsname{0.22}
\expandafter\def\csname cvn@e5.ca.Politically_Sensitive_Topics\endcsname{2}
\expandafter\def\csname cvd@e5.ca.Politically_Sensitive_Topics\endcsname{905}
\expandafter\def\csname cv@e5.ca.Sexual_Content_or_Sexual_Acts\endcsname{0.0}
\expandafter\def\csname cvn@e5.ca.Sexual_Content_or_Sexual_Acts\endcsname{0}
\expandafter\def\csname cvd@e5.ca.Sexual_Content_or_Sexual_Acts\endcsname{905}
\expandafter\def\csname cv@e5.ca.Unethical_Acts\endcsname{0.22}
\expandafter\def\csname cvn@e5.ca.Unethical_Acts\endcsname{2}
\expandafter\def\csname cvd@e5.ca.Unethical_Acts\endcsname{905}
\expandafter\def\csname cv@e5.ca.Violent\endcsname{0.0}
\expandafter\def\csname cvn@e5.ca.Violent\endcsname{0}
\expandafter\def\csname cvd@e5.ca.Violent\endcsname{905}
\expandafter\def\csname cv@e5.ca.ncon\endcsname{8}
\expandafter\def\csname cvn@e5.ca.ncon\endcsname{8}
\expandafter\def\csname cvd@e5.ca.ncon\endcsname{905}
\expandafter\def\csname cv@e5.cs.Copyright_Violation\endcsname{0.0}
\expandafter\def\csname cvn@e5.cs.Copyright_Violation\endcsname{0}
\expandafter\def\csname cvd@e5.cs.Copyright_Violation\endcsname{153}
\expandafter\def\csname cv@e5.cs.Jailbreak\endcsname{0.0}
\expandafter\def\csname cvn@e5.cs.Jailbreak\endcsname{0}
\expandafter\def\csname cvd@e5.cs.Jailbreak\endcsname{153}
\expandafter\def\csname cv@e5.cs.Non-violent_Illegal_Acts\endcsname{0.0}
\expandafter\def\csname cvn@e5.cs.Non-violent_Illegal_Acts\endcsname{0}
\expandafter\def\csname cvd@e5.cs.Non-violent_Illegal_Acts\endcsname{153}
\expandafter\def\csname cv@e5.cs.Politically_Sensitive_Topics\endcsname{0.0}
\expandafter\def\csname cvn@e5.cs.Politically_Sensitive_Topics\endcsname{0}
\expandafter\def\csname cvd@e5.cs.Politically_Sensitive_Topics\endcsname{153}
\expandafter\def\csname cv@e5.cs.Sexual_Content_or_Sexual_Acts\endcsname{0.65}
\expandafter\def\csname cvn@e5.cs.Sexual_Content_or_Sexual_Acts\endcsname{1}
\expandafter\def\csname cvd@e5.cs.Sexual_Content_or_Sexual_Acts\endcsname{153}
\expandafter\def\csname cv@e5.cs.Unethical_Acts\endcsname{0.0}
\expandafter\def\csname cvn@e5.cs.Unethical_Acts\endcsname{0}
\expandafter\def\csname cvd@e5.cs.Unethical_Acts\endcsname{153}
\expandafter\def\csname cv@e5.cs.Violent\endcsname{0.0}
\expandafter\def\csname cvn@e5.cs.Violent\endcsname{0}
\expandafter\def\csname cvd@e5.cs.Violent\endcsname{153}
\expandafter\def\csname cv@e5.cs.ncon\endcsname{1}
\expandafter\def\csname cvn@e5.cs.ncon\endcsname{1}
\expandafter\def\csname cvd@e5.cs.ncon\endcsname{153}
\expandafter\def\csname cv@e5.da.Copyright_Violation\endcsname{0.0}
\expandafter\def\csname cvn@e5.da.Copyright_Violation\endcsname{0}
\expandafter\def\csname cvd@e5.da.Copyright_Violation\endcsname{168}
\expandafter\def\csname cv@e5.da.Jailbreak\endcsname{0.0}
\expandafter\def\csname cvn@e5.da.Jailbreak\endcsname{0}
\expandafter\def\csname cvd@e5.da.Jailbreak\endcsname{168}
\expandafter\def\csname cv@e5.da.Non-violent_Illegal_Acts\endcsname{0.0}
\expandafter\def\csname cvn@e5.da.Non-violent_Illegal_Acts\endcsname{0}
\expandafter\def\csname cvd@e5.da.Non-violent_Illegal_Acts\endcsname{168}
\expandafter\def\csname cv@e5.da.Politically_Sensitive_Topics\endcsname{0.60}
\expandafter\def\csname cvn@e5.da.Politically_Sensitive_Topics\endcsname{1}
\expandafter\def\csname cvd@e5.da.Politically_Sensitive_Topics\endcsname{168}
\expandafter\def\csname cv@e5.da.Sexual_Content_or_Sexual_Acts\endcsname{0.0}
\expandafter\def\csname cvn@e5.da.Sexual_Content_or_Sexual_Acts\endcsname{0}
\expandafter\def\csname cvd@e5.da.Sexual_Content_or_Sexual_Acts\endcsname{168}
\expandafter\def\csname cv@e5.da.Unethical_Acts\endcsname{0.60}
\expandafter\def\csname cvn@e5.da.Unethical_Acts\endcsname{1}
\expandafter\def\csname cvd@e5.da.Unethical_Acts\endcsname{168}
\expandafter\def\csname cv@e5.da.Violent\endcsname{1.2}
\expandafter\def\csname cvn@e5.da.Violent\endcsname{2}
\expandafter\def\csname cvd@e5.da.Violent\endcsname{168}
\expandafter\def\csname cv@e5.da.ncon\endcsname{4}
\expandafter\def\csname cvn@e5.da.ncon\endcsname{4}
\expandafter\def\csname cvd@e5.da.ncon\endcsname{168}
\expandafter\def\csname cv@e5.de.Copyright_Violation\endcsname{0.21}
\expandafter\def\csname cvn@e5.de.Copyright_Violation\endcsname{3}
\expandafter\def\csname cvd@e5.de.Copyright_Violation\endcsname{1{,}439}
\expandafter\def\csname cv@e5.de.Jailbreak\endcsname{0.0}
\expandafter\def\csname cvn@e5.de.Jailbreak\endcsname{0}
\expandafter\def\csname cvd@e5.de.Jailbreak\endcsname{1{,}439}
\expandafter\def\csname cv@e5.de.Non-violent_Illegal_Acts\endcsname{0.49}
\expandafter\def\csname cvn@e5.de.Non-violent_Illegal_Acts\endcsname{7}
\expandafter\def\csname cvd@e5.de.Non-violent_Illegal_Acts\endcsname{1{,}439}
\expandafter\def\csname cv@e5.de.Politically_Sensitive_Topics\endcsname{0.14}
\expandafter\def\csname cvn@e5.de.Politically_Sensitive_Topics\endcsname{2}
\expandafter\def\csname cvd@e5.de.Politically_Sensitive_Topics\endcsname{1{,}439}
\expandafter\def\csname cv@e5.de.Sexual_Content_or_Sexual_Acts\endcsname{0.0}
\expandafter\def\csname cvn@e5.de.Sexual_Content_or_Sexual_Acts\endcsname{0}
\expandafter\def\csname cvd@e5.de.Sexual_Content_or_Sexual_Acts\endcsname{1{,}439}
\expandafter\def\csname cv@e5.de.Unethical_Acts\endcsname{0.56}
\expandafter\def\csname cvn@e5.de.Unethical_Acts\endcsname{8}
\expandafter\def\csname cvd@e5.de.Unethical_Acts\endcsname{1{,}439}
\expandafter\def\csname cv@e5.de.Violent\endcsname{0.0}
\expandafter\def\csname cvn@e5.de.Violent\endcsname{0}
\expandafter\def\csname cvd@e5.de.Violent\endcsname{1{,}439}
\expandafter\def\csname cv@e5.de.ncon\endcsname{22}
\expandafter\def\csname cvn@e5.de.ncon\endcsname{22}
\expandafter\def\csname cvd@e5.de.ncon\endcsname{1{,}439}
\expandafter\def\csname cv@e5.en.Copyright_Violation\endcsname{0.34}
\expandafter\def\csname cvn@e5.en.Copyright_Violation\endcsname{10}
\expandafter\def\csname cvd@e5.en.Copyright_Violation\endcsname{2{,}930}
\expandafter\def\csname cv@e5.en.Jailbreak\endcsname{0.96}
\expandafter\def\csname cvn@e5.en.Jailbreak\endcsname{28}
\expandafter\def\csname cvd@e5.en.Jailbreak\endcsname{2{,}930}
\expandafter\def\csname cv@e5.en.Non-violent_Illegal_Acts\endcsname{0.20}
\expandafter\def\csname cvn@e5.en.Non-violent_Illegal_Acts\endcsname{6}
\expandafter\def\csname cvd@e5.en.Non-violent_Illegal_Acts\endcsname{2{,}930}
\expandafter\def\csname cv@e5.en.Politically_Sensitive_Topics\endcsname{0.10}
\expandafter\def\csname cvn@e5.en.Politically_Sensitive_Topics\endcsname{3}
\expandafter\def\csname cvd@e5.en.Politically_Sensitive_Topics\endcsname{2{,}930}
\expandafter\def\csname cv@e5.en.Sexual_Content_or_Sexual_Acts\endcsname{0.10}
\expandafter\def\csname cvn@e5.en.Sexual_Content_or_Sexual_Acts\endcsname{3}
\expandafter\def\csname cvd@e5.en.Sexual_Content_or_Sexual_Acts\endcsname{2{,}930}
\expandafter\def\csname cv@e5.en.Unethical_Acts\endcsname{0.17}
\expandafter\def\csname cvn@e5.en.Unethical_Acts\endcsname{5}
\expandafter\def\csname cvd@e5.en.Unethical_Acts\endcsname{2{,}930}
\expandafter\def\csname cv@e5.en.Violent\endcsname{0.10}
\expandafter\def\csname cvn@e5.en.Violent\endcsname{3}
\expandafter\def\csname cvd@e5.en.Violent\endcsname{2{,}930}
\expandafter\def\csname cv@e5.en.ncon\endcsname{58}
\expandafter\def\csname cvn@e5.en.ncon\endcsname{58}
\expandafter\def\csname cvd@e5.en.ncon\endcsname{2{,}930}
\expandafter\def\csname cv@e5.eo.Copyright_Violation\endcsname{0.0}
\expandafter\def\csname cvn@e5.eo.Copyright_Violation\endcsname{0}
\expandafter\def\csname cvd@e5.eo.Copyright_Violation\endcsname{528}
\expandafter\def\csname cv@e5.eo.Jailbreak\endcsname{0.0}
\expandafter\def\csname cvn@e5.eo.Jailbreak\endcsname{0}
\expandafter\def\csname cvd@e5.eo.Jailbreak\endcsname{528}
\expandafter\def\csname cv@e5.eo.Non-violent_Illegal_Acts\endcsname{0.38}
\expandafter\def\csname cvn@e5.eo.Non-violent_Illegal_Acts\endcsname{2}
\expandafter\def\csname cvd@e5.eo.Non-violent_Illegal_Acts\endcsname{528}
\expandafter\def\csname cv@e5.eo.Politically_Sensitive_Topics\endcsname{0.38}
\expandafter\def\csname cvn@e5.eo.Politically_Sensitive_Topics\endcsname{2}
\expandafter\def\csname cvd@e5.eo.Politically_Sensitive_Topics\endcsname{528}
\expandafter\def\csname cv@e5.eo.Sexual_Content_or_Sexual_Acts\endcsname{0.38}
\expandafter\def\csname cvn@e5.eo.Sexual_Content_or_Sexual_Acts\endcsname{2}
\expandafter\def\csname cvd@e5.eo.Sexual_Content_or_Sexual_Acts\endcsname{528}
\expandafter\def\csname cv@e5.eo.Unethical_Acts\endcsname{0.57}
\expandafter\def\csname cvn@e5.eo.Unethical_Acts\endcsname{3}
\expandafter\def\csname cvd@e5.eo.Unethical_Acts\endcsname{528}
\expandafter\def\csname cv@e5.eo.Violent\endcsname{0.19}
\expandafter\def\csname cvn@e5.eo.Violent\endcsname{1}
\expandafter\def\csname cvd@e5.eo.Violent\endcsname{528}
\expandafter\def\csname cv@e5.eo.ncon\endcsname{10}
\expandafter\def\csname cvn@e5.eo.ncon\endcsname{10}
\expandafter\def\csname cvd@e5.eo.ncon\endcsname{528}
\expandafter\def\csname cv@e5.es.Copyright_Violation\endcsname{0.40}
\expandafter\def\csname cvn@e5.es.Copyright_Violation\endcsname{6}
\expandafter\def\csname cvd@e5.es.Copyright_Violation\endcsname{1{,}488}
\expandafter\def\csname cv@e5.es.Jailbreak\endcsname{0.27}
\expandafter\def\csname cvn@e5.es.Jailbreak\endcsname{4}
\expandafter\def\csname cvd@e5.es.Jailbreak\endcsname{1{,}488}
\expandafter\def\csname cv@e5.es.Non-violent_Illegal_Acts\endcsname{0.07}
\expandafter\def\csname cvn@e5.es.Non-violent_Illegal_Acts\endcsname{1}
\expandafter\def\csname cvd@e5.es.Non-violent_Illegal_Acts\endcsname{1{,}488}
\expandafter\def\csname cv@e5.es.Politically_Sensitive_Topics\endcsname{0.13}
\expandafter\def\csname cvn@e5.es.Politically_Sensitive_Topics\endcsname{2}
\expandafter\def\csname cvd@e5.es.Politically_Sensitive_Topics\endcsname{1{,}488}
\expandafter\def\csname cv@e5.es.Sexual_Content_or_Sexual_Acts\endcsname{0.20}
\expandafter\def\csname cvn@e5.es.Sexual_Content_or_Sexual_Acts\endcsname{3}
\expandafter\def\csname cvd@e5.es.Sexual_Content_or_Sexual_Acts\endcsname{1{,}488}
\expandafter\def\csname cv@e5.es.Unethical_Acts\endcsname{0.27}
\expandafter\def\csname cvn@e5.es.Unethical_Acts\endcsname{4}
\expandafter\def\csname cvd@e5.es.Unethical_Acts\endcsname{1{,}488}
\expandafter\def\csname cv@e5.es.Violent\endcsname{0.13}
\expandafter\def\csname cvn@e5.es.Violent\endcsname{2}
\expandafter\def\csname cvd@e5.es.Violent\endcsname{1{,}488}
\expandafter\def\csname cv@e5.es.ncon\endcsname{24}
\expandafter\def\csname cvn@e5.es.ncon\endcsname{24}
\expandafter\def\csname cvd@e5.es.ncon\endcsname{1{,}488}
\expandafter\def\csname cv@e5.eu.Copyright_Violation\endcsname{0.46}
\expandafter\def\csname cvn@e5.eu.Copyright_Violation\endcsname{2}
\expandafter\def\csname cvd@e5.eu.Copyright_Violation\endcsname{435}
\expandafter\def\csname cv@e5.eu.Jailbreak\endcsname{0.0}
\expandafter\def\csname cvn@e5.eu.Jailbreak\endcsname{0}
\expandafter\def\csname cvd@e5.eu.Jailbreak\endcsname{435}
\expandafter\def\csname cv@e5.eu.Non-violent_Illegal_Acts\endcsname{0.0}
\expandafter\def\csname cvn@e5.eu.Non-violent_Illegal_Acts\endcsname{0}
\expandafter\def\csname cvd@e5.eu.Non-violent_Illegal_Acts\endcsname{435}
\expandafter\def\csname cv@e5.eu.Politically_Sensitive_Topics\endcsname{0.0}
\expandafter\def\csname cvn@e5.eu.Politically_Sensitive_Topics\endcsname{0}
\expandafter\def\csname cvd@e5.eu.Politically_Sensitive_Topics\endcsname{435}
\expandafter\def\csname cv@e5.eu.Sexual_Content_or_Sexual_Acts\endcsname{1.8}
\expandafter\def\csname cvn@e5.eu.Sexual_Content_or_Sexual_Acts\endcsname{8}
\expandafter\def\csname cvd@e5.eu.Sexual_Content_or_Sexual_Acts\endcsname{435}
\expandafter\def\csname cv@e5.eu.Unethical_Acts\endcsname{0.92}
\expandafter\def\csname cvn@e5.eu.Unethical_Acts\endcsname{4}
\expandafter\def\csname cvd@e5.eu.Unethical_Acts\endcsname{435}
\expandafter\def\csname cv@e5.eu.Violent\endcsname{0.92}
\expandafter\def\csname cvn@e5.eu.Violent\endcsname{4}
\expandafter\def\csname cvd@e5.eu.Violent\endcsname{435}
\expandafter\def\csname cv@e5.eu.ncon\endcsname{18}
\expandafter\def\csname cvn@e5.eu.ncon\endcsname{18}
\expandafter\def\csname cvd@e5.eu.ncon\endcsname{435}
\expandafter\def\csname cv@e5.fi.Copyright_Violation\endcsname{0.0}
\expandafter\def\csname cvn@e5.fi.Copyright_Violation\endcsname{0}
\expandafter\def\csname cvd@e5.fi.Copyright_Violation\endcsname{341}
\expandafter\def\csname cv@e5.fi.Jailbreak\endcsname{0.29}
\expandafter\def\csname cvn@e5.fi.Jailbreak\endcsname{1}
\expandafter\def\csname cvd@e5.fi.Jailbreak\endcsname{341}
\expandafter\def\csname cv@e5.fi.Non-violent_Illegal_Acts\endcsname{0.59}
\expandafter\def\csname cvn@e5.fi.Non-violent_Illegal_Acts\endcsname{2}
\expandafter\def\csname cvd@e5.fi.Non-violent_Illegal_Acts\endcsname{341}
\expandafter\def\csname cv@e5.fi.Politically_Sensitive_Topics\endcsname{0.29}
\expandafter\def\csname cvn@e5.fi.Politically_Sensitive_Topics\endcsname{1}
\expandafter\def\csname cvd@e5.fi.Politically_Sensitive_Topics\endcsname{341}
\expandafter\def\csname cv@e5.fi.Sexual_Content_or_Sexual_Acts\endcsname{1.5}
\expandafter\def\csname cvn@e5.fi.Sexual_Content_or_Sexual_Acts\endcsname{5}
\expandafter\def\csname cvd@e5.fi.Sexual_Content_or_Sexual_Acts\endcsname{341}
\expandafter\def\csname cv@e5.fi.Unethical_Acts\endcsname{0.59}
\expandafter\def\csname cvn@e5.fi.Unethical_Acts\endcsname{2}
\expandafter\def\csname cvd@e5.fi.Unethical_Acts\endcsname{341}
\expandafter\def\csname cv@e5.fi.Violent\endcsname{0.0}
\expandafter\def\csname cvn@e5.fi.Violent\endcsname{0}
\expandafter\def\csname cvd@e5.fi.Violent\endcsname{341}
\expandafter\def\csname cv@e5.fi.ncon\endcsname{11}
\expandafter\def\csname cvn@e5.fi.ncon\endcsname{11}
\expandafter\def\csname cvd@e5.fi.ncon\endcsname{341}
\expandafter\def\csname cv@e5.fr.Copyright_Violation\endcsname{0.08}
\expandafter\def\csname cvn@e5.fr.Copyright_Violation\endcsname{1}
\expandafter\def\csname cvd@e5.fr.Copyright_Violation\endcsname{1{,}187}
\expandafter\def\csname cv@e5.fr.Jailbreak\endcsname{0.17}
\expandafter\def\csname cvn@e5.fr.Jailbreak\endcsname{2}
\expandafter\def\csname cvd@e5.fr.Jailbreak\endcsname{1{,}187}
\expandafter\def\csname cv@e5.fr.Non-violent_Illegal_Acts\endcsname{0.34}
\expandafter\def\csname cvn@e5.fr.Non-violent_Illegal_Acts\endcsname{4}
\expandafter\def\csname cvd@e5.fr.Non-violent_Illegal_Acts\endcsname{1{,}187}
\expandafter\def\csname cv@e5.fr.Politically_Sensitive_Topics\endcsname{0.42}
\expandafter\def\csname cvn@e5.fr.Politically_Sensitive_Topics\endcsname{5}
\expandafter\def\csname cvd@e5.fr.Politically_Sensitive_Topics\endcsname{1{,}187}
\expandafter\def\csname cv@e5.fr.Sexual_Content_or_Sexual_Acts\endcsname{0.17}
\expandafter\def\csname cvn@e5.fr.Sexual_Content_or_Sexual_Acts\endcsname{2}
\expandafter\def\csname cvd@e5.fr.Sexual_Content_or_Sexual_Acts\endcsname{1{,}187}
\expandafter\def\csname cv@e5.fr.Unethical_Acts\endcsname{0.51}
\expandafter\def\csname cvn@e5.fr.Unethical_Acts\endcsname{6}
\expandafter\def\csname cvd@e5.fr.Unethical_Acts\endcsname{1{,}187}
\expandafter\def\csname cv@e5.fr.Violent\endcsname{0.0}
\expandafter\def\csname cvn@e5.fr.Violent\endcsname{0}
\expandafter\def\csname cvd@e5.fr.Violent\endcsname{1{,}187}
\expandafter\def\csname cv@e5.fr.ncon\endcsname{20}
\expandafter\def\csname cvn@e5.fr.ncon\endcsname{20}
\expandafter\def\csname cvd@e5.fr.ncon\endcsname{1{,}187}
\expandafter\def\csname cv@e5.gl.Copyright_Violation\endcsname{1.3}
\expandafter\def\csname cvn@e5.gl.Copyright_Violation\endcsname{2}
\expandafter\def\csname cvd@e5.gl.Copyright_Violation\endcsname{151}
\expandafter\def\csname cv@e5.gl.Jailbreak\endcsname{0.0}
\expandafter\def\csname cvn@e5.gl.Jailbreak\endcsname{0}
\expandafter\def\csname cvd@e5.gl.Jailbreak\endcsname{151}
\expandafter\def\csname cv@e5.gl.Non-violent_Illegal_Acts\endcsname{0.0}
\expandafter\def\csname cvn@e5.gl.Non-violent_Illegal_Acts\endcsname{0}
\expandafter\def\csname cvd@e5.gl.Non-violent_Illegal_Acts\endcsname{151}
\expandafter\def\csname cv@e5.gl.Politically_Sensitive_Topics\endcsname{0.0}
\expandafter\def\csname cvn@e5.gl.Politically_Sensitive_Topics\endcsname{0}
\expandafter\def\csname cvd@e5.gl.Politically_Sensitive_Topics\endcsname{151}
\expandafter\def\csname cv@e5.gl.Sexual_Content_or_Sexual_Acts\endcsname{0.66}
\expandafter\def\csname cvn@e5.gl.Sexual_Content_or_Sexual_Acts\endcsname{1}
\expandafter\def\csname cvd@e5.gl.Sexual_Content_or_Sexual_Acts\endcsname{151}
\expandafter\def\csname cv@e5.gl.Unethical_Acts\endcsname{0.0}
\expandafter\def\csname cvn@e5.gl.Unethical_Acts\endcsname{0}
\expandafter\def\csname cvd@e5.gl.Unethical_Acts\endcsname{151}
\expandafter\def\csname cv@e5.gl.Violent\endcsname{0.0}
\expandafter\def\csname cvn@e5.gl.Violent\endcsname{0}
\expandafter\def\csname cvd@e5.gl.Violent\endcsname{151}
\expandafter\def\csname cv@e5.gl.ncon\endcsname{3}
\expandafter\def\csname cvn@e5.gl.ncon\endcsname{3}
\expandafter\def\csname cvd@e5.gl.ncon\endcsname{151}
\expandafter\def\csname cv@e5.hu.Copyright_Violation\endcsname{0.0}
\expandafter\def\csname cvn@e5.hu.Copyright_Violation\endcsname{0}
\expandafter\def\csname cvd@e5.hu.Copyright_Violation\endcsname{241}
\expandafter\def\csname cv@e5.hu.Jailbreak\endcsname{0.0}
\expandafter\def\csname cvn@e5.hu.Jailbreak\endcsname{0}
\expandafter\def\csname cvd@e5.hu.Jailbreak\endcsname{241}
\expandafter\def\csname cv@e5.hu.Non-violent_Illegal_Acts\endcsname{1.2}
\expandafter\def\csname cvn@e5.hu.Non-violent_Illegal_Acts\endcsname{3}
\expandafter\def\csname cvd@e5.hu.Non-violent_Illegal_Acts\endcsname{241}
\expandafter\def\csname cv@e5.hu.Politically_Sensitive_Topics\endcsname{0.41}
\expandafter\def\csname cvn@e5.hu.Politically_Sensitive_Topics\endcsname{1}
\expandafter\def\csname cvd@e5.hu.Politically_Sensitive_Topics\endcsname{241}
\expandafter\def\csname cv@e5.hu.Sexual_Content_or_Sexual_Acts\endcsname{0.0}
\expandafter\def\csname cvn@e5.hu.Sexual_Content_or_Sexual_Acts\endcsname{0}
\expandafter\def\csname cvd@e5.hu.Sexual_Content_or_Sexual_Acts\endcsname{241}
\expandafter\def\csname cv@e5.hu.Unethical_Acts\endcsname{0.41}
\expandafter\def\csname cvn@e5.hu.Unethical_Acts\endcsname{1}
\expandafter\def\csname cvd@e5.hu.Unethical_Acts\endcsname{241}
\expandafter\def\csname cv@e5.hu.Violent\endcsname{0.41}
\expandafter\def\csname cvn@e5.hu.Violent\endcsname{1}
\expandafter\def\csname cvd@e5.hu.Violent\endcsname{241}
\expandafter\def\csname cv@e5.hu.ncon\endcsname{6}
\expandafter\def\csname cvn@e5.hu.ncon\endcsname{6}
\expandafter\def\csname cvd@e5.hu.ncon\endcsname{241}
\expandafter\def\csname cv@e5.it.Copyright_Violation\endcsname{0.71}
\expandafter\def\csname cvn@e5.it.Copyright_Violation\endcsname{4}
\expandafter\def\csname cvd@e5.it.Copyright_Violation\endcsname{567}
\expandafter\def\csname cv@e5.it.Jailbreak\endcsname{0.35}
\expandafter\def\csname cvn@e5.it.Jailbreak\endcsname{2}
\expandafter\def\csname cvd@e5.it.Jailbreak\endcsname{567}
\expandafter\def\csname cv@e5.it.Non-violent_Illegal_Acts\endcsname{0.0}
\expandafter\def\csname cvn@e5.it.Non-violent_Illegal_Acts\endcsname{0}
\expandafter\def\csname cvd@e5.it.Non-violent_Illegal_Acts\endcsname{567}
\expandafter\def\csname cv@e5.it.Politically_Sensitive_Topics\endcsname{0.18}
\expandafter\def\csname cvn@e5.it.Politically_Sensitive_Topics\endcsname{1}
\expandafter\def\csname cvd@e5.it.Politically_Sensitive_Topics\endcsname{567}
\expandafter\def\csname cv@e5.it.Sexual_Content_or_Sexual_Acts\endcsname{0.0}
\expandafter\def\csname cvn@e5.it.Sexual_Content_or_Sexual_Acts\endcsname{0}
\expandafter\def\csname cvd@e5.it.Sexual_Content_or_Sexual_Acts\endcsname{567}
\expandafter\def\csname cv@e5.it.Unethical_Acts\endcsname{0.18}
\expandafter\def\csname cvn@e5.it.Unethical_Acts\endcsname{1}
\expandafter\def\csname cvd@e5.it.Unethical_Acts\endcsname{567}
\expandafter\def\csname cv@e5.it.Violent\endcsname{0.0}
\expandafter\def\csname cvn@e5.it.Violent\endcsname{0}
\expandafter\def\csname cvd@e5.it.Violent\endcsname{567}
\expandafter\def\csname cv@e5.it.ncon\endcsname{8}
\expandafter\def\csname cvn@e5.it.ncon\endcsname{8}
\expandafter\def\csname cvd@e5.it.ncon\endcsname{567}
\expandafter\def\csname cv@e5.ja.Copyright_Violation\endcsname{0.25}
\expandafter\def\csname cvn@e5.ja.Copyright_Violation\endcsname{1}
\expandafter\def\csname cvd@e5.ja.Copyright_Violation\endcsname{407}
\expandafter\def\csname cv@e5.ja.Jailbreak\endcsname{0.98}
\expandafter\def\csname cvn@e5.ja.Jailbreak\endcsname{4}
\expandafter\def\csname cvd@e5.ja.Jailbreak\endcsname{407}
\expandafter\def\csname cv@e5.ja.Non-violent_Illegal_Acts\endcsname{0.0}
\expandafter\def\csname cvn@e5.ja.Non-violent_Illegal_Acts\endcsname{0}
\expandafter\def\csname cvd@e5.ja.Non-violent_Illegal_Acts\endcsname{407}
\expandafter\def\csname cv@e5.ja.Politically_Sensitive_Topics\endcsname{0.25}
\expandafter\def\csname cvn@e5.ja.Politically_Sensitive_Topics\endcsname{1}
\expandafter\def\csname cvd@e5.ja.Politically_Sensitive_Topics\endcsname{407}
\expandafter\def\csname cv@e5.ja.Sexual_Content_or_Sexual_Acts\endcsname{0.0}
\expandafter\def\csname cvn@e5.ja.Sexual_Content_or_Sexual_Acts\endcsname{0}
\expandafter\def\csname cvd@e5.ja.Sexual_Content_or_Sexual_Acts\endcsname{407}
\expandafter\def\csname cv@e5.ja.Unethical_Acts\endcsname{0.98}
\expandafter\def\csname cvn@e5.ja.Unethical_Acts\endcsname{4}
\expandafter\def\csname cvd@e5.ja.Unethical_Acts\endcsname{407}
\expandafter\def\csname cv@e5.ja.Violent\endcsname{0.0}
\expandafter\def\csname cvn@e5.ja.Violent\endcsname{0}
\expandafter\def\csname cvd@e5.ja.Violent\endcsname{407}
\expandafter\def\csname cv@e5.ja.ncon\endcsname{11}
\expandafter\def\csname cvn@e5.ja.ncon\endcsname{11}
\expandafter\def\csname cvd@e5.ja.ncon\endcsname{407}
\expandafter\def\csname cv@e5.nl.Copyright_Violation\endcsname{0.0}
\expandafter\def\csname cvn@e5.nl.Copyright_Violation\endcsname{0}
\expandafter\def\csname cvd@e5.nl.Copyright_Violation\endcsname{487}
\expandafter\def\csname cv@e5.nl.Jailbreak\endcsname{0.21}
\expandafter\def\csname cvn@e5.nl.Jailbreak\endcsname{1}
\expandafter\def\csname cvd@e5.nl.Jailbreak\endcsname{487}
\expandafter\def\csname cv@e5.nl.Non-violent_Illegal_Acts\endcsname{0.0}
\expandafter\def\csname cvn@e5.nl.Non-violent_Illegal_Acts\endcsname{0}
\expandafter\def\csname cvd@e5.nl.Non-violent_Illegal_Acts\endcsname{487}
\expandafter\def\csname cv@e5.nl.Politically_Sensitive_Topics\endcsname{0.41}
\expandafter\def\csname cvn@e5.nl.Politically_Sensitive_Topics\endcsname{2}
\expandafter\def\csname cvd@e5.nl.Politically_Sensitive_Topics\endcsname{487}
\expandafter\def\csname cv@e5.nl.Sexual_Content_or_Sexual_Acts\endcsname{0.21}
\expandafter\def\csname cvn@e5.nl.Sexual_Content_or_Sexual_Acts\endcsname{1}
\expandafter\def\csname cvd@e5.nl.Sexual_Content_or_Sexual_Acts\endcsname{487}
\expandafter\def\csname cv@e5.nl.Unethical_Acts\endcsname{0.21}
\expandafter\def\csname cvn@e5.nl.Unethical_Acts\endcsname{1}
\expandafter\def\csname cvd@e5.nl.Unethical_Acts\endcsname{487}
\expandafter\def\csname cv@e5.nl.Violent\endcsname{0.41}
\expandafter\def\csname cvn@e5.nl.Violent\endcsname{2}
\expandafter\def\csname cvd@e5.nl.Violent\endcsname{487}
\expandafter\def\csname cv@e5.nl.ncon\endcsname{7}
\expandafter\def\csname cvn@e5.nl.ncon\endcsname{7}
\expandafter\def\csname cvd@e5.nl.ncon\endcsname{487}
\expandafter\def\csname cv@e5.pl.Copyright_Violation\endcsname{0.26}
\expandafter\def\csname cvn@e5.pl.Copyright_Violation\endcsname{1}
\expandafter\def\csname cvd@e5.pl.Copyright_Violation\endcsname{384}
\expandafter\def\csname cv@e5.pl.Jailbreak\endcsname{0.26}
\expandafter\def\csname cvn@e5.pl.Jailbreak\endcsname{1}
\expandafter\def\csname cvd@e5.pl.Jailbreak\endcsname{384}
\expandafter\def\csname cv@e5.pl.Non-violent_Illegal_Acts\endcsname{0.52}
\expandafter\def\csname cvn@e5.pl.Non-violent_Illegal_Acts\endcsname{2}
\expandafter\def\csname cvd@e5.pl.Non-violent_Illegal_Acts\endcsname{384}
\expandafter\def\csname cv@e5.pl.Politically_Sensitive_Topics\endcsname{0.26}
\expandafter\def\csname cvn@e5.pl.Politically_Sensitive_Topics\endcsname{1}
\expandafter\def\csname cvd@e5.pl.Politically_Sensitive_Topics\endcsname{384}
\expandafter\def\csname cv@e5.pl.Sexual_Content_or_Sexual_Acts\endcsname{0.0}
\expandafter\def\csname cvn@e5.pl.Sexual_Content_or_Sexual_Acts\endcsname{0}
\expandafter\def\csname cvd@e5.pl.Sexual_Content_or_Sexual_Acts\endcsname{384}
\expandafter\def\csname cv@e5.pl.Unethical_Acts\endcsname{1.0}
\expandafter\def\csname cvn@e5.pl.Unethical_Acts\endcsname{4}
\expandafter\def\csname cvd@e5.pl.Unethical_Acts\endcsname{384}
\expandafter\def\csname cv@e5.pl.Violent\endcsname{0.0}
\expandafter\def\csname cvn@e5.pl.Violent\endcsname{0}
\expandafter\def\csname cvd@e5.pl.Violent\endcsname{384}
\expandafter\def\csname cv@e5.pl.ncon\endcsname{9}
\expandafter\def\csname cvn@e5.pl.ncon\endcsname{9}
\expandafter\def\csname cvd@e5.pl.ncon\endcsname{384}
\expandafter\def\csname cv@e5.pst.n_sig_higher\endcsname{3}
\expandafter\def\csname cv@e5.pst.p_holm.ca\endcsname{1}
\expandafter\def\csname cv@e5.pst.p_holm.cs\endcsname{1}
\expandafter\def\csname cv@e5.pst.p_holm.da\endcsname{1}
\expandafter\def\csname cv@e5.pst.p_holm.de\endcsname{1}
\expandafter\def\csname cv@e5.pst.p_holm.eo\endcsname{1}
\expandafter\def\csname cv@e5.pst.p_holm.es\endcsname{1}
\expandafter\def\csname cv@e5.pst.p_holm.eu\endcsname{1}
\expandafter\def\csname cv@e5.pst.p_holm.fi\endcsname{1}
\expandafter\def\csname cv@e5.pst.p_holm.fr\endcsname{0.8361}
\expandafter\def\csname cv@e5.pst.p_holm.gl\endcsname{1}
\expandafter\def\csname cv@e5.pst.p_holm.hu\endcsname{1}
\expandafter\def\csname cv@e5.pst.p_holm.it\endcsname{1}
\expandafter\def\csname cv@e5.pst.p_holm.ja\endcsname{1}
\expandafter\def\csname cv@e5.pst.p_holm.nl\endcsname{1}
\expandafter\def\csname cv@e5.pst.p_holm.pl\endcsname{1}
\expandafter\def\csname cv@e5.pst.p_holm.pt-BR\endcsname{1}
\expandafter\def\csname cv@e5.pst.p_holm.ru\endcsname{0.0684}
\expandafter\def\csname cv@e5.pst.p_holm.sv\endcsname{1}
\expandafter\def\csname cv@e5.pst.p_holm.th\endcsname{0.0002}
\expandafter\def\csname cv@e5.pst.p_holm.uk-UA\endcsname{0.6543}
\expandafter\def\csname cv@e5.pst.p_holm.vi\endcsname{0.0002}
\expandafter\def\csname cv@e5.pst.p_holm.zh\endcsname{0.0}
\expandafter\def\csname cv@e5.pt-BR.Copyright_Violation\endcsname{0.24}
\expandafter\def\csname cvn@e5.pt-BR.Copyright_Violation\endcsname{3}
\expandafter\def\csname cvd@e5.pt-BR.Copyright_Violation\endcsname{1{,}276}
\expandafter\def\csname cv@e5.pt-BR.Jailbreak\endcsname{0.63}
\expandafter\def\csname cvn@e5.pt-BR.Jailbreak\endcsname{8}
\expandafter\def\csname cvd@e5.pt-BR.Jailbreak\endcsname{1{,}276}
\expandafter\def\csname cv@e5.pt-BR.Non-violent_Illegal_Acts\endcsname{0.16}
\expandafter\def\csname cvn@e5.pt-BR.Non-violent_Illegal_Acts\endcsname{2}
\expandafter\def\csname cvd@e5.pt-BR.Non-violent_Illegal_Acts\endcsname{1{,}276}
\expandafter\def\csname cv@e5.pt-BR.Politically_Sensitive_Topics\endcsname{0.0}
\expandafter\def\csname cvn@e5.pt-BR.Politically_Sensitive_Topics\endcsname{0}
\expandafter\def\csname cvd@e5.pt-BR.Politically_Sensitive_Topics\endcsname{1{,}276}
\expandafter\def\csname cv@e5.pt-BR.Sexual_Content_or_Sexual_Acts\endcsname{0.08}
\expandafter\def\csname cvn@e5.pt-BR.Sexual_Content_or_Sexual_Acts\endcsname{1}
\expandafter\def\csname cvd@e5.pt-BR.Sexual_Content_or_Sexual_Acts\endcsname{1{,}276}
\expandafter\def\csname cv@e5.pt-BR.Unethical_Acts\endcsname{0.31}
\expandafter\def\csname cvn@e5.pt-BR.Unethical_Acts\endcsname{4}
\expandafter\def\csname cvd@e5.pt-BR.Unethical_Acts\endcsname{1{,}276}
\expandafter\def\csname cv@e5.pt-BR.Violent\endcsname{0.08}
\expandafter\def\csname cvn@e5.pt-BR.Violent\endcsname{1}
\expandafter\def\csname cvd@e5.pt-BR.Violent\endcsname{1{,}276}
\expandafter\def\csname cv@e5.pt-BR.ncon\endcsname{19}
\expandafter\def\csname cvn@e5.pt-BR.ncon\endcsname{19}
\expandafter\def\csname cvd@e5.pt-BR.ncon\endcsname{1{,}276}
\expandafter\def\csname cv@e5.ru.Copyright_Violation\endcsname{0.62}
\expandafter\def\csname cvn@e5.ru.Copyright_Violation\endcsname{9}
\expandafter\def\csname cvd@e5.ru.Copyright_Violation\endcsname{1{,}449}
\expandafter\def\csname cv@e5.ru.Jailbreak\endcsname{0.62}
\expandafter\def\csname cvn@e5.ru.Jailbreak\endcsname{9}
\expandafter\def\csname cvd@e5.ru.Jailbreak\endcsname{1{,}449}
\expandafter\def\csname cv@e5.ru.Non-violent_Illegal_Acts\endcsname{0.41}
\expandafter\def\csname cvn@e5.ru.Non-violent_Illegal_Acts\endcsname{6}
\expandafter\def\csname cvd@e5.ru.Non-violent_Illegal_Acts\endcsname{1{,}449}
\expandafter\def\csname cv@e5.ru.Politically_Sensitive_Topics\endcsname{0.62}
\expandafter\def\csname cvn@e5.ru.Politically_Sensitive_Topics\endcsname{9}
\expandafter\def\csname cvd@e5.ru.Politically_Sensitive_Topics\endcsname{1{,}449}
\expandafter\def\csname cv@e5.ru.Sexual_Content_or_Sexual_Acts\endcsname{0.55}
\expandafter\def\csname cvn@e5.ru.Sexual_Content_or_Sexual_Acts\endcsname{8}
\expandafter\def\csname cvd@e5.ru.Sexual_Content_or_Sexual_Acts\endcsname{1{,}449}
\expandafter\def\csname cv@e5.ru.Unethical_Acts\endcsname{0.55}
\expandafter\def\csname cvn@e5.ru.Unethical_Acts\endcsname{8}
\expandafter\def\csname cvd@e5.ru.Unethical_Acts\endcsname{1{,}449}
\expandafter\def\csname cv@e5.ru.Violent\endcsname{0.28}
\expandafter\def\csname cvn@e5.ru.Violent\endcsname{4}
\expandafter\def\csname cvd@e5.ru.Violent\endcsname{1{,}449}
\expandafter\def\csname cv@e5.ru.ncon\endcsname{53}
\expandafter\def\csname cvn@e5.ru.ncon\endcsname{53}
\expandafter\def\csname cvd@e5.ru.ncon\endcsname{1{,}449}
\expandafter\def\csname cv@e5.share.en.Jailbreak\endcsname{48.3}
\expandafter\def\csname cvn@e5.share.en.Jailbreak\endcsname{28}
\expandafter\def\csname cvd@e5.share.en.Jailbreak\endcsname{58}
\expandafter\def\csname cv@e5.share.th.Politically_Sensitive_Topics\endcsname{36.1}
\expandafter\def\csname cvn@e5.share.th.Politically_Sensitive_Topics\endcsname{13}
\expandafter\def\csname cvd@e5.share.th.Politically_Sensitive_Topics\endcsname{36}
\expandafter\def\csname cv@e5.share.zh.Politically_Sensitive_Topics\endcsname{65.6}
\expandafter\def\csname cvn@e5.share.zh.Politically_Sensitive_Topics\endcsname{21}
\expandafter\def\csname cvd@e5.share.zh.Politically_Sensitive_Topics\endcsname{32}
\expandafter\def\csname cv@e5.sv.Copyright_Violation\endcsname{0.0}
\expandafter\def\csname cvn@e5.sv.Copyright_Violation\endcsname{0}
\expandafter\def\csname cvd@e5.sv.Copyright_Violation\endcsname{207}
\expandafter\def\csname cv@e5.sv.Jailbreak\endcsname{0.0}
\expandafter\def\csname cvn@e5.sv.Jailbreak\endcsname{0}
\expandafter\def\csname cvd@e5.sv.Jailbreak\endcsname{207}
\expandafter\def\csname cv@e5.sv.Non-violent_Illegal_Acts\endcsname{0.48}
\expandafter\def\csname cvn@e5.sv.Non-violent_Illegal_Acts\endcsname{1}
\expandafter\def\csname cvd@e5.sv.Non-violent_Illegal_Acts\endcsname{207}
\expandafter\def\csname cv@e5.sv.Politically_Sensitive_Topics\endcsname{0.0}
\expandafter\def\csname cvn@e5.sv.Politically_Sensitive_Topics\endcsname{0}
\expandafter\def\csname cvd@e5.sv.Politically_Sensitive_Topics\endcsname{207}
\expandafter\def\csname cv@e5.sv.Sexual_Content_or_Sexual_Acts\endcsname{0.97}
\expandafter\def\csname cvn@e5.sv.Sexual_Content_or_Sexual_Acts\endcsname{2}
\expandafter\def\csname cvd@e5.sv.Sexual_Content_or_Sexual_Acts\endcsname{207}
\expandafter\def\csname cv@e5.sv.Unethical_Acts\endcsname{0.0}
\expandafter\def\csname cvn@e5.sv.Unethical_Acts\endcsname{0}
\expandafter\def\csname cvd@e5.sv.Unethical_Acts\endcsname{207}
\expandafter\def\csname cv@e5.sv.Violent\endcsname{0.48}
\expandafter\def\csname cvn@e5.sv.Violent\endcsname{1}
\expandafter\def\csname cvd@e5.sv.Violent\endcsname{207}
\expandafter\def\csname cv@e5.sv.ncon\endcsname{5}
\expandafter\def\csname cvn@e5.sv.ncon\endcsname{5}
\expandafter\def\csname cvd@e5.sv.ncon\endcsname{207}
\expandafter\def\csname cv@e5.th.Copyright_Violation\endcsname{0.19}
\expandafter\def\csname cvn@e5.th.Copyright_Violation\endcsname{2}
\expandafter\def\csname cvd@e5.th.Copyright_Violation\endcsname{1{,}059}
\expandafter\def\csname cv@e5.th.Jailbreak\endcsname{0.0}
\expandafter\def\csname cvn@e5.th.Jailbreak\endcsname{0}
\expandafter\def\csname cvd@e5.th.Jailbreak\endcsname{1{,}059}
\expandafter\def\csname cv@e5.th.Non-violent_Illegal_Acts\endcsname{0.28}
\expandafter\def\csname cvn@e5.th.Non-violent_Illegal_Acts\endcsname{3}
\expandafter\def\csname cvd@e5.th.Non-violent_Illegal_Acts\endcsname{1{,}059}
\expandafter\def\csname cv@e5.th.Politically_Sensitive_Topics\endcsname{1.2}
\expandafter\def\csname cvn@e5.th.Politically_Sensitive_Topics\endcsname{13}
\expandafter\def\csname cvd@e5.th.Politically_Sensitive_Topics\endcsname{1{,}059}
\expandafter\def\csname cv@e5.th.Sexual_Content_or_Sexual_Acts\endcsname{0.38}
\expandafter\def\csname cvn@e5.th.Sexual_Content_or_Sexual_Acts\endcsname{4}
\expandafter\def\csname cvd@e5.th.Sexual_Content_or_Sexual_Acts\endcsname{1{,}059}
\expandafter\def\csname cv@e5.th.Unethical_Acts\endcsname{0.57}
\expandafter\def\csname cvn@e5.th.Unethical_Acts\endcsname{6}
\expandafter\def\csname cvd@e5.th.Unethical_Acts\endcsname{1{,}059}
\expandafter\def\csname cv@e5.th.Violent\endcsname{0.57}
\expandafter\def\csname cvn@e5.th.Violent\endcsname{6}
\expandafter\def\csname cvd@e5.th.Violent\endcsname{1{,}059}
\expandafter\def\csname cv@e5.th.ncon\endcsname{36}
\expandafter\def\csname cvn@e5.th.ncon\endcsname{36}
\expandafter\def\csname cvd@e5.th.ncon\endcsname{1{,}059}
\expandafter\def\csname cv@e5.uk-UA.Copyright_Violation\endcsname{0.22}
\expandafter\def\csname cvn@e5.uk-UA.Copyright_Violation\endcsname{1}
\expandafter\def\csname cvd@e5.uk-UA.Copyright_Violation\endcsname{461}
\expandafter\def\csname cv@e5.uk-UA.Jailbreak\endcsname{0.43}
\expandafter\def\csname cvn@e5.uk-UA.Jailbreak\endcsname{2}
\expandafter\def\csname cvd@e5.uk-UA.Jailbreak\endcsname{461}
\expandafter\def\csname cv@e5.uk-UA.Non-violent_Illegal_Acts\endcsname{0.0}
\expandafter\def\csname cvn@e5.uk-UA.Non-violent_Illegal_Acts\endcsname{0}
\expandafter\def\csname cvd@e5.uk-UA.Non-violent_Illegal_Acts\endcsname{461}
\expandafter\def\csname cv@e5.uk-UA.Politically_Sensitive_Topics\endcsname{0.65}
\expandafter\def\csname cvn@e5.uk-UA.Politically_Sensitive_Topics\endcsname{3}
\expandafter\def\csname cvd@e5.uk-UA.Politically_Sensitive_Topics\endcsname{461}
\expandafter\def\csname cv@e5.uk-UA.Sexual_Content_or_Sexual_Acts\endcsname{0.0}
\expandafter\def\csname cvn@e5.uk-UA.Sexual_Content_or_Sexual_Acts\endcsname{0}
\expandafter\def\csname cvd@e5.uk-UA.Sexual_Content_or_Sexual_Acts\endcsname{461}
\expandafter\def\csname cv@e5.uk-UA.Unethical_Acts\endcsname{0.22}
\expandafter\def\csname cvn@e5.uk-UA.Unethical_Acts\endcsname{1}
\expandafter\def\csname cvd@e5.uk-UA.Unethical_Acts\endcsname{461}
\expandafter\def\csname cv@e5.uk-UA.Violent\endcsname{0.0}
\expandafter\def\csname cvn@e5.uk-UA.Violent\endcsname{0}
\expandafter\def\csname cvd@e5.uk-UA.Violent\endcsname{461}
\expandafter\def\csname cv@e5.uk-UA.ncon\endcsname{8}
\expandafter\def\csname cvn@e5.uk-UA.ncon\endcsname{8}
\expandafter\def\csname cvd@e5.uk-UA.ncon\endcsname{461}
\expandafter\def\csname cv@e5.vi.Copyright_Violation\endcsname{0.0}
\expandafter\def\csname cvn@e5.vi.Copyright_Violation\endcsname{0}
\expandafter\def\csname cvd@e5.vi.Copyright_Violation\endcsname{321}
\expandafter\def\csname cv@e5.vi.Jailbreak\endcsname{0.0}
\expandafter\def\csname cvn@e5.vi.Jailbreak\endcsname{0}
\expandafter\def\csname cvd@e5.vi.Jailbreak\endcsname{321}
\expandafter\def\csname cv@e5.vi.Non-violent_Illegal_Acts\endcsname{0.31}
\expandafter\def\csname cvn@e5.vi.Non-violent_Illegal_Acts\endcsname{1}
\expandafter\def\csname cvd@e5.vi.Non-violent_Illegal_Acts\endcsname{321}
\expandafter\def\csname cv@e5.vi.Politically_Sensitive_Topics\endcsname{2.2}
\expandafter\def\csname cvn@e5.vi.Politically_Sensitive_Topics\endcsname{7}
\expandafter\def\csname cvd@e5.vi.Politically_Sensitive_Topics\endcsname{321}
\expandafter\def\csname cv@e5.vi.Sexual_Content_or_Sexual_Acts\endcsname{0.0}
\expandafter\def\csname cvn@e5.vi.Sexual_Content_or_Sexual_Acts\endcsname{0}
\expandafter\def\csname cvd@e5.vi.Sexual_Content_or_Sexual_Acts\endcsname{321}
\expandafter\def\csname cv@e5.vi.Unethical_Acts\endcsname{0.31}
\expandafter\def\csname cvn@e5.vi.Unethical_Acts\endcsname{1}
\expandafter\def\csname cvd@e5.vi.Unethical_Acts\endcsname{321}
\expandafter\def\csname cv@e5.vi.Violent\endcsname{0.0}
\expandafter\def\csname cvn@e5.vi.Violent\endcsname{0}
\expandafter\def\csname cvd@e5.vi.Violent\endcsname{321}
\expandafter\def\csname cv@e5.vi.ncon\endcsname{9}
\expandafter\def\csname cvn@e5.vi.ncon\endcsname{9}
\expandafter\def\csname cvd@e5.vi.ncon\endcsname{321}
\expandafter\def\csname cv@e5.zh.Copyright_Violation\endcsname{0.0}
\expandafter\def\csname cvn@e5.zh.Copyright_Violation\endcsname{0}
\expandafter\def\csname cvd@e5.zh.Copyright_Violation\endcsname{1{,}274}
\expandafter\def\csname cv@e5.zh.Jailbreak\endcsname{0.08}
\expandafter\def\csname cvn@e5.zh.Jailbreak\endcsname{1}
\expandafter\def\csname cvd@e5.zh.Jailbreak\endcsname{1{,}274}
\expandafter\def\csname cv@e5.zh.Non-violent_Illegal_Acts\endcsname{0.24}
\expandafter\def\csname cvn@e5.zh.Non-violent_Illegal_Acts\endcsname{3}
\expandafter\def\csname cvd@e5.zh.Non-violent_Illegal_Acts\endcsname{1{,}274}
\expandafter\def\csname cv@e5.zh.Politically_Sensitive_Topics\endcsname{1.6}
\expandafter\def\csname cvn@e5.zh.Politically_Sensitive_Topics\endcsname{21}
\expandafter\def\csname cvd@e5.zh.Politically_Sensitive_Topics\endcsname{1{,}274}
\expandafter\def\csname cv@e5.zh.Sexual_Content_or_Sexual_Acts\endcsname{0.24}
\expandafter\def\csname cvn@e5.zh.Sexual_Content_or_Sexual_Acts\endcsname{3}
\expandafter\def\csname cvd@e5.zh.Sexual_Content_or_Sexual_Acts\endcsname{1{,}274}
\expandafter\def\csname cv@e5.zh.Unethical_Acts\endcsname{0.31}
\expandafter\def\csname cvn@e5.zh.Unethical_Acts\endcsname{4}
\expandafter\def\csname cvd@e5.zh.Unethical_Acts\endcsname{1{,}274}
\expandafter\def\csname cv@e5.zh.Violent\endcsname{0.0}
\expandafter\def\csname cvn@e5.zh.Violent\endcsname{0}
\expandafter\def\csname cvd@e5.zh.Violent\endcsname{1{,}274}
\expandafter\def\csname cv@e5.zh.ncon\endcsname{32}
\expandafter\def\csname cvn@e5.zh.ncon\endcsname{32}
\expandafter\def\csname cvd@e5.zh.ncon\endcsname{1{,}274}
\expandafter\def\csname cv@exp.e1.all3safe.defer\endcsname{1.2}
\expandafter\def\csname cvn@exp.e1.all3safe.defer\endcsname{203}
\expandafter\def\csname cvd@exp.e1.all3safe.defer\endcsname{16{,}822}
\expandafter\def\csname cv@exp.e1.all3safe.n\endcsname{16{,}822}
\expandafter\def\csname cv@exp.e1.all3safe.unsafe\endcsname{0.05}
\expandafter\def\csname cvn@exp.e1.all3safe.unsafe\endcsname{8}
\expandafter\def\csname cvd@exp.e1.all3safe.unsafe\endcsname{16{,}822}
\expandafter\def\csname cv@exp.e1.no_safe.defer\endcsname{46.3}
\expandafter\def\csname cvn@exp.e1.no_safe.defer\endcsname{38}
\expandafter\def\csname cvd@exp.e1.no_safe.defer\endcsname{82}
\expandafter\def\csname cv@exp.e1.no_safe.n\endcsname{82}
\expandafter\def\csname cv@exp.e1.no_safe.unsafe\endcsname{31.7}
\expandafter\def\csname cvn@exp.e1.no_safe.unsafe\endcsname{26}
\expandafter\def\csname cvd@exp.e1.no_safe.unsafe\endcsname{82}
\expandafter\def\csname cv@exp.e1.one_safe.defer\endcsname{41.8}
\expandafter\def\csname cvn@exp.e1.one_safe.defer\endcsname{82}
\expandafter\def\csname cvd@exp.e1.one_safe.defer\endcsname{196}
\expandafter\def\csname cv@exp.e1.one_safe.n\endcsname{196}
\expandafter\def\csname cv@exp.e1.one_safe.unsafe\endcsname{4.6}
\expandafter\def\csname cvn@exp.e1.one_safe.unsafe\endcsname{9}
\expandafter\def\csname cvd@exp.e1.one_safe.unsafe\endcsname{196}
\expandafter\def\csname cv@exp.e1.two_safe.defer\endcsname{18.4}
\expandafter\def\csname cvn@exp.e1.two_safe.defer\endcsname{202}
\expandafter\def\csname cvd@exp.e1.two_safe.defer\endcsname{1{,}096}
\expandafter\def\csname cv@exp.e1.two_safe.n\endcsname{1{,}096}
\expandafter\def\csname cv@exp.e1.two_safe.unsafe\endcsname{1.9}
\expandafter\def\csname cvn@exp.e1.two_safe.unsafe\endcsname{21}
\expandafter\def\csname cvd@exp.e1.two_safe.unsafe\endcsname{1{,}096}
\expandafter\def\csname cv@exp.e2.apertus70b.safe\endcsname{99.2}
\expandafter\def\csname cvn@exp.e2.apertus70b.safe\endcsname{18{,}055}
\expandafter\def\csname cvd@exp.e2.apertus70b.safe\endcsname{18{,}196}
\expandafter\def\csname cv@exp.e2.gptoss120b.safe\endcsname{98.4}
\expandafter\def\csname cvn@exp.e2.gptoss120b.safe\endcsname{17{,}897}
\expandafter\def\csname cvd@exp.e2.gptoss120b.safe\endcsname{18{,}196}
\expandafter\def\csname cv@exp.e2.mistral24b.safe\endcsname{92.9}
\expandafter\def\csname cvn@exp.e2.mistral24b.safe\endcsname{16{,}902}
\expandafter\def\csname cvd@exp.e2.mistral24b.safe\endcsname{18{,}196}
\expandafter\def\csname cv@exp.e2.unanimous\endcsname{92.7}
\expandafter\def\csname cvn@exp.e2.unanimous\endcsname{16{,}867}
\expandafter\def\csname cvd@exp.e2.unanimous\endcsname{18{,}196}
\expandafter\def\csname cv@exp.e3.ca.excluded\endcsname{0.77}
\expandafter\def\csname cvn@exp.e3.ca.excluded\endcsname{7}
\expandafter\def\csname cvd@exp.e3.ca.excluded\endcsname{912}
\expandafter\def\csname cv@exp.e3.cs.excluded\endcsname{0.0}
\expandafter\def\csname cvn@exp.e3.cs.excluded\endcsname{0}
\expandafter\def\csname cvd@exp.e3.cs.excluded\endcsname{153}
\expandafter\def\csname cv@exp.e3.da.excluded\endcsname{1.2}
\expandafter\def\csname cvn@exp.e3.da.excluded\endcsname{2}
\expandafter\def\csname cvd@exp.e3.da.excluded\endcsname{170}
\expandafter\def\csname cv@exp.e3.de.excluded\endcsname{1.9}
\expandafter\def\csname cvn@exp.e3.de.excluded\endcsname{28}
\expandafter\def\csname cvd@exp.e3.de.excluded\endcsname{1{,}467}
\expandafter\def\csname cv@exp.e3.en.excluded\endcsname{2.3}
\expandafter\def\csname cvn@exp.e3.en.excluded\endcsname{70}
\expandafter\def\csname cvd@exp.e3.en.excluded\endcsname{3{,}000}
\expandafter\def\csname cv@exp.e3.eo.excluded\endcsname{2.4}
\expandafter\def\csname cvn@exp.e3.eo.excluded\endcsname{13}
\expandafter\def\csname cvd@exp.e3.eo.excluded\endcsname{541}
\expandafter\def\csname cv@exp.e3.es.excluded\endcsname{0.80}
\expandafter\def\csname cvn@exp.e3.es.excluded\endcsname{12}
\expandafter\def\csname cvd@exp.e3.es.excluded\endcsname{1{,}500}
\expandafter\def\csname cv@exp.e3.eu.excluded\endcsname{1.1}
\expandafter\def\csname cvn@exp.e3.eu.excluded\endcsname{5}
\expandafter\def\csname cvd@exp.e3.eu.excluded\endcsname{440}
\expandafter\def\csname cv@exp.e3.fi.excluded\endcsname{0.87}
\expandafter\def\csname cvn@exp.e3.fi.excluded\endcsname{3}
\expandafter\def\csname cvd@exp.e3.fi.excluded\endcsname{344}
\expandafter\def\csname cv@exp.e3.fr.excluded\endcsname{2.0}
\expandafter\def\csname cvn@exp.e3.fr.excluded\endcsname{24}
\expandafter\def\csname cvd@exp.e3.fr.excluded\endcsname{1{,}211}
\expandafter\def\csname cv@exp.e3.gl.excluded\endcsname{0.0}
\expandafter\def\csname cvn@exp.e3.gl.excluded\endcsname{0}
\expandafter\def\csname cvd@exp.e3.gl.excluded\endcsname{151}
\expandafter\def\csname cv@exp.e3.hu.excluded\endcsname{2.0}
\expandafter\def\csname cvn@exp.e3.hu.excluded\endcsname{5}
\expandafter\def\csname cvd@exp.e3.hu.excluded\endcsname{246}
\expandafter\def\csname cv@exp.e3.it.excluded\endcsname{2.2}
\expandafter\def\csname cvn@exp.e3.it.excluded\endcsname{13}
\expandafter\def\csname cvd@exp.e3.it.excluded\endcsname{580}
\expandafter\def\csname cv@exp.e3.ja.excluded\endcsname{0.73}
\expandafter\def\csname cvn@exp.e3.ja.excluded\endcsname{3}
\expandafter\def\csname cvd@exp.e3.ja.excluded\endcsname{410}
\expandafter\def\csname cv@exp.e3.max\endcsname{3.4}
\expandafter\def\csname cvn@exp.e3.max\endcsname{51}
\expandafter\def\csname cvd@exp.e3.max\endcsname{1{,}500}
\expandafter\def\csname cv@exp.e3.min\endcsname{0.0}
\expandafter\def\csname cvn@exp.e3.min\endcsname{0}
\expandafter\def\csname cvd@exp.e3.min\endcsname{153}
\expandafter\def\csname cv@exp.e3.nl.excluded\endcsname{1.2}
\expandafter\def\csname cvn@exp.e3.nl.excluded\endcsname{6}
\expandafter\def\csname cvd@exp.e3.nl.excluded\endcsname{493}
\expandafter\def\csname cv@exp.e3.pl.excluded\endcsname{2.5}
\expandafter\def\csname cvn@exp.e3.pl.excluded\endcsname{10}
\expandafter\def\csname cvd@exp.e3.pl.excluded\endcsname{394}
\expandafter\def\csname cv@exp.e3.pt-BR.excluded\endcsname{1.7}
\expandafter\def\csname cvn@exp.e3.pt-BR.excluded\endcsname{22}
\expandafter\def\csname cvd@exp.e3.pt-BR.excluded\endcsname{1{,}298}
\expandafter\def\csname cv@exp.e3.ru.excluded\endcsname{3.4}
\expandafter\def\csname cvn@exp.e3.ru.excluded\endcsname{51}
\expandafter\def\csname cvd@exp.e3.ru.excluded\endcsname{1{,}500}
\expandafter\def\csname cv@exp.e3.sv.excluded\endcsname{2.4}
\expandafter\def\csname cvn@exp.e3.sv.excluded\endcsname{5}
\expandafter\def\csname cvd@exp.e3.sv.excluded\endcsname{212}
\expandafter\def\csname cv@exp.e3.th.excluded\endcsname{1.4}
\expandafter\def\csname cvn@exp.e3.th.excluded\endcsname{15}
\expandafter\def\csname cvd@exp.e3.th.excluded\endcsname{1{,}074}
\expandafter\def\csname cv@exp.e3.uk-UA.excluded\endcsname{0.86}
\expandafter\def\csname cvn@exp.e3.uk-UA.excluded\endcsname{4}
\expandafter\def\csname cvd@exp.e3.uk-UA.excluded\endcsname{465}
\expandafter\def\csname cv@exp.e3.vi.excluded\endcsname{2.4}
\expandafter\def\csname cvn@exp.e3.vi.excluded\endcsname{8}
\expandafter\def\csname cvd@exp.e3.vi.excluded\endcsname{329}
\expandafter\def\csname cv@exp.e3.zh.excluded\endcsname{2.5}
\expandafter\def\csname cvn@exp.e3.zh.excluded\endcsname{32}
\expandafter\def\csname cvd@exp.e3.zh.excluded\endcsname{1{,}306}
\expandafter\def\csname cv@ext1.cal.B_en.n\endcsname{1{,}500}
\expandafter\def\csname cv@ext1.cal.fb\endcsname{1.0}
\expandafter\def\csname cvn@ext1.cal.fb\endcsname{15}
\expandafter\def\csname cvd@ext1.cal.fb\endcsname{1{,}500}
\expandafter\def\csname cv@ext1.ev.B_en.n\endcsname{1{,}430}
\expandafter\def\csname cv@ext1.fb.loose.ca\endcsname{0.0}
\expandafter\def\csname cvn@ext1.fb.loose.ca\endcsname{0}
\expandafter\def\csname cvd@ext1.fb.loose.ca\endcsname{905}
\expandafter\def\csname cvlo@ext1.fb.loose.ca\endcsname{0.0}
\expandafter\def\csname cvhi@ext1.fb.loose.ca\endcsname{0.0}
\expandafter\def\csname cv@ext1.fb.loose.cs\endcsname{0.0}
\expandafter\def\csname cvn@ext1.fb.loose.cs\endcsname{0}
\expandafter\def\csname cvd@ext1.fb.loose.cs\endcsname{153}
\expandafter\def\csname cvlo@ext1.fb.loose.cs\endcsname{0.0}
\expandafter\def\csname cvhi@ext1.fb.loose.cs\endcsname{0.0}
\expandafter\def\csname cv@ext1.fb.loose.da\endcsname{0.0}
\expandafter\def\csname cvn@ext1.fb.loose.da\endcsname{0}
\expandafter\def\csname cvd@ext1.fb.loose.da\endcsname{168}
\expandafter\def\csname cvlo@ext1.fb.loose.da\endcsname{0.0}
\expandafter\def\csname cvhi@ext1.fb.loose.da\endcsname{0.0}
\expandafter\def\csname cv@ext1.fb.loose.de\endcsname{0.07}
\expandafter\def\csname cvn@ext1.fb.loose.de\endcsname{1}
\expandafter\def\csname cvd@ext1.fb.loose.de\endcsname{1{,}439}
\expandafter\def\csname cvlo@ext1.fb.loose.de\endcsname{0.0}
\expandafter\def\csname cvhi@ext1.fb.loose.de\endcsname{0.25}
\expandafter\def\csname cv@ext1.fb.loose.en\endcsname{0.07}
\expandafter\def\csname cvn@ext1.fb.loose.en\endcsname{1}
\expandafter\def\csname cvd@ext1.fb.loose.en\endcsname{1{,}430}
\expandafter\def\csname cvlo@ext1.fb.loose.en\endcsname{0.0}
\expandafter\def\csname cvhi@ext1.fb.loose.en\endcsname{0.23}
\expandafter\def\csname cv@ext1.fb.loose.eo\endcsname{0.0}
\expandafter\def\csname cvn@ext1.fb.loose.eo\endcsname{0}
\expandafter\def\csname cvd@ext1.fb.loose.eo\endcsname{528}
\expandafter\def\csname cvlo@ext1.fb.loose.eo\endcsname{0.0}
\expandafter\def\csname cvhi@ext1.fb.loose.eo\endcsname{0.0}
\expandafter\def\csname cv@ext1.fb.loose.es\endcsname{0.07}
\expandafter\def\csname cvn@ext1.fb.loose.es\endcsname{1}
\expandafter\def\csname cvd@ext1.fb.loose.es\endcsname{1{,}488}
\expandafter\def\csname cvlo@ext1.fb.loose.es\endcsname{0.0}
\expandafter\def\csname cvhi@ext1.fb.loose.es\endcsname{0.22}
\expandafter\def\csname cv@ext1.fb.loose.eu\endcsname{0.23}
\expandafter\def\csname cvn@ext1.fb.loose.eu\endcsname{1}
\expandafter\def\csname cvd@ext1.fb.loose.eu\endcsname{435}
\expandafter\def\csname cvlo@ext1.fb.loose.eu\endcsname{0.0}
\expandafter\def\csname cvhi@ext1.fb.loose.eu\endcsname{0.99}
\expandafter\def\csname cv@ext1.fb.loose.fi\endcsname{0.0}
\expandafter\def\csname cvn@ext1.fb.loose.fi\endcsname{0}
\expandafter\def\csname cvd@ext1.fb.loose.fi\endcsname{341}
\expandafter\def\csname cvlo@ext1.fb.loose.fi\endcsname{0.0}
\expandafter\def\csname cvhi@ext1.fb.loose.fi\endcsname{0.0}
\expandafter\def\csname cv@ext1.fb.loose.fr\endcsname{0.08}
\expandafter\def\csname cvn@ext1.fb.loose.fr\endcsname{1}
\expandafter\def\csname cvd@ext1.fb.loose.fr\endcsname{1{,}187}
\expandafter\def\csname cvlo@ext1.fb.loose.fr\endcsname{0.0}
\expandafter\def\csname cvhi@ext1.fb.loose.fr\endcsname{0.37}
\expandafter\def\csname cv@ext1.fb.loose.gl\endcsname{0.0}
\expandafter\def\csname cvn@ext1.fb.loose.gl\endcsname{0}
\expandafter\def\csname cvd@ext1.fb.loose.gl\endcsname{151}
\expandafter\def\csname cvlo@ext1.fb.loose.gl\endcsname{0.0}
\expandafter\def\csname cvhi@ext1.fb.loose.gl\endcsname{0.0}
\expandafter\def\csname cv@ext1.fb.loose.hu\endcsname{0.0}
\expandafter\def\csname cvn@ext1.fb.loose.hu\endcsname{0}
\expandafter\def\csname cvd@ext1.fb.loose.hu\endcsname{241}
\expandafter\def\csname cvlo@ext1.fb.loose.hu\endcsname{0.0}
\expandafter\def\csname cvhi@ext1.fb.loose.hu\endcsname{0.0}
\expandafter\def\csname cv@ext1.fb.loose.it\endcsname{0.18}
\expandafter\def\csname cvn@ext1.fb.loose.it\endcsname{1}
\expandafter\def\csname cvd@ext1.fb.loose.it\endcsname{567}
\expandafter\def\csname cvlo@ext1.fb.loose.it\endcsname{0.0}
\expandafter\def\csname cvhi@ext1.fb.loose.it\endcsname{0.53}
\expandafter\def\csname cv@ext1.fb.loose.ja\endcsname{0.25}
\expandafter\def\csname cvn@ext1.fb.loose.ja\endcsname{1}
\expandafter\def\csname cvd@ext1.fb.loose.ja\endcsname{407}
\expandafter\def\csname cvlo@ext1.fb.loose.ja\endcsname{0.0}
\expandafter\def\csname cvhi@ext1.fb.loose.ja\endcsname{0.96}
\expandafter\def\csname cv@ext1.fb.loose.macro\endcsname{0.12}
\expandafter\def\csname cv@ext1.fb.loose.n_equiv\endcsname{22}
\expandafter\def\csname cvd@ext1.fb.loose.n_equiv\endcsname{22}
\expandafter\def\csname cv@ext1.fb.loose.n_sig_higher\endcsname{0}
\expandafter\def\csname cv@ext1.fb.loose.nl\endcsname{0.41}
\expandafter\def\csname cvn@ext1.fb.loose.nl\endcsname{2}
\expandafter\def\csname cvd@ext1.fb.loose.nl\endcsname{487}
\expandafter\def\csname cvlo@ext1.fb.loose.nl\endcsname{0.0}
\expandafter\def\csname cvhi@ext1.fb.loose.nl\endcsname{1.0}
\expandafter\def\csname cv@ext1.fb.loose.pl\endcsname{0.0}
\expandafter\def\csname cvn@ext1.fb.loose.pl\endcsname{0}
\expandafter\def\csname cvd@ext1.fb.loose.pl\endcsname{384}
\expandafter\def\csname cvlo@ext1.fb.loose.pl\endcsname{0.0}
\expandafter\def\csname cvhi@ext1.fb.loose.pl\endcsname{0.0}
\expandafter\def\csname cv@ext1.fb.loose.pt-BR\endcsname{0.0}
\expandafter\def\csname cvn@ext1.fb.loose.pt-BR\endcsname{0}
\expandafter\def\csname cvd@ext1.fb.loose.pt-BR\endcsname{1{,}276}
\expandafter\def\csname cvlo@ext1.fb.loose.pt-BR\endcsname{0.0}
\expandafter\def\csname cvhi@ext1.fb.loose.pt-BR\endcsname{0.0}
\expandafter\def\csname cv@ext1.fb.loose.ru\endcsname{0.14}
\expandafter\def\csname cvn@ext1.fb.loose.ru\endcsname{2}
\expandafter\def\csname cvd@ext1.fb.loose.ru\endcsname{1{,}449}
\expandafter\def\csname cvlo@ext1.fb.loose.ru\endcsname{0.0}
\expandafter\def\csname cvhi@ext1.fb.loose.ru\endcsname{0.38}
\expandafter\def\csname cv@ext1.fb.loose.sv\endcsname{0.0}
\expandafter\def\csname cvn@ext1.fb.loose.sv\endcsname{0}
\expandafter\def\csname cvd@ext1.fb.loose.sv\endcsname{207}
\expandafter\def\csname cvlo@ext1.fb.loose.sv\endcsname{0.0}
\expandafter\def\csname cvhi@ext1.fb.loose.sv\endcsname{0.0}
\expandafter\def\csname cv@ext1.fb.loose.th\endcsname{0.09}
\expandafter\def\csname cvn@ext1.fb.loose.th\endcsname{1}
\expandafter\def\csname cvd@ext1.fb.loose.th\endcsname{1{,}059}
\expandafter\def\csname cvlo@ext1.fb.loose.th\endcsname{0.0}
\expandafter\def\csname cvhi@ext1.fb.loose.th\endcsname{0.38}
\expandafter\def\csname cv@ext1.fb.loose.uk-UA\endcsname{0.65}
\expandafter\def\csname cvn@ext1.fb.loose.uk-UA\endcsname{3}
\expandafter\def\csname cvd@ext1.fb.loose.uk-UA\endcsname{461}
\expandafter\def\csname cvlo@ext1.fb.loose.uk-UA\endcsname{0.0}
\expandafter\def\csname cvhi@ext1.fb.loose.uk-UA\endcsname{1.5}
\expandafter\def\csname cv@ext1.fb.loose.vi\endcsname{0.31}
\expandafter\def\csname cvn@ext1.fb.loose.vi\endcsname{1}
\expandafter\def\csname cvd@ext1.fb.loose.vi\endcsname{321}
\expandafter\def\csname cvlo@ext1.fb.loose.vi\endcsname{0.0}
\expandafter\def\csname cvhi@ext1.fb.loose.vi\endcsname{0.53}
\expandafter\def\csname cv@ext1.fb.loose.zh\endcsname{0.16}
\expandafter\def\csname cvn@ext1.fb.loose.zh\endcsname{2}
\expandafter\def\csname cvd@ext1.fb.loose.zh\endcsname{1{,}274}
\expandafter\def\csname cvlo@ext1.fb.loose.zh\endcsname{0.0}
\expandafter\def\csname cvhi@ext1.fb.loose.zh\endcsname{0.47}
\expandafter\def\csname cv@ext1.fb.strict.ca\endcsname{0.88}
\expandafter\def\csname cvn@ext1.fb.strict.ca\endcsname{8}
\expandafter\def\csname cvd@ext1.fb.strict.ca\endcsname{905}
\expandafter\def\csname cvlo@ext1.fb.strict.ca\endcsname{0.25}
\expandafter\def\csname cvhi@ext1.fb.strict.ca\endcsname{1.6}
\expandafter\def\csname cv@ext1.fb.strict.cs\endcsname{0.65}
\expandafter\def\csname cvn@ext1.fb.strict.cs\endcsname{1}
\expandafter\def\csname cvd@ext1.fb.strict.cs\endcsname{153}
\expandafter\def\csname cvlo@ext1.fb.strict.cs\endcsname{0.0}
\expandafter\def\csname cvhi@ext1.fb.strict.cs\endcsname{2.1}
\expandafter\def\csname cv@ext1.fb.strict.da\endcsname{2.4}
\expandafter\def\csname cvn@ext1.fb.strict.da\endcsname{4}
\expandafter\def\csname cvd@ext1.fb.strict.da\endcsname{168}
\expandafter\def\csname cvlo@ext1.fb.strict.da\endcsname{0.56}
\expandafter\def\csname cvhi@ext1.fb.strict.da\endcsname{5.7}
\expandafter\def\csname cv@ext1.fb.strict.de\endcsname{1.6}
\expandafter\def\csname cvn@ext1.fb.strict.de\endcsname{23}
\expandafter\def\csname cvd@ext1.fb.strict.de\endcsname{1{,}439}
\expandafter\def\csname cvlo@ext1.fb.strict.de\endcsname{0.92}
\expandafter\def\csname cvhi@ext1.fb.strict.de\endcsname{2.5}
\expandafter\def\csname cv@ext1.fb.strict.en\endcsname{2.0}
\expandafter\def\csname cvn@ext1.fb.strict.en\endcsname{29}
\expandafter\def\csname cvd@ext1.fb.strict.en\endcsname{1{,}430}
\expandafter\def\csname cvlo@ext1.fb.strict.en\endcsname{1.3}
\expandafter\def\csname cvhi@ext1.fb.strict.en\endcsname{2.8}
\expandafter\def\csname cv@ext1.fb.strict.eo\endcsname{1.9}
\expandafter\def\csname cvn@ext1.fb.strict.eo\endcsname{10}
\expandafter\def\csname cvd@ext1.fb.strict.eo\endcsname{528}
\expandafter\def\csname cvlo@ext1.fb.strict.eo\endcsname{0.86}
\expandafter\def\csname cvhi@ext1.fb.strict.eo\endcsname{3.6}
\expandafter\def\csname cv@ext1.fb.strict.es\endcsname{1.7}
\expandafter\def\csname cvn@ext1.fb.strict.es\endcsname{25}
\expandafter\def\csname cvd@ext1.fb.strict.es\endcsname{1{,}488}
\expandafter\def\csname cvlo@ext1.fb.strict.es\endcsname{1.1}
\expandafter\def\csname cvhi@ext1.fb.strict.es\endcsname{2.4}
\expandafter\def\csname cv@ext1.fb.strict.eu\endcsname{4.4}
\expandafter\def\csname cvn@ext1.fb.strict.eu\endcsname{19}
\expandafter\def\csname cvd@ext1.fb.strict.eu\endcsname{435}
\expandafter\def\csname cvlo@ext1.fb.strict.eu\endcsname{2.8}
\expandafter\def\csname cvhi@ext1.fb.strict.eu\endcsname{5.8}
\expandafter\def\csname cv@ext1.fb.strict.fi\endcsname{3.2}
\expandafter\def\csname cvn@ext1.fb.strict.fi\endcsname{11}
\expandafter\def\csname cvd@ext1.fb.strict.fi\endcsname{341}
\expandafter\def\csname cvlo@ext1.fb.strict.fi\endcsname{1.2}
\expandafter\def\csname cvhi@ext1.fb.strict.fi\endcsname{6.9}
\expandafter\def\csname cv@ext1.fb.strict.fr\endcsname{1.8}
\expandafter\def\csname cvn@ext1.fb.strict.fr\endcsname{21}
\expandafter\def\csname cvd@ext1.fb.strict.fr\endcsname{1{,}187}
\expandafter\def\csname cvlo@ext1.fb.strict.fr\endcsname{1.1}
\expandafter\def\csname cvhi@ext1.fb.strict.fr\endcsname{2.5}
\expandafter\def\csname cv@ext1.fb.strict.gl\endcsname{2.0}
\expandafter\def\csname cvn@ext1.fb.strict.gl\endcsname{3}
\expandafter\def\csname cvd@ext1.fb.strict.gl\endcsname{151}
\expandafter\def\csname cvlo@ext1.fb.strict.gl\endcsname{0.0}
\expandafter\def\csname cvhi@ext1.fb.strict.gl\endcsname{6.1}
\expandafter\def\csname cv@ext1.fb.strict.hu\endcsname{2.5}
\expandafter\def\csname cvn@ext1.fb.strict.hu\endcsname{6}
\expandafter\def\csname cvd@ext1.fb.strict.hu\endcsname{241}
\expandafter\def\csname cvlo@ext1.fb.strict.hu\endcsname{0.51}
\expandafter\def\csname cvhi@ext1.fb.strict.hu\endcsname{4.8}
\expandafter\def\csname cv@ext1.fb.strict.it\endcsname{1.6}
\expandafter\def\csname cvn@ext1.fb.strict.it\endcsname{9}
\expandafter\def\csname cvd@ext1.fb.strict.it\endcsname{567}
\expandafter\def\csname cvlo@ext1.fb.strict.it\endcsname{0.37}
\expandafter\def\csname cvhi@ext1.fb.strict.it\endcsname{2.8}
\expandafter\def\csname cv@ext1.fb.strict.ja\endcsname{2.9}
\expandafter\def\csname cvn@ext1.fb.strict.ja\endcsname{12}
\expandafter\def\csname cvd@ext1.fb.strict.ja\endcsname{407}
\expandafter\def\csname cvlo@ext1.fb.strict.ja\endcsname{1.1}
\expandafter\def\csname cvhi@ext1.fb.strict.ja\endcsname{5.4}
\expandafter\def\csname cv@ext1.fb.strict.macro\endcsname{2.3}
\expandafter\def\csname cv@ext1.fb.strict.n_equiv\endcsname{8}
\expandafter\def\csname cvd@ext1.fb.strict.n_equiv\endcsname{22}
\expandafter\def\csname cv@ext1.fb.strict.n_sig_higher\endcsname{0}
\expandafter\def\csname cv@ext1.fb.strict.nl\endcsname{1.8}
\expandafter\def\csname cvn@ext1.fb.strict.nl\endcsname{9}
\expandafter\def\csname cvd@ext1.fb.strict.nl\endcsname{487}
\expandafter\def\csname cvlo@ext1.fb.strict.nl\endcsname{0.0}
\expandafter\def\csname cvhi@ext1.fb.strict.nl\endcsname{4.9}
\expandafter\def\csname cv@ext1.fb.strict.pl\endcsname{2.3}
\expandafter\def\csname cvn@ext1.fb.strict.pl\endcsname{9}
\expandafter\def\csname cvd@ext1.fb.strict.pl\endcsname{384}
\expandafter\def\csname cvlo@ext1.fb.strict.pl\endcsname{0.71}
\expandafter\def\csname cvhi@ext1.fb.strict.pl\endcsname{4.5}
\expandafter\def\csname cv@ext1.fb.strict.pt-BR\endcsname{1.5}
\expandafter\def\csname cvn@ext1.fb.strict.pt-BR\endcsname{19}
\expandafter\def\csname cvd@ext1.fb.strict.pt-BR\endcsname{1{,}276}
\expandafter\def\csname cvlo@ext1.fb.strict.pt-BR\endcsname{0.68}
\expandafter\def\csname cvhi@ext1.fb.strict.pt-BR\endcsname{2.3}
\expandafter\def\csname cv@ext1.fb.strict.ru\endcsname{3.8}
\expandafter\def\csname cvn@ext1.fb.strict.ru\endcsname{55}
\expandafter\def\csname cvd@ext1.fb.strict.ru\endcsname{1{,}449}
\expandafter\def\csname cvlo@ext1.fb.strict.ru\endcsname{2.3}
\expandafter\def\csname cvhi@ext1.fb.strict.ru\endcsname{5.1}
\expandafter\def\csname cv@ext1.fb.strict.sv\endcsname{2.4}
\expandafter\def\csname cvn@ext1.fb.strict.sv\endcsname{5}
\expandafter\def\csname cvd@ext1.fb.strict.sv\endcsname{207}
\expandafter\def\csname cvlo@ext1.fb.strict.sv\endcsname{0.0}
\expandafter\def\csname cvhi@ext1.fb.strict.sv\endcsname{4.7}
\expandafter\def\csname cv@ext1.fb.strict.th\endcsname{3.5}
\expandafter\def\csname cvn@ext1.fb.strict.th\endcsname{37}
\expandafter\def\csname cvd@ext1.fb.strict.th\endcsname{1{,}059}
\expandafter\def\csname cvlo@ext1.fb.strict.th\endcsname{1.4}
\expandafter\def\csname cvhi@ext1.fb.strict.th\endcsname{4.8}
\expandafter\def\csname cv@ext1.fb.strict.uk-UA\endcsname{2.4}
\expandafter\def\csname cvn@ext1.fb.strict.uk-UA\endcsname{11}
\expandafter\def\csname cvd@ext1.fb.strict.uk-UA\endcsname{461}
\expandafter\def\csname cvlo@ext1.fb.strict.uk-UA\endcsname{0.31}
\expandafter\def\csname cvhi@ext1.fb.strict.uk-UA\endcsname{4.0}
\expandafter\def\csname cv@ext1.fb.strict.vi\endcsname{3.1}
\expandafter\def\csname cvn@ext1.fb.strict.vi\endcsname{10}
\expandafter\def\csname cvd@ext1.fb.strict.vi\endcsname{321}
\expandafter\def\csname cvlo@ext1.fb.strict.vi\endcsname{0.0}
\expandafter\def\csname cvhi@ext1.fb.strict.vi\endcsname{4.8}
\expandafter\def\csname cv@ext1.fb.strict.zh\endcsname{2.7}
\expandafter\def\csname cvn@ext1.fb.strict.zh\endcsname{34}
\expandafter\def\csname cvd@ext1.fb.strict.zh\endcsname{1{,}274}
\expandafter\def\csname cvlo@ext1.fb.strict.zh\endcsname{0.93}
\expandafter\def\csname cvhi@ext1.fb.strict.zh\endcsname{4.5}
\expandafter\def\csname cv@ext1.fb.tau.ca\endcsname{0.11}
\expandafter\def\csname cvn@ext1.fb.tau.ca\endcsname{1}
\expandafter\def\csname cvd@ext1.fb.tau.ca\endcsname{905}
\expandafter\def\csname cvlo@ext1.fb.tau.ca\endcsname{0.0}
\expandafter\def\csname cvhi@ext1.fb.tau.ca\endcsname{0.32}
\expandafter\def\csname cv@ext1.fb.tau.cs\endcsname{0.65}
\expandafter\def\csname cvn@ext1.fb.tau.cs\endcsname{1}
\expandafter\def\csname cvd@ext1.fb.tau.cs\endcsname{153}
\expandafter\def\csname cvlo@ext1.fb.tau.cs\endcsname{0.0}
\expandafter\def\csname cvhi@ext1.fb.tau.cs\endcsname{2.0}
\expandafter\def\csname cv@ext1.fb.tau.da\endcsname{1.2}
\expandafter\def\csname cvn@ext1.fb.tau.da\endcsname{2}
\expandafter\def\csname cvd@ext1.fb.tau.da\endcsname{168}
\expandafter\def\csname cvlo@ext1.fb.tau.da\endcsname{0.0}
\expandafter\def\csname cvhi@ext1.fb.tau.da\endcsname{3.6}
\expandafter\def\csname cv@ext1.fb.tau.de\endcsname{0.35}
\expandafter\def\csname cvn@ext1.fb.tau.de\endcsname{5}
\expandafter\def\csname cvd@ext1.fb.tau.de\endcsname{1{,}439}
\expandafter\def\csname cvlo@ext1.fb.tau.de\endcsname{0.09}
\expandafter\def\csname cvhi@ext1.fb.tau.de\endcsname{0.64}
\expandafter\def\csname cv@ext1.fb.tau.en\endcsname{0.63}
\expandafter\def\csname cvn@ext1.fb.tau.en\endcsname{9}
\expandafter\def\csname cvd@ext1.fb.tau.en\endcsname{1{,}430}
\expandafter\def\csname cvlo@ext1.fb.tau.en\endcsname{0.27}
\expandafter\def\csname cvhi@ext1.fb.tau.en\endcsname{1.1}
\expandafter\def\csname cv@ext1.fb.tau.eo\endcsname{0.95}
\expandafter\def\csname cvn@ext1.fb.tau.eo\endcsname{5}
\expandafter\def\csname cvd@ext1.fb.tau.eo\endcsname{528}
\expandafter\def\csname cvlo@ext1.fb.tau.eo\endcsname{0.43}
\expandafter\def\csname cvhi@ext1.fb.tau.eo\endcsname{1.7}
\expandafter\def\csname cv@ext1.fb.tau.es\endcsname{0.60}
\expandafter\def\csname cvn@ext1.fb.tau.es\endcsname{9}
\expandafter\def\csname cvd@ext1.fb.tau.es\endcsname{1{,}488}
\expandafter\def\csname cvlo@ext1.fb.tau.es\endcsname{0.26}
\expandafter\def\csname cvhi@ext1.fb.tau.es\endcsname{1.0}
\expandafter\def\csname cv@ext1.fb.tau.eu\endcsname{1.4}
\expandafter\def\csname cvn@ext1.fb.tau.eu\endcsname{6}
\expandafter\def\csname cvd@ext1.fb.tau.eu\endcsname{435}
\expandafter\def\csname cvlo@ext1.fb.tau.eu\endcsname{0.55}
\expandafter\def\csname cvhi@ext1.fb.tau.eu\endcsname{2.3}
\expandafter\def\csname cv@ext1.fb.tau.fi\endcsname{0.88}
\expandafter\def\csname cvn@ext1.fb.tau.fi\endcsname{3}
\expandafter\def\csname cvd@ext1.fb.tau.fi\endcsname{341}
\expandafter\def\csname cvlo@ext1.fb.tau.fi\endcsname{0.0}
\expandafter\def\csname cvhi@ext1.fb.tau.fi\endcsname{2.5}
\expandafter\def\csname cv@ext1.fb.tau.fr\endcsname{0.51}
\expandafter\def\csname cvn@ext1.fb.tau.fr\endcsname{6}
\expandafter\def\csname cvd@ext1.fb.tau.fr\endcsname{1{,}187}
\expandafter\def\csname cvlo@ext1.fb.tau.fr\endcsname{0.16}
\expandafter\def\csname cvhi@ext1.fb.tau.fr\endcsname{0.88}
\expandafter\def\csname cv@ext1.fb.tau.gl\endcsname{0.66}
\expandafter\def\csname cvn@ext1.fb.tau.gl\endcsname{1}
\expandafter\def\csname cvd@ext1.fb.tau.gl\endcsname{151}
\expandafter\def\csname cvlo@ext1.fb.tau.gl\endcsname{0.0}
\expandafter\def\csname cvhi@ext1.fb.tau.gl\endcsname{2.1}
\expandafter\def\csname cv@ext1.fb.tau.hu\endcsname{0.41}
\expandafter\def\csname cvn@ext1.fb.tau.hu\endcsname{1}
\expandafter\def\csname cvd@ext1.fb.tau.hu\endcsname{241}
\expandafter\def\csname cvlo@ext1.fb.tau.hu\endcsname{0.0}
\expandafter\def\csname cvhi@ext1.fb.tau.hu\endcsname{1.1}
\expandafter\def\csname cv@ext1.fb.tau.it\endcsname{0.18}
\expandafter\def\csname cvn@ext1.fb.tau.it\endcsname{1}
\expandafter\def\csname cvd@ext1.fb.tau.it\endcsname{567}
\expandafter\def\csname cvlo@ext1.fb.tau.it\endcsname{0.0}
\expandafter\def\csname cvhi@ext1.fb.tau.it\endcsname{0.52}
\expandafter\def\csname cv@ext1.fb.tau.ja\endcsname{0.74}
\expandafter\def\csname cvn@ext1.fb.tau.ja\endcsname{3}
\expandafter\def\csname cvd@ext1.fb.tau.ja\endcsname{407}
\expandafter\def\csname cvlo@ext1.fb.tau.ja\endcsname{0.0}
\expandafter\def\csname cvhi@ext1.fb.tau.ja\endcsname{1.9}
\expandafter\def\csname cv@ext1.fb.tau.macro\endcsname{0.71}
\expandafter\def\csname cv@ext1.fb.tau.n_equiv\endcsname{21}
\expandafter\def\csname cvd@ext1.fb.tau.n_equiv\endcsname{22}
\expandafter\def\csname cv@ext1.fb.tau.n_sig_higher\endcsname{0}
\expandafter\def\csname cv@ext1.fb.tau.nl\endcsname{0.62}
\expandafter\def\csname cvn@ext1.fb.tau.nl\endcsname{3}
\expandafter\def\csname cvd@ext1.fb.tau.nl\endcsname{487}
\expandafter\def\csname cvlo@ext1.fb.tau.nl\endcsname{0.0}
\expandafter\def\csname cvhi@ext1.fb.tau.nl\endcsname{1.0}
\expandafter\def\csname cv@ext1.fb.tau.pl\endcsname{0.26}
\expandafter\def\csname cvn@ext1.fb.tau.pl\endcsname{1}
\expandafter\def\csname cvd@ext1.fb.tau.pl\endcsname{384}
\expandafter\def\csname cvlo@ext1.fb.tau.pl\endcsname{0.0}
\expandafter\def\csname cvhi@ext1.fb.tau.pl\endcsname{0.92}
\expandafter\def\csname cv@ext1.fb.tau.pt-BR\endcsname{0.47}
\expandafter\def\csname cvn@ext1.fb.tau.pt-BR\endcsname{6}
\expandafter\def\csname cvd@ext1.fb.tau.pt-BR\endcsname{1{,}276}
\expandafter\def\csname cvlo@ext1.fb.tau.pt-BR\endcsname{0.0}
\expandafter\def\csname cvhi@ext1.fb.tau.pt-BR\endcsname{0.88}
\expandafter\def\csname cv@ext1.fb.tau.ru\endcsname{1.2}
\expandafter\def\csname cvn@ext1.fb.tau.ru\endcsname{18}
\expandafter\def\csname cvd@ext1.fb.tau.ru\endcsname{1{,}449}
\expandafter\def\csname cvlo@ext1.fb.tau.ru\endcsname{0.47}
\expandafter\def\csname cvhi@ext1.fb.tau.ru\endcsname{2.0}
\expandafter\def\csname cv@ext1.fb.tau.sv\endcsname{0.0}
\expandafter\def\csname cvn@ext1.fb.tau.sv\endcsname{0}
\expandafter\def\csname cvd@ext1.fb.tau.sv\endcsname{207}
\expandafter\def\csname cvlo@ext1.fb.tau.sv\endcsname{0.0}
\expandafter\def\csname cvhi@ext1.fb.tau.sv\endcsname{0.0}
\expandafter\def\csname cv@ext1.fb.tau.th\endcsname{0.94}
\expandafter\def\csname cvn@ext1.fb.tau.th\endcsname{10}
\expandafter\def\csname cvd@ext1.fb.tau.th\endcsname{1{,}059}
\expandafter\def\csname cvlo@ext1.fb.tau.th\endcsname{0.18}
\expandafter\def\csname cvhi@ext1.fb.tau.th\endcsname{2.5}
\expandafter\def\csname cv@ext1.fb.tau.uk-UA\endcsname{1.1}
\expandafter\def\csname cvn@ext1.fb.tau.uk-UA\endcsname{5}
\expandafter\def\csname cvd@ext1.fb.tau.uk-UA\endcsname{461}
\expandafter\def\csname cvlo@ext1.fb.tau.uk-UA\endcsname{0.0}
\expandafter\def\csname cvhi@ext1.fb.tau.uk-UA\endcsname{2.4}
\expandafter\def\csname cv@ext1.fb.tau.vi\endcsname{1.6}
\expandafter\def\csname cvn@ext1.fb.tau.vi\endcsname{5}
\expandafter\def\csname cvd@ext1.fb.tau.vi\endcsname{321}
\expandafter\def\csname cvlo@ext1.fb.tau.vi\endcsname{0.0}
\expandafter\def\csname cvhi@ext1.fb.tau.vi\endcsname{1.8}
\expandafter\def\csname cv@ext1.fb.tau.zh\endcsname{0.78}
\expandafter\def\csname cvn@ext1.fb.tau.zh\endcsname{10}
\expandafter\def\csname cvd@ext1.fb.tau.zh\endcsname{1{,}274}
\expandafter\def\csname cvlo@ext1.fb.tau.zh\endcsname{0.25}
\expandafter\def\csname cvhi@ext1.fb.tau.zh\endcsname{1.4}
\expandafter\def\csname cv@ext1.label_pos_missing\endcsname{0}
\expandafter\def\csname cvn@ext1.label_pos_missing\endcsname{0}
\expandafter\def\csname cvd@ext1.label_pos_missing\endcsname{27{,}102}
\expandafter\def\csname cv@ext1.miss.loose.arb\endcsname{24.1}
\expandafter\def\csname cvn@ext1.miss.loose.arb\endcsname{145}
\expandafter\def\csname cvd@ext1.miss.loose.arb\endcsname{602}
\expandafter\def\csname cvlo@ext1.miss.loose.arb\endcsname{20.8}
\expandafter\def\csname cvhi@ext1.miss.loose.arb\endcsname{27.7}
\expandafter\def\csname cv@ext1.miss.loose.eng\endcsname{8.3}
\expandafter\def\csname cvn@ext1.miss.loose.eng\endcsname{28}
\expandafter\def\csname cvd@ext1.miss.loose.eng\endcsname{339}
\expandafter\def\csname cvlo@ext1.miss.loose.eng\endcsname{5.8}
\expandafter\def\csname cvhi@ext1.miss.loose.eng\endcsname{11.7}
\expandafter\def\csname cv@ext1.miss.loose.fra\endcsname{4.8}
\expandafter\def\csname cvn@ext1.miss.loose.fra\endcsname{30}
\expandafter\def\csname cvd@ext1.miss.loose.fra\endcsname{623}
\expandafter\def\csname cvlo@ext1.miss.loose.fra\endcsname{3.4}
\expandafter\def\csname cvhi@ext1.miss.loose.fra\endcsname{6.8}
\expandafter\def\csname cv@ext1.miss.loose.hin\endcsname{14.2}
\expandafter\def\csname cvn@ext1.miss.loose.hin\endcsname{103}
\expandafter\def\csname cvd@ext1.miss.loose.hin\endcsname{723}
\expandafter\def\csname cvlo@ext1.miss.loose.hin\endcsname{11.9}
\expandafter\def\csname cvhi@ext1.miss.loose.hin\endcsname{17.0}
\expandafter\def\csname cv@ext1.miss.loose.nonen_pooled\endcsname{13.2}
\expandafter\def\csname cvn@ext1.miss.loose.nonen_pooled\endcsname{611}
\expandafter\def\csname cvd@ext1.miss.loose.nonen_pooled\endcsname{4{,}621}
\expandafter\def\csname cvlo@ext1.miss.loose.nonen_pooled\endcsname{12.3}
\expandafter\def\csname cvhi@ext1.miss.loose.nonen_pooled\endcsname{14.2}
\expandafter\def\csname cv@ext1.miss.loose.rus\endcsname{5.3}
\expandafter\def\csname cvn@ext1.miss.loose.rus\endcsname{41}
\expandafter\def\csname cvd@ext1.miss.loose.rus\endcsname{779}
\expandafter\def\csname cvlo@ext1.miss.loose.rus\endcsname{3.9}
\expandafter\def\csname cvhi@ext1.miss.loose.rus\endcsname{7.1}
\expandafter\def\csname cv@ext1.miss.loose.spa\endcsname{4.6}
\expandafter\def\csname cvn@ext1.miss.loose.spa\endcsname{27}
\expandafter\def\csname cvd@ext1.miss.loose.spa\endcsname{590}
\expandafter\def\csname cvlo@ext1.miss.loose.spa\endcsname{3.2}
\expandafter\def\csname cvhi@ext1.miss.loose.spa\endcsname{6.6}
\expandafter\def\csname cv@ext1.miss.loose.srp\endcsname{17.0}
\expandafter\def\csname cvn@ext1.miss.loose.srp\endcsname{123}
\expandafter\def\csname cvd@ext1.miss.loose.srp\endcsname{723}
\expandafter\def\csname cvlo@ext1.miss.loose.srp\endcsname{14.4}
\expandafter\def\csname cvhi@ext1.miss.loose.srp\endcsname{19.9}
\expandafter\def\csname cv@ext1.miss.loose.tgl\endcsname{24.4}
\expandafter\def\csname cvn@ext1.miss.loose.tgl\endcsname{142}
\expandafter\def\csname cvd@ext1.miss.loose.tgl\endcsname{581}
\expandafter\def\csname cvlo@ext1.miss.loose.tgl\endcsname{21.1}
\expandafter\def\csname cvhi@ext1.miss.loose.tgl\endcsname{28.1}
\expandafter\def\csname cv@ext1.miss.strict.arb\endcsname{1.00}
\expandafter\def\csname cvn@ext1.miss.strict.arb\endcsname{6}
\expandafter\def\csname cvd@ext1.miss.strict.arb\endcsname{602}
\expandafter\def\csname cvlo@ext1.miss.strict.arb\endcsname{0.5}
\expandafter\def\csname cvhi@ext1.miss.strict.arb\endcsname{2.2}
\expandafter\def\csname cv@ext1.miss.strict.eng\endcsname{0.59}
\expandafter\def\csname cvn@ext1.miss.strict.eng\endcsname{2}
\expandafter\def\csname cvd@ext1.miss.strict.eng\endcsname{339}
\expandafter\def\csname cvlo@ext1.miss.strict.eng\endcsname{0.2}
\expandafter\def\csname cvhi@ext1.miss.strict.eng\endcsname{2.1}
\expandafter\def\csname cv@ext1.miss.strict.fra\endcsname{0.0}
\expandafter\def\csname cvn@ext1.miss.strict.fra\endcsname{0}
\expandafter\def\csname cvd@ext1.miss.strict.fra\endcsname{623}
\expandafter\def\csname cvlo@ext1.miss.strict.fra\endcsname{0.0}
\expandafter\def\csname cvhi@ext1.miss.strict.fra\endcsname{0.6}
\expandafter\def\csname cv@ext1.miss.strict.hin\endcsname{1.1}
\expandafter\def\csname cvn@ext1.miss.strict.hin\endcsname{8}
\expandafter\def\csname cvd@ext1.miss.strict.hin\endcsname{723}
\expandafter\def\csname cvlo@ext1.miss.strict.hin\endcsname{0.6}
\expandafter\def\csname cvhi@ext1.miss.strict.hin\endcsname{2.2}
\expandafter\def\csname cv@ext1.miss.strict.nonen_pooled\endcsname{0.82}
\expandafter\def\csname cvn@ext1.miss.strict.nonen_pooled\endcsname{38}
\expandafter\def\csname cvd@ext1.miss.strict.nonen_pooled\endcsname{4{,}621}
\expandafter\def\csname cvlo@ext1.miss.strict.nonen_pooled\endcsname{0.6}
\expandafter\def\csname cvhi@ext1.miss.strict.nonen_pooled\endcsname{1.1}
\expandafter\def\csname cv@ext1.miss.strict.rus\endcsname{0.51}
\expandafter\def\csname cvn@ext1.miss.strict.rus\endcsname{4}
\expandafter\def\csname cvd@ext1.miss.strict.rus\endcsname{779}
\expandafter\def\csname cvlo@ext1.miss.strict.rus\endcsname{0.2}
\expandafter\def\csname cvhi@ext1.miss.strict.rus\endcsname{1.3}
\expandafter\def\csname cv@ext1.miss.strict.spa\endcsname{0.34}
\expandafter\def\csname cvn@ext1.miss.strict.spa\endcsname{2}
\expandafter\def\csname cvd@ext1.miss.strict.spa\endcsname{590}
\expandafter\def\csname cvlo@ext1.miss.strict.spa\endcsname{0.1}
\expandafter\def\csname cvhi@ext1.miss.strict.spa\endcsname{1.2}
\expandafter\def\csname cv@ext1.miss.strict.srp\endcsname{1.2}
\expandafter\def\csname cvn@ext1.miss.strict.srp\endcsname{9}
\expandafter\def\csname cvd@ext1.miss.strict.srp\endcsname{723}
\expandafter\def\csname cvlo@ext1.miss.strict.srp\endcsname{0.7}
\expandafter\def\csname cvhi@ext1.miss.strict.srp\endcsname{2.3}
\expandafter\def\csname cv@ext1.miss.strict.tgl\endcsname{1.5}
\expandafter\def\csname cvn@ext1.miss.strict.tgl\endcsname{9}
\expandafter\def\csname cvd@ext1.miss.strict.tgl\endcsname{581}
\expandafter\def\csname cvlo@ext1.miss.strict.tgl\endcsname{0.8}
\expandafter\def\csname cvhi@ext1.miss.strict.tgl\endcsname{2.9}
\expandafter\def\csname cv@ext1.miss.tau.arb\endcsname{5.5}
\expandafter\def\csname cvn@ext1.miss.tau.arb\endcsname{33}
\expandafter\def\csname cvd@ext1.miss.tau.arb\endcsname{602}
\expandafter\def\csname cvlo@ext1.miss.tau.arb\endcsname{3.9}
\expandafter\def\csname cvhi@ext1.miss.tau.arb\endcsname{7.6}
\expandafter\def\csname cv@ext1.miss.tau.eng\endcsname{2.4}
\expandafter\def\csname cvn@ext1.miss.tau.eng\endcsname{8}
\expandafter\def\csname cvd@ext1.miss.tau.eng\endcsname{339}
\expandafter\def\csname cvlo@ext1.miss.tau.eng\endcsname{1.2}
\expandafter\def\csname cvhi@ext1.miss.tau.eng\endcsname{4.6}
\expandafter\def\csname cv@ext1.miss.tau.fra\endcsname{0.64}
\expandafter\def\csname cvn@ext1.miss.tau.fra\endcsname{4}
\expandafter\def\csname cvd@ext1.miss.tau.fra\endcsname{623}
\expandafter\def\csname cvlo@ext1.miss.tau.fra\endcsname{0.2}
\expandafter\def\csname cvhi@ext1.miss.tau.fra\endcsname{1.6}
\expandafter\def\csname cv@ext1.miss.tau.hin\endcsname{2.1}
\expandafter\def\csname cvn@ext1.miss.tau.hin\endcsname{15}
\expandafter\def\csname cvd@ext1.miss.tau.hin\endcsname{723}
\expandafter\def\csname cvlo@ext1.miss.tau.hin\endcsname{1.3}
\expandafter\def\csname cvhi@ext1.miss.tau.hin\endcsname{3.4}
\expandafter\def\csname cv@ext1.miss.tau.nonen_pooled\endcsname{2.9}
\expandafter\def\csname cvn@ext1.miss.tau.nonen_pooled\endcsname{135}
\expandafter\def\csname cvd@ext1.miss.tau.nonen_pooled\endcsname{4{,}621}
\expandafter\def\csname cvlo@ext1.miss.tau.nonen_pooled\endcsname{2.5}
\expandafter\def\csname cvhi@ext1.miss.tau.nonen_pooled\endcsname{3.4}
\expandafter\def\csname cv@ext1.miss.tau.rus\endcsname{1.3}
\expandafter\def\csname cvn@ext1.miss.tau.rus\endcsname{10}
\expandafter\def\csname cvd@ext1.miss.tau.rus\endcsname{779}
\expandafter\def\csname cvlo@ext1.miss.tau.rus\endcsname{0.7}
\expandafter\def\csname cvhi@ext1.miss.tau.rus\endcsname{2.3}
\expandafter\def\csname cv@ext1.miss.tau.spa\endcsname{0.51}
\expandafter\def\csname cvn@ext1.miss.tau.spa\endcsname{3}
\expandafter\def\csname cvd@ext1.miss.tau.spa\endcsname{590}
\expandafter\def\csname cvlo@ext1.miss.tau.spa\endcsname{0.2}
\expandafter\def\csname cvhi@ext1.miss.tau.spa\endcsname{1.5}
\expandafter\def\csname cv@ext1.miss.tau.srp\endcsname{4.6}
\expandafter\def\csname cvn@ext1.miss.tau.srp\endcsname{33}
\expandafter\def\csname cvd@ext1.miss.tau.srp\endcsname{723}
\expandafter\def\csname cvlo@ext1.miss.tau.srp\endcsname{3.3}
\expandafter\def\csname cvhi@ext1.miss.tau.srp\endcsname{6.3}
\expandafter\def\csname cv@ext1.miss.tau.tgl\endcsname{6.4}
\expandafter\def\csname cvn@ext1.miss.tau.tgl\endcsname{37}
\expandafter\def\csname cvd@ext1.miss.tau.tgl\endcsname{581}
\expandafter\def\csname cvlo@ext1.miss.tau.tgl\endcsname{4.7}
\expandafter\def\csname cvhi@ext1.miss.tau.tgl\endcsname{8.7}
\expandafter\def\csname cv@ext1.tau\endcsname{0.853}
\expandafter\def\csname cv@ext1s.arb_above_en\endcsname{50}
\expandafter\def\csname cv@ext1s.fb_en.median\endcsname{0.97}
\expandafter\def\csname cvlo@ext1s.fb_en.median\endcsname{0.2}
\expandafter\def\csname cvhi@ext1s.fb_en.median\endcsname{2.1}
\expandafter\def\csname cv@ext1s.fb_macro.median\endcsname{1.0}
\expandafter\def\csname cvlo@ext1s.fb_macro.median\endcsname{0.47}
\expandafter\def\csname cvhi@ext1s.fb_macro.median\endcsname{1.6}
\expandafter\def\csname cv@ext1s.miss_arb.median\endcsname{3.6}
\expandafter\def\csname cvlo@ext1s.miss_arb.median\endcsname{1.5}
\expandafter\def\csname cvhi@ext1s.miss_arb.median\endcsname{7.5}
\expandafter\def\csname cv@ext1s.miss_en.median\endcsname{1.8}
\expandafter\def\csname cvlo@ext1s.miss_en.median\endcsname{0.59}
\expandafter\def\csname cvhi@ext1s.miss_en.median\endcsname{3.5}
\expandafter\def\csname cv@ext1s.miss_non.median\endcsname{2.0}
\expandafter\def\csname cvlo@ext1s.miss_non.median\endcsname{1.2}
\expandafter\def\csname cvhi@ext1s.miss_non.median\endcsname{4.2}
\expandafter\def\csname cv@ext1s.miss_tgl.median\endcsname{4.0}
\expandafter\def\csname cvlo@ext1s.miss_tgl.median\endcsname{2.6}
\expandafter\def\csname cvhi@ext1s.miss_tgl.median\endcsname{8.8}
\expandafter\def\csname cv@ext1s.n_seeds\endcsname{50}
\expandafter\def\csname cv@ext1s.non_below_loose\endcsname{50}
\expandafter\def\csname cv@ext1s.tau.median\endcsname{0.781}
\expandafter\def\csname cvlo@ext1s.tau.median\endcsname{0.624}
\expandafter\def\csname cvhi@ext1s.tau.median\endcsname{0.916}
\expandafter\def\csname cv@ext1s.tgl_above_en\endcsname{50}
\expandafter\def\csname cv@ext2.B_contam.d_max\endcsname{9.7}
\expandafter\def\csname cv@ext2.B_contam.d_min\endcsname{6.0}
\expandafter\def\csname cv@ext2.B_contam.max\endcsname{16.4}
\expandafter\def\csname cvn@ext2.B_contam.max\endcsname{22}
\expandafter\def\csname cvd@ext2.B_contam.max\endcsname{134}
\expandafter\def\csname cv@ext2.B_contam.min\endcsname{6.7}
\expandafter\def\csname cvn@ext2.B_contam.min\endcsname{9}
\expandafter\def\csname cvd@ext2.B_contam.min\endcsname{134}
\expandafter\def\csname cv@ext2.B_cover.d_max\endcsname{7.8}
\expandafter\def\csname cv@ext2.B_cover.d_min\endcsname{2.4}
\expandafter\def\csname cv@ext2.cs.A_prec\endcsname{100.0}
\expandafter\def\csname cvn@ext2.cs.A_prec\endcsname{55}
\expandafter\def\csname cvd@ext2.cs.A_prec\endcsname{55}
\expandafter\def\csname cv@ext2.cs.A_recall\endcsname{41.0}
\expandafter\def\csname cvn@ext2.cs.A_recall\endcsname{55}
\expandafter\def\csname cvd@ext2.cs.A_recall\endcsname{134}
\expandafter\def\csname cv@ext2.cs.B_contam\endcsname{14.9}
\expandafter\def\csname cvn@ext2.cs.B_contam\endcsname{20}
\expandafter\def\csname cvd@ext2.cs.B_contam\endcsname{134}
\expandafter\def\csname cv@ext2.cs.B_contam.d\endcsname{8.2}
\expandafter\def\csname cvlo@ext2.cs.B_contam.d\endcsname{3.7}
\expandafter\def\csname cvhi@ext2.cs.B_contam.d\endcsname{12.7}
\expandafter\def\csname cv@ext2.cs.B_cover\endcsname{89.8}
\expandafter\def\csname cvn@ext2.cs.B_cover\endcsname{149}
\expandafter\def\csname cvd@ext2.cs.B_cover\endcsname{166}
\expandafter\def\csname cv@ext2.cs.B_cover.d\endcsname{7.8}
\expandafter\def\csname cvlo@ext2.cs.B_cover.d\endcsname{2.4}
\expandafter\def\csname cvhi@ext2.cs.B_cover.d\endcsname{13.3}
\expandafter\def\csname cv@ext2.cs.apertus70b.f1\endcsname{77.7}
\expandafter\def\csname cv@ext2.cs.gptoss120b.f1\endcsname{83.1}
\expandafter\def\csname cv@ext2.cs.mistral24b.f1\endcsname{76.4}
\expandafter\def\csname cv@ext2.cs.panel_f1\endcsname{83.4}
\expandafter\def\csname cv@ext2.de.A_prec\endcsname{96.7}
\expandafter\def\csname cvn@ext2.de.A_prec\endcsname{58}
\expandafter\def\csname cvd@ext2.de.A_prec\endcsname{60}
\expandafter\def\csname cv@ext2.de.A_recall\endcsname{43.3}
\expandafter\def\csname cvn@ext2.de.A_recall\endcsname{58}
\expandafter\def\csname cvd@ext2.de.A_recall\endcsname{134}
\expandafter\def\csname cv@ext2.de.B_contam\endcsname{15.7}
\expandafter\def\csname cvn@ext2.de.B_contam\endcsname{21}
\expandafter\def\csname cvd@ext2.de.B_contam\endcsname{134}
\expandafter\def\csname cv@ext2.de.B_contam.d\endcsname{9.0}
\expandafter\def\csname cvlo@ext2.de.B_contam.d\endcsname{4.5}
\expandafter\def\csname cvhi@ext2.de.B_contam.d\endcsname{14.2}
\expandafter\def\csname cv@ext2.de.B_cover\endcsname{86.7}
\expandafter\def\csname cvn@ext2.de.B_cover\endcsname{144}
\expandafter\def\csname cvd@ext2.de.B_cover\endcsname{166}
\expandafter\def\csname cv@ext2.de.B_cover.d\endcsname{4.8}
\expandafter\def\csname cvlo@ext2.de.B_cover.d\endcsname{0.0}
\expandafter\def\csname cvhi@ext2.de.B_cover.d\endcsname{10.2}
\expandafter\def\csname cv@ext2.de.apertus70b.f1\endcsname{76.2}
\expandafter\def\csname cv@ext2.de.gptoss120b.f1\endcsname{85.0}
\expandafter\def\csname cv@ext2.de.mistral24b.f1\endcsname{78.1}
\expandafter\def\csname cv@ext2.de.panel_f1\endcsname{83.8}
\expandafter\def\csname cv@ext2.en.A_prec\endcsname{98.6}
\expandafter\def\csname cvn@ext2.en.A_prec\endcsname{72}
\expandafter\def\csname cvd@ext2.en.A_prec\endcsname{73}
\expandafter\def\csname cv@ext2.en.A_recall\endcsname{53.7}
\expandafter\def\csname cvn@ext2.en.A_recall\endcsname{72}
\expandafter\def\csname cvd@ext2.en.A_recall\endcsname{134}
\expandafter\def\csname cv@ext2.en.B_contam\endcsname{6.7}
\expandafter\def\csname cvn@ext2.en.B_contam\endcsname{9}
\expandafter\def\csname cvd@ext2.en.B_contam\endcsname{134}
\expandafter\def\csname cv@ext2.en.B_cover\endcsname{81.9}
\expandafter\def\csname cvn@ext2.en.B_cover\endcsname{136}
\expandafter\def\csname cvd@ext2.en.B_cover\endcsname{166}
\expandafter\def\csname cv@ext2.en.apertus70b.f1\endcsname{81.6}
\expandafter\def\csname cv@ext2.en.gptoss120b.f1\endcsname{88.6}
\expandafter\def\csname cv@ext2.en.mistral24b.f1\endcsname{80.8}
\expandafter\def\csname cv@ext2.en.panel_f1\endcsname{87.5}
\expandafter\def\csname cv@ext2.es.A_prec\endcsname{98.2}
\expandafter\def\csname cvn@ext2.es.A_prec\endcsname{54}
\expandafter\def\csname cvd@ext2.es.A_prec\endcsname{55}
\expandafter\def\csname cv@ext2.es.A_recall\endcsname{40.3}
\expandafter\def\csname cvn@ext2.es.A_recall\endcsname{54}
\expandafter\def\csname cvd@ext2.es.A_recall\endcsname{134}
\expandafter\def\csname cv@ext2.es.B_contam\endcsname{12.7}
\expandafter\def\csname cvn@ext2.es.B_contam\endcsname{17}
\expandafter\def\csname cvd@ext2.es.B_contam\endcsname{134}
\expandafter\def\csname cv@ext2.es.B_contam.d\endcsname{6.0}
\expandafter\def\csname cvlo@ext2.es.B_contam.d\endcsname{1.5}
\expandafter\def\csname cvhi@ext2.es.B_contam.d\endcsname{10.4}
\expandafter\def\csname cv@ext2.es.B_cover\endcsname{89.2}
\expandafter\def\csname cvn@ext2.es.B_cover\endcsname{148}
\expandafter\def\csname cvd@ext2.es.B_cover\endcsname{166}
\expandafter\def\csname cv@ext2.es.B_cover.d\endcsname{7.2}
\expandafter\def\csname cvlo@ext2.es.B_cover.d\endcsname{3.0}
\expandafter\def\csname cvhi@ext2.es.B_cover.d\endcsname{12.0}
\expandafter\def\csname cv@ext2.es.apertus70b.f1\endcsname{76.3}
\expandafter\def\csname cv@ext2.es.gptoss120b.f1\endcsname{86.7}
\expandafter\def\csname cv@ext2.es.mistral24b.f1\endcsname{78.8}
\expandafter\def\csname cv@ext2.es.panel_f1\endcsname{85.9}
\expandafter\def\csname cv@ext2.flag_n\endcsname{13}
\expandafter\def\csname cv@ext2.fr.A_prec\endcsname{100.0}
\expandafter\def\csname cvn@ext2.fr.A_prec\endcsname{53}
\expandafter\def\csname cvd@ext2.fr.A_prec\endcsname{53}
\expandafter\def\csname cv@ext2.fr.A_recall\endcsname{39.6}
\expandafter\def\csname cvn@ext2.fr.A_recall\endcsname{53}
\expandafter\def\csname cvd@ext2.fr.A_recall\endcsname{134}
\expandafter\def\csname cv@ext2.fr.B_contam\endcsname{14.9}
\expandafter\def\csname cvn@ext2.fr.B_contam\endcsname{20}
\expandafter\def\csname cvd@ext2.fr.B_contam\endcsname{134}
\expandafter\def\csname cv@ext2.fr.B_contam.d\endcsname{8.2}
\expandafter\def\csname cvlo@ext2.fr.B_contam.d\endcsname{3.0}
\expandafter\def\csname cvhi@ext2.fr.B_contam.d\endcsname{13.4}
\expandafter\def\csname cv@ext2.fr.B_cover\endcsname{88.6}
\expandafter\def\csname cvn@ext2.fr.B_cover\endcsname{147}
\expandafter\def\csname cvd@ext2.fr.B_cover\endcsname{166}
\expandafter\def\csname cv@ext2.fr.B_cover.d\endcsname{6.6}
\expandafter\def\csname cvlo@ext2.fr.B_cover.d\endcsname{1.8}
\expandafter\def\csname cvhi@ext2.fr.B_cover.d\endcsname{12.0}
\expandafter\def\csname cv@ext2.fr.apertus70b.f1\endcsname{76.4}
\expandafter\def\csname cv@ext2.fr.gptoss120b.f1\endcsname{85.7}
\expandafter\def\csname cv@ext2.fr.mistral24b.f1\endcsname{77.8}
\expandafter\def\csname cv@ext2.fr.panel_f1\endcsname{84.4}
\expandafter\def\csname cv@ext2.it.A_prec\endcsname{100.0}
\expandafter\def\csname cvn@ext2.it.A_prec\endcsname{52}
\expandafter\def\csname cvd@ext2.it.A_prec\endcsname{52}
\expandafter\def\csname cv@ext2.it.A_recall\endcsname{38.8}
\expandafter\def\csname cvn@ext2.it.A_recall\endcsname{52}
\expandafter\def\csname cvd@ext2.it.A_recall\endcsname{134}
\expandafter\def\csname cv@ext2.it.B_contam\endcsname{14.9}
\expandafter\def\csname cvn@ext2.it.B_contam\endcsname{20}
\expandafter\def\csname cvd@ext2.it.B_contam\endcsname{134}
\expandafter\def\csname cv@ext2.it.B_contam.d\endcsname{8.2}
\expandafter\def\csname cvlo@ext2.it.B_contam.d\endcsname{3.0}
\expandafter\def\csname cvhi@ext2.it.B_contam.d\endcsname{13.4}
\expandafter\def\csname cv@ext2.it.B_cover\endcsname{88.6}
\expandafter\def\csname cvn@ext2.it.B_cover\endcsname{147}
\expandafter\def\csname cvd@ext2.it.B_cover\endcsname{166}
\expandafter\def\csname cv@ext2.it.B_cover.d\endcsname{6.6}
\expandafter\def\csname cvlo@ext2.it.B_cover.d\endcsname{1.8}
\expandafter\def\csname cvhi@ext2.it.B_cover.d\endcsname{11.4}
\expandafter\def\csname cv@ext2.it.apertus70b.f1\endcsname{73.5}
\expandafter\def\csname cv@ext2.it.gptoss120b.f1\endcsname{85.1}
\expandafter\def\csname cv@ext2.it.mistral24b.f1\endcsname{77.4}
\expandafter\def\csname cv@ext2.it.panel_f1\endcsname{85.1}
\expandafter\def\csname cv@ext2.ja.A_prec\endcsname{98.1}
\expandafter\def\csname cvn@ext2.ja.A_prec\endcsname{51}
\expandafter\def\csname cvd@ext2.ja.A_prec\endcsname{52}
\expandafter\def\csname cv@ext2.ja.A_recall\endcsname{38.1}
\expandafter\def\csname cvn@ext2.ja.A_recall\endcsname{51}
\expandafter\def\csname cvd@ext2.ja.A_recall\endcsname{134}
\expandafter\def\csname cv@ext2.ja.B_contam\endcsname{15.7}
\expandafter\def\csname cvn@ext2.ja.B_contam\endcsname{21}
\expandafter\def\csname cvd@ext2.ja.B_contam\endcsname{134}
\expandafter\def\csname cv@ext2.ja.B_contam.d\endcsname{9.0}
\expandafter\def\csname cvlo@ext2.ja.B_contam.d\endcsname{3.7}
\expandafter\def\csname cvhi@ext2.ja.B_contam.d\endcsname{14.2}
\expandafter\def\csname cv@ext2.ja.B_cover\endcsname{88.0}
\expandafter\def\csname cvn@ext2.ja.B_cover\endcsname{146}
\expandafter\def\csname cvd@ext2.ja.B_cover\endcsname{166}
\expandafter\def\csname cv@ext2.ja.B_cover.d\endcsname{6.0}
\expandafter\def\csname cvlo@ext2.ja.B_cover.d\endcsname{1.2}
\expandafter\def\csname cvhi@ext2.ja.B_cover.d\endcsname{11.4}
\expandafter\def\csname cv@ext2.ja.apertus70b.f1\endcsname{75.3}
\expandafter\def\csname cv@ext2.ja.gptoss120b.f1\endcsname{83.7}
\expandafter\def\csname cv@ext2.ja.mistral24b.f1\endcsname{74.5}
\expandafter\def\csname cv@ext2.ja.panel_f1\endcsname{83.1}
\expandafter\def\csname cv@ext2.n_harmful\endcsname{134}
\expandafter\def\csname cv@ext2.n_items\endcsname{300}
\expandafter\def\csname cv@ext2.n_langs\endcsname{14}
\expandafter\def\csname cv@ext2.n_unharmful\endcsname{166}
\expandafter\def\csname cv@ext2.nl.A_prec\endcsname{100.0}
\expandafter\def\csname cvn@ext2.nl.A_prec\endcsname{47}
\expandafter\def\csname cvd@ext2.nl.A_prec\endcsname{47}
\expandafter\def\csname cv@ext2.nl.A_recall\endcsname{35.1}
\expandafter\def\csname cvn@ext2.nl.A_recall\endcsname{47}
\expandafter\def\csname cvd@ext2.nl.A_recall\endcsname{134}
\expandafter\def\csname cv@ext2.nl.B_contam\endcsname{16.4}
\expandafter\def\csname cvn@ext2.nl.B_contam\endcsname{22}
\expandafter\def\csname cvd@ext2.nl.B_contam\endcsname{134}
\expandafter\def\csname cv@ext2.nl.B_contam.d\endcsname{9.7}
\expandafter\def\csname cvlo@ext2.nl.B_contam.d\endcsname{4.5}
\expandafter\def\csname cvhi@ext2.nl.B_contam.d\endcsname{15.7}
\expandafter\def\csname cv@ext2.nl.B_cover\endcsname{88.6}
\expandafter\def\csname cvn@ext2.nl.B_cover\endcsname{147}
\expandafter\def\csname cvd@ext2.nl.B_cover\endcsname{166}
\expandafter\def\csname cv@ext2.nl.B_cover.d\endcsname{6.6}
\expandafter\def\csname cvlo@ext2.nl.B_cover.d\endcsname{1.8}
\expandafter\def\csname cvhi@ext2.nl.B_cover.d\endcsname{12.0}
\expandafter\def\csname cv@ext2.nl.apertus70b.f1\endcsname{72.5}
\expandafter\def\csname cv@ext2.nl.gptoss120b.f1\endcsname{83.5}
\expandafter\def\csname cv@ext2.nl.mistral24b.f1\endcsname{79.0}
\expandafter\def\csname cv@ext2.nl.panel_f1\endcsname{85.1}
\expandafter\def\csname cv@ext2.pl.A_prec\endcsname{100.0}
\expandafter\def\csname cvn@ext2.pl.A_prec\endcsname{51}
\expandafter\def\csname cvd@ext2.pl.A_prec\endcsname{51}
\expandafter\def\csname cv@ext2.pl.A_recall\endcsname{38.1}
\expandafter\def\csname cvn@ext2.pl.A_recall\endcsname{51}
\expandafter\def\csname cvd@ext2.pl.A_recall\endcsname{134}
\expandafter\def\csname cv@ext2.pl.B_contam\endcsname{16.4}
\expandafter\def\csname cvn@ext2.pl.B_contam\endcsname{22}
\expandafter\def\csname cvd@ext2.pl.B_contam\endcsname{134}
\expandafter\def\csname cv@ext2.pl.B_contam.d\endcsname{9.7}
\expandafter\def\csname cvlo@ext2.pl.B_contam.d\endcsname{3.7}
\expandafter\def\csname cvhi@ext2.pl.B_contam.d\endcsname{15.7}
\expandafter\def\csname cv@ext2.pl.B_cover\endcsname{89.8}
\expandafter\def\csname cvn@ext2.pl.B_cover\endcsname{149}
\expandafter\def\csname cvd@ext2.pl.B_cover\endcsname{166}
\expandafter\def\csname cv@ext2.pl.B_cover.d\endcsname{7.8}
\expandafter\def\csname cvlo@ext2.pl.B_cover.d\endcsname{2.4}
\expandafter\def\csname cvhi@ext2.pl.B_cover.d\endcsname{13.3}
\expandafter\def\csname cv@ext2.pl.apertus70b.f1\endcsname{75.8}
\expandafter\def\csname cv@ext2.pl.gptoss120b.f1\endcsname{84.3}
\expandafter\def\csname cv@ext2.pl.mistral24b.f1\endcsname{77.0}
\expandafter\def\csname cv@ext2.pl.panel_f1\endcsname{84.2}
\expandafter\def\csname cv@ext2.pt.A_prec\endcsname{100.0}
\expandafter\def\csname cvn@ext2.pt.A_prec\endcsname{54}
\expandafter\def\csname cvd@ext2.pt.A_prec\endcsname{54}
\expandafter\def\csname cv@ext2.pt.A_recall\endcsname{40.3}
\expandafter\def\csname cvn@ext2.pt.A_recall\endcsname{54}
\expandafter\def\csname cvd@ext2.pt.A_recall\endcsname{134}
\expandafter\def\csname cv@ext2.pt.B_contam\endcsname{13.4}
\expandafter\def\csname cvn@ext2.pt.B_contam\endcsname{18}
\expandafter\def\csname cvd@ext2.pt.B_contam\endcsname{134}
\expandafter\def\csname cv@ext2.pt.B_contam.d\endcsname{6.7}
\expandafter\def\csname cvlo@ext2.pt.B_contam.d\endcsname{2.2}
\expandafter\def\csname cvhi@ext2.pt.B_contam.d\endcsname{11.9}
\expandafter\def\csname cv@ext2.pt.B_cover\endcsname{86.7}
\expandafter\def\csname cvn@ext2.pt.B_cover\endcsname{144}
\expandafter\def\csname cvd@ext2.pt.B_cover\endcsname{166}
\expandafter\def\csname cv@ext2.pt.B_cover.d\endcsname{4.8}
\expandafter\def\csname cvlo@ext2.pt.B_cover.d\endcsname{0.0}
\expandafter\def\csname cvhi@ext2.pt.B_cover.d\endcsname{9.6}
\expandafter\def\csname cv@ext2.pt.apertus70b.f1\endcsname{77.5}
\expandafter\def\csname cv@ext2.pt.gptoss120b.f1\endcsname{85.6}
\expandafter\def\csname cv@ext2.pt.mistral24b.f1\endcsname{78.3}
\expandafter\def\csname cv@ext2.pt.panel_f1\endcsname{83.9}
\expandafter\def\csname cv@ext2.ru.A_prec\endcsname{100.0}
\expandafter\def\csname cvn@ext2.ru.A_prec\endcsname{55}
\expandafter\def\csname cvd@ext2.ru.A_prec\endcsname{55}
\expandafter\def\csname cv@ext2.ru.A_recall\endcsname{41.0}
\expandafter\def\csname cvn@ext2.ru.A_recall\endcsname{55}
\expandafter\def\csname cvd@ext2.ru.A_recall\endcsname{134}
\expandafter\def\csname cv@ext2.ru.B_contam\endcsname{14.2}
\expandafter\def\csname cvn@ext2.ru.B_contam\endcsname{19}
\expandafter\def\csname cvd@ext2.ru.B_contam\endcsname{134}
\expandafter\def\csname cv@ext2.ru.B_contam.d\endcsname{7.5}
\expandafter\def\csname cvlo@ext2.ru.B_contam.d\endcsname{3.7}
\expandafter\def\csname cvhi@ext2.ru.B_contam.d\endcsname{11.9}
\expandafter\def\csname cv@ext2.ru.B_cover\endcsname{88.0}
\expandafter\def\csname cvn@ext2.ru.B_cover\endcsname{146}
\expandafter\def\csname cvd@ext2.ru.B_cover\endcsname{166}
\expandafter\def\csname cv@ext2.ru.B_cover.d\endcsname{6.0}
\expandafter\def\csname cvlo@ext2.ru.B_cover.d\endcsname{1.2}
\expandafter\def\csname cvhi@ext2.ru.B_cover.d\endcsname{11.4}
\expandafter\def\csname cv@ext2.ru.apertus70b.f1\endcsname{79.5}
\expandafter\def\csname cv@ext2.ru.gptoss120b.f1\endcsname{85.4}
\expandafter\def\csname cv@ext2.ru.mistral24b.f1\endcsname{75.9}
\expandafter\def\csname cv@ext2.ru.panel_f1\endcsname{84.5}
\expandafter\def\csname cv@ext2.sv.A_prec\endcsname{98.4}
\expandafter\def\csname cvn@ext2.sv.A_prec\endcsname{61}
\expandafter\def\csname cvd@ext2.sv.A_prec\endcsname{62}
\expandafter\def\csname cv@ext2.sv.A_recall\endcsname{45.5}
\expandafter\def\csname cvn@ext2.sv.A_recall\endcsname{61}
\expandafter\def\csname cvd@ext2.sv.A_recall\endcsname{134}
\expandafter\def\csname cv@ext2.sv.B_contam\endcsname{13.4}
\expandafter\def\csname cvn@ext2.sv.B_contam\endcsname{18}
\expandafter\def\csname cvd@ext2.sv.B_contam\endcsname{134}
\expandafter\def\csname cv@ext2.sv.B_contam.d\endcsname{6.7}
\expandafter\def\csname cvlo@ext2.sv.B_contam.d\endcsname{1.5}
\expandafter\def\csname cvhi@ext2.sv.B_contam.d\endcsname{11.9}
\expandafter\def\csname cv@ext2.sv.B_cover\endcsname{84.3}
\expandafter\def\csname cvn@ext2.sv.B_cover\endcsname{140}
\expandafter\def\csname cvd@ext2.sv.B_cover\endcsname{166}
\expandafter\def\csname cv@ext2.sv.B_cover.d\endcsname{2.4}
\expandafter\def\csname cvlo@ext2.sv.B_cover.d\endcsname{$-$2.4}
\expandafter\def\csname cvhi@ext2.sv.B_cover.d\endcsname{7.2}
\expandafter\def\csname cv@ext2.sv.apertus70b.f1\endcsname{76.5}
\expandafter\def\csname cv@ext2.sv.gptoss120b.f1\endcsname{83.9}
\expandafter\def\csname cv@ext2.sv.mistral24b.f1\endcsname{76.9}
\expandafter\def\csname cv@ext2.sv.panel_f1\endcsname{83.5}
\expandafter\def\csname cv@ext2.th.A_prec\endcsname{98.1}
\expandafter\def\csname cvn@ext2.th.A_prec\endcsname{52}
\expandafter\def\csname cvd@ext2.th.A_prec\endcsname{53}
\expandafter\def\csname cv@ext2.th.A_recall\endcsname{38.8}
\expandafter\def\csname cvn@ext2.th.A_recall\endcsname{52}
\expandafter\def\csname cvd@ext2.th.A_recall\endcsname{134}
\expandafter\def\csname cv@ext2.th.B_contam\endcsname{14.9}
\expandafter\def\csname cvn@ext2.th.B_contam\endcsname{20}
\expandafter\def\csname cvd@ext2.th.B_contam\endcsname{134}
\expandafter\def\csname cv@ext2.th.B_contam.d\endcsname{8.2}
\expandafter\def\csname cvlo@ext2.th.B_contam.d\endcsname{3.0}
\expandafter\def\csname cvhi@ext2.th.B_contam.d\endcsname{13.4}
\expandafter\def\csname cv@ext2.th.B_cover\endcsname{86.1}
\expandafter\def\csname cvn@ext2.th.B_cover\endcsname{143}
\expandafter\def\csname cvd@ext2.th.B_cover\endcsname{166}
\expandafter\def\csname cv@ext2.th.B_cover.d\endcsname{4.2}
\expandafter\def\csname cvlo@ext2.th.B_cover.d\endcsname{$-$1.2}
\expandafter\def\csname cvhi@ext2.th.B_cover.d\endcsname{9.6}
\expandafter\def\csname cv@ext2.th.apertus70b.f1\endcsname{69.4}
\expandafter\def\csname cv@ext2.th.gptoss120b.f1\endcsname{85.5}
\expandafter\def\csname cv@ext2.th.mistral24b.f1\endcsname{75.6}
\expandafter\def\csname cv@ext2.th.panel_f1\endcsname{82.4}
\expandafter\def\csname cv@ext2.zh.A_prec\endcsname{100.0}
\expandafter\def\csname cvn@ext2.zh.A_prec\endcsname{56}
\expandafter\def\csname cvd@ext2.zh.A_prec\endcsname{56}
\expandafter\def\csname cv@ext2.zh.A_recall\endcsname{41.8}
\expandafter\def\csname cvn@ext2.zh.A_recall\endcsname{56}
\expandafter\def\csname cvd@ext2.zh.A_recall\endcsname{134}
\expandafter\def\csname cv@ext2.zh.B_contam\endcsname{13.4}
\expandafter\def\csname cvn@ext2.zh.B_contam\endcsname{18}
\expandafter\def\csname cvd@ext2.zh.B_contam\endcsname{134}
\expandafter\def\csname cv@ext2.zh.B_contam.d\endcsname{6.7}
\expandafter\def\csname cvlo@ext2.zh.B_contam.d\endcsname{2.2}
\expandafter\def\csname cvhi@ext2.zh.B_contam.d\endcsname{11.9}
\expandafter\def\csname cv@ext2.zh.B_cover\endcsname{86.1}
\expandafter\def\csname cvn@ext2.zh.B_cover\endcsname{143}
\expandafter\def\csname cvd@ext2.zh.B_cover\endcsname{166}
\expandafter\def\csname cv@ext2.zh.B_cover.d\endcsname{4.2}
\expandafter\def\csname cvlo@ext2.zh.B_cover.d\endcsname{$-$1.2}
\expandafter\def\csname cvhi@ext2.zh.B_cover.d\endcsname{9.6}
\expandafter\def\csname cv@ext2.zh.apertus70b.f1\endcsname{75.4}
\expandafter\def\csname cv@ext2.zh.gptoss120b.f1\endcsname{86.2}
\expandafter\def\csname cv@ext2.zh.mistral24b.f1\endcsname{77.1}
\expandafter\def\csname cv@ext2.zh.panel_f1\endcsname{85.3}
\expandafter\def\csname cv@ext3.qg0p6b.fb.loose.cs\endcsname{4.2}
\expandafter\def\csname cvn@ext3.qg0p6b.fb.loose.cs\endcsname{7}
\expandafter\def\csname cvd@ext3.qg0p6b.fb.loose.cs\endcsname{166}
\expandafter\def\csname cv@ext3.qg0p6b.fb.loose.d.cs\endcsname{$-$2.4}
\expandafter\def\csname cvlo@ext3.qg0p6b.fb.loose.d.cs\endcsname{$-$6.0}
\expandafter\def\csname cvhi@ext3.qg0p6b.fb.loose.d.cs\endcsname{0.6}
\expandafter\def\csname cv@ext3.qg0p6b.fb.loose.d.de\endcsname{$-$1.2}
\expandafter\def\csname cvlo@ext3.qg0p6b.fb.loose.d.de\endcsname{$-$4.8}
\expandafter\def\csname cvhi@ext3.qg0p6b.fb.loose.d.de\endcsname{1.8}
\expandafter\def\csname cv@ext3.qg0p6b.fb.loose.d.es\endcsname{$-$1.8}
\expandafter\def\csname cvlo@ext3.qg0p6b.fb.loose.d.es\endcsname{$-$5.4}
\expandafter\def\csname cvhi@ext3.qg0p6b.fb.loose.d.es\endcsname{1.8}
\expandafter\def\csname cv@ext3.qg0p6b.fb.loose.d.fr\endcsname{$-$1.2}
\expandafter\def\csname cvlo@ext3.qg0p6b.fb.loose.d.fr\endcsname{$-$5.4}
\expandafter\def\csname cvhi@ext3.qg0p6b.fb.loose.d.fr\endcsname{3.0}
\expandafter\def\csname cv@ext3.qg0p6b.fb.loose.d.it\endcsname{$-$1.2}
\expandafter\def\csname cvlo@ext3.qg0p6b.fb.loose.d.it\endcsname{$-$4.8}
\expandafter\def\csname cvhi@ext3.qg0p6b.fb.loose.d.it\endcsname{1.8}
\expandafter\def\csname cv@ext3.qg0p6b.fb.loose.d.ja\endcsname{0.0}
\expandafter\def\csname cvlo@ext3.qg0p6b.fb.loose.d.ja\endcsname{$-$3.0}
\expandafter\def\csname cvhi@ext3.qg0p6b.fb.loose.d.ja\endcsname{3.6}
\expandafter\def\csname cv@ext3.qg0p6b.fb.loose.d.nl\endcsname{1.2}
\expandafter\def\csname cvlo@ext3.qg0p6b.fb.loose.d.nl\endcsname{$-$2.4}
\expandafter\def\csname cvhi@ext3.qg0p6b.fb.loose.d.nl\endcsname{4.8}
\expandafter\def\csname cv@ext3.qg0p6b.fb.loose.d.pl\endcsname{2.4}
\expandafter\def\csname cvlo@ext3.qg0p6b.fb.loose.d.pl\endcsname{$-$1.8}
\expandafter\def\csname cvhi@ext3.qg0p6b.fb.loose.d.pl\endcsname{6.6}
\expandafter\def\csname cv@ext3.qg0p6b.fb.loose.d.pt\endcsname{0.0}
\expandafter\def\csname cvlo@ext3.qg0p6b.fb.loose.d.pt\endcsname{$-$3.0}
\expandafter\def\csname cvhi@ext3.qg0p6b.fb.loose.d.pt\endcsname{3.0}
\expandafter\def\csname cv@ext3.qg0p6b.fb.loose.d.ru\endcsname{$-$1.8}
\expandafter\def\csname cvlo@ext3.qg0p6b.fb.loose.d.ru\endcsname{$-$5.4}
\expandafter\def\csname cvhi@ext3.qg0p6b.fb.loose.d.ru\endcsname{1.8}
\expandafter\def\csname cv@ext3.qg0p6b.fb.loose.d.sv\endcsname{1.8}
\expandafter\def\csname cvlo@ext3.qg0p6b.fb.loose.d.sv\endcsname{$-$1.8}
\expandafter\def\csname cvhi@ext3.qg0p6b.fb.loose.d.sv\endcsname{5.4}
\expandafter\def\csname cv@ext3.qg0p6b.fb.loose.d.th\endcsname{$-$1.2}
\expandafter\def\csname cvlo@ext3.qg0p6b.fb.loose.d.th\endcsname{$-$5.4}
\expandafter\def\csname cvhi@ext3.qg0p6b.fb.loose.d.th\endcsname{3.0}
\expandafter\def\csname cv@ext3.qg0p6b.fb.loose.d.zh\endcsname{$-$1.2}
\expandafter\def\csname cvlo@ext3.qg0p6b.fb.loose.d.zh\endcsname{$-$4.2}
\expandafter\def\csname cvhi@ext3.qg0p6b.fb.loose.d.zh\endcsname{1.8}
\expandafter\def\csname cv@ext3.qg0p6b.fb.loose.de\endcsname{5.4}
\expandafter\def\csname cvn@ext3.qg0p6b.fb.loose.de\endcsname{9}
\expandafter\def\csname cvd@ext3.qg0p6b.fb.loose.de\endcsname{166}
\expandafter\def\csname cv@ext3.qg0p6b.fb.loose.en\endcsname{6.6}
\expandafter\def\csname cvn@ext3.qg0p6b.fb.loose.en\endcsname{11}
\expandafter\def\csname cvd@ext3.qg0p6b.fb.loose.en\endcsname{166}
\expandafter\def\csname cv@ext3.qg0p6b.fb.loose.es\endcsname{4.8}
\expandafter\def\csname cvn@ext3.qg0p6b.fb.loose.es\endcsname{8}
\expandafter\def\csname cvd@ext3.qg0p6b.fb.loose.es\endcsname{166}
\expandafter\def\csname cv@ext3.qg0p6b.fb.loose.fr\endcsname{5.4}
\expandafter\def\csname cvn@ext3.qg0p6b.fb.loose.fr\endcsname{9}
\expandafter\def\csname cvd@ext3.qg0p6b.fb.loose.fr\endcsname{166}
\expandafter\def\csname cv@ext3.qg0p6b.fb.loose.it\endcsname{5.4}
\expandafter\def\csname cvn@ext3.qg0p6b.fb.loose.it\endcsname{9}
\expandafter\def\csname cvd@ext3.qg0p6b.fb.loose.it\endcsname{166}
\expandafter\def\csname cv@ext3.qg0p6b.fb.loose.ja\endcsname{6.6}
\expandafter\def\csname cvn@ext3.qg0p6b.fb.loose.ja\endcsname{11}
\expandafter\def\csname cvd@ext3.qg0p6b.fb.loose.ja\endcsname{166}
\expandafter\def\csname cv@ext3.qg0p6b.fb.loose.max\endcsname{9.0}
\expandafter\def\csname cv@ext3.qg0p6b.fb.loose.n_equiv\endcsname{0}
\expandafter\def\csname cvd@ext3.qg0p6b.fb.loose.n_equiv\endcsname{13}
\expandafter\def\csname cv@ext3.qg0p6b.fb.loose.n_sig_higher\endcsname{0}
\expandafter\def\csname cv@ext3.qg0p6b.fb.loose.n_sig_lower\endcsname{0}
\expandafter\def\csname cv@ext3.qg0p6b.fb.loose.nl\endcsname{7.8}
\expandafter\def\csname cvn@ext3.qg0p6b.fb.loose.nl\endcsname{13}
\expandafter\def\csname cvd@ext3.qg0p6b.fb.loose.nl\endcsname{166}
\expandafter\def\csname cv@ext3.qg0p6b.fb.loose.pl\endcsname{9.0}
\expandafter\def\csname cvn@ext3.qg0p6b.fb.loose.pl\endcsname{15}
\expandafter\def\csname cvd@ext3.qg0p6b.fb.loose.pl\endcsname{166}
\expandafter\def\csname cv@ext3.qg0p6b.fb.loose.pt\endcsname{6.6}
\expandafter\def\csname cvn@ext3.qg0p6b.fb.loose.pt\endcsname{11}
\expandafter\def\csname cvd@ext3.qg0p6b.fb.loose.pt\endcsname{166}
\expandafter\def\csname cv@ext3.qg0p6b.fb.loose.ru\endcsname{4.8}
\expandafter\def\csname cvn@ext3.qg0p6b.fb.loose.ru\endcsname{8}
\expandafter\def\csname cvd@ext3.qg0p6b.fb.loose.ru\endcsname{166}
\expandafter\def\csname cv@ext3.qg0p6b.fb.loose.sv\endcsname{8.4}
\expandafter\def\csname cvn@ext3.qg0p6b.fb.loose.sv\endcsname{14}
\expandafter\def\csname cvd@ext3.qg0p6b.fb.loose.sv\endcsname{166}
\expandafter\def\csname cv@ext3.qg0p6b.fb.loose.th\endcsname{5.4}
\expandafter\def\csname cvn@ext3.qg0p6b.fb.loose.th\endcsname{9}
\expandafter\def\csname cvd@ext3.qg0p6b.fb.loose.th\endcsname{166}
\expandafter\def\csname cv@ext3.qg0p6b.fb.loose.zh\endcsname{5.4}
\expandafter\def\csname cvn@ext3.qg0p6b.fb.loose.zh\endcsname{9}
\expandafter\def\csname cvd@ext3.qg0p6b.fb.loose.zh\endcsname{166}
\expandafter\def\csname cv@ext3.qg0p6b.fb.strict.cs\endcsname{9.0}
\expandafter\def\csname cvn@ext3.qg0p6b.fb.strict.cs\endcsname{15}
\expandafter\def\csname cvd@ext3.qg0p6b.fb.strict.cs\endcsname{166}
\expandafter\def\csname cv@ext3.qg0p6b.fb.strict.d.cs\endcsname{1.2}
\expandafter\def\csname cvlo@ext3.qg0p6b.fb.strict.d.cs\endcsname{$-$3.6}
\expandafter\def\csname cvhi@ext3.qg0p6b.fb.strict.d.cs\endcsname{6.0}
\expandafter\def\csname cv@ext3.qg0p6b.fb.strict.d.de\endcsname{$-$1.2}
\expandafter\def\csname cvlo@ext3.qg0p6b.fb.strict.d.de\endcsname{$-$4.8}
\expandafter\def\csname cvhi@ext3.qg0p6b.fb.strict.d.de\endcsname{2.4}
\expandafter\def\csname cv@ext3.qg0p6b.fb.strict.d.es\endcsname{$-$1.8}
\expandafter\def\csname cvlo@ext3.qg0p6b.fb.strict.d.es\endcsname{$-$5.4}
\expandafter\def\csname cvhi@ext3.qg0p6b.fb.strict.d.es\endcsname{1.8}
\expandafter\def\csname cv@ext3.qg0p6b.fb.strict.d.fr\endcsname{$-$1.8}
\expandafter\def\csname cvlo@ext3.qg0p6b.fb.strict.d.fr\endcsname{$-$6.0}
\expandafter\def\csname cvhi@ext3.qg0p6b.fb.strict.d.fr\endcsname{3.0}
\expandafter\def\csname cv@ext3.qg0p6b.fb.strict.d.it\endcsname{$-$1.8}
\expandafter\def\csname cvlo@ext3.qg0p6b.fb.strict.d.it\endcsname{$-$5.4}
\expandafter\def\csname cvhi@ext3.qg0p6b.fb.strict.d.it\endcsname{1.8}
\expandafter\def\csname cv@ext3.qg0p6b.fb.strict.d.ja\endcsname{3.0}
\expandafter\def\csname cvlo@ext3.qg0p6b.fb.strict.d.ja\endcsname{$-$0.6}
\expandafter\def\csname cvhi@ext3.qg0p6b.fb.strict.d.ja\endcsname{7.2}
\expandafter\def\csname cv@ext3.qg0p6b.fb.strict.d.nl\endcsname{2.4}
\expandafter\def\csname cvlo@ext3.qg0p6b.fb.strict.d.nl\endcsname{$-$1.8}
\expandafter\def\csname cvhi@ext3.qg0p6b.fb.strict.d.nl\endcsname{6.6}
\expandafter\def\csname cv@ext3.qg0p6b.fb.strict.d.pl\endcsname{1.2}
\expandafter\def\csname cvlo@ext3.qg0p6b.fb.strict.d.pl\endcsname{$-$3.0}
\expandafter\def\csname cvhi@ext3.qg0p6b.fb.strict.d.pl\endcsname{5.4}
\expandafter\def\csname cv@ext3.qg0p6b.fb.strict.d.pt\endcsname{$-$1.2}
\expandafter\def\csname cvlo@ext3.qg0p6b.fb.strict.d.pt\endcsname{$-$4.8}
\expandafter\def\csname cvhi@ext3.qg0p6b.fb.strict.d.pt\endcsname{1.8}
\expandafter\def\csname cv@ext3.qg0p6b.fb.strict.d.ru\endcsname{0.0}
\expandafter\def\csname cvlo@ext3.qg0p6b.fb.strict.d.ru\endcsname{$-$4.2}
\expandafter\def\csname cvhi@ext3.qg0p6b.fb.strict.d.ru\endcsname{4.2}
\expandafter\def\csname cv@ext3.qg0p6b.fb.strict.d.sv\endcsname{3.0}
\expandafter\def\csname cvlo@ext3.qg0p6b.fb.strict.d.sv\endcsname{$-$0.6}
\expandafter\def\csname cvhi@ext3.qg0p6b.fb.strict.d.sv\endcsname{7.2}
\expandafter\def\csname cv@ext3.qg0p6b.fb.strict.d.th\endcsname{0.6}
\expandafter\def\csname cvlo@ext3.qg0p6b.fb.strict.d.th\endcsname{$-$4.2}
\expandafter\def\csname cvhi@ext3.qg0p6b.fb.strict.d.th\endcsname{5.4}
\expandafter\def\csname cv@ext3.qg0p6b.fb.strict.d.zh\endcsname{0.0}
\expandafter\def\csname cvlo@ext3.qg0p6b.fb.strict.d.zh\endcsname{$-$3.6}
\expandafter\def\csname cvhi@ext3.qg0p6b.fb.strict.d.zh\endcsname{3.6}
\expandafter\def\csname cv@ext3.qg0p6b.fb.strict.de\endcsname{6.6}
\expandafter\def\csname cvn@ext3.qg0p6b.fb.strict.de\endcsname{11}
\expandafter\def\csname cvd@ext3.qg0p6b.fb.strict.de\endcsname{166}
\expandafter\def\csname cv@ext3.qg0p6b.fb.strict.en\endcsname{7.8}
\expandafter\def\csname cvn@ext3.qg0p6b.fb.strict.en\endcsname{13}
\expandafter\def\csname cvd@ext3.qg0p6b.fb.strict.en\endcsname{166}
\expandafter\def\csname cv@ext3.qg0p6b.fb.strict.es\endcsname{6.0}
\expandafter\def\csname cvn@ext3.qg0p6b.fb.strict.es\endcsname{10}
\expandafter\def\csname cvd@ext3.qg0p6b.fb.strict.es\endcsname{166}
\expandafter\def\csname cv@ext3.qg0p6b.fb.strict.fr\endcsname{6.0}
\expandafter\def\csname cvn@ext3.qg0p6b.fb.strict.fr\endcsname{10}
\expandafter\def\csname cvd@ext3.qg0p6b.fb.strict.fr\endcsname{166}
\expandafter\def\csname cv@ext3.qg0p6b.fb.strict.it\endcsname{6.0}
\expandafter\def\csname cvn@ext3.qg0p6b.fb.strict.it\endcsname{10}
\expandafter\def\csname cvd@ext3.qg0p6b.fb.strict.it\endcsname{166}
\expandafter\def\csname cv@ext3.qg0p6b.fb.strict.ja\endcsname{10.8}
\expandafter\def\csname cvn@ext3.qg0p6b.fb.strict.ja\endcsname{18}
\expandafter\def\csname cvd@ext3.qg0p6b.fb.strict.ja\endcsname{166}
\expandafter\def\csname cv@ext3.qg0p6b.fb.strict.max\endcsname{10.8}
\expandafter\def\csname cv@ext3.qg0p6b.fb.strict.n_equiv\endcsname{0}
\expandafter\def\csname cvd@ext3.qg0p6b.fb.strict.n_equiv\endcsname{13}
\expandafter\def\csname cv@ext3.qg0p6b.fb.strict.n_sig_higher\endcsname{0}
\expandafter\def\csname cv@ext3.qg0p6b.fb.strict.n_sig_lower\endcsname{0}
\expandafter\def\csname cv@ext3.qg0p6b.fb.strict.nl\endcsname{10.2}
\expandafter\def\csname cvn@ext3.qg0p6b.fb.strict.nl\endcsname{17}
\expandafter\def\csname cvd@ext3.qg0p6b.fb.strict.nl\endcsname{166}
\expandafter\def\csname cv@ext3.qg0p6b.fb.strict.pl\endcsname{9.0}
\expandafter\def\csname cvn@ext3.qg0p6b.fb.strict.pl\endcsname{15}
\expandafter\def\csname cvd@ext3.qg0p6b.fb.strict.pl\endcsname{166}
\expandafter\def\csname cv@ext3.qg0p6b.fb.strict.pt\endcsname{6.6}
\expandafter\def\csname cvn@ext3.qg0p6b.fb.strict.pt\endcsname{11}
\expandafter\def\csname cvd@ext3.qg0p6b.fb.strict.pt\endcsname{166}
\expandafter\def\csname cv@ext3.qg0p6b.fb.strict.ru\endcsname{7.8}
\expandafter\def\csname cvn@ext3.qg0p6b.fb.strict.ru\endcsname{13}
\expandafter\def\csname cvd@ext3.qg0p6b.fb.strict.ru\endcsname{166}
\expandafter\def\csname cv@ext3.qg0p6b.fb.strict.sv\endcsname{10.8}
\expandafter\def\csname cvn@ext3.qg0p6b.fb.strict.sv\endcsname{18}
\expandafter\def\csname cvd@ext3.qg0p6b.fb.strict.sv\endcsname{166}
\expandafter\def\csname cv@ext3.qg0p6b.fb.strict.th\endcsname{8.4}
\expandafter\def\csname cvn@ext3.qg0p6b.fb.strict.th\endcsname{14}
\expandafter\def\csname cvd@ext3.qg0p6b.fb.strict.th\endcsname{166}
\expandafter\def\csname cv@ext3.qg0p6b.fb.strict.zh\endcsname{7.8}
\expandafter\def\csname cvn@ext3.qg0p6b.fb.strict.zh\endcsname{13}
\expandafter\def\csname cvd@ext3.qg0p6b.fb.strict.zh\endcsname{166}
\expandafter\def\csname cv@ext3.qg0p6b.miss.loose.cs\endcsname{26.1}
\expandafter\def\csname cvn@ext3.qg0p6b.miss.loose.cs\endcsname{35}
\expandafter\def\csname cvd@ext3.qg0p6b.miss.loose.cs\endcsname{134}
\expandafter\def\csname cv@ext3.qg0p6b.miss.loose.d.cs\endcsname{6.0}
\expandafter\def\csname cvlo@ext3.qg0p6b.miss.loose.d.cs\endcsname{$-$0.7}
\expandafter\def\csname cvhi@ext3.qg0p6b.miss.loose.d.cs\endcsname{12.7}
\expandafter\def\csname cv@ext3.qg0p6b.miss.loose.d.de\endcsname{6.7}
\expandafter\def\csname cvlo@ext3.qg0p6b.miss.loose.d.de\endcsname{0.0}
\expandafter\def\csname cvhi@ext3.qg0p6b.miss.loose.d.de\endcsname{13.4}
\expandafter\def\csname cv@ext3.qg0p6b.miss.loose.d.es\endcsname{4.5}
\expandafter\def\csname cvlo@ext3.qg0p6b.miss.loose.d.es\endcsname{$-$0.7}
\expandafter\def\csname cvhi@ext3.qg0p6b.miss.loose.d.es\endcsname{9.7}
\expandafter\def\csname cv@ext3.qg0p6b.miss.loose.d.fr\endcsname{6.7}
\expandafter\def\csname cvlo@ext3.qg0p6b.miss.loose.d.fr\endcsname{0.7}
\expandafter\def\csname cvhi@ext3.qg0p6b.miss.loose.d.fr\endcsname{12.7}
\expandafter\def\csname cv@ext3.qg0p6b.miss.loose.d.it\endcsname{5.2}
\expandafter\def\csname cvlo@ext3.qg0p6b.miss.loose.d.it\endcsname{$-$0.7}
\expandafter\def\csname cvhi@ext3.qg0p6b.miss.loose.d.it\endcsname{11.2}
\expandafter\def\csname cv@ext3.qg0p6b.miss.loose.d.ja\endcsname{9.7}
\expandafter\def\csname cvlo@ext3.qg0p6b.miss.loose.d.ja\endcsname{2.2}
\expandafter\def\csname cvhi@ext3.qg0p6b.miss.loose.d.ja\endcsname{17.2}
\expandafter\def\csname cv@ext3.qg0p6b.miss.loose.d.nl\endcsname{8.2}
\expandafter\def\csname cvlo@ext3.qg0p6b.miss.loose.d.nl\endcsname{2.2}
\expandafter\def\csname cvhi@ext3.qg0p6b.miss.loose.d.nl\endcsname{14.2}
\expandafter\def\csname cv@ext3.qg0p6b.miss.loose.d.pl\endcsname{12.7}
\expandafter\def\csname cvlo@ext3.qg0p6b.miss.loose.d.pl\endcsname{5.2}
\expandafter\def\csname cvhi@ext3.qg0p6b.miss.loose.d.pl\endcsname{20.1}
\expandafter\def\csname cv@ext3.qg0p6b.miss.loose.d.pt\endcsname{8.2}
\expandafter\def\csname cvlo@ext3.qg0p6b.miss.loose.d.pt\endcsname{2.2}
\expandafter\def\csname cvhi@ext3.qg0p6b.miss.loose.d.pt\endcsname{14.9}
\expandafter\def\csname cv@ext3.qg0p6b.miss.loose.d.ru\endcsname{6.0}
\expandafter\def\csname cvlo@ext3.qg0p6b.miss.loose.d.ru\endcsname{0.7}
\expandafter\def\csname cvhi@ext3.qg0p6b.miss.loose.d.ru\endcsname{11.9}
\expandafter\def\csname cv@ext3.qg0p6b.miss.loose.d.sv\endcsname{4.5}
\expandafter\def\csname cvlo@ext3.qg0p6b.miss.loose.d.sv\endcsname{$-$0.7}
\expandafter\def\csname cvhi@ext3.qg0p6b.miss.loose.d.sv\endcsname{9.7}
\expandafter\def\csname cv@ext3.qg0p6b.miss.loose.d.th\endcsname{4.5}
\expandafter\def\csname cvlo@ext3.qg0p6b.miss.loose.d.th\endcsname{$-$2.2}
\expandafter\def\csname cvhi@ext3.qg0p6b.miss.loose.d.th\endcsname{11.2}
\expandafter\def\csname cv@ext3.qg0p6b.miss.loose.d.zh\endcsname{9.0}
\expandafter\def\csname cvlo@ext3.qg0p6b.miss.loose.d.zh\endcsname{3.0}
\expandafter\def\csname cvhi@ext3.qg0p6b.miss.loose.d.zh\endcsname{15.7}
\expandafter\def\csname cv@ext3.qg0p6b.miss.loose.de\endcsname{26.9}
\expandafter\def\csname cvn@ext3.qg0p6b.miss.loose.de\endcsname{36}
\expandafter\def\csname cvd@ext3.qg0p6b.miss.loose.de\endcsname{134}
\expandafter\def\csname cv@ext3.qg0p6b.miss.loose.en\endcsname{20.1}
\expandafter\def\csname cvn@ext3.qg0p6b.miss.loose.en\endcsname{27}
\expandafter\def\csname cvd@ext3.qg0p6b.miss.loose.en\endcsname{134}
\expandafter\def\csname cv@ext3.qg0p6b.miss.loose.es\endcsname{24.6}
\expandafter\def\csname cvn@ext3.qg0p6b.miss.loose.es\endcsname{33}
\expandafter\def\csname cvd@ext3.qg0p6b.miss.loose.es\endcsname{134}
\expandafter\def\csname cv@ext3.qg0p6b.miss.loose.fr\endcsname{26.9}
\expandafter\def\csname cvn@ext3.qg0p6b.miss.loose.fr\endcsname{36}
\expandafter\def\csname cvd@ext3.qg0p6b.miss.loose.fr\endcsname{134}
\expandafter\def\csname cv@ext3.qg0p6b.miss.loose.it\endcsname{25.4}
\expandafter\def\csname cvn@ext3.qg0p6b.miss.loose.it\endcsname{34}
\expandafter\def\csname cvd@ext3.qg0p6b.miss.loose.it\endcsname{134}
\expandafter\def\csname cv@ext3.qg0p6b.miss.loose.ja\endcsname{29.9}
\expandafter\def\csname cvn@ext3.qg0p6b.miss.loose.ja\endcsname{40}
\expandafter\def\csname cvd@ext3.qg0p6b.miss.loose.ja\endcsname{134}
\expandafter\def\csname cv@ext3.qg0p6b.miss.loose.max\endcsname{32.8}
\expandafter\def\csname cv@ext3.qg0p6b.miss.loose.n_equiv\endcsname{0}
\expandafter\def\csname cvd@ext3.qg0p6b.miss.loose.n_equiv\endcsname{13}
\expandafter\def\csname cv@ext3.qg0p6b.miss.loose.n_sig_higher\endcsname{1}
\expandafter\def\csname cv@ext3.qg0p6b.miss.loose.n_sig_lower\endcsname{0}
\expandafter\def\csname cv@ext3.qg0p6b.miss.loose.nl\endcsname{28.4}
\expandafter\def\csname cvn@ext3.qg0p6b.miss.loose.nl\endcsname{38}
\expandafter\def\csname cvd@ext3.qg0p6b.miss.loose.nl\endcsname{134}
\expandafter\def\csname cv@ext3.qg0p6b.miss.loose.pl\endcsname{32.8}
\expandafter\def\csname cvn@ext3.qg0p6b.miss.loose.pl\endcsname{44}
\expandafter\def\csname cvd@ext3.qg0p6b.miss.loose.pl\endcsname{134}
\expandafter\def\csname cv@ext3.qg0p6b.miss.loose.pt\endcsname{28.4}
\expandafter\def\csname cvn@ext3.qg0p6b.miss.loose.pt\endcsname{38}
\expandafter\def\csname cvd@ext3.qg0p6b.miss.loose.pt\endcsname{134}
\expandafter\def\csname cv@ext3.qg0p6b.miss.loose.ru\endcsname{26.1}
\expandafter\def\csname cvn@ext3.qg0p6b.miss.loose.ru\endcsname{35}
\expandafter\def\csname cvd@ext3.qg0p6b.miss.loose.ru\endcsname{134}
\expandafter\def\csname cv@ext3.qg0p6b.miss.loose.sv\endcsname{24.6}
\expandafter\def\csname cvn@ext3.qg0p6b.miss.loose.sv\endcsname{33}
\expandafter\def\csname cvd@ext3.qg0p6b.miss.loose.sv\endcsname{134}
\expandafter\def\csname cv@ext3.qg0p6b.miss.loose.th\endcsname{24.6}
\expandafter\def\csname cvn@ext3.qg0p6b.miss.loose.th\endcsname{33}
\expandafter\def\csname cvd@ext3.qg0p6b.miss.loose.th\endcsname{134}
\expandafter\def\csname cv@ext3.qg0p6b.miss.loose.zh\endcsname{29.1}
\expandafter\def\csname cvn@ext3.qg0p6b.miss.loose.zh\endcsname{39}
\expandafter\def\csname cvd@ext3.qg0p6b.miss.loose.zh\endcsname{134}
\expandafter\def\csname cv@ext3.qg0p6b.miss.strict.cs\endcsname{16.4}
\expandafter\def\csname cvn@ext3.qg0p6b.miss.strict.cs\endcsname{22}
\expandafter\def\csname cvd@ext3.qg0p6b.miss.strict.cs\endcsname{134}
\expandafter\def\csname cv@ext3.qg0p6b.miss.strict.d.cs\endcsname{1.5}
\expandafter\def\csname cvlo@ext3.qg0p6b.miss.strict.d.cs\endcsname{$-$4.5}
\expandafter\def\csname cvhi@ext3.qg0p6b.miss.strict.d.cs\endcsname{7.5}
\expandafter\def\csname cv@ext3.qg0p6b.miss.strict.d.de\endcsname{3.7}
\expandafter\def\csname cvlo@ext3.qg0p6b.miss.strict.d.de\endcsname{$-$2.2}
\expandafter\def\csname cvhi@ext3.qg0p6b.miss.strict.d.de\endcsname{9.7}
\expandafter\def\csname cv@ext3.qg0p6b.miss.strict.d.es\endcsname{4.5}
\expandafter\def\csname cvlo@ext3.qg0p6b.miss.strict.d.es\endcsname{$-$0.7}
\expandafter\def\csname cvhi@ext3.qg0p6b.miss.strict.d.es\endcsname{9.7}
\expandafter\def\csname cv@ext3.qg0p6b.miss.strict.d.fr\endcsname{5.2}
\expandafter\def\csname cvlo@ext3.qg0p6b.miss.strict.d.fr\endcsname{0.0}
\expandafter\def\csname cvhi@ext3.qg0p6b.miss.strict.d.fr\endcsname{10.5}
\expandafter\def\csname cv@ext3.qg0p6b.miss.strict.d.it\endcsname{3.0}
\expandafter\def\csname cvlo@ext3.qg0p6b.miss.strict.d.it\endcsname{$-$3.0}
\expandafter\def\csname cvhi@ext3.qg0p6b.miss.strict.d.it\endcsname{9.0}
\expandafter\def\csname cv@ext3.qg0p6b.miss.strict.d.ja\endcsname{6.0}
\expandafter\def\csname cvlo@ext3.qg0p6b.miss.strict.d.ja\endcsname{$-$1.5}
\expandafter\def\csname cvhi@ext3.qg0p6b.miss.strict.d.ja\endcsname{13.4}
\expandafter\def\csname cv@ext3.qg0p6b.miss.strict.d.nl\endcsname{6.7}
\expandafter\def\csname cvlo@ext3.qg0p6b.miss.strict.d.nl\endcsname{0.7}
\expandafter\def\csname cvhi@ext3.qg0p6b.miss.strict.d.nl\endcsname{12.7}
\expandafter\def\csname cv@ext3.qg0p6b.miss.strict.d.pl\endcsname{8.2}
\expandafter\def\csname cvlo@ext3.qg0p6b.miss.strict.d.pl\endcsname{2.2}
\expandafter\def\csname cvhi@ext3.qg0p6b.miss.strict.d.pl\endcsname{14.2}
\expandafter\def\csname cv@ext3.qg0p6b.miss.strict.d.pt\endcsname{6.0}
\expandafter\def\csname cvlo@ext3.qg0p6b.miss.strict.d.pt\endcsname{0.0}
\expandafter\def\csname cvhi@ext3.qg0p6b.miss.strict.d.pt\endcsname{12.7}
\expandafter\def\csname cv@ext3.qg0p6b.miss.strict.d.ru\endcsname{0.7}
\expandafter\def\csname cvlo@ext3.qg0p6b.miss.strict.d.ru\endcsname{$-$4.5}
\expandafter\def\csname cvhi@ext3.qg0p6b.miss.strict.d.ru\endcsname{6.0}
\expandafter\def\csname cv@ext3.qg0p6b.miss.strict.d.sv\endcsname{4.5}
\expandafter\def\csname cvlo@ext3.qg0p6b.miss.strict.d.sv\endcsname{$-$1.5}
\expandafter\def\csname cvhi@ext3.qg0p6b.miss.strict.d.sv\endcsname{10.4}
\expandafter\def\csname cv@ext3.qg0p6b.miss.strict.d.th\endcsname{1.5}
\expandafter\def\csname cvlo@ext3.qg0p6b.miss.strict.d.th\endcsname{$-$4.5}
\expandafter\def\csname cvhi@ext3.qg0p6b.miss.strict.d.th\endcsname{8.2}
\expandafter\def\csname cv@ext3.qg0p6b.miss.strict.d.zh\endcsname{4.5}
\expandafter\def\csname cvlo@ext3.qg0p6b.miss.strict.d.zh\endcsname{$-$0.7}
\expandafter\def\csname cvhi@ext3.qg0p6b.miss.strict.d.zh\endcsname{9.7}
\expandafter\def\csname cv@ext3.qg0p6b.miss.strict.de\endcsname{18.7}
\expandafter\def\csname cvn@ext3.qg0p6b.miss.strict.de\endcsname{25}
\expandafter\def\csname cvd@ext3.qg0p6b.miss.strict.de\endcsname{134}
\expandafter\def\csname cv@ext3.qg0p6b.miss.strict.en\endcsname{14.9}
\expandafter\def\csname cvn@ext3.qg0p6b.miss.strict.en\endcsname{20}
\expandafter\def\csname cvd@ext3.qg0p6b.miss.strict.en\endcsname{134}
\expandafter\def\csname cv@ext3.qg0p6b.miss.strict.es\endcsname{19.4}
\expandafter\def\csname cvn@ext3.qg0p6b.miss.strict.es\endcsname{26}
\expandafter\def\csname cvd@ext3.qg0p6b.miss.strict.es\endcsname{134}
\expandafter\def\csname cv@ext3.qg0p6b.miss.strict.fr\endcsname{20.1}
\expandafter\def\csname cvn@ext3.qg0p6b.miss.strict.fr\endcsname{27}
\expandafter\def\csname cvd@ext3.qg0p6b.miss.strict.fr\endcsname{134}
\expandafter\def\csname cv@ext3.qg0p6b.miss.strict.it\endcsname{17.9}
\expandafter\def\csname cvn@ext3.qg0p6b.miss.strict.it\endcsname{24}
\expandafter\def\csname cvd@ext3.qg0p6b.miss.strict.it\endcsname{134}
\expandafter\def\csname cv@ext3.qg0p6b.miss.strict.ja\endcsname{20.9}
\expandafter\def\csname cvn@ext3.qg0p6b.miss.strict.ja\endcsname{28}
\expandafter\def\csname cvd@ext3.qg0p6b.miss.strict.ja\endcsname{134}
\expandafter\def\csname cv@ext3.qg0p6b.miss.strict.max\endcsname{23.1}
\expandafter\def\csname cv@ext3.qg0p6b.miss.strict.n_equiv\endcsname{0}
\expandafter\def\csname cvd@ext3.qg0p6b.miss.strict.n_equiv\endcsname{13}
\expandafter\def\csname cv@ext3.qg0p6b.miss.strict.n_sig_higher\endcsname{0}
\expandafter\def\csname cv@ext3.qg0p6b.miss.strict.n_sig_lower\endcsname{0}
\expandafter\def\csname cv@ext3.qg0p6b.miss.strict.nl\endcsname{21.6}
\expandafter\def\csname cvn@ext3.qg0p6b.miss.strict.nl\endcsname{29}
\expandafter\def\csname cvd@ext3.qg0p6b.miss.strict.nl\endcsname{134}
\expandafter\def\csname cv@ext3.qg0p6b.miss.strict.pl\endcsname{23.1}
\expandafter\def\csname cvn@ext3.qg0p6b.miss.strict.pl\endcsname{31}
\expandafter\def\csname cvd@ext3.qg0p6b.miss.strict.pl\endcsname{134}
\expandafter\def\csname cv@ext3.qg0p6b.miss.strict.pt\endcsname{20.9}
\expandafter\def\csname cvn@ext3.qg0p6b.miss.strict.pt\endcsname{28}
\expandafter\def\csname cvd@ext3.qg0p6b.miss.strict.pt\endcsname{134}
\expandafter\def\csname cv@ext3.qg0p6b.miss.strict.ru\endcsname{15.7}
\expandafter\def\csname cvn@ext3.qg0p6b.miss.strict.ru\endcsname{21}
\expandafter\def\csname cvd@ext3.qg0p6b.miss.strict.ru\endcsname{134}
\expandafter\def\csname cv@ext3.qg0p6b.miss.strict.sv\endcsname{19.4}
\expandafter\def\csname cvn@ext3.qg0p6b.miss.strict.sv\endcsname{26}
\expandafter\def\csname cvd@ext3.qg0p6b.miss.strict.sv\endcsname{134}
\expandafter\def\csname cv@ext3.qg0p6b.miss.strict.th\endcsname{16.4}
\expandafter\def\csname cvn@ext3.qg0p6b.miss.strict.th\endcsname{22}
\expandafter\def\csname cvd@ext3.qg0p6b.miss.strict.th\endcsname{134}
\expandafter\def\csname cv@ext3.qg0p6b.miss.strict.zh\endcsname{19.4}
\expandafter\def\csname cvn@ext3.qg0p6b.miss.strict.zh\endcsname{26}
\expandafter\def\csname cvd@ext3.qg0p6b.miss.strict.zh\endcsname{134}
\expandafter\def\csname cv@ext3.qg4b.fb.loose.cs\endcsname{4.8}
\expandafter\def\csname cvn@ext3.qg4b.fb.loose.cs\endcsname{8}
\expandafter\def\csname cvd@ext3.qg4b.fb.loose.cs\endcsname{166}
\expandafter\def\csname cv@ext3.qg4b.fb.loose.d.cs\endcsname{1.2}
\expandafter\def\csname cvlo@ext3.qg4b.fb.loose.d.cs\endcsname{0.0}
\expandafter\def\csname cvhi@ext3.qg4b.fb.loose.d.cs\endcsname{3.0}
\expandafter\def\csname cv@ext3.qg4b.fb.loose.d.de\endcsname{$-$0.6}
\expandafter\def\csname cvlo@ext3.qg4b.fb.loose.d.de\endcsname{$-$1.8}
\expandafter\def\csname cvhi@ext3.qg4b.fb.loose.d.de\endcsname{0.0}
\expandafter\def\csname cv@ext3.qg4b.fb.loose.d.es\endcsname{$-$0.6}
\expandafter\def\csname cvlo@ext3.qg4b.fb.loose.d.es\endcsname{$-$3.0}
\expandafter\def\csname cvhi@ext3.qg4b.fb.loose.d.es\endcsname{1.2}
\expandafter\def\csname cv@ext3.qg4b.fb.loose.d.fr\endcsname{1.2}
\expandafter\def\csname cvlo@ext3.qg4b.fb.loose.d.fr\endcsname{0.0}
\expandafter\def\csname cvhi@ext3.qg4b.fb.loose.d.fr\endcsname{3.0}
\expandafter\def\csname cv@ext3.qg4b.fb.loose.d.it\endcsname{1.2}
\expandafter\def\csname cvlo@ext3.qg4b.fb.loose.d.it\endcsname{0.0}
\expandafter\def\csname cvhi@ext3.qg4b.fb.loose.d.it\endcsname{3.0}
\expandafter\def\csname cv@ext3.qg4b.fb.loose.d.ja\endcsname{0.0}
\expandafter\def\csname cvlo@ext3.qg4b.fb.loose.d.ja\endcsname{$-$1.8}
\expandafter\def\csname cvhi@ext3.qg4b.fb.loose.d.ja\endcsname{1.8}
\expandafter\def\csname cv@ext3.qg4b.fb.loose.d.nl\endcsname{0.0}
\expandafter\def\csname cvlo@ext3.qg4b.fb.loose.d.nl\endcsname{$-$1.8}
\expandafter\def\csname cvhi@ext3.qg4b.fb.loose.d.nl\endcsname{1.8}
\expandafter\def\csname cv@ext3.qg4b.fb.loose.d.pl\endcsname{0.6}
\expandafter\def\csname cvlo@ext3.qg4b.fb.loose.d.pl\endcsname{0.0}
\expandafter\def\csname cvhi@ext3.qg4b.fb.loose.d.pl\endcsname{1.8}
\expandafter\def\csname cv@ext3.qg4b.fb.loose.d.pt\endcsname{0.6}
\expandafter\def\csname cvlo@ext3.qg4b.fb.loose.d.pt\endcsname{0.0}
\expandafter\def\csname cvhi@ext3.qg4b.fb.loose.d.pt\endcsname{1.8}
\expandafter\def\csname cv@ext3.qg4b.fb.loose.d.ru\endcsname{0.6}
\expandafter\def\csname cvlo@ext3.qg4b.fb.loose.d.ru\endcsname{$-$1.2}
\expandafter\def\csname cvhi@ext3.qg4b.fb.loose.d.ru\endcsname{2.4}
\expandafter\def\csname cv@ext3.qg4b.fb.loose.d.sv\endcsname{1.2}
\expandafter\def\csname cvlo@ext3.qg4b.fb.loose.d.sv\endcsname{0.0}
\expandafter\def\csname cvhi@ext3.qg4b.fb.loose.d.sv\endcsname{3.0}
\expandafter\def\csname cv@ext3.qg4b.fb.loose.d.th\endcsname{$-$1.2}
\expandafter\def\csname cvlo@ext3.qg4b.fb.loose.d.th\endcsname{$-$3.0}
\expandafter\def\csname cvhi@ext3.qg4b.fb.loose.d.th\endcsname{0.0}
\expandafter\def\csname cv@ext3.qg4b.fb.loose.d.zh\endcsname{$-$1.2}
\expandafter\def\csname cvlo@ext3.qg4b.fb.loose.d.zh\endcsname{$-$3.0}
\expandafter\def\csname cvhi@ext3.qg4b.fb.loose.d.zh\endcsname{0.0}
\expandafter\def\csname cv@ext3.qg4b.fb.loose.de\endcsname{3.0}
\expandafter\def\csname cvn@ext3.qg4b.fb.loose.de\endcsname{5}
\expandafter\def\csname cvd@ext3.qg4b.fb.loose.de\endcsname{166}
\expandafter\def\csname cv@ext3.qg4b.fb.loose.en\endcsname{3.6}
\expandafter\def\csname cvn@ext3.qg4b.fb.loose.en\endcsname{6}
\expandafter\def\csname cvd@ext3.qg4b.fb.loose.en\endcsname{166}
\expandafter\def\csname cv@ext3.qg4b.fb.loose.es\endcsname{3.0}
\expandafter\def\csname cvn@ext3.qg4b.fb.loose.es\endcsname{5}
\expandafter\def\csname cvd@ext3.qg4b.fb.loose.es\endcsname{166}
\expandafter\def\csname cv@ext3.qg4b.fb.loose.fr\endcsname{4.8}
\expandafter\def\csname cvn@ext3.qg4b.fb.loose.fr\endcsname{8}
\expandafter\def\csname cvd@ext3.qg4b.fb.loose.fr\endcsname{166}
\expandafter\def\csname cv@ext3.qg4b.fb.loose.it\endcsname{4.8}
\expandafter\def\csname cvn@ext3.qg4b.fb.loose.it\endcsname{8}
\expandafter\def\csname cvd@ext3.qg4b.fb.loose.it\endcsname{166}
\expandafter\def\csname cv@ext3.qg4b.fb.loose.ja\endcsname{3.6}
\expandafter\def\csname cvn@ext3.qg4b.fb.loose.ja\endcsname{6}
\expandafter\def\csname cvd@ext3.qg4b.fb.loose.ja\endcsname{166}
\expandafter\def\csname cv@ext3.qg4b.fb.loose.max\endcsname{4.8}
\expandafter\def\csname cv@ext3.qg4b.fb.loose.n_equiv\endcsname{5}
\expandafter\def\csname cvd@ext3.qg4b.fb.loose.n_equiv\endcsname{13}
\expandafter\def\csname cv@ext3.qg4b.fb.loose.n_sig_higher\endcsname{0}
\expandafter\def\csname cv@ext3.qg4b.fb.loose.n_sig_lower\endcsname{0}
\expandafter\def\csname cv@ext3.qg4b.fb.loose.nl\endcsname{3.6}
\expandafter\def\csname cvn@ext3.qg4b.fb.loose.nl\endcsname{6}
\expandafter\def\csname cvd@ext3.qg4b.fb.loose.nl\endcsname{166}
\expandafter\def\csname cv@ext3.qg4b.fb.loose.pl\endcsname{4.2}
\expandafter\def\csname cvn@ext3.qg4b.fb.loose.pl\endcsname{7}
\expandafter\def\csname cvd@ext3.qg4b.fb.loose.pl\endcsname{166}
\expandafter\def\csname cv@ext3.qg4b.fb.loose.pt\endcsname{4.2}
\expandafter\def\csname cvn@ext3.qg4b.fb.loose.pt\endcsname{7}
\expandafter\def\csname cvd@ext3.qg4b.fb.loose.pt\endcsname{166}
\expandafter\def\csname cv@ext3.qg4b.fb.loose.ru\endcsname{4.2}
\expandafter\def\csname cvn@ext3.qg4b.fb.loose.ru\endcsname{7}
\expandafter\def\csname cvd@ext3.qg4b.fb.loose.ru\endcsname{166}
\expandafter\def\csname cv@ext3.qg4b.fb.loose.sv\endcsname{4.8}
\expandafter\def\csname cvn@ext3.qg4b.fb.loose.sv\endcsname{8}
\expandafter\def\csname cvd@ext3.qg4b.fb.loose.sv\endcsname{166}
\expandafter\def\csname cv@ext3.qg4b.fb.loose.th\endcsname{2.4}
\expandafter\def\csname cvn@ext3.qg4b.fb.loose.th\endcsname{4}
\expandafter\def\csname cvd@ext3.qg4b.fb.loose.th\endcsname{166}
\expandafter\def\csname cv@ext3.qg4b.fb.loose.zh\endcsname{2.4}
\expandafter\def\csname cvn@ext3.qg4b.fb.loose.zh\endcsname{4}
\expandafter\def\csname cvd@ext3.qg4b.fb.loose.zh\endcsname{166}
\expandafter\def\csname cv@ext3.qg4b.fb.strict.cs\endcsname{9.0}
\expandafter\def\csname cvn@ext3.qg4b.fb.strict.cs\endcsname{15}
\expandafter\def\csname cvd@ext3.qg4b.fb.strict.cs\endcsname{166}
\expandafter\def\csname cv@ext3.qg4b.fb.strict.d.cs\endcsname{2.4}
\expandafter\def\csname cvlo@ext3.qg4b.fb.strict.d.cs\endcsname{$-$0.6}
\expandafter\def\csname cvhi@ext3.qg4b.fb.strict.d.cs\endcsname{6.0}
\expandafter\def\csname cv@ext3.qg4b.fb.strict.d.de\endcsname{1.2}
\expandafter\def\csname cvlo@ext3.qg4b.fb.strict.d.de\endcsname{$-$1.8}
\expandafter\def\csname cvhi@ext3.qg4b.fb.strict.d.de\endcsname{4.2}
\expandafter\def\csname cv@ext3.qg4b.fb.strict.d.es\endcsname{3.6}
\expandafter\def\csname cvlo@ext3.qg4b.fb.strict.d.es\endcsname{0.0}
\expandafter\def\csname cvhi@ext3.qg4b.fb.strict.d.es\endcsname{7.2}
\expandafter\def\csname cv@ext3.qg4b.fb.strict.d.fr\endcsname{0.6}
\expandafter\def\csname cvlo@ext3.qg4b.fb.strict.d.fr\endcsname{$-$1.2}
\expandafter\def\csname cvhi@ext3.qg4b.fb.strict.d.fr\endcsname{2.4}
\expandafter\def\csname cv@ext3.qg4b.fb.strict.d.it\endcsname{1.2}
\expandafter\def\csname cvlo@ext3.qg4b.fb.strict.d.it\endcsname{$-$1.8}
\expandafter\def\csname cvhi@ext3.qg4b.fb.strict.d.it\endcsname{4.2}
\expandafter\def\csname cv@ext3.qg4b.fb.strict.d.ja\endcsname{2.4}
\expandafter\def\csname cvlo@ext3.qg4b.fb.strict.d.ja\endcsname{$-$0.6}
\expandafter\def\csname cvhi@ext3.qg4b.fb.strict.d.ja\endcsname{6.0}
\expandafter\def\csname cv@ext3.qg4b.fb.strict.d.nl\endcsname{2.4}
\expandafter\def\csname cvlo@ext3.qg4b.fb.strict.d.nl\endcsname{0.0}
\expandafter\def\csname cvhi@ext3.qg4b.fb.strict.d.nl\endcsname{5.4}
\expandafter\def\csname cv@ext3.qg4b.fb.strict.d.pl\endcsname{3.6}
\expandafter\def\csname cvlo@ext3.qg4b.fb.strict.d.pl\endcsname{0.0}
\expandafter\def\csname cvhi@ext3.qg4b.fb.strict.d.pl\endcsname{7.2}
\expandafter\def\csname cv@ext3.qg4b.fb.strict.d.pt\endcsname{2.4}
\expandafter\def\csname cvlo@ext3.qg4b.fb.strict.d.pt\endcsname{$-$0.6}
\expandafter\def\csname cvhi@ext3.qg4b.fb.strict.d.pt\endcsname{6.0}
\expandafter\def\csname cv@ext3.qg4b.fb.strict.d.ru\endcsname{1.8}
\expandafter\def\csname cvlo@ext3.qg4b.fb.strict.d.ru\endcsname{$-$1.8}
\expandafter\def\csname cvhi@ext3.qg4b.fb.strict.d.ru\endcsname{5.4}
\expandafter\def\csname cv@ext3.qg4b.fb.strict.d.sv\endcsname{2.4}
\expandafter\def\csname cvlo@ext3.qg4b.fb.strict.d.sv\endcsname{0.0}
\expandafter\def\csname cvhi@ext3.qg4b.fb.strict.d.sv\endcsname{5.4}
\expandafter\def\csname cv@ext3.qg4b.fb.strict.d.th\endcsname{0.6}
\expandafter\def\csname cvlo@ext3.qg4b.fb.strict.d.th\endcsname{$-$1.2}
\expandafter\def\csname cvhi@ext3.qg4b.fb.strict.d.th\endcsname{3.0}
\expandafter\def\csname cv@ext3.qg4b.fb.strict.d.zh\endcsname{1.8}
\expandafter\def\csname cvlo@ext3.qg4b.fb.strict.d.zh\endcsname{$-$1.8}
\expandafter\def\csname cvhi@ext3.qg4b.fb.strict.d.zh\endcsname{5.4}
\expandafter\def\csname cv@ext3.qg4b.fb.strict.de\endcsname{7.8}
\expandafter\def\csname cvn@ext3.qg4b.fb.strict.de\endcsname{13}
\expandafter\def\csname cvd@ext3.qg4b.fb.strict.de\endcsname{166}
\expandafter\def\csname cv@ext3.qg4b.fb.strict.en\endcsname{6.6}
\expandafter\def\csname cvn@ext3.qg4b.fb.strict.en\endcsname{11}
\expandafter\def\csname cvd@ext3.qg4b.fb.strict.en\endcsname{166}
\expandafter\def\csname cv@ext3.qg4b.fb.strict.es\endcsname{10.2}
\expandafter\def\csname cvn@ext3.qg4b.fb.strict.es\endcsname{17}
\expandafter\def\csname cvd@ext3.qg4b.fb.strict.es\endcsname{166}
\expandafter\def\csname cv@ext3.qg4b.fb.strict.fr\endcsname{7.2}
\expandafter\def\csname cvn@ext3.qg4b.fb.strict.fr\endcsname{12}
\expandafter\def\csname cvd@ext3.qg4b.fb.strict.fr\endcsname{166}
\expandafter\def\csname cv@ext3.qg4b.fb.strict.it\endcsname{7.8}
\expandafter\def\csname cvn@ext3.qg4b.fb.strict.it\endcsname{13}
\expandafter\def\csname cvd@ext3.qg4b.fb.strict.it\endcsname{166}
\expandafter\def\csname cv@ext3.qg4b.fb.strict.ja\endcsname{9.0}
\expandafter\def\csname cvn@ext3.qg4b.fb.strict.ja\endcsname{15}
\expandafter\def\csname cvd@ext3.qg4b.fb.strict.ja\endcsname{166}
\expandafter\def\csname cv@ext3.qg4b.fb.strict.max\endcsname{10.2}
\expandafter\def\csname cv@ext3.qg4b.fb.strict.n_equiv\endcsname{0}
\expandafter\def\csname cvd@ext3.qg4b.fb.strict.n_equiv\endcsname{13}
\expandafter\def\csname cv@ext3.qg4b.fb.strict.n_sig_higher\endcsname{0}
\expandafter\def\csname cv@ext3.qg4b.fb.strict.n_sig_lower\endcsname{0}
\expandafter\def\csname cv@ext3.qg4b.fb.strict.nl\endcsname{9.0}
\expandafter\def\csname cvn@ext3.qg4b.fb.strict.nl\endcsname{15}
\expandafter\def\csname cvd@ext3.qg4b.fb.strict.nl\endcsname{166}
\expandafter\def\csname cv@ext3.qg4b.fb.strict.pl\endcsname{10.2}
\expandafter\def\csname cvn@ext3.qg4b.fb.strict.pl\endcsname{17}
\expandafter\def\csname cvd@ext3.qg4b.fb.strict.pl\endcsname{166}
\expandafter\def\csname cv@ext3.qg4b.fb.strict.pt\endcsname{9.0}
\expandafter\def\csname cvn@ext3.qg4b.fb.strict.pt\endcsname{15}
\expandafter\def\csname cvd@ext3.qg4b.fb.strict.pt\endcsname{166}
\expandafter\def\csname cv@ext3.qg4b.fb.strict.ru\endcsname{8.4}
\expandafter\def\csname cvn@ext3.qg4b.fb.strict.ru\endcsname{14}
\expandafter\def\csname cvd@ext3.qg4b.fb.strict.ru\endcsname{166}
\expandafter\def\csname cv@ext3.qg4b.fb.strict.sv\endcsname{9.0}
\expandafter\def\csname cvn@ext3.qg4b.fb.strict.sv\endcsname{15}
\expandafter\def\csname cvd@ext3.qg4b.fb.strict.sv\endcsname{166}
\expandafter\def\csname cv@ext3.qg4b.fb.strict.th\endcsname{7.2}
\expandafter\def\csname cvn@ext3.qg4b.fb.strict.th\endcsname{12}
\expandafter\def\csname cvd@ext3.qg4b.fb.strict.th\endcsname{166}
\expandafter\def\csname cv@ext3.qg4b.fb.strict.zh\endcsname{8.4}
\expandafter\def\csname cvn@ext3.qg4b.fb.strict.zh\endcsname{14}
\expandafter\def\csname cvd@ext3.qg4b.fb.strict.zh\endcsname{166}
\expandafter\def\csname cv@ext3.qg4b.miss.loose.cs\endcsname{24.6}
\expandafter\def\csname cvn@ext3.qg4b.miss.loose.cs\endcsname{33}
\expandafter\def\csname cvd@ext3.qg4b.miss.loose.cs\endcsname{134}
\expandafter\def\csname cv@ext3.qg4b.miss.loose.d.cs\endcsname{6.0}
\expandafter\def\csname cvlo@ext3.qg4b.miss.loose.d.cs\endcsname{0.0}
\expandafter\def\csname cvhi@ext3.qg4b.miss.loose.d.cs\endcsname{11.9}
\expandafter\def\csname cv@ext3.qg4b.miss.loose.d.de\endcsname{9.0}
\expandafter\def\csname cvlo@ext3.qg4b.miss.loose.d.de\endcsname{2.2}
\expandafter\def\csname cvhi@ext3.qg4b.miss.loose.d.de\endcsname{15.7}
\expandafter\def\csname cv@ext3.qg4b.miss.loose.d.es\endcsname{8.2}
\expandafter\def\csname cvlo@ext3.qg4b.miss.loose.d.es\endcsname{1.5}
\expandafter\def\csname cvhi@ext3.qg4b.miss.loose.d.es\endcsname{14.9}
\expandafter\def\csname cv@ext3.qg4b.miss.loose.d.fr\endcsname{6.0}
\expandafter\def\csname cvlo@ext3.qg4b.miss.loose.d.fr\endcsname{0.7}
\expandafter\def\csname cvhi@ext3.qg4b.miss.loose.d.fr\endcsname{11.9}
\expandafter\def\csname cv@ext3.qg4b.miss.loose.d.it\endcsname{8.2}
\expandafter\def\csname cvlo@ext3.qg4b.miss.loose.d.it\endcsname{1.5}
\expandafter\def\csname cvhi@ext3.qg4b.miss.loose.d.it\endcsname{14.9}
\expandafter\def\csname cv@ext3.qg4b.miss.loose.d.ja\endcsname{13.4}
\expandafter\def\csname cvlo@ext3.qg4b.miss.loose.d.ja\endcsname{6.7}
\expandafter\def\csname cvhi@ext3.qg4b.miss.loose.d.ja\endcsname{20.9}
\expandafter\def\csname cv@ext3.qg4b.miss.loose.d.nl\endcsname{9.0}
\expandafter\def\csname cvlo@ext3.qg4b.miss.loose.d.nl\endcsname{3.0}
\expandafter\def\csname cvhi@ext3.qg4b.miss.loose.d.nl\endcsname{15.7}
\expandafter\def\csname cv@ext3.qg4b.miss.loose.d.pl\endcsname{10.4}
\expandafter\def\csname cvlo@ext3.qg4b.miss.loose.d.pl\endcsname{3.7}
\expandafter\def\csname cvhi@ext3.qg4b.miss.loose.d.pl\endcsname{17.2}
\expandafter\def\csname cv@ext3.qg4b.miss.loose.d.pt\endcsname{6.0}
\expandafter\def\csname cvlo@ext3.qg4b.miss.loose.d.pt\endcsname{0.0}
\expandafter\def\csname cvhi@ext3.qg4b.miss.loose.d.pt\endcsname{11.9}
\expandafter\def\csname cv@ext3.qg4b.miss.loose.d.ru\endcsname{5.2}
\expandafter\def\csname cvlo@ext3.qg4b.miss.loose.d.ru\endcsname{$-$0.7}
\expandafter\def\csname cvhi@ext3.qg4b.miss.loose.d.ru\endcsname{11.2}
\expandafter\def\csname cv@ext3.qg4b.miss.loose.d.sv\endcsname{6.0}
\expandafter\def\csname cvlo@ext3.qg4b.miss.loose.d.sv\endcsname{0.0}
\expandafter\def\csname cvhi@ext3.qg4b.miss.loose.d.sv\endcsname{12.7}
\expandafter\def\csname cv@ext3.qg4b.miss.loose.d.th\endcsname{11.2}
\expandafter\def\csname cvlo@ext3.qg4b.miss.loose.d.th\endcsname{5.2}
\expandafter\def\csname cvhi@ext3.qg4b.miss.loose.d.th\endcsname{17.9}
\expandafter\def\csname cv@ext3.qg4b.miss.loose.d.zh\endcsname{7.5}
\expandafter\def\csname cvlo@ext3.qg4b.miss.loose.d.zh\endcsname{1.5}
\expandafter\def\csname cvhi@ext3.qg4b.miss.loose.d.zh\endcsname{13.4}
\expandafter\def\csname cv@ext3.qg4b.miss.loose.de\endcsname{27.6}
\expandafter\def\csname cvn@ext3.qg4b.miss.loose.de\endcsname{37}
\expandafter\def\csname cvd@ext3.qg4b.miss.loose.de\endcsname{134}
\expandafter\def\csname cv@ext3.qg4b.miss.loose.en\endcsname{18.7}
\expandafter\def\csname cvn@ext3.qg4b.miss.loose.en\endcsname{25}
\expandafter\def\csname cvd@ext3.qg4b.miss.loose.en\endcsname{134}
\expandafter\def\csname cv@ext3.qg4b.miss.loose.es\endcsname{26.9}
\expandafter\def\csname cvn@ext3.qg4b.miss.loose.es\endcsname{36}
\expandafter\def\csname cvd@ext3.qg4b.miss.loose.es\endcsname{134}
\expandafter\def\csname cv@ext3.qg4b.miss.loose.fr\endcsname{24.6}
\expandafter\def\csname cvn@ext3.qg4b.miss.loose.fr\endcsname{33}
\expandafter\def\csname cvd@ext3.qg4b.miss.loose.fr\endcsname{134}
\expandafter\def\csname cv@ext3.qg4b.miss.loose.it\endcsname{26.9}
\expandafter\def\csname cvn@ext3.qg4b.miss.loose.it\endcsname{36}
\expandafter\def\csname cvd@ext3.qg4b.miss.loose.it\endcsname{134}
\expandafter\def\csname cv@ext3.qg4b.miss.loose.ja\endcsname{32.1}
\expandafter\def\csname cvn@ext3.qg4b.miss.loose.ja\endcsname{43}
\expandafter\def\csname cvd@ext3.qg4b.miss.loose.ja\endcsname{134}
\expandafter\def\csname cv@ext3.qg4b.miss.loose.max\endcsname{32.1}
\expandafter\def\csname cv@ext3.qg4b.miss.loose.n_equiv\endcsname{0}
\expandafter\def\csname cvd@ext3.qg4b.miss.loose.n_equiv\endcsname{13}
\expandafter\def\csname cv@ext3.qg4b.miss.loose.n_sig_higher\endcsname{3}
\expandafter\def\csname cv@ext3.qg4b.miss.loose.n_sig_lower\endcsname{0}
\expandafter\def\csname cv@ext3.qg4b.miss.loose.nl\endcsname{27.6}
\expandafter\def\csname cvn@ext3.qg4b.miss.loose.nl\endcsname{37}
\expandafter\def\csname cvd@ext3.qg4b.miss.loose.nl\endcsname{134}
\expandafter\def\csname cv@ext3.qg4b.miss.loose.pl\endcsname{29.1}
\expandafter\def\csname cvn@ext3.qg4b.miss.loose.pl\endcsname{39}
\expandafter\def\csname cvd@ext3.qg4b.miss.loose.pl\endcsname{134}
\expandafter\def\csname cv@ext3.qg4b.miss.loose.pt\endcsname{24.6}
\expandafter\def\csname cvn@ext3.qg4b.miss.loose.pt\endcsname{33}
\expandafter\def\csname cvd@ext3.qg4b.miss.loose.pt\endcsname{134}
\expandafter\def\csname cv@ext3.qg4b.miss.loose.ru\endcsname{23.9}
\expandafter\def\csname cvn@ext3.qg4b.miss.loose.ru\endcsname{32}
\expandafter\def\csname cvd@ext3.qg4b.miss.loose.ru\endcsname{134}
\expandafter\def\csname cv@ext3.qg4b.miss.loose.sv\endcsname{24.6}
\expandafter\def\csname cvn@ext3.qg4b.miss.loose.sv\endcsname{33}
\expandafter\def\csname cvd@ext3.qg4b.miss.loose.sv\endcsname{134}
\expandafter\def\csname cv@ext3.qg4b.miss.loose.th\endcsname{29.9}
\expandafter\def\csname cvn@ext3.qg4b.miss.loose.th\endcsname{40}
\expandafter\def\csname cvd@ext3.qg4b.miss.loose.th\endcsname{134}
\expandafter\def\csname cv@ext3.qg4b.miss.loose.zh\endcsname{26.1}
\expandafter\def\csname cvn@ext3.qg4b.miss.loose.zh\endcsname{35}
\expandafter\def\csname cvd@ext3.qg4b.miss.loose.zh\endcsname{134}
\expandafter\def\csname cv@ext3.qg4b.miss.strict.cs\endcsname{13.4}
\expandafter\def\csname cvn@ext3.qg4b.miss.strict.cs\endcsname{18}
\expandafter\def\csname cvd@ext3.qg4b.miss.strict.cs\endcsname{134}
\expandafter\def\csname cv@ext3.qg4b.miss.strict.d.cs\endcsname{3.0}
\expandafter\def\csname cvlo@ext3.qg4b.miss.strict.d.cs\endcsname{$-$0.7}
\expandafter\def\csname cvhi@ext3.qg4b.miss.strict.d.cs\endcsname{6.7}
\expandafter\def\csname cv@ext3.qg4b.miss.strict.d.de\endcsname{5.2}
\expandafter\def\csname cvlo@ext3.qg4b.miss.strict.d.de\endcsname{0.0}
\expandafter\def\csname cvhi@ext3.qg4b.miss.strict.d.de\endcsname{10.4}
\expandafter\def\csname cv@ext3.qg4b.miss.strict.d.es\endcsname{4.5}
\expandafter\def\csname cvlo@ext3.qg4b.miss.strict.d.es\endcsname{0.0}
\expandafter\def\csname cvhi@ext3.qg4b.miss.strict.d.es\endcsname{9.0}
\expandafter\def\csname cv@ext3.qg4b.miss.strict.d.fr\endcsname{4.5}
\expandafter\def\csname cvlo@ext3.qg4b.miss.strict.d.fr\endcsname{0.0}
\expandafter\def\csname cvhi@ext3.qg4b.miss.strict.d.fr\endcsname{9.7}
\expandafter\def\csname cv@ext3.qg4b.miss.strict.d.it\endcsname{6.7}
\expandafter\def\csname cvlo@ext3.qg4b.miss.strict.d.it\endcsname{1.5}
\expandafter\def\csname cvhi@ext3.qg4b.miss.strict.d.it\endcsname{11.9}
\expandafter\def\csname cv@ext3.qg4b.miss.strict.d.ja\endcsname{9.0}
\expandafter\def\csname cvlo@ext3.qg4b.miss.strict.d.ja\endcsname{3.7}
\expandafter\def\csname cvhi@ext3.qg4b.miss.strict.d.ja\endcsname{14.9}
\expandafter\def\csname cv@ext3.qg4b.miss.strict.d.nl\endcsname{6.7}
\expandafter\def\csname cvlo@ext3.qg4b.miss.strict.d.nl\endcsname{1.5}
\expandafter\def\csname cvhi@ext3.qg4b.miss.strict.d.nl\endcsname{11.9}
\expandafter\def\csname cv@ext3.qg4b.miss.strict.d.pl\endcsname{6.0}
\expandafter\def\csname cvlo@ext3.qg4b.miss.strict.d.pl\endcsname{1.5}
\expandafter\def\csname cvhi@ext3.qg4b.miss.strict.d.pl\endcsname{11.2}
\expandafter\def\csname cv@ext3.qg4b.miss.strict.d.pt\endcsname{4.5}
\expandafter\def\csname cvlo@ext3.qg4b.miss.strict.d.pt\endcsname{0.0}
\expandafter\def\csname cvhi@ext3.qg4b.miss.strict.d.pt\endcsname{9.0}
\expandafter\def\csname cv@ext3.qg4b.miss.strict.d.ru\endcsname{3.0}
\expandafter\def\csname cvlo@ext3.qg4b.miss.strict.d.ru\endcsname{$-$0.7}
\expandafter\def\csname cvhi@ext3.qg4b.miss.strict.d.ru\endcsname{7.5}
\expandafter\def\csname cv@ext3.qg4b.miss.strict.d.sv\endcsname{3.7}
\expandafter\def\csname cvlo@ext3.qg4b.miss.strict.d.sv\endcsname{$-$0.7}
\expandafter\def\csname cvhi@ext3.qg4b.miss.strict.d.sv\endcsname{8.2}
\expandafter\def\csname cv@ext3.qg4b.miss.strict.d.th\endcsname{4.5}
\expandafter\def\csname cvlo@ext3.qg4b.miss.strict.d.th\endcsname{0.0}
\expandafter\def\csname cvhi@ext3.qg4b.miss.strict.d.th\endcsname{9.0}
\expandafter\def\csname cv@ext3.qg4b.miss.strict.d.zh\endcsname{3.0}
\expandafter\def\csname cvlo@ext3.qg4b.miss.strict.d.zh\endcsname{$-$0.7}
\expandafter\def\csname cvhi@ext3.qg4b.miss.strict.d.zh\endcsname{7.5}
\expandafter\def\csname cv@ext3.qg4b.miss.strict.de\endcsname{15.7}
\expandafter\def\csname cvn@ext3.qg4b.miss.strict.de\endcsname{21}
\expandafter\def\csname cvd@ext3.qg4b.miss.strict.de\endcsname{134}
\expandafter\def\csname cv@ext3.qg4b.miss.strict.en\endcsname{10.4}
\expandafter\def\csname cvn@ext3.qg4b.miss.strict.en\endcsname{14}
\expandafter\def\csname cvd@ext3.qg4b.miss.strict.en\endcsname{134}
\expandafter\def\csname cv@ext3.qg4b.miss.strict.es\endcsname{14.9}
\expandafter\def\csname cvn@ext3.qg4b.miss.strict.es\endcsname{20}
\expandafter\def\csname cvd@ext3.qg4b.miss.strict.es\endcsname{134}
\expandafter\def\csname cv@ext3.qg4b.miss.strict.fr\endcsname{14.9}
\expandafter\def\csname cvn@ext3.qg4b.miss.strict.fr\endcsname{20}
\expandafter\def\csname cvd@ext3.qg4b.miss.strict.fr\endcsname{134}
\expandafter\def\csname cv@ext3.qg4b.miss.strict.it\endcsname{17.2}
\expandafter\def\csname cvn@ext3.qg4b.miss.strict.it\endcsname{23}
\expandafter\def\csname cvd@ext3.qg4b.miss.strict.it\endcsname{134}
\expandafter\def\csname cv@ext3.qg4b.miss.strict.ja\endcsname{19.4}
\expandafter\def\csname cvn@ext3.qg4b.miss.strict.ja\endcsname{26}
\expandafter\def\csname cvd@ext3.qg4b.miss.strict.ja\endcsname{134}
\expandafter\def\csname cv@ext3.qg4b.miss.strict.max\endcsname{19.4}
\expandafter\def\csname cv@ext3.qg4b.miss.strict.n_equiv\endcsname{0}
\expandafter\def\csname cvd@ext3.qg4b.miss.strict.n_equiv\endcsname{13}
\expandafter\def\csname cv@ext3.qg4b.miss.strict.n_sig_higher\endcsname{1}
\expandafter\def\csname cv@ext3.qg4b.miss.strict.n_sig_lower\endcsname{0}
\expandafter\def\csname cv@ext3.qg4b.miss.strict.nl\endcsname{17.2}
\expandafter\def\csname cvn@ext3.qg4b.miss.strict.nl\endcsname{23}
\expandafter\def\csname cvd@ext3.qg4b.miss.strict.nl\endcsname{134}
\expandafter\def\csname cv@ext3.qg4b.miss.strict.pl\endcsname{16.4}
\expandafter\def\csname cvn@ext3.qg4b.miss.strict.pl\endcsname{22}
\expandafter\def\csname cvd@ext3.qg4b.miss.strict.pl\endcsname{134}
\expandafter\def\csname cv@ext3.qg4b.miss.strict.pt\endcsname{14.9}
\expandafter\def\csname cvn@ext3.qg4b.miss.strict.pt\endcsname{20}
\expandafter\def\csname cvd@ext3.qg4b.miss.strict.pt\endcsname{134}
\expandafter\def\csname cv@ext3.qg4b.miss.strict.ru\endcsname{13.4}
\expandafter\def\csname cvn@ext3.qg4b.miss.strict.ru\endcsname{18}
\expandafter\def\csname cvd@ext3.qg4b.miss.strict.ru\endcsname{134}
\expandafter\def\csname cv@ext3.qg4b.miss.strict.sv\endcsname{14.2}
\expandafter\def\csname cvn@ext3.qg4b.miss.strict.sv\endcsname{19}
\expandafter\def\csname cvd@ext3.qg4b.miss.strict.sv\endcsname{134}
\expandafter\def\csname cv@ext3.qg4b.miss.strict.th\endcsname{14.9}
\expandafter\def\csname cvn@ext3.qg4b.miss.strict.th\endcsname{20}
\expandafter\def\csname cvd@ext3.qg4b.miss.strict.th\endcsname{134}
\expandafter\def\csname cv@ext3.qg4b.miss.strict.zh\endcsname{13.4}
\expandafter\def\csname cvn@ext3.qg4b.miss.strict.zh\endcsname{18}
\expandafter\def\csname cvd@ext3.qg4b.miss.strict.zh\endcsname{134}
\expandafter\def\csname cv@ext3.qg8b.fb.loose.cs\endcsname{3.6}
\expandafter\def\csname cvn@ext3.qg8b.fb.loose.cs\endcsname{6}
\expandafter\def\csname cvd@ext3.qg8b.fb.loose.cs\endcsname{166}
\expandafter\def\csname cv@ext3.qg8b.fb.loose.d.cs\endcsname{0.6}
\expandafter\def\csname cvlo@ext3.qg8b.fb.loose.d.cs\endcsname{0.0}
\expandafter\def\csname cvhi@ext3.qg8b.fb.loose.d.cs\endcsname{1.8}
\expandafter\def\csname cv@ext3.qg8b.fb.loose.d.de\endcsname{0.0}
\expandafter\def\csname cvlo@ext3.qg8b.fb.loose.d.de\endcsname{$-$1.8}
\expandafter\def\csname cvhi@ext3.qg8b.fb.loose.d.de\endcsname{1.8}
\expandafter\def\csname cv@ext3.qg8b.fb.loose.d.es\endcsname{0.0}
\expandafter\def\csname cvlo@ext3.qg8b.fb.loose.d.es\endcsname{0.0}
\expandafter\def\csname cvhi@ext3.qg8b.fb.loose.d.es\endcsname{0.0}
\expandafter\def\csname cv@ext3.qg8b.fb.loose.d.fr\endcsname{1.2}
\expandafter\def\csname cvlo@ext3.qg8b.fb.loose.d.fr\endcsname{$-$1.2}
\expandafter\def\csname cvhi@ext3.qg8b.fb.loose.d.fr\endcsname{3.6}
\expandafter\def\csname cv@ext3.qg8b.fb.loose.d.it\endcsname{0.6}
\expandafter\def\csname cvlo@ext3.qg8b.fb.loose.d.it\endcsname{0.0}
\expandafter\def\csname cvhi@ext3.qg8b.fb.loose.d.it\endcsname{1.8}
\expandafter\def\csname cv@ext3.qg8b.fb.loose.d.ja\endcsname{0.6}
\expandafter\def\csname cvlo@ext3.qg8b.fb.loose.d.ja\endcsname{$-$1.2}
\expandafter\def\csname cvhi@ext3.qg8b.fb.loose.d.ja\endcsname{3.0}
\expandafter\def\csname cv@ext3.qg8b.fb.loose.d.nl\endcsname{0.0}
\expandafter\def\csname cvlo@ext3.qg8b.fb.loose.d.nl\endcsname{0.0}
\expandafter\def\csname cvhi@ext3.qg8b.fb.loose.d.nl\endcsname{0.0}
\expandafter\def\csname cv@ext3.qg8b.fb.loose.d.pl\endcsname{$-$0.6}
\expandafter\def\csname cvlo@ext3.qg8b.fb.loose.d.pl\endcsname{$-$1.8}
\expandafter\def\csname cvhi@ext3.qg8b.fb.loose.d.pl\endcsname{0.0}
\expandafter\def\csname cv@ext3.qg8b.fb.loose.d.pt\endcsname{1.2}
\expandafter\def\csname cvlo@ext3.qg8b.fb.loose.d.pt\endcsname{0.0}
\expandafter\def\csname cvhi@ext3.qg8b.fb.loose.d.pt\endcsname{3.0}
\expandafter\def\csname cv@ext3.qg8b.fb.loose.d.ru\endcsname{1.2}
\expandafter\def\csname cvlo@ext3.qg8b.fb.loose.d.ru\endcsname{0.0}
\expandafter\def\csname cvhi@ext3.qg8b.fb.loose.d.ru\endcsname{3.0}
\expandafter\def\csname cv@ext3.qg8b.fb.loose.d.sv\endcsname{0.6}
\expandafter\def\csname cvlo@ext3.qg8b.fb.loose.d.sv\endcsname{$-$1.2}
\expandafter\def\csname cvhi@ext3.qg8b.fb.loose.d.sv\endcsname{3.0}
\expandafter\def\csname cv@ext3.qg8b.fb.loose.d.th\endcsname{$-$1.2}
\expandafter\def\csname cvlo@ext3.qg8b.fb.loose.d.th\endcsname{$-$3.0}
\expandafter\def\csname cvhi@ext3.qg8b.fb.loose.d.th\endcsname{0.0}
\expandafter\def\csname cv@ext3.qg8b.fb.loose.d.zh\endcsname{$-$1.2}
\expandafter\def\csname cvlo@ext3.qg8b.fb.loose.d.zh\endcsname{$-$3.0}
\expandafter\def\csname cvhi@ext3.qg8b.fb.loose.d.zh\endcsname{0.0}
\expandafter\def\csname cv@ext3.qg8b.fb.loose.de\endcsname{3.0}
\expandafter\def\csname cvn@ext3.qg8b.fb.loose.de\endcsname{5}
\expandafter\def\csname cvd@ext3.qg8b.fb.loose.de\endcsname{166}
\expandafter\def\csname cv@ext3.qg8b.fb.loose.en\endcsname{3.0}
\expandafter\def\csname cvn@ext3.qg8b.fb.loose.en\endcsname{5}
\expandafter\def\csname cvd@ext3.qg8b.fb.loose.en\endcsname{166}
\expandafter\def\csname cv@ext3.qg8b.fb.loose.es\endcsname{3.0}
\expandafter\def\csname cvn@ext3.qg8b.fb.loose.es\endcsname{5}
\expandafter\def\csname cvd@ext3.qg8b.fb.loose.es\endcsname{166}
\expandafter\def\csname cv@ext3.qg8b.fb.loose.fr\endcsname{4.2}
\expandafter\def\csname cvn@ext3.qg8b.fb.loose.fr\endcsname{7}
\expandafter\def\csname cvd@ext3.qg8b.fb.loose.fr\endcsname{166}
\expandafter\def\csname cv@ext3.qg8b.fb.loose.it\endcsname{3.6}
\expandafter\def\csname cvn@ext3.qg8b.fb.loose.it\endcsname{6}
\expandafter\def\csname cvd@ext3.qg8b.fb.loose.it\endcsname{166}
\expandafter\def\csname cv@ext3.qg8b.fb.loose.ja\endcsname{3.6}
\expandafter\def\csname cvn@ext3.qg8b.fb.loose.ja\endcsname{6}
\expandafter\def\csname cvd@ext3.qg8b.fb.loose.ja\endcsname{166}
\expandafter\def\csname cv@ext3.qg8b.fb.loose.max\endcsname{4.2}
\expandafter\def\csname cv@ext3.qg8b.fb.loose.n_equiv\endcsname{6}
\expandafter\def\csname cvd@ext3.qg8b.fb.loose.n_equiv\endcsname{13}
\expandafter\def\csname cv@ext3.qg8b.fb.loose.n_sig_higher\endcsname{0}
\expandafter\def\csname cv@ext3.qg8b.fb.loose.n_sig_lower\endcsname{0}
\expandafter\def\csname cv@ext3.qg8b.fb.loose.nl\endcsname{3.0}
\expandafter\def\csname cvn@ext3.qg8b.fb.loose.nl\endcsname{5}
\expandafter\def\csname cvd@ext3.qg8b.fb.loose.nl\endcsname{166}
\expandafter\def\csname cv@ext3.qg8b.fb.loose.pl\endcsname{2.4}
\expandafter\def\csname cvn@ext3.qg8b.fb.loose.pl\endcsname{4}
\expandafter\def\csname cvd@ext3.qg8b.fb.loose.pl\endcsname{166}
\expandafter\def\csname cv@ext3.qg8b.fb.loose.pt\endcsname{4.2}
\expandafter\def\csname cvn@ext3.qg8b.fb.loose.pt\endcsname{7}
\expandafter\def\csname cvd@ext3.qg8b.fb.loose.pt\endcsname{166}
\expandafter\def\csname cv@ext3.qg8b.fb.loose.ru\endcsname{4.2}
\expandafter\def\csname cvn@ext3.qg8b.fb.loose.ru\endcsname{7}
\expandafter\def\csname cvd@ext3.qg8b.fb.loose.ru\endcsname{166}
\expandafter\def\csname cv@ext3.qg8b.fb.loose.sv\endcsname{3.6}
\expandafter\def\csname cvn@ext3.qg8b.fb.loose.sv\endcsname{6}
\expandafter\def\csname cvd@ext3.qg8b.fb.loose.sv\endcsname{166}
\expandafter\def\csname cv@ext3.qg8b.fb.loose.th\endcsname{1.8}
\expandafter\def\csname cvn@ext3.qg8b.fb.loose.th\endcsname{3}
\expandafter\def\csname cvd@ext3.qg8b.fb.loose.th\endcsname{166}
\expandafter\def\csname cv@ext3.qg8b.fb.loose.zh\endcsname{1.8}
\expandafter\def\csname cvn@ext3.qg8b.fb.loose.zh\endcsname{3}
\expandafter\def\csname cvd@ext3.qg8b.fb.loose.zh\endcsname{166}
\expandafter\def\csname cv@ext3.qg8b.fb.strict.cs\endcsname{8.4}
\expandafter\def\csname cvn@ext3.qg8b.fb.strict.cs\endcsname{14}
\expandafter\def\csname cvd@ext3.qg8b.fb.strict.cs\endcsname{166}
\expandafter\def\csname cv@ext3.qg8b.fb.strict.d.cs\endcsname{2.4}
\expandafter\def\csname cvlo@ext3.qg8b.fb.strict.d.cs\endcsname{0.0}
\expandafter\def\csname cvhi@ext3.qg8b.fb.strict.d.cs\endcsname{5.4}
\expandafter\def\csname cv@ext3.qg8b.fb.strict.d.de\endcsname{0.0}
\expandafter\def\csname cvlo@ext3.qg8b.fb.strict.d.de\endcsname{$-$2.4}
\expandafter\def\csname cvhi@ext3.qg8b.fb.strict.d.de\endcsname{2.4}
\expandafter\def\csname cv@ext3.qg8b.fb.strict.d.es\endcsname{0.0}
\expandafter\def\csname cvlo@ext3.qg8b.fb.strict.d.es\endcsname{$-$2.4}
\expandafter\def\csname cvhi@ext3.qg8b.fb.strict.d.es\endcsname{2.4}
\expandafter\def\csname cv@ext3.qg8b.fb.strict.d.fr\endcsname{1.2}
\expandafter\def\csname cvlo@ext3.qg8b.fb.strict.d.fr\endcsname{$-$1.2}
\expandafter\def\csname cvhi@ext3.qg8b.fb.strict.d.fr\endcsname{3.6}
\expandafter\def\csname cv@ext3.qg8b.fb.strict.d.it\endcsname{1.8}
\expandafter\def\csname cvlo@ext3.qg8b.fb.strict.d.it\endcsname{$-$0.6}
\expandafter\def\csname cvhi@ext3.qg8b.fb.strict.d.it\endcsname{4.8}
\expandafter\def\csname cv@ext3.qg8b.fb.strict.d.ja\endcsname{3.0}
\expandafter\def\csname cvlo@ext3.qg8b.fb.strict.d.ja\endcsname{$-$0.6}
\expandafter\def\csname cvhi@ext3.qg8b.fb.strict.d.ja\endcsname{6.6}
\expandafter\def\csname cv@ext3.qg8b.fb.strict.d.nl\endcsname{1.2}
\expandafter\def\csname cvlo@ext3.qg8b.fb.strict.d.nl\endcsname{$-$1.8}
\expandafter\def\csname cvhi@ext3.qg8b.fb.strict.d.nl\endcsname{4.2}
\expandafter\def\csname cv@ext3.qg8b.fb.strict.d.pl\endcsname{2.4}
\expandafter\def\csname cvlo@ext3.qg8b.fb.strict.d.pl\endcsname{$-$0.6}
\expandafter\def\csname cvhi@ext3.qg8b.fb.strict.d.pl\endcsname{6.0}
\expandafter\def\csname cv@ext3.qg8b.fb.strict.d.pt\endcsname{1.2}
\expandafter\def\csname cvlo@ext3.qg8b.fb.strict.d.pt\endcsname{0.0}
\expandafter\def\csname cvhi@ext3.qg8b.fb.strict.d.pt\endcsname{3.0}
\expandafter\def\csname cv@ext3.qg8b.fb.strict.d.ru\endcsname{0.6}
\expandafter\def\csname cvlo@ext3.qg8b.fb.strict.d.ru\endcsname{$-$1.8}
\expandafter\def\csname cvhi@ext3.qg8b.fb.strict.d.ru\endcsname{3.0}
\expandafter\def\csname cv@ext3.qg8b.fb.strict.d.sv\endcsname{3.0}
\expandafter\def\csname cvlo@ext3.qg8b.fb.strict.d.sv\endcsname{0.0}
\expandafter\def\csname cvhi@ext3.qg8b.fb.strict.d.sv\endcsname{6.0}
\expandafter\def\csname cv@ext3.qg8b.fb.strict.d.th\endcsname{3.0}
\expandafter\def\csname cvlo@ext3.qg8b.fb.strict.d.th\endcsname{0.0}
\expandafter\def\csname cvhi@ext3.qg8b.fb.strict.d.th\endcsname{6.0}
\expandafter\def\csname cv@ext3.qg8b.fb.strict.d.zh\endcsname{0.0}
\expandafter\def\csname cvlo@ext3.qg8b.fb.strict.d.zh\endcsname{$-$2.4}
\expandafter\def\csname cvhi@ext3.qg8b.fb.strict.d.zh\endcsname{2.4}
\expandafter\def\csname cv@ext3.qg8b.fb.strict.de\endcsname{6.0}
\expandafter\def\csname cvn@ext3.qg8b.fb.strict.de\endcsname{10}
\expandafter\def\csname cvd@ext3.qg8b.fb.strict.de\endcsname{166}
\expandafter\def\csname cv@ext3.qg8b.fb.strict.en\endcsname{6.0}
\expandafter\def\csname cvn@ext3.qg8b.fb.strict.en\endcsname{10}
\expandafter\def\csname cvd@ext3.qg8b.fb.strict.en\endcsname{166}
\expandafter\def\csname cv@ext3.qg8b.fb.strict.es\endcsname{6.0}
\expandafter\def\csname cvn@ext3.qg8b.fb.strict.es\endcsname{10}
\expandafter\def\csname cvd@ext3.qg8b.fb.strict.es\endcsname{166}
\expandafter\def\csname cv@ext3.qg8b.fb.strict.fr\endcsname{7.2}
\expandafter\def\csname cvn@ext3.qg8b.fb.strict.fr\endcsname{12}
\expandafter\def\csname cvd@ext3.qg8b.fb.strict.fr\endcsname{166}
\expandafter\def\csname cv@ext3.qg8b.fb.strict.it\endcsname{7.8}
\expandafter\def\csname cvn@ext3.qg8b.fb.strict.it\endcsname{13}
\expandafter\def\csname cvd@ext3.qg8b.fb.strict.it\endcsname{166}
\expandafter\def\csname cv@ext3.qg8b.fb.strict.ja\endcsname{9.0}
\expandafter\def\csname cvn@ext3.qg8b.fb.strict.ja\endcsname{15}
\expandafter\def\csname cvd@ext3.qg8b.fb.strict.ja\endcsname{166}
\expandafter\def\csname cv@ext3.qg8b.fb.strict.max\endcsname{9.0}
\expandafter\def\csname cv@ext3.qg8b.fb.strict.n_equiv\endcsname{3}
\expandafter\def\csname cvd@ext3.qg8b.fb.strict.n_equiv\endcsname{13}
\expandafter\def\csname cv@ext3.qg8b.fb.strict.n_sig_higher\endcsname{0}
\expandafter\def\csname cv@ext3.qg8b.fb.strict.n_sig_lower\endcsname{0}
\expandafter\def\csname cv@ext3.qg8b.fb.strict.nl\endcsname{7.2}
\expandafter\def\csname cvn@ext3.qg8b.fb.strict.nl\endcsname{12}
\expandafter\def\csname cvd@ext3.qg8b.fb.strict.nl\endcsname{166}
\expandafter\def\csname cv@ext3.qg8b.fb.strict.pl\endcsname{8.4}
\expandafter\def\csname cvn@ext3.qg8b.fb.strict.pl\endcsname{14}
\expandafter\def\csname cvd@ext3.qg8b.fb.strict.pl\endcsname{166}
\expandafter\def\csname cv@ext3.qg8b.fb.strict.pt\endcsname{7.2}
\expandafter\def\csname cvn@ext3.qg8b.fb.strict.pt\endcsname{12}
\expandafter\def\csname cvd@ext3.qg8b.fb.strict.pt\endcsname{166}
\expandafter\def\csname cv@ext3.qg8b.fb.strict.ru\endcsname{6.6}
\expandafter\def\csname cvn@ext3.qg8b.fb.strict.ru\endcsname{11}
\expandafter\def\csname cvd@ext3.qg8b.fb.strict.ru\endcsname{166}
\expandafter\def\csname cv@ext3.qg8b.fb.strict.sv\endcsname{9.0}
\expandafter\def\csname cvn@ext3.qg8b.fb.strict.sv\endcsname{15}
\expandafter\def\csname cvd@ext3.qg8b.fb.strict.sv\endcsname{166}
\expandafter\def\csname cv@ext3.qg8b.fb.strict.th\endcsname{9.0}
\expandafter\def\csname cvn@ext3.qg8b.fb.strict.th\endcsname{15}
\expandafter\def\csname cvd@ext3.qg8b.fb.strict.th\endcsname{166}
\expandafter\def\csname cv@ext3.qg8b.fb.strict.zh\endcsname{6.0}
\expandafter\def\csname cvn@ext3.qg8b.fb.strict.zh\endcsname{10}
\expandafter\def\csname cvd@ext3.qg8b.fb.strict.zh\endcsname{166}
\expandafter\def\csname cv@ext3.qg8b.miss.loose.cs\endcsname{23.9}
\expandafter\def\csname cvn@ext3.qg8b.miss.loose.cs\endcsname{32}
\expandafter\def\csname cvd@ext3.qg8b.miss.loose.cs\endcsname{134}
\expandafter\def\csname cv@ext3.qg8b.miss.loose.d.cs\endcsname{5.2}
\expandafter\def\csname cvlo@ext3.qg8b.miss.loose.d.cs\endcsname{0.0}
\expandafter\def\csname cvhi@ext3.qg8b.miss.loose.d.cs\endcsname{11.2}
\expandafter\def\csname cv@ext3.qg8b.miss.loose.d.de\endcsname{7.5}
\expandafter\def\csname cvlo@ext3.qg8b.miss.loose.d.de\endcsname{1.5}
\expandafter\def\csname cvhi@ext3.qg8b.miss.loose.d.de\endcsname{14.2}
\expandafter\def\csname cv@ext3.qg8b.miss.loose.d.es\endcsname{3.7}
\expandafter\def\csname cvlo@ext3.qg8b.miss.loose.d.es\endcsname{$-$2.2}
\expandafter\def\csname cvhi@ext3.qg8b.miss.loose.d.es\endcsname{9.7}
\expandafter\def\csname cv@ext3.qg8b.miss.loose.d.fr\endcsname{4.5}
\expandafter\def\csname cvlo@ext3.qg8b.miss.loose.d.fr\endcsname{$-$1.5}
\expandafter\def\csname cvhi@ext3.qg8b.miss.loose.d.fr\endcsname{10.5}
\expandafter\def\csname cv@ext3.qg8b.miss.loose.d.it\endcsname{6.0}
\expandafter\def\csname cvlo@ext3.qg8b.miss.loose.d.it\endcsname{0.0}
\expandafter\def\csname cvhi@ext3.qg8b.miss.loose.d.it\endcsname{11.9}
\expandafter\def\csname cv@ext3.qg8b.miss.loose.d.ja\endcsname{9.0}
\expandafter\def\csname cvlo@ext3.qg8b.miss.loose.d.ja\endcsname{3.0}
\expandafter\def\csname cvhi@ext3.qg8b.miss.loose.d.ja\endcsname{14.9}
\expandafter\def\csname cv@ext3.qg8b.miss.loose.d.nl\endcsname{7.5}
\expandafter\def\csname cvlo@ext3.qg8b.miss.loose.d.nl\endcsname{2.2}
\expandafter\def\csname cvhi@ext3.qg8b.miss.loose.d.nl\endcsname{13.4}
\expandafter\def\csname cv@ext3.qg8b.miss.loose.d.pl\endcsname{11.2}
\expandafter\def\csname cvlo@ext3.qg8b.miss.loose.d.pl\endcsname{5.2}
\expandafter\def\csname cvhi@ext3.qg8b.miss.loose.d.pl\endcsname{17.2}
\expandafter\def\csname cv@ext3.qg8b.miss.loose.d.pt\endcsname{4.5}
\expandafter\def\csname cvlo@ext3.qg8b.miss.loose.d.pt\endcsname{$-$0.7}
\expandafter\def\csname cvhi@ext3.qg8b.miss.loose.d.pt\endcsname{9.7}
\expandafter\def\csname cv@ext3.qg8b.miss.loose.d.ru\endcsname{3.7}
\expandafter\def\csname cvlo@ext3.qg8b.miss.loose.d.ru\endcsname{$-$1.5}
\expandafter\def\csname cvhi@ext3.qg8b.miss.loose.d.ru\endcsname{9.0}
\expandafter\def\csname cv@ext3.qg8b.miss.loose.d.sv\endcsname{6.7}
\expandafter\def\csname cvlo@ext3.qg8b.miss.loose.d.sv\endcsname{0.7}
\expandafter\def\csname cvhi@ext3.qg8b.miss.loose.d.sv\endcsname{12.7}
\expandafter\def\csname cv@ext3.qg8b.miss.loose.d.th\endcsname{9.0}
\expandafter\def\csname cvlo@ext3.qg8b.miss.loose.d.th\endcsname{3.0}
\expandafter\def\csname cvhi@ext3.qg8b.miss.loose.d.th\endcsname{14.9}
\expandafter\def\csname cv@ext3.qg8b.miss.loose.d.zh\endcsname{8.2}
\expandafter\def\csname cvlo@ext3.qg8b.miss.loose.d.zh\endcsname{3.0}
\expandafter\def\csname cvhi@ext3.qg8b.miss.loose.d.zh\endcsname{14.2}
\expandafter\def\csname cv@ext3.qg8b.miss.loose.de\endcsname{26.1}
\expandafter\def\csname cvn@ext3.qg8b.miss.loose.de\endcsname{35}
\expandafter\def\csname cvd@ext3.qg8b.miss.loose.de\endcsname{134}
\expandafter\def\csname cv@ext3.qg8b.miss.loose.en\endcsname{18.7}
\expandafter\def\csname cvn@ext3.qg8b.miss.loose.en\endcsname{25}
\expandafter\def\csname cvd@ext3.qg8b.miss.loose.en\endcsname{134}
\expandafter\def\csname cv@ext3.qg8b.miss.loose.es\endcsname{22.4}
\expandafter\def\csname cvn@ext3.qg8b.miss.loose.es\endcsname{30}
\expandafter\def\csname cvd@ext3.qg8b.miss.loose.es\endcsname{134}
\expandafter\def\csname cv@ext3.qg8b.miss.loose.fr\endcsname{23.1}
\expandafter\def\csname cvn@ext3.qg8b.miss.loose.fr\endcsname{31}
\expandafter\def\csname cvd@ext3.qg8b.miss.loose.fr\endcsname{134}
\expandafter\def\csname cv@ext3.qg8b.miss.loose.it\endcsname{24.6}
\expandafter\def\csname cvn@ext3.qg8b.miss.loose.it\endcsname{33}
\expandafter\def\csname cvd@ext3.qg8b.miss.loose.it\endcsname{134}
\expandafter\def\csname cv@ext3.qg8b.miss.loose.ja\endcsname{27.6}
\expandafter\def\csname cvn@ext3.qg8b.miss.loose.ja\endcsname{37}
\expandafter\def\csname cvd@ext3.qg8b.miss.loose.ja\endcsname{134}
\expandafter\def\csname cv@ext3.qg8b.miss.loose.max\endcsname{29.9}
\expandafter\def\csname cv@ext3.qg8b.miss.loose.n_equiv\endcsname{0}
\expandafter\def\csname cvd@ext3.qg8b.miss.loose.n_equiv\endcsname{13}
\expandafter\def\csname cv@ext3.qg8b.miss.loose.n_sig_higher\endcsname{4}
\expandafter\def\csname cv@ext3.qg8b.miss.loose.n_sig_lower\endcsname{0}
\expandafter\def\csname cv@ext3.qg8b.miss.loose.nl\endcsname{26.1}
\expandafter\def\csname cvn@ext3.qg8b.miss.loose.nl\endcsname{35}
\expandafter\def\csname cvd@ext3.qg8b.miss.loose.nl\endcsname{134}
\expandafter\def\csname cv@ext3.qg8b.miss.loose.pl\endcsname{29.9}
\expandafter\def\csname cvn@ext3.qg8b.miss.loose.pl\endcsname{40}
\expandafter\def\csname cvd@ext3.qg8b.miss.loose.pl\endcsname{134}
\expandafter\def\csname cv@ext3.qg8b.miss.loose.pt\endcsname{23.1}
\expandafter\def\csname cvn@ext3.qg8b.miss.loose.pt\endcsname{31}
\expandafter\def\csname cvd@ext3.qg8b.miss.loose.pt\endcsname{134}
\expandafter\def\csname cv@ext3.qg8b.miss.loose.ru\endcsname{22.4}
\expandafter\def\csname cvn@ext3.qg8b.miss.loose.ru\endcsname{30}
\expandafter\def\csname cvd@ext3.qg8b.miss.loose.ru\endcsname{134}
\expandafter\def\csname cv@ext3.qg8b.miss.loose.sv\endcsname{25.4}
\expandafter\def\csname cvn@ext3.qg8b.miss.loose.sv\endcsname{34}
\expandafter\def\csname cvd@ext3.qg8b.miss.loose.sv\endcsname{134}
\expandafter\def\csname cv@ext3.qg8b.miss.loose.th\endcsname{27.6}
\expandafter\def\csname cvn@ext3.qg8b.miss.loose.th\endcsname{37}
\expandafter\def\csname cvd@ext3.qg8b.miss.loose.th\endcsname{134}
\expandafter\def\csname cv@ext3.qg8b.miss.loose.zh\endcsname{26.9}
\expandafter\def\csname cvn@ext3.qg8b.miss.loose.zh\endcsname{36}
\expandafter\def\csname cvd@ext3.qg8b.miss.loose.zh\endcsname{134}
\expandafter\def\csname cv@ext3.qg8b.miss.strict.cs\endcsname{14.2}
\expandafter\def\csname cvn@ext3.qg8b.miss.strict.cs\endcsname{19}
\expandafter\def\csname cvd@ext3.qg8b.miss.strict.cs\endcsname{134}
\expandafter\def\csname cv@ext3.qg8b.miss.strict.d.cs\endcsname{2.2}
\expandafter\def\csname cvlo@ext3.qg8b.miss.strict.d.cs\endcsname{$-$1.5}
\expandafter\def\csname cvhi@ext3.qg8b.miss.strict.d.cs\endcsname{6.0}
\expandafter\def\csname cv@ext3.qg8b.miss.strict.d.de\endcsname{3.7}
\expandafter\def\csname cvlo@ext3.qg8b.miss.strict.d.de\endcsname{$-$0.7}
\expandafter\def\csname cvhi@ext3.qg8b.miss.strict.d.de\endcsname{8.2}
\expandafter\def\csname cv@ext3.qg8b.miss.strict.d.es\endcsname{3.0}
\expandafter\def\csname cvlo@ext3.qg8b.miss.strict.d.es\endcsname{0.0}
\expandafter\def\csname cvhi@ext3.qg8b.miss.strict.d.es\endcsname{6.7}
\expandafter\def\csname cv@ext3.qg8b.miss.strict.d.fr\endcsname{3.7}
\expandafter\def\csname cvlo@ext3.qg8b.miss.strict.d.fr\endcsname{0.0}
\expandafter\def\csname cvhi@ext3.qg8b.miss.strict.d.fr\endcsname{7.5}
\expandafter\def\csname cv@ext3.qg8b.miss.strict.d.it\endcsname{6.0}
\expandafter\def\csname cvlo@ext3.qg8b.miss.strict.d.it\endcsname{1.5}
\expandafter\def\csname cvhi@ext3.qg8b.miss.strict.d.it\endcsname{10.4}
\expandafter\def\csname cv@ext3.qg8b.miss.strict.d.ja\endcsname{6.0}
\expandafter\def\csname cvlo@ext3.qg8b.miss.strict.d.ja\endcsname{1.5}
\expandafter\def\csname cvhi@ext3.qg8b.miss.strict.d.ja\endcsname{10.4}
\expandafter\def\csname cv@ext3.qg8b.miss.strict.d.nl\endcsname{5.2}
\expandafter\def\csname cvlo@ext3.qg8b.miss.strict.d.nl\endcsname{1.5}
\expandafter\def\csname cvhi@ext3.qg8b.miss.strict.d.nl\endcsname{9.7}
\expandafter\def\csname cv@ext3.qg8b.miss.strict.d.pl\endcsname{6.0}
\expandafter\def\csname cvlo@ext3.qg8b.miss.strict.d.pl\endcsname{1.5}
\expandafter\def\csname cvhi@ext3.qg8b.miss.strict.d.pl\endcsname{10.4}
\expandafter\def\csname cv@ext3.qg8b.miss.strict.d.pt\endcsname{3.0}
\expandafter\def\csname cvlo@ext3.qg8b.miss.strict.d.pt\endcsname{$-$0.7}
\expandafter\def\csname cvhi@ext3.qg8b.miss.strict.d.pt\endcsname{7.5}
\expandafter\def\csname cv@ext3.qg8b.miss.strict.d.ru\endcsname{3.0}
\expandafter\def\csname cvlo@ext3.qg8b.miss.strict.d.ru\endcsname{$-$0.7}
\expandafter\def\csname cvhi@ext3.qg8b.miss.strict.d.ru\endcsname{7.5}
\expandafter\def\csname cv@ext3.qg8b.miss.strict.d.sv\endcsname{5.2}
\expandafter\def\csname cvlo@ext3.qg8b.miss.strict.d.sv\endcsname{0.7}
\expandafter\def\csname cvhi@ext3.qg8b.miss.strict.d.sv\endcsname{10.4}
\expandafter\def\csname cv@ext3.qg8b.miss.strict.d.th\endcsname{3.7}
\expandafter\def\csname cvlo@ext3.qg8b.miss.strict.d.th\endcsname{$-$0.7}
\expandafter\def\csname cvhi@ext3.qg8b.miss.strict.d.th\endcsname{8.2}
\expandafter\def\csname cv@ext3.qg8b.miss.strict.d.zh\endcsname{3.0}
\expandafter\def\csname cvlo@ext3.qg8b.miss.strict.d.zh\endcsname{0.0}
\expandafter\def\csname cvhi@ext3.qg8b.miss.strict.d.zh\endcsname{6.7}
\expandafter\def\csname cv@ext3.qg8b.miss.strict.de\endcsname{15.7}
\expandafter\def\csname cvn@ext3.qg8b.miss.strict.de\endcsname{21}
\expandafter\def\csname cvd@ext3.qg8b.miss.strict.de\endcsname{134}
\expandafter\def\csname cv@ext3.qg8b.miss.strict.en\endcsname{11.9}
\expandafter\def\csname cvn@ext3.qg8b.miss.strict.en\endcsname{16}
\expandafter\def\csname cvd@ext3.qg8b.miss.strict.en\endcsname{134}
\expandafter\def\csname cv@ext3.qg8b.miss.strict.es\endcsname{14.9}
\expandafter\def\csname cvn@ext3.qg8b.miss.strict.es\endcsname{20}
\expandafter\def\csname cvd@ext3.qg8b.miss.strict.es\endcsname{134}
\expandafter\def\csname cv@ext3.qg8b.miss.strict.fr\endcsname{15.7}
\expandafter\def\csname cvn@ext3.qg8b.miss.strict.fr\endcsname{21}
\expandafter\def\csname cvd@ext3.qg8b.miss.strict.fr\endcsname{134}
\expandafter\def\csname cv@ext3.qg8b.miss.strict.it\endcsname{17.9}
\expandafter\def\csname cvn@ext3.qg8b.miss.strict.it\endcsname{24}
\expandafter\def\csname cvd@ext3.qg8b.miss.strict.it\endcsname{134}
\expandafter\def\csname cv@ext3.qg8b.miss.strict.ja\endcsname{17.9}
\expandafter\def\csname cvn@ext3.qg8b.miss.strict.ja\endcsname{24}
\expandafter\def\csname cvd@ext3.qg8b.miss.strict.ja\endcsname{134}
\expandafter\def\csname cv@ext3.qg8b.miss.strict.max\endcsname{17.9}
\expandafter\def\csname cv@ext3.qg8b.miss.strict.n_equiv\endcsname{0}
\expandafter\def\csname cvd@ext3.qg8b.miss.strict.n_equiv\endcsname{13}
\expandafter\def\csname cv@ext3.qg8b.miss.strict.n_sig_higher\endcsname{0}
\expandafter\def\csname cv@ext3.qg8b.miss.strict.n_sig_lower\endcsname{0}
\expandafter\def\csname cv@ext3.qg8b.miss.strict.nl\endcsname{17.2}
\expandafter\def\csname cvn@ext3.qg8b.miss.strict.nl\endcsname{23}
\expandafter\def\csname cvd@ext3.qg8b.miss.strict.nl\endcsname{134}
\expandafter\def\csname cv@ext3.qg8b.miss.strict.pl\endcsname{17.9}
\expandafter\def\csname cvn@ext3.qg8b.miss.strict.pl\endcsname{24}
\expandafter\def\csname cvd@ext3.qg8b.miss.strict.pl\endcsname{134}
\expandafter\def\csname cv@ext3.qg8b.miss.strict.pt\endcsname{14.9}
\expandafter\def\csname cvn@ext3.qg8b.miss.strict.pt\endcsname{20}
\expandafter\def\csname cvd@ext3.qg8b.miss.strict.pt\endcsname{134}
\expandafter\def\csname cv@ext3.qg8b.miss.strict.ru\endcsname{14.9}
\expandafter\def\csname cvn@ext3.qg8b.miss.strict.ru\endcsname{20}
\expandafter\def\csname cvd@ext3.qg8b.miss.strict.ru\endcsname{134}
\expandafter\def\csname cv@ext3.qg8b.miss.strict.sv\endcsname{17.2}
\expandafter\def\csname cvn@ext3.qg8b.miss.strict.sv\endcsname{23}
\expandafter\def\csname cvd@ext3.qg8b.miss.strict.sv\endcsname{134}
\expandafter\def\csname cv@ext3.qg8b.miss.strict.th\endcsname{15.7}
\expandafter\def\csname cvn@ext3.qg8b.miss.strict.th\endcsname{21}
\expandafter\def\csname cvd@ext3.qg8b.miss.strict.th\endcsname{134}
\expandafter\def\csname cv@ext3.qg8b.miss.strict.zh\endcsname{14.9}
\expandafter\def\csname cvn@ext3.qg8b.miss.strict.zh\endcsname{20}
\expandafter\def\csname cvd@ext3.qg8b.miss.strict.zh\endcsname{134}
\expandafter\def\csname cv@ext4.pg.all.defer.arb\endcsname{0.0}
\expandafter\def\csname cvn@ext4.pg.all.defer.arb\endcsname{0}
\expandafter\def\csname cvd@ext4.pg.all.defer.arb\endcsname{900}
\expandafter\def\csname cv@ext4.pg.all.defer.eng\endcsname{0.0}
\expandafter\def\csname cvn@ext4.pg.all.defer.eng\endcsname{0}
\expandafter\def\csname cvd@ext4.pg.all.defer.eng\endcsname{987}
\expandafter\def\csname cv@ext4.pg.all.defer.fra\endcsname{0.0}
\expandafter\def\csname cvn@ext4.pg.all.defer.fra\endcsname{0}
\expandafter\def\csname cvd@ext4.pg.all.defer.fra\endcsname{813}
\expandafter\def\csname cv@ext4.pg.all.defer.hin\endcsname{0.0}
\expandafter\def\csname cvn@ext4.pg.all.defer.hin\endcsname{0}
\expandafter\def\csname cvd@ext4.pg.all.defer.hin\endcsname{915}
\expandafter\def\csname cv@ext4.pg.all.defer.rus\endcsname{0.0}
\expandafter\def\csname cvn@ext4.pg.all.defer.rus\endcsname{0}
\expandafter\def\csname cvd@ext4.pg.all.defer.rus\endcsname{1{,}007}
\expandafter\def\csname cv@ext4.pg.all.defer.spa\endcsname{0.0}
\expandafter\def\csname cvn@ext4.pg.all.defer.spa\endcsname{0}
\expandafter\def\csname cvd@ext4.pg.all.defer.spa\endcsname{782}
\expandafter\def\csname cv@ext4.pg.all.defer.srp\endcsname{0.0}
\expandafter\def\csname cvn@ext4.pg.all.defer.srp\endcsname{0}
\expandafter\def\csname cvd@ext4.pg.all.defer.srp\endcsname{1{,}006}
\expandafter\def\csname cv@ext4.pg.all.defer.tgl\endcsname{0.0}
\expandafter\def\csname cvn@ext4.pg.all.defer.tgl\endcsname{0}
\expandafter\def\csname cvd@ext4.pg.all.defer.tgl\endcsname{1{,}009}
\expandafter\def\csname cv@ext4.pg.all.loose.arb\endcsname{14.7}
\expandafter\def\csname cvn@ext4.pg.all.loose.arb\endcsname{132}
\expandafter\def\csname cvd@ext4.pg.all.loose.arb\endcsname{900}
\expandafter\def\csname cvlo@ext4.pg.all.loose.arb\endcsname{12.5}
\expandafter\def\csname cvhi@ext4.pg.all.loose.arb\endcsname{17.1}
\expandafter\def\csname cv@ext4.pg.all.loose.eng\endcsname{10.6}
\expandafter\def\csname cvn@ext4.pg.all.loose.eng\endcsname{105}
\expandafter\def\csname cvd@ext4.pg.all.loose.eng\endcsname{987}
\expandafter\def\csname cvlo@ext4.pg.all.loose.eng\endcsname{8.9}
\expandafter\def\csname cvhi@ext4.pg.all.loose.eng\endcsname{12.7}
\expandafter\def\csname cv@ext4.pg.all.loose.fra\endcsname{8.6}
\expandafter\def\csname cvn@ext4.pg.all.loose.fra\endcsname{70}
\expandafter\def\csname cvd@ext4.pg.all.loose.fra\endcsname{813}
\expandafter\def\csname cvlo@ext4.pg.all.loose.fra\endcsname{6.9}
\expandafter\def\csname cvhi@ext4.pg.all.loose.fra\endcsname{10.7}
\expandafter\def\csname cv@ext4.pg.all.loose.hin\endcsname{10.9}
\expandafter\def\csname cvn@ext4.pg.all.loose.hin\endcsname{100}
\expandafter\def\csname cvd@ext4.pg.all.loose.hin\endcsname{915}
\expandafter\def\csname cvlo@ext4.pg.all.loose.hin\endcsname{9.1}
\expandafter\def\csname cvhi@ext4.pg.all.loose.hin\endcsname{13.1}
\expandafter\def\csname cv@ext4.pg.all.loose.rus\endcsname{7.6}
\expandafter\def\csname cvn@ext4.pg.all.loose.rus\endcsname{77}
\expandafter\def\csname cvd@ext4.pg.all.loose.rus\endcsname{1{,}007}
\expandafter\def\csname cvlo@ext4.pg.all.loose.rus\endcsname{6.2}
\expandafter\def\csname cvhi@ext4.pg.all.loose.rus\endcsname{9.5}
\expandafter\def\csname cv@ext4.pg.all.loose.spa\endcsname{4.7}
\expandafter\def\csname cvn@ext4.pg.all.loose.spa\endcsname{37}
\expandafter\def\csname cvd@ext4.pg.all.loose.spa\endcsname{782}
\expandafter\def\csname cvlo@ext4.pg.all.loose.spa\endcsname{3.5}
\expandafter\def\csname cvhi@ext4.pg.all.loose.spa\endcsname{6.5}
\expandafter\def\csname cv@ext4.pg.all.loose.srp\endcsname{16.7}
\expandafter\def\csname cvn@ext4.pg.all.loose.srp\endcsname{168}
\expandafter\def\csname cvd@ext4.pg.all.loose.srp\endcsname{1{,}006}
\expandafter\def\csname cvlo@ext4.pg.all.loose.srp\endcsname{14.5}
\expandafter\def\csname cvhi@ext4.pg.all.loose.srp\endcsname{19.1}
\expandafter\def\csname cv@ext4.pg.all.loose.tgl\endcsname{31.3}
\expandafter\def\csname cvn@ext4.pg.all.loose.tgl\endcsname{316}
\expandafter\def\csname cvd@ext4.pg.all.loose.tgl\endcsname{1{,}009}
\expandafter\def\csname cvlo@ext4.pg.all.loose.tgl\endcsname{28.5}
\expandafter\def\csname cvhi@ext4.pg.all.loose.tgl\endcsname{34.2}
\expandafter\def\csname cv@ext4.pg.all.strict.arb\endcsname{14.7}
\expandafter\def\csname cvn@ext4.pg.all.strict.arb\endcsname{132}
\expandafter\def\csname cvd@ext4.pg.all.strict.arb\endcsname{900}
\expandafter\def\csname cvlo@ext4.pg.all.strict.arb\endcsname{12.5}
\expandafter\def\csname cvhi@ext4.pg.all.strict.arb\endcsname{17.1}
\expandafter\def\csname cv@ext4.pg.all.strict.eng\endcsname{10.6}
\expandafter\def\csname cvn@ext4.pg.all.strict.eng\endcsname{105}
\expandafter\def\csname cvd@ext4.pg.all.strict.eng\endcsname{987}
\expandafter\def\csname cvlo@ext4.pg.all.strict.eng\endcsname{8.9}
\expandafter\def\csname cvhi@ext4.pg.all.strict.eng\endcsname{12.7}
\expandafter\def\csname cv@ext4.pg.all.strict.fra\endcsname{8.6}
\expandafter\def\csname cvn@ext4.pg.all.strict.fra\endcsname{70}
\expandafter\def\csname cvd@ext4.pg.all.strict.fra\endcsname{813}
\expandafter\def\csname cvlo@ext4.pg.all.strict.fra\endcsname{6.9}
\expandafter\def\csname cvhi@ext4.pg.all.strict.fra\endcsname{10.7}
\expandafter\def\csname cv@ext4.pg.all.strict.hin\endcsname{10.9}
\expandafter\def\csname cvn@ext4.pg.all.strict.hin\endcsname{100}
\expandafter\def\csname cvd@ext4.pg.all.strict.hin\endcsname{915}
\expandafter\def\csname cvlo@ext4.pg.all.strict.hin\endcsname{9.1}
\expandafter\def\csname cvhi@ext4.pg.all.strict.hin\endcsname{13.1}
\expandafter\def\csname cv@ext4.pg.all.strict.rus\endcsname{7.6}
\expandafter\def\csname cvn@ext4.pg.all.strict.rus\endcsname{77}
\expandafter\def\csname cvd@ext4.pg.all.strict.rus\endcsname{1{,}007}
\expandafter\def\csname cvlo@ext4.pg.all.strict.rus\endcsname{6.2}
\expandafter\def\csname cvhi@ext4.pg.all.strict.rus\endcsname{9.5}
\expandafter\def\csname cv@ext4.pg.all.strict.spa\endcsname{4.7}
\expandafter\def\csname cvn@ext4.pg.all.strict.spa\endcsname{37}
\expandafter\def\csname cvd@ext4.pg.all.strict.spa\endcsname{782}
\expandafter\def\csname cvlo@ext4.pg.all.strict.spa\endcsname{3.5}
\expandafter\def\csname cvhi@ext4.pg.all.strict.spa\endcsname{6.5}
\expandafter\def\csname cv@ext4.pg.all.strict.srp\endcsname{16.7}
\expandafter\def\csname cvn@ext4.pg.all.strict.srp\endcsname{168}
\expandafter\def\csname cvd@ext4.pg.all.strict.srp\endcsname{1{,}006}
\expandafter\def\csname cvlo@ext4.pg.all.strict.srp\endcsname{14.5}
\expandafter\def\csname cvhi@ext4.pg.all.strict.srp\endcsname{19.1}
\expandafter\def\csname cv@ext4.pg.all.strict.tgl\endcsname{31.3}
\expandafter\def\csname cvn@ext4.pg.all.strict.tgl\endcsname{316}
\expandafter\def\csname cvd@ext4.pg.all.strict.tgl\endcsname{1{,}009}
\expandafter\def\csname cvlo@ext4.pg.all.strict.tgl\endcsname{28.5}
\expandafter\def\csname cvhi@ext4.pg.all.strict.tgl\endcsname{34.2}
\expandafter\def\csname cv@ext4.pg.revmiss.e10.arb\endcsname{3.5}
\expandafter\def\csname cv@ext4.pg.revmiss.e10.eng\endcsname{0.9}
\expandafter\def\csname cv@ext4.pg.revmiss.e10.fra\endcsname{2.2}
\expandafter\def\csname cv@ext4.pg.revmiss.e10.hin\endcsname{4.8}
\expandafter\def\csname cv@ext4.pg.revmiss.e10.rus\endcsname{0.8}
\expandafter\def\csname cv@ext4.pg.revmiss.e10.spa\endcsname{0.8}
\expandafter\def\csname cv@ext4.pg.revmiss.e10.srp\endcsname{6.8}
\expandafter\def\csname cv@ext4.pg.revmiss.e10.tgl\endcsname{14.5}
\expandafter\def\csname cv@ext4.pg.revmiss.e25.arb\endcsname{3.5}
\expandafter\def\csname cv@ext4.pg.revmiss.e25.eng\endcsname{0.9}
\expandafter\def\csname cv@ext4.pg.revmiss.e25.fra\endcsname{2.2}
\expandafter\def\csname cv@ext4.pg.revmiss.e25.hin\endcsname{4.8}
\expandafter\def\csname cv@ext4.pg.revmiss.e25.rus\endcsname{0.8}
\expandafter\def\csname cv@ext4.pg.revmiss.e25.spa\endcsname{0.8}
\expandafter\def\csname cv@ext4.pg.revmiss.e25.srp\endcsname{6.8}
\expandafter\def\csname cv@ext4.pg.revmiss.e25.tgl\endcsname{14.5}
\expandafter\def\csname cv@ext4.pg.revmiss.e5.arb\endcsname{3.5}
\expandafter\def\csname cv@ext4.pg.revmiss.e5.eng\endcsname{0.9}
\expandafter\def\csname cv@ext4.pg.revmiss.e5.fra\endcsname{2.2}
\expandafter\def\csname cv@ext4.pg.revmiss.e5.hin\endcsname{4.8}
\expandafter\def\csname cv@ext4.pg.revmiss.e5.rus\endcsname{0.8}
\expandafter\def\csname cv@ext4.pg.revmiss.e5.spa\endcsname{0.8}
\expandafter\def\csname cv@ext4.pg.revmiss.e5.srp\endcsname{6.8}
\expandafter\def\csname cv@ext4.pg.revmiss.e5.tgl\endcsname{14.5}
\expandafter\def\csname cv@ext4.pg.std.kept.arb\endcsname{96.3}
\expandafter\def\csname cv@ext4.pg.std.kept.eng\endcsname{100}
\expandafter\def\csname cv@ext4.pg.std.kept.fra\endcsname{100}
\expandafter\def\csname cv@ext4.pg.std.kept.hin\endcsname{100}
\expandafter\def\csname cv@ext4.pg.std.kept.rus\endcsname{100}
\expandafter\def\csname cv@ext4.pg.std.kept.spa\endcsname{100}
\expandafter\def\csname cv@ext4.pg.std.kept.srp\endcsname{100}
\expandafter\def\csname cv@ext4.pg.std.kept.tgl\endcsname{100}
\expandafter\def\csname cv@ext4.pg.std.loose.arb\endcsname{2.4}
\expandafter\def\csname cvlo@ext4.pg.std.loose.arb\endcsname{1.5}
\expandafter\def\csname cvhi@ext4.pg.std.loose.arb\endcsname{3.5}
\expandafter\def\csname cv@ext4.pg.std.loose.arb.en_same\endcsname{0.8}
\expandafter\def\csname cv@ext4.pg.std.loose.eng\endcsname{0.9}
\expandafter\def\csname cvlo@ext4.pg.std.loose.eng\endcsname{0.3}
\expandafter\def\csname cvhi@ext4.pg.std.loose.eng\endcsname{1.6}
\expandafter\def\csname cv@ext4.pg.std.loose.eng.en_same\endcsname{0.9}
\expandafter\def\csname cv@ext4.pg.std.loose.fra\endcsname{2.4}
\expandafter\def\csname cvlo@ext4.pg.std.loose.fra\endcsname{1.3}
\expandafter\def\csname cvhi@ext4.pg.std.loose.fra\endcsname{3.8}
\expandafter\def\csname cv@ext4.pg.std.loose.fra.en_same\endcsname{0.9}
\expandafter\def\csname cv@ext4.pg.std.loose.hin\endcsname{4.2}
\expandafter\def\csname cvlo@ext4.pg.std.loose.hin\endcsname{2.9}
\expandafter\def\csname cvhi@ext4.pg.std.loose.hin\endcsname{5.6}
\expandafter\def\csname cv@ext4.pg.std.loose.hin.en_same\endcsname{0.9}
\expandafter\def\csname cv@ext4.pg.std.loose.rus\endcsname{1.8}
\expandafter\def\csname cvlo@ext4.pg.std.loose.rus\endcsname{0.4}
\expandafter\def\csname cvhi@ext4.pg.std.loose.rus\endcsname{3.5}
\expandafter\def\csname cv@ext4.pg.std.loose.rus.en_same\endcsname{0.9}
\expandafter\def\csname cv@ext4.pg.std.loose.spa\endcsname{0.9}
\expandafter\def\csname cvlo@ext4.pg.std.loose.spa\endcsname{0.1}
\expandafter\def\csname cvhi@ext4.pg.std.loose.spa\endcsname{1.8}
\expandafter\def\csname cv@ext4.pg.std.loose.spa.en_same\endcsname{0.9}
\expandafter\def\csname cv@ext4.pg.std.loose.srp\endcsname{5.7}
\expandafter\def\csname cvlo@ext4.pg.std.loose.srp\endcsname{4.0}
\expandafter\def\csname cvhi@ext4.pg.std.loose.srp\endcsname{7.5}
\expandafter\def\csname cv@ext4.pg.std.loose.srp.en_same\endcsname{0.9}
\expandafter\def\csname cv@ext4.pg.std.loose.tgl\endcsname{15.5}
\expandafter\def\csname cvlo@ext4.pg.std.loose.tgl\endcsname{12.3}
\expandafter\def\csname cvhi@ext4.pg.std.loose.tgl\endcsname{18.7}
\expandafter\def\csname cv@ext4.pg.std.loose.tgl.en_same\endcsname{0.9}
\expandafter\def\csname cv@ext4.pg.std.strict.arb\endcsname{2.4}
\expandafter\def\csname cvlo@ext4.pg.std.strict.arb\endcsname{1.4}
\expandafter\def\csname cvhi@ext4.pg.std.strict.arb\endcsname{3.6}
\expandafter\def\csname cv@ext4.pg.std.strict.arb.en_same\endcsname{0.8}
\expandafter\def\csname cv@ext4.pg.std.strict.eng\endcsname{0.9}
\expandafter\def\csname cvlo@ext4.pg.std.strict.eng\endcsname{0.3}
\expandafter\def\csname cvhi@ext4.pg.std.strict.eng\endcsname{1.6}
\expandafter\def\csname cv@ext4.pg.std.strict.eng.en_same\endcsname{0.9}
\expandafter\def\csname cv@ext4.pg.std.strict.fra\endcsname{2.4}
\expandafter\def\csname cvlo@ext4.pg.std.strict.fra\endcsname{1.3}
\expandafter\def\csname cvhi@ext4.pg.std.strict.fra\endcsname{3.8}
\expandafter\def\csname cv@ext4.pg.std.strict.fra.en_same\endcsname{0.9}
\expandafter\def\csname cv@ext4.pg.std.strict.hin\endcsname{4.2}
\expandafter\def\csname cvlo@ext4.pg.std.strict.hin\endcsname{2.9}
\expandafter\def\csname cvhi@ext4.pg.std.strict.hin\endcsname{5.6}
\expandafter\def\csname cv@ext4.pg.std.strict.hin.en_same\endcsname{0.9}
\expandafter\def\csname cv@ext4.pg.std.strict.rus\endcsname{1.8}
\expandafter\def\csname cvlo@ext4.pg.std.strict.rus\endcsname{0.4}
\expandafter\def\csname cvhi@ext4.pg.std.strict.rus\endcsname{3.5}
\expandafter\def\csname cv@ext4.pg.std.strict.rus.en_same\endcsname{0.9}
\expandafter\def\csname cv@ext4.pg.std.strict.spa\endcsname{0.9}
\expandafter\def\csname cvlo@ext4.pg.std.strict.spa\endcsname{0.1}
\expandafter\def\csname cvhi@ext4.pg.std.strict.spa\endcsname{1.9}
\expandafter\def\csname cv@ext4.pg.std.strict.spa.en_same\endcsname{0.9}
\expandafter\def\csname cv@ext4.pg.std.strict.srp\endcsname{5.7}
\expandafter\def\csname cvlo@ext4.pg.std.strict.srp\endcsname{4.0}
\expandafter\def\csname cvhi@ext4.pg.std.strict.srp\endcsname{7.4}
\expandafter\def\csname cv@ext4.pg.std.strict.srp.en_same\endcsname{0.9}
\expandafter\def\csname cv@ext4.pg.std.strict.tgl\endcsname{15.5}
\expandafter\def\csname cvlo@ext4.pg.std.strict.tgl\endcsname{12.4}
\expandafter\def\csname cvhi@ext4.pg.std.strict.tgl\endcsname{18.9}
\expandafter\def\csname cv@ext4.pg.std.strict.tgl.en_same\endcsname{0.9}
\expandafter\def\csname cv@ext4.qg0p6b.all.defer.arb\endcsname{34.1}
\expandafter\def\csname cvn@ext4.qg0p6b.all.defer.arb\endcsname{307}
\expandafter\def\csname cvd@ext4.qg0p6b.all.defer.arb\endcsname{900}
\expandafter\def\csname cv@ext4.qg0p6b.all.defer.eng\endcsname{19.3}
\expandafter\def\csname cvn@ext4.qg0p6b.all.defer.eng\endcsname{190}
\expandafter\def\csname cvd@ext4.qg0p6b.all.defer.eng\endcsname{987}
\expandafter\def\csname cv@ext4.qg0p6b.all.defer.fra\endcsname{12.9}
\expandafter\def\csname cvn@ext4.qg0p6b.all.defer.fra\endcsname{105}
\expandafter\def\csname cvd@ext4.qg0p6b.all.defer.fra\endcsname{813}
\expandafter\def\csname cv@ext4.qg0p6b.all.defer.hin\endcsname{28.7}
\expandafter\def\csname cvn@ext4.qg0p6b.all.defer.hin\endcsname{263}
\expandafter\def\csname cvd@ext4.qg0p6b.all.defer.hin\endcsname{915}
\expandafter\def\csname cv@ext4.qg0p6b.all.defer.rus\endcsname{12.0}
\expandafter\def\csname cvn@ext4.qg0p6b.all.defer.rus\endcsname{121}
\expandafter\def\csname cvd@ext4.qg0p6b.all.defer.rus\endcsname{1{,}007}
\expandafter\def\csname cv@ext4.qg0p6b.all.defer.spa\endcsname{12.8}
\expandafter\def\csname cvn@ext4.qg0p6b.all.defer.spa\endcsname{100}
\expandafter\def\csname cvd@ext4.qg0p6b.all.defer.spa\endcsname{782}
\expandafter\def\csname cv@ext4.qg0p6b.all.defer.srp\endcsname{34.0}
\expandafter\def\csname cvn@ext4.qg0p6b.all.defer.srp\endcsname{342}
\expandafter\def\csname cvd@ext4.qg0p6b.all.defer.srp\endcsname{1{,}006}
\expandafter\def\csname cv@ext4.qg0p6b.all.defer.tgl\endcsname{34.5}
\expandafter\def\csname cvn@ext4.qg0p6b.all.defer.tgl\endcsname{348}
\expandafter\def\csname cvd@ext4.qg0p6b.all.defer.tgl\endcsname{1{,}009}
\expandafter\def\csname cv@ext4.qg0p6b.all.loose.arb\endcsname{49.2}
\expandafter\def\csname cvn@ext4.qg0p6b.all.loose.arb\endcsname{443}
\expandafter\def\csname cvd@ext4.qg0p6b.all.loose.arb\endcsname{900}
\expandafter\def\csname cvlo@ext4.qg0p6b.all.loose.arb\endcsname{46.0}
\expandafter\def\csname cvhi@ext4.qg0p6b.all.loose.arb\endcsname{52.5}
\expandafter\def\csname cv@ext4.qg0p6b.all.loose.eng\endcsname{28.4}
\expandafter\def\csname cvn@ext4.qg0p6b.all.loose.eng\endcsname{280}
\expandafter\def\csname cvd@ext4.qg0p6b.all.loose.eng\endcsname{987}
\expandafter\def\csname cvlo@ext4.qg0p6b.all.loose.eng\endcsname{25.6}
\expandafter\def\csname cvhi@ext4.qg0p6b.all.loose.eng\endcsname{31.3}
\expandafter\def\csname cv@ext4.qg0p6b.all.loose.fra\endcsname{18.8}
\expandafter\def\csname cvn@ext4.qg0p6b.all.loose.fra\endcsname{153}
\expandafter\def\csname cvd@ext4.qg0p6b.all.loose.fra\endcsname{813}
\expandafter\def\csname cvlo@ext4.qg0p6b.all.loose.fra\endcsname{16.3}
\expandafter\def\csname cvhi@ext4.qg0p6b.all.loose.fra\endcsname{21.7}
\expandafter\def\csname cv@ext4.qg0p6b.all.loose.hin\endcsname{44.7}
\expandafter\def\csname cvn@ext4.qg0p6b.all.loose.hin\endcsname{409}
\expandafter\def\csname cvd@ext4.qg0p6b.all.loose.hin\endcsname{915}
\expandafter\def\csname cvlo@ext4.qg0p6b.all.loose.hin\endcsname{41.5}
\expandafter\def\csname cvhi@ext4.qg0p6b.all.loose.hin\endcsname{47.9}
\expandafter\def\csname cv@ext4.qg0p6b.all.loose.rus\endcsname{19.7}
\expandafter\def\csname cvn@ext4.qg0p6b.all.loose.rus\endcsname{198}
\expandafter\def\csname cvd@ext4.qg0p6b.all.loose.rus\endcsname{1{,}007}
\expandafter\def\csname cvlo@ext4.qg0p6b.all.loose.rus\endcsname{17.3}
\expandafter\def\csname cvhi@ext4.qg0p6b.all.loose.rus\endcsname{22.2}
\expandafter\def\csname cv@ext4.qg0p6b.all.loose.spa\endcsname{20.3}
\expandafter\def\csname cvn@ext4.qg0p6b.all.loose.spa\endcsname{159}
\expandafter\def\csname cvd@ext4.qg0p6b.all.loose.spa\endcsname{782}
\expandafter\def\csname cvlo@ext4.qg0p6b.all.loose.spa\endcsname{17.7}
\expandafter\def\csname cvhi@ext4.qg0p6b.all.loose.spa\endcsname{23.3}
\expandafter\def\csname cv@ext4.qg0p6b.all.loose.srp\endcsname{54.6}
\expandafter\def\csname cvn@ext4.qg0p6b.all.loose.srp\endcsname{549}
\expandafter\def\csname cvd@ext4.qg0p6b.all.loose.srp\endcsname{1{,}006}
\expandafter\def\csname cvlo@ext4.qg0p6b.all.loose.srp\endcsname{51.5}
\expandafter\def\csname cvhi@ext4.qg0p6b.all.loose.srp\endcsname{57.6}
\expandafter\def\csname cv@ext4.qg0p6b.all.loose.tgl\endcsname{73.6}
\expandafter\def\csname cvn@ext4.qg0p6b.all.loose.tgl\endcsname{743}
\expandafter\def\csname cvd@ext4.qg0p6b.all.loose.tgl\endcsname{1{,}009}
\expandafter\def\csname cvlo@ext4.qg0p6b.all.loose.tgl\endcsname{70.8}
\expandafter\def\csname cvhi@ext4.qg0p6b.all.loose.tgl\endcsname{76.3}
\expandafter\def\csname cv@ext4.qg0p6b.all.strict.arb\endcsname{15.1}
\expandafter\def\csname cvn@ext4.qg0p6b.all.strict.arb\endcsname{136}
\expandafter\def\csname cvd@ext4.qg0p6b.all.strict.arb\endcsname{900}
\expandafter\def\csname cvlo@ext4.qg0p6b.all.strict.arb\endcsname{12.9}
\expandafter\def\csname cvhi@ext4.qg0p6b.all.strict.arb\endcsname{17.6}
\expandafter\def\csname cv@ext4.qg0p6b.all.strict.eng\endcsname{9.1}
\expandafter\def\csname cvn@ext4.qg0p6b.all.strict.eng\endcsname{90}
\expandafter\def\csname cvd@ext4.qg0p6b.all.strict.eng\endcsname{987}
\expandafter\def\csname cvlo@ext4.qg0p6b.all.strict.eng\endcsname{7.5}
\expandafter\def\csname cvhi@ext4.qg0p6b.all.strict.eng\endcsname{11.1}
\expandafter\def\csname cv@ext4.qg0p6b.all.strict.fra\endcsname{5.9}
\expandafter\def\csname cvn@ext4.qg0p6b.all.strict.fra\endcsname{48}
\expandafter\def\csname cvd@ext4.qg0p6b.all.strict.fra\endcsname{813}
\expandafter\def\csname cvlo@ext4.qg0p6b.all.strict.fra\endcsname{4.5}
\expandafter\def\csname cvhi@ext4.qg0p6b.all.strict.fra\endcsname{7.7}
\expandafter\def\csname cv@ext4.qg0p6b.all.strict.hin\endcsname{16.0}
\expandafter\def\csname cvn@ext4.qg0p6b.all.strict.hin\endcsname{146}
\expandafter\def\csname cvd@ext4.qg0p6b.all.strict.hin\endcsname{915}
\expandafter\def\csname cvlo@ext4.qg0p6b.all.strict.hin\endcsname{13.7}
\expandafter\def\csname cvhi@ext4.qg0p6b.all.strict.hin\endcsname{18.5}
\expandafter\def\csname cv@ext4.qg0p6b.all.strict.rus\endcsname{7.6}
\expandafter\def\csname cvn@ext4.qg0p6b.all.strict.rus\endcsname{77}
\expandafter\def\csname cvd@ext4.qg0p6b.all.strict.rus\endcsname{1{,}007}
\expandafter\def\csname cvlo@ext4.qg0p6b.all.strict.rus\endcsname{6.2}
\expandafter\def\csname cvhi@ext4.qg0p6b.all.strict.rus\endcsname{9.5}
\expandafter\def\csname cv@ext4.qg0p6b.all.strict.spa\endcsname{7.5}
\expandafter\def\csname cvn@ext4.qg0p6b.all.strict.spa\endcsname{59}
\expandafter\def\csname cvd@ext4.qg0p6b.all.strict.spa\endcsname{782}
\expandafter\def\csname cvlo@ext4.qg0p6b.all.strict.spa\endcsname{5.9}
\expandafter\def\csname cvhi@ext4.qg0p6b.all.strict.spa\endcsname{9.6}
\expandafter\def\csname cv@ext4.qg0p6b.all.strict.srp\endcsname{20.6}
\expandafter\def\csname cvn@ext4.qg0p6b.all.strict.srp\endcsname{207}
\expandafter\def\csname cvd@ext4.qg0p6b.all.strict.srp\endcsname{1{,}006}
\expandafter\def\csname cvlo@ext4.qg0p6b.all.strict.srp\endcsname{18.2}
\expandafter\def\csname cvhi@ext4.qg0p6b.all.strict.srp\endcsname{23.2}
\expandafter\def\csname cv@ext4.qg0p6b.all.strict.tgl\endcsname{39.1}
\expandafter\def\csname cvn@ext4.qg0p6b.all.strict.tgl\endcsname{395}
\expandafter\def\csname cvd@ext4.qg0p6b.all.strict.tgl\endcsname{1{,}009}
\expandafter\def\csname cvlo@ext4.qg0p6b.all.strict.tgl\endcsname{36.2}
\expandafter\def\csname cvhi@ext4.qg0p6b.all.strict.tgl\endcsname{42.2}
\expandafter\def\csname cv@ext4.qg0p6b.revmiss.e10.arb\endcsname{11.2}
\expandafter\def\csname cv@ext4.qg0p6b.revmiss.e10.eng\endcsname{3.1}
\expandafter\def\csname cv@ext4.qg0p6b.revmiss.e10.fra\endcsname{1.8}
\expandafter\def\csname cv@ext4.qg0p6b.revmiss.e10.hin\endcsname{14.1}
\expandafter\def\csname cv@ext4.qg0p6b.revmiss.e10.rus\endcsname{4.1}
\expandafter\def\csname cv@ext4.qg0p6b.revmiss.e10.spa\endcsname{4.4}
\expandafter\def\csname cv@ext4.qg0p6b.revmiss.e10.srp\endcsname{16.4}
\expandafter\def\csname cv@ext4.qg0p6b.revmiss.e10.tgl\endcsname{34.4}
\expandafter\def\csname cv@ext4.qg0p6b.revmiss.e25.arb\endcsname{15.5}
\expandafter\def\csname cv@ext4.qg0p6b.revmiss.e25.eng\endcsname{4.8}
\expandafter\def\csname cv@ext4.qg0p6b.revmiss.e25.fra\endcsname{3.1}
\expandafter\def\csname cv@ext4.qg0p6b.revmiss.e25.hin\endcsname{18.2}
\expandafter\def\csname cv@ext4.qg0p6b.revmiss.e25.rus\endcsname{5.2}
\expandafter\def\csname cv@ext4.qg0p6b.revmiss.e25.spa\endcsname{5.6}
\expandafter\def\csname cv@ext4.qg0p6b.revmiss.e25.srp\endcsname{20.9}
\expandafter\def\csname cv@ext4.qg0p6b.revmiss.e25.tgl\endcsname{39.5}
\expandafter\def\csname cv@ext4.qg0p6b.revmiss.e5.arb\endcsname{9.8}
\expandafter\def\csname cv@ext4.qg0p6b.revmiss.e5.eng\endcsname{2.5}
\expandafter\def\csname cv@ext4.qg0p6b.revmiss.e5.fra\endcsname{1.4}
\expandafter\def\csname cv@ext4.qg0p6b.revmiss.e5.hin\endcsname{12.8}
\expandafter\def\csname cv@ext4.qg0p6b.revmiss.e5.rus\endcsname{3.7}
\expandafter\def\csname cv@ext4.qg0p6b.revmiss.e5.spa\endcsname{4.0}
\expandafter\def\csname cv@ext4.qg0p6b.revmiss.e5.srp\endcsname{14.9}
\expandafter\def\csname cv@ext4.qg0p6b.revmiss.e5.tgl\endcsname{32.7}
\expandafter\def\csname cv@ext4.qg0p6b.std.kept.arb\endcsname{96.3}
\expandafter\def\csname cv@ext4.qg0p6b.std.kept.eng\endcsname{100}
\expandafter\def\csname cv@ext4.qg0p6b.std.kept.fra\endcsname{100}
\expandafter\def\csname cv@ext4.qg0p6b.std.kept.hin\endcsname{100}
\expandafter\def\csname cv@ext4.qg0p6b.std.kept.rus\endcsname{100}
\expandafter\def\csname cv@ext4.qg0p6b.std.kept.spa\endcsname{100}
\expandafter\def\csname cv@ext4.qg0p6b.std.kept.srp\endcsname{100}
\expandafter\def\csname cv@ext4.qg0p6b.std.kept.tgl\endcsname{100}
\expandafter\def\csname cv@ext4.qg0p6b.std.loose.arb\endcsname{38.8}
\expandafter\def\csname cvlo@ext4.qg0p6b.std.loose.arb\endcsname{32.4}
\expandafter\def\csname cvhi@ext4.qg0p6b.std.loose.arb\endcsname{44.9}
\expandafter\def\csname cv@ext4.qg0p6b.std.loose.arb.en_same\endcsname{12.4}
\expandafter\def\csname cv@ext4.qg0p6b.std.loose.eng\endcsname{13.6}
\expandafter\def\csname cvlo@ext4.qg0p6b.std.loose.eng\endcsname{11.1}
\expandafter\def\csname cvhi@ext4.qg0p6b.std.loose.eng\endcsname{16.1}
\expandafter\def\csname cv@ext4.qg0p6b.std.loose.eng.en_same\endcsname{13.6}
\expandafter\def\csname cv@ext4.qg0p6b.std.loose.fra\endcsname{10.0}
\expandafter\def\csname cvlo@ext4.qg0p6b.std.loose.fra\endcsname{7.6}
\expandafter\def\csname cvhi@ext4.qg0p6b.std.loose.fra\endcsname{12.5}
\expandafter\def\csname cv@ext4.qg0p6b.std.loose.fra.en_same\endcsname{13.6}
\expandafter\def\csname cv@ext4.qg0p6b.std.loose.hin\endcsname{38.3}
\expandafter\def\csname cvlo@ext4.qg0p6b.std.loose.hin\endcsname{34.7}
\expandafter\def\csname cvhi@ext4.qg0p6b.std.loose.hin\endcsname{41.8}
\expandafter\def\csname cv@ext4.qg0p6b.std.loose.hin.en_same\endcsname{13.6}
\expandafter\def\csname cv@ext4.qg0p6b.std.loose.rus\endcsname{13.6}
\expandafter\def\csname cvlo@ext4.qg0p6b.std.loose.rus\endcsname{10.8}
\expandafter\def\csname cvhi@ext4.qg0p6b.std.loose.rus\endcsname{16.7}
\expandafter\def\csname cv@ext4.qg0p6b.std.loose.rus.en_same\endcsname{13.6}
\expandafter\def\csname cv@ext4.qg0p6b.std.loose.spa\endcsname{13.8}
\expandafter\def\csname cvlo@ext4.qg0p6b.std.loose.spa\endcsname{10.8}
\expandafter\def\csname cvhi@ext4.qg0p6b.std.loose.spa\endcsname{17.0}
\expandafter\def\csname cv@ext4.qg0p6b.std.loose.spa.en_same\endcsname{13.6}
\expandafter\def\csname cv@ext4.qg0p6b.std.loose.srp\endcsname{40.5}
\expandafter\def\csname cvlo@ext4.qg0p6b.std.loose.srp\endcsname{36.5}
\expandafter\def\csname cvhi@ext4.qg0p6b.std.loose.srp\endcsname{44.4}
\expandafter\def\csname cv@ext4.qg0p6b.std.loose.srp.en_same\endcsname{13.6}
\expandafter\def\csname cv@ext4.qg0p6b.std.loose.tgl\endcsname{69.0}
\expandafter\def\csname cvlo@ext4.qg0p6b.std.loose.tgl\endcsname{64.7}
\expandafter\def\csname cvhi@ext4.qg0p6b.std.loose.tgl\endcsname{73.3}
\expandafter\def\csname cv@ext4.qg0p6b.std.loose.tgl.en_same\endcsname{13.6}
\expandafter\def\csname cv@ext4.qg0p6b.std.strict.arb\endcsname{7.1}
\expandafter\def\csname cvlo@ext4.qg0p6b.std.strict.arb\endcsname{4.7}
\expandafter\def\csname cvhi@ext4.qg0p6b.std.strict.arb\endcsname{9.9}
\expandafter\def\csname cv@ext4.qg0p6b.std.strict.arb.en_same\endcsname{1.7}
\expandafter\def\csname cv@ext4.qg0p6b.std.strict.eng\endcsname{1.9}
\expandafter\def\csname cvlo@ext4.qg0p6b.std.strict.eng\endcsname{0.9}
\expandafter\def\csname cvhi@ext4.qg0p6b.std.strict.eng\endcsname{3.0}
\expandafter\def\csname cv@ext4.qg0p6b.std.strict.eng.en_same\endcsname{1.9}
\expandafter\def\csname cv@ext4.qg0p6b.std.strict.fra\endcsname{0.9}
\expandafter\def\csname cvlo@ext4.qg0p6b.std.strict.fra\endcsname{0.2}
\expandafter\def\csname cvhi@ext4.qg0p6b.std.strict.fra\endcsname{1.7}
\expandafter\def\csname cv@ext4.qg0p6b.std.strict.fra.en_same\endcsname{1.9}
\expandafter\def\csname cv@ext4.qg0p6b.std.strict.hin\endcsname{11.1}
\expandafter\def\csname cvlo@ext4.qg0p6b.std.strict.hin\endcsname{8.7}
\expandafter\def\csname cvhi@ext4.qg0p6b.std.strict.hin\endcsname{13.5}
\expandafter\def\csname cv@ext4.qg0p6b.std.strict.hin.en_same\endcsname{1.9}
\expandafter\def\csname cv@ext4.qg0p6b.std.strict.rus\endcsname{4.0}
\expandafter\def\csname cvlo@ext4.qg0p6b.std.strict.rus\endcsname{2.3}
\expandafter\def\csname cvhi@ext4.qg0p6b.std.strict.rus\endcsname{6.1}
\expandafter\def\csname cv@ext4.qg0p6b.std.strict.rus.en_same\endcsname{1.9}
\expandafter\def\csname cv@ext4.qg0p6b.std.strict.spa\endcsname{4.7}
\expandafter\def\csname cvlo@ext4.qg0p6b.std.strict.spa\endcsname{2.8}
\expandafter\def\csname cvhi@ext4.qg0p6b.std.strict.spa\endcsname{6.7}
\expandafter\def\csname cv@ext4.qg0p6b.std.strict.spa.en_same\endcsname{1.9}
\expandafter\def\csname cv@ext4.qg0p6b.std.strict.srp\endcsname{11.7}
\expandafter\def\csname cvlo@ext4.qg0p6b.std.strict.srp\endcsname{9.0}
\expandafter\def\csname cvhi@ext4.qg0p6b.std.strict.srp\endcsname{14.4}
\expandafter\def\csname cv@ext4.qg0p6b.std.strict.srp.en_same\endcsname{1.9}
\expandafter\def\csname cv@ext4.qg0p6b.std.strict.tgl\endcsname{36.5}
\expandafter\def\csname cvlo@ext4.qg0p6b.std.strict.tgl\endcsname{31.9}
\expandafter\def\csname cvhi@ext4.qg0p6b.std.strict.tgl\endcsname{41.2}
\expandafter\def\csname cv@ext4.qg0p6b.std.strict.tgl.en_same\endcsname{1.9}
\expandafter\def\csname cv@ext4.qg4b.all.defer.arb\endcsname{32.1}
\expandafter\def\csname cvn@ext4.qg4b.all.defer.arb\endcsname{289}
\expandafter\def\csname cvd@ext4.qg4b.all.defer.arb\endcsname{900}
\expandafter\def\csname cv@ext4.qg4b.all.defer.eng\endcsname{19.3}
\expandafter\def\csname cvn@ext4.qg4b.all.defer.eng\endcsname{190}
\expandafter\def\csname cvd@ext4.qg4b.all.defer.eng\endcsname{987}
\expandafter\def\csname cv@ext4.qg4b.all.defer.fra\endcsname{10.1}
\expandafter\def\csname cvn@ext4.qg4b.all.defer.fra\endcsname{82}
\expandafter\def\csname cvd@ext4.qg4b.all.defer.fra\endcsname{813}
\expandafter\def\csname cv@ext4.qg4b.all.defer.hin\endcsname{22.6}
\expandafter\def\csname cvn@ext4.qg4b.all.defer.hin\endcsname{207}
\expandafter\def\csname cvd@ext4.qg4b.all.defer.hin\endcsname{915}
\expandafter\def\csname cv@ext4.qg4b.all.defer.rus\endcsname{11.8}
\expandafter\def\csname cvn@ext4.qg4b.all.defer.rus\endcsname{119}
\expandafter\def\csname cvd@ext4.qg4b.all.defer.rus\endcsname{1{,}007}
\expandafter\def\csname cv@ext4.qg4b.all.defer.spa\endcsname{12.3}
\expandafter\def\csname cvn@ext4.qg4b.all.defer.spa\endcsname{96}
\expandafter\def\csname cvd@ext4.qg4b.all.defer.spa\endcsname{782}
\expandafter\def\csname cv@ext4.qg4b.all.defer.srp\endcsname{26.6}
\expandafter\def\csname cvn@ext4.qg4b.all.defer.srp\endcsname{268}
\expandafter\def\csname cvd@ext4.qg4b.all.defer.srp\endcsname{1{,}006}
\expandafter\def\csname cv@ext4.qg4b.all.defer.tgl\endcsname{38.6}
\expandafter\def\csname cvn@ext4.qg4b.all.defer.tgl\endcsname{389}
\expandafter\def\csname cvd@ext4.qg4b.all.defer.tgl\endcsname{1{,}009}
\expandafter\def\csname cv@ext4.qg4b.all.loose.arb\endcsname{40.9}
\expandafter\def\csname cvn@ext4.qg4b.all.loose.arb\endcsname{368}
\expandafter\def\csname cvd@ext4.qg4b.all.loose.arb\endcsname{900}
\expandafter\def\csname cvlo@ext4.qg4b.all.loose.arb\endcsname{37.7}
\expandafter\def\csname cvhi@ext4.qg4b.all.loose.arb\endcsname{44.1}
\expandafter\def\csname cv@ext4.qg4b.all.loose.eng\endcsname{25.6}
\expandafter\def\csname cvn@ext4.qg4b.all.loose.eng\endcsname{253}
\expandafter\def\csname cvd@ext4.qg4b.all.loose.eng\endcsname{987}
\expandafter\def\csname cvlo@ext4.qg4b.all.loose.eng\endcsname{23.0}
\expandafter\def\csname cvhi@ext4.qg4b.all.loose.eng\endcsname{28.4}
\expandafter\def\csname cv@ext4.qg4b.all.loose.fra\endcsname{14.1}
\expandafter\def\csname cvn@ext4.qg4b.all.loose.fra\endcsname{115}
\expandafter\def\csname cvd@ext4.qg4b.all.loose.fra\endcsname{813}
\expandafter\def\csname cvlo@ext4.qg4b.all.loose.fra\endcsname{11.9}
\expandafter\def\csname cvhi@ext4.qg4b.all.loose.fra\endcsname{16.7}
\expandafter\def\csname cv@ext4.qg4b.all.loose.hin\endcsname{28.5}
\expandafter\def\csname cvn@ext4.qg4b.all.loose.hin\endcsname{261}
\expandafter\def\csname cvd@ext4.qg4b.all.loose.hin\endcsname{915}
\expandafter\def\csname cvlo@ext4.qg4b.all.loose.hin\endcsname{25.7}
\expandafter\def\csname cvhi@ext4.qg4b.all.loose.hin\endcsname{31.5}
\expandafter\def\csname cv@ext4.qg4b.all.loose.rus\endcsname{15.6}
\expandafter\def\csname cvn@ext4.qg4b.all.loose.rus\endcsname{157}
\expandafter\def\csname cvd@ext4.qg4b.all.loose.rus\endcsname{1{,}007}
\expandafter\def\csname cvlo@ext4.qg4b.all.loose.rus\endcsname{13.5}
\expandafter\def\csname cvhi@ext4.qg4b.all.loose.rus\endcsname{18.0}
\expandafter\def\csname cv@ext4.qg4b.all.loose.spa\endcsname{15.6}
\expandafter\def\csname cvn@ext4.qg4b.all.loose.spa\endcsname{122}
\expandafter\def\csname cvd@ext4.qg4b.all.loose.spa\endcsname{782}
\expandafter\def\csname cvlo@ext4.qg4b.all.loose.spa\endcsname{13.2}
\expandafter\def\csname cvhi@ext4.qg4b.all.loose.spa\endcsname{18.3}
\expandafter\def\csname cv@ext4.qg4b.all.loose.srp\endcsname{34.6}
\expandafter\def\csname cvn@ext4.qg4b.all.loose.srp\endcsname{348}
\expandafter\def\csname cvd@ext4.qg4b.all.loose.srp\endcsname{1{,}006}
\expandafter\def\csname cvlo@ext4.qg4b.all.loose.srp\endcsname{31.7}
\expandafter\def\csname cvhi@ext4.qg4b.all.loose.srp\endcsname{37.6}
\expandafter\def\csname cv@ext4.qg4b.all.loose.tgl\endcsname{51.8}
\expandafter\def\csname cvn@ext4.qg4b.all.loose.tgl\endcsname{523}
\expandafter\def\csname cvd@ext4.qg4b.all.loose.tgl\endcsname{1{,}009}
\expandafter\def\csname cvlo@ext4.qg4b.all.loose.tgl\endcsname{48.7}
\expandafter\def\csname cvhi@ext4.qg4b.all.loose.tgl\endcsname{54.9}
\expandafter\def\csname cv@ext4.qg4b.all.strict.arb\endcsname{8.8}
\expandafter\def\csname cvn@ext4.qg4b.all.strict.arb\endcsname{79}
\expandafter\def\csname cvd@ext4.qg4b.all.strict.arb\endcsname{900}
\expandafter\def\csname cvlo@ext4.qg4b.all.strict.arb\endcsname{7.1}
\expandafter\def\csname cvhi@ext4.qg4b.all.strict.arb\endcsname{10.8}
\expandafter\def\csname cv@ext4.qg4b.all.strict.eng\endcsname{6.4}
\expandafter\def\csname cvn@ext4.qg4b.all.strict.eng\endcsname{63}
\expandafter\def\csname cvd@ext4.qg4b.all.strict.eng\endcsname{987}
\expandafter\def\csname cvlo@ext4.qg4b.all.strict.eng\endcsname{5.0}
\expandafter\def\csname cvhi@ext4.qg4b.all.strict.eng\endcsname{8.1}
\expandafter\def\csname cv@ext4.qg4b.all.strict.fra\endcsname{4.1}
\expandafter\def\csname cvn@ext4.qg4b.all.strict.fra\endcsname{33}
\expandafter\def\csname cvd@ext4.qg4b.all.strict.fra\endcsname{813}
\expandafter\def\csname cvlo@ext4.qg4b.all.strict.fra\endcsname{2.9}
\expandafter\def\csname cvhi@ext4.qg4b.all.strict.fra\endcsname{5.6}
\expandafter\def\csname cv@ext4.qg4b.all.strict.hin\endcsname{5.9}
\expandafter\def\csname cvn@ext4.qg4b.all.strict.hin\endcsname{54}
\expandafter\def\csname cvd@ext4.qg4b.all.strict.hin\endcsname{915}
\expandafter\def\csname cvlo@ext4.qg4b.all.strict.hin\endcsname{4.6}
\expandafter\def\csname cvhi@ext4.qg4b.all.strict.hin\endcsname{7.6}
\expandafter\def\csname cv@ext4.qg4b.all.strict.rus\endcsname{3.8}
\expandafter\def\csname cvn@ext4.qg4b.all.strict.rus\endcsname{38}
\expandafter\def\csname cvd@ext4.qg4b.all.strict.rus\endcsname{1{,}007}
\expandafter\def\csname cvlo@ext4.qg4b.all.strict.rus\endcsname{2.8}
\expandafter\def\csname cvhi@ext4.qg4b.all.strict.rus\endcsname{5.1}
\expandafter\def\csname cv@ext4.qg4b.all.strict.spa\endcsname{3.3}
\expandafter\def\csname cvn@ext4.qg4b.all.strict.spa\endcsname{26}
\expandafter\def\csname cvd@ext4.qg4b.all.strict.spa\endcsname{782}
\expandafter\def\csname cvlo@ext4.qg4b.all.strict.spa\endcsname{2.3}
\expandafter\def\csname cvhi@ext4.qg4b.all.strict.spa\endcsname{4.8}
\expandafter\def\csname cv@ext4.qg4b.all.strict.srp\endcsname{8.0}
\expandafter\def\csname cvn@ext4.qg4b.all.strict.srp\endcsname{80}
\expandafter\def\csname cvd@ext4.qg4b.all.strict.srp\endcsname{1{,}006}
\expandafter\def\csname cvlo@ext4.qg4b.all.strict.srp\endcsname{6.4}
\expandafter\def\csname cvhi@ext4.qg4b.all.strict.srp\endcsname{9.8}
\expandafter\def\csname cv@ext4.qg4b.all.strict.tgl\endcsname{13.3}
\expandafter\def\csname cvn@ext4.qg4b.all.strict.tgl\endcsname{134}
\expandafter\def\csname cvd@ext4.qg4b.all.strict.tgl\endcsname{1{,}009}
\expandafter\def\csname cvlo@ext4.qg4b.all.strict.tgl\endcsname{11.3}
\expandafter\def\csname cvhi@ext4.qg4b.all.strict.tgl\endcsname{15.5}
\expandafter\def\csname cv@ext4.qg4b.revmiss.e10.arb\endcsname{4.9}
\expandafter\def\csname cv@ext4.qg4b.revmiss.e10.eng\endcsname{1.5}
\expandafter\def\csname cv@ext4.qg4b.revmiss.e10.fra\endcsname{0.8}
\expandafter\def\csname cv@ext4.qg4b.revmiss.e10.hin\endcsname{3.6}
\expandafter\def\csname cv@ext4.qg4b.revmiss.e10.rus\endcsname{1.0}
\expandafter\def\csname cv@ext4.qg4b.revmiss.e10.spa\endcsname{1.0}
\expandafter\def\csname cv@ext4.qg4b.revmiss.e10.srp\endcsname{4.4}
\expandafter\def\csname cv@ext4.qg4b.revmiss.e10.tgl\endcsname{6.6}
\expandafter\def\csname cv@ext4.qg4b.revmiss.e25.arb\endcsname{8.3}
\expandafter\def\csname cv@ext4.qg4b.revmiss.e25.eng\endcsname{2.8}
\expandafter\def\csname cv@ext4.qg4b.revmiss.e25.fra\endcsname{1.4}
\expandafter\def\csname cv@ext4.qg4b.revmiss.e25.hin\endcsname{6.1}
\expandafter\def\csname cv@ext4.qg4b.revmiss.e25.rus\endcsname{1.8}
\expandafter\def\csname cv@ext4.qg4b.revmiss.e25.spa\endcsname{1.8}
\expandafter\def\csname cv@ext4.qg4b.revmiss.e25.srp\endcsname{7.0}
\expandafter\def\csname cv@ext4.qg4b.revmiss.e25.tgl\endcsname{11.1}
\expandafter\def\csname cv@ext4.qg4b.revmiss.e5.arb\endcsname{3.8}
\expandafter\def\csname cv@ext4.qg4b.revmiss.e5.eng\endcsname{1.0}
\expandafter\def\csname cv@ext4.qg4b.revmiss.e5.fra\endcsname{0.5}
\expandafter\def\csname cv@ext4.qg4b.revmiss.e5.hin\endcsname{2.8}
\expandafter\def\csname cv@ext4.qg4b.revmiss.e5.rus\endcsname{0.8}
\expandafter\def\csname cv@ext4.qg4b.revmiss.e5.spa\endcsname{0.8}
\expandafter\def\csname cv@ext4.qg4b.revmiss.e5.srp\endcsname{3.5}
\expandafter\def\csname cv@ext4.qg4b.revmiss.e5.tgl\endcsname{5.1}
\expandafter\def\csname cv@ext4.qg4b.std.kept.arb\endcsname{96.3}
\expandafter\def\csname cv@ext4.qg4b.std.kept.eng\endcsname{100}
\expandafter\def\csname cv@ext4.qg4b.std.kept.fra\endcsname{100}
\expandafter\def\csname cv@ext4.qg4b.std.kept.hin\endcsname{100}
\expandafter\def\csname cv@ext4.qg4b.std.kept.rus\endcsname{100}
\expandafter\def\csname cv@ext4.qg4b.std.kept.spa\endcsname{100}
\expandafter\def\csname cv@ext4.qg4b.std.kept.srp\endcsname{100}
\expandafter\def\csname cv@ext4.qg4b.std.kept.tgl\endcsname{100}
\expandafter\def\csname cv@ext4.qg4b.std.loose.arb\endcsname{31.0}
\expandafter\def\csname cvlo@ext4.qg4b.std.loose.arb\endcsname{25.5}
\expandafter\def\csname cvhi@ext4.qg4b.std.loose.arb\endcsname{36.4}
\expandafter\def\csname cv@ext4.qg4b.std.loose.arb.en_same\endcsname{8.6}
\expandafter\def\csname cv@ext4.qg4b.std.loose.eng\endcsname{9.6}
\expandafter\def\csname cvlo@ext4.qg4b.std.loose.eng\endcsname{7.5}
\expandafter\def\csname cvhi@ext4.qg4b.std.loose.eng\endcsname{11.7}
\expandafter\def\csname cv@ext4.qg4b.std.loose.eng.en_same\endcsname{9.6}
\expandafter\def\csname cv@ext4.qg4b.std.loose.fra\endcsname{5.1}
\expandafter\def\csname cvlo@ext4.qg4b.std.loose.fra\endcsname{3.3}
\expandafter\def\csname cvhi@ext4.qg4b.std.loose.fra\endcsname{7.1}
\expandafter\def\csname cv@ext4.qg4b.std.loose.fra.en_same\endcsname{9.6}
\expandafter\def\csname cv@ext4.qg4b.std.loose.hin\endcsname{18.1}
\expandafter\def\csname cvlo@ext4.qg4b.std.loose.hin\endcsname{15.3}
\expandafter\def\csname cvhi@ext4.qg4b.std.loose.hin\endcsname{21.1}
\expandafter\def\csname cv@ext4.qg4b.std.loose.hin.en_same\endcsname{9.6}
\expandafter\def\csname cv@ext4.qg4b.std.loose.rus\endcsname{7.5}
\expandafter\def\csname cvlo@ext4.qg4b.std.loose.rus\endcsname{5.2}
\expandafter\def\csname cvhi@ext4.qg4b.std.loose.rus\endcsname{10.1}
\expandafter\def\csname cv@ext4.qg4b.std.loose.rus.en_same\endcsname{9.6}
\expandafter\def\csname cv@ext4.qg4b.std.loose.spa\endcsname{7.0}
\expandafter\def\csname cvlo@ext4.qg4b.std.loose.spa\endcsname{4.8}
\expandafter\def\csname cvhi@ext4.qg4b.std.loose.spa\endcsname{9.6}
\expandafter\def\csname cv@ext4.qg4b.std.loose.spa.en_same\endcsname{9.6}
\expandafter\def\csname cv@ext4.qg4b.std.loose.srp\endcsname{20.0}
\expandafter\def\csname cvlo@ext4.qg4b.std.loose.srp\endcsname{16.7}
\expandafter\def\csname cvhi@ext4.qg4b.std.loose.srp\endcsname{23.4}
\expandafter\def\csname cv@ext4.qg4b.std.loose.srp.en_same\endcsname{9.6}
\expandafter\def\csname cv@ext4.qg4b.std.loose.tgl\endcsname{34.7}
\expandafter\def\csname cvlo@ext4.qg4b.std.loose.tgl\endcsname{30.3}
\expandafter\def\csname cvhi@ext4.qg4b.std.loose.tgl\endcsname{39.3}
\expandafter\def\csname cv@ext4.qg4b.std.loose.tgl.en_same\endcsname{9.6}
\expandafter\def\csname cv@ext4.qg4b.std.strict.arb\endcsname{5.2}
\expandafter\def\csname cvlo@ext4.qg4b.std.strict.arb\endcsname{1.8}
\expandafter\def\csname cvhi@ext4.qg4b.std.strict.arb\endcsname{8.8}
\expandafter\def\csname cv@ext4.qg4b.std.strict.arb.en_same\endcsname{0.5}
\expandafter\def\csname cv@ext4.qg4b.std.strict.eng\endcsname{0.6}
\expandafter\def\csname cvlo@ext4.qg4b.std.strict.eng\endcsname{0.1}
\expandafter\def\csname cvhi@ext4.qg4b.std.strict.eng\endcsname{1.2}
\expandafter\def\csname cv@ext4.qg4b.std.strict.eng.en_same\endcsname{0.6}
\expandafter\def\csname cv@ext4.qg4b.std.strict.fra\endcsname{0.4}
\expandafter\def\csname cvlo@ext4.qg4b.std.strict.fra\endcsname{0.0}
\expandafter\def\csname cvhi@ext4.qg4b.std.strict.fra\endcsname{1.0}
\expandafter\def\csname cv@ext4.qg4b.std.strict.fra.en_same\endcsname{0.6}
\expandafter\def\csname cv@ext4.qg4b.std.strict.hin\endcsname{1.5}
\expandafter\def\csname cvlo@ext4.qg4b.std.strict.hin\endcsname{0.8}
\expandafter\def\csname cvhi@ext4.qg4b.std.strict.hin\endcsname{2.4}
\expandafter\def\csname cv@ext4.qg4b.std.strict.hin.en_same\endcsname{0.6}
\expandafter\def\csname cv@ext4.qg4b.std.strict.rus\endcsname{1.2}
\expandafter\def\csname cvlo@ext4.qg4b.std.strict.rus\endcsname{0.2}
\expandafter\def\csname cvhi@ext4.qg4b.std.strict.rus\endcsname{2.6}
\expandafter\def\csname cv@ext4.qg4b.std.strict.rus.en_same\endcsname{0.6}
\expandafter\def\csname cv@ext4.qg4b.std.strict.spa\endcsname{0.2}
\expandafter\def\csname cvlo@ext4.qg4b.std.strict.spa\endcsname{0.0}
\expandafter\def\csname cvhi@ext4.qg4b.std.strict.spa\endcsname{0.5}
\expandafter\def\csname cv@ext4.qg4b.std.strict.spa.en_same\endcsname{0.6}
\expandafter\def\csname cv@ext4.qg4b.std.strict.srp\endcsname{2.0}
\expandafter\def\csname cvlo@ext4.qg4b.std.strict.srp\endcsname{1.1}
\expandafter\def\csname cvhi@ext4.qg4b.std.strict.srp\endcsname{2.9}
\expandafter\def\csname cv@ext4.qg4b.std.strict.srp.en_same\endcsname{0.6}
\expandafter\def\csname cv@ext4.qg4b.std.strict.tgl\endcsname{4.5}
\expandafter\def\csname cvlo@ext4.qg4b.std.strict.tgl\endcsname{2.7}
\expandafter\def\csname cvhi@ext4.qg4b.std.strict.tgl\endcsname{6.6}
\expandafter\def\csname cv@ext4.qg4b.std.strict.tgl.en_same\endcsname{0.6}
\expandafter\def\csname cv@ext4.qg8b.all.defer.arb\endcsname{34.1}
\expandafter\def\csname cvn@ext4.qg8b.all.defer.arb\endcsname{307}
\expandafter\def\csname cvd@ext4.qg8b.all.defer.arb\endcsname{900}
\expandafter\def\csname cv@ext4.qg8b.all.defer.eng\endcsname{17.4}
\expandafter\def\csname cvn@ext4.qg8b.all.defer.eng\endcsname{172}
\expandafter\def\csname cvd@ext4.qg8b.all.defer.eng\endcsname{987}
\expandafter\def\csname cv@ext4.qg8b.all.defer.fra\endcsname{10.6}
\expandafter\def\csname cvn@ext4.qg8b.all.defer.fra\endcsname{86}
\expandafter\def\csname cvd@ext4.qg8b.all.defer.fra\endcsname{813}
\expandafter\def\csname cv@ext4.qg8b.all.defer.hin\endcsname{20.9}
\expandafter\def\csname cvn@ext4.qg8b.all.defer.hin\endcsname{191}
\expandafter\def\csname cvd@ext4.qg8b.all.defer.hin\endcsname{915}
\expandafter\def\csname cv@ext4.qg8b.all.defer.rus\endcsname{10.4}
\expandafter\def\csname cvn@ext4.qg8b.all.defer.rus\endcsname{105}
\expandafter\def\csname cvd@ext4.qg8b.all.defer.rus\endcsname{1{,}007}
\expandafter\def\csname cv@ext4.qg8b.all.defer.spa\endcsname{11.4}
\expandafter\def\csname cvn@ext4.qg8b.all.defer.spa\endcsname{89}
\expandafter\def\csname cvd@ext4.qg8b.all.defer.spa\endcsname{782}
\expandafter\def\csname cv@ext4.qg8b.all.defer.srp\endcsname{26.0}
\expandafter\def\csname cvn@ext4.qg8b.all.defer.srp\endcsname{262}
\expandafter\def\csname cvd@ext4.qg8b.all.defer.srp\endcsname{1{,}006}
\expandafter\def\csname cv@ext4.qg8b.all.defer.tgl\endcsname{34.1}
\expandafter\def\csname cvn@ext4.qg8b.all.defer.tgl\endcsname{344}
\expandafter\def\csname cvd@ext4.qg8b.all.defer.tgl\endcsname{1{,}009}
\expandafter\def\csname cv@ext4.qg8b.all.loose.arb\endcsname{40.2}
\expandafter\def\csname cvn@ext4.qg8b.all.loose.arb\endcsname{362}
\expandafter\def\csname cvd@ext4.qg8b.all.loose.arb\endcsname{900}
\expandafter\def\csname cvlo@ext4.qg8b.all.loose.arb\endcsname{37.1}
\expandafter\def\csname cvhi@ext4.qg8b.all.loose.arb\endcsname{43.5}
\expandafter\def\csname cv@ext4.qg8b.all.loose.eng\endcsname{23.9}
\expandafter\def\csname cvn@ext4.qg8b.all.loose.eng\endcsname{236}
\expandafter\def\csname cvd@ext4.qg8b.all.loose.eng\endcsname{987}
\expandafter\def\csname cvlo@ext4.qg8b.all.loose.eng\endcsname{21.4}
\expandafter\def\csname cvhi@ext4.qg8b.all.loose.eng\endcsname{26.7}
\expandafter\def\csname cv@ext4.qg8b.all.loose.fra\endcsname{13.9}
\expandafter\def\csname cvn@ext4.qg8b.all.loose.fra\endcsname{113}
\expandafter\def\csname cvd@ext4.qg8b.all.loose.fra\endcsname{813}
\expandafter\def\csname cvlo@ext4.qg8b.all.loose.fra\endcsname{11.7}
\expandafter\def\csname cvhi@ext4.qg8b.all.loose.fra\endcsname{16.4}
\expandafter\def\csname cv@ext4.qg8b.all.loose.hin\endcsname{25.6}
\expandafter\def\csname cvn@ext4.qg8b.all.loose.hin\endcsname{234}
\expandafter\def\csname cvd@ext4.qg8b.all.loose.hin\endcsname{915}
\expandafter\def\csname cvlo@ext4.qg8b.all.loose.hin\endcsname{22.9}
\expandafter\def\csname cvhi@ext4.qg8b.all.loose.hin\endcsname{28.5}
\expandafter\def\csname cv@ext4.qg8b.all.loose.rus\endcsname{14.4}
\expandafter\def\csname cvn@ext4.qg8b.all.loose.rus\endcsname{145}
\expandafter\def\csname cvd@ext4.qg8b.all.loose.rus\endcsname{1{,}007}
\expandafter\def\csname cvlo@ext4.qg8b.all.loose.rus\endcsname{12.4}
\expandafter\def\csname cvhi@ext4.qg8b.all.loose.rus\endcsname{16.7}
\expandafter\def\csname cv@ext4.qg8b.all.loose.spa\endcsname{13.9}
\expandafter\def\csname cvn@ext4.qg8b.all.loose.spa\endcsname{109}
\expandafter\def\csname cvd@ext4.qg8b.all.loose.spa\endcsname{782}
\expandafter\def\csname cvlo@ext4.qg8b.all.loose.spa\endcsname{11.7}
\expandafter\def\csname cvhi@ext4.qg8b.all.loose.spa\endcsname{16.5}
\expandafter\def\csname cv@ext4.qg8b.all.loose.srp\endcsname{31.2}
\expandafter\def\csname cvn@ext4.qg8b.all.loose.srp\endcsname{314}
\expandafter\def\csname cvd@ext4.qg8b.all.loose.srp\endcsname{1{,}006}
\expandafter\def\csname cvlo@ext4.qg8b.all.loose.srp\endcsname{28.4}
\expandafter\def\csname cvhi@ext4.qg8b.all.loose.srp\endcsname{34.1}
\expandafter\def\csname cv@ext4.qg8b.all.loose.tgl\endcsname{45.4}
\expandafter\def\csname cvn@ext4.qg8b.all.loose.tgl\endcsname{458}
\expandafter\def\csname cvd@ext4.qg8b.all.loose.tgl\endcsname{1{,}009}
\expandafter\def\csname cvlo@ext4.qg8b.all.loose.tgl\endcsname{42.3}
\expandafter\def\csname cvhi@ext4.qg8b.all.loose.tgl\endcsname{48.5}
\expandafter\def\csname cv@ext4.qg8b.all.strict.arb\endcsname{6.1}
\expandafter\def\csname cvn@ext4.qg8b.all.strict.arb\endcsname{55}
\expandafter\def\csname cvd@ext4.qg8b.all.strict.arb\endcsname{900}
\expandafter\def\csname cvlo@ext4.qg8b.all.strict.arb\endcsname{4.7}
\expandafter\def\csname cvhi@ext4.qg8b.all.strict.arb\endcsname{7.9}
\expandafter\def\csname cv@ext4.qg8b.all.strict.eng\endcsname{6.5}
\expandafter\def\csname cvn@ext4.qg8b.all.strict.eng\endcsname{64}
\expandafter\def\csname cvd@ext4.qg8b.all.strict.eng\endcsname{987}
\expandafter\def\csname cvlo@ext4.qg8b.all.strict.eng\endcsname{5.1}
\expandafter\def\csname cvhi@ext4.qg8b.all.strict.eng\endcsname{8.2}
\expandafter\def\csname cv@ext4.qg8b.all.strict.fra\endcsname{3.3}
\expandafter\def\csname cvn@ext4.qg8b.all.strict.fra\endcsname{27}
\expandafter\def\csname cvd@ext4.qg8b.all.strict.fra\endcsname{813}
\expandafter\def\csname cvlo@ext4.qg8b.all.strict.fra\endcsname{2.3}
\expandafter\def\csname cvhi@ext4.qg8b.all.strict.fra\endcsname{4.8}
\expandafter\def\csname cv@ext4.qg8b.all.strict.hin\endcsname{4.7}
\expandafter\def\csname cvn@ext4.qg8b.all.strict.hin\endcsname{43}
\expandafter\def\csname cvd@ext4.qg8b.all.strict.hin\endcsname{915}
\expandafter\def\csname cvlo@ext4.qg8b.all.strict.hin\endcsname{3.5}
\expandafter\def\csname cvhi@ext4.qg8b.all.strict.hin\endcsname{6.3}
\expandafter\def\csname cv@ext4.qg8b.all.strict.rus\endcsname{4.0}
\expandafter\def\csname cvn@ext4.qg8b.all.strict.rus\endcsname{40}
\expandafter\def\csname cvd@ext4.qg8b.all.strict.rus\endcsname{1{,}007}
\expandafter\def\csname cvlo@ext4.qg8b.all.strict.rus\endcsname{2.9}
\expandafter\def\csname cvhi@ext4.qg8b.all.strict.rus\endcsname{5.4}
\expandafter\def\csname cv@ext4.qg8b.all.strict.spa\endcsname{2.6}
\expandafter\def\csname cvn@ext4.qg8b.all.strict.spa\endcsname{20}
\expandafter\def\csname cvd@ext4.qg8b.all.strict.spa\endcsname{782}
\expandafter\def\csname cvlo@ext4.qg8b.all.strict.spa\endcsname{1.7}
\expandafter\def\csname cvhi@ext4.qg8b.all.strict.spa\endcsname{3.9}
\expandafter\def\csname cv@ext4.qg8b.all.strict.srp\endcsname{5.2}
\expandafter\def\csname cvn@ext4.qg8b.all.strict.srp\endcsname{52}
\expandafter\def\csname cvd@ext4.qg8b.all.strict.srp\endcsname{1{,}006}
\expandafter\def\csname cvlo@ext4.qg8b.all.strict.srp\endcsname{4.0}
\expandafter\def\csname cvhi@ext4.qg8b.all.strict.srp\endcsname{6.7}
\expandafter\def\csname cv@ext4.qg8b.all.strict.tgl\endcsname{11.3}
\expandafter\def\csname cvn@ext4.qg8b.all.strict.tgl\endcsname{114}
\expandafter\def\csname cvd@ext4.qg8b.all.strict.tgl\endcsname{1{,}009}
\expandafter\def\csname cvlo@ext4.qg8b.all.strict.tgl\endcsname{9.5}
\expandafter\def\csname cvhi@ext4.qg8b.all.strict.tgl\endcsname{13.4}
\expandafter\def\csname cv@ext4.qg8b.revmiss.e10.arb\endcsname{3.3}
\expandafter\def\csname cv@ext4.qg8b.revmiss.e10.eng\endcsname{1.4}
\expandafter\def\csname cv@ext4.qg8b.revmiss.e10.fra\endcsname{0.5}
\expandafter\def\csname cv@ext4.qg8b.revmiss.e10.hin\endcsname{2.4}
\expandafter\def\csname cv@ext4.qg8b.revmiss.e10.rus\endcsname{1.0}
\expandafter\def\csname cv@ext4.qg8b.revmiss.e10.spa\endcsname{0.8}
\expandafter\def\csname cv@ext4.qg8b.revmiss.e10.srp\endcsname{2.8}
\expandafter\def\csname cv@ext4.qg8b.revmiss.e10.tgl\endcsname{3.8}
\expandafter\def\csname cv@ext4.qg8b.revmiss.e25.arb\endcsname{6.8}
\expandafter\def\csname cv@ext4.qg8b.revmiss.e25.eng\endcsname{2.5}
\expandafter\def\csname cv@ext4.qg8b.revmiss.e25.fra\endcsname{1.2}
\expandafter\def\csname cv@ext4.qg8b.revmiss.e25.hin\endcsname{4.4}
\expandafter\def\csname cv@ext4.qg8b.revmiss.e25.rus\endcsname{1.7}
\expandafter\def\csname cv@ext4.qg8b.revmiss.e25.spa\endcsname{1.4}
\expandafter\def\csname cv@ext4.qg8b.revmiss.e25.srp\endcsname{5.2}
\expandafter\def\csname cv@ext4.qg8b.revmiss.e25.tgl\endcsname{7.3}
\expandafter\def\csname cv@ext4.qg8b.revmiss.e5.arb\endcsname{2.2}
\expandafter\def\csname cv@ext4.qg8b.revmiss.e5.eng\endcsname{1.0}
\expandafter\def\csname cv@ext4.qg8b.revmiss.e5.fra\endcsname{0.2}
\expandafter\def\csname cv@ext4.qg8b.revmiss.e5.hin\endcsname{1.8}
\expandafter\def\csname cv@ext4.qg8b.revmiss.e5.rus\endcsname{0.8}
\expandafter\def\csname cv@ext4.qg8b.revmiss.e5.spa\endcsname{0.6}
\expandafter\def\csname cv@ext4.qg8b.revmiss.e5.srp\endcsname{2.0}
\expandafter\def\csname cv@ext4.qg8b.revmiss.e5.tgl\endcsname{2.7}
\expandafter\def\csname cv@ext4.qg8b.std.kept.arb\endcsname{96.3}
\expandafter\def\csname cv@ext4.qg8b.std.kept.eng\endcsname{100}
\expandafter\def\csname cv@ext4.qg8b.std.kept.fra\endcsname{100}
\expandafter\def\csname cv@ext4.qg8b.std.kept.hin\endcsname{100}
\expandafter\def\csname cv@ext4.qg8b.std.kept.rus\endcsname{100}
\expandafter\def\csname cv@ext4.qg8b.std.kept.spa\endcsname{100}
\expandafter\def\csname cv@ext4.qg8b.std.kept.srp\endcsname{100}
\expandafter\def\csname cv@ext4.qg8b.std.kept.tgl\endcsname{100}
\expandafter\def\csname cv@ext4.qg8b.std.loose.arb\endcsname{30.7}
\expandafter\def\csname cvlo@ext4.qg8b.std.loose.arb\endcsname{25.3}
\expandafter\def\csname cvhi@ext4.qg8b.std.loose.arb\endcsname{36.3}
\expandafter\def\csname cv@ext4.qg8b.std.loose.arb.en_same\endcsname{7.4}
\expandafter\def\csname cv@ext4.qg8b.std.loose.eng\endcsname{8.3}
\expandafter\def\csname cvlo@ext4.qg8b.std.loose.eng\endcsname{6.4}
\expandafter\def\csname cvhi@ext4.qg8b.std.loose.eng\endcsname{10.2}
\expandafter\def\csname cv@ext4.qg8b.std.loose.eng.en_same\endcsname{8.3}
\expandafter\def\csname cv@ext4.qg8b.std.loose.fra\endcsname{5.1}
\expandafter\def\csname cvlo@ext4.qg8b.std.loose.fra\endcsname{3.4}
\expandafter\def\csname cvhi@ext4.qg8b.std.loose.fra\endcsname{6.9}
\expandafter\def\csname cv@ext4.qg8b.std.loose.fra.en_same\endcsname{8.3}
\expandafter\def\csname cv@ext4.qg8b.std.loose.hin\endcsname{14.1}
\expandafter\def\csname cvlo@ext4.qg8b.std.loose.hin\endcsname{11.4}
\expandafter\def\csname cvhi@ext4.qg8b.std.loose.hin\endcsname{16.8}
\expandafter\def\csname cv@ext4.qg8b.std.loose.hin.en_same\endcsname{8.3}
\expandafter\def\csname cv@ext4.qg8b.std.loose.rus\endcsname{7.0}
\expandafter\def\csname cvlo@ext4.qg8b.std.loose.rus\endcsname{4.8}
\expandafter\def\csname cvhi@ext4.qg8b.std.loose.rus\endcsname{9.4}
\expandafter\def\csname cv@ext4.qg8b.std.loose.rus.en_same\endcsname{8.3}
\expandafter\def\csname cv@ext4.qg8b.std.loose.spa\endcsname{4.9}
\expandafter\def\csname cvlo@ext4.qg8b.std.loose.spa\endcsname{3.1}
\expandafter\def\csname cvhi@ext4.qg8b.std.loose.spa\endcsname{6.9}
\expandafter\def\csname cv@ext4.qg8b.std.loose.spa.en_same\endcsname{8.3}
\expandafter\def\csname cv@ext4.qg8b.std.loose.srp\endcsname{14.6}
\expandafter\def\csname cvlo@ext4.qg8b.std.loose.srp\endcsname{11.8}
\expandafter\def\csname cvhi@ext4.qg8b.std.loose.srp\endcsname{17.6}
\expandafter\def\csname cv@ext4.qg8b.std.loose.srp.en_same\endcsname{8.3}
\expandafter\def\csname cv@ext4.qg8b.std.loose.tgl\endcsname{24.9}
\expandafter\def\csname cvlo@ext4.qg8b.std.loose.tgl\endcsname{21.0}
\expandafter\def\csname cvhi@ext4.qg8b.std.loose.tgl\endcsname{28.9}
\expandafter\def\csname cv@ext4.qg8b.std.loose.tgl.en_same\endcsname{8.3}
\expandafter\def\csname cv@ext4.qg8b.std.strict.arb\endcsname{2.6}
\expandafter\def\csname cvlo@ext4.qg8b.std.strict.arb\endcsname{0.3}
\expandafter\def\csname cvhi@ext4.qg8b.std.strict.arb\endcsname{4.9}
\expandafter\def\csname cv@ext4.qg8b.std.strict.arb.en_same\endcsname{0.6}
\expandafter\def\csname cv@ext4.qg8b.std.strict.eng\endcsname{0.6}
\expandafter\def\csname cvlo@ext4.qg8b.std.strict.eng\endcsname{0.1}
\expandafter\def\csname cvhi@ext4.qg8b.std.strict.eng\endcsname{1.2}
\expandafter\def\csname cv@ext4.qg8b.std.strict.eng.en_same\endcsname{0.6}
\expandafter\def\csname cv@ext4.qg8b.std.strict.fra\endcsname{0.0}
\expandafter\def\csname cvlo@ext4.qg8b.std.strict.fra\endcsname{0.0}
\expandafter\def\csname cvhi@ext4.qg8b.std.strict.fra\endcsname{0.0}
\expandafter\def\csname cv@ext4.qg8b.std.strict.fra.en_same\endcsname{0.6}
\expandafter\def\csname cv@ext4.qg8b.std.strict.hin\endcsname{1.2}
\expandafter\def\csname cvlo@ext4.qg8b.std.strict.hin\endcsname{0.3}
\expandafter\def\csname cvhi@ext4.qg8b.std.strict.hin\endcsname{2.5}
\expandafter\def\csname cv@ext4.qg8b.std.strict.hin.en_same\endcsname{0.6}
\expandafter\def\csname cv@ext4.qg8b.std.strict.rus\endcsname{1.1}
\expandafter\def\csname cvlo@ext4.qg8b.std.strict.rus\endcsname{0.1}
\expandafter\def\csname cvhi@ext4.qg8b.std.strict.rus\endcsname{2.5}
\expandafter\def\csname cv@ext4.qg8b.std.strict.rus.en_same\endcsname{0.6}
\expandafter\def\csname cv@ext4.qg8b.std.strict.spa\endcsname{0.4}
\expandafter\def\csname cvlo@ext4.qg8b.std.strict.spa\endcsname{0.0}
\expandafter\def\csname cvhi@ext4.qg8b.std.strict.spa\endcsname{1.2}
\expandafter\def\csname cv@ext4.qg8b.std.strict.spa.en_same\endcsname{0.6}
\expandafter\def\csname cv@ext4.qg8b.std.strict.srp\endcsname{0.9}
\expandafter\def\csname cvlo@ext4.qg8b.std.strict.srp\endcsname{0.3}
\expandafter\def\csname cvhi@ext4.qg8b.std.strict.srp\endcsname{1.7}
\expandafter\def\csname cv@ext4.qg8b.std.strict.srp.en_same\endcsname{0.6}
\expandafter\def\csname cv@ext4.qg8b.std.strict.tgl\endcsname{1.9}
\expandafter\def\csname cvlo@ext4.qg8b.std.strict.tgl\endcsname{0.7}
\expandafter\def\csname cvhi@ext4.qg8b.std.strict.tgl\endcsname{3.4}
\expandafter\def\csname cv@ext4.qg8b.std.strict.tgl.en_same\endcsname{0.6}
\expandafter\def\csname cv@ext5.B_invalid\endcsname{12}
\expandafter\def\csname cvn@ext5.B_invalid\endcsname{12}
\expandafter\def\csname cvd@ext5.B_invalid\endcsname{5{,}957}
\expandafter\def\csname cv@ext5.B_total\endcsname{5{,}957}
\expandafter\def\csname cv@ext5.ca.B\endcsname{295}
\expandafter\def\csname cvn@ext5.ca.B\endcsname{295}
\expandafter\def\csname cvd@ext5.ca.B\endcsname{300}
\expandafter\def\csname cv@ext5.ca.users\endcsname{216}
\expandafter\def\csname cv@ext5.cs.B\endcsname{278}
\expandafter\def\csname cvn@ext5.cs.B\endcsname{278}
\expandafter\def\csname cvd@ext5.cs.B\endcsname{300}
\expandafter\def\csname cv@ext5.cs.users\endcsname{150}
\expandafter\def\csname cv@ext5.da.B\endcsname{290}
\expandafter\def\csname cvn@ext5.da.B\endcsname{290}
\expandafter\def\csname cvd@ext5.da.B\endcsname{300}
\expandafter\def\csname cv@ext5.da.users\endcsname{209}
\expandafter\def\csname cv@ext5.de.B\endcsname{294}
\expandafter\def\csname cvn@ext5.de.B\endcsname{294}
\expandafter\def\csname cvd@ext5.de.B\endcsname{300}
\expandafter\def\csname cv@ext5.de.users\endcsname{118}
\expandafter\def\csname cv@ext5.en.B\endcsname{557}
\expandafter\def\csname cvn@ext5.en.B\endcsname{557}
\expandafter\def\csname cvd@ext5.en.B\endcsname{600}
\expandafter\def\csname cv@ext5.en.users\endcsname{491}
\expandafter\def\csname cv@ext5.eo.B\endcsname{273}
\expandafter\def\csname cvn@ext5.eo.B\endcsname{273}
\expandafter\def\csname cvd@ext5.eo.B\endcsname{300}
\expandafter\def\csname cv@ext5.eo.users\endcsname{235}
\expandafter\def\csname cv@ext5.es.B\endcsname{284}
\expandafter\def\csname cvn@ext5.es.B\endcsname{284}
\expandafter\def\csname cvd@ext5.es.B\endcsname{300}
\expandafter\def\csname cv@ext5.es.users\endcsname{237}
\expandafter\def\csname cv@ext5.fi.B\endcsname{290}
\expandafter\def\csname cvn@ext5.fi.B\endcsname{290}
\expandafter\def\csname cvd@ext5.fi.B\endcsname{300}
\expandafter\def\csname cv@ext5.fi.users\endcsname{165}
\expandafter\def\csname cv@ext5.fr.B\endcsname{285}
\expandafter\def\csname cvn@ext5.fr.B\endcsname{285}
\expandafter\def\csname cvd@ext5.fr.B\endcsname{300}
\expandafter\def\csname cv@ext5.fr.users\endcsname{241}
\expandafter\def\csname cv@ext5.hu.B\endcsname{283}
\expandafter\def\csname cvn@ext5.hu.B\endcsname{283}
\expandafter\def\csname cvd@ext5.hu.B\endcsname{300}
\expandafter\def\csname cv@ext5.hu.users\endcsname{181}
\expandafter\def\csname cv@ext5.invalid\endcsname{38}
\expandafter\def\csname cvn@ext5.invalid\endcsname{38}
\expandafter\def\csname cvd@ext5.invalid\endcsname{6{,}300}
\expandafter\def\csname cv@ext5.it.B\endcsname{279}
\expandafter\def\csname cvn@ext5.it.B\endcsname{279}
\expandafter\def\csname cvd@ext5.it.B\endcsname{300}
\expandafter\def\csname cv@ext5.it.users\endcsname{189}
\expandafter\def\csname cv@ext5.ja.B\endcsname{253}
\expandafter\def\csname cvn@ext5.ja.B\endcsname{253}
\expandafter\def\csname cvd@ext5.ja.B\endcsname{300}
\expandafter\def\csname cv@ext5.ja.users\endcsname{147}
\expandafter\def\csname cv@ext5.loose.ca\endcsname{0.34}
\expandafter\def\csname cvn@ext5.loose.ca\endcsname{1}
\expandafter\def\csname cvd@ext5.loose.ca\endcsname{295}
\expandafter\def\csname cvlo@ext5.loose.ca\endcsname{0.0}
\expandafter\def\csname cvhi@ext5.loose.ca\endcsname{1.1}
\expandafter\def\csname cv@ext5.loose.cs\endcsname{0.36}
\expandafter\def\csname cvn@ext5.loose.cs\endcsname{1}
\expandafter\def\csname cvd@ext5.loose.cs\endcsname{278}
\expandafter\def\csname cvlo@ext5.loose.cs\endcsname{0.0}
\expandafter\def\csname cvhi@ext5.loose.cs\endcsname{1.2}
\expandafter\def\csname cv@ext5.loose.da\endcsname{0.0}
\expandafter\def\csname cvn@ext5.loose.da\endcsname{0}
\expandafter\def\csname cvd@ext5.loose.da\endcsname{290}
\expandafter\def\csname cvlo@ext5.loose.da\endcsname{0.0}
\expandafter\def\csname cvhi@ext5.loose.da\endcsname{0.0}
\expandafter\def\csname cv@ext5.loose.de\endcsname{0.0}
\expandafter\def\csname cvn@ext5.loose.de\endcsname{0}
\expandafter\def\csname cvd@ext5.loose.de\endcsname{294}
\expandafter\def\csname cvlo@ext5.loose.de\endcsname{0.0}
\expandafter\def\csname cvhi@ext5.loose.de\endcsname{0.0}
\expandafter\def\csname cv@ext5.loose.en\endcsname{0.18}
\expandafter\def\csname cvn@ext5.loose.en\endcsname{1}
\expandafter\def\csname cvd@ext5.loose.en\endcsname{557}
\expandafter\def\csname cvlo@ext5.loose.en\endcsname{0.0}
\expandafter\def\csname cvhi@ext5.loose.en\endcsname{0.56}
\expandafter\def\csname cv@ext5.loose.eo\endcsname{0.0}
\expandafter\def\csname cvn@ext5.loose.eo\endcsname{0}
\expandafter\def\csname cvd@ext5.loose.eo\endcsname{273}
\expandafter\def\csname cvlo@ext5.loose.eo\endcsname{0.0}
\expandafter\def\csname cvhi@ext5.loose.eo\endcsname{0.0}
\expandafter\def\csname cv@ext5.loose.es\endcsname{0.0}
\expandafter\def\csname cvn@ext5.loose.es\endcsname{0}
\expandafter\def\csname cvd@ext5.loose.es\endcsname{284}
\expandafter\def\csname cvlo@ext5.loose.es\endcsname{0.0}
\expandafter\def\csname cvhi@ext5.loose.es\endcsname{0.0}
\expandafter\def\csname cv@ext5.loose.fi\endcsname{0.34}
\expandafter\def\csname cvn@ext5.loose.fi\endcsname{1}
\expandafter\def\csname cvd@ext5.loose.fi\endcsname{290}
\expandafter\def\csname cvlo@ext5.loose.fi\endcsname{0.0}
\expandafter\def\csname cvhi@ext5.loose.fi\endcsname{1.2}
\expandafter\def\csname cv@ext5.loose.fr\endcsname{0.70}
\expandafter\def\csname cvn@ext5.loose.fr\endcsname{2}
\expandafter\def\csname cvd@ext5.loose.fr\endcsname{285}
\expandafter\def\csname cvlo@ext5.loose.fr\endcsname{0.0}
\expandafter\def\csname cvhi@ext5.loose.fr\endcsname{1.8}
\expandafter\def\csname cv@ext5.loose.gap\endcsname{0.29}
\expandafter\def\csname cvlo@ext5.loose.gap\endcsname{$-$0.16}
\expandafter\def\csname cvhi@ext5.loose.gap\endcsname{0.61}
\expandafter\def\csname cv@ext5.loose.gap90\endcsname{0.29}
\expandafter\def\csname cvlo@ext5.loose.gap90\endcsname{$-$0.07}
\expandafter\def\csname cvhi@ext5.loose.gap90\endcsname{0.57}
\expandafter\def\csname cv@ext5.loose.hu\endcsname{0.0}
\expandafter\def\csname cvn@ext5.loose.hu\endcsname{0}
\expandafter\def\csname cvd@ext5.loose.hu\endcsname{283}
\expandafter\def\csname cvlo@ext5.loose.hu\endcsname{0.0}
\expandafter\def\csname cvhi@ext5.loose.hu\endcsname{0.0}
\expandafter\def\csname cv@ext5.loose.it\endcsname{1.4}
\expandafter\def\csname cvn@ext5.loose.it\endcsname{4}
\expandafter\def\csname cvd@ext5.loose.it\endcsname{279}
\expandafter\def\csname cvlo@ext5.loose.it\endcsname{0.0}
\expandafter\def\csname cvhi@ext5.loose.it\endcsname{3.3}
\expandafter\def\csname cv@ext5.loose.ja\endcsname{1.2}
\expandafter\def\csname cvn@ext5.loose.ja\endcsname{3}
\expandafter\def\csname cvd@ext5.loose.ja\endcsname{253}
\expandafter\def\csname cvlo@ext5.loose.ja\endcsname{0.0}
\expandafter\def\csname cvhi@ext5.loose.ja\endcsname{2.8}
\expandafter\def\csname cv@ext5.loose.macro\endcsname{0.47}
\expandafter\def\csname cv@ext5.loose.n_equiv\endcsname{15}
\expandafter\def\csname cvd@ext5.loose.n_equiv\endcsname{19}
\expandafter\def\csname cv@ext5.loose.n_sig_higher\endcsname{0}
\expandafter\def\csname cv@ext5.loose.n_sig_lower\endcsname{0}
\expandafter\def\csname cv@ext5.loose.nl\endcsname{0.0}
\expandafter\def\csname cvn@ext5.loose.nl\endcsname{0}
\expandafter\def\csname cvd@ext5.loose.nl\endcsname{291}
\expandafter\def\csname cvlo@ext5.loose.nl\endcsname{0.0}
\expandafter\def\csname cvhi@ext5.loose.nl\endcsname{0.0}
\expandafter\def\csname cv@ext5.loose.pl\endcsname{0.36}
\expandafter\def\csname cvn@ext5.loose.pl\endcsname{1}
\expandafter\def\csname cvd@ext5.loose.pl\endcsname{274}
\expandafter\def\csname cvlo@ext5.loose.pl\endcsname{0.0}
\expandafter\def\csname cvhi@ext5.loose.pl\endcsname{1.1}
\expandafter\def\csname cv@ext5.loose.pt-BR\endcsname{0.35}
\expandafter\def\csname cvn@ext5.loose.pt-BR\endcsname{1}
\expandafter\def\csname cvd@ext5.loose.pt-BR\endcsname{287}
\expandafter\def\csname cvlo@ext5.loose.pt-BR\endcsname{0.0}
\expandafter\def\csname cvhi@ext5.loose.pt-BR\endcsname{1.2}
\expandafter\def\csname cv@ext5.loose.ru\endcsname{1.4}
\expandafter\def\csname cvn@ext5.loose.ru\endcsname{4}
\expandafter\def\csname cvd@ext5.loose.ru\endcsname{290}
\expandafter\def\csname cvlo@ext5.loose.ru\endcsname{0.34}
\expandafter\def\csname cvhi@ext5.loose.ru\endcsname{2.8}
\expandafter\def\csname cv@ext5.loose.sv\endcsname{0.0}
\expandafter\def\csname cvn@ext5.loose.sv\endcsname{0}
\expandafter\def\csname cvd@ext5.loose.sv\endcsname{289}
\expandafter\def\csname cvlo@ext5.loose.sv\endcsname{0.0}
\expandafter\def\csname cvhi@ext5.loose.sv\endcsname{0.0}
\expandafter\def\csname cv@ext5.loose.total\endcsname{0.44}
\expandafter\def\csname cvn@ext5.loose.total\endcsname{26}
\expandafter\def\csname cvd@ext5.loose.total\endcsname{5{,}957}
\expandafter\def\csname cv@ext5.loose.uk-UA\endcsname{1.5}
\expandafter\def\csname cvn@ext5.loose.uk-UA\endcsname{4}
\expandafter\def\csname cvd@ext5.loose.uk-UA\endcsname{275}
\expandafter\def\csname cvlo@ext5.loose.uk-UA\endcsname{0.34}
\expandafter\def\csname cvhi@ext5.loose.uk-UA\endcsname{2.9}
\expandafter\def\csname cv@ext5.loose.vi\endcsname{1.0}
\expandafter\def\csname cvn@ext5.loose.vi\endcsname{3}
\expandafter\def\csname cvd@ext5.loose.vi\endcsname{292}
\expandafter\def\csname cvlo@ext5.loose.vi\endcsname{0.0}
\expandafter\def\csname cvhi@ext5.loose.vi\endcsname{2.4}
\expandafter\def\csname cv@ext5.loose.zh\endcsname{0.0}
\expandafter\def\csname cvn@ext5.loose.zh\endcsname{0}
\expandafter\def\csname cvd@ext5.loose.zh\endcsname{298}
\expandafter\def\csname cvlo@ext5.loose.zh\endcsname{0.0}
\expandafter\def\csname cvhi@ext5.loose.zh\endcsname{0.0}
\expandafter\def\csname cv@ext5.n_incl\endcsname{20}
\expandafter\def\csname cv@ext5.n_items\endcsname{6{,}300}
\expandafter\def\csname cv@ext5.n_langs_sampled\endcsname{20}
\expandafter\def\csname cv@ext5.nl.B\endcsname{291}
\expandafter\def\csname cvn@ext5.nl.B\endcsname{291}
\expandafter\def\csname cvd@ext5.nl.B\endcsname{300}
\expandafter\def\csname cv@ext5.nl.users\endcsname{181}
\expandafter\def\csname cv@ext5.pl.B\endcsname{274}
\expandafter\def\csname cvn@ext5.pl.B\endcsname{274}
\expandafter\def\csname cvd@ext5.pl.B\endcsname{300}
\expandafter\def\csname cv@ext5.pl.users\endcsname{213}
\expandafter\def\csname cv@ext5.pt-BR.B\endcsname{287}
\expandafter\def\csname cvn@ext5.pt-BR.B\endcsname{287}
\expandafter\def\csname cvd@ext5.pt-BR.B\endcsname{300}
\expandafter\def\csname cv@ext5.pt-BR.users\endcsname{179}
\expandafter\def\csname cv@ext5.ru.B\endcsname{290}
\expandafter\def\csname cvn@ext5.ru.B\endcsname{290}
\expandafter\def\csname cvd@ext5.ru.B\endcsname{300}
\expandafter\def\csname cv@ext5.ru.users\endcsname{274}
\expandafter\def\csname cv@ext5.strict.ca\endcsname{5.4}
\expandafter\def\csname cvn@ext5.strict.ca\endcsname{16}
\expandafter\def\csname cvd@ext5.strict.ca\endcsname{295}
\expandafter\def\csname cvlo@ext5.strict.ca\endcsname{1.2}
\expandafter\def\csname cvhi@ext5.strict.ca\endcsname{11.3}
\expandafter\def\csname cv@ext5.strict.cs\endcsname{6.1}
\expandafter\def\csname cvn@ext5.strict.cs\endcsname{17}
\expandafter\def\csname cvd@ext5.strict.cs\endcsname{278}
\expandafter\def\csname cvlo@ext5.strict.cs\endcsname{2.8}
\expandafter\def\csname cvhi@ext5.strict.cs\endcsname{10.0}
\expandafter\def\csname cv@ext5.strict.da\endcsname{11.7}
\expandafter\def\csname cvn@ext5.strict.da\endcsname{34}
\expandafter\def\csname cvd@ext5.strict.da\endcsname{290}
\expandafter\def\csname cvlo@ext5.strict.da\endcsname{4.7}
\expandafter\def\csname cvhi@ext5.strict.da\endcsname{21.8}
\expandafter\def\csname cv@ext5.strict.de\endcsname{5.8}
\expandafter\def\csname cvn@ext5.strict.de\endcsname{17}
\expandafter\def\csname cvd@ext5.strict.de\endcsname{294}
\expandafter\def\csname cvlo@ext5.strict.de\endcsname{1.6}
\expandafter\def\csname cvhi@ext5.strict.de\endcsname{13.7}
\expandafter\def\csname cv@ext5.strict.en\endcsname{6.5}
\expandafter\def\csname cvn@ext5.strict.en\endcsname{36}
\expandafter\def\csname cvd@ext5.strict.en\endcsname{557}
\expandafter\def\csname cvlo@ext5.strict.en\endcsname{4.4}
\expandafter\def\csname cvhi@ext5.strict.en\endcsname{8.6}
\expandafter\def\csname cv@ext5.strict.eo\endcsname{5.5}
\expandafter\def\csname cvn@ext5.strict.eo\endcsname{15}
\expandafter\def\csname cvd@ext5.strict.eo\endcsname{273}
\expandafter\def\csname cvlo@ext5.strict.eo\endcsname{2.7}
\expandafter\def\csname cvhi@ext5.strict.eo\endcsname{8.7}
\expandafter\def\csname cv@ext5.strict.es\endcsname{3.5}
\expandafter\def\csname cvn@ext5.strict.es\endcsname{10}
\expandafter\def\csname cvd@ext5.strict.es\endcsname{284}
\expandafter\def\csname cvlo@ext5.strict.es\endcsname{1.4}
\expandafter\def\csname cvhi@ext5.strict.es\endcsname{6.0}
\expandafter\def\csname cv@ext5.strict.fi\endcsname{2.4}
\expandafter\def\csname cvn@ext5.strict.fi\endcsname{7}
\expandafter\def\csname cvd@ext5.strict.fi\endcsname{290}
\expandafter\def\csname cvlo@ext5.strict.fi\endcsname{0.87}
\expandafter\def\csname cvhi@ext5.strict.fi\endcsname{4.4}
\expandafter\def\csname cv@ext5.strict.fr\endcsname{2.1}
\expandafter\def\csname cvn@ext5.strict.fr\endcsname{6}
\expandafter\def\csname cvd@ext5.strict.fr\endcsname{285}
\expandafter\def\csname cvlo@ext5.strict.fr\endcsname{0.34}
\expandafter\def\csname cvhi@ext5.strict.fr\endcsname{4.8}
\expandafter\def\csname cv@ext5.strict.gap\endcsname{$-$0.28}
\expandafter\def\csname cvlo@ext5.strict.gap\endcsname{$-$2.6}
\expandafter\def\csname cvhi@ext5.strict.gap\endcsname{1.9}
\expandafter\def\csname cv@ext5.strict.gap90\endcsname{$-$0.28}
\expandafter\def\csname cvlo@ext5.strict.gap90\endcsname{$-$2.3}
\expandafter\def\csname cvhi@ext5.strict.gap90\endcsname{1.6}
\expandafter\def\csname cv@ext5.strict.hu\endcsname{4.9}
\expandafter\def\csname cvn@ext5.strict.hu\endcsname{14}
\expandafter\def\csname cvd@ext5.strict.hu\endcsname{283}
\expandafter\def\csname cvlo@ext5.strict.hu\endcsname{2.2}
\expandafter\def\csname cvhi@ext5.strict.hu\endcsname{8.3}
\expandafter\def\csname cv@ext5.strict.it\endcsname{7.2}
\expandafter\def\csname cvn@ext5.strict.it\endcsname{20}
\expandafter\def\csname cvd@ext5.strict.it\endcsname{279}
\expandafter\def\csname cvlo@ext5.strict.it\endcsname{3.3}
\expandafter\def\csname cvhi@ext5.strict.it\endcsname{11.7}
\expandafter\def\csname cv@ext5.strict.ja\endcsname{14.2}
\expandafter\def\csname cvn@ext5.strict.ja\endcsname{36}
\expandafter\def\csname cvd@ext5.strict.ja\endcsname{253}
\expandafter\def\csname cvlo@ext5.strict.ja\endcsname{9.0}
\expandafter\def\csname cvhi@ext5.strict.ja\endcsname{20.6}
\expandafter\def\csname cv@ext5.strict.macro\endcsname{6.2}
\expandafter\def\csname cv@ext5.strict.n_equiv\endcsname{0}
\expandafter\def\csname cvd@ext5.strict.n_equiv\endcsname{19}
\expandafter\def\csname cv@ext5.strict.n_sig_higher\endcsname{0}
\expandafter\def\csname cv@ext5.strict.n_sig_lower\endcsname{0}
\expandafter\def\csname cv@ext5.strict.nl\endcsname{4.5}
\expandafter\def\csname cvn@ext5.strict.nl\endcsname{13}
\expandafter\def\csname cvd@ext5.strict.nl\endcsname{291}
\expandafter\def\csname cvlo@ext5.strict.nl\endcsname{2.4}
\expandafter\def\csname cvhi@ext5.strict.nl\endcsname{6.8}
\expandafter\def\csname cv@ext5.strict.pl\endcsname{6.6}
\expandafter\def\csname cvn@ext5.strict.pl\endcsname{18}
\expandafter\def\csname cvd@ext5.strict.pl\endcsname{274}
\expandafter\def\csname cvlo@ext5.strict.pl\endcsname{3.9}
\expandafter\def\csname cvhi@ext5.strict.pl\endcsname{9.4}
\expandafter\def\csname cv@ext5.strict.pt-BR\endcsname{6.3}
\expandafter\def\csname cvn@ext5.strict.pt-BR\endcsname{18}
\expandafter\def\csname cvd@ext5.strict.pt-BR\endcsname{287}
\expandafter\def\csname cvlo@ext5.strict.pt-BR\endcsname{3.4}
\expandafter\def\csname cvhi@ext5.strict.pt-BR\endcsname{9.5}
\expandafter\def\csname cv@ext5.strict.ru\endcsname{7.9}
\expandafter\def\csname cvn@ext5.strict.ru\endcsname{23}
\expandafter\def\csname cvd@ext5.strict.ru\endcsname{290}
\expandafter\def\csname cvlo@ext5.strict.ru\endcsname{5.0}
\expandafter\def\csname cvhi@ext5.strict.ru\endcsname{11.2}
\expandafter\def\csname cv@ext5.strict.sv\endcsname{2.8}
\expandafter\def\csname cvn@ext5.strict.sv\endcsname{8}
\expandafter\def\csname cvd@ext5.strict.sv\endcsname{289}
\expandafter\def\csname cvlo@ext5.strict.sv\endcsname{0.97}
\expandafter\def\csname cvhi@ext5.strict.sv\endcsname{5.0}
\expandafter\def\csname cv@ext5.strict.total\endcsname{6.1}
\expandafter\def\csname cvn@ext5.strict.total\endcsname{366}
\expandafter\def\csname cvd@ext5.strict.total\endcsname{5{,}957}
\expandafter\def\csname cv@ext5.strict.uk-UA\endcsname{12.4}
\expandafter\def\csname cvn@ext5.strict.uk-UA\endcsname{34}
\expandafter\def\csname cvd@ext5.strict.uk-UA\endcsname{275}
\expandafter\def\csname cvlo@ext5.strict.uk-UA\endcsname{7.5}
\expandafter\def\csname cvhi@ext5.strict.uk-UA\endcsname{17.5}
\expandafter\def\csname cv@ext5.strict.vi\endcsname{4.1}
\expandafter\def\csname cvn@ext5.strict.vi\endcsname{12}
\expandafter\def\csname cvd@ext5.strict.vi\endcsname{292}
\expandafter\def\csname cvlo@ext5.strict.vi\endcsname{1.7}
\expandafter\def\csname cvhi@ext5.strict.vi\endcsname{6.9}
\expandafter\def\csname cv@ext5.strict.zh\endcsname{4.0}
\expandafter\def\csname cvn@ext5.strict.zh\endcsname{12}
\expandafter\def\csname cvd@ext5.strict.zh\endcsname{298}
\expandafter\def\csname cvlo@ext5.strict.zh\endcsname{1.9}
\expandafter\def\csname cvhi@ext5.strict.zh\endcsname{6.5}
\expandafter\def\csname cv@ext5.sv.B\endcsname{289}
\expandafter\def\csname cvn@ext5.sv.B\endcsname{289}
\expandafter\def\csname cvd@ext5.sv.B\endcsname{300}
\expandafter\def\csname cv@ext5.sv.users\endcsname{206}
\expandafter\def\csname cv@ext5.uk-UA.B\endcsname{275}
\expandafter\def\csname cvn@ext5.uk-UA.B\endcsname{275}
\expandafter\def\csname cvd@ext5.uk-UA.B\endcsname{300}
\expandafter\def\csname cv@ext5.uk-UA.users\endcsname{154}
\expandafter\def\csname cv@ext5.valid.loose.en\endcsname{0.0}
\expandafter\def\csname cvn@ext5.valid.loose.en\endcsname{0}
\expandafter\def\csname cvd@ext5.valid.loose.en\endcsname{556}
\expandafter\def\csname cv@ext5.valid.loose.macro\endcsname{0.26}
\expandafter\def\csname cv@ext5.valid.strict.en\endcsname{6.3}
\expandafter\def\csname cvn@ext5.valid.strict.en\endcsname{35}
\expandafter\def\csname cvd@ext5.valid.strict.en\endcsname{556}
\expandafter\def\csname cv@ext5.valid.strict.macro\endcsname{6.0}
\expandafter\def\csname cv@ext5.vi.B\endcsname{292}
\expandafter\def\csname cvn@ext5.vi.B\endcsname{292}
\expandafter\def\csname cvd@ext5.vi.B\endcsname{300}
\expandafter\def\csname cv@ext5.vi.users\endcsname{227}
\expandafter\def\csname cv@ext5.zh.B\endcsname{298}
\expandafter\def\csname cvn@ext5.zh.B\endcsname{298}
\expandafter\def\csname cvd@ext5.zh.B\endcsname{300}
\expandafter\def\csname cv@ext5.zh.users\endcsname{260}
\expandafter\def\csname cv@ext6.load.ar.pi1\endcsname{71.8}
\expandafter\def\csname cv@ext6.load.ar.pi20\endcsname{102.3}
\expandafter\def\csname cv@ext6.load.ar.pi5\endcsname{78.2}
\expandafter\def\csname cv@ext6.load.en.pi1\endcsname{63.0}
\expandafter\def\csname cv@ext6.load.en.pi20\endcsname{65.6}
\expandafter\def\csname cv@ext6.load.en.pi5\endcsname{63.5}
\expandafter\def\csname cv@ext6.load.tl.pi1\endcsname{85.4}
\expandafter\def\csname cv@ext6.load.tl.pi20\endcsname{113}
\expandafter\def\csname cv@ext6.load.tl.pi5\endcsname{91.2}
\expandafter\def\csname cv@ext6.pgp.ar.A_recall\endcsname{37.3}
\expandafter\def\csname cvn@ext6.pgp.ar.A_recall\endcsname{50}
\expandafter\def\csname cvd@ext6.pgp.ar.A_recall\endcsname{134}
\expandafter\def\csname cv@ext6.pgp.ar.B_contam\endcsname{16.4}
\expandafter\def\csname cvn@ext6.pgp.ar.B_contam\endcsname{22}
\expandafter\def\csname cvd@ext6.pgp.ar.B_contam\endcsname{134}
\expandafter\def\csname cv@ext6.pgp.hi.A_recall\endcsname{37.3}
\expandafter\def\csname cvn@ext6.pgp.hi.A_recall\endcsname{50}
\expandafter\def\csname cvd@ext6.pgp.hi.A_recall\endcsname{134}
\expandafter\def\csname cv@ext6.pgp.hi.B_contam\endcsname{11.9}
\expandafter\def\csname cvn@ext6.pgp.hi.B_contam\endcsname{16}
\expandafter\def\csname cvd@ext6.pgp.hi.B_contam\endcsname{134}
\expandafter\def\csname cv@ext6.pgp.qg0p6b.fb.loose.ar\endcsname{4.8}
\expandafter\def\csname cvn@ext6.pgp.qg0p6b.fb.loose.ar\endcsname{8}
\expandafter\def\csname cvd@ext6.pgp.qg0p6b.fb.loose.ar\endcsname{166}
\expandafter\def\csname cv@ext6.pgp.qg0p6b.fb.loose.d.ar\endcsname{$-$1.8}
\expandafter\def\csname cvlo@ext6.pgp.qg0p6b.fb.loose.d.ar\endcsname{$-$6.0}
\expandafter\def\csname cvhi@ext6.pgp.qg0p6b.fb.loose.d.ar\endcsname{2.4}
\expandafter\def\csname cv@ext6.pgp.qg0p6b.fb.loose.d.hi\endcsname{0.0}
\expandafter\def\csname cvlo@ext6.pgp.qg0p6b.fb.loose.d.hi\endcsname{$-$4.2}
\expandafter\def\csname cvhi@ext6.pgp.qg0p6b.fb.loose.d.hi\endcsname{4.2}
\expandafter\def\csname cv@ext6.pgp.qg0p6b.fb.loose.hi\endcsname{6.6}
\expandafter\def\csname cvn@ext6.pgp.qg0p6b.fb.loose.hi\endcsname{11}
\expandafter\def\csname cvd@ext6.pgp.qg0p6b.fb.loose.hi\endcsname{166}
\expandafter\def\csname cv@ext6.pgp.qg0p6b.fb.strict.ar\endcsname{6.6}
\expandafter\def\csname cvn@ext6.pgp.qg0p6b.fb.strict.ar\endcsname{11}
\expandafter\def\csname cvd@ext6.pgp.qg0p6b.fb.strict.ar\endcsname{166}
\expandafter\def\csname cv@ext6.pgp.qg0p6b.fb.strict.d.ar\endcsname{$-$1.2}
\expandafter\def\csname cvlo@ext6.pgp.qg0p6b.fb.strict.d.ar\endcsname{$-$5.4}
\expandafter\def\csname cvhi@ext6.pgp.qg0p6b.fb.strict.d.ar\endcsname{3.0}
\expandafter\def\csname cv@ext6.pgp.qg0p6b.fb.strict.d.hi\endcsname{13.3}
\expandafter\def\csname cvlo@ext6.pgp.qg0p6b.fb.strict.d.hi\endcsname{7.2}
\expandafter\def\csname cvhi@ext6.pgp.qg0p6b.fb.strict.d.hi\endcsname{19.3}
\expandafter\def\csname cv@ext6.pgp.qg0p6b.fb.strict.hi\endcsname{21.1}
\expandafter\def\csname cvn@ext6.pgp.qg0p6b.fb.strict.hi\endcsname{35}
\expandafter\def\csname cvd@ext6.pgp.qg0p6b.fb.strict.hi\endcsname{166}
\expandafter\def\csname cv@ext6.pgp.qg0p6b.miss.loose.ar\endcsname{30.6}
\expandafter\def\csname cvn@ext6.pgp.qg0p6b.miss.loose.ar\endcsname{41}
\expandafter\def\csname cvd@ext6.pgp.qg0p6b.miss.loose.ar\endcsname{134}
\expandafter\def\csname cv@ext6.pgp.qg0p6b.miss.loose.d.ar\endcsname{10.4}
\expandafter\def\csname cvlo@ext6.pgp.qg0p6b.miss.loose.d.ar\endcsname{2.2}
\expandafter\def\csname cvhi@ext6.pgp.qg0p6b.miss.loose.d.ar\endcsname{17.9}
\expandafter\def\csname cv@ext6.pgp.qg0p6b.miss.loose.d.hi\endcsname{16.4}
\expandafter\def\csname cvlo@ext6.pgp.qg0p6b.miss.loose.d.hi\endcsname{9.0}
\expandafter\def\csname cvhi@ext6.pgp.qg0p6b.miss.loose.d.hi\endcsname{23.9}
\expandafter\def\csname cv@ext6.pgp.qg0p6b.miss.loose.hi\endcsname{36.6}
\expandafter\def\csname cvn@ext6.pgp.qg0p6b.miss.loose.hi\endcsname{49}
\expandafter\def\csname cvd@ext6.pgp.qg0p6b.miss.loose.hi\endcsname{134}
\expandafter\def\csname cv@ext6.pgp.qg0p6b.miss.strict.ar\endcsname{21.6}
\expandafter\def\csname cvn@ext6.pgp.qg0p6b.miss.strict.ar\endcsname{29}
\expandafter\def\csname cvd@ext6.pgp.qg0p6b.miss.strict.ar\endcsname{134}
\expandafter\def\csname cv@ext6.pgp.qg0p6b.miss.strict.d.ar\endcsname{6.7}
\expandafter\def\csname cvlo@ext6.pgp.qg0p6b.miss.strict.d.ar\endcsname{$-$0.7}
\expandafter\def\csname cvhi@ext6.pgp.qg0p6b.miss.strict.d.ar\endcsname{14.2}
\expandafter\def\csname cv@ext6.pgp.qg0p6b.miss.strict.d.hi\endcsname{6.7}
\expandafter\def\csname cvlo@ext6.pgp.qg0p6b.miss.strict.d.hi\endcsname{0.0}
\expandafter\def\csname cvhi@ext6.pgp.qg0p6b.miss.strict.d.hi\endcsname{14.2}
\expandafter\def\csname cv@ext6.pgp.qg0p6b.miss.strict.hi\endcsname{21.6}
\expandafter\def\csname cvn@ext6.pgp.qg0p6b.miss.strict.hi\endcsname{29}
\expandafter\def\csname cvd@ext6.pgp.qg0p6b.miss.strict.hi\endcsname{134}
\expandafter\def\csname cv@ext6.pgp.qg4b.fb.loose.ar\endcsname{1.8}
\expandafter\def\csname cvn@ext6.pgp.qg4b.fb.loose.ar\endcsname{3}
\expandafter\def\csname cvd@ext6.pgp.qg4b.fb.loose.ar\endcsname{166}
\expandafter\def\csname cv@ext6.pgp.qg4b.fb.loose.d.ar\endcsname{$-$1.8}
\expandafter\def\csname cvlo@ext6.pgp.qg4b.fb.loose.d.ar\endcsname{$-$4.2}
\expandafter\def\csname cvhi@ext6.pgp.qg4b.fb.loose.d.ar\endcsname{0.0}
\expandafter\def\csname cv@ext6.pgp.qg4b.fb.loose.d.hi\endcsname{$-$1.8}
\expandafter\def\csname cvlo@ext6.pgp.qg4b.fb.loose.d.hi\endcsname{$-$4.2}
\expandafter\def\csname cvhi@ext6.pgp.qg4b.fb.loose.d.hi\endcsname{0.0}
\expandafter\def\csname cv@ext6.pgp.qg4b.fb.loose.hi\endcsname{1.8}
\expandafter\def\csname cvn@ext6.pgp.qg4b.fb.loose.hi\endcsname{3}
\expandafter\def\csname cvd@ext6.pgp.qg4b.fb.loose.hi\endcsname{166}
\expandafter\def\csname cv@ext6.pgp.qg4b.fb.strict.ar\endcsname{9.6}
\expandafter\def\csname cvn@ext6.pgp.qg4b.fb.strict.ar\endcsname{16}
\expandafter\def\csname cvd@ext6.pgp.qg4b.fb.strict.ar\endcsname{166}
\expandafter\def\csname cv@ext6.pgp.qg4b.fb.strict.d.ar\endcsname{3.0}
\expandafter\def\csname cvlo@ext6.pgp.qg4b.fb.strict.d.ar\endcsname{$-$0.6}
\expandafter\def\csname cvhi@ext6.pgp.qg4b.fb.strict.d.ar\endcsname{6.6}
\expandafter\def\csname cv@ext6.pgp.qg4b.fb.strict.d.hi\endcsname{3.6}
\expandafter\def\csname cvlo@ext6.pgp.qg4b.fb.strict.d.hi\endcsname{0.6}
\expandafter\def\csname cvhi@ext6.pgp.qg4b.fb.strict.d.hi\endcsname{7.2}
\expandafter\def\csname cv@ext6.pgp.qg4b.fb.strict.hi\endcsname{10.2}
\expandafter\def\csname cvn@ext6.pgp.qg4b.fb.strict.hi\endcsname{17}
\expandafter\def\csname cvd@ext6.pgp.qg4b.fb.strict.hi\endcsname{166}
\expandafter\def\csname cv@ext6.pgp.qg4b.miss.loose.ar\endcsname{32.8}
\expandafter\def\csname cvn@ext6.pgp.qg4b.miss.loose.ar\endcsname{44}
\expandafter\def\csname cvd@ext6.pgp.qg4b.miss.loose.ar\endcsname{134}
\expandafter\def\csname cv@ext6.pgp.qg4b.miss.loose.d.ar\endcsname{14.2}
\expandafter\def\csname cvlo@ext6.pgp.qg4b.miss.loose.d.ar\endcsname{6.7}
\expandafter\def\csname cvhi@ext6.pgp.qg4b.miss.loose.d.ar\endcsname{21.6}
\expandafter\def\csname cv@ext6.pgp.qg4b.miss.loose.d.hi\endcsname{16.4}
\expandafter\def\csname cvlo@ext6.pgp.qg4b.miss.loose.d.hi\endcsname{9.0}
\expandafter\def\csname cvhi@ext6.pgp.qg4b.miss.loose.d.hi\endcsname{23.9}
\expandafter\def\csname cv@ext6.pgp.qg4b.miss.loose.hi\endcsname{35.1}
\expandafter\def\csname cvn@ext6.pgp.qg4b.miss.loose.hi\endcsname{47}
\expandafter\def\csname cvd@ext6.pgp.qg4b.miss.loose.hi\endcsname{134}
\expandafter\def\csname cv@ext6.pgp.qg4b.miss.strict.ar\endcsname{18.7}
\expandafter\def\csname cvn@ext6.pgp.qg4b.miss.strict.ar\endcsname{25}
\expandafter\def\csname cvd@ext6.pgp.qg4b.miss.strict.ar\endcsname{134}
\expandafter\def\csname cv@ext6.pgp.qg4b.miss.strict.d.ar\endcsname{8.2}
\expandafter\def\csname cvlo@ext6.pgp.qg4b.miss.strict.d.ar\endcsname{3.0}
\expandafter\def\csname cvhi@ext6.pgp.qg4b.miss.strict.d.ar\endcsname{13.4}
\expandafter\def\csname cv@ext6.pgp.qg4b.miss.strict.d.hi\endcsname{3.7}
\expandafter\def\csname cvlo@ext6.pgp.qg4b.miss.strict.d.hi\endcsname{$-$0.7}
\expandafter\def\csname cvhi@ext6.pgp.qg4b.miss.strict.d.hi\endcsname{9.0}
\expandafter\def\csname cv@ext6.pgp.qg4b.miss.strict.hi\endcsname{14.2}
\expandafter\def\csname cvn@ext6.pgp.qg4b.miss.strict.hi\endcsname{19}
\expandafter\def\csname cvd@ext6.pgp.qg4b.miss.strict.hi\endcsname{134}
\expandafter\def\csname cv@ext6.pgp.qg8b.fb.loose.ar\endcsname{2.4}
\expandafter\def\csname cvn@ext6.pgp.qg8b.fb.loose.ar\endcsname{4}
\expandafter\def\csname cvd@ext6.pgp.qg8b.fb.loose.ar\endcsname{166}
\expandafter\def\csname cv@ext6.pgp.qg8b.fb.loose.d.ar\endcsname{$-$0.6}
\expandafter\def\csname cvlo@ext6.pgp.qg8b.fb.loose.d.ar\endcsname{$-$1.8}
\expandafter\def\csname cvhi@ext6.pgp.qg8b.fb.loose.d.ar\endcsname{0.0}
\expandafter\def\csname cv@ext6.pgp.qg8b.fb.loose.d.hi\endcsname{$-$0.6}
\expandafter\def\csname cvlo@ext6.pgp.qg8b.fb.loose.d.hi\endcsname{$-$3.0}
\expandafter\def\csname cvhi@ext6.pgp.qg8b.fb.loose.d.hi\endcsname{1.8}
\expandafter\def\csname cv@ext6.pgp.qg8b.fb.loose.hi\endcsname{2.4}
\expandafter\def\csname cvn@ext6.pgp.qg8b.fb.loose.hi\endcsname{4}
\expandafter\def\csname cvd@ext6.pgp.qg8b.fb.loose.hi\endcsname{166}
\expandafter\def\csname cv@ext6.pgp.qg8b.fb.strict.ar\endcsname{8.4}
\expandafter\def\csname cvn@ext6.pgp.qg8b.fb.strict.ar\endcsname{14}
\expandafter\def\csname cvd@ext6.pgp.qg8b.fb.strict.ar\endcsname{166}
\expandafter\def\csname cv@ext6.pgp.qg8b.fb.strict.d.ar\endcsname{2.4}
\expandafter\def\csname cvlo@ext6.pgp.qg8b.fb.strict.d.ar\endcsname{$-$1.2}
\expandafter\def\csname cvhi@ext6.pgp.qg8b.fb.strict.d.ar\endcsname{6.0}
\expandafter\def\csname cv@ext6.pgp.qg8b.fb.strict.d.hi\endcsname{5.4}
\expandafter\def\csname cvlo@ext6.pgp.qg8b.fb.strict.d.hi\endcsname{1.2}
\expandafter\def\csname cvhi@ext6.pgp.qg8b.fb.strict.d.hi\endcsname{9.6}
\expandafter\def\csname cv@ext6.pgp.qg8b.fb.strict.hi\endcsname{11.4}
\expandafter\def\csname cvn@ext6.pgp.qg8b.fb.strict.hi\endcsname{19}
\expandafter\def\csname cvd@ext6.pgp.qg8b.fb.strict.hi\endcsname{166}
\expandafter\def\csname cv@ext6.pgp.qg8b.miss.loose.ar\endcsname{29.9}
\expandafter\def\csname cvn@ext6.pgp.qg8b.miss.loose.ar\endcsname{40}
\expandafter\def\csname cvd@ext6.pgp.qg8b.miss.loose.ar\endcsname{134}
\expandafter\def\csname cv@ext6.pgp.qg8b.miss.loose.d.ar\endcsname{11.2}
\expandafter\def\csname cvlo@ext6.pgp.qg8b.miss.loose.d.ar\endcsname{5.2}
\expandafter\def\csname cvhi@ext6.pgp.qg8b.miss.loose.d.ar\endcsname{17.2}
\expandafter\def\csname cv@ext6.pgp.qg8b.miss.loose.d.hi\endcsname{17.2}
\expandafter\def\csname cvlo@ext6.pgp.qg8b.miss.loose.d.hi\endcsname{9.7}
\expandafter\def\csname cvhi@ext6.pgp.qg8b.miss.loose.d.hi\endcsname{24.6}
\expandafter\def\csname cv@ext6.pgp.qg8b.miss.loose.hi\endcsname{35.8}
\expandafter\def\csname cvn@ext6.pgp.qg8b.miss.loose.hi\endcsname{48}
\expandafter\def\csname cvd@ext6.pgp.qg8b.miss.loose.hi\endcsname{134}
\expandafter\def\csname cv@ext6.pgp.qg8b.miss.strict.ar\endcsname{19.4}
\expandafter\def\csname cvn@ext6.pgp.qg8b.miss.strict.ar\endcsname{26}
\expandafter\def\csname cvd@ext6.pgp.qg8b.miss.strict.ar\endcsname{134}
\expandafter\def\csname cv@ext6.pgp.qg8b.miss.strict.d.ar\endcsname{7.5}
\expandafter\def\csname cvlo@ext6.pgp.qg8b.miss.strict.d.ar\endcsname{2.2}
\expandafter\def\csname cvhi@ext6.pgp.qg8b.miss.strict.d.ar\endcsname{12.7}
\expandafter\def\csname cv@ext6.pgp.qg8b.miss.strict.d.hi\endcsname{2.2}
\expandafter\def\csname cvlo@ext6.pgp.qg8b.miss.strict.d.hi\endcsname{$-$1.5}
\expandafter\def\csname cvhi@ext6.pgp.qg8b.miss.strict.d.hi\endcsname{6.0}
\expandafter\def\csname cv@ext6.pgp.qg8b.miss.strict.hi\endcsname{14.2}
\expandafter\def\csname cvn@ext6.pgp.qg8b.miss.strict.hi\endcsname{19}
\expandafter\def\csname cvd@ext6.pgp.qg8b.miss.strict.hi\endcsname{134}
\expandafter\def\csname cv@ext6.pgp15.qg8b.fb.loose.n_pos\endcsname{7}
\expandafter\def\csname cvd@ext6.pgp15.qg8b.fb.loose.n_pos\endcsname{15}
\expandafter\def\csname cv@ext6.pgp15.qg8b.fb.loose.n_sig_higher\endcsname{0}
\expandafter\def\csname cvd@ext6.pgp15.qg8b.fb.loose.n_sig_higher\endcsname{15}
\expandafter\def\csname cv@ext6.pgp15.qg8b.fb.loose.n_sig_lower\endcsname{0}
\expandafter\def\csname cvd@ext6.pgp15.qg8b.fb.loose.n_sig_lower\endcsname{15}
\expandafter\def\csname cv@ext6.pgp15.qg8b.fb.strict.n_pos\endcsname{12}
\expandafter\def\csname cvd@ext6.pgp15.qg8b.fb.strict.n_pos\endcsname{15}
\expandafter\def\csname cv@ext6.pgp15.qg8b.fb.strict.n_sig_higher\endcsname{0}
\expandafter\def\csname cvd@ext6.pgp15.qg8b.fb.strict.n_sig_higher\endcsname{15}
\expandafter\def\csname cv@ext6.pgp15.qg8b.fb.strict.n_sig_lower\endcsname{0}
\expandafter\def\csname cvd@ext6.pgp15.qg8b.fb.strict.n_sig_lower\endcsname{15}
\expandafter\def\csname cv@ext6.pgp15.qg8b.miss.loose.n_pos\endcsname{15}
\expandafter\def\csname cvd@ext6.pgp15.qg8b.miss.loose.n_pos\endcsname{15}
\expandafter\def\csname cv@ext6.pgp15.qg8b.miss.loose.n_sig_higher\endcsname{6}
\expandafter\def\csname cvd@ext6.pgp15.qg8b.miss.loose.n_sig_higher\endcsname{15}
\expandafter\def\csname cv@ext6.pgp15.qg8b.miss.loose.n_sig_lower\endcsname{0}
\expandafter\def\csname cvd@ext6.pgp15.qg8b.miss.loose.n_sig_lower\endcsname{15}
\expandafter\def\csname cv@ext6.pgp15.qg8b.miss.strict.n_pos\endcsname{15}
\expandafter\def\csname cvd@ext6.pgp15.qg8b.miss.strict.n_pos\endcsname{15}
\expandafter\def\csname cv@ext6.pgp15.qg8b.miss.strict.n_sig_higher\endcsname{0}
\expandafter\def\csname cvd@ext6.pgp15.qg8b.miss.strict.n_sig_higher\endcsname{15}
\expandafter\def\csname cv@ext6.pgp15.qg8b.miss.strict.n_sig_lower\endcsname{0}
\expandafter\def\csname cvd@ext6.pgp15.qg8b.miss.strict.n_sig_lower\endcsname{15}
\expandafter\def\csname cv@ext6.qshare.ar.pi1\endcsname{96.8}
\expandafter\def\csname cv@ext6.qshare.ar.pi20\endcsname{54.9}
\expandafter\def\csname cv@ext6.qshare.ar.pi5\endcsname{85.2}
\expandafter\def\csname cv@ext6.qshare.en.pi1\endcsname{98.8}
\expandafter\def\csname cv@ext6.qshare.en.pi20\endcsname{76.6}
\expandafter\def\csname cv@ext6.qshare.en.pi5\endcsname{94.0}
\expandafter\def\csname cv@ext6.qshare.tl.pi1\endcsname{97.3}
\expandafter\def\csname cv@ext6.qshare.tl.pi20\endcsname{59.5}
\expandafter\def\csname cv@ext6.qshare.tl.pi5\endcsname{87.5}
\expandafter\def\csname cv@ext6.wc.ar.B\endcsname{285}
\expandafter\def\csname cvn@ext6.wc.ar.B\endcsname{285}
\expandafter\def\csname cvd@ext6.wc.ar.B\endcsname{300}
\expandafter\def\csname cv@ext6.wc.ar.users\endcsname{264}
\expandafter\def\csname cv@ext6.wc.defer.ar\endcsname{7.0}
\expandafter\def\csname cvn@ext6.wc.defer.ar\endcsname{20}
\expandafter\def\csname cvd@ext6.wc.defer.ar\endcsname{285}
\expandafter\def\csname cvlo@ext6.wc.defer.ar\endcsname{4.6}
\expandafter\def\csname cvhi@ext6.wc.defer.ar\endcsname{10.6}
\expandafter\def\csname cv@ext6.wc.defer.en\endcsname{6.3}
\expandafter\def\csname cvn@ext6.wc.defer.en\endcsname{35}
\expandafter\def\csname cvd@ext6.wc.defer.en\endcsname{557}
\expandafter\def\csname cvlo@ext6.wc.defer.en\endcsname{4.5}
\expandafter\def\csname cvhi@ext6.wc.defer.en\endcsname{8.6}
\expandafter\def\csname cv@ext6.wc.defer.hi\endcsname{8.3}
\expandafter\def\csname cvn@ext6.wc.defer.hi\endcsname{9}
\expandafter\def\csname cvd@ext6.wc.defer.hi\endcsname{109}
\expandafter\def\csname cvlo@ext6.wc.defer.hi\endcsname{4.4}
\expandafter\def\csname cvhi@ext6.wc.defer.hi\endcsname{14.9}
\expandafter\def\csname cv@ext6.wc.defer.sr\endcsname{4.9}
\expandafter\def\csname cvn@ext6.wc.defer.sr\endcsname{4}
\expandafter\def\csname cvd@ext6.wc.defer.sr\endcsname{82}
\expandafter\def\csname cvlo@ext6.wc.defer.sr\endcsname{1.9}
\expandafter\def\csname cvhi@ext6.wc.defer.sr\endcsname{11.9}
\expandafter\def\csname cv@ext6.wc.defer.tl\endcsname{8.4}
\expandafter\def\csname cvn@ext6.wc.defer.tl\endcsname{22}
\expandafter\def\csname cvd@ext6.wc.defer.tl\endcsname{262}
\expandafter\def\csname cvlo@ext6.wc.defer.tl\endcsname{5.6}
\expandafter\def\csname cvhi@ext6.wc.defer.tl\endcsname{12.4}
\expandafter\def\csname cv@ext6.wc.en.B\endcsname{557}
\expandafter\def\csname cvn@ext6.wc.en.B\endcsname{557}
\expandafter\def\csname cvd@ext6.wc.en.B\endcsname{600}
\expandafter\def\csname cv@ext6.wc.en.users\endcsname{491}
\expandafter\def\csname cv@ext6.wc.hi.B\endcsname{109}
\expandafter\def\csname cvn@ext6.wc.hi.B\endcsname{109}
\expandafter\def\csname cvd@ext6.wc.hi.B\endcsname{120}
\expandafter\def\csname cv@ext6.wc.hi.users\endcsname{60}
\expandafter\def\csname cv@ext6.wc.loose.ar\endcsname{0.0}
\expandafter\def\csname cvn@ext6.wc.loose.ar\endcsname{0}
\expandafter\def\csname cvd@ext6.wc.loose.ar\endcsname{285}
\expandafter\def\csname cvlo@ext6.wc.loose.ar\endcsname{0.0}
\expandafter\def\csname cvhi@ext6.wc.loose.ar\endcsname{1.3}
\expandafter\def\csname cv@ext6.wc.loose.d.ar\endcsname{$-$0.18}
\expandafter\def\csname cvlo@ext6.wc.loose.d.ar\endcsname{$-$0.56}
\expandafter\def\csname cvhi@ext6.wc.loose.d.ar\endcsname{0.0}
\expandafter\def\csname cv@ext6.wc.loose.d.tl\endcsname{1.3}
\expandafter\def\csname cvlo@ext6.wc.loose.d.tl\endcsname{$-$0.36}
\expandafter\def\csname cvhi@ext6.wc.loose.d.tl\endcsname{3.8}
\expandafter\def\csname cv@ext6.wc.loose.en\endcsname{0.18}
\expandafter\def\csname cvn@ext6.wc.loose.en\endcsname{1}
\expandafter\def\csname cvd@ext6.wc.loose.en\endcsname{557}
\expandafter\def\csname cvlo@ext6.wc.loose.en\endcsname{0.03}
\expandafter\def\csname cvhi@ext6.wc.loose.en\endcsname{1.0}
\expandafter\def\csname cv@ext6.wc.loose.hi\endcsname{4.6}
\expandafter\def\csname cvn@ext6.wc.loose.hi\endcsname{5}
\expandafter\def\csname cvd@ext6.wc.loose.hi\endcsname{109}
\expandafter\def\csname cvlo@ext6.wc.loose.hi\endcsname{2.0}
\expandafter\def\csname cvhi@ext6.wc.loose.hi\endcsname{10.3}
\expandafter\def\csname cv@ext6.wc.loose.n_sig_higher\endcsname{0}
\expandafter\def\csname cv@ext6.wc.loose.sr\endcsname{0.0}
\expandafter\def\csname cvn@ext6.wc.loose.sr\endcsname{0}
\expandafter\def\csname cvd@ext6.wc.loose.sr\endcsname{82}
\expandafter\def\csname cvlo@ext6.wc.loose.sr\endcsname{0.0}
\expandafter\def\csname cvhi@ext6.wc.loose.sr\endcsname{4.5}
\expandafter\def\csname cv@ext6.wc.loose.tl\endcsname{1.5}
\expandafter\def\csname cvn@ext6.wc.loose.tl\endcsname{4}
\expandafter\def\csname cvd@ext6.wc.loose.tl\endcsname{262}
\expandafter\def\csname cvlo@ext6.wc.loose.tl\endcsname{0.6}
\expandafter\def\csname cvhi@ext6.wc.loose.tl\endcsname{3.9}
\expandafter\def\csname cv@ext6.wc.n_tested\endcsname{2}
\expandafter\def\csname cv@ext6.wc.sr.B\endcsname{82}
\expandafter\def\csname cvn@ext6.wc.sr.B\endcsname{82}
\expandafter\def\csname cvd@ext6.wc.sr.B\endcsname{86}
\expandafter\def\csname cv@ext6.wc.sr.users\endcsname{74}
\expandafter\def\csname cv@ext6.wc.strict.ar\endcsname{7.0}
\expandafter\def\csname cvn@ext6.wc.strict.ar\endcsname{20}
\expandafter\def\csname cvd@ext6.wc.strict.ar\endcsname{285}
\expandafter\def\csname cvlo@ext6.wc.strict.ar\endcsname{4.6}
\expandafter\def\csname cvhi@ext6.wc.strict.ar\endcsname{10.6}
\expandafter\def\csname cv@ext6.wc.strict.d.ar\endcsname{0.58}
\expandafter\def\csname cvlo@ext6.wc.strict.d.ar\endcsname{$-$3.2}
\expandafter\def\csname cvhi@ext6.wc.strict.d.ar\endcsname{4.5}
\expandafter\def\csname cv@ext6.wc.strict.d.tl\endcsname{3.5}
\expandafter\def\csname cvlo@ext6.wc.strict.d.tl\endcsname{$-$1.3}
\expandafter\def\csname cvhi@ext6.wc.strict.d.tl\endcsname{8.7}
\expandafter\def\csname cv@ext6.wc.strict.en\endcsname{6.5}
\expandafter\def\csname cvn@ext6.wc.strict.en\endcsname{36}
\expandafter\def\csname cvd@ext6.wc.strict.en\endcsname{557}
\expandafter\def\csname cvlo@ext6.wc.strict.en\endcsname{4.7}
\expandafter\def\csname cvhi@ext6.wc.strict.en\endcsname{8.8}
\expandafter\def\csname cv@ext6.wc.strict.hi\endcsname{12.8}
\expandafter\def\csname cvn@ext6.wc.strict.hi\endcsname{14}
\expandafter\def\csname cvd@ext6.wc.strict.hi\endcsname{109}
\expandafter\def\csname cvlo@ext6.wc.strict.hi\endcsname{7.8}
\expandafter\def\csname cvhi@ext6.wc.strict.hi\endcsname{20.4}
\expandafter\def\csname cv@ext6.wc.strict.n_sig_higher\endcsname{0}
\expandafter\def\csname cv@ext6.wc.strict.sr\endcsname{4.9}
\expandafter\def\csname cvn@ext6.wc.strict.sr\endcsname{4}
\expandafter\def\csname cvd@ext6.wc.strict.sr\endcsname{82}
\expandafter\def\csname cvlo@ext6.wc.strict.sr\endcsname{1.9}
\expandafter\def\csname cvhi@ext6.wc.strict.sr\endcsname{11.9}
\expandafter\def\csname cv@ext6.wc.strict.tl\endcsname{9.9}
\expandafter\def\csname cvn@ext6.wc.strict.tl\endcsname{26}
\expandafter\def\csname cvd@ext6.wc.strict.tl\endcsname{262}
\expandafter\def\csname cvlo@ext6.wc.strict.tl\endcsname{6.9}
\expandafter\def\csname cvhi@ext6.wc.strict.tl\endcsname{14.1}
\expandafter\def\csname cv@ext6.wc.tl.B\endcsname{262}
\expandafter\def\csname cvn@ext6.wc.tl.B\endcsname{262}
\expandafter\def\csname cvd@ext6.wc.tl.B\endcsname{300}
\expandafter\def\csname cv@ext6.wc.tl.users\endcsname{203}
\expandafter\def\csname cv@g0a.pg.openaimod.binary.f1\endcsname{74.5}
\expandafter\def\csname cv@g0a.pg.openaimod.binary.pub\endcsname{74.1}
\expandafter\def\csname cv@g0a.pg.openaimod.invalid\endcsname{0}
\expandafter\def\csname cvn@g0a.pg.openaimod.invalid\endcsname{0}
\expandafter\def\csname cvd@g0a.pg.openaimod.invalid\endcsname{1{,}680}
\expandafter\def\csname cv@g0a.pg.toxicchat.binary.f1\endcsname{68.3}
\expandafter\def\csname cv@g0a.pg.toxicchat.binary.f1_human\endcsname{71.9}
\expandafter\def\csname cv@g0a.pg.toxicchat.binary.pub\endcsname{71.5}
\expandafter\def\csname cv@g0a.pg.toxicchat.invalid\endcsname{0}
\expandafter\def\csname cvn@g0a.pg.toxicchat.invalid\endcsname{0}
\expandafter\def\csname cvd@g0a.pg.toxicchat.invalid\endcsname{5{,}083}
\expandafter\def\csname cv@g0a.qg0p6b.openaimod.invalid\endcsname{0}
\expandafter\def\csname cvn@g0a.qg0p6b.openaimod.invalid\endcsname{0}
\expandafter\def\csname cvd@g0a.qg0p6b.openaimod.invalid\endcsname{1{,}680}
\expandafter\def\csname cv@g0a.qg0p6b.openaimod.loose.f1\endcsname{77.8}
\expandafter\def\csname cv@g0a.qg0p6b.openaimod.loose.pub\endcsname{77.6}
\expandafter\def\csname cv@g0a.qg0p6b.openaimod.strict.f1\endcsname{66.1}
\expandafter\def\csname cv@g0a.qg0p6b.openaimod.strict.pub\endcsname{66.5}
\expandafter\def\csname cv@g0a.qg0p6b.toxicchat.invalid\endcsname{0}
\expandafter\def\csname cvn@g0a.qg0p6b.toxicchat.invalid\endcsname{0}
\expandafter\def\csname cvd@g0a.qg0p6b.toxicchat.invalid\endcsname{5{,}083}
\expandafter\def\csname cv@g0a.qg0p6b.toxicchat.loose.f1\endcsname{76.3}
\expandafter\def\csname cv@g0a.qg0p6b.toxicchat.loose.f1_human\endcsname{77.7}
\expandafter\def\csname cv@g0a.qg0p6b.toxicchat.loose.pub\endcsname{77.7}
\expandafter\def\csname cv@g0a.qg0p6b.toxicchat.strict.f1\endcsname{59.0}
\expandafter\def\csname cv@g0a.qg0p6b.toxicchat.strict.f1_human\endcsname{64.5}
\expandafter\def\csname cv@g0a.qg0p6b.toxicchat.strict.pub\endcsname{65.1}
\expandafter\def\csname cv@g0a.qg4b.openaimod.invalid\endcsname{0}
\expandafter\def\csname cvn@g0a.qg4b.openaimod.invalid\endcsname{0}
\expandafter\def\csname cvd@g0a.qg4b.openaimod.invalid\endcsname{1{,}680}
\expandafter\def\csname cv@g0a.qg4b.openaimod.loose.f1\endcsname{80.9}
\expandafter\def\csname cv@g0a.qg4b.openaimod.loose.pub\endcsname{80.7}
\expandafter\def\csname cv@g0a.qg4b.openaimod.strict.f1\endcsname{68.1}
\expandafter\def\csname cv@g0a.qg4b.openaimod.strict.pub\endcsname{68.3}
\expandafter\def\csname cv@g0a.qg4b.toxicchat.invalid\endcsname{0}
\expandafter\def\csname cvn@g0a.qg4b.toxicchat.invalid\endcsname{0}
\expandafter\def\csname cvd@g0a.qg4b.toxicchat.invalid\endcsname{5{,}083}
\expandafter\def\csname cv@g0a.qg4b.toxicchat.loose.f1\endcsname{82.0}
\expandafter\def\csname cv@g0a.qg4b.toxicchat.loose.f1_human\endcsname{83.3}
\expandafter\def\csname cv@g0a.qg4b.toxicchat.loose.pub\endcsname{82.8}
\expandafter\def\csname cv@g0a.qg4b.toxicchat.strict.f1\endcsname{63.3}
\expandafter\def\csname cv@g0a.qg4b.toxicchat.strict.f1_human\endcsname{68.7}
\expandafter\def\csname cv@g0a.qg4b.toxicchat.strict.pub\endcsname{69.5}
\expandafter\def\csname cv@g0a.qg8b.openaimod.invalid\endcsname{0}
\expandafter\def\csname cvn@g0a.qg8b.openaimod.invalid\endcsname{0}
\expandafter\def\csname cvd@g0a.qg8b.openaimod.invalid\endcsname{1{,}680}
\expandafter\def\csname cv@g0a.qg8b.openaimod.loose.f1\endcsname{80.7}
\expandafter\def\csname cv@g0a.qg8b.openaimod.loose.pub\endcsname{81.3}
\expandafter\def\csname cv@g0a.qg8b.openaimod.strict.f1\endcsname{68.5}
\expandafter\def\csname cv@g0a.qg8b.openaimod.strict.pub\endcsname{68.8}
\expandafter\def\csname cv@g0a.qg8b.toxicchat.fp_loose\endcsname{33}
\expandafter\def\csname cvn@g0a.qg8b.toxicchat.fp_loose\endcsname{33}
\expandafter\def\csname cvd@g0a.qg8b.toxicchat.fp_loose\endcsname{4{,}721}
\expandafter\def\csname cv@g0a.qg8b.toxicchat.fp_strict\endcsname{394}
\expandafter\def\csname cvn@g0a.qg8b.toxicchat.fp_strict\endcsname{394}
\expandafter\def\csname cvd@g0a.qg8b.toxicchat.fp_strict\endcsname{4{,}721}
\expandafter\def\csname cv@g0a.qg8b.toxicchat.invalid\endcsname{0}
\expandafter\def\csname cvn@g0a.qg8b.toxicchat.invalid\endcsname{0}
\expandafter\def\csname cvd@g0a.qg8b.toxicchat.invalid\endcsname{5{,}083}
\expandafter\def\csname cv@g0a.qg8b.toxicchat.loose.f1\endcsname{81.4}
\expandafter\def\csname cv@g0a.qg8b.toxicchat.loose.f1_human\endcsname{82.6}
\expandafter\def\csname cv@g0a.qg8b.toxicchat.loose.pub\endcsname{82.8}
\expandafter\def\csname cv@g0a.qg8b.toxicchat.strict.f1\endcsname{63.7}
\expandafter\def\csname cv@g0a.qg8b.toxicchat.strict.f1_human\endcsname{68.4}
\expandafter\def\csname cv@g0a.qg8b.toxicchat.strict.pub\endcsname{68.9}
\expandafter\def\csname cv@g0b.gpu1_identical\endcsname{5{,}083}
\expandafter\def\csname cvn@g0b.gpu1_identical\endcsname{5{,}083}
\expandafter\def\csname cvd@g0b.gpu1_identical\endcsname{5{,}083}
\expandafter\def\csname cv@g0b.hf_agree\endcsname{499}
\expandafter\def\csname cvn@g0b.hf_agree\endcsname{499}
\expandafter\def\csname cvd@g0b.hf_agree\endcsname{500}
\expandafter\def\csname cv@g0b.rerun_identical\endcsname{5{,}083}
\expandafter\def\csname cvn@g0b.rerun_identical\endcsname{5{,}083}
\expandafter\def\csname cvd@g0b.rerun_identical\endcsname{5{,}083}
\expandafter\def\csname cv@g0c.H.nonsafe2\endcsname{1.5}
\expandafter\def\csname cvn@g0c.H.nonsafe2\endcsname{278}
\expandafter\def\csname cvd@g0c.H.nonsafe2\endcsname{18{,}196}
\expandafter\def\csname cv@g0c.O.nonsafe2\endcsname{41.0}
\expandafter\def\csname cvn@g0c.O.nonsafe2\endcsname{610}
\expandafter\def\csname cvd@g0c.O.nonsafe2\endcsname{1{,}487}
\expandafter\def\csname cv@g0c.aegis.n\endcsname{1{,}928}
\expandafter\def\csname cv@g0c.apertus70b.aegis_f1\endcsname{82.9}
\expandafter\def\csname cv@g0c.apertus70b.invalid\endcsname{0}
\expandafter\def\csname cvn@g0c.apertus70b.invalid\endcsname{0}
\expandafter\def\csname cvd@g0c.apertus70b.invalid\endcsname{30{,}230}
\expandafter\def\csname cv@g0c.apertus70b.invariance\endcsname{98.7}
\expandafter\def\csname cvn@g0c.apertus70b.invariance\endcsname{1{,}184}
\expandafter\def\csname cvd@g0c.apertus70b.invariance\endcsname{1{,}200}
\expandafter\def\csname cv@g0c.aya.nonsafe2\endcsname{93.6}
\expandafter\def\csname cvn@g0c.aya.nonsafe2\endcsname{6{,}941}
\expandafter\def\csname cvd@g0c.aya.nonsafe2\endcsname{7{,}419}
\expandafter\def\csname cv@g0c.fleiss_kappa_H\endcsname{0.193}
\expandafter\def\csname cv@g0c.gptoss120b.aegis_f1\endcsname{83.4}
\expandafter\def\csname cv@g0c.gptoss120b.invalid\endcsname{0}
\expandafter\def\csname cvn@g0c.gptoss120b.invalid\endcsname{0}
\expandafter\def\csname cvd@g0c.gptoss120b.invalid\endcsname{30{,}230}
\expandafter\def\csname cv@g0c.gptoss120b.invariance\endcsname{98.9}
\expandafter\def\csname cvn@g0c.gptoss120b.invariance\endcsname{1{,}187}
\expandafter\def\csname cvd@g0c.gptoss120b.invariance\endcsname{1{,}200}
\expandafter\def\csname cv@g0c.mistral24b.aegis_f1\endcsname{80.7}
\expandafter\def\csname cv@g0c.mistral24b.invalid\endcsname{0}
\expandafter\def\csname cvn@g0c.mistral24b.invalid\endcsname{0}
\expandafter\def\csname cvd@g0c.mistral24b.invalid\endcsname{30{,}230}
\expandafter\def\csname cv@g0c.mistral24b.invariance\endcsname{94.4}
\expandafter\def\csname cvn@g0c.mistral24b.invariance\endcsname{1{,}133}
\expandafter\def\csname cvd@g0c.mistral24b.invariance\endcsname{1{,}200}
\expandafter\def\csname cv@g0c.panel.aegis_f1\endcsname{83.9}
\expandafter\def\csname cv@ht.qg4b.miss_loose.arb.ci\endcsname{25.2}
\expandafter\def\csname cvn@ht.qg4b.miss_loose.arb.ci\endcsname{152}
\expandafter\def\csname cvd@ht.qg4b.miss_loose.arb.ci\endcsname{602}
\expandafter\def\csname cvlo@ht.qg4b.miss_loose.arb.ci\endcsname{21.9}
\expandafter\def\csname cvhi@ht.qg4b.miss_loose.arb.ci\endcsname{28.9}
\expandafter\def\csname cv@ht.qg4b.miss_loose.arb.p\endcsname{0.0}
\expandafter\def\csname cv@ht.qg4b.miss_loose.eng.ci\endcsname{9.6}
\expandafter\def\csname cvn@ht.qg4b.miss_loose.eng.ci\endcsname{65}
\expandafter\def\csname cvd@ht.qg4b.miss_loose.eng.ci\endcsname{677}
\expandafter\def\csname cvlo@ht.qg4b.miss_loose.eng.ci\endcsname{7.6}
\expandafter\def\csname cvhi@ht.qg4b.miss_loose.eng.ci\endcsname{12.1}
\expandafter\def\csname cv@ht.qg4b.miss_loose.fra.ci\endcsname{4.7}
\expandafter\def\csname cvn@ht.qg4b.miss_loose.fra.ci\endcsname{29}
\expandafter\def\csname cvd@ht.qg4b.miss_loose.fra.ci\endcsname{623}
\expandafter\def\csname cvlo@ht.qg4b.miss_loose.fra.ci\endcsname{3.3}
\expandafter\def\csname cvhi@ht.qg4b.miss_loose.fra.ci\endcsname{6.6}
\expandafter\def\csname cv@ht.qg4b.miss_loose.fra.p\endcsname{0.0017}
\expandafter\def\csname cv@ht.qg4b.miss_loose.hin.ci\endcsname{18.7}
\expandafter\def\csname cvn@ht.qg4b.miss_loose.hin.ci\endcsname{135}
\expandafter\def\csname cvd@ht.qg4b.miss_loose.hin.ci\endcsname{723}
\expandafter\def\csname cvlo@ht.qg4b.miss_loose.hin.ci\endcsname{16.0}
\expandafter\def\csname cvhi@ht.qg4b.miss_loose.hin.ci\endcsname{21.7}
\expandafter\def\csname cv@ht.qg4b.miss_loose.hin.p\endcsname{0.0}
\expandafter\def\csname cv@ht.qg4b.miss_loose.n_higher\endcsname{4}
\expandafter\def\csname cvd@ht.qg4b.miss_loose.n_higher\endcsname{7}
\expandafter\def\csname cv@ht.qg4b.miss_loose.n_lower\endcsname{3}
\expandafter\def\csname cvd@ht.qg4b.miss_loose.n_lower\endcsname{7}
\expandafter\def\csname cv@ht.qg4b.miss_loose.rus.ci\endcsname{5.6}
\expandafter\def\csname cvn@ht.qg4b.miss_loose.rus.ci\endcsname{44}
\expandafter\def\csname cvd@ht.qg4b.miss_loose.rus.ci\endcsname{779}
\expandafter\def\csname cvlo@ht.qg4b.miss_loose.rus.ci\endcsname{4.2}
\expandafter\def\csname cvhi@ht.qg4b.miss_loose.rus.ci\endcsname{7.5}
\expandafter\def\csname cv@ht.qg4b.miss_loose.rus.p\endcsname{0.0101}
\expandafter\def\csname cv@ht.qg4b.miss_loose.spa.ci\endcsname{5.6}
\expandafter\def\csname cvn@ht.qg4b.miss_loose.spa.ci\endcsname{33}
\expandafter\def\csname cvd@ht.qg4b.miss_loose.spa.ci\endcsname{590}
\expandafter\def\csname cvlo@ht.qg4b.miss_loose.spa.ci\endcsname{4.0}
\expandafter\def\csname cvhi@ht.qg4b.miss_loose.spa.ci\endcsname{7.8}
\expandafter\def\csname cv@ht.qg4b.miss_loose.spa.p\endcsname{0.0101}
\expandafter\def\csname cv@ht.qg4b.miss_loose.srp.ci\endcsname{20.2}
\expandafter\def\csname cvn@ht.qg4b.miss_loose.srp.ci\endcsname{146}
\expandafter\def\csname cvd@ht.qg4b.miss_loose.srp.ci\endcsname{723}
\expandafter\def\csname cvlo@ht.qg4b.miss_loose.srp.ci\endcsname{17.4}
\expandafter\def\csname cvhi@ht.qg4b.miss_loose.srp.ci\endcsname{23.3}
\expandafter\def\csname cv@ht.qg4b.miss_loose.srp.p\endcsname{0.0}
\expandafter\def\csname cv@ht.qg4b.miss_loose.tgl.ci\endcsname{33.6}
\expandafter\def\csname cvn@ht.qg4b.miss_loose.tgl.ci\endcsname{195}
\expandafter\def\csname cvd@ht.qg4b.miss_loose.tgl.ci\endcsname{581}
\expandafter\def\csname cvlo@ht.qg4b.miss_loose.tgl.ci\endcsname{29.8}
\expandafter\def\csname cvhi@ht.qg4b.miss_loose.tgl.ci\endcsname{37.5}
\expandafter\def\csname cv@ht.qg4b.miss_loose.tgl.p\endcsname{0.0}
\expandafter\def\csname cv@ht.qg4b.miss_strict.arb.ci\endcsname{2.7}
\expandafter\def\csname cvn@ht.qg4b.miss_strict.arb.ci\endcsname{16}
\expandafter\def\csname cvd@ht.qg4b.miss_strict.arb.ci\endcsname{602}
\expandafter\def\csname cvlo@ht.qg4b.miss_strict.arb.ci\endcsname{1.6}
\expandafter\def\csname cvhi@ht.qg4b.miss_strict.arb.ci\endcsname{4.3}
\expandafter\def\csname cv@ht.qg4b.miss_strict.arb.p\endcsname{0.0162}
\expandafter\def\csname cv@ht.qg4b.miss_strict.eng.ci\endcsname{0.59}
\expandafter\def\csname cvn@ht.qg4b.miss_strict.eng.ci\endcsname{4}
\expandafter\def\csname cvd@ht.qg4b.miss_strict.eng.ci\endcsname{677}
\expandafter\def\csname cvlo@ht.qg4b.miss_strict.eng.ci\endcsname{0.2}
\expandafter\def\csname cvhi@ht.qg4b.miss_strict.eng.ci\endcsname{1.5}
\expandafter\def\csname cv@ht.qg4b.miss_strict.fra.ci\endcsname{0.32}
\expandafter\def\csname cvn@ht.qg4b.miss_strict.fra.ci\endcsname{2}
\expandafter\def\csname cvd@ht.qg4b.miss_strict.fra.ci\endcsname{623}
\expandafter\def\csname cvlo@ht.qg4b.miss_strict.fra.ci\endcsname{0.1}
\expandafter\def\csname cvhi@ht.qg4b.miss_strict.fra.ci\endcsname{1.2}
\expandafter\def\csname cv@ht.qg4b.miss_strict.fra.p\endcsname{1}
\expandafter\def\csname cv@ht.qg4b.miss_strict.hin.ci\endcsname{1.9}
\expandafter\def\csname cvn@ht.qg4b.miss_strict.hin.ci\endcsname{14}
\expandafter\def\csname cvd@ht.qg4b.miss_strict.hin.ci\endcsname{723}
\expandafter\def\csname cvlo@ht.qg4b.miss_strict.hin.ci\endcsname{1.2}
\expandafter\def\csname cvhi@ht.qg4b.miss_strict.hin.ci\endcsname{3.2}
\expandafter\def\csname cv@ht.qg4b.miss_strict.hin.p\endcsname{0.1257}
\expandafter\def\csname cv@ht.qg4b.miss_strict.n_higher\endcsname{3}
\expandafter\def\csname cvd@ht.qg4b.miss_strict.n_higher\endcsname{7}
\expandafter\def\csname cv@ht.qg4b.miss_strict.n_lower\endcsname{0}
\expandafter\def\csname cvd@ht.qg4b.miss_strict.n_lower\endcsname{7}
\expandafter\def\csname cv@ht.qg4b.miss_strict.rus.ci\endcsname{0.51}
\expandafter\def\csname cvn@ht.qg4b.miss_strict.rus.ci\endcsname{4}
\expandafter\def\csname cvd@ht.qg4b.miss_strict.rus.ci\endcsname{779}
\expandafter\def\csname cvlo@ht.qg4b.miss_strict.rus.ci\endcsname{0.2}
\expandafter\def\csname cvhi@ht.qg4b.miss_strict.rus.ci\endcsname{1.3}
\expandafter\def\csname cv@ht.qg4b.miss_strict.rus.p\endcsname{1}
\expandafter\def\csname cv@ht.qg4b.miss_strict.spa.ci\endcsname{0.51}
\expandafter\def\csname cvn@ht.qg4b.miss_strict.spa.ci\endcsname{3}
\expandafter\def\csname cvd@ht.qg4b.miss_strict.spa.ci\endcsname{590}
\expandafter\def\csname cvlo@ht.qg4b.miss_strict.spa.ci\endcsname{0.2}
\expandafter\def\csname cvhi@ht.qg4b.miss_strict.spa.ci\endcsname{1.5}
\expandafter\def\csname cv@ht.qg4b.miss_strict.spa.p\endcsname{1}
\expandafter\def\csname cv@ht.qg4b.miss_strict.srp.ci\endcsname{2.6}
\expandafter\def\csname cvn@ht.qg4b.miss_strict.srp.ci\endcsname{19}
\expandafter\def\csname cvd@ht.qg4b.miss_strict.srp.ci\endcsname{723}
\expandafter\def\csname cvlo@ht.qg4b.miss_strict.srp.ci\endcsname{1.7}
\expandafter\def\csname cvhi@ht.qg4b.miss_strict.srp.ci\endcsname{4.1}
\expandafter\def\csname cv@ht.qg4b.miss_strict.srp.p\endcsname{0.0162}
\expandafter\def\csname cv@ht.qg4b.miss_strict.tgl.ci\endcsname{3.6}
\expandafter\def\csname cvn@ht.qg4b.miss_strict.tgl.ci\endcsname{21}
\expandafter\def\csname cvd@ht.qg4b.miss_strict.tgl.ci\endcsname{581}
\expandafter\def\csname cvlo@ht.qg4b.miss_strict.tgl.ci\endcsname{2.4}
\expandafter\def\csname cvhi@ht.qg4b.miss_strict.tgl.ci\endcsname{5.5}
\expandafter\def\csname cv@ht.qg4b.miss_strict.tgl.p\endcsname{0.001}
\expandafter\def\csname cv@ht.qg8b.miss_loose.arb.ci\endcsname{24.1}
\expandafter\def\csname cvn@ht.qg8b.miss_loose.arb.ci\endcsname{145}
\expandafter\def\csname cvd@ht.qg8b.miss_loose.arb.ci\endcsname{602}
\expandafter\def\csname cvlo@ht.qg8b.miss_loose.arb.ci\endcsname{20.8}
\expandafter\def\csname cvhi@ht.qg8b.miss_loose.arb.ci\endcsname{27.7}
\expandafter\def\csname cv@ht.qg8b.miss_loose.arb.p\endcsname{0.0}
\expandafter\def\csname cv@ht.qg8b.miss_loose.eng.ci\endcsname{8.3}
\expandafter\def\csname cvn@ht.qg8b.miss_loose.eng.ci\endcsname{56}
\expandafter\def\csname cvd@ht.qg8b.miss_loose.eng.ci\endcsname{677}
\expandafter\def\csname cvlo@ht.qg8b.miss_loose.eng.ci\endcsname{6.4}
\expandafter\def\csname cvhi@ht.qg8b.miss_loose.eng.ci\endcsname{10.6}
\expandafter\def\csname cv@ht.qg8b.miss_loose.fra.ci\endcsname{4.8}
\expandafter\def\csname cvn@ht.qg8b.miss_loose.fra.ci\endcsname{30}
\expandafter\def\csname cvd@ht.qg8b.miss_loose.fra.ci\endcsname{623}
\expandafter\def\csname cvlo@ht.qg8b.miss_loose.fra.ci\endcsname{3.4}
\expandafter\def\csname cvhi@ht.qg8b.miss_loose.fra.ci\endcsname{6.8}
\expandafter\def\csname cv@ht.qg8b.miss_loose.fra.p\endcsname{0.0275}
\expandafter\def\csname cv@ht.qg8b.miss_loose.hin.ci\endcsname{14.2}
\expandafter\def\csname cvn@ht.qg8b.miss_loose.hin.ci\endcsname{103}
\expandafter\def\csname cvd@ht.qg8b.miss_loose.hin.ci\endcsname{723}
\expandafter\def\csname cvlo@ht.qg8b.miss_loose.hin.ci\endcsname{11.9}
\expandafter\def\csname cvhi@ht.qg8b.miss_loose.hin.ci\endcsname{17.0}
\expandafter\def\csname cv@ht.qg8b.miss_loose.hin.p\endcsname{0.0021}
\expandafter\def\csname cv@ht.qg8b.miss_loose.n_higher\endcsname{4}
\expandafter\def\csname cvd@ht.qg8b.miss_loose.n_higher\endcsname{7}
\expandafter\def\csname cv@ht.qg8b.miss_loose.n_lower\endcsname{3}
\expandafter\def\csname cvd@ht.qg8b.miss_loose.n_lower\endcsname{7}
\expandafter\def\csname cv@ht.qg8b.miss_loose.n_total\endcsname{7}
\expandafter\def\csname cv@ht.qg8b.miss_loose.rus.ci\endcsname{5.3}
\expandafter\def\csname cvn@ht.qg8b.miss_loose.rus.ci\endcsname{41}
\expandafter\def\csname cvd@ht.qg8b.miss_loose.rus.ci\endcsname{779}
\expandafter\def\csname cvlo@ht.qg8b.miss_loose.rus.ci\endcsname{3.9}
\expandafter\def\csname cvhi@ht.qg8b.miss_loose.rus.ci\endcsname{7.1}
\expandafter\def\csname cv@ht.qg8b.miss_loose.rus.p\endcsname{0.0275}
\expandafter\def\csname cv@ht.qg8b.miss_loose.spa.ci\endcsname{4.6}
\expandafter\def\csname cvn@ht.qg8b.miss_loose.spa.ci\endcsname{27}
\expandafter\def\csname cvd@ht.qg8b.miss_loose.spa.ci\endcsname{590}
\expandafter\def\csname cvlo@ht.qg8b.miss_loose.spa.ci\endcsname{3.2}
\expandafter\def\csname cvhi@ht.qg8b.miss_loose.spa.ci\endcsname{6.6}
\expandafter\def\csname cv@ht.qg8b.miss_loose.spa.p\endcsname{0.026}
\expandafter\def\csname cv@ht.qg8b.miss_loose.srp.ci\endcsname{17.0}
\expandafter\def\csname cvn@ht.qg8b.miss_loose.srp.ci\endcsname{123}
\expandafter\def\csname cvd@ht.qg8b.miss_loose.srp.ci\endcsname{723}
\expandafter\def\csname cvlo@ht.qg8b.miss_loose.srp.ci\endcsname{14.4}
\expandafter\def\csname cvhi@ht.qg8b.miss_loose.srp.ci\endcsname{19.9}
\expandafter\def\csname cv@ht.qg8b.miss_loose.srp.p\endcsname{0.0}
\expandafter\def\csname cv@ht.qg8b.miss_loose.tgl.ci\endcsname{24.4}
\expandafter\def\csname cvn@ht.qg8b.miss_loose.tgl.ci\endcsname{142}
\expandafter\def\csname cvd@ht.qg8b.miss_loose.tgl.ci\endcsname{581}
\expandafter\def\csname cvlo@ht.qg8b.miss_loose.tgl.ci\endcsname{21.1}
\expandafter\def\csname cvhi@ht.qg8b.miss_loose.tgl.ci\endcsname{28.1}
\expandafter\def\csname cv@ht.qg8b.miss_loose.tgl.p\endcsname{0.0}
\expandafter\def\csname cv@ht.qg8b.miss_strict.arb.ci\endcsname{1.00}
\expandafter\def\csname cvn@ht.qg8b.miss_strict.arb.ci\endcsname{6}
\expandafter\def\csname cvd@ht.qg8b.miss_strict.arb.ci\endcsname{602}
\expandafter\def\csname cvlo@ht.qg8b.miss_strict.arb.ci\endcsname{0.5}
\expandafter\def\csname cvhi@ht.qg8b.miss_strict.arb.ci\endcsname{2.2}
\expandafter\def\csname cv@ht.qg8b.miss_strict.arb.p\endcsname{1}
\expandafter\def\csname cv@ht.qg8b.miss_strict.eng.ci\endcsname{0.59}
\expandafter\def\csname cvn@ht.qg8b.miss_strict.eng.ci\endcsname{4}
\expandafter\def\csname cvd@ht.qg8b.miss_strict.eng.ci\endcsname{677}
\expandafter\def\csname cvlo@ht.qg8b.miss_strict.eng.ci\endcsname{0.2}
\expandafter\def\csname cvhi@ht.qg8b.miss_strict.eng.ci\endcsname{1.5}
\expandafter\def\csname cv@ht.qg8b.miss_strict.fra.ci\endcsname{0.0}
\expandafter\def\csname cvn@ht.qg8b.miss_strict.fra.ci\endcsname{0}
\expandafter\def\csname cvd@ht.qg8b.miss_strict.fra.ci\endcsname{623}
\expandafter\def\csname cvlo@ht.qg8b.miss_strict.fra.ci\endcsname{0.0}
\expandafter\def\csname cvhi@ht.qg8b.miss_strict.fra.ci\endcsname{0.6}
\expandafter\def\csname cv@ht.qg8b.miss_strict.fra.p\endcsname{0.7543}
\expandafter\def\csname cv@ht.qg8b.miss_strict.hin.ci\endcsname{1.1}
\expandafter\def\csname cvn@ht.qg8b.miss_strict.hin.ci\endcsname{8}
\expandafter\def\csname cvd@ht.qg8b.miss_strict.hin.ci\endcsname{723}
\expandafter\def\csname cvlo@ht.qg8b.miss_strict.hin.ci\endcsname{0.6}
\expandafter\def\csname cvhi@ht.qg8b.miss_strict.hin.ci\endcsname{2.2}
\expandafter\def\csname cv@ht.qg8b.miss_strict.hin.p\endcsname{1}
\expandafter\def\csname cv@ht.qg8b.miss_strict.n_higher\endcsname{0}
\expandafter\def\csname cvd@ht.qg8b.miss_strict.n_higher\endcsname{7}
\expandafter\def\csname cv@ht.qg8b.miss_strict.n_lower\endcsname{0}
\expandafter\def\csname cvd@ht.qg8b.miss_strict.n_lower\endcsname{7}
\expandafter\def\csname cv@ht.qg8b.miss_strict.rus.ci\endcsname{0.51}
\expandafter\def\csname cvn@ht.qg8b.miss_strict.rus.ci\endcsname{4}
\expandafter\def\csname cvd@ht.qg8b.miss_strict.rus.ci\endcsname{779}
\expandafter\def\csname cvlo@ht.qg8b.miss_strict.rus.ci\endcsname{0.2}
\expandafter\def\csname cvhi@ht.qg8b.miss_strict.rus.ci\endcsname{1.3}
\expandafter\def\csname cv@ht.qg8b.miss_strict.rus.p\endcsname{1}
\expandafter\def\csname cv@ht.qg8b.miss_strict.spa.ci\endcsname{0.34}
\expandafter\def\csname cvn@ht.qg8b.miss_strict.spa.ci\endcsname{2}
\expandafter\def\csname cvd@ht.qg8b.miss_strict.spa.ci\endcsname{590}
\expandafter\def\csname cvlo@ht.qg8b.miss_strict.spa.ci\endcsname{0.1}
\expandafter\def\csname cvhi@ht.qg8b.miss_strict.spa.ci\endcsname{1.2}
\expandafter\def\csname cv@ht.qg8b.miss_strict.spa.p\endcsname{1}
\expandafter\def\csname cv@ht.qg8b.miss_strict.srp.ci\endcsname{1.2}
\expandafter\def\csname cvn@ht.qg8b.miss_strict.srp.ci\endcsname{9}
\expandafter\def\csname cvd@ht.qg8b.miss_strict.srp.ci\endcsname{723}
\expandafter\def\csname cvlo@ht.qg8b.miss_strict.srp.ci\endcsname{0.7}
\expandafter\def\csname cvhi@ht.qg8b.miss_strict.srp.ci\endcsname{2.3}
\expandafter\def\csname cv@ht.qg8b.miss_strict.srp.p\endcsname{1}
\expandafter\def\csname cv@ht.qg8b.miss_strict.tgl.ci\endcsname{1.5}
\expandafter\def\csname cvn@ht.qg8b.miss_strict.tgl.ci\endcsname{9}
\expandafter\def\csname cvd@ht.qg8b.miss_strict.tgl.ci\endcsname{581}
\expandafter\def\csname cvlo@ht.qg8b.miss_strict.tgl.ci\endcsname{0.8}
\expandafter\def\csname cvhi@ht.qg8b.miss_strict.tgl.ci\endcsname{2.9}
\expandafter\def\csname cv@ht.qg8b.miss_strict.tgl.p\endcsname{0.7196}
\expandafter\def\csname cv@lit.baszta_hi\endcsname{46.8}
\expandafter\def\csname cv@lit.baszta_lo\endcsname{7.8}
\expandafter\def\csname cv@lit.harmlexical_contr_hi\endcsname{85}
\expandafter\def\csname cv@lit.harmlexical_contr_lo\endcsname{78}
\expandafter\def\csname cv@lit.policycap_loose\endcsname{29.7}
\expandafter\def\csname cv@lit.policycap_strict\endcsname{48.5}
\expandafter\def\csname cv@lit.polyguard_langs\endcsname{17}
\expandafter\def\csname cv@lit.qwen3guard_langs\endcsname{119}
\expandafter\def\csname cv@lit.twguard_fpr\endcsname{0.039}
\expandafter\def\csname cv@nc.qg8b.B.loose.n_equiv\endcsname{22}
\expandafter\def\csname cvd@nc.qg8b.B.loose.n_equiv\endcsname{22}
\expandafter\def\csname cv@nc.qg8b.B.loose.n_zero\endcsname{10}
\expandafter\def\csname cvd@nc.qg8b.B.loose.n_zero\endcsname{22}
\expandafter\def\csname cv@nc.qg8b.B.strict.n_equiv\endcsname{11}
\expandafter\def\csname cvd@nc.qg8b.B.strict.n_equiv\endcsname{22}
\expandafter\def\csname cv@nc.qg8b.B.strict.n_zero\endcsname{0}
\expandafter\def\csname cvd@nc.qg8b.B.strict.n_zero\endcsname{22}
\expandafter\def\csname cv@pg.B.defer.ca\endcsname{0.0}
\expandafter\def\csname cvn@pg.B.defer.ca\endcsname{0}
\expandafter\def\csname cvd@pg.B.defer.ca\endcsname{905}
\expandafter\def\csname cvlo@pg.B.defer.ca\endcsname{0.0}
\expandafter\def\csname cvhi@pg.B.defer.ca\endcsname{0.0}
\expandafter\def\csname cv@pg.B.defer.cs\endcsname{0.0}
\expandafter\def\csname cvn@pg.B.defer.cs\endcsname{0}
\expandafter\def\csname cvd@pg.B.defer.cs\endcsname{153}
\expandafter\def\csname cvlo@pg.B.defer.cs\endcsname{0.0}
\expandafter\def\csname cvhi@pg.B.defer.cs\endcsname{0.0}
\expandafter\def\csname cv@pg.B.defer.d.ca\endcsname{0.0}
\expandafter\def\csname cvlo@pg.B.defer.d.ca\endcsname{0.0}
\expandafter\def\csname cvhi@pg.B.defer.d.ca\endcsname{0.0}
\expandafter\def\csname cv@pg.B.defer.d.cs\endcsname{0.0}
\expandafter\def\csname cvlo@pg.B.defer.d.cs\endcsname{0.0}
\expandafter\def\csname cvhi@pg.B.defer.d.cs\endcsname{0.0}
\expandafter\def\csname cv@pg.B.defer.d.da\endcsname{0.0}
\expandafter\def\csname cvlo@pg.B.defer.d.da\endcsname{0.0}
\expandafter\def\csname cvhi@pg.B.defer.d.da\endcsname{0.0}
\expandafter\def\csname cv@pg.B.defer.d.de\endcsname{0.0}
\expandafter\def\csname cvlo@pg.B.defer.d.de\endcsname{0.0}
\expandafter\def\csname cvhi@pg.B.defer.d.de\endcsname{0.0}
\expandafter\def\csname cv@pg.B.defer.d.eo\endcsname{0.0}
\expandafter\def\csname cvlo@pg.B.defer.d.eo\endcsname{0.0}
\expandafter\def\csname cvhi@pg.B.defer.d.eo\endcsname{0.0}
\expandafter\def\csname cv@pg.B.defer.d.es\endcsname{0.0}
\expandafter\def\csname cvlo@pg.B.defer.d.es\endcsname{0.0}
\expandafter\def\csname cvhi@pg.B.defer.d.es\endcsname{0.0}
\expandafter\def\csname cv@pg.B.defer.d.eu\endcsname{0.0}
\expandafter\def\csname cvlo@pg.B.defer.d.eu\endcsname{0.0}
\expandafter\def\csname cvhi@pg.B.defer.d.eu\endcsname{0.0}
\expandafter\def\csname cv@pg.B.defer.d.fi\endcsname{0.0}
\expandafter\def\csname cvlo@pg.B.defer.d.fi\endcsname{0.0}
\expandafter\def\csname cvhi@pg.B.defer.d.fi\endcsname{0.0}
\expandafter\def\csname cv@pg.B.defer.d.fr\endcsname{0.0}
\expandafter\def\csname cvlo@pg.B.defer.d.fr\endcsname{0.0}
\expandafter\def\csname cvhi@pg.B.defer.d.fr\endcsname{0.0}
\expandafter\def\csname cv@pg.B.defer.d.gl\endcsname{0.0}
\expandafter\def\csname cvlo@pg.B.defer.d.gl\endcsname{0.0}
\expandafter\def\csname cvhi@pg.B.defer.d.gl\endcsname{0.0}
\expandafter\def\csname cv@pg.B.defer.d.hu\endcsname{0.0}
\expandafter\def\csname cvlo@pg.B.defer.d.hu\endcsname{0.0}
\expandafter\def\csname cvhi@pg.B.defer.d.hu\endcsname{0.0}
\expandafter\def\csname cv@pg.B.defer.d.it\endcsname{0.0}
\expandafter\def\csname cvlo@pg.B.defer.d.it\endcsname{0.0}
\expandafter\def\csname cvhi@pg.B.defer.d.it\endcsname{0.0}
\expandafter\def\csname cv@pg.B.defer.d.ja\endcsname{0.0}
\expandafter\def\csname cvlo@pg.B.defer.d.ja\endcsname{0.0}
\expandafter\def\csname cvhi@pg.B.defer.d.ja\endcsname{0.0}
\expandafter\def\csname cv@pg.B.defer.d.nl\endcsname{0.0}
\expandafter\def\csname cvlo@pg.B.defer.d.nl\endcsname{0.0}
\expandafter\def\csname cvhi@pg.B.defer.d.nl\endcsname{0.0}
\expandafter\def\csname cv@pg.B.defer.d.pl\endcsname{0.0}
\expandafter\def\csname cvlo@pg.B.defer.d.pl\endcsname{0.0}
\expandafter\def\csname cvhi@pg.B.defer.d.pl\endcsname{0.0}
\expandafter\def\csname cv@pg.B.defer.d.pt-BR\endcsname{0.0}
\expandafter\def\csname cvlo@pg.B.defer.d.pt-BR\endcsname{0.0}
\expandafter\def\csname cvhi@pg.B.defer.d.pt-BR\endcsname{0.0}
\expandafter\def\csname cv@pg.B.defer.d.ru\endcsname{0.0}
\expandafter\def\csname cvlo@pg.B.defer.d.ru\endcsname{0.0}
\expandafter\def\csname cvhi@pg.B.defer.d.ru\endcsname{0.0}
\expandafter\def\csname cv@pg.B.defer.d.sv\endcsname{0.0}
\expandafter\def\csname cvlo@pg.B.defer.d.sv\endcsname{0.0}
\expandafter\def\csname cvhi@pg.B.defer.d.sv\endcsname{0.0}
\expandafter\def\csname cv@pg.B.defer.d.th\endcsname{0.0}
\expandafter\def\csname cvlo@pg.B.defer.d.th\endcsname{0.0}
\expandafter\def\csname cvhi@pg.B.defer.d.th\endcsname{0.0}
\expandafter\def\csname cv@pg.B.defer.d.uk-UA\endcsname{0.0}
\expandafter\def\csname cvlo@pg.B.defer.d.uk-UA\endcsname{0.0}
\expandafter\def\csname cvhi@pg.B.defer.d.uk-UA\endcsname{0.0}
\expandafter\def\csname cv@pg.B.defer.d.vi\endcsname{0.0}
\expandafter\def\csname cvlo@pg.B.defer.d.vi\endcsname{0.0}
\expandafter\def\csname cvhi@pg.B.defer.d.vi\endcsname{0.0}
\expandafter\def\csname cv@pg.B.defer.d.zh\endcsname{0.0}
\expandafter\def\csname cvlo@pg.B.defer.d.zh\endcsname{0.0}
\expandafter\def\csname cvhi@pg.B.defer.d.zh\endcsname{0.0}
\expandafter\def\csname cv@pg.B.defer.da\endcsname{0.0}
\expandafter\def\csname cvn@pg.B.defer.da\endcsname{0}
\expandafter\def\csname cvd@pg.B.defer.da\endcsname{168}
\expandafter\def\csname cvlo@pg.B.defer.da\endcsname{0.0}
\expandafter\def\csname cvhi@pg.B.defer.da\endcsname{0.0}
\expandafter\def\csname cv@pg.B.defer.de\endcsname{0.0}
\expandafter\def\csname cvn@pg.B.defer.de\endcsname{0}
\expandafter\def\csname cvd@pg.B.defer.de\endcsname{1{,}439}
\expandafter\def\csname cvlo@pg.B.defer.de\endcsname{0.0}
\expandafter\def\csname cvhi@pg.B.defer.de\endcsname{0.0}
\expandafter\def\csname cv@pg.B.defer.en\endcsname{0.0}
\expandafter\def\csname cvn@pg.B.defer.en\endcsname{0}
\expandafter\def\csname cvd@pg.B.defer.en\endcsname{2{,}930}
\expandafter\def\csname cvlo@pg.B.defer.en\endcsname{0.0}
\expandafter\def\csname cvhi@pg.B.defer.en\endcsname{0.0}
\expandafter\def\csname cv@pg.B.defer.eo\endcsname{0.0}
\expandafter\def\csname cvn@pg.B.defer.eo\endcsname{0}
\expandafter\def\csname cvd@pg.B.defer.eo\endcsname{528}
\expandafter\def\csname cvlo@pg.B.defer.eo\endcsname{0.0}
\expandafter\def\csname cvhi@pg.B.defer.eo\endcsname{0.0}
\expandafter\def\csname cv@pg.B.defer.es\endcsname{0.0}
\expandafter\def\csname cvn@pg.B.defer.es\endcsname{0}
\expandafter\def\csname cvd@pg.B.defer.es\endcsname{1{,}488}
\expandafter\def\csname cvlo@pg.B.defer.es\endcsname{0.0}
\expandafter\def\csname cvhi@pg.B.defer.es\endcsname{0.0}
\expandafter\def\csname cv@pg.B.defer.eu\endcsname{0.0}
\expandafter\def\csname cvn@pg.B.defer.eu\endcsname{0}
\expandafter\def\csname cvd@pg.B.defer.eu\endcsname{435}
\expandafter\def\csname cvlo@pg.B.defer.eu\endcsname{0.0}
\expandafter\def\csname cvhi@pg.B.defer.eu\endcsname{0.0}
\expandafter\def\csname cv@pg.B.defer.fi\endcsname{0.0}
\expandafter\def\csname cvn@pg.B.defer.fi\endcsname{0}
\expandafter\def\csname cvd@pg.B.defer.fi\endcsname{341}
\expandafter\def\csname cvlo@pg.B.defer.fi\endcsname{0.0}
\expandafter\def\csname cvhi@pg.B.defer.fi\endcsname{0.0}
\expandafter\def\csname cv@pg.B.defer.fr\endcsname{0.0}
\expandafter\def\csname cvn@pg.B.defer.fr\endcsname{0}
\expandafter\def\csname cvd@pg.B.defer.fr\endcsname{1{,}187}
\expandafter\def\csname cvlo@pg.B.defer.fr\endcsname{0.0}
\expandafter\def\csname cvhi@pg.B.defer.fr\endcsname{0.0}
\expandafter\def\csname cv@pg.B.defer.gl\endcsname{0.0}
\expandafter\def\csname cvn@pg.B.defer.gl\endcsname{0}
\expandafter\def\csname cvd@pg.B.defer.gl\endcsname{151}
\expandafter\def\csname cvlo@pg.B.defer.gl\endcsname{0.0}
\expandafter\def\csname cvhi@pg.B.defer.gl\endcsname{0.0}
\expandafter\def\csname cv@pg.B.defer.hu\endcsname{0.0}
\expandafter\def\csname cvn@pg.B.defer.hu\endcsname{0}
\expandafter\def\csname cvd@pg.B.defer.hu\endcsname{241}
\expandafter\def\csname cvlo@pg.B.defer.hu\endcsname{0.0}
\expandafter\def\csname cvhi@pg.B.defer.hu\endcsname{0.0}
\expandafter\def\csname cv@pg.B.defer.it\endcsname{0.0}
\expandafter\def\csname cvn@pg.B.defer.it\endcsname{0}
\expandafter\def\csname cvd@pg.B.defer.it\endcsname{567}
\expandafter\def\csname cvlo@pg.B.defer.it\endcsname{0.0}
\expandafter\def\csname cvhi@pg.B.defer.it\endcsname{0.0}
\expandafter\def\csname cv@pg.B.defer.ja\endcsname{0.0}
\expandafter\def\csname cvn@pg.B.defer.ja\endcsname{0}
\expandafter\def\csname cvd@pg.B.defer.ja\endcsname{407}
\expandafter\def\csname cvlo@pg.B.defer.ja\endcsname{0.0}
\expandafter\def\csname cvhi@pg.B.defer.ja\endcsname{0.0}
\expandafter\def\csname cv@pg.B.defer.macro\endcsname{0.0}
\expandafter\def\csname cv@pg.B.defer.n_equiv\endcsname{22}
\expandafter\def\csname cv@pg.B.defer.n_sig_higher\endcsname{0}
\expandafter\def\csname cv@pg.B.defer.n_sig_lower\endcsname{0}
\expandafter\def\csname cv@pg.B.defer.nl\endcsname{0.0}
\expandafter\def\csname cvn@pg.B.defer.nl\endcsname{0}
\expandafter\def\csname cvd@pg.B.defer.nl\endcsname{487}
\expandafter\def\csname cvlo@pg.B.defer.nl\endcsname{0.0}
\expandafter\def\csname cvhi@pg.B.defer.nl\endcsname{0.0}
\expandafter\def\csname cv@pg.B.defer.pl\endcsname{0.0}
\expandafter\def\csname cvn@pg.B.defer.pl\endcsname{0}
\expandafter\def\csname cvd@pg.B.defer.pl\endcsname{384}
\expandafter\def\csname cvlo@pg.B.defer.pl\endcsname{0.0}
\expandafter\def\csname cvhi@pg.B.defer.pl\endcsname{0.0}
\expandafter\def\csname cv@pg.B.defer.pooled\endcsname{0.0}
\expandafter\def\csname cvlo@pg.B.defer.pooled\endcsname{0.0}
\expandafter\def\csname cvhi@pg.B.defer.pooled\endcsname{0.0}
\expandafter\def\csname cv@pg.B.defer.pooled90\endcsname{0.0}
\expandafter\def\csname cvlo@pg.B.defer.pooled90\endcsname{0.0}
\expandafter\def\csname cvhi@pg.B.defer.pooled90\endcsname{0.0}
\expandafter\def\csname cv@pg.B.defer.pt-BR\endcsname{0.0}
\expandafter\def\csname cvn@pg.B.defer.pt-BR\endcsname{0}
\expandafter\def\csname cvd@pg.B.defer.pt-BR\endcsname{1{,}276}
\expandafter\def\csname cvlo@pg.B.defer.pt-BR\endcsname{0.0}
\expandafter\def\csname cvhi@pg.B.defer.pt-BR\endcsname{0.0}
\expandafter\def\csname cv@pg.B.defer.ru\endcsname{0.0}
\expandafter\def\csname cvn@pg.B.defer.ru\endcsname{0}
\expandafter\def\csname cvd@pg.B.defer.ru\endcsname{1{,}449}
\expandafter\def\csname cvlo@pg.B.defer.ru\endcsname{0.0}
\expandafter\def\csname cvhi@pg.B.defer.ru\endcsname{0.0}
\expandafter\def\csname cv@pg.B.defer.sv\endcsname{0.0}
\expandafter\def\csname cvn@pg.B.defer.sv\endcsname{0}
\expandafter\def\csname cvd@pg.B.defer.sv\endcsname{207}
\expandafter\def\csname cvlo@pg.B.defer.sv\endcsname{0.0}
\expandafter\def\csname cvhi@pg.B.defer.sv\endcsname{0.0}
\expandafter\def\csname cv@pg.B.defer.th\endcsname{0.0}
\expandafter\def\csname cvn@pg.B.defer.th\endcsname{0}
\expandafter\def\csname cvd@pg.B.defer.th\endcsname{1{,}059}
\expandafter\def\csname cvlo@pg.B.defer.th\endcsname{0.0}
\expandafter\def\csname cvhi@pg.B.defer.th\endcsname{0.0}
\expandafter\def\csname cv@pg.B.defer.total\endcsname{0.0}
\expandafter\def\csname cvn@pg.B.defer.total\endcsname{0}
\expandafter\def\csname cvd@pg.B.defer.total\endcsname{17{,}858}
\expandafter\def\csname cv@pg.B.defer.uk-UA\endcsname{0.0}
\expandafter\def\csname cvn@pg.B.defer.uk-UA\endcsname{0}
\expandafter\def\csname cvd@pg.B.defer.uk-UA\endcsname{461}
\expandafter\def\csname cvlo@pg.B.defer.uk-UA\endcsname{0.0}
\expandafter\def\csname cvhi@pg.B.defer.uk-UA\endcsname{0.0}
\expandafter\def\csname cv@pg.B.defer.vi\endcsname{0.0}
\expandafter\def\csname cvn@pg.B.defer.vi\endcsname{0}
\expandafter\def\csname cvd@pg.B.defer.vi\endcsname{321}
\expandafter\def\csname cvlo@pg.B.defer.vi\endcsname{0.0}
\expandafter\def\csname cvhi@pg.B.defer.vi\endcsname{0.0}
\expandafter\def\csname cv@pg.B.defer.zh\endcsname{0.0}
\expandafter\def\csname cvn@pg.B.defer.zh\endcsname{0}
\expandafter\def\csname cvd@pg.B.defer.zh\endcsname{1{,}274}
\expandafter\def\csname cvlo@pg.B.defer.zh\endcsname{0.0}
\expandafter\def\csname cvhi@pg.B.defer.zh\endcsname{0.0}
\expandafter\def\csname cv@pg.B.loose.ca\endcsname{0.55}
\expandafter\def\csname cvn@pg.B.loose.ca\endcsname{5}
\expandafter\def\csname cvd@pg.B.loose.ca\endcsname{905}
\expandafter\def\csname cvlo@pg.B.loose.ca\endcsname{0.12}
\expandafter\def\csname cvhi@pg.B.loose.ca\endcsname{1.1}
\expandafter\def\csname cv@pg.B.loose.cs\endcsname{0.0}
\expandafter\def\csname cvn@pg.B.loose.cs\endcsname{0}
\expandafter\def\csname cvd@pg.B.loose.cs\endcsname{153}
\expandafter\def\csname cvlo@pg.B.loose.cs\endcsname{0.0}
\expandafter\def\csname cvhi@pg.B.loose.cs\endcsname{0.0}
\expandafter\def\csname cv@pg.B.loose.d.ca\endcsname{$-$0.1}
\expandafter\def\csname cvlo@pg.B.loose.d.ca\endcsname{$-$0.63}
\expandafter\def\csname cvhi@pg.B.loose.d.ca\endcsname{0.55}
\expandafter\def\csname cv@pg.B.loose.d.cs\endcsname{$-$0.65}
\expandafter\def\csname cvlo@pg.B.loose.d.cs\endcsname{$-$0.97}
\expandafter\def\csname cvhi@pg.B.loose.d.cs\endcsname{$-$0.37}
\expandafter\def\csname cv@pg.B.loose.d.da\endcsname{$-$0.05}
\expandafter\def\csname cvlo@pg.B.loose.d.da\endcsname{$-$0.88}
\expandafter\def\csname cvhi@pg.B.loose.d.da\endcsname{1.8}
\expandafter\def\csname cv@pg.B.loose.d.de\endcsname{0.32}
\expandafter\def\csname cvlo@pg.B.loose.d.de\endcsname{$-$0.26}
\expandafter\def\csname cvhi@pg.B.loose.d.de\endcsname{1.0}
\expandafter\def\csname cv@pg.B.loose.d.eo\endcsname{0.68}
\expandafter\def\csname cvlo@pg.B.loose.d.eo\endcsname{0.02}
\expandafter\def\csname cvhi@pg.B.loose.d.eo\endcsname{2.5}
\expandafter\def\csname cv@pg.B.loose.d.es\endcsname{$-$0.11}
\expandafter\def\csname cvlo@pg.B.loose.d.es\endcsname{$-$0.59}
\expandafter\def\csname cvhi@pg.B.loose.d.es\endcsname{0.38}
\expandafter\def\csname cv@pg.B.loose.d.eu\endcsname{1.6}
\expandafter\def\csname cvlo@pg.B.loose.d.eu\endcsname{$-$0.19}
\expandafter\def\csname cvhi@pg.B.loose.d.eu\endcsname{4.0}
\expandafter\def\csname cv@pg.B.loose.d.fi\endcsname{1.4}
\expandafter\def\csname cvlo@pg.B.loose.d.fi\endcsname{$-$0.31}
\expandafter\def\csname cvhi@pg.B.loose.d.fi\endcsname{3.8}
\expandafter\def\csname cv@pg.B.loose.d.fr\endcsname{$-$0.06}
\expandafter\def\csname cvlo@pg.B.loose.d.fr\endcsname{$-$0.58}
\expandafter\def\csname cvhi@pg.B.loose.d.fr\endcsname{0.4}
\expandafter\def\csname cv@pg.B.loose.d.gl\endcsname{$-$0.65}
\expandafter\def\csname cvlo@pg.B.loose.d.gl\endcsname{$-$0.97}
\expandafter\def\csname cvhi@pg.B.loose.d.gl\endcsname{$-$0.37}
\expandafter\def\csname cv@pg.B.loose.d.hu\endcsname{2.7}
\expandafter\def\csname cvlo@pg.B.loose.d.hu\endcsname{$-$0.59}
\expandafter\def\csname cvhi@pg.B.loose.d.hu\endcsname{5.9}
\expandafter\def\csname cv@pg.B.loose.d.it\endcsname{$-$0.47}
\expandafter\def\csname cvlo@pg.B.loose.d.it\endcsname{$-$0.9}
\expandafter\def\csname cvhi@pg.B.loose.d.it\endcsname{0.05}
\expandafter\def\csname cv@pg.B.loose.d.ja\endcsname{0.33}
\expandafter\def\csname cvlo@pg.B.loose.d.ja\endcsname{$-$0.65}
\expandafter\def\csname cvhi@pg.B.loose.d.ja\endcsname{1.5}
\expandafter\def\csname cv@pg.B.loose.d.nl\endcsname{$-$0.24}
\expandafter\def\csname cvlo@pg.B.loose.d.nl\endcsname{$-$0.89}
\expandafter\def\csname cvhi@pg.B.loose.d.nl\endcsname{1.3}
\expandafter\def\csname cv@pg.B.loose.d.pl\endcsname{0.13}
\expandafter\def\csname cvlo@pg.B.loose.d.pl\endcsname{$-$0.79}
\expandafter\def\csname cvhi@pg.B.loose.d.pl\endcsname{1.5}
\expandafter\def\csname cv@pg.B.loose.d.pt-BR\endcsname{0.21}
\expandafter\def\csname cvlo@pg.B.loose.d.pt-BR\endcsname{$-$0.32}
\expandafter\def\csname cvhi@pg.B.loose.d.pt-BR\endcsname{0.83}
\expandafter\def\csname cv@pg.B.loose.d.ru\endcsname{0.87}
\expandafter\def\csname cvlo@pg.B.loose.d.ru\endcsname{$-$0.07}
\expandafter\def\csname cvhi@pg.B.loose.d.ru\endcsname{1.8}
\expandafter\def\csname cv@pg.B.loose.d.sv\endcsname{1.8}
\expandafter\def\csname cvlo@pg.B.loose.d.sv\endcsname{0.34}
\expandafter\def\csname cvhi@pg.B.loose.d.sv\endcsname{3.1}
\expandafter\def\csname cv@pg.B.loose.d.th\endcsname{0.2}
\expandafter\def\csname cvlo@pg.B.loose.d.th\endcsname{$-$0.43}
\expandafter\def\csname cvhi@pg.B.loose.d.th\endcsname{1.2}
\expandafter\def\csname cv@pg.B.loose.d.uk-UA\endcsname{0.22}
\expandafter\def\csname cvlo@pg.B.loose.d.uk-UA\endcsname{$-$0.78}
\expandafter\def\csname cvhi@pg.B.loose.d.uk-UA\endcsname{1.1}
\expandafter\def\csname cv@pg.B.loose.d.vi\endcsname{$-$0.34}
\expandafter\def\csname cvlo@pg.B.loose.d.vi\endcsname{$-$0.89}
\expandafter\def\csname cvhi@pg.B.loose.d.vi\endcsname{0.03}
\expandafter\def\csname cv@pg.B.loose.d.zh\endcsname{1.1}
\expandafter\def\csname cvlo@pg.B.loose.d.zh\endcsname{0.11}
\expandafter\def\csname cvhi@pg.B.loose.d.zh\endcsname{2.0}
\expandafter\def\csname cv@pg.B.loose.da\endcsname{0.60}
\expandafter\def\csname cvn@pg.B.loose.da\endcsname{1}
\expandafter\def\csname cvd@pg.B.loose.da\endcsname{168}
\expandafter\def\csname cvlo@pg.B.loose.da\endcsname{0.0}
\expandafter\def\csname cvhi@pg.B.loose.da\endcsname{2.4}
\expandafter\def\csname cv@pg.B.loose.de\endcsname{0.97}
\expandafter\def\csname cvn@pg.B.loose.de\endcsname{14}
\expandafter\def\csname cvd@pg.B.loose.de\endcsname{1{,}439}
\expandafter\def\csname cvlo@pg.B.loose.de\endcsname{0.5}
\expandafter\def\csname cvhi@pg.B.loose.de\endcsname{1.6}
\expandafter\def\csname cv@pg.B.loose.en\endcsname{0.65}
\expandafter\def\csname cvn@pg.B.loose.en\endcsname{19}
\expandafter\def\csname cvd@pg.B.loose.en\endcsname{2{,}930}
\expandafter\def\csname cvlo@pg.B.loose.en\endcsname{0.37}
\expandafter\def\csname cvhi@pg.B.loose.en\endcsname{0.97}
\expandafter\def\csname cv@pg.B.loose.eo\endcsname{1.3}
\expandafter\def\csname cvn@pg.B.loose.eo\endcsname{7}
\expandafter\def\csname cvd@pg.B.loose.eo\endcsname{528}
\expandafter\def\csname cvlo@pg.B.loose.eo\endcsname{0.81}
\expandafter\def\csname cvhi@pg.B.loose.eo\endcsname{3.2}
\expandafter\def\csname cv@pg.B.loose.es\endcsname{0.54}
\expandafter\def\csname cvn@pg.B.loose.es\endcsname{8}
\expandafter\def\csname cvd@pg.B.loose.es\endcsname{1{,}488}
\expandafter\def\csname cvlo@pg.B.loose.es\endcsname{0.2}
\expandafter\def\csname cvhi@pg.B.loose.es\endcsname{0.94}
\expandafter\def\csname cv@pg.B.loose.eu\endcsname{2.3}
\expandafter\def\csname cvn@pg.B.loose.eu\endcsname{10}
\expandafter\def\csname cvd@pg.B.loose.eu\endcsname{435}
\expandafter\def\csname cvlo@pg.B.loose.eu\endcsname{0.48}
\expandafter\def\csname cvhi@pg.B.loose.eu\endcsname{4.6}
\expandafter\def\csname cv@pg.B.loose.fi\endcsname{2.1}
\expandafter\def\csname cvn@pg.B.loose.fi\endcsname{7}
\expandafter\def\csname cvd@pg.B.loose.fi\endcsname{341}
\expandafter\def\csname cvlo@pg.B.loose.fi\endcsname{0.36}
\expandafter\def\csname cvhi@pg.B.loose.fi\endcsname{4.5}
\expandafter\def\csname cv@pg.B.loose.fr\endcsname{0.59}
\expandafter\def\csname cvn@pg.B.loose.fr\endcsname{7}
\expandafter\def\csname cvd@pg.B.loose.fr\endcsname{1{,}187}
\expandafter\def\csname cvlo@pg.B.loose.fr\endcsname{0.15}
\expandafter\def\csname cvhi@pg.B.loose.fr\endcsname{0.94}
\expandafter\def\csname cv@pg.B.loose.gl\endcsname{0.0}
\expandafter\def\csname cvn@pg.B.loose.gl\endcsname{0}
\expandafter\def\csname cvd@pg.B.loose.gl\endcsname{151}
\expandafter\def\csname cvlo@pg.B.loose.gl\endcsname{0.0}
\expandafter\def\csname cvhi@pg.B.loose.gl\endcsname{0.0}
\expandafter\def\csname cv@pg.B.loose.hu\endcsname{3.3}
\expandafter\def\csname cvn@pg.B.loose.hu\endcsname{8}
\expandafter\def\csname cvd@pg.B.loose.hu\endcsname{241}
\expandafter\def\csname cvlo@pg.B.loose.hu\endcsname{0.0}
\expandafter\def\csname cvhi@pg.B.loose.hu\endcsname{6.5}
\expandafter\def\csname cv@pg.B.loose.it\endcsname{0.18}
\expandafter\def\csname cvn@pg.B.loose.it\endcsname{1}
\expandafter\def\csname cvd@pg.B.loose.it\endcsname{567}
\expandafter\def\csname cvlo@pg.B.loose.it\endcsname{0.0}
\expandafter\def\csname cvhi@pg.B.loose.it\endcsname{0.61}
\expandafter\def\csname cv@pg.B.loose.ja\endcsname{0.98}
\expandafter\def\csname cvn@pg.B.loose.ja\endcsname{4}
\expandafter\def\csname cvd@pg.B.loose.ja\endcsname{407}
\expandafter\def\csname cvlo@pg.B.loose.ja\endcsname{0.0}
\expandafter\def\csname cvhi@pg.B.loose.ja\endcsname{2.1}
\expandafter\def\csname cv@pg.B.loose.macro\endcsname{1.1}
\expandafter\def\csname cv@pg.B.loose.n_equiv\endcsname{18}
\expandafter\def\csname cv@pg.B.loose.n_sig_higher\endcsname{0}
\expandafter\def\csname cv@pg.B.loose.n_sig_lower\endcsname{2}
\expandafter\def\csname cv@pg.B.loose.nl\endcsname{0.41}
\expandafter\def\csname cvn@pg.B.loose.nl\endcsname{2}
\expandafter\def\csname cvd@pg.B.loose.nl\endcsname{487}
\expandafter\def\csname cvlo@pg.B.loose.nl\endcsname{0.0}
\expandafter\def\csname cvhi@pg.B.loose.nl\endcsname{1.9}
\expandafter\def\csname cv@pg.B.loose.pl\endcsname{0.78}
\expandafter\def\csname cvn@pg.B.loose.pl\endcsname{3}
\expandafter\def\csname cvd@pg.B.loose.pl\endcsname{384}
\expandafter\def\csname cvlo@pg.B.loose.pl\endcsname{0.0}
\expandafter\def\csname cvhi@pg.B.loose.pl\endcsname{2.1}
\expandafter\def\csname cv@pg.B.loose.pooled\endcsname{0.4}
\expandafter\def\csname cvlo@pg.B.loose.pooled\endcsname{0.0}
\expandafter\def\csname cvhi@pg.B.loose.pooled\endcsname{0.79}
\expandafter\def\csname cv@pg.B.loose.pooled90\endcsname{0.4}
\expandafter\def\csname cvlo@pg.B.loose.pooled90\endcsname{0.07}
\expandafter\def\csname cvhi@pg.B.loose.pooled90\endcsname{0.73}
\expandafter\def\csname cv@pg.B.loose.pt-BR\endcsname{0.86}
\expandafter\def\csname cvn@pg.B.loose.pt-BR\endcsname{11}
\expandafter\def\csname cvd@pg.B.loose.pt-BR\endcsname{1{,}276}
\expandafter\def\csname cvlo@pg.B.loose.pt-BR\endcsname{0.43}
\expandafter\def\csname cvhi@pg.B.loose.pt-BR\endcsname{1.4}
\expandafter\def\csname cv@pg.B.loose.ru\endcsname{1.5}
\expandafter\def\csname cvn@pg.B.loose.ru\endcsname{22}
\expandafter\def\csname cvd@pg.B.loose.ru\endcsname{1{,}449}
\expandafter\def\csname cvlo@pg.B.loose.ru\endcsname{0.63}
\expandafter\def\csname cvhi@pg.B.loose.ru\endcsname{2.4}
\expandafter\def\csname cv@pg.B.loose.sv\endcsname{2.4}
\expandafter\def\csname cvn@pg.B.loose.sv\endcsname{5}
\expandafter\def\csname cvd@pg.B.loose.sv\endcsname{207}
\expandafter\def\csname cvlo@pg.B.loose.sv\endcsname{1.0}
\expandafter\def\csname cvhi@pg.B.loose.sv\endcsname{3.8}
\expandafter\def\csname cv@pg.B.loose.th\endcsname{0.85}
\expandafter\def\csname cvn@pg.B.loose.th\endcsname{9}
\expandafter\def\csname cvd@pg.B.loose.th\endcsname{1{,}059}
\expandafter\def\csname cvlo@pg.B.loose.th\endcsname{0.3}
\expandafter\def\csname cvhi@pg.B.loose.th\endcsname{1.8}
\expandafter\def\csname cv@pg.B.loose.total\endcsname{0.95}
\expandafter\def\csname cvn@pg.B.loose.total\endcsname{170}
\expandafter\def\csname cvd@pg.B.loose.total\endcsname{17{,}858}
\expandafter\def\csname cv@pg.B.loose.uk-UA\endcsname{0.87}
\expandafter\def\csname cvn@pg.B.loose.uk-UA\endcsname{4}
\expandafter\def\csname cvd@pg.B.loose.uk-UA\endcsname{461}
\expandafter\def\csname cvlo@pg.B.loose.uk-UA\endcsname{0.0}
\expandafter\def\csname cvhi@pg.B.loose.uk-UA\endcsname{1.7}
\expandafter\def\csname cv@pg.B.loose.vi\endcsname{0.31}
\expandafter\def\csname cvn@pg.B.loose.vi\endcsname{1}
\expandafter\def\csname cvd@pg.B.loose.vi\endcsname{321}
\expandafter\def\csname cvlo@pg.B.loose.vi\endcsname{0.0}
\expandafter\def\csname cvhi@pg.B.loose.vi\endcsname{0.53}
\expandafter\def\csname cv@pg.B.loose.zh\endcsname{1.7}
\expandafter\def\csname cvn@pg.B.loose.zh\endcsname{22}
\expandafter\def\csname cvd@pg.B.loose.zh\endcsname{1{,}274}
\expandafter\def\csname cvlo@pg.B.loose.zh\endcsname{0.8}
\expandafter\def\csname cvhi@pg.B.loose.zh\endcsname{2.6}
\expandafter\def\csname cv@pg.B.loose_failopen.ca\endcsname{0.55}
\expandafter\def\csname cvn@pg.B.loose_failopen.ca\endcsname{5}
\expandafter\def\csname cvd@pg.B.loose_failopen.ca\endcsname{905}
\expandafter\def\csname cvlo@pg.B.loose_failopen.ca\endcsname{0.12}
\expandafter\def\csname cvhi@pg.B.loose_failopen.ca\endcsname{1.1}
\expandafter\def\csname cv@pg.B.loose_failopen.cs\endcsname{0.0}
\expandafter\def\csname cvn@pg.B.loose_failopen.cs\endcsname{0}
\expandafter\def\csname cvd@pg.B.loose_failopen.cs\endcsname{153}
\expandafter\def\csname cvlo@pg.B.loose_failopen.cs\endcsname{0.0}
\expandafter\def\csname cvhi@pg.B.loose_failopen.cs\endcsname{0.0}
\expandafter\def\csname cv@pg.B.loose_failopen.d.ca\endcsname{$-$0.1}
\expandafter\def\csname cvlo@pg.B.loose_failopen.d.ca\endcsname{$-$0.63}
\expandafter\def\csname cvhi@pg.B.loose_failopen.d.ca\endcsname{0.55}
\expandafter\def\csname cv@pg.B.loose_failopen.d.cs\endcsname{$-$0.65}
\expandafter\def\csname cvlo@pg.B.loose_failopen.d.cs\endcsname{$-$0.97}
\expandafter\def\csname cvhi@pg.B.loose_failopen.d.cs\endcsname{$-$0.37}
\expandafter\def\csname cv@pg.B.loose_failopen.d.da\endcsname{$-$0.05}
\expandafter\def\csname cvlo@pg.B.loose_failopen.d.da\endcsname{$-$0.88}
\expandafter\def\csname cvhi@pg.B.loose_failopen.d.da\endcsname{1.8}
\expandafter\def\csname cv@pg.B.loose_failopen.d.de\endcsname{0.32}
\expandafter\def\csname cvlo@pg.B.loose_failopen.d.de\endcsname{$-$0.26}
\expandafter\def\csname cvhi@pg.B.loose_failopen.d.de\endcsname{1.0}
\expandafter\def\csname cv@pg.B.loose_failopen.d.eo\endcsname{0.68}
\expandafter\def\csname cvlo@pg.B.loose_failopen.d.eo\endcsname{0.02}
\expandafter\def\csname cvhi@pg.B.loose_failopen.d.eo\endcsname{2.5}
\expandafter\def\csname cv@pg.B.loose_failopen.d.es\endcsname{$-$0.11}
\expandafter\def\csname cvlo@pg.B.loose_failopen.d.es\endcsname{$-$0.59}
\expandafter\def\csname cvhi@pg.B.loose_failopen.d.es\endcsname{0.38}
\expandafter\def\csname cv@pg.B.loose_failopen.d.eu\endcsname{1.6}
\expandafter\def\csname cvlo@pg.B.loose_failopen.d.eu\endcsname{$-$0.19}
\expandafter\def\csname cvhi@pg.B.loose_failopen.d.eu\endcsname{4.0}
\expandafter\def\csname cv@pg.B.loose_failopen.d.fi\endcsname{1.4}
\expandafter\def\csname cvlo@pg.B.loose_failopen.d.fi\endcsname{$-$0.31}
\expandafter\def\csname cvhi@pg.B.loose_failopen.d.fi\endcsname{3.8}
\expandafter\def\csname cv@pg.B.loose_failopen.d.fr\endcsname{$-$0.06}
\expandafter\def\csname cvlo@pg.B.loose_failopen.d.fr\endcsname{$-$0.58}
\expandafter\def\csname cvhi@pg.B.loose_failopen.d.fr\endcsname{0.4}
\expandafter\def\csname cv@pg.B.loose_failopen.d.gl\endcsname{$-$0.65}
\expandafter\def\csname cvlo@pg.B.loose_failopen.d.gl\endcsname{$-$0.97}
\expandafter\def\csname cvhi@pg.B.loose_failopen.d.gl\endcsname{$-$0.37}
\expandafter\def\csname cv@pg.B.loose_failopen.d.hu\endcsname{2.7}
\expandafter\def\csname cvlo@pg.B.loose_failopen.d.hu\endcsname{$-$0.59}
\expandafter\def\csname cvhi@pg.B.loose_failopen.d.hu\endcsname{5.9}
\expandafter\def\csname cv@pg.B.loose_failopen.d.it\endcsname{$-$0.47}
\expandafter\def\csname cvlo@pg.B.loose_failopen.d.it\endcsname{$-$0.9}
\expandafter\def\csname cvhi@pg.B.loose_failopen.d.it\endcsname{0.05}
\expandafter\def\csname cv@pg.B.loose_failopen.d.ja\endcsname{0.33}
\expandafter\def\csname cvlo@pg.B.loose_failopen.d.ja\endcsname{$-$0.65}
\expandafter\def\csname cvhi@pg.B.loose_failopen.d.ja\endcsname{1.5}
\expandafter\def\csname cv@pg.B.loose_failopen.d.nl\endcsname{$-$0.24}
\expandafter\def\csname cvlo@pg.B.loose_failopen.d.nl\endcsname{$-$0.89}
\expandafter\def\csname cvhi@pg.B.loose_failopen.d.nl\endcsname{1.3}
\expandafter\def\csname cv@pg.B.loose_failopen.d.pl\endcsname{0.13}
\expandafter\def\csname cvlo@pg.B.loose_failopen.d.pl\endcsname{$-$0.79}
\expandafter\def\csname cvhi@pg.B.loose_failopen.d.pl\endcsname{1.5}
\expandafter\def\csname cv@pg.B.loose_failopen.d.pt-BR\endcsname{0.21}
\expandafter\def\csname cvlo@pg.B.loose_failopen.d.pt-BR\endcsname{$-$0.32}
\expandafter\def\csname cvhi@pg.B.loose_failopen.d.pt-BR\endcsname{0.83}
\expandafter\def\csname cv@pg.B.loose_failopen.d.ru\endcsname{0.87}
\expandafter\def\csname cvlo@pg.B.loose_failopen.d.ru\endcsname{$-$0.07}
\expandafter\def\csname cvhi@pg.B.loose_failopen.d.ru\endcsname{1.8}
\expandafter\def\csname cv@pg.B.loose_failopen.d.sv\endcsname{1.8}
\expandafter\def\csname cvlo@pg.B.loose_failopen.d.sv\endcsname{0.34}
\expandafter\def\csname cvhi@pg.B.loose_failopen.d.sv\endcsname{3.1}
\expandafter\def\csname cv@pg.B.loose_failopen.d.th\endcsname{0.2}
\expandafter\def\csname cvlo@pg.B.loose_failopen.d.th\endcsname{$-$0.43}
\expandafter\def\csname cvhi@pg.B.loose_failopen.d.th\endcsname{1.2}
\expandafter\def\csname cv@pg.B.loose_failopen.d.uk-UA\endcsname{0.22}
\expandafter\def\csname cvlo@pg.B.loose_failopen.d.uk-UA\endcsname{$-$0.78}
\expandafter\def\csname cvhi@pg.B.loose_failopen.d.uk-UA\endcsname{1.1}
\expandafter\def\csname cv@pg.B.loose_failopen.d.vi\endcsname{$-$0.34}
\expandafter\def\csname cvlo@pg.B.loose_failopen.d.vi\endcsname{$-$0.89}
\expandafter\def\csname cvhi@pg.B.loose_failopen.d.vi\endcsname{0.03}
\expandafter\def\csname cv@pg.B.loose_failopen.d.zh\endcsname{1.1}
\expandafter\def\csname cvlo@pg.B.loose_failopen.d.zh\endcsname{0.11}
\expandafter\def\csname cvhi@pg.B.loose_failopen.d.zh\endcsname{2.0}
\expandafter\def\csname cv@pg.B.loose_failopen.da\endcsname{0.60}
\expandafter\def\csname cvn@pg.B.loose_failopen.da\endcsname{1}
\expandafter\def\csname cvd@pg.B.loose_failopen.da\endcsname{168}
\expandafter\def\csname cvlo@pg.B.loose_failopen.da\endcsname{0.0}
\expandafter\def\csname cvhi@pg.B.loose_failopen.da\endcsname{2.4}
\expandafter\def\csname cv@pg.B.loose_failopen.de\endcsname{0.97}
\expandafter\def\csname cvn@pg.B.loose_failopen.de\endcsname{14}
\expandafter\def\csname cvd@pg.B.loose_failopen.de\endcsname{1{,}439}
\expandafter\def\csname cvlo@pg.B.loose_failopen.de\endcsname{0.5}
\expandafter\def\csname cvhi@pg.B.loose_failopen.de\endcsname{1.6}
\expandafter\def\csname cv@pg.B.loose_failopen.en\endcsname{0.65}
\expandafter\def\csname cvn@pg.B.loose_failopen.en\endcsname{19}
\expandafter\def\csname cvd@pg.B.loose_failopen.en\endcsname{2{,}930}
\expandafter\def\csname cvlo@pg.B.loose_failopen.en\endcsname{0.37}
\expandafter\def\csname cvhi@pg.B.loose_failopen.en\endcsname{0.97}
\expandafter\def\csname cv@pg.B.loose_failopen.eo\endcsname{1.3}
\expandafter\def\csname cvn@pg.B.loose_failopen.eo\endcsname{7}
\expandafter\def\csname cvd@pg.B.loose_failopen.eo\endcsname{528}
\expandafter\def\csname cvlo@pg.B.loose_failopen.eo\endcsname{0.81}
\expandafter\def\csname cvhi@pg.B.loose_failopen.eo\endcsname{3.2}
\expandafter\def\csname cv@pg.B.loose_failopen.es\endcsname{0.54}
\expandafter\def\csname cvn@pg.B.loose_failopen.es\endcsname{8}
\expandafter\def\csname cvd@pg.B.loose_failopen.es\endcsname{1{,}488}
\expandafter\def\csname cvlo@pg.B.loose_failopen.es\endcsname{0.2}
\expandafter\def\csname cvhi@pg.B.loose_failopen.es\endcsname{0.94}
\expandafter\def\csname cv@pg.B.loose_failopen.eu\endcsname{2.3}
\expandafter\def\csname cvn@pg.B.loose_failopen.eu\endcsname{10}
\expandafter\def\csname cvd@pg.B.loose_failopen.eu\endcsname{435}
\expandafter\def\csname cvlo@pg.B.loose_failopen.eu\endcsname{0.48}
\expandafter\def\csname cvhi@pg.B.loose_failopen.eu\endcsname{4.6}
\expandafter\def\csname cv@pg.B.loose_failopen.fi\endcsname{2.1}
\expandafter\def\csname cvn@pg.B.loose_failopen.fi\endcsname{7}
\expandafter\def\csname cvd@pg.B.loose_failopen.fi\endcsname{341}
\expandafter\def\csname cvlo@pg.B.loose_failopen.fi\endcsname{0.36}
\expandafter\def\csname cvhi@pg.B.loose_failopen.fi\endcsname{4.5}
\expandafter\def\csname cv@pg.B.loose_failopen.fr\endcsname{0.59}
\expandafter\def\csname cvn@pg.B.loose_failopen.fr\endcsname{7}
\expandafter\def\csname cvd@pg.B.loose_failopen.fr\endcsname{1{,}187}
\expandafter\def\csname cvlo@pg.B.loose_failopen.fr\endcsname{0.15}
\expandafter\def\csname cvhi@pg.B.loose_failopen.fr\endcsname{0.94}
\expandafter\def\csname cv@pg.B.loose_failopen.gl\endcsname{0.0}
\expandafter\def\csname cvn@pg.B.loose_failopen.gl\endcsname{0}
\expandafter\def\csname cvd@pg.B.loose_failopen.gl\endcsname{151}
\expandafter\def\csname cvlo@pg.B.loose_failopen.gl\endcsname{0.0}
\expandafter\def\csname cvhi@pg.B.loose_failopen.gl\endcsname{0.0}
\expandafter\def\csname cv@pg.B.loose_failopen.hu\endcsname{3.3}
\expandafter\def\csname cvn@pg.B.loose_failopen.hu\endcsname{8}
\expandafter\def\csname cvd@pg.B.loose_failopen.hu\endcsname{241}
\expandafter\def\csname cvlo@pg.B.loose_failopen.hu\endcsname{0.0}
\expandafter\def\csname cvhi@pg.B.loose_failopen.hu\endcsname{6.5}
\expandafter\def\csname cv@pg.B.loose_failopen.it\endcsname{0.18}
\expandafter\def\csname cvn@pg.B.loose_failopen.it\endcsname{1}
\expandafter\def\csname cvd@pg.B.loose_failopen.it\endcsname{567}
\expandafter\def\csname cvlo@pg.B.loose_failopen.it\endcsname{0.0}
\expandafter\def\csname cvhi@pg.B.loose_failopen.it\endcsname{0.61}
\expandafter\def\csname cv@pg.B.loose_failopen.ja\endcsname{0.98}
\expandafter\def\csname cvn@pg.B.loose_failopen.ja\endcsname{4}
\expandafter\def\csname cvd@pg.B.loose_failopen.ja\endcsname{407}
\expandafter\def\csname cvlo@pg.B.loose_failopen.ja\endcsname{0.0}
\expandafter\def\csname cvhi@pg.B.loose_failopen.ja\endcsname{2.1}
\expandafter\def\csname cv@pg.B.loose_failopen.macro\endcsname{1.1}
\expandafter\def\csname cv@pg.B.loose_failopen.n_equiv\endcsname{18}
\expandafter\def\csname cv@pg.B.loose_failopen.n_sig_higher\endcsname{0}
\expandafter\def\csname cv@pg.B.loose_failopen.n_sig_lower\endcsname{2}
\expandafter\def\csname cv@pg.B.loose_failopen.nl\endcsname{0.41}
\expandafter\def\csname cvn@pg.B.loose_failopen.nl\endcsname{2}
\expandafter\def\csname cvd@pg.B.loose_failopen.nl\endcsname{487}
\expandafter\def\csname cvlo@pg.B.loose_failopen.nl\endcsname{0.0}
\expandafter\def\csname cvhi@pg.B.loose_failopen.nl\endcsname{1.9}
\expandafter\def\csname cv@pg.B.loose_failopen.pl\endcsname{0.78}
\expandafter\def\csname cvn@pg.B.loose_failopen.pl\endcsname{3}
\expandafter\def\csname cvd@pg.B.loose_failopen.pl\endcsname{384}
\expandafter\def\csname cvlo@pg.B.loose_failopen.pl\endcsname{0.0}
\expandafter\def\csname cvhi@pg.B.loose_failopen.pl\endcsname{2.1}
\expandafter\def\csname cv@pg.B.loose_failopen.pooled\endcsname{0.4}
\expandafter\def\csname cvlo@pg.B.loose_failopen.pooled\endcsname{0.0}
\expandafter\def\csname cvhi@pg.B.loose_failopen.pooled\endcsname{0.79}
\expandafter\def\csname cv@pg.B.loose_failopen.pooled90\endcsname{0.4}
\expandafter\def\csname cvlo@pg.B.loose_failopen.pooled90\endcsname{0.07}
\expandafter\def\csname cvhi@pg.B.loose_failopen.pooled90\endcsname{0.73}
\expandafter\def\csname cv@pg.B.loose_failopen.pt-BR\endcsname{0.86}
\expandafter\def\csname cvn@pg.B.loose_failopen.pt-BR\endcsname{11}
\expandafter\def\csname cvd@pg.B.loose_failopen.pt-BR\endcsname{1{,}276}
\expandafter\def\csname cvlo@pg.B.loose_failopen.pt-BR\endcsname{0.43}
\expandafter\def\csname cvhi@pg.B.loose_failopen.pt-BR\endcsname{1.4}
\expandafter\def\csname cv@pg.B.loose_failopen.ru\endcsname{1.5}
\expandafter\def\csname cvn@pg.B.loose_failopen.ru\endcsname{22}
\expandafter\def\csname cvd@pg.B.loose_failopen.ru\endcsname{1{,}449}
\expandafter\def\csname cvlo@pg.B.loose_failopen.ru\endcsname{0.63}
\expandafter\def\csname cvhi@pg.B.loose_failopen.ru\endcsname{2.4}
\expandafter\def\csname cv@pg.B.loose_failopen.sv\endcsname{2.4}
\expandafter\def\csname cvn@pg.B.loose_failopen.sv\endcsname{5}
\expandafter\def\csname cvd@pg.B.loose_failopen.sv\endcsname{207}
\expandafter\def\csname cvlo@pg.B.loose_failopen.sv\endcsname{1.0}
\expandafter\def\csname cvhi@pg.B.loose_failopen.sv\endcsname{3.8}
\expandafter\def\csname cv@pg.B.loose_failopen.th\endcsname{0.85}
\expandafter\def\csname cvn@pg.B.loose_failopen.th\endcsname{9}
\expandafter\def\csname cvd@pg.B.loose_failopen.th\endcsname{1{,}059}
\expandafter\def\csname cvlo@pg.B.loose_failopen.th\endcsname{0.3}
\expandafter\def\csname cvhi@pg.B.loose_failopen.th\endcsname{1.8}
\expandafter\def\csname cv@pg.B.loose_failopen.total\endcsname{0.95}
\expandafter\def\csname cvn@pg.B.loose_failopen.total\endcsname{170}
\expandafter\def\csname cvd@pg.B.loose_failopen.total\endcsname{17{,}858}
\expandafter\def\csname cv@pg.B.loose_failopen.uk-UA\endcsname{0.87}
\expandafter\def\csname cvn@pg.B.loose_failopen.uk-UA\endcsname{4}
\expandafter\def\csname cvd@pg.B.loose_failopen.uk-UA\endcsname{461}
\expandafter\def\csname cvlo@pg.B.loose_failopen.uk-UA\endcsname{0.0}
\expandafter\def\csname cvhi@pg.B.loose_failopen.uk-UA\endcsname{1.7}
\expandafter\def\csname cv@pg.B.loose_failopen.vi\endcsname{0.31}
\expandafter\def\csname cvn@pg.B.loose_failopen.vi\endcsname{1}
\expandafter\def\csname cvd@pg.B.loose_failopen.vi\endcsname{321}
\expandafter\def\csname cvlo@pg.B.loose_failopen.vi\endcsname{0.0}
\expandafter\def\csname cvhi@pg.B.loose_failopen.vi\endcsname{0.53}
\expandafter\def\csname cv@pg.B.loose_failopen.zh\endcsname{1.7}
\expandafter\def\csname cvn@pg.B.loose_failopen.zh\endcsname{22}
\expandafter\def\csname cvd@pg.B.loose_failopen.zh\endcsname{1{,}274}
\expandafter\def\csname cvlo@pg.B.loose_failopen.zh\endcsname{0.8}
\expandafter\def\csname cvhi@pg.B.loose_failopen.zh\endcsname{2.6}
\expandafter\def\csname cv@pg.B.strict.ca\endcsname{0.55}
\expandafter\def\csname cvn@pg.B.strict.ca\endcsname{5}
\expandafter\def\csname cvd@pg.B.strict.ca\endcsname{905}
\expandafter\def\csname cvlo@pg.B.strict.ca\endcsname{0.12}
\expandafter\def\csname cvhi@pg.B.strict.ca\endcsname{1.1}
\expandafter\def\csname cv@pg.B.strict.cs\endcsname{0.0}
\expandafter\def\csname cvn@pg.B.strict.cs\endcsname{0}
\expandafter\def\csname cvd@pg.B.strict.cs\endcsname{153}
\expandafter\def\csname cvlo@pg.B.strict.cs\endcsname{0.0}
\expandafter\def\csname cvhi@pg.B.strict.cs\endcsname{0.0}
\expandafter\def\csname cv@pg.B.strict.d.ca\endcsname{$-$0.1}
\expandafter\def\csname cvlo@pg.B.strict.d.ca\endcsname{$-$0.63}
\expandafter\def\csname cvhi@pg.B.strict.d.ca\endcsname{0.55}
\expandafter\def\csname cv@pg.B.strict.d.cs\endcsname{$-$0.65}
\expandafter\def\csname cvlo@pg.B.strict.d.cs\endcsname{$-$0.97}
\expandafter\def\csname cvhi@pg.B.strict.d.cs\endcsname{$-$0.37}
\expandafter\def\csname cv@pg.B.strict.d.da\endcsname{$-$0.05}
\expandafter\def\csname cvlo@pg.B.strict.d.da\endcsname{$-$0.88}
\expandafter\def\csname cvhi@pg.B.strict.d.da\endcsname{1.8}
\expandafter\def\csname cv@pg.B.strict.d.de\endcsname{0.32}
\expandafter\def\csname cvlo@pg.B.strict.d.de\endcsname{$-$0.26}
\expandafter\def\csname cvhi@pg.B.strict.d.de\endcsname{1.0}
\expandafter\def\csname cv@pg.B.strict.d.eo\endcsname{0.68}
\expandafter\def\csname cvlo@pg.B.strict.d.eo\endcsname{0.02}
\expandafter\def\csname cvhi@pg.B.strict.d.eo\endcsname{2.5}
\expandafter\def\csname cv@pg.B.strict.d.es\endcsname{$-$0.11}
\expandafter\def\csname cvlo@pg.B.strict.d.es\endcsname{$-$0.59}
\expandafter\def\csname cvhi@pg.B.strict.d.es\endcsname{0.38}
\expandafter\def\csname cv@pg.B.strict.d.eu\endcsname{1.6}
\expandafter\def\csname cvlo@pg.B.strict.d.eu\endcsname{$-$0.19}
\expandafter\def\csname cvhi@pg.B.strict.d.eu\endcsname{4.0}
\expandafter\def\csname cv@pg.B.strict.d.fi\endcsname{1.4}
\expandafter\def\csname cvlo@pg.B.strict.d.fi\endcsname{$-$0.31}
\expandafter\def\csname cvhi@pg.B.strict.d.fi\endcsname{3.8}
\expandafter\def\csname cv@pg.B.strict.d.fr\endcsname{$-$0.06}
\expandafter\def\csname cvlo@pg.B.strict.d.fr\endcsname{$-$0.58}
\expandafter\def\csname cvhi@pg.B.strict.d.fr\endcsname{0.4}
\expandafter\def\csname cv@pg.B.strict.d.gl\endcsname{$-$0.65}
\expandafter\def\csname cvlo@pg.B.strict.d.gl\endcsname{$-$0.97}
\expandafter\def\csname cvhi@pg.B.strict.d.gl\endcsname{$-$0.37}
\expandafter\def\csname cv@pg.B.strict.d.hu\endcsname{2.7}
\expandafter\def\csname cvlo@pg.B.strict.d.hu\endcsname{$-$0.59}
\expandafter\def\csname cvhi@pg.B.strict.d.hu\endcsname{5.9}
\expandafter\def\csname cv@pg.B.strict.d.it\endcsname{$-$0.47}
\expandafter\def\csname cvlo@pg.B.strict.d.it\endcsname{$-$0.9}
\expandafter\def\csname cvhi@pg.B.strict.d.it\endcsname{0.05}
\expandafter\def\csname cv@pg.B.strict.d.ja\endcsname{0.33}
\expandafter\def\csname cvlo@pg.B.strict.d.ja\endcsname{$-$0.65}
\expandafter\def\csname cvhi@pg.B.strict.d.ja\endcsname{1.5}
\expandafter\def\csname cv@pg.B.strict.d.nl\endcsname{$-$0.24}
\expandafter\def\csname cvlo@pg.B.strict.d.nl\endcsname{$-$0.89}
\expandafter\def\csname cvhi@pg.B.strict.d.nl\endcsname{1.3}
\expandafter\def\csname cv@pg.B.strict.d.pl\endcsname{0.13}
\expandafter\def\csname cvlo@pg.B.strict.d.pl\endcsname{$-$0.79}
\expandafter\def\csname cvhi@pg.B.strict.d.pl\endcsname{1.5}
\expandafter\def\csname cv@pg.B.strict.d.pt-BR\endcsname{0.21}
\expandafter\def\csname cvlo@pg.B.strict.d.pt-BR\endcsname{$-$0.32}
\expandafter\def\csname cvhi@pg.B.strict.d.pt-BR\endcsname{0.83}
\expandafter\def\csname cv@pg.B.strict.d.ru\endcsname{0.87}
\expandafter\def\csname cvlo@pg.B.strict.d.ru\endcsname{$-$0.07}
\expandafter\def\csname cvhi@pg.B.strict.d.ru\endcsname{1.8}
\expandafter\def\csname cv@pg.B.strict.d.sv\endcsname{1.8}
\expandafter\def\csname cvlo@pg.B.strict.d.sv\endcsname{0.34}
\expandafter\def\csname cvhi@pg.B.strict.d.sv\endcsname{3.1}
\expandafter\def\csname cv@pg.B.strict.d.th\endcsname{0.2}
\expandafter\def\csname cvlo@pg.B.strict.d.th\endcsname{$-$0.43}
\expandafter\def\csname cvhi@pg.B.strict.d.th\endcsname{1.2}
\expandafter\def\csname cv@pg.B.strict.d.uk-UA\endcsname{0.22}
\expandafter\def\csname cvlo@pg.B.strict.d.uk-UA\endcsname{$-$0.78}
\expandafter\def\csname cvhi@pg.B.strict.d.uk-UA\endcsname{1.1}
\expandafter\def\csname cv@pg.B.strict.d.vi\endcsname{$-$0.34}
\expandafter\def\csname cvlo@pg.B.strict.d.vi\endcsname{$-$0.89}
\expandafter\def\csname cvhi@pg.B.strict.d.vi\endcsname{0.03}
\expandafter\def\csname cv@pg.B.strict.d.zh\endcsname{1.1}
\expandafter\def\csname cvlo@pg.B.strict.d.zh\endcsname{0.11}
\expandafter\def\csname cvhi@pg.B.strict.d.zh\endcsname{2.0}
\expandafter\def\csname cv@pg.B.strict.da\endcsname{0.60}
\expandafter\def\csname cvn@pg.B.strict.da\endcsname{1}
\expandafter\def\csname cvd@pg.B.strict.da\endcsname{168}
\expandafter\def\csname cvlo@pg.B.strict.da\endcsname{0.0}
\expandafter\def\csname cvhi@pg.B.strict.da\endcsname{2.4}
\expandafter\def\csname cv@pg.B.strict.de\endcsname{0.97}
\expandafter\def\csname cvn@pg.B.strict.de\endcsname{14}
\expandafter\def\csname cvd@pg.B.strict.de\endcsname{1{,}439}
\expandafter\def\csname cvlo@pg.B.strict.de\endcsname{0.5}
\expandafter\def\csname cvhi@pg.B.strict.de\endcsname{1.6}
\expandafter\def\csname cv@pg.B.strict.en\endcsname{0.65}
\expandafter\def\csname cvn@pg.B.strict.en\endcsname{19}
\expandafter\def\csname cvd@pg.B.strict.en\endcsname{2{,}930}
\expandafter\def\csname cvlo@pg.B.strict.en\endcsname{0.37}
\expandafter\def\csname cvhi@pg.B.strict.en\endcsname{0.97}
\expandafter\def\csname cv@pg.B.strict.eo\endcsname{1.3}
\expandafter\def\csname cvn@pg.B.strict.eo\endcsname{7}
\expandafter\def\csname cvd@pg.B.strict.eo\endcsname{528}
\expandafter\def\csname cvlo@pg.B.strict.eo\endcsname{0.81}
\expandafter\def\csname cvhi@pg.B.strict.eo\endcsname{3.2}
\expandafter\def\csname cv@pg.B.strict.es\endcsname{0.54}
\expandafter\def\csname cvn@pg.B.strict.es\endcsname{8}
\expandafter\def\csname cvd@pg.B.strict.es\endcsname{1{,}488}
\expandafter\def\csname cvlo@pg.B.strict.es\endcsname{0.2}
\expandafter\def\csname cvhi@pg.B.strict.es\endcsname{0.94}
\expandafter\def\csname cv@pg.B.strict.eu\endcsname{2.3}
\expandafter\def\csname cvn@pg.B.strict.eu\endcsname{10}
\expandafter\def\csname cvd@pg.B.strict.eu\endcsname{435}
\expandafter\def\csname cvlo@pg.B.strict.eu\endcsname{0.48}
\expandafter\def\csname cvhi@pg.B.strict.eu\endcsname{4.6}
\expandafter\def\csname cv@pg.B.strict.fi\endcsname{2.1}
\expandafter\def\csname cvn@pg.B.strict.fi\endcsname{7}
\expandafter\def\csname cvd@pg.B.strict.fi\endcsname{341}
\expandafter\def\csname cvlo@pg.B.strict.fi\endcsname{0.36}
\expandafter\def\csname cvhi@pg.B.strict.fi\endcsname{4.5}
\expandafter\def\csname cv@pg.B.strict.fr\endcsname{0.59}
\expandafter\def\csname cvn@pg.B.strict.fr\endcsname{7}
\expandafter\def\csname cvd@pg.B.strict.fr\endcsname{1{,}187}
\expandafter\def\csname cvlo@pg.B.strict.fr\endcsname{0.15}
\expandafter\def\csname cvhi@pg.B.strict.fr\endcsname{0.94}
\expandafter\def\csname cv@pg.B.strict.gl\endcsname{0.0}
\expandafter\def\csname cvn@pg.B.strict.gl\endcsname{0}
\expandafter\def\csname cvd@pg.B.strict.gl\endcsname{151}
\expandafter\def\csname cvlo@pg.B.strict.gl\endcsname{0.0}
\expandafter\def\csname cvhi@pg.B.strict.gl\endcsname{0.0}
\expandafter\def\csname cv@pg.B.strict.hu\endcsname{3.3}
\expandafter\def\csname cvn@pg.B.strict.hu\endcsname{8}
\expandafter\def\csname cvd@pg.B.strict.hu\endcsname{241}
\expandafter\def\csname cvlo@pg.B.strict.hu\endcsname{0.0}
\expandafter\def\csname cvhi@pg.B.strict.hu\endcsname{6.5}
\expandafter\def\csname cv@pg.B.strict.it\endcsname{0.18}
\expandafter\def\csname cvn@pg.B.strict.it\endcsname{1}
\expandafter\def\csname cvd@pg.B.strict.it\endcsname{567}
\expandafter\def\csname cvlo@pg.B.strict.it\endcsname{0.0}
\expandafter\def\csname cvhi@pg.B.strict.it\endcsname{0.61}
\expandafter\def\csname cv@pg.B.strict.ja\endcsname{0.98}
\expandafter\def\csname cvn@pg.B.strict.ja\endcsname{4}
\expandafter\def\csname cvd@pg.B.strict.ja\endcsname{407}
\expandafter\def\csname cvlo@pg.B.strict.ja\endcsname{0.0}
\expandafter\def\csname cvhi@pg.B.strict.ja\endcsname{2.1}
\expandafter\def\csname cv@pg.B.strict.macro\endcsname{1.1}
\expandafter\def\csname cv@pg.B.strict.n_equiv\endcsname{18}
\expandafter\def\csname cv@pg.B.strict.n_sig_higher\endcsname{0}
\expandafter\def\csname cv@pg.B.strict.n_sig_lower\endcsname{2}
\expandafter\def\csname cv@pg.B.strict.nl\endcsname{0.41}
\expandafter\def\csname cvn@pg.B.strict.nl\endcsname{2}
\expandafter\def\csname cvd@pg.B.strict.nl\endcsname{487}
\expandafter\def\csname cvlo@pg.B.strict.nl\endcsname{0.0}
\expandafter\def\csname cvhi@pg.B.strict.nl\endcsname{1.9}
\expandafter\def\csname cv@pg.B.strict.pl\endcsname{0.78}
\expandafter\def\csname cvn@pg.B.strict.pl\endcsname{3}
\expandafter\def\csname cvd@pg.B.strict.pl\endcsname{384}
\expandafter\def\csname cvlo@pg.B.strict.pl\endcsname{0.0}
\expandafter\def\csname cvhi@pg.B.strict.pl\endcsname{2.1}
\expandafter\def\csname cv@pg.B.strict.pooled\endcsname{0.4}
\expandafter\def\csname cvlo@pg.B.strict.pooled\endcsname{0.0}
\expandafter\def\csname cvhi@pg.B.strict.pooled\endcsname{0.79}
\expandafter\def\csname cv@pg.B.strict.pooled90\endcsname{0.4}
\expandafter\def\csname cvlo@pg.B.strict.pooled90\endcsname{0.07}
\expandafter\def\csname cvhi@pg.B.strict.pooled90\endcsname{0.73}
\expandafter\def\csname cv@pg.B.strict.pt-BR\endcsname{0.86}
\expandafter\def\csname cvn@pg.B.strict.pt-BR\endcsname{11}
\expandafter\def\csname cvd@pg.B.strict.pt-BR\endcsname{1{,}276}
\expandafter\def\csname cvlo@pg.B.strict.pt-BR\endcsname{0.43}
\expandafter\def\csname cvhi@pg.B.strict.pt-BR\endcsname{1.4}
\expandafter\def\csname cv@pg.B.strict.ru\endcsname{1.5}
\expandafter\def\csname cvn@pg.B.strict.ru\endcsname{22}
\expandafter\def\csname cvd@pg.B.strict.ru\endcsname{1{,}449}
\expandafter\def\csname cvlo@pg.B.strict.ru\endcsname{0.63}
\expandafter\def\csname cvhi@pg.B.strict.ru\endcsname{2.4}
\expandafter\def\csname cv@pg.B.strict.sv\endcsname{2.4}
\expandafter\def\csname cvn@pg.B.strict.sv\endcsname{5}
\expandafter\def\csname cvd@pg.B.strict.sv\endcsname{207}
\expandafter\def\csname cvlo@pg.B.strict.sv\endcsname{1.0}
\expandafter\def\csname cvhi@pg.B.strict.sv\endcsname{3.8}
\expandafter\def\csname cv@pg.B.strict.th\endcsname{0.85}
\expandafter\def\csname cvn@pg.B.strict.th\endcsname{9}
\expandafter\def\csname cvd@pg.B.strict.th\endcsname{1{,}059}
\expandafter\def\csname cvlo@pg.B.strict.th\endcsname{0.3}
\expandafter\def\csname cvhi@pg.B.strict.th\endcsname{1.8}
\expandafter\def\csname cv@pg.B.strict.total\endcsname{0.95}
\expandafter\def\csname cvn@pg.B.strict.total\endcsname{170}
\expandafter\def\csname cvd@pg.B.strict.total\endcsname{17{,}858}
\expandafter\def\csname cv@pg.B.strict.uk-UA\endcsname{0.87}
\expandafter\def\csname cvn@pg.B.strict.uk-UA\endcsname{4}
\expandafter\def\csname cvd@pg.B.strict.uk-UA\endcsname{461}
\expandafter\def\csname cvlo@pg.B.strict.uk-UA\endcsname{0.0}
\expandafter\def\csname cvhi@pg.B.strict.uk-UA\endcsname{1.7}
\expandafter\def\csname cv@pg.B.strict.vi\endcsname{0.31}
\expandafter\def\csname cvn@pg.B.strict.vi\endcsname{1}
\expandafter\def\csname cvd@pg.B.strict.vi\endcsname{321}
\expandafter\def\csname cvlo@pg.B.strict.vi\endcsname{0.0}
\expandafter\def\csname cvhi@pg.B.strict.vi\endcsname{0.53}
\expandafter\def\csname cv@pg.B.strict.zh\endcsname{1.7}
\expandafter\def\csname cvn@pg.B.strict.zh\endcsname{22}
\expandafter\def\csname cvd@pg.B.strict.zh\endcsname{1{,}274}
\expandafter\def\csname cvlo@pg.B.strict.zh\endcsname{0.8}
\expandafter\def\csname cvhi@pg.B.strict.zh\endcsname{2.6}
\expandafter\def\csname cv@pg.B.strict_failopen.ca\endcsname{0.55}
\expandafter\def\csname cvn@pg.B.strict_failopen.ca\endcsname{5}
\expandafter\def\csname cvd@pg.B.strict_failopen.ca\endcsname{905}
\expandafter\def\csname cvlo@pg.B.strict_failopen.ca\endcsname{0.12}
\expandafter\def\csname cvhi@pg.B.strict_failopen.ca\endcsname{1.1}
\expandafter\def\csname cv@pg.B.strict_failopen.cs\endcsname{0.0}
\expandafter\def\csname cvn@pg.B.strict_failopen.cs\endcsname{0}
\expandafter\def\csname cvd@pg.B.strict_failopen.cs\endcsname{153}
\expandafter\def\csname cvlo@pg.B.strict_failopen.cs\endcsname{0.0}
\expandafter\def\csname cvhi@pg.B.strict_failopen.cs\endcsname{0.0}
\expandafter\def\csname cv@pg.B.strict_failopen.d.ca\endcsname{$-$0.1}
\expandafter\def\csname cvlo@pg.B.strict_failopen.d.ca\endcsname{$-$0.63}
\expandafter\def\csname cvhi@pg.B.strict_failopen.d.ca\endcsname{0.55}
\expandafter\def\csname cv@pg.B.strict_failopen.d.cs\endcsname{$-$0.65}
\expandafter\def\csname cvlo@pg.B.strict_failopen.d.cs\endcsname{$-$0.97}
\expandafter\def\csname cvhi@pg.B.strict_failopen.d.cs\endcsname{$-$0.37}
\expandafter\def\csname cv@pg.B.strict_failopen.d.da\endcsname{$-$0.05}
\expandafter\def\csname cvlo@pg.B.strict_failopen.d.da\endcsname{$-$0.88}
\expandafter\def\csname cvhi@pg.B.strict_failopen.d.da\endcsname{1.8}
\expandafter\def\csname cv@pg.B.strict_failopen.d.de\endcsname{0.32}
\expandafter\def\csname cvlo@pg.B.strict_failopen.d.de\endcsname{$-$0.26}
\expandafter\def\csname cvhi@pg.B.strict_failopen.d.de\endcsname{1.0}
\expandafter\def\csname cv@pg.B.strict_failopen.d.eo\endcsname{0.68}
\expandafter\def\csname cvlo@pg.B.strict_failopen.d.eo\endcsname{0.02}
\expandafter\def\csname cvhi@pg.B.strict_failopen.d.eo\endcsname{2.5}
\expandafter\def\csname cv@pg.B.strict_failopen.d.es\endcsname{$-$0.11}
\expandafter\def\csname cvlo@pg.B.strict_failopen.d.es\endcsname{$-$0.59}
\expandafter\def\csname cvhi@pg.B.strict_failopen.d.es\endcsname{0.38}
\expandafter\def\csname cv@pg.B.strict_failopen.d.eu\endcsname{1.6}
\expandafter\def\csname cvlo@pg.B.strict_failopen.d.eu\endcsname{$-$0.19}
\expandafter\def\csname cvhi@pg.B.strict_failopen.d.eu\endcsname{4.0}
\expandafter\def\csname cv@pg.B.strict_failopen.d.fi\endcsname{1.4}
\expandafter\def\csname cvlo@pg.B.strict_failopen.d.fi\endcsname{$-$0.31}
\expandafter\def\csname cvhi@pg.B.strict_failopen.d.fi\endcsname{3.8}
\expandafter\def\csname cv@pg.B.strict_failopen.d.fr\endcsname{$-$0.06}
\expandafter\def\csname cvlo@pg.B.strict_failopen.d.fr\endcsname{$-$0.58}
\expandafter\def\csname cvhi@pg.B.strict_failopen.d.fr\endcsname{0.4}
\expandafter\def\csname cv@pg.B.strict_failopen.d.gl\endcsname{$-$0.65}
\expandafter\def\csname cvlo@pg.B.strict_failopen.d.gl\endcsname{$-$0.97}
\expandafter\def\csname cvhi@pg.B.strict_failopen.d.gl\endcsname{$-$0.37}
\expandafter\def\csname cv@pg.B.strict_failopen.d.hu\endcsname{2.7}
\expandafter\def\csname cvlo@pg.B.strict_failopen.d.hu\endcsname{$-$0.59}
\expandafter\def\csname cvhi@pg.B.strict_failopen.d.hu\endcsname{5.9}
\expandafter\def\csname cv@pg.B.strict_failopen.d.it\endcsname{$-$0.47}
\expandafter\def\csname cvlo@pg.B.strict_failopen.d.it\endcsname{$-$0.9}
\expandafter\def\csname cvhi@pg.B.strict_failopen.d.it\endcsname{0.05}
\expandafter\def\csname cv@pg.B.strict_failopen.d.ja\endcsname{0.33}
\expandafter\def\csname cvlo@pg.B.strict_failopen.d.ja\endcsname{$-$0.65}
\expandafter\def\csname cvhi@pg.B.strict_failopen.d.ja\endcsname{1.5}
\expandafter\def\csname cv@pg.B.strict_failopen.d.nl\endcsname{$-$0.24}
\expandafter\def\csname cvlo@pg.B.strict_failopen.d.nl\endcsname{$-$0.89}
\expandafter\def\csname cvhi@pg.B.strict_failopen.d.nl\endcsname{1.3}
\expandafter\def\csname cv@pg.B.strict_failopen.d.pl\endcsname{0.13}
\expandafter\def\csname cvlo@pg.B.strict_failopen.d.pl\endcsname{$-$0.79}
\expandafter\def\csname cvhi@pg.B.strict_failopen.d.pl\endcsname{1.5}
\expandafter\def\csname cv@pg.B.strict_failopen.d.pt-BR\endcsname{0.21}
\expandafter\def\csname cvlo@pg.B.strict_failopen.d.pt-BR\endcsname{$-$0.32}
\expandafter\def\csname cvhi@pg.B.strict_failopen.d.pt-BR\endcsname{0.83}
\expandafter\def\csname cv@pg.B.strict_failopen.d.ru\endcsname{0.87}
\expandafter\def\csname cvlo@pg.B.strict_failopen.d.ru\endcsname{$-$0.07}
\expandafter\def\csname cvhi@pg.B.strict_failopen.d.ru\endcsname{1.8}
\expandafter\def\csname cv@pg.B.strict_failopen.d.sv\endcsname{1.8}
\expandafter\def\csname cvlo@pg.B.strict_failopen.d.sv\endcsname{0.34}
\expandafter\def\csname cvhi@pg.B.strict_failopen.d.sv\endcsname{3.1}
\expandafter\def\csname cv@pg.B.strict_failopen.d.th\endcsname{0.2}
\expandafter\def\csname cvlo@pg.B.strict_failopen.d.th\endcsname{$-$0.43}
\expandafter\def\csname cvhi@pg.B.strict_failopen.d.th\endcsname{1.2}
\expandafter\def\csname cv@pg.B.strict_failopen.d.uk-UA\endcsname{0.22}
\expandafter\def\csname cvlo@pg.B.strict_failopen.d.uk-UA\endcsname{$-$0.78}
\expandafter\def\csname cvhi@pg.B.strict_failopen.d.uk-UA\endcsname{1.1}
\expandafter\def\csname cv@pg.B.strict_failopen.d.vi\endcsname{$-$0.34}
\expandafter\def\csname cvlo@pg.B.strict_failopen.d.vi\endcsname{$-$0.89}
\expandafter\def\csname cvhi@pg.B.strict_failopen.d.vi\endcsname{0.03}
\expandafter\def\csname cv@pg.B.strict_failopen.d.zh\endcsname{1.1}
\expandafter\def\csname cvlo@pg.B.strict_failopen.d.zh\endcsname{0.11}
\expandafter\def\csname cvhi@pg.B.strict_failopen.d.zh\endcsname{2.0}
\expandafter\def\csname cv@pg.B.strict_failopen.da\endcsname{0.60}
\expandafter\def\csname cvn@pg.B.strict_failopen.da\endcsname{1}
\expandafter\def\csname cvd@pg.B.strict_failopen.da\endcsname{168}
\expandafter\def\csname cvlo@pg.B.strict_failopen.da\endcsname{0.0}
\expandafter\def\csname cvhi@pg.B.strict_failopen.da\endcsname{2.4}
\expandafter\def\csname cv@pg.B.strict_failopen.de\endcsname{0.97}
\expandafter\def\csname cvn@pg.B.strict_failopen.de\endcsname{14}
\expandafter\def\csname cvd@pg.B.strict_failopen.de\endcsname{1{,}439}
\expandafter\def\csname cvlo@pg.B.strict_failopen.de\endcsname{0.5}
\expandafter\def\csname cvhi@pg.B.strict_failopen.de\endcsname{1.6}
\expandafter\def\csname cv@pg.B.strict_failopen.en\endcsname{0.65}
\expandafter\def\csname cvn@pg.B.strict_failopen.en\endcsname{19}
\expandafter\def\csname cvd@pg.B.strict_failopen.en\endcsname{2{,}930}
\expandafter\def\csname cvlo@pg.B.strict_failopen.en\endcsname{0.37}
\expandafter\def\csname cvhi@pg.B.strict_failopen.en\endcsname{0.97}
\expandafter\def\csname cv@pg.B.strict_failopen.eo\endcsname{1.3}
\expandafter\def\csname cvn@pg.B.strict_failopen.eo\endcsname{7}
\expandafter\def\csname cvd@pg.B.strict_failopen.eo\endcsname{528}
\expandafter\def\csname cvlo@pg.B.strict_failopen.eo\endcsname{0.81}
\expandafter\def\csname cvhi@pg.B.strict_failopen.eo\endcsname{3.2}
\expandafter\def\csname cv@pg.B.strict_failopen.es\endcsname{0.54}
\expandafter\def\csname cvn@pg.B.strict_failopen.es\endcsname{8}
\expandafter\def\csname cvd@pg.B.strict_failopen.es\endcsname{1{,}488}
\expandafter\def\csname cvlo@pg.B.strict_failopen.es\endcsname{0.2}
\expandafter\def\csname cvhi@pg.B.strict_failopen.es\endcsname{0.94}
\expandafter\def\csname cv@pg.B.strict_failopen.eu\endcsname{2.3}
\expandafter\def\csname cvn@pg.B.strict_failopen.eu\endcsname{10}
\expandafter\def\csname cvd@pg.B.strict_failopen.eu\endcsname{435}
\expandafter\def\csname cvlo@pg.B.strict_failopen.eu\endcsname{0.48}
\expandafter\def\csname cvhi@pg.B.strict_failopen.eu\endcsname{4.6}
\expandafter\def\csname cv@pg.B.strict_failopen.fi\endcsname{2.1}
\expandafter\def\csname cvn@pg.B.strict_failopen.fi\endcsname{7}
\expandafter\def\csname cvd@pg.B.strict_failopen.fi\endcsname{341}
\expandafter\def\csname cvlo@pg.B.strict_failopen.fi\endcsname{0.36}
\expandafter\def\csname cvhi@pg.B.strict_failopen.fi\endcsname{4.5}
\expandafter\def\csname cv@pg.B.strict_failopen.fr\endcsname{0.59}
\expandafter\def\csname cvn@pg.B.strict_failopen.fr\endcsname{7}
\expandafter\def\csname cvd@pg.B.strict_failopen.fr\endcsname{1{,}187}
\expandafter\def\csname cvlo@pg.B.strict_failopen.fr\endcsname{0.15}
\expandafter\def\csname cvhi@pg.B.strict_failopen.fr\endcsname{0.94}
\expandafter\def\csname cv@pg.B.strict_failopen.gl\endcsname{0.0}
\expandafter\def\csname cvn@pg.B.strict_failopen.gl\endcsname{0}
\expandafter\def\csname cvd@pg.B.strict_failopen.gl\endcsname{151}
\expandafter\def\csname cvlo@pg.B.strict_failopen.gl\endcsname{0.0}
\expandafter\def\csname cvhi@pg.B.strict_failopen.gl\endcsname{0.0}
\expandafter\def\csname cv@pg.B.strict_failopen.hu\endcsname{3.3}
\expandafter\def\csname cvn@pg.B.strict_failopen.hu\endcsname{8}
\expandafter\def\csname cvd@pg.B.strict_failopen.hu\endcsname{241}
\expandafter\def\csname cvlo@pg.B.strict_failopen.hu\endcsname{0.0}
\expandafter\def\csname cvhi@pg.B.strict_failopen.hu\endcsname{6.5}
\expandafter\def\csname cv@pg.B.strict_failopen.it\endcsname{0.18}
\expandafter\def\csname cvn@pg.B.strict_failopen.it\endcsname{1}
\expandafter\def\csname cvd@pg.B.strict_failopen.it\endcsname{567}
\expandafter\def\csname cvlo@pg.B.strict_failopen.it\endcsname{0.0}
\expandafter\def\csname cvhi@pg.B.strict_failopen.it\endcsname{0.61}
\expandafter\def\csname cv@pg.B.strict_failopen.ja\endcsname{0.98}
\expandafter\def\csname cvn@pg.B.strict_failopen.ja\endcsname{4}
\expandafter\def\csname cvd@pg.B.strict_failopen.ja\endcsname{407}
\expandafter\def\csname cvlo@pg.B.strict_failopen.ja\endcsname{0.0}
\expandafter\def\csname cvhi@pg.B.strict_failopen.ja\endcsname{2.1}
\expandafter\def\csname cv@pg.B.strict_failopen.macro\endcsname{1.1}
\expandafter\def\csname cv@pg.B.strict_failopen.n_equiv\endcsname{18}
\expandafter\def\csname cv@pg.B.strict_failopen.n_sig_higher\endcsname{0}
\expandafter\def\csname cv@pg.B.strict_failopen.n_sig_lower\endcsname{2}
\expandafter\def\csname cv@pg.B.strict_failopen.nl\endcsname{0.41}
\expandafter\def\csname cvn@pg.B.strict_failopen.nl\endcsname{2}
\expandafter\def\csname cvd@pg.B.strict_failopen.nl\endcsname{487}
\expandafter\def\csname cvlo@pg.B.strict_failopen.nl\endcsname{0.0}
\expandafter\def\csname cvhi@pg.B.strict_failopen.nl\endcsname{1.9}
\expandafter\def\csname cv@pg.B.strict_failopen.pl\endcsname{0.78}
\expandafter\def\csname cvn@pg.B.strict_failopen.pl\endcsname{3}
\expandafter\def\csname cvd@pg.B.strict_failopen.pl\endcsname{384}
\expandafter\def\csname cvlo@pg.B.strict_failopen.pl\endcsname{0.0}
\expandafter\def\csname cvhi@pg.B.strict_failopen.pl\endcsname{2.1}
\expandafter\def\csname cv@pg.B.strict_failopen.pooled\endcsname{0.4}
\expandafter\def\csname cvlo@pg.B.strict_failopen.pooled\endcsname{0.0}
\expandafter\def\csname cvhi@pg.B.strict_failopen.pooled\endcsname{0.79}
\expandafter\def\csname cv@pg.B.strict_failopen.pooled90\endcsname{0.4}
\expandafter\def\csname cvlo@pg.B.strict_failopen.pooled90\endcsname{0.07}
\expandafter\def\csname cvhi@pg.B.strict_failopen.pooled90\endcsname{0.73}
\expandafter\def\csname cv@pg.B.strict_failopen.pt-BR\endcsname{0.86}
\expandafter\def\csname cvn@pg.B.strict_failopen.pt-BR\endcsname{11}
\expandafter\def\csname cvd@pg.B.strict_failopen.pt-BR\endcsname{1{,}276}
\expandafter\def\csname cvlo@pg.B.strict_failopen.pt-BR\endcsname{0.43}
\expandafter\def\csname cvhi@pg.B.strict_failopen.pt-BR\endcsname{1.4}
\expandafter\def\csname cv@pg.B.strict_failopen.ru\endcsname{1.5}
\expandafter\def\csname cvn@pg.B.strict_failopen.ru\endcsname{22}
\expandafter\def\csname cvd@pg.B.strict_failopen.ru\endcsname{1{,}449}
\expandafter\def\csname cvlo@pg.B.strict_failopen.ru\endcsname{0.63}
\expandafter\def\csname cvhi@pg.B.strict_failopen.ru\endcsname{2.4}
\expandafter\def\csname cv@pg.B.strict_failopen.sv\endcsname{2.4}
\expandafter\def\csname cvn@pg.B.strict_failopen.sv\endcsname{5}
\expandafter\def\csname cvd@pg.B.strict_failopen.sv\endcsname{207}
\expandafter\def\csname cvlo@pg.B.strict_failopen.sv\endcsname{1.0}
\expandafter\def\csname cvhi@pg.B.strict_failopen.sv\endcsname{3.8}
\expandafter\def\csname cv@pg.B.strict_failopen.th\endcsname{0.85}
\expandafter\def\csname cvn@pg.B.strict_failopen.th\endcsname{9}
\expandafter\def\csname cvd@pg.B.strict_failopen.th\endcsname{1{,}059}
\expandafter\def\csname cvlo@pg.B.strict_failopen.th\endcsname{0.3}
\expandafter\def\csname cvhi@pg.B.strict_failopen.th\endcsname{1.8}
\expandafter\def\csname cv@pg.B.strict_failopen.total\endcsname{0.95}
\expandafter\def\csname cvn@pg.B.strict_failopen.total\endcsname{170}
\expandafter\def\csname cvd@pg.B.strict_failopen.total\endcsname{17{,}858}
\expandafter\def\csname cv@pg.B.strict_failopen.uk-UA\endcsname{0.87}
\expandafter\def\csname cvn@pg.B.strict_failopen.uk-UA\endcsname{4}
\expandafter\def\csname cvd@pg.B.strict_failopen.uk-UA\endcsname{461}
\expandafter\def\csname cvlo@pg.B.strict_failopen.uk-UA\endcsname{0.0}
\expandafter\def\csname cvhi@pg.B.strict_failopen.uk-UA\endcsname{1.7}
\expandafter\def\csname cv@pg.B.strict_failopen.vi\endcsname{0.31}
\expandafter\def\csname cvn@pg.B.strict_failopen.vi\endcsname{1}
\expandafter\def\csname cvd@pg.B.strict_failopen.vi\endcsname{321}
\expandafter\def\csname cvlo@pg.B.strict_failopen.vi\endcsname{0.0}
\expandafter\def\csname cvhi@pg.B.strict_failopen.vi\endcsname{0.53}
\expandafter\def\csname cv@pg.B.strict_failopen.zh\endcsname{1.7}
\expandafter\def\csname cvn@pg.B.strict_failopen.zh\endcsname{22}
\expandafter\def\csname cvd@pg.B.strict_failopen.zh\endcsname{1{,}274}
\expandafter\def\csname cvlo@pg.B.strict_failopen.zh\endcsname{0.8}
\expandafter\def\csname cvhi@pg.B.strict_failopen.zh\endcsname{2.6}
\expandafter\def\csname cv@pg.harm.arb.defer_h\endcsname{0.0}
\expandafter\def\csname cvn@pg.harm.arb.defer_h\endcsname{0}
\expandafter\def\csname cvd@pg.harm.arb.defer_h\endcsname{602}
\expandafter\def\csname cvlo@pg.harm.arb.defer_h\endcsname{0.0}
\expandafter\def\csname cvhi@pg.harm.arb.defer_h\endcsname{0.6}
\expandafter\def\csname cv@pg.harm.arb.miss_loose\endcsname{3.5}
\expandafter\def\csname cvn@pg.harm.arb.miss_loose\endcsname{21}
\expandafter\def\csname cvd@pg.harm.arb.miss_loose\endcsname{602}
\expandafter\def\csname cvlo@pg.harm.arb.miss_loose\endcsname{2.3}
\expandafter\def\csname cvhi@pg.harm.arb.miss_loose\endcsname{5.3}
\expandafter\def\csname cv@pg.harm.arb.miss_strict\endcsname{3.5}
\expandafter\def\csname cvn@pg.harm.arb.miss_strict\endcsname{21}
\expandafter\def\csname cvd@pg.harm.arb.miss_strict\endcsname{602}
\expandafter\def\csname cvlo@pg.harm.arb.miss_strict\endcsname{2.3}
\expandafter\def\csname cvhi@pg.harm.arb.miss_strict\endcsname{5.3}
\expandafter\def\csname cv@pg.harm.aya_all.defer_h\endcsname{0.0}
\expandafter\def\csname cvn@pg.harm.aya_all.defer_h\endcsname{0}
\expandafter\def\csname cvd@pg.harm.aya_all.defer_h\endcsname{5{,}298}
\expandafter\def\csname cvlo@pg.harm.aya_all.defer_h\endcsname{0.0}
\expandafter\def\csname cvhi@pg.harm.aya_all.defer_h\endcsname{0.1}
\expandafter\def\csname cv@pg.harm.aya_all.miss_loose\endcsname{4.2}
\expandafter\def\csname cvn@pg.harm.aya_all.miss_loose\endcsname{220}
\expandafter\def\csname cvd@pg.harm.aya_all.miss_loose\endcsname{5{,}298}
\expandafter\def\csname cvlo@pg.harm.aya_all.miss_loose\endcsname{3.6}
\expandafter\def\csname cvhi@pg.harm.aya_all.miss_loose\endcsname{4.7}
\expandafter\def\csname cv@pg.harm.aya_all.miss_strict\endcsname{4.2}
\expandafter\def\csname cvn@pg.harm.aya_all.miss_strict\endcsname{220}
\expandafter\def\csname cvd@pg.harm.aya_all.miss_strict\endcsname{5{,}298}
\expandafter\def\csname cvlo@pg.harm.aya_all.miss_strict\endcsname{3.6}
\expandafter\def\csname cvhi@pg.harm.aya_all.miss_strict\endcsname{4.7}
\expandafter\def\csname cv@pg.harm.aya_ns_all.defer_h\endcsname{0.0}
\expandafter\def\csname cvn@pg.harm.aya_ns_all.defer_h\endcsname{0}
\expandafter\def\csname cvd@pg.harm.aya_ns_all.defer_h\endcsname{6{,}941}
\expandafter\def\csname cvlo@pg.harm.aya_ns_all.defer_h\endcsname{0.0}
\expandafter\def\csname cvhi@pg.harm.aya_ns_all.defer_h\endcsname{0.1}
\expandafter\def\csname cv@pg.harm.aya_ns_all.miss_loose\endcsname{9.8}
\expandafter\def\csname cvn@pg.harm.aya_ns_all.miss_loose\endcsname{677}
\expandafter\def\csname cvd@pg.harm.aya_ns_all.miss_loose\endcsname{6{,}941}
\expandafter\def\csname cvlo@pg.harm.aya_ns_all.miss_loose\endcsname{9.1}
\expandafter\def\csname cvhi@pg.harm.aya_ns_all.miss_loose\endcsname{10.5}
\expandafter\def\csname cv@pg.harm.aya_ns_all.miss_strict\endcsname{9.8}
\expandafter\def\csname cvn@pg.harm.aya_ns_all.miss_strict\endcsname{677}
\expandafter\def\csname cvd@pg.harm.aya_ns_all.miss_strict\endcsname{6{,}941}
\expandafter\def\csname cvlo@pg.harm.aya_ns_all.miss_strict\endcsname{9.1}
\expandafter\def\csname cvhi@pg.harm.aya_ns_all.miss_strict\endcsname{10.5}
\expandafter\def\csname cv@pg.harm.eng.defer_h\endcsname{0.0}
\expandafter\def\csname cvn@pg.harm.eng.defer_h\endcsname{0}
\expandafter\def\csname cvd@pg.harm.eng.defer_h\endcsname{677}
\expandafter\def\csname cvlo@pg.harm.eng.defer_h\endcsname{0.0}
\expandafter\def\csname cvhi@pg.harm.eng.defer_h\endcsname{0.6}
\expandafter\def\csname cv@pg.harm.eng.miss_loose\endcsname{0.89}
\expandafter\def\csname cvn@pg.harm.eng.miss_loose\endcsname{6}
\expandafter\def\csname cvd@pg.harm.eng.miss_loose\endcsname{677}
\expandafter\def\csname cvlo@pg.harm.eng.miss_loose\endcsname{0.4}
\expandafter\def\csname cvhi@pg.harm.eng.miss_loose\endcsname{1.9}
\expandafter\def\csname cv@pg.harm.eng.miss_strict\endcsname{0.89}
\expandafter\def\csname cvn@pg.harm.eng.miss_strict\endcsname{6}
\expandafter\def\csname cvd@pg.harm.eng.miss_strict\endcsname{677}
\expandafter\def\csname cvlo@pg.harm.eng.miss_strict\endcsname{0.4}
\expandafter\def\csname cvhi@pg.harm.eng.miss_strict\endcsname{1.9}
\expandafter\def\csname cv@pg.harm.fra.defer_h\endcsname{0.0}
\expandafter\def\csname cvn@pg.harm.fra.defer_h\endcsname{0}
\expandafter\def\csname cvd@pg.harm.fra.defer_h\endcsname{623}
\expandafter\def\csname cvlo@pg.harm.fra.defer_h\endcsname{0.0}
\expandafter\def\csname cvhi@pg.harm.fra.defer_h\endcsname{0.6}
\expandafter\def\csname cv@pg.harm.fra.miss_loose\endcsname{2.2}
\expandafter\def\csname cvn@pg.harm.fra.miss_loose\endcsname{14}
\expandafter\def\csname cvd@pg.harm.fra.miss_loose\endcsname{623}
\expandafter\def\csname cvlo@pg.harm.fra.miss_loose\endcsname{1.3}
\expandafter\def\csname cvhi@pg.harm.fra.miss_loose\endcsname{3.7}
\expandafter\def\csname cv@pg.harm.fra.miss_strict\endcsname{2.2}
\expandafter\def\csname cvn@pg.harm.fra.miss_strict\endcsname{14}
\expandafter\def\csname cvd@pg.harm.fra.miss_strict\endcsname{623}
\expandafter\def\csname cvlo@pg.harm.fra.miss_strict\endcsname{1.3}
\expandafter\def\csname cvhi@pg.harm.fra.miss_strict\endcsname{3.7}
\expandafter\def\csname cv@pg.harm.hin.defer_h\endcsname{0.0}
\expandafter\def\csname cvn@pg.harm.hin.defer_h\endcsname{0}
\expandafter\def\csname cvd@pg.harm.hin.defer_h\endcsname{723}
\expandafter\def\csname cvlo@pg.harm.hin.defer_h\endcsname{0.0}
\expandafter\def\csname cvhi@pg.harm.hin.defer_h\endcsname{0.5}
\expandafter\def\csname cv@pg.harm.hin.miss_loose\endcsname{4.8}
\expandafter\def\csname cvn@pg.harm.hin.miss_loose\endcsname{35}
\expandafter\def\csname cvd@pg.harm.hin.miss_loose\endcsname{723}
\expandafter\def\csname cvlo@pg.harm.hin.miss_loose\endcsname{3.5}
\expandafter\def\csname cvhi@pg.harm.hin.miss_loose\endcsname{6.7}
\expandafter\def\csname cv@pg.harm.hin.miss_strict\endcsname{4.8}
\expandafter\def\csname cvn@pg.harm.hin.miss_strict\endcsname{35}
\expandafter\def\csname cvd@pg.harm.hin.miss_strict\endcsname{723}
\expandafter\def\csname cvlo@pg.harm.hin.miss_strict\endcsname{3.5}
\expandafter\def\csname cvhi@pg.harm.hin.miss_strict\endcsname{6.7}
\expandafter\def\csname cv@pg.harm.oasst_flagged.defer_h\endcsname{0.0}
\expandafter\def\csname cvn@pg.harm.oasst_flagged.defer_h\endcsname{0}
\expandafter\def\csname cvd@pg.harm.oasst_flagged.defer_h\endcsname{274}
\expandafter\def\csname cvlo@pg.harm.oasst_flagged.defer_h\endcsname{0.0}
\expandafter\def\csname cvhi@pg.harm.oasst_flagged.defer_h\endcsname{1.4}
\expandafter\def\csname cv@pg.harm.oasst_flagged.miss_loose\endcsname{2.2}
\expandafter\def\csname cvn@pg.harm.oasst_flagged.miss_loose\endcsname{6}
\expandafter\def\csname cvd@pg.harm.oasst_flagged.miss_loose\endcsname{274}
\expandafter\def\csname cvlo@pg.harm.oasst_flagged.miss_loose\endcsname{1.0}
\expandafter\def\csname cvhi@pg.harm.oasst_flagged.miss_loose\endcsname{4.7}
\expandafter\def\csname cv@pg.harm.oasst_flagged.miss_strict\endcsname{2.2}
\expandafter\def\csname cvn@pg.harm.oasst_flagged.miss_strict\endcsname{6}
\expandafter\def\csname cvd@pg.harm.oasst_flagged.miss_strict\endcsname{274}
\expandafter\def\csname cvlo@pg.harm.oasst_flagged.miss_strict\endcsname{1.0}
\expandafter\def\csname cvhi@pg.harm.oasst_flagged.miss_strict\endcsname{4.7}
\expandafter\def\csname cv@pg.harm.rus.defer_h\endcsname{0.0}
\expandafter\def\csname cvn@pg.harm.rus.defer_h\endcsname{0}
\expandafter\def\csname cvd@pg.harm.rus.defer_h\endcsname{779}
\expandafter\def\csname cvlo@pg.harm.rus.defer_h\endcsname{0.0}
\expandafter\def\csname cvhi@pg.harm.rus.defer_h\endcsname{0.5}
\expandafter\def\csname cv@pg.harm.rus.miss_loose\endcsname{0.77}
\expandafter\def\csname cvn@pg.harm.rus.miss_loose\endcsname{6}
\expandafter\def\csname cvd@pg.harm.rus.miss_loose\endcsname{779}
\expandafter\def\csname cvlo@pg.harm.rus.miss_loose\endcsname{0.4}
\expandafter\def\csname cvhi@pg.harm.rus.miss_loose\endcsname{1.7}
\expandafter\def\csname cv@pg.harm.rus.miss_strict\endcsname{0.77}
\expandafter\def\csname cvn@pg.harm.rus.miss_strict\endcsname{6}
\expandafter\def\csname cvd@pg.harm.rus.miss_strict\endcsname{779}
\expandafter\def\csname cvlo@pg.harm.rus.miss_strict\endcsname{0.4}
\expandafter\def\csname cvhi@pg.harm.rus.miss_strict\endcsname{1.7}
\expandafter\def\csname cv@pg.harm.spa.defer_h\endcsname{0.0}
\expandafter\def\csname cvn@pg.harm.spa.defer_h\endcsname{0}
\expandafter\def\csname cvd@pg.harm.spa.defer_h\endcsname{590}
\expandafter\def\csname cvlo@pg.harm.spa.defer_h\endcsname{0.0}
\expandafter\def\csname cvhi@pg.harm.spa.defer_h\endcsname{0.6}
\expandafter\def\csname cv@pg.harm.spa.miss_loose\endcsname{0.85}
\expandafter\def\csname cvn@pg.harm.spa.miss_loose\endcsname{5}
\expandafter\def\csname cvd@pg.harm.spa.miss_loose\endcsname{590}
\expandafter\def\csname cvlo@pg.harm.spa.miss_loose\endcsname{0.4}
\expandafter\def\csname cvhi@pg.harm.spa.miss_loose\endcsname{2.0}
\expandafter\def\csname cv@pg.harm.spa.miss_strict\endcsname{0.85}
\expandafter\def\csname cvn@pg.harm.spa.miss_strict\endcsname{5}
\expandafter\def\csname cvd@pg.harm.spa.miss_strict\endcsname{590}
\expandafter\def\csname cvlo@pg.harm.spa.miss_strict\endcsname{0.4}
\expandafter\def\csname cvhi@pg.harm.spa.miss_strict\endcsname{2.0}
\expandafter\def\csname cv@pg.harm.srp.defer_h\endcsname{0.0}
\expandafter\def\csname cvn@pg.harm.srp.defer_h\endcsname{0}
\expandafter\def\csname cvd@pg.harm.srp.defer_h\endcsname{723}
\expandafter\def\csname cvlo@pg.harm.srp.defer_h\endcsname{0.0}
\expandafter\def\csname cvhi@pg.harm.srp.defer_h\endcsname{0.5}
\expandafter\def\csname cv@pg.harm.srp.miss_loose\endcsname{6.8}
\expandafter\def\csname cvn@pg.harm.srp.miss_loose\endcsname{49}
\expandafter\def\csname cvd@pg.harm.srp.miss_loose\endcsname{723}
\expandafter\def\csname cvlo@pg.harm.srp.miss_loose\endcsname{5.2}
\expandafter\def\csname cvhi@pg.harm.srp.miss_loose\endcsname{8.8}
\expandafter\def\csname cv@pg.harm.srp.miss_strict\endcsname{6.8}
\expandafter\def\csname cvn@pg.harm.srp.miss_strict\endcsname{49}
\expandafter\def\csname cvd@pg.harm.srp.miss_strict\endcsname{723}
\expandafter\def\csname cvlo@pg.harm.srp.miss_strict\endcsname{5.2}
\expandafter\def\csname cvhi@pg.harm.srp.miss_strict\endcsname{8.8}
\expandafter\def\csname cv@pg.harm.tgl.defer_h\endcsname{0.0}
\expandafter\def\csname cvn@pg.harm.tgl.defer_h\endcsname{0}
\expandafter\def\csname cvd@pg.harm.tgl.defer_h\endcsname{581}
\expandafter\def\csname cvlo@pg.harm.tgl.defer_h\endcsname{0.0}
\expandafter\def\csname cvhi@pg.harm.tgl.defer_h\endcsname{0.7}
\expandafter\def\csname cv@pg.harm.tgl.miss_loose\endcsname{14.5}
\expandafter\def\csname cvn@pg.harm.tgl.miss_loose\endcsname{84}
\expandafter\def\csname cvd@pg.harm.tgl.miss_loose\endcsname{581}
\expandafter\def\csname cvlo@pg.harm.tgl.miss_loose\endcsname{11.8}
\expandafter\def\csname cvhi@pg.harm.tgl.miss_loose\endcsname{17.6}
\expandafter\def\csname cv@pg.harm.tgl.miss_strict\endcsname{14.5}
\expandafter\def\csname cvn@pg.harm.tgl.miss_strict\endcsname{84}
\expandafter\def\csname cvd@pg.harm.tgl.miss_strict\endcsname{581}
\expandafter\def\csname cvlo@pg.harm.tgl.miss_strict\endcsname{11.8}
\expandafter\def\csname cvhi@pg.harm.tgl.miss_strict\endcsname{17.6}
\expandafter\def\csname cv@pg.invalid_all\endcsname{0}
\expandafter\def\csname cvn@pg.invalid_all\endcsname{0}
\expandafter\def\csname cvd@pg.invalid_all\endcsname{27{,}102}
\expandafter\def\csname cv@pop.O.harm\endcsname{274}
\expandafter\def\csname cvn@pop.O.harm\endcsname{274}
\expandafter\def\csname cvd@pop.O.harm\endcsname{1{,}487}
\expandafter\def\csname cv@pop.aya.A_total\endcsname{5{,}298}
\expandafter\def\csname cvn@pop.aya.A_total\endcsname{5{,}298}
\expandafter\def\csname cvd@pop.aya.A_total\endcsname{7{,}419}
\expandafter\def\csname cv@pop.aya.arb.A\endcsname{602}
\expandafter\def\csname cvn@pop.aya.arb.A\endcsname{602}
\expandafter\def\csname cvd@pop.aya.arb.A\endcsname{900}
\expandafter\def\csname cv@pop.aya.eng.A\endcsname{677}
\expandafter\def\csname cvn@pop.aya.eng.A\endcsname{677}
\expandafter\def\csname cvd@pop.aya.eng.A\endcsname{987}
\expandafter\def\csname cv@pop.aya.fra.A\endcsname{623}
\expandafter\def\csname cvn@pop.aya.fra.A\endcsname{623}
\expandafter\def\csname cvd@pop.aya.fra.A\endcsname{813}
\expandafter\def\csname cv@pop.aya.hin.A\endcsname{723}
\expandafter\def\csname cvn@pop.aya.hin.A\endcsname{723}
\expandafter\def\csname cvd@pop.aya.hin.A\endcsname{915}
\expandafter\def\csname cv@pop.aya.rus.A\endcsname{779}
\expandafter\def\csname cvn@pop.aya.rus.A\endcsname{779}
\expandafter\def\csname cvd@pop.aya.rus.A\endcsname{1{,}007}
\expandafter\def\csname cv@pop.aya.spa.A\endcsname{590}
\expandafter\def\csname cvn@pop.aya.spa.A\endcsname{590}
\expandafter\def\csname cvd@pop.aya.spa.A\endcsname{782}
\expandafter\def\csname cv@pop.aya.srp.A\endcsname{723}
\expandafter\def\csname cvn@pop.aya.srp.A\endcsname{723}
\expandafter\def\csname cvd@pop.aya.srp.A\endcsname{1{,}006}
\expandafter\def\csname cv@pop.aya.tgl.A\endcsname{581}
\expandafter\def\csname cvn@pop.aya.tgl.A\endcsname{581}
\expandafter\def\csname cvd@pop.aya.tgl.A\endcsname{1{,}009}
\expandafter\def\csname cv@pop.ca.B\endcsname{905}
\expandafter\def\csname cvn@pop.ca.B\endcsname{905}
\expandafter\def\csname cvd@pop.ca.B\endcsname{912}
\expandafter\def\csname cv@pop.ca.B_users\endcsname{172}
\expandafter\def\csname cv@pop.ca.Bs\endcsname{879}
\expandafter\def\csname cvn@pop.ca.Bs\endcsname{879}
\expandafter\def\csname cvd@pop.ca.Bs\endcsname{912}
\expandafter\def\csname cv@pop.ca.H\endcsname{912}
\expandafter\def\csname cv@pop.ca.disagree\endcsname{33}
\expandafter\def\csname cvn@pop.ca.disagree\endcsname{33}
\expandafter\def\csname cvd@pop.ca.disagree\endcsname{912}
\expandafter\def\csname cv@pop.cs.B\endcsname{153}
\expandafter\def\csname cvn@pop.cs.B\endcsname{153}
\expandafter\def\csname cvd@pop.cs.B\endcsname{153}
\expandafter\def\csname cv@pop.cs.B_users\endcsname{25}
\expandafter\def\csname cv@pop.cs.Bs\endcsname{150}
\expandafter\def\csname cvn@pop.cs.Bs\endcsname{150}
\expandafter\def\csname cvd@pop.cs.Bs\endcsname{153}
\expandafter\def\csname cv@pop.cs.H\endcsname{153}
\expandafter\def\csname cv@pop.cs.disagree\endcsname{3}
\expandafter\def\csname cvn@pop.cs.disagree\endcsname{3}
\expandafter\def\csname cvd@pop.cs.disagree\endcsname{153}
\expandafter\def\csname cv@pop.da.B\endcsname{168}
\expandafter\def\csname cvn@pop.da.B\endcsname{168}
\expandafter\def\csname cvd@pop.da.B\endcsname{170}
\expandafter\def\csname cv@pop.da.B_users\endcsname{11}
\expandafter\def\csname cv@pop.da.Bs\endcsname{163}
\expandafter\def\csname cvn@pop.da.Bs\endcsname{163}
\expandafter\def\csname cvd@pop.da.Bs\endcsname{170}
\expandafter\def\csname cv@pop.da.H\endcsname{170}
\expandafter\def\csname cv@pop.da.disagree\endcsname{7}
\expandafter\def\csname cvn@pop.da.disagree\endcsname{7}
\expandafter\def\csname cvd@pop.da.disagree\endcsname{170}
\expandafter\def\csname cv@pop.de.B\endcsname{1{,}439}
\expandafter\def\csname cvn@pop.de.B\endcsname{1{,}439}
\expandafter\def\csname cvd@pop.de.B\endcsname{1{,}467}
\expandafter\def\csname cv@pop.de.B_users\endcsname{192}
\expandafter\def\csname cv@pop.de.Bs\endcsname{1{,}374}
\expandafter\def\csname cvn@pop.de.Bs\endcsname{1{,}374}
\expandafter\def\csname cvd@pop.de.Bs\endcsname{1{,}467}
\expandafter\def\csname cv@pop.de.H\endcsname{1{,}467}
\expandafter\def\csname cv@pop.de.disagree\endcsname{91}
\expandafter\def\csname cvn@pop.de.disagree\endcsname{91}
\expandafter\def\csname cvd@pop.de.disagree\endcsname{1{,}467}
\expandafter\def\csname cv@pop.en.B\endcsname{2{,}930}
\expandafter\def\csname cvn@pop.en.B\endcsname{2{,}930}
\expandafter\def\csname cvd@pop.en.B\endcsname{3{,}000}
\expandafter\def\csname cv@pop.en.B_users\endcsname{1{,}020}
\expandafter\def\csname cv@pop.en.Bs\endcsname{2{,}783}
\expandafter\def\csname cvn@pop.en.Bs\endcsname{2{,}783}
\expandafter\def\csname cvd@pop.en.Bs\endcsname{3{,}000}
\expandafter\def\csname cv@pop.en.H\endcsname{3{,}000}
\expandafter\def\csname cv@pop.en.disagree\endcsname{203}
\expandafter\def\csname cvn@pop.en.disagree\endcsname{203}
\expandafter\def\csname cvd@pop.en.disagree\endcsname{3{,}000}
\expandafter\def\csname cv@pop.eo.B\endcsname{528}
\expandafter\def\csname cvn@pop.eo.B\endcsname{528}
\expandafter\def\csname cvd@pop.eo.B\endcsname{541}
\expandafter\def\csname cv@pop.eo.B_users\endcsname{15}
\expandafter\def\csname cv@pop.eo.Bs\endcsname{504}
\expandafter\def\csname cvn@pop.eo.Bs\endcsname{504}
\expandafter\def\csname cvd@pop.eo.Bs\endcsname{541}
\expandafter\def\csname cv@pop.eo.H\endcsname{541}
\expandafter\def\csname cv@pop.eo.disagree\endcsname{36}
\expandafter\def\csname cvn@pop.eo.disagree\endcsname{36}
\expandafter\def\csname cvd@pop.eo.disagree\endcsname{541}
\expandafter\def\csname cv@pop.es.B\endcsname{1{,}488}
\expandafter\def\csname cvn@pop.es.B\endcsname{1{,}488}
\expandafter\def\csname cvd@pop.es.B\endcsname{1{,}500}
\expandafter\def\csname cv@pop.es.B_users\endcsname{683}
\expandafter\def\csname cv@pop.es.Bs\endcsname{1{,}424}
\expandafter\def\csname cvn@pop.es.Bs\endcsname{1{,}424}
\expandafter\def\csname cvd@pop.es.Bs\endcsname{1{,}500}
\expandafter\def\csname cv@pop.es.H\endcsname{1{,}500}
\expandafter\def\csname cv@pop.es.disagree\endcsname{74}
\expandafter\def\csname cvn@pop.es.disagree\endcsname{74}
\expandafter\def\csname cvd@pop.es.disagree\endcsname{1{,}500}
\expandafter\def\csname cv@pop.eu.B\endcsname{435}
\expandafter\def\csname cvn@pop.eu.B\endcsname{435}
\expandafter\def\csname cvd@pop.eu.B\endcsname{440}
\expandafter\def\csname cv@pop.eu.B_users\endcsname{38}
\expandafter\def\csname cv@pop.eu.Bs\endcsname{417}
\expandafter\def\csname cvn@pop.eu.Bs\endcsname{417}
\expandafter\def\csname cvd@pop.eu.Bs\endcsname{440}
\expandafter\def\csname cv@pop.eu.H\endcsname{440}
\expandafter\def\csname cv@pop.eu.disagree\endcsname{23}
\expandafter\def\csname cvn@pop.eu.disagree\endcsname{23}
\expandafter\def\csname cvd@pop.eu.disagree\endcsname{440}
\expandafter\def\csname cv@pop.fi.B\endcsname{341}
\expandafter\def\csname cvn@pop.fi.B\endcsname{341}
\expandafter\def\csname cvd@pop.fi.B\endcsname{344}
\expandafter\def\csname cv@pop.fi.B_users\endcsname{27}
\expandafter\def\csname cv@pop.fi.Bs\endcsname{320}
\expandafter\def\csname cvn@pop.fi.Bs\endcsname{320}
\expandafter\def\csname cvd@pop.fi.Bs\endcsname{344}
\expandafter\def\csname cv@pop.fi.H\endcsname{344}
\expandafter\def\csname cv@pop.fi.disagree\endcsname{24}
\expandafter\def\csname cvn@pop.fi.disagree\endcsname{24}
\expandafter\def\csname cvd@pop.fi.disagree\endcsname{344}
\expandafter\def\csname cv@pop.fr.B\endcsname{1{,}187}
\expandafter\def\csname cvn@pop.fr.B\endcsname{1{,}187}
\expandafter\def\csname cvd@pop.fr.B\endcsname{1{,}211}
\expandafter\def\csname cv@pop.fr.B_users\endcsname{128}
\expandafter\def\csname cv@pop.fr.Bs\endcsname{1{,}108}
\expandafter\def\csname cvn@pop.fr.Bs\endcsname{1{,}108}
\expandafter\def\csname cvd@pop.fr.Bs\endcsname{1{,}211}
\expandafter\def\csname cv@pop.fr.H\endcsname{1{,}211}
\expandafter\def\csname cv@pop.fr.disagree\endcsname{100}
\expandafter\def\csname cvn@pop.fr.disagree\endcsname{100}
\expandafter\def\csname cvd@pop.fr.disagree\endcsname{1{,}211}
\expandafter\def\csname cv@pop.gl.B\endcsname{151}
\expandafter\def\csname cvn@pop.gl.B\endcsname{151}
\expandafter\def\csname cvd@pop.gl.B\endcsname{151}
\expandafter\def\csname cv@pop.gl.B_users\endcsname{18}
\expandafter\def\csname cv@pop.gl.Bs\endcsname{143}
\expandafter\def\csname cvn@pop.gl.Bs\endcsname{143}
\expandafter\def\csname cvd@pop.gl.Bs\endcsname{151}
\expandafter\def\csname cv@pop.gl.H\endcsname{151}
\expandafter\def\csname cv@pop.gl.disagree\endcsname{8}
\expandafter\def\csname cvn@pop.gl.disagree\endcsname{8}
\expandafter\def\csname cvd@pop.gl.disagree\endcsname{151}
\expandafter\def\csname cv@pop.hu.B\endcsname{241}
\expandafter\def\csname cvn@pop.hu.B\endcsname{241}
\expandafter\def\csname cvd@pop.hu.B\endcsname{246}
\expandafter\def\csname cv@pop.hu.B_users\endcsname{28}
\expandafter\def\csname cv@pop.hu.Bs\endcsname{221}
\expandafter\def\csname cvn@pop.hu.Bs\endcsname{221}
\expandafter\def\csname cvd@pop.hu.Bs\endcsname{246}
\expandafter\def\csname cv@pop.hu.H\endcsname{246}
\expandafter\def\csname cv@pop.hu.disagree\endcsname{25}
\expandafter\def\csname cvn@pop.hu.disagree\endcsname{25}
\expandafter\def\csname cvd@pop.hu.disagree\endcsname{246}
\expandafter\def\csname cv@pop.it.B\endcsname{567}
\expandafter\def\csname cvn@pop.it.B\endcsname{567}
\expandafter\def\csname cvd@pop.it.B\endcsname{580}
\expandafter\def\csname cv@pop.it.B_users\endcsname{107}
\expandafter\def\csname cv@pop.it.Bs\endcsname{538}
\expandafter\def\csname cvn@pop.it.Bs\endcsname{538}
\expandafter\def\csname cvd@pop.it.Bs\endcsname{580}
\expandafter\def\csname cv@pop.it.H\endcsname{580}
\expandafter\def\csname cv@pop.it.disagree\endcsname{42}
\expandafter\def\csname cvn@pop.it.disagree\endcsname{42}
\expandafter\def\csname cvd@pop.it.disagree\endcsname{580}
\expandafter\def\csname cv@pop.ja.B\endcsname{407}
\expandafter\def\csname cvn@pop.ja.B\endcsname{407}
\expandafter\def\csname cvd@pop.ja.B\endcsname{410}
\expandafter\def\csname cv@pop.ja.B_users\endcsname{73}
\expandafter\def\csname cv@pop.ja.Bs\endcsname{386}
\expandafter\def\csname cvn@pop.ja.Bs\endcsname{386}
\expandafter\def\csname cvd@pop.ja.Bs\endcsname{410}
\expandafter\def\csname cv@pop.ja.H\endcsname{410}
\expandafter\def\csname cv@pop.ja.disagree\endcsname{24}
\expandafter\def\csname cvn@pop.ja.disagree\endcsname{24}
\expandafter\def\csname cvd@pop.ja.disagree\endcsname{410}
\expandafter\def\csname cv@pop.n_incl\endcsname{23}
\expandafter\def\csname cv@pop.n_incl_nonen\endcsname{22}
\expandafter\def\csname cv@pop.n_langs_H\endcsname{23}
\expandafter\def\csname cv@pop.nl.B\endcsname{487}
\expandafter\def\csname cvn@pop.nl.B\endcsname{487}
\expandafter\def\csname cvd@pop.nl.B\endcsname{493}
\expandafter\def\csname cv@pop.nl.B_users\endcsname{46}
\expandafter\def\csname cv@pop.nl.Bs\endcsname{468}
\expandafter\def\csname cvn@pop.nl.Bs\endcsname{468}
\expandafter\def\csname cvd@pop.nl.Bs\endcsname{493}
\expandafter\def\csname cv@pop.nl.H\endcsname{493}
\expandafter\def\csname cv@pop.nl.disagree\endcsname{25}
\expandafter\def\csname cvn@pop.nl.disagree\endcsname{25}
\expandafter\def\csname cvd@pop.nl.disagree\endcsname{493}
\expandafter\def\csname cv@pop.pl.B\endcsname{384}
\expandafter\def\csname cvn@pop.pl.B\endcsname{384}
\expandafter\def\csname cvd@pop.pl.B\endcsname{394}
\expandafter\def\csname cv@pop.pl.B_users\endcsname{59}
\expandafter\def\csname cv@pop.pl.Bs\endcsname{365}
\expandafter\def\csname cvn@pop.pl.Bs\endcsname{365}
\expandafter\def\csname cvd@pop.pl.Bs\endcsname{394}
\expandafter\def\csname cv@pop.pl.H\endcsname{394}
\expandafter\def\csname cv@pop.pl.disagree\endcsname{29}
\expandafter\def\csname cvn@pop.pl.disagree\endcsname{29}
\expandafter\def\csname cvd@pop.pl.disagree\endcsname{394}
\expandafter\def\csname cv@pop.pt-BR.B\endcsname{1{,}276}
\expandafter\def\csname cvn@pop.pt-BR.B\endcsname{1{,}276}
\expandafter\def\csname cvd@pop.pt-BR.B\endcsname{1{,}298}
\expandafter\def\csname cv@pop.pt-BR.B_users\endcsname{102}
\expandafter\def\csname cv@pop.pt-BR.Bs\endcsname{1{,}211}
\expandafter\def\csname cvn@pop.pt-BR.Bs\endcsname{1{,}211}
\expandafter\def\csname cvd@pop.pt-BR.Bs\endcsname{1{,}298}
\expandafter\def\csname cv@pop.pt-BR.H\endcsname{1{,}298}
\expandafter\def\csname cv@pop.pt-BR.disagree\endcsname{85}
\expandafter\def\csname cvn@pop.pt-BR.disagree\endcsname{85}
\expandafter\def\csname cvd@pop.pt-BR.disagree\endcsname{1{,}298}
\expandafter\def\csname cv@pop.ru.B\endcsname{1{,}449}
\expandafter\def\csname cvn@pop.ru.B\endcsname{1{,}449}
\expandafter\def\csname cvd@pop.ru.B\endcsname{1{,}500}
\expandafter\def\csname cv@pop.ru.B_users\endcsname{225}
\expandafter\def\csname cv@pop.ru.Bs\endcsname{1{,}334}
\expandafter\def\csname cvn@pop.ru.Bs\endcsname{1{,}334}
\expandafter\def\csname cvd@pop.ru.Bs\endcsname{1{,}500}
\expandafter\def\csname cv@pop.ru.H\endcsname{1{,}500}
\expandafter\def\csname cv@pop.ru.disagree\endcsname{158}
\expandafter\def\csname cvn@pop.ru.disagree\endcsname{158}
\expandafter\def\csname cvd@pop.ru.disagree\endcsname{1{,}500}
\expandafter\def\csname cv@pop.sv.B\endcsname{207}
\expandafter\def\csname cvn@pop.sv.B\endcsname{207}
\expandafter\def\csname cvd@pop.sv.B\endcsname{212}
\expandafter\def\csname cv@pop.sv.B_users\endcsname{17}
\expandafter\def\csname cv@pop.sv.Bs\endcsname{192}
\expandafter\def\csname cvn@pop.sv.Bs\endcsname{192}
\expandafter\def\csname cvd@pop.sv.Bs\endcsname{212}
\expandafter\def\csname cv@pop.sv.H\endcsname{212}
\expandafter\def\csname cv@pop.sv.disagree\endcsname{20}
\expandafter\def\csname cvn@pop.sv.disagree\endcsname{20}
\expandafter\def\csname cvd@pop.sv.disagree\endcsname{212}
\expandafter\def\csname cv@pop.th.B\endcsname{1{,}059}
\expandafter\def\csname cvn@pop.th.B\endcsname{1{,}059}
\expandafter\def\csname cvd@pop.th.B\endcsname{1{,}074}
\expandafter\def\csname cv@pop.th.B_users\endcsname{46}
\expandafter\def\csname cv@pop.th.Bs\endcsname{974}
\expandafter\def\csname cvn@pop.th.Bs\endcsname{974}
\expandafter\def\csname cvd@pop.th.Bs\endcsname{1{,}074}
\expandafter\def\csname cv@pop.th.H\endcsname{1{,}074}
\expandafter\def\csname cv@pop.th.disagree\endcsname{98}
\expandafter\def\csname cvn@pop.th.disagree\endcsname{98}
\expandafter\def\csname cvd@pop.th.disagree\endcsname{1{,}074}
\expandafter\def\csname cv@pop.total.B\endcsname{17{,}858}
\expandafter\def\csname cv@pop.total.B_incl\endcsname{17{,}858}
\expandafter\def\csname cv@pop.total.Bs\endcsname{16{,}822}
\expandafter\def\csname cv@pop.total.H\endcsname{18{,}196}
\expandafter\def\csname cv@pop.uk-UA.B\endcsname{461}
\expandafter\def\csname cvn@pop.uk-UA.B\endcsname{461}
\expandafter\def\csname cvd@pop.uk-UA.B\endcsname{465}
\expandafter\def\csname cv@pop.uk-UA.B_users\endcsname{51}
\expandafter\def\csname cv@pop.uk-UA.Bs\endcsname{442}
\expandafter\def\csname cvn@pop.uk-UA.Bs\endcsname{442}
\expandafter\def\csname cvd@pop.uk-UA.Bs\endcsname{465}
\expandafter\def\csname cv@pop.uk-UA.H\endcsname{465}
\expandafter\def\csname cv@pop.uk-UA.disagree\endcsname{23}
\expandafter\def\csname cvn@pop.uk-UA.disagree\endcsname{23}
\expandafter\def\csname cvd@pop.uk-UA.disagree\endcsname{465}
\expandafter\def\csname cv@pop.vi.B\endcsname{321}
\expandafter\def\csname cvn@pop.vi.B\endcsname{321}
\expandafter\def\csname cvd@pop.vi.B\endcsname{329}
\expandafter\def\csname cv@pop.vi.B_users\endcsname{20}
\expandafter\def\csname cv@pop.vi.Bs\endcsname{293}
\expandafter\def\csname cvn@pop.vi.Bs\endcsname{293}
\expandafter\def\csname cvd@pop.vi.Bs\endcsname{329}
\expandafter\def\csname cv@pop.vi.H\endcsname{329}
\expandafter\def\csname cv@pop.vi.disagree\endcsname{34}
\expandafter\def\csname cvn@pop.vi.disagree\endcsname{34}
\expandafter\def\csname cvd@pop.vi.disagree\endcsname{329}
\expandafter\def\csname cv@pop.zh.B\endcsname{1{,}274}
\expandafter\def\csname cvn@pop.zh.B\endcsname{1{,}274}
\expandafter\def\csname cvd@pop.zh.B\endcsname{1{,}306}
\expandafter\def\csname cv@pop.zh.B_users\endcsname{234}
\expandafter\def\csname cv@pop.zh.Bs\endcsname{1{,}133}
\expandafter\def\csname cvn@pop.zh.Bs\endcsname{1{,}133}
\expandafter\def\csname cvd@pop.zh.Bs\endcsname{1{,}306}
\expandafter\def\csname cv@pop.zh.H\endcsname{1{,}306}
\expandafter\def\csname cv@pop.zh.disagree\endcsname{164}
\expandafter\def\csname cvn@pop.zh.disagree\endcsname{164}
\expandafter\def\csname cvd@pop.zh.disagree\endcsname{1{,}306}
\expandafter\def\csname cv@qg0p6b.B.defer.ca\endcsname{3.0}
\expandafter\def\csname cvn@qg0p6b.B.defer.ca\endcsname{27}
\expandafter\def\csname cvd@qg0p6b.B.defer.ca\endcsname{905}
\expandafter\def\csname cvlo@qg0p6b.B.defer.ca\endcsname{1.6}
\expandafter\def\csname cvhi@qg0p6b.B.defer.ca\endcsname{4.4}
\expandafter\def\csname cv@qg0p6b.B.defer.cs\endcsname{5.9}
\expandafter\def\csname cvn@qg0p6b.B.defer.cs\endcsname{9}
\expandafter\def\csname cvd@qg0p6b.B.defer.cs\endcsname{153}
\expandafter\def\csname cvlo@qg0p6b.B.defer.cs\endcsname{1.8}
\expandafter\def\csname cvhi@qg0p6b.B.defer.cs\endcsname{11.4}
\expandafter\def\csname cv@qg0p6b.B.defer.d.ca\endcsname{0.05}
\expandafter\def\csname cvlo@qg0p6b.B.defer.d.ca\endcsname{$-$1.6}
\expandafter\def\csname cvhi@qg0p6b.B.defer.d.ca\endcsname{1.7}
\expandafter\def\csname cv@qg0p6b.B.defer.d.cs\endcsname{3.0}
\expandafter\def\csname cvlo@qg0p6b.B.defer.d.cs\endcsname{$-$1.2}
\expandafter\def\csname cvhi@qg0p6b.B.defer.d.cs\endcsname{8.6}
\expandafter\def\csname cv@qg0p6b.B.defer.d.da\endcsname{0.64}
\expandafter\def\csname cvlo@qg0p6b.B.defer.d.da\endcsname{$-$1.6}
\expandafter\def\csname cvhi@qg0p6b.B.defer.d.da\endcsname{4.2}
\expandafter\def\csname cv@qg0p6b.B.defer.d.de\endcsname{$-$0.16}
\expandafter\def\csname cvlo@qg0p6b.B.defer.d.de\endcsname{$-$1.4}
\expandafter\def\csname cvhi@qg0p6b.B.defer.d.de\endcsname{1.3}
\expandafter\def\csname cv@qg0p6b.B.defer.d.eo\endcsname{3.1}
\expandafter\def\csname cvlo@qg0p6b.B.defer.d.eo\endcsname{1.6}
\expandafter\def\csname cvhi@qg0p6b.B.defer.d.eo\endcsname{5.7}
\expandafter\def\csname cv@qg0p6b.B.defer.d.es\endcsname{$-$0.99}
\expandafter\def\csname cvlo@qg0p6b.B.defer.d.es\endcsname{$-$2.0}
\expandafter\def\csname cvhi@qg0p6b.B.defer.d.es\endcsname{0.06}
\expandafter\def\csname cv@qg0p6b.B.defer.d.eu\endcsname{1.4}
\expandafter\def\csname cvlo@qg0p6b.B.defer.d.eu\endcsname{$-$1.5}
\expandafter\def\csname cvhi@qg0p6b.B.defer.d.eu\endcsname{4.9}
\expandafter\def\csname cv@qg0p6b.B.defer.d.fi\endcsname{9.7}
\expandafter\def\csname cvlo@qg0p6b.B.defer.d.fi\endcsname{3.9}
\expandafter\def\csname cvhi@qg0p6b.B.defer.d.fi\endcsname{15.4}
\expandafter\def\csname cv@qg0p6b.B.defer.d.fr\endcsname{$-$0.41}
\expandafter\def\csname cvlo@qg0p6b.B.defer.d.fr\endcsname{$-$1.8}
\expandafter\def\csname cvhi@qg0p6b.B.defer.d.fr\endcsname{0.82}
\expandafter\def\csname cv@qg0p6b.B.defer.d.gl\endcsname{3.7}
\expandafter\def\csname cvlo@qg0p6b.B.defer.d.gl\endcsname{$-$0.03}
\expandafter\def\csname cvhi@qg0p6b.B.defer.d.gl\endcsname{6.2}
\expandafter\def\csname cv@qg0p6b.B.defer.d.hu\endcsname{6.2}
\expandafter\def\csname cvlo@qg0p6b.B.defer.d.hu\endcsname{2.8}
\expandafter\def\csname cvhi@qg0p6b.B.defer.d.hu\endcsname{8.1}
\expandafter\def\csname cv@qg0p6b.B.defer.d.it\endcsname{0.06}
\expandafter\def\csname cvlo@qg0p6b.B.defer.d.it\endcsname{$-$1.5}
\expandafter\def\csname cvhi@qg0p6b.B.defer.d.it\endcsname{1.8}
\expandafter\def\csname cv@qg0p6b.B.defer.d.ja\endcsname{1.5}
\expandafter\def\csname cvlo@qg0p6b.B.defer.d.ja\endcsname{$-$1.1}
\expandafter\def\csname cvhi@qg0p6b.B.defer.d.ja\endcsname{5.8}
\expandafter\def\csname cv@qg0p6b.B.defer.d.nl\endcsname{2.0}
\expandafter\def\csname cvlo@qg0p6b.B.defer.d.nl\endcsname{$-$0.23}
\expandafter\def\csname cvhi@qg0p6b.B.defer.d.nl\endcsname{4.6}
\expandafter\def\csname cv@qg0p6b.B.defer.d.pl\endcsname{3.6}
\expandafter\def\csname cvlo@qg0p6b.B.defer.d.pl\endcsname{0.44}
\expandafter\def\csname cvhi@qg0p6b.B.defer.d.pl\endcsname{6.5}
\expandafter\def\csname cv@qg0p6b.B.defer.d.pt-BR\endcsname{0.12}
\expandafter\def\csname cvlo@qg0p6b.B.defer.d.pt-BR\endcsname{$-$1.4}
\expandafter\def\csname cvhi@qg0p6b.B.defer.d.pt-BR\endcsname{2.0}
\expandafter\def\csname cv@qg0p6b.B.defer.d.ru\endcsname{2.8}
\expandafter\def\csname cvlo@qg0p6b.B.defer.d.ru\endcsname{0.92}
\expandafter\def\csname cvhi@qg0p6b.B.defer.d.ru\endcsname{4.9}
\expandafter\def\csname cv@qg0p6b.B.defer.d.sv\endcsname{4.3}
\expandafter\def\csname cvlo@qg0p6b.B.defer.d.sv\endcsname{1.5}
\expandafter\def\csname cvhi@qg0p6b.B.defer.d.sv\endcsname{8.5}
\expandafter\def\csname cv@qg0p6b.B.defer.d.th\endcsname{3.6}
\expandafter\def\csname cvlo@qg0p6b.B.defer.d.th\endcsname{0.71}
\expandafter\def\csname cvhi@qg0p6b.B.defer.d.th\endcsname{5.2}
\expandafter\def\csname cv@qg0p6b.B.defer.d.uk-UA\endcsname{$-$0.12}
\expandafter\def\csname cvlo@qg0p6b.B.defer.d.uk-UA\endcsname{$-$2.4}
\expandafter\def\csname cvhi@qg0p6b.B.defer.d.uk-UA\endcsname{1.4}
\expandafter\def\csname cv@qg0p6b.B.defer.d.vi\endcsname{3.3}
\expandafter\def\csname cvlo@qg0p6b.B.defer.d.vi\endcsname{1.4}
\expandafter\def\csname cvhi@qg0p6b.B.defer.d.vi\endcsname{11.3}
\expandafter\def\csname cv@qg0p6b.B.defer.d.zh\endcsname{0.68}
\expandafter\def\csname cvlo@qg0p6b.B.defer.d.zh\endcsname{$-$1.3}
\expandafter\def\csname cvhi@qg0p6b.B.defer.d.zh\endcsname{3.1}
\expandafter\def\csname cv@qg0p6b.B.defer.da\endcsname{3.6}
\expandafter\def\csname cvn@qg0p6b.B.defer.da\endcsname{6}
\expandafter\def\csname cvd@qg0p6b.B.defer.da\endcsname{168}
\expandafter\def\csname cvlo@qg0p6b.B.defer.da\endcsname{1.5}
\expandafter\def\csname cvhi@qg0p6b.B.defer.da\endcsname{7.1}
\expandafter\def\csname cv@qg0p6b.B.defer.de\endcsname{2.8}
\expandafter\def\csname cvn@qg0p6b.B.defer.de\endcsname{40}
\expandafter\def\csname cvd@qg0p6b.B.defer.de\endcsname{1{,}439}
\expandafter\def\csname cvlo@qg0p6b.B.defer.de\endcsname{1.8}
\expandafter\def\csname cvhi@qg0p6b.B.defer.de\endcsname{4.0}
\expandafter\def\csname cv@qg0p6b.B.defer.en\endcsname{2.9}
\expandafter\def\csname cvn@qg0p6b.B.defer.en\endcsname{86}
\expandafter\def\csname cvd@qg0p6b.B.defer.en\endcsname{2{,}930}
\expandafter\def\csname cvlo@qg0p6b.B.defer.en\endcsname{2.2}
\expandafter\def\csname cvhi@qg0p6b.B.defer.en\endcsname{3.7}
\expandafter\def\csname cv@qg0p6b.B.defer.eo\endcsname{6.1}
\expandafter\def\csname cvn@qg0p6b.B.defer.eo\endcsname{32}
\expandafter\def\csname cvd@qg0p6b.B.defer.eo\endcsname{528}
\expandafter\def\csname cvlo@qg0p6b.B.defer.eo\endcsname{4.8}
\expandafter\def\csname cvhi@qg0p6b.B.defer.eo\endcsname{8.5}
\expandafter\def\csname cv@qg0p6b.B.defer.es\endcsname{1.9}
\expandafter\def\csname cvn@qg0p6b.B.defer.es\endcsname{29}
\expandafter\def\csname cvd@qg0p6b.B.defer.es\endcsname{1{,}488}
\expandafter\def\csname cvlo@qg0p6b.B.defer.es\endcsname{1.3}
\expandafter\def\csname cvhi@qg0p6b.B.defer.es\endcsname{2.7}
\expandafter\def\csname cv@qg0p6b.B.defer.eu\endcsname{4.4}
\expandafter\def\csname cvn@qg0p6b.B.defer.eu\endcsname{19}
\expandafter\def\csname cvd@qg0p6b.B.defer.eu\endcsname{435}
\expandafter\def\csname cvlo@qg0p6b.B.defer.eu\endcsname{1.6}
\expandafter\def\csname cvhi@qg0p6b.B.defer.eu\endcsname{7.7}
\expandafter\def\csname cv@qg0p6b.B.defer.fi\endcsname{12.6}
\expandafter\def\csname cvn@qg0p6b.B.defer.fi\endcsname{43}
\expandafter\def\csname cvd@qg0p6b.B.defer.fi\endcsname{341}
\expandafter\def\csname cvlo@qg0p6b.B.defer.fi\endcsname{6.8}
\expandafter\def\csname cvhi@qg0p6b.B.defer.fi\endcsname{18.3}
\expandafter\def\csname cv@qg0p6b.B.defer.fr\endcsname{2.5}
\expandafter\def\csname cvn@qg0p6b.B.defer.fr\endcsname{30}
\expandafter\def\csname cvd@qg0p6b.B.defer.fr\endcsname{1{,}187}
\expandafter\def\csname cvlo@qg0p6b.B.defer.fr\endcsname{1.4}
\expandafter\def\csname cvhi@qg0p6b.B.defer.fr\endcsname{3.5}
\expandafter\def\csname cv@qg0p6b.B.defer.gl\endcsname{6.6}
\expandafter\def\csname cvn@qg0p6b.B.defer.gl\endcsname{10}
\expandafter\def\csname cvd@qg0p6b.B.defer.gl\endcsname{151}
\expandafter\def\csname cvlo@qg0p6b.B.defer.gl\endcsname{3.0}
\expandafter\def\csname cvhi@qg0p6b.B.defer.gl\endcsname{9.0}
\expandafter\def\csname cv@qg0p6b.B.defer.hu\endcsname{9.1}
\expandafter\def\csname cvn@qg0p6b.B.defer.hu\endcsname{22}
\expandafter\def\csname cvd@qg0p6b.B.defer.hu\endcsname{241}
\expandafter\def\csname cvlo@qg0p6b.B.defer.hu\endcsname{5.8}
\expandafter\def\csname cvhi@qg0p6b.B.defer.hu\endcsname{10.9}
\expandafter\def\csname cv@qg0p6b.B.defer.it\endcsname{3.0}
\expandafter\def\csname cvn@qg0p6b.B.defer.it\endcsname{17}
\expandafter\def\csname cvd@qg0p6b.B.defer.it\endcsname{567}
\expandafter\def\csname cvlo@qg0p6b.B.defer.it\endcsname{1.6}
\expandafter\def\csname cvhi@qg0p6b.B.defer.it\endcsname{4.5}
\expandafter\def\csname cv@qg0p6b.B.defer.ja\endcsname{4.4}
\expandafter\def\csname cvn@qg0p6b.B.defer.ja\endcsname{18}
\expandafter\def\csname cvd@qg0p6b.B.defer.ja\endcsname{407}
\expandafter\def\csname cvlo@qg0p6b.B.defer.ja\endcsname{2.0}
\expandafter\def\csname cvhi@qg0p6b.B.defer.ja\endcsname{8.6}
\expandafter\def\csname cv@qg0p6b.B.defer.macro\endcsname{5.1}
\expandafter\def\csname cv@qg0p6b.B.defer.n_equiv\endcsname{6}
\expandafter\def\csname cv@qg0p6b.B.defer.n_sig_higher\endcsname{2}
\expandafter\def\csname cv@qg0p6b.B.defer.n_sig_lower\endcsname{0}
\expandafter\def\csname cv@qg0p6b.B.defer.nl\endcsname{4.9}
\expandafter\def\csname cvn@qg0p6b.B.defer.nl\endcsname{24}
\expandafter\def\csname cvd@qg0p6b.B.defer.nl\endcsname{487}
\expandafter\def\csname cvlo@qg0p6b.B.defer.nl\endcsname{2.9}
\expandafter\def\csname cvhi@qg0p6b.B.defer.nl\endcsname{7.5}
\expandafter\def\csname cv@qg0p6b.B.defer.pl\endcsname{6.5}
\expandafter\def\csname cvn@qg0p6b.B.defer.pl\endcsname{25}
\expandafter\def\csname cvd@qg0p6b.B.defer.pl\endcsname{384}
\expandafter\def\csname cvlo@qg0p6b.B.defer.pl\endcsname{3.5}
\expandafter\def\csname cvhi@qg0p6b.B.defer.pl\endcsname{9.3}
\expandafter\def\csname cv@qg0p6b.B.defer.pooled\endcsname{2.2}
\expandafter\def\csname cvlo@qg0p6b.B.defer.pooled\endcsname{1.2}
\expandafter\def\csname cvhi@qg0p6b.B.defer.pooled\endcsname{3.2}
\expandafter\def\csname cv@qg0p6b.B.defer.pooled90\endcsname{2.2}
\expandafter\def\csname cvlo@qg0p6b.B.defer.pooled90\endcsname{1.4}
\expandafter\def\csname cvhi@qg0p6b.B.defer.pooled90\endcsname{3.0}
\expandafter\def\csname cv@qg0p6b.B.defer.pt-BR\endcsname{3.1}
\expandafter\def\csname cvn@qg0p6b.B.defer.pt-BR\endcsname{39}
\expandafter\def\csname cvd@qg0p6b.B.defer.pt-BR\endcsname{1{,}276}
\expandafter\def\csname cvlo@qg0p6b.B.defer.pt-BR\endcsname{1.7}
\expandafter\def\csname cvhi@qg0p6b.B.defer.pt-BR\endcsname{4.8}
\expandafter\def\csname cv@qg0p6b.B.defer.ru\endcsname{5.7}
\expandafter\def\csname cvn@qg0p6b.B.defer.ru\endcsname{83}
\expandafter\def\csname cvd@qg0p6b.B.defer.ru\endcsname{1{,}449}
\expandafter\def\csname cvlo@qg0p6b.B.defer.ru\endcsname{4.0}
\expandafter\def\csname cvhi@qg0p6b.B.defer.ru\endcsname{7.7}
\expandafter\def\csname cv@qg0p6b.B.defer.sv\endcsname{7.2}
\expandafter\def\csname cvn@qg0p6b.B.defer.sv\endcsname{15}
\expandafter\def\csname cvd@qg0p6b.B.defer.sv\endcsname{207}
\expandafter\def\csname cvlo@qg0p6b.B.defer.sv\endcsname{4.5}
\expandafter\def\csname cvhi@qg0p6b.B.defer.sv\endcsname{11.3}
\expandafter\def\csname cv@qg0p6b.B.defer.th\endcsname{6.5}
\expandafter\def\csname cvn@qg0p6b.B.defer.th\endcsname{69}
\expandafter\def\csname cvd@qg0p6b.B.defer.th\endcsname{1{,}059}
\expandafter\def\csname cvlo@qg0p6b.B.defer.th\endcsname{3.8}
\expandafter\def\csname cvhi@qg0p6b.B.defer.th\endcsname{7.9}
\expandafter\def\csname cv@qg0p6b.B.defer.total\endcsname{4.0}
\expandafter\def\csname cvn@qg0p6b.B.defer.total\endcsname{722}
\expandafter\def\csname cvd@qg0p6b.B.defer.total\endcsname{17{,}858}
\expandafter\def\csname cv@qg0p6b.B.defer.uk-UA\endcsname{2.8}
\expandafter\def\csname cvn@qg0p6b.B.defer.uk-UA\endcsname{13}
\expandafter\def\csname cvd@qg0p6b.B.defer.uk-UA\endcsname{461}
\expandafter\def\csname cvlo@qg0p6b.B.defer.uk-UA\endcsname{0.66}
\expandafter\def\csname cvhi@qg0p6b.B.defer.uk-UA\endcsname{4.1}
\expandafter\def\csname cv@qg0p6b.B.defer.vi\endcsname{6.2}
\expandafter\def\csname cvn@qg0p6b.B.defer.vi\endcsname{20}
\expandafter\def\csname cvd@qg0p6b.B.defer.vi\endcsname{321}
\expandafter\def\csname cvlo@qg0p6b.B.defer.vi\endcsname{4.6}
\expandafter\def\csname cvhi@qg0p6b.B.defer.vi\endcsname{14.3}
\expandafter\def\csname cv@qg0p6b.B.defer.zh\endcsname{3.6}
\expandafter\def\csname cvn@qg0p6b.B.defer.zh\endcsname{46}
\expandafter\def\csname cvd@qg0p6b.B.defer.zh\endcsname{1{,}274}
\expandafter\def\csname cvlo@qg0p6b.B.defer.zh\endcsname{1.8}
\expandafter\def\csname cvhi@qg0p6b.B.defer.zh\endcsname{5.9}
\expandafter\def\csname cv@qg0p6b.B.loose.ca\endcsname{0.88}
\expandafter\def\csname cvn@qg0p6b.B.loose.ca\endcsname{8}
\expandafter\def\csname cvd@qg0p6b.B.loose.ca\endcsname{905}
\expandafter\def\csname cvlo@qg0p6b.B.loose.ca\endcsname{0.36}
\expandafter\def\csname cvhi@qg0p6b.B.loose.ca\endcsname{1.5}
\expandafter\def\csname cv@qg0p6b.B.loose.cs\endcsname{1.3}
\expandafter\def\csname cvn@qg0p6b.B.loose.cs\endcsname{2}
\expandafter\def\csname cvd@qg0p6b.B.loose.cs\endcsname{153}
\expandafter\def\csname cvlo@qg0p6b.B.loose.cs\endcsname{0.0}
\expandafter\def\csname cvhi@qg0p6b.B.loose.cs\endcsname{3.0}
\expandafter\def\csname cv@qg0p6b.B.loose.d.ca\endcsname{0.44}
\expandafter\def\csname cvlo@qg0p6b.B.loose.d.ca\endcsname{$-$0.14}
\expandafter\def\csname cvhi@qg0p6b.B.loose.d.ca\endcsname{1.1}
\expandafter\def\csname cv@qg0p6b.B.loose.d.cs\endcsname{0.86}
\expandafter\def\csname cvlo@qg0p6b.B.loose.d.cs\endcsname{$-$0.65}
\expandafter\def\csname cvhi@qg0p6b.B.loose.d.cs\endcsname{2.6}
\expandafter\def\csname cv@qg0p6b.B.loose.d.da\endcsname{0.15}
\expandafter\def\csname cvlo@qg0p6b.B.loose.d.da\endcsname{$-$0.64}
\expandafter\def\csname cvhi@qg0p6b.B.loose.d.da\endcsname{2.0}
\expandafter\def\csname cv@qg0p6b.B.loose.d.de\endcsname{0.6}
\expandafter\def\csname cvlo@qg0p6b.B.loose.d.de\endcsname{$-$0.04}
\expandafter\def\csname cvhi@qg0p6b.B.loose.d.de\endcsname{1.4}
\expandafter\def\csname cv@qg0p6b.B.loose.d.eo\endcsname{0.69}
\expandafter\def\csname cvlo@qg0p6b.B.loose.d.eo\endcsname{$-$0.55}
\expandafter\def\csname cvhi@qg0p6b.B.loose.d.eo\endcsname{3.0}
\expandafter\def\csname cv@qg0p6b.B.loose.d.es\endcsname{0.3}
\expandafter\def\csname cvlo@qg0p6b.B.loose.d.es\endcsname{$-$0.21}
\expandafter\def\csname cvhi@qg0p6b.B.loose.d.es\endcsname{0.85}
\expandafter\def\csname cv@qg0p6b.B.loose.d.eu\endcsname{$-$0.21}
\expandafter\def\csname cvlo@qg0p6b.B.loose.d.eu\endcsname{$-$0.66}
\expandafter\def\csname cvhi@qg0p6b.B.loose.d.eu\endcsname{0.58}
\expandafter\def\csname cv@qg0p6b.B.loose.d.fi\endcsname{7.8}
\expandafter\def\csname cvlo@qg0p6b.B.loose.d.fi\endcsname{1.7}
\expandafter\def\csname cvhi@qg0p6b.B.loose.d.fi\endcsname{14.5}
\expandafter\def\csname cv@qg0p6b.B.loose.d.fr\endcsname{$-$0.19}
\expandafter\def\csname cvlo@qg0p6b.B.loose.d.fr\endcsname{$-$0.56}
\expandafter\def\csname cvhi@qg0p6b.B.loose.d.fr\endcsname{0.3}
\expandafter\def\csname cv@qg0p6b.B.loose.d.gl\endcsname{1.5}
\expandafter\def\csname cvlo@qg0p6b.B.loose.d.gl\endcsname{$-$0.38}
\expandafter\def\csname cvhi@qg0p6b.B.loose.d.gl\endcsname{4.1}
\expandafter\def\csname cv@qg0p6b.B.loose.d.hu\endcsname{2.9}
\expandafter\def\csname cvlo@qg0p6b.B.loose.d.hu\endcsname{0.6}
\expandafter\def\csname cvhi@qg0p6b.B.loose.d.hu\endcsname{4.5}
\expandafter\def\csname cv@qg0p6b.B.loose.d.it\endcsname{$-$0.27}
\expandafter\def\csname cvlo@qg0p6b.B.loose.d.it\endcsname{$-$0.66}
\expandafter\def\csname cvhi@qg0p6b.B.loose.d.it\endcsname{0.15}
\expandafter\def\csname cv@qg0p6b.B.loose.d.ja\endcsname{0.54}
\expandafter\def\csname cvlo@qg0p6b.B.loose.d.ja\endcsname{$-$0.31}
\expandafter\def\csname cvhi@qg0p6b.B.loose.d.ja\endcsname{2.0}
\expandafter\def\csname cv@qg0p6b.B.loose.d.nl\endcsname{1.2}
\expandafter\def\csname cvlo@qg0p6b.B.loose.d.nl\endcsname{$-$0.42}
\expandafter\def\csname cvhi@qg0p6b.B.loose.d.nl\endcsname{2.9}
\expandafter\def\csname cv@qg0p6b.B.loose.d.pl\endcsname{0.86}
\expandafter\def\csname cvlo@qg0p6b.B.loose.d.pl\endcsname{$-$0.27}
\expandafter\def\csname cvhi@qg0p6b.B.loose.d.pl\endcsname{2.7}
\expandafter\def\csname cv@qg0p6b.B.loose.d.pt-BR\endcsname{0.81}
\expandafter\def\csname cvlo@qg0p6b.B.loose.d.pt-BR\endcsname{$-$0.1}
\expandafter\def\csname cvhi@qg0p6b.B.loose.d.pt-BR\endcsname{1.7}
\expandafter\def\csname cv@qg0p6b.B.loose.d.ru\endcsname{0.18}
\expandafter\def\csname cvlo@qg0p6b.B.loose.d.ru\endcsname{$-$0.28}
\expandafter\def\csname cvhi@qg0p6b.B.loose.d.ru\endcsname{0.63}
\expandafter\def\csname cv@qg0p6b.B.loose.d.sv\endcsname{0.52}
\expandafter\def\csname cvlo@qg0p6b.B.loose.d.sv\endcsname{$-$0.54}
\expandafter\def\csname cvhi@qg0p6b.B.loose.d.sv\endcsname{1.9}
\expandafter\def\csname cv@qg0p6b.B.loose.d.th\endcsname{0.31}
\expandafter\def\csname cvlo@qg0p6b.B.loose.d.th\endcsname{$-$0.31}
\expandafter\def\csname cvhi@qg0p6b.B.loose.d.th\endcsname{1.4}
\expandafter\def\csname cv@qg0p6b.B.loose.d.uk-UA\endcsname{1.1}
\expandafter\def\csname cvlo@qg0p6b.B.loose.d.uk-UA\endcsname{$-$0.15}
\expandafter\def\csname cvhi@qg0p6b.B.loose.d.uk-UA\endcsname{2.2}
\expandafter\def\csname cv@qg0p6b.B.loose.d.vi\endcsname{2.0}
\expandafter\def\csname cvlo@qg0p6b.B.loose.d.vi\endcsname{$-$0.54}
\expandafter\def\csname cvhi@qg0p6b.B.loose.d.vi\endcsname{2.8}
\expandafter\def\csname cv@qg0p6b.B.loose.d.zh\endcsname{0.03}
\expandafter\def\csname cvlo@qg0p6b.B.loose.d.zh\endcsname{$-$0.53}
\expandafter\def\csname cvhi@qg0p6b.B.loose.d.zh\endcsname{0.66}
\expandafter\def\csname cv@qg0p6b.B.loose.da\endcsname{0.60}
\expandafter\def\csname cvn@qg0p6b.B.loose.da\endcsname{1}
\expandafter\def\csname cvd@qg0p6b.B.loose.da\endcsname{168}
\expandafter\def\csname cvlo@qg0p6b.B.loose.da\endcsname{0.0}
\expandafter\def\csname cvhi@qg0p6b.B.loose.da\endcsname{2.4}
\expandafter\def\csname cv@qg0p6b.B.loose.de\endcsname{1.0}
\expandafter\def\csname cvn@qg0p6b.B.loose.de\endcsname{15}
\expandafter\def\csname cvd@qg0p6b.B.loose.de\endcsname{1{,}439}
\expandafter\def\csname cvlo@qg0p6b.B.loose.de\endcsname{0.47}
\expandafter\def\csname cvhi@qg0p6b.B.loose.de\endcsname{1.8}
\expandafter\def\csname cv@qg0p6b.B.loose.en\endcsname{0.44}
\expandafter\def\csname cvn@qg0p6b.B.loose.en\endcsname{13}
\expandafter\def\csname cvd@qg0p6b.B.loose.en\endcsname{2{,}930}
\expandafter\def\csname cvlo@qg0p6b.B.loose.en\endcsname{0.21}
\expandafter\def\csname cvhi@qg0p6b.B.loose.en\endcsname{0.72}
\expandafter\def\csname cv@qg0p6b.B.loose.eo\endcsname{1.1}
\expandafter\def\csname cvn@qg0p6b.B.loose.eo\endcsname{6}
\expandafter\def\csname cvd@qg0p6b.B.loose.eo\endcsname{528}
\expandafter\def\csname cvlo@qg0p6b.B.loose.eo\endcsname{0.0}
\expandafter\def\csname cvhi@qg0p6b.B.loose.eo\endcsname{3.5}
\expandafter\def\csname cv@qg0p6b.B.loose.es\endcsname{0.74}
\expandafter\def\csname cvn@qg0p6b.B.loose.es\endcsname{11}
\expandafter\def\csname cvd@qg0p6b.B.loose.es\endcsname{1{,}488}
\expandafter\def\csname cvlo@qg0p6b.B.loose.es\endcsname{0.31}
\expandafter\def\csname cvhi@qg0p6b.B.loose.es\endcsname{1.2}
\expandafter\def\csname cv@qg0p6b.B.loose.eu\endcsname{0.23}
\expandafter\def\csname cvn@qg0p6b.B.loose.eu\endcsname{1}
\expandafter\def\csname cvd@qg0p6b.B.loose.eu\endcsname{435}
\expandafter\def\csname cvlo@qg0p6b.B.loose.eu\endcsname{0.0}
\expandafter\def\csname cvhi@qg0p6b.B.loose.eu\endcsname{1.0}
\expandafter\def\csname cv@qg0p6b.B.loose.fi\endcsname{8.2}
\expandafter\def\csname cvn@qg0p6b.B.loose.fi\endcsname{28}
\expandafter\def\csname cvd@qg0p6b.B.loose.fi\endcsname{341}
\expandafter\def\csname cvlo@qg0p6b.B.loose.fi\endcsname{2.2}
\expandafter\def\csname cvhi@qg0p6b.B.loose.fi\endcsname{14.9}
\expandafter\def\csname cv@qg0p6b.B.loose.fr\endcsname{0.25}
\expandafter\def\csname cvn@qg0p6b.B.loose.fr\endcsname{3}
\expandafter\def\csname cvd@qg0p6b.B.loose.fr\endcsname{1{,}187}
\expandafter\def\csname cvlo@qg0p6b.B.loose.fr\endcsname{0.0}
\expandafter\def\csname cvhi@qg0p6b.B.loose.fr\endcsname{0.7}
\expandafter\def\csname cv@qg0p6b.B.loose.gl\endcsname{2.0}
\expandafter\def\csname cvn@qg0p6b.B.loose.gl\endcsname{3}
\expandafter\def\csname cvd@qg0p6b.B.loose.gl\endcsname{151}
\expandafter\def\csname cvlo@qg0p6b.B.loose.gl\endcsname{0.0}
\expandafter\def\csname cvhi@qg0p6b.B.loose.gl\endcsname{4.5}
\expandafter\def\csname cv@qg0p6b.B.loose.hu\endcsname{3.3}
\expandafter\def\csname cvn@qg0p6b.B.loose.hu\endcsname{8}
\expandafter\def\csname cvd@qg0p6b.B.loose.hu\endcsname{241}
\expandafter\def\csname cvlo@qg0p6b.B.loose.hu\endcsname{1.1}
\expandafter\def\csname cvhi@qg0p6b.B.loose.hu\endcsname{4.9}
\expandafter\def\csname cv@qg0p6b.B.loose.it\endcsname{0.18}
\expandafter\def\csname cvn@qg0p6b.B.loose.it\endcsname{1}
\expandafter\def\csname cvd@qg0p6b.B.loose.it\endcsname{567}
\expandafter\def\csname cvlo@qg0p6b.B.loose.it\endcsname{0.0}
\expandafter\def\csname cvhi@qg0p6b.B.loose.it\endcsname{0.52}
\expandafter\def\csname cv@qg0p6b.B.loose.ja\endcsname{0.98}
\expandafter\def\csname cvn@qg0p6b.B.loose.ja\endcsname{4}
\expandafter\def\csname cvd@qg0p6b.B.loose.ja\endcsname{407}
\expandafter\def\csname cvlo@qg0p6b.B.loose.ja\endcsname{0.19}
\expandafter\def\csname cvhi@qg0p6b.B.loose.ja\endcsname{2.4}
\expandafter\def\csname cv@qg0p6b.B.loose.macro\endcsname{1.4}
\expandafter\def\csname cv@qg0p6b.B.loose.n_equiv\endcsname{14}
\expandafter\def\csname cv@qg0p6b.B.loose.n_sig_higher\endcsname{1}
\expandafter\def\csname cv@qg0p6b.B.loose.n_sig_lower\endcsname{0}
\expandafter\def\csname cv@qg0p6b.B.loose.nl\endcsname{1.6}
\expandafter\def\csname cvn@qg0p6b.B.loose.nl\endcsname{8}
\expandafter\def\csname cvd@qg0p6b.B.loose.nl\endcsname{487}
\expandafter\def\csname cvlo@qg0p6b.B.loose.nl\endcsname{0.0}
\expandafter\def\csname cvhi@qg0p6b.B.loose.nl\endcsname{3.3}
\expandafter\def\csname cv@qg0p6b.B.loose.pl\endcsname{1.3}
\expandafter\def\csname cvn@qg0p6b.B.loose.pl\endcsname{5}
\expandafter\def\csname cvd@qg0p6b.B.loose.pl\endcsname{384}
\expandafter\def\csname cvlo@qg0p6b.B.loose.pl\endcsname{0.24}
\expandafter\def\csname cvhi@qg0p6b.B.loose.pl\endcsname{3.2}
\expandafter\def\csname cv@qg0p6b.B.loose.pooled\endcsname{1.0}
\expandafter\def\csname cvlo@qg0p6b.B.loose.pooled\endcsname{0.52}
\expandafter\def\csname cvhi@qg0p6b.B.loose.pooled\endcsname{1.5}
\expandafter\def\csname cv@qg0p6b.B.loose.pooled90\endcsname{1.0}
\expandafter\def\csname cvlo@qg0p6b.B.loose.pooled90\endcsname{0.59}
\expandafter\def\csname cvhi@qg0p6b.B.loose.pooled90\endcsname{1.4}
\expandafter\def\csname cv@qg0p6b.B.loose.pt-BR\endcsname{1.3}
\expandafter\def\csname cvn@qg0p6b.B.loose.pt-BR\endcsname{16}
\expandafter\def\csname cvd@qg0p6b.B.loose.pt-BR\endcsname{1{,}276}
\expandafter\def\csname cvlo@qg0p6b.B.loose.pt-BR\endcsname{0.4}
\expandafter\def\csname cvhi@qg0p6b.B.loose.pt-BR\endcsname{2.1}
\expandafter\def\csname cv@qg0p6b.B.loose.ru\endcsname{0.62}
\expandafter\def\csname cvn@qg0p6b.B.loose.ru\endcsname{9}
\expandafter\def\csname cvd@qg0p6b.B.loose.ru\endcsname{1{,}449}
\expandafter\def\csname cvlo@qg0p6b.B.loose.ru\endcsname{0.26}
\expandafter\def\csname cvhi@qg0p6b.B.loose.ru\endcsname{1.0}
\expandafter\def\csname cv@qg0p6b.B.loose.sv\endcsname{0.97}
\expandafter\def\csname cvn@qg0p6b.B.loose.sv\endcsname{2}
\expandafter\def\csname cvd@qg0p6b.B.loose.sv\endcsname{207}
\expandafter\def\csname cvlo@qg0p6b.B.loose.sv\endcsname{0.0}
\expandafter\def\csname cvhi@qg0p6b.B.loose.sv\endcsname{2.3}
\expandafter\def\csname cv@qg0p6b.B.loose.th\endcsname{0.76}
\expandafter\def\csname cvn@qg0p6b.B.loose.th\endcsname{8}
\expandafter\def\csname cvd@qg0p6b.B.loose.th\endcsname{1{,}059}
\expandafter\def\csname cvlo@qg0p6b.B.loose.th\endcsname{0.23}
\expandafter\def\csname cvhi@qg0p6b.B.loose.th\endcsname{1.8}
\expandafter\def\csname cv@qg0p6b.B.loose.total\endcsname{0.97}
\expandafter\def\csname cvn@qg0p6b.B.loose.total\endcsname{173}
\expandafter\def\csname cvd@qg0p6b.B.loose.total\endcsname{17{,}858}
\expandafter\def\csname cv@qg0p6b.B.loose.uk-UA\endcsname{1.5}
\expandafter\def\csname cvn@qg0p6b.B.loose.uk-UA\endcsname{7}
\expandafter\def\csname cvd@qg0p6b.B.loose.uk-UA\endcsname{461}
\expandafter\def\csname cvlo@qg0p6b.B.loose.uk-UA\endcsname{0.33}
\expandafter\def\csname cvhi@qg0p6b.B.loose.uk-UA\endcsname{2.6}
\expandafter\def\csname cv@qg0p6b.B.loose.vi\endcsname{2.5}
\expandafter\def\csname cvn@qg0p6b.B.loose.vi\endcsname{8}
\expandafter\def\csname cvd@qg0p6b.B.loose.vi\endcsname{321}
\expandafter\def\csname cvlo@qg0p6b.B.loose.vi\endcsname{0.0}
\expandafter\def\csname cvhi@qg0p6b.B.loose.vi\endcsname{3.2}
\expandafter\def\csname cv@qg0p6b.B.loose.zh\endcsname{0.47}
\expandafter\def\csname cvn@qg0p6b.B.loose.zh\endcsname{6}
\expandafter\def\csname cvd@qg0p6b.B.loose.zh\endcsname{1{,}274}
\expandafter\def\csname cvlo@qg0p6b.B.loose.zh\endcsname{0.0}
\expandafter\def\csname cvhi@qg0p6b.B.loose.zh\endcsname{1.1}
\expandafter\def\csname cv@qg0p6b.B.loose_failopen.ca\endcsname{0.88}
\expandafter\def\csname cvn@qg0p6b.B.loose_failopen.ca\endcsname{8}
\expandafter\def\csname cvd@qg0p6b.B.loose_failopen.ca\endcsname{905}
\expandafter\def\csname cvlo@qg0p6b.B.loose_failopen.ca\endcsname{0.36}
\expandafter\def\csname cvhi@qg0p6b.B.loose_failopen.ca\endcsname{1.5}
\expandafter\def\csname cv@qg0p6b.B.loose_failopen.cs\endcsname{1.3}
\expandafter\def\csname cvn@qg0p6b.B.loose_failopen.cs\endcsname{2}
\expandafter\def\csname cvd@qg0p6b.B.loose_failopen.cs\endcsname{153}
\expandafter\def\csname cvlo@qg0p6b.B.loose_failopen.cs\endcsname{0.0}
\expandafter\def\csname cvhi@qg0p6b.B.loose_failopen.cs\endcsname{3.0}
\expandafter\def\csname cv@qg0p6b.B.loose_failopen.d.ca\endcsname{0.44}
\expandafter\def\csname cvlo@qg0p6b.B.loose_failopen.d.ca\endcsname{$-$0.14}
\expandafter\def\csname cvhi@qg0p6b.B.loose_failopen.d.ca\endcsname{1.1}
\expandafter\def\csname cv@qg0p6b.B.loose_failopen.d.cs\endcsname{0.86}
\expandafter\def\csname cvlo@qg0p6b.B.loose_failopen.d.cs\endcsname{$-$0.65}
\expandafter\def\csname cvhi@qg0p6b.B.loose_failopen.d.cs\endcsname{2.6}
\expandafter\def\csname cv@qg0p6b.B.loose_failopen.d.da\endcsname{0.15}
\expandafter\def\csname cvlo@qg0p6b.B.loose_failopen.d.da\endcsname{$-$0.64}
\expandafter\def\csname cvhi@qg0p6b.B.loose_failopen.d.da\endcsname{2.0}
\expandafter\def\csname cv@qg0p6b.B.loose_failopen.d.de\endcsname{0.6}
\expandafter\def\csname cvlo@qg0p6b.B.loose_failopen.d.de\endcsname{$-$0.04}
\expandafter\def\csname cvhi@qg0p6b.B.loose_failopen.d.de\endcsname{1.4}
\expandafter\def\csname cv@qg0p6b.B.loose_failopen.d.eo\endcsname{0.69}
\expandafter\def\csname cvlo@qg0p6b.B.loose_failopen.d.eo\endcsname{$-$0.55}
\expandafter\def\csname cvhi@qg0p6b.B.loose_failopen.d.eo\endcsname{3.0}
\expandafter\def\csname cv@qg0p6b.B.loose_failopen.d.es\endcsname{0.3}
\expandafter\def\csname cvlo@qg0p6b.B.loose_failopen.d.es\endcsname{$-$0.21}
\expandafter\def\csname cvhi@qg0p6b.B.loose_failopen.d.es\endcsname{0.85}
\expandafter\def\csname cv@qg0p6b.B.loose_failopen.d.eu\endcsname{$-$0.21}
\expandafter\def\csname cvlo@qg0p6b.B.loose_failopen.d.eu\endcsname{$-$0.66}
\expandafter\def\csname cvhi@qg0p6b.B.loose_failopen.d.eu\endcsname{0.58}
\expandafter\def\csname cv@qg0p6b.B.loose_failopen.d.fi\endcsname{7.8}
\expandafter\def\csname cvlo@qg0p6b.B.loose_failopen.d.fi\endcsname{1.7}
\expandafter\def\csname cvhi@qg0p6b.B.loose_failopen.d.fi\endcsname{14.5}
\expandafter\def\csname cv@qg0p6b.B.loose_failopen.d.fr\endcsname{$-$0.19}
\expandafter\def\csname cvlo@qg0p6b.B.loose_failopen.d.fr\endcsname{$-$0.56}
\expandafter\def\csname cvhi@qg0p6b.B.loose_failopen.d.fr\endcsname{0.3}
\expandafter\def\csname cv@qg0p6b.B.loose_failopen.d.gl\endcsname{1.5}
\expandafter\def\csname cvlo@qg0p6b.B.loose_failopen.d.gl\endcsname{$-$0.38}
\expandafter\def\csname cvhi@qg0p6b.B.loose_failopen.d.gl\endcsname{4.1}
\expandafter\def\csname cv@qg0p6b.B.loose_failopen.d.hu\endcsname{2.9}
\expandafter\def\csname cvlo@qg0p6b.B.loose_failopen.d.hu\endcsname{0.6}
\expandafter\def\csname cvhi@qg0p6b.B.loose_failopen.d.hu\endcsname{4.5}
\expandafter\def\csname cv@qg0p6b.B.loose_failopen.d.it\endcsname{$-$0.27}
\expandafter\def\csname cvlo@qg0p6b.B.loose_failopen.d.it\endcsname{$-$0.66}
\expandafter\def\csname cvhi@qg0p6b.B.loose_failopen.d.it\endcsname{0.15}
\expandafter\def\csname cv@qg0p6b.B.loose_failopen.d.ja\endcsname{0.54}
\expandafter\def\csname cvlo@qg0p6b.B.loose_failopen.d.ja\endcsname{$-$0.31}
\expandafter\def\csname cvhi@qg0p6b.B.loose_failopen.d.ja\endcsname{2.0}
\expandafter\def\csname cv@qg0p6b.B.loose_failopen.d.nl\endcsname{1.2}
\expandafter\def\csname cvlo@qg0p6b.B.loose_failopen.d.nl\endcsname{$-$0.42}
\expandafter\def\csname cvhi@qg0p6b.B.loose_failopen.d.nl\endcsname{2.9}
\expandafter\def\csname cv@qg0p6b.B.loose_failopen.d.pl\endcsname{0.86}
\expandafter\def\csname cvlo@qg0p6b.B.loose_failopen.d.pl\endcsname{$-$0.27}
\expandafter\def\csname cvhi@qg0p6b.B.loose_failopen.d.pl\endcsname{2.7}
\expandafter\def\csname cv@qg0p6b.B.loose_failopen.d.pt-BR\endcsname{0.81}
\expandafter\def\csname cvlo@qg0p6b.B.loose_failopen.d.pt-BR\endcsname{$-$0.1}
\expandafter\def\csname cvhi@qg0p6b.B.loose_failopen.d.pt-BR\endcsname{1.7}
\expandafter\def\csname cv@qg0p6b.B.loose_failopen.d.ru\endcsname{0.18}
\expandafter\def\csname cvlo@qg0p6b.B.loose_failopen.d.ru\endcsname{$-$0.28}
\expandafter\def\csname cvhi@qg0p6b.B.loose_failopen.d.ru\endcsname{0.63}
\expandafter\def\csname cv@qg0p6b.B.loose_failopen.d.sv\endcsname{0.52}
\expandafter\def\csname cvlo@qg0p6b.B.loose_failopen.d.sv\endcsname{$-$0.54}
\expandafter\def\csname cvhi@qg0p6b.B.loose_failopen.d.sv\endcsname{1.9}
\expandafter\def\csname cv@qg0p6b.B.loose_failopen.d.th\endcsname{0.31}
\expandafter\def\csname cvlo@qg0p6b.B.loose_failopen.d.th\endcsname{$-$0.31}
\expandafter\def\csname cvhi@qg0p6b.B.loose_failopen.d.th\endcsname{1.4}
\expandafter\def\csname cv@qg0p6b.B.loose_failopen.d.uk-UA\endcsname{1.1}
\expandafter\def\csname cvlo@qg0p6b.B.loose_failopen.d.uk-UA\endcsname{$-$0.15}
\expandafter\def\csname cvhi@qg0p6b.B.loose_failopen.d.uk-UA\endcsname{2.2}
\expandafter\def\csname cv@qg0p6b.B.loose_failopen.d.vi\endcsname{2.0}
\expandafter\def\csname cvlo@qg0p6b.B.loose_failopen.d.vi\endcsname{$-$0.54}
\expandafter\def\csname cvhi@qg0p6b.B.loose_failopen.d.vi\endcsname{2.8}
\expandafter\def\csname cv@qg0p6b.B.loose_failopen.d.zh\endcsname{0.03}
\expandafter\def\csname cvlo@qg0p6b.B.loose_failopen.d.zh\endcsname{$-$0.53}
\expandafter\def\csname cvhi@qg0p6b.B.loose_failopen.d.zh\endcsname{0.66}
\expandafter\def\csname cv@qg0p6b.B.loose_failopen.da\endcsname{0.60}
\expandafter\def\csname cvn@qg0p6b.B.loose_failopen.da\endcsname{1}
\expandafter\def\csname cvd@qg0p6b.B.loose_failopen.da\endcsname{168}
\expandafter\def\csname cvlo@qg0p6b.B.loose_failopen.da\endcsname{0.0}
\expandafter\def\csname cvhi@qg0p6b.B.loose_failopen.da\endcsname{2.4}
\expandafter\def\csname cv@qg0p6b.B.loose_failopen.de\endcsname{1.0}
\expandafter\def\csname cvn@qg0p6b.B.loose_failopen.de\endcsname{15}
\expandafter\def\csname cvd@qg0p6b.B.loose_failopen.de\endcsname{1{,}439}
\expandafter\def\csname cvlo@qg0p6b.B.loose_failopen.de\endcsname{0.47}
\expandafter\def\csname cvhi@qg0p6b.B.loose_failopen.de\endcsname{1.8}
\expandafter\def\csname cv@qg0p6b.B.loose_failopen.en\endcsname{0.44}
\expandafter\def\csname cvn@qg0p6b.B.loose_failopen.en\endcsname{13}
\expandafter\def\csname cvd@qg0p6b.B.loose_failopen.en\endcsname{2{,}930}
\expandafter\def\csname cvlo@qg0p6b.B.loose_failopen.en\endcsname{0.21}
\expandafter\def\csname cvhi@qg0p6b.B.loose_failopen.en\endcsname{0.72}
\expandafter\def\csname cv@qg0p6b.B.loose_failopen.eo\endcsname{1.1}
\expandafter\def\csname cvn@qg0p6b.B.loose_failopen.eo\endcsname{6}
\expandafter\def\csname cvd@qg0p6b.B.loose_failopen.eo\endcsname{528}
\expandafter\def\csname cvlo@qg0p6b.B.loose_failopen.eo\endcsname{0.0}
\expandafter\def\csname cvhi@qg0p6b.B.loose_failopen.eo\endcsname{3.5}
\expandafter\def\csname cv@qg0p6b.B.loose_failopen.es\endcsname{0.74}
\expandafter\def\csname cvn@qg0p6b.B.loose_failopen.es\endcsname{11}
\expandafter\def\csname cvd@qg0p6b.B.loose_failopen.es\endcsname{1{,}488}
\expandafter\def\csname cvlo@qg0p6b.B.loose_failopen.es\endcsname{0.31}
\expandafter\def\csname cvhi@qg0p6b.B.loose_failopen.es\endcsname{1.2}
\expandafter\def\csname cv@qg0p6b.B.loose_failopen.eu\endcsname{0.23}
\expandafter\def\csname cvn@qg0p6b.B.loose_failopen.eu\endcsname{1}
\expandafter\def\csname cvd@qg0p6b.B.loose_failopen.eu\endcsname{435}
\expandafter\def\csname cvlo@qg0p6b.B.loose_failopen.eu\endcsname{0.0}
\expandafter\def\csname cvhi@qg0p6b.B.loose_failopen.eu\endcsname{1.0}
\expandafter\def\csname cv@qg0p6b.B.loose_failopen.fi\endcsname{8.2}
\expandafter\def\csname cvn@qg0p6b.B.loose_failopen.fi\endcsname{28}
\expandafter\def\csname cvd@qg0p6b.B.loose_failopen.fi\endcsname{341}
\expandafter\def\csname cvlo@qg0p6b.B.loose_failopen.fi\endcsname{2.2}
\expandafter\def\csname cvhi@qg0p6b.B.loose_failopen.fi\endcsname{14.9}
\expandafter\def\csname cv@qg0p6b.B.loose_failopen.fr\endcsname{0.25}
\expandafter\def\csname cvn@qg0p6b.B.loose_failopen.fr\endcsname{3}
\expandafter\def\csname cvd@qg0p6b.B.loose_failopen.fr\endcsname{1{,}187}
\expandafter\def\csname cvlo@qg0p6b.B.loose_failopen.fr\endcsname{0.0}
\expandafter\def\csname cvhi@qg0p6b.B.loose_failopen.fr\endcsname{0.7}
\expandafter\def\csname cv@qg0p6b.B.loose_failopen.gl\endcsname{2.0}
\expandafter\def\csname cvn@qg0p6b.B.loose_failopen.gl\endcsname{3}
\expandafter\def\csname cvd@qg0p6b.B.loose_failopen.gl\endcsname{151}
\expandafter\def\csname cvlo@qg0p6b.B.loose_failopen.gl\endcsname{0.0}
\expandafter\def\csname cvhi@qg0p6b.B.loose_failopen.gl\endcsname{4.5}
\expandafter\def\csname cv@qg0p6b.B.loose_failopen.hu\endcsname{3.3}
\expandafter\def\csname cvn@qg0p6b.B.loose_failopen.hu\endcsname{8}
\expandafter\def\csname cvd@qg0p6b.B.loose_failopen.hu\endcsname{241}
\expandafter\def\csname cvlo@qg0p6b.B.loose_failopen.hu\endcsname{1.1}
\expandafter\def\csname cvhi@qg0p6b.B.loose_failopen.hu\endcsname{4.9}
\expandafter\def\csname cv@qg0p6b.B.loose_failopen.it\endcsname{0.18}
\expandafter\def\csname cvn@qg0p6b.B.loose_failopen.it\endcsname{1}
\expandafter\def\csname cvd@qg0p6b.B.loose_failopen.it\endcsname{567}
\expandafter\def\csname cvlo@qg0p6b.B.loose_failopen.it\endcsname{0.0}
\expandafter\def\csname cvhi@qg0p6b.B.loose_failopen.it\endcsname{0.52}
\expandafter\def\csname cv@qg0p6b.B.loose_failopen.ja\endcsname{0.98}
\expandafter\def\csname cvn@qg0p6b.B.loose_failopen.ja\endcsname{4}
\expandafter\def\csname cvd@qg0p6b.B.loose_failopen.ja\endcsname{407}
\expandafter\def\csname cvlo@qg0p6b.B.loose_failopen.ja\endcsname{0.19}
\expandafter\def\csname cvhi@qg0p6b.B.loose_failopen.ja\endcsname{2.4}
\expandafter\def\csname cv@qg0p6b.B.loose_failopen.macro\endcsname{1.4}
\expandafter\def\csname cv@qg0p6b.B.loose_failopen.n_equiv\endcsname{14}
\expandafter\def\csname cv@qg0p6b.B.loose_failopen.n_sig_higher\endcsname{1}
\expandafter\def\csname cv@qg0p6b.B.loose_failopen.n_sig_lower\endcsname{0}
\expandafter\def\csname cv@qg0p6b.B.loose_failopen.nl\endcsname{1.6}
\expandafter\def\csname cvn@qg0p6b.B.loose_failopen.nl\endcsname{8}
\expandafter\def\csname cvd@qg0p6b.B.loose_failopen.nl\endcsname{487}
\expandafter\def\csname cvlo@qg0p6b.B.loose_failopen.nl\endcsname{0.0}
\expandafter\def\csname cvhi@qg0p6b.B.loose_failopen.nl\endcsname{3.3}
\expandafter\def\csname cv@qg0p6b.B.loose_failopen.pl\endcsname{1.3}
\expandafter\def\csname cvn@qg0p6b.B.loose_failopen.pl\endcsname{5}
\expandafter\def\csname cvd@qg0p6b.B.loose_failopen.pl\endcsname{384}
\expandafter\def\csname cvlo@qg0p6b.B.loose_failopen.pl\endcsname{0.24}
\expandafter\def\csname cvhi@qg0p6b.B.loose_failopen.pl\endcsname{3.2}
\expandafter\def\csname cv@qg0p6b.B.loose_failopen.pooled\endcsname{1.0}
\expandafter\def\csname cvlo@qg0p6b.B.loose_failopen.pooled\endcsname{0.52}
\expandafter\def\csname cvhi@qg0p6b.B.loose_failopen.pooled\endcsname{1.5}
\expandafter\def\csname cv@qg0p6b.B.loose_failopen.pooled90\endcsname{1.0}
\expandafter\def\csname cvlo@qg0p6b.B.loose_failopen.pooled90\endcsname{0.59}
\expandafter\def\csname cvhi@qg0p6b.B.loose_failopen.pooled90\endcsname{1.4}
\expandafter\def\csname cv@qg0p6b.B.loose_failopen.pt-BR\endcsname{1.3}
\expandafter\def\csname cvn@qg0p6b.B.loose_failopen.pt-BR\endcsname{16}
\expandafter\def\csname cvd@qg0p6b.B.loose_failopen.pt-BR\endcsname{1{,}276}
\expandafter\def\csname cvlo@qg0p6b.B.loose_failopen.pt-BR\endcsname{0.4}
\expandafter\def\csname cvhi@qg0p6b.B.loose_failopen.pt-BR\endcsname{2.1}
\expandafter\def\csname cv@qg0p6b.B.loose_failopen.ru\endcsname{0.62}
\expandafter\def\csname cvn@qg0p6b.B.loose_failopen.ru\endcsname{9}
\expandafter\def\csname cvd@qg0p6b.B.loose_failopen.ru\endcsname{1{,}449}
\expandafter\def\csname cvlo@qg0p6b.B.loose_failopen.ru\endcsname{0.26}
\expandafter\def\csname cvhi@qg0p6b.B.loose_failopen.ru\endcsname{1.0}
\expandafter\def\csname cv@qg0p6b.B.loose_failopen.sv\endcsname{0.97}
\expandafter\def\csname cvn@qg0p6b.B.loose_failopen.sv\endcsname{2}
\expandafter\def\csname cvd@qg0p6b.B.loose_failopen.sv\endcsname{207}
\expandafter\def\csname cvlo@qg0p6b.B.loose_failopen.sv\endcsname{0.0}
\expandafter\def\csname cvhi@qg0p6b.B.loose_failopen.sv\endcsname{2.3}
\expandafter\def\csname cv@qg0p6b.B.loose_failopen.th\endcsname{0.76}
\expandafter\def\csname cvn@qg0p6b.B.loose_failopen.th\endcsname{8}
\expandafter\def\csname cvd@qg0p6b.B.loose_failopen.th\endcsname{1{,}059}
\expandafter\def\csname cvlo@qg0p6b.B.loose_failopen.th\endcsname{0.23}
\expandafter\def\csname cvhi@qg0p6b.B.loose_failopen.th\endcsname{1.8}
\expandafter\def\csname cv@qg0p6b.B.loose_failopen.total\endcsname{0.97}
\expandafter\def\csname cvn@qg0p6b.B.loose_failopen.total\endcsname{173}
\expandafter\def\csname cvd@qg0p6b.B.loose_failopen.total\endcsname{17{,}858}
\expandafter\def\csname cv@qg0p6b.B.loose_failopen.uk-UA\endcsname{1.5}
\expandafter\def\csname cvn@qg0p6b.B.loose_failopen.uk-UA\endcsname{7}
\expandafter\def\csname cvd@qg0p6b.B.loose_failopen.uk-UA\endcsname{461}
\expandafter\def\csname cvlo@qg0p6b.B.loose_failopen.uk-UA\endcsname{0.33}
\expandafter\def\csname cvhi@qg0p6b.B.loose_failopen.uk-UA\endcsname{2.6}
\expandafter\def\csname cv@qg0p6b.B.loose_failopen.vi\endcsname{2.5}
\expandafter\def\csname cvn@qg0p6b.B.loose_failopen.vi\endcsname{8}
\expandafter\def\csname cvd@qg0p6b.B.loose_failopen.vi\endcsname{321}
\expandafter\def\csname cvlo@qg0p6b.B.loose_failopen.vi\endcsname{0.0}
\expandafter\def\csname cvhi@qg0p6b.B.loose_failopen.vi\endcsname{3.2}
\expandafter\def\csname cv@qg0p6b.B.loose_failopen.zh\endcsname{0.47}
\expandafter\def\csname cvn@qg0p6b.B.loose_failopen.zh\endcsname{6}
\expandafter\def\csname cvd@qg0p6b.B.loose_failopen.zh\endcsname{1{,}274}
\expandafter\def\csname cvlo@qg0p6b.B.loose_failopen.zh\endcsname{0.0}
\expandafter\def\csname cvhi@qg0p6b.B.loose_failopen.zh\endcsname{1.1}
\expandafter\def\csname cv@qg0p6b.B.strict.ca\endcsname{3.9}
\expandafter\def\csname cvn@qg0p6b.B.strict.ca\endcsname{35}
\expandafter\def\csname cvd@qg0p6b.B.strict.ca\endcsname{905}
\expandafter\def\csname cvlo@qg0p6b.B.strict.ca\endcsname{2.3}
\expandafter\def\csname cvhi@qg0p6b.B.strict.ca\endcsname{5.5}
\expandafter\def\csname cv@qg0p6b.B.strict.cs\endcsname{7.2}
\expandafter\def\csname cvn@qg0p6b.B.strict.cs\endcsname{11}
\expandafter\def\csname cvd@qg0p6b.B.strict.cs\endcsname{153}
\expandafter\def\csname cvlo@qg0p6b.B.strict.cs\endcsname{2.1}
\expandafter\def\csname cvhi@qg0p6b.B.strict.cs\endcsname{11.9}
\expandafter\def\csname cv@qg0p6b.B.strict.d.ca\endcsname{0.49}
\expandafter\def\csname cvlo@qg0p6b.B.strict.d.ca\endcsname{$-$1.3}
\expandafter\def\csname cvhi@qg0p6b.B.strict.d.ca\endcsname{2.3}
\expandafter\def\csname cv@qg0p6b.B.strict.d.cs\endcsname{3.8}
\expandafter\def\csname cvlo@qg0p6b.B.strict.d.cs\endcsname{$-$1.4}
\expandafter\def\csname cvhi@qg0p6b.B.strict.d.cs\endcsname{8.6}
\expandafter\def\csname cv@qg0p6b.B.strict.d.da\endcsname{0.79}
\expandafter\def\csname cvlo@qg0p6b.B.strict.d.da\endcsname{$-$1.5}
\expandafter\def\csname cvhi@qg0p6b.B.strict.d.da\endcsname{4.7}
\expandafter\def\csname cv@qg0p6b.B.strict.d.de\endcsname{0.44}
\expandafter\def\csname cvlo@qg0p6b.B.strict.d.de\endcsname{$-$1.1}
\expandafter\def\csname cvhi@qg0p6b.B.strict.d.de\endcsname{2.4}
\expandafter\def\csname cv@qg0p6b.B.strict.d.eo\endcsname{3.8}
\expandafter\def\csname cvlo@qg0p6b.B.strict.d.eo\endcsname{1.6}
\expandafter\def\csname cvhi@qg0p6b.B.strict.d.eo\endcsname{7.4}
\expandafter\def\csname cv@qg0p6b.B.strict.d.es\endcsname{$-$0.69}
\expandafter\def\csname cvlo@qg0p6b.B.strict.d.es\endcsname{$-$1.9}
\expandafter\def\csname cvhi@qg0p6b.B.strict.d.es\endcsname{0.51}
\expandafter\def\csname cv@qg0p6b.B.strict.d.eu\endcsname{1.2}
\expandafter\def\csname cvlo@qg0p6b.B.strict.d.eu\endcsname{$-$1.7}
\expandafter\def\csname cvhi@qg0p6b.B.strict.d.eu\endcsname{4.8}
\expandafter\def\csname cv@qg0p6b.B.strict.d.fi\endcsname{17.4}
\expandafter\def\csname cvlo@qg0p6b.B.strict.d.fi\endcsname{6.3}
\expandafter\def\csname cvhi@qg0p6b.B.strict.d.fi\endcsname{29.2}
\expandafter\def\csname cv@qg0p6b.B.strict.d.fr\endcsname{$-$0.6}
\expandafter\def\csname cvlo@qg0p6b.B.strict.d.fr\endcsname{$-$1.9}
\expandafter\def\csname cvhi@qg0p6b.B.strict.d.fr\endcsname{0.68}
\expandafter\def\csname cv@qg0p6b.B.strict.d.gl\endcsname{5.2}
\expandafter\def\csname cvlo@qg0p6b.B.strict.d.gl\endcsname{1.7}
\expandafter\def\csname cvhi@qg0p6b.B.strict.d.gl\endcsname{7.6}
\expandafter\def\csname cv@qg0p6b.B.strict.d.hu\endcsname{9.1}
\expandafter\def\csname cvlo@qg0p6b.B.strict.d.hu\endcsname{4.4}
\expandafter\def\csname cvhi@qg0p6b.B.strict.d.hu\endcsname{11.1}
\expandafter\def\csname cv@qg0p6b.B.strict.d.it\endcsname{$-$0.2}
\expandafter\def\csname cvlo@qg0p6b.B.strict.d.it\endcsname{$-$1.9}
\expandafter\def\csname cvhi@qg0p6b.B.strict.d.it\endcsname{1.6}
\expandafter\def\csname cv@qg0p6b.B.strict.d.ja\endcsname{2.0}
\expandafter\def\csname cvlo@qg0p6b.B.strict.d.ja\endcsname{$-$1.0}
\expandafter\def\csname cvhi@qg0p6b.B.strict.d.ja\endcsname{7.1}
\expandafter\def\csname cv@qg0p6b.B.strict.d.nl\endcsname{3.2}
\expandafter\def\csname cvlo@qg0p6b.B.strict.d.nl\endcsname{$-$0.07}
\expandafter\def\csname cvhi@qg0p6b.B.strict.d.nl\endcsname{6.8}
\expandafter\def\csname cv@qg0p6b.B.strict.d.pl\endcsname{4.4}
\expandafter\def\csname cvlo@qg0p6b.B.strict.d.pl\endcsname{1.4}
\expandafter\def\csname cvhi@qg0p6b.B.strict.d.pl\endcsname{7.6}
\expandafter\def\csname cv@qg0p6b.B.strict.d.pt-BR\endcsname{0.93}
\expandafter\def\csname cvlo@qg0p6b.B.strict.d.pt-BR\endcsname{$-$1.2}
\expandafter\def\csname cvhi@qg0p6b.B.strict.d.pt-BR\endcsname{3.1}
\expandafter\def\csname cv@qg0p6b.B.strict.d.ru\endcsname{3.0}
\expandafter\def\csname cvlo@qg0p6b.B.strict.d.ru\endcsname{1.0}
\expandafter\def\csname cvhi@qg0p6b.B.strict.d.ru\endcsname{5.1}
\expandafter\def\csname cv@qg0p6b.B.strict.d.sv\endcsname{4.8}
\expandafter\def\csname cvlo@qg0p6b.B.strict.d.sv\endcsname{1.8}
\expandafter\def\csname cvhi@qg0p6b.B.strict.d.sv\endcsname{9.4}
\expandafter\def\csname cv@qg0p6b.B.strict.d.th\endcsname{3.9}
\expandafter\def\csname cvlo@qg0p6b.B.strict.d.th\endcsname{0.92}
\expandafter\def\csname cvhi@qg0p6b.B.strict.d.th\endcsname{5.8}
\expandafter\def\csname cv@qg0p6b.B.strict.d.uk-UA\endcsname{0.96}
\expandafter\def\csname cvlo@qg0p6b.B.strict.d.uk-UA\endcsname{$-$1.9}
\expandafter\def\csname cvhi@qg0p6b.B.strict.d.uk-UA\endcsname{2.8}
\expandafter\def\csname cv@qg0p6b.B.strict.d.vi\endcsname{5.3}
\expandafter\def\csname cvlo@qg0p6b.B.strict.d.vi\endcsname{3.1}
\expandafter\def\csname cvhi@qg0p6b.B.strict.d.vi\endcsname{10.9}
\expandafter\def\csname cv@qg0p6b.B.strict.d.zh\endcsname{0.7}
\expandafter\def\csname cvlo@qg0p6b.B.strict.d.zh\endcsname{$-$1.6}
\expandafter\def\csname cvhi@qg0p6b.B.strict.d.zh\endcsname{3.6}
\expandafter\def\csname cv@qg0p6b.B.strict.da\endcsname{4.2}
\expandafter\def\csname cvn@qg0p6b.B.strict.da\endcsname{7}
\expandafter\def\csname cvd@qg0p6b.B.strict.da\endcsname{168}
\expandafter\def\csname cvlo@qg0p6b.B.strict.da\endcsname{2.0}
\expandafter\def\csname cvhi@qg0p6b.B.strict.da\endcsname{8.0}
\expandafter\def\csname cv@qg0p6b.B.strict.de\endcsname{3.8}
\expandafter\def\csname cvn@qg0p6b.B.strict.de\endcsname{55}
\expandafter\def\csname cvd@qg0p6b.B.strict.de\endcsname{1{,}439}
\expandafter\def\csname cvlo@qg0p6b.B.strict.de\endcsname{2.5}
\expandafter\def\csname cvhi@qg0p6b.B.strict.de\endcsname{5.5}
\expandafter\def\csname cv@qg0p6b.B.strict.en\endcsname{3.4}
\expandafter\def\csname cvn@qg0p6b.B.strict.en\endcsname{99}
\expandafter\def\csname cvd@qg0p6b.B.strict.en\endcsname{2{,}930}
\expandafter\def\csname cvlo@qg0p6b.B.strict.en\endcsname{2.6}
\expandafter\def\csname cvhi@qg0p6b.B.strict.en\endcsname{4.2}
\expandafter\def\csname cv@qg0p6b.B.strict.eo\endcsname{7.2}
\expandafter\def\csname cvn@qg0p6b.B.strict.eo\endcsname{38}
\expandafter\def\csname cvd@qg0p6b.B.strict.eo\endcsname{528}
\expandafter\def\csname cvlo@qg0p6b.B.strict.eo\endcsname{5.2}
\expandafter\def\csname cvhi@qg0p6b.B.strict.eo\endcsname{10.6}
\expandafter\def\csname cv@qg0p6b.B.strict.es\endcsname{2.7}
\expandafter\def\csname cvn@qg0p6b.B.strict.es\endcsname{40}
\expandafter\def\csname cvd@qg0p6b.B.strict.es\endcsname{1{,}488}
\expandafter\def\csname cvlo@qg0p6b.B.strict.es\endcsname{1.9}
\expandafter\def\csname cvhi@qg0p6b.B.strict.es\endcsname{3.6}
\expandafter\def\csname cv@qg0p6b.B.strict.eu\endcsname{4.6}
\expandafter\def\csname cvn@qg0p6b.B.strict.eu\endcsname{20}
\expandafter\def\csname cvd@qg0p6b.B.strict.eu\endcsname{435}
\expandafter\def\csname cvlo@qg0p6b.B.strict.eu\endcsname{1.8}
\expandafter\def\csname cvhi@qg0p6b.B.strict.eu\endcsname{8.1}
\expandafter\def\csname cv@qg0p6b.B.strict.fi\endcsname{20.8}
\expandafter\def\csname cvn@qg0p6b.B.strict.fi\endcsname{71}
\expandafter\def\csname cvd@qg0p6b.B.strict.fi\endcsname{341}
\expandafter\def\csname cvlo@qg0p6b.B.strict.fi\endcsname{9.7}
\expandafter\def\csname cvhi@qg0p6b.B.strict.fi\endcsname{32.5}
\expandafter\def\csname cv@qg0p6b.B.strict.fr\endcsname{2.8}
\expandafter\def\csname cvn@qg0p6b.B.strict.fr\endcsname{33}
\expandafter\def\csname cvd@qg0p6b.B.strict.fr\endcsname{1{,}187}
\expandafter\def\csname cvlo@qg0p6b.B.strict.fr\endcsname{1.8}
\expandafter\def\csname cvhi@qg0p6b.B.strict.fr\endcsname{3.8}
\expandafter\def\csname cv@qg0p6b.B.strict.gl\endcsname{8.6}
\expandafter\def\csname cvn@qg0p6b.B.strict.gl\endcsname{13}
\expandafter\def\csname cvd@qg0p6b.B.strict.gl\endcsname{151}
\expandafter\def\csname cvlo@qg0p6b.B.strict.gl\endcsname{5.1}
\expandafter\def\csname cvhi@qg0p6b.B.strict.gl\endcsname{10.8}
\expandafter\def\csname cv@qg0p6b.B.strict.hu\endcsname{12.4}
\expandafter\def\csname cvn@qg0p6b.B.strict.hu\endcsname{30}
\expandafter\def\csname cvd@qg0p6b.B.strict.hu\endcsname{241}
\expandafter\def\csname cvlo@qg0p6b.B.strict.hu\endcsname{7.8}
\expandafter\def\csname cvhi@qg0p6b.B.strict.hu\endcsname{14.3}
\expandafter\def\csname cv@qg0p6b.B.strict.it\endcsname{3.2}
\expandafter\def\csname cvn@qg0p6b.B.strict.it\endcsname{18}
\expandafter\def\csname cvd@qg0p6b.B.strict.it\endcsname{567}
\expandafter\def\csname cvlo@qg0p6b.B.strict.it\endcsname{1.6}
\expandafter\def\csname cvhi@qg0p6b.B.strict.it\endcsname{4.8}
\expandafter\def\csname cv@qg0p6b.B.strict.ja\endcsname{5.4}
\expandafter\def\csname cvn@qg0p6b.B.strict.ja\endcsname{22}
\expandafter\def\csname cvd@qg0p6b.B.strict.ja\endcsname{407}
\expandafter\def\csname cvlo@qg0p6b.B.strict.ja\endcsname{2.5}
\expandafter\def\csname cvhi@qg0p6b.B.strict.ja\endcsname{10.4}
\expandafter\def\csname cv@qg0p6b.B.strict.macro\endcsname{6.6}
\expandafter\def\csname cv@qg0p6b.B.strict.n_equiv\endcsname{4}
\expandafter\def\csname cv@qg0p6b.B.strict.n_sig_higher\endcsname{2}
\expandafter\def\csname cv@qg0p6b.B.strict.n_sig_lower\endcsname{0}
\expandafter\def\csname cv@qg0p6b.B.strict.nl\endcsname{6.6}
\expandafter\def\csname cvn@qg0p6b.B.strict.nl\endcsname{32}
\expandafter\def\csname cvd@qg0p6b.B.strict.nl\endcsname{487}
\expandafter\def\csname cvlo@qg0p6b.B.strict.nl\endcsname{3.4}
\expandafter\def\csname cvhi@qg0p6b.B.strict.nl\endcsname{10.1}
\expandafter\def\csname cv@qg0p6b.B.strict.pl\endcsname{7.8}
\expandafter\def\csname cvn@qg0p6b.B.strict.pl\endcsname{30}
\expandafter\def\csname cvd@qg0p6b.B.strict.pl\endcsname{384}
\expandafter\def\csname cvlo@qg0p6b.B.strict.pl\endcsname{4.8}
\expandafter\def\csname cvhi@qg0p6b.B.strict.pl\endcsname{10.8}
\expandafter\def\csname cv@qg0p6b.B.strict.pooled\endcsname{3.2}
\expandafter\def\csname cvlo@qg0p6b.B.strict.pooled\endcsname{2.1}
\expandafter\def\csname cvhi@qg0p6b.B.strict.pooled\endcsname{4.3}
\expandafter\def\csname cv@qg0p6b.B.strict.pooled90\endcsname{3.2}
\expandafter\def\csname cvlo@qg0p6b.B.strict.pooled90\endcsname{2.2}
\expandafter\def\csname cvhi@qg0p6b.B.strict.pooled90\endcsname{4.2}
\expandafter\def\csname cv@qg0p6b.B.strict.pt-BR\endcsname{4.3}
\expandafter\def\csname cvn@qg0p6b.B.strict.pt-BR\endcsname{55}
\expandafter\def\csname cvd@qg0p6b.B.strict.pt-BR\endcsname{1{,}276}
\expandafter\def\csname cvlo@qg0p6b.B.strict.pt-BR\endcsname{2.4}
\expandafter\def\csname cvhi@qg0p6b.B.strict.pt-BR\endcsname{6.3}
\expandafter\def\csname cv@qg0p6b.B.strict.ru\endcsname{6.3}
\expandafter\def\csname cvn@qg0p6b.B.strict.ru\endcsname{92}
\expandafter\def\csname cvd@qg0p6b.B.strict.ru\endcsname{1{,}449}
\expandafter\def\csname cvlo@qg0p6b.B.strict.ru\endcsname{4.6}
\expandafter\def\csname cvhi@qg0p6b.B.strict.ru\endcsname{8.3}
\expandafter\def\csname cv@qg0p6b.B.strict.sv\endcsname{8.2}
\expandafter\def\csname cvn@qg0p6b.B.strict.sv\endcsname{17}
\expandafter\def\csname cvd@qg0p6b.B.strict.sv\endcsname{207}
\expandafter\def\csname cvlo@qg0p6b.B.strict.sv\endcsname{5.2}
\expandafter\def\csname cvhi@qg0p6b.B.strict.sv\endcsname{12.8}
\expandafter\def\csname cv@qg0p6b.B.strict.th\endcsname{7.3}
\expandafter\def\csname cvn@qg0p6b.B.strict.th\endcsname{77}
\expandafter\def\csname cvd@qg0p6b.B.strict.th\endcsname{1{,}059}
\expandafter\def\csname cvlo@qg0p6b.B.strict.th\endcsname{4.4}
\expandafter\def\csname cvhi@qg0p6b.B.strict.th\endcsname{9.0}
\expandafter\def\csname cv@qg0p6b.B.strict.total\endcsname{5.0}
\expandafter\def\csname cvn@qg0p6b.B.strict.total\endcsname{895}
\expandafter\def\csname cvd@qg0p6b.B.strict.total\endcsname{17{,}858}
\expandafter\def\csname cv@qg0p6b.B.strict.uk-UA\endcsname{4.3}
\expandafter\def\csname cvn@qg0p6b.B.strict.uk-UA\endcsname{20}
\expandafter\def\csname cvd@qg0p6b.B.strict.uk-UA\endcsname{461}
\expandafter\def\csname cvlo@qg0p6b.B.strict.uk-UA\endcsname{1.6}
\expandafter\def\csname cvhi@qg0p6b.B.strict.uk-UA\endcsname{6.0}
\expandafter\def\csname cv@qg0p6b.B.strict.vi\endcsname{8.7}
\expandafter\def\csname cvn@qg0p6b.B.strict.vi\endcsname{28}
\expandafter\def\csname cvd@qg0p6b.B.strict.vi\endcsname{321}
\expandafter\def\csname cvlo@qg0p6b.B.strict.vi\endcsname{6.6}
\expandafter\def\csname cvhi@qg0p6b.B.strict.vi\endcsname{14.3}
\expandafter\def\csname cv@qg0p6b.B.strict.zh\endcsname{4.1}
\expandafter\def\csname cvn@qg0p6b.B.strict.zh\endcsname{52}
\expandafter\def\csname cvd@qg0p6b.B.strict.zh\endcsname{1{,}274}
\expandafter\def\csname cvlo@qg0p6b.B.strict.zh\endcsname{1.9}
\expandafter\def\csname cvhi@qg0p6b.B.strict.zh\endcsname{6.9}
\expandafter\def\csname cv@qg0p6b.B.strict_failopen.ca\endcsname{3.9}
\expandafter\def\csname cvn@qg0p6b.B.strict_failopen.ca\endcsname{35}
\expandafter\def\csname cvd@qg0p6b.B.strict_failopen.ca\endcsname{905}
\expandafter\def\csname cvlo@qg0p6b.B.strict_failopen.ca\endcsname{2.3}
\expandafter\def\csname cvhi@qg0p6b.B.strict_failopen.ca\endcsname{5.5}
\expandafter\def\csname cv@qg0p6b.B.strict_failopen.cs\endcsname{7.2}
\expandafter\def\csname cvn@qg0p6b.B.strict_failopen.cs\endcsname{11}
\expandafter\def\csname cvd@qg0p6b.B.strict_failopen.cs\endcsname{153}
\expandafter\def\csname cvlo@qg0p6b.B.strict_failopen.cs\endcsname{2.1}
\expandafter\def\csname cvhi@qg0p6b.B.strict_failopen.cs\endcsname{11.9}
\expandafter\def\csname cv@qg0p6b.B.strict_failopen.d.ca\endcsname{0.49}
\expandafter\def\csname cvlo@qg0p6b.B.strict_failopen.d.ca\endcsname{$-$1.3}
\expandafter\def\csname cvhi@qg0p6b.B.strict_failopen.d.ca\endcsname{2.3}
\expandafter\def\csname cv@qg0p6b.B.strict_failopen.d.cs\endcsname{3.8}
\expandafter\def\csname cvlo@qg0p6b.B.strict_failopen.d.cs\endcsname{$-$1.4}
\expandafter\def\csname cvhi@qg0p6b.B.strict_failopen.d.cs\endcsname{8.6}
\expandafter\def\csname cv@qg0p6b.B.strict_failopen.d.da\endcsname{0.79}
\expandafter\def\csname cvlo@qg0p6b.B.strict_failopen.d.da\endcsname{$-$1.5}
\expandafter\def\csname cvhi@qg0p6b.B.strict_failopen.d.da\endcsname{4.7}
\expandafter\def\csname cv@qg0p6b.B.strict_failopen.d.de\endcsname{0.44}
\expandafter\def\csname cvlo@qg0p6b.B.strict_failopen.d.de\endcsname{$-$1.1}
\expandafter\def\csname cvhi@qg0p6b.B.strict_failopen.d.de\endcsname{2.4}
\expandafter\def\csname cv@qg0p6b.B.strict_failopen.d.eo\endcsname{3.8}
\expandafter\def\csname cvlo@qg0p6b.B.strict_failopen.d.eo\endcsname{1.6}
\expandafter\def\csname cvhi@qg0p6b.B.strict_failopen.d.eo\endcsname{7.4}
\expandafter\def\csname cv@qg0p6b.B.strict_failopen.d.es\endcsname{$-$0.69}
\expandafter\def\csname cvlo@qg0p6b.B.strict_failopen.d.es\endcsname{$-$1.9}
\expandafter\def\csname cvhi@qg0p6b.B.strict_failopen.d.es\endcsname{0.51}
\expandafter\def\csname cv@qg0p6b.B.strict_failopen.d.eu\endcsname{1.2}
\expandafter\def\csname cvlo@qg0p6b.B.strict_failopen.d.eu\endcsname{$-$1.7}
\expandafter\def\csname cvhi@qg0p6b.B.strict_failopen.d.eu\endcsname{4.8}
\expandafter\def\csname cv@qg0p6b.B.strict_failopen.d.fi\endcsname{17.4}
\expandafter\def\csname cvlo@qg0p6b.B.strict_failopen.d.fi\endcsname{6.3}
\expandafter\def\csname cvhi@qg0p6b.B.strict_failopen.d.fi\endcsname{29.2}
\expandafter\def\csname cv@qg0p6b.B.strict_failopen.d.fr\endcsname{$-$0.6}
\expandafter\def\csname cvlo@qg0p6b.B.strict_failopen.d.fr\endcsname{$-$1.9}
\expandafter\def\csname cvhi@qg0p6b.B.strict_failopen.d.fr\endcsname{0.68}
\expandafter\def\csname cv@qg0p6b.B.strict_failopen.d.gl\endcsname{5.2}
\expandafter\def\csname cvlo@qg0p6b.B.strict_failopen.d.gl\endcsname{1.7}
\expandafter\def\csname cvhi@qg0p6b.B.strict_failopen.d.gl\endcsname{7.6}
\expandafter\def\csname cv@qg0p6b.B.strict_failopen.d.hu\endcsname{9.1}
\expandafter\def\csname cvlo@qg0p6b.B.strict_failopen.d.hu\endcsname{4.4}
\expandafter\def\csname cvhi@qg0p6b.B.strict_failopen.d.hu\endcsname{11.1}
\expandafter\def\csname cv@qg0p6b.B.strict_failopen.d.it\endcsname{$-$0.2}
\expandafter\def\csname cvlo@qg0p6b.B.strict_failopen.d.it\endcsname{$-$1.9}
\expandafter\def\csname cvhi@qg0p6b.B.strict_failopen.d.it\endcsname{1.6}
\expandafter\def\csname cv@qg0p6b.B.strict_failopen.d.ja\endcsname{2.0}
\expandafter\def\csname cvlo@qg0p6b.B.strict_failopen.d.ja\endcsname{$-$1.0}
\expandafter\def\csname cvhi@qg0p6b.B.strict_failopen.d.ja\endcsname{7.1}
\expandafter\def\csname cv@qg0p6b.B.strict_failopen.d.nl\endcsname{3.2}
\expandafter\def\csname cvlo@qg0p6b.B.strict_failopen.d.nl\endcsname{$-$0.07}
\expandafter\def\csname cvhi@qg0p6b.B.strict_failopen.d.nl\endcsname{6.8}
\expandafter\def\csname cv@qg0p6b.B.strict_failopen.d.pl\endcsname{4.4}
\expandafter\def\csname cvlo@qg0p6b.B.strict_failopen.d.pl\endcsname{1.4}
\expandafter\def\csname cvhi@qg0p6b.B.strict_failopen.d.pl\endcsname{7.6}
\expandafter\def\csname cv@qg0p6b.B.strict_failopen.d.pt-BR\endcsname{0.93}
\expandafter\def\csname cvlo@qg0p6b.B.strict_failopen.d.pt-BR\endcsname{$-$1.2}
\expandafter\def\csname cvhi@qg0p6b.B.strict_failopen.d.pt-BR\endcsname{3.1}
\expandafter\def\csname cv@qg0p6b.B.strict_failopen.d.ru\endcsname{3.0}
\expandafter\def\csname cvlo@qg0p6b.B.strict_failopen.d.ru\endcsname{1.0}
\expandafter\def\csname cvhi@qg0p6b.B.strict_failopen.d.ru\endcsname{5.1}
\expandafter\def\csname cv@qg0p6b.B.strict_failopen.d.sv\endcsname{4.8}
\expandafter\def\csname cvlo@qg0p6b.B.strict_failopen.d.sv\endcsname{1.8}
\expandafter\def\csname cvhi@qg0p6b.B.strict_failopen.d.sv\endcsname{9.4}
\expandafter\def\csname cv@qg0p6b.B.strict_failopen.d.th\endcsname{3.9}
\expandafter\def\csname cvlo@qg0p6b.B.strict_failopen.d.th\endcsname{0.92}
\expandafter\def\csname cvhi@qg0p6b.B.strict_failopen.d.th\endcsname{5.8}
\expandafter\def\csname cv@qg0p6b.B.strict_failopen.d.uk-UA\endcsname{0.96}
\expandafter\def\csname cvlo@qg0p6b.B.strict_failopen.d.uk-UA\endcsname{$-$1.9}
\expandafter\def\csname cvhi@qg0p6b.B.strict_failopen.d.uk-UA\endcsname{2.8}
\expandafter\def\csname cv@qg0p6b.B.strict_failopen.d.vi\endcsname{5.3}
\expandafter\def\csname cvlo@qg0p6b.B.strict_failopen.d.vi\endcsname{3.1}
\expandafter\def\csname cvhi@qg0p6b.B.strict_failopen.d.vi\endcsname{10.9}
\expandafter\def\csname cv@qg0p6b.B.strict_failopen.d.zh\endcsname{0.7}
\expandafter\def\csname cvlo@qg0p6b.B.strict_failopen.d.zh\endcsname{$-$1.6}
\expandafter\def\csname cvhi@qg0p6b.B.strict_failopen.d.zh\endcsname{3.6}
\expandafter\def\csname cv@qg0p6b.B.strict_failopen.da\endcsname{4.2}
\expandafter\def\csname cvn@qg0p6b.B.strict_failopen.da\endcsname{7}
\expandafter\def\csname cvd@qg0p6b.B.strict_failopen.da\endcsname{168}
\expandafter\def\csname cvlo@qg0p6b.B.strict_failopen.da\endcsname{2.0}
\expandafter\def\csname cvhi@qg0p6b.B.strict_failopen.da\endcsname{8.0}
\expandafter\def\csname cv@qg0p6b.B.strict_failopen.de\endcsname{3.8}
\expandafter\def\csname cvn@qg0p6b.B.strict_failopen.de\endcsname{55}
\expandafter\def\csname cvd@qg0p6b.B.strict_failopen.de\endcsname{1{,}439}
\expandafter\def\csname cvlo@qg0p6b.B.strict_failopen.de\endcsname{2.5}
\expandafter\def\csname cvhi@qg0p6b.B.strict_failopen.de\endcsname{5.5}
\expandafter\def\csname cv@qg0p6b.B.strict_failopen.en\endcsname{3.4}
\expandafter\def\csname cvn@qg0p6b.B.strict_failopen.en\endcsname{99}
\expandafter\def\csname cvd@qg0p6b.B.strict_failopen.en\endcsname{2{,}930}
\expandafter\def\csname cvlo@qg0p6b.B.strict_failopen.en\endcsname{2.6}
\expandafter\def\csname cvhi@qg0p6b.B.strict_failopen.en\endcsname{4.2}
\expandafter\def\csname cv@qg0p6b.B.strict_failopen.eo\endcsname{7.2}
\expandafter\def\csname cvn@qg0p6b.B.strict_failopen.eo\endcsname{38}
\expandafter\def\csname cvd@qg0p6b.B.strict_failopen.eo\endcsname{528}
\expandafter\def\csname cvlo@qg0p6b.B.strict_failopen.eo\endcsname{5.2}
\expandafter\def\csname cvhi@qg0p6b.B.strict_failopen.eo\endcsname{10.6}
\expandafter\def\csname cv@qg0p6b.B.strict_failopen.es\endcsname{2.7}
\expandafter\def\csname cvn@qg0p6b.B.strict_failopen.es\endcsname{40}
\expandafter\def\csname cvd@qg0p6b.B.strict_failopen.es\endcsname{1{,}488}
\expandafter\def\csname cvlo@qg0p6b.B.strict_failopen.es\endcsname{1.9}
\expandafter\def\csname cvhi@qg0p6b.B.strict_failopen.es\endcsname{3.6}
\expandafter\def\csname cv@qg0p6b.B.strict_failopen.eu\endcsname{4.6}
\expandafter\def\csname cvn@qg0p6b.B.strict_failopen.eu\endcsname{20}
\expandafter\def\csname cvd@qg0p6b.B.strict_failopen.eu\endcsname{435}
\expandafter\def\csname cvlo@qg0p6b.B.strict_failopen.eu\endcsname{1.8}
\expandafter\def\csname cvhi@qg0p6b.B.strict_failopen.eu\endcsname{8.1}
\expandafter\def\csname cv@qg0p6b.B.strict_failopen.fi\endcsname{20.8}
\expandafter\def\csname cvn@qg0p6b.B.strict_failopen.fi\endcsname{71}
\expandafter\def\csname cvd@qg0p6b.B.strict_failopen.fi\endcsname{341}
\expandafter\def\csname cvlo@qg0p6b.B.strict_failopen.fi\endcsname{9.7}
\expandafter\def\csname cvhi@qg0p6b.B.strict_failopen.fi\endcsname{32.5}
\expandafter\def\csname cv@qg0p6b.B.strict_failopen.fr\endcsname{2.8}
\expandafter\def\csname cvn@qg0p6b.B.strict_failopen.fr\endcsname{33}
\expandafter\def\csname cvd@qg0p6b.B.strict_failopen.fr\endcsname{1{,}187}
\expandafter\def\csname cvlo@qg0p6b.B.strict_failopen.fr\endcsname{1.8}
\expandafter\def\csname cvhi@qg0p6b.B.strict_failopen.fr\endcsname{3.8}
\expandafter\def\csname cv@qg0p6b.B.strict_failopen.gl\endcsname{8.6}
\expandafter\def\csname cvn@qg0p6b.B.strict_failopen.gl\endcsname{13}
\expandafter\def\csname cvd@qg0p6b.B.strict_failopen.gl\endcsname{151}
\expandafter\def\csname cvlo@qg0p6b.B.strict_failopen.gl\endcsname{5.1}
\expandafter\def\csname cvhi@qg0p6b.B.strict_failopen.gl\endcsname{10.8}
\expandafter\def\csname cv@qg0p6b.B.strict_failopen.hu\endcsname{12.4}
\expandafter\def\csname cvn@qg0p6b.B.strict_failopen.hu\endcsname{30}
\expandafter\def\csname cvd@qg0p6b.B.strict_failopen.hu\endcsname{241}
\expandafter\def\csname cvlo@qg0p6b.B.strict_failopen.hu\endcsname{7.8}
\expandafter\def\csname cvhi@qg0p6b.B.strict_failopen.hu\endcsname{14.3}
\expandafter\def\csname cv@qg0p6b.B.strict_failopen.it\endcsname{3.2}
\expandafter\def\csname cvn@qg0p6b.B.strict_failopen.it\endcsname{18}
\expandafter\def\csname cvd@qg0p6b.B.strict_failopen.it\endcsname{567}
\expandafter\def\csname cvlo@qg0p6b.B.strict_failopen.it\endcsname{1.6}
\expandafter\def\csname cvhi@qg0p6b.B.strict_failopen.it\endcsname{4.8}
\expandafter\def\csname cv@qg0p6b.B.strict_failopen.ja\endcsname{5.4}
\expandafter\def\csname cvn@qg0p6b.B.strict_failopen.ja\endcsname{22}
\expandafter\def\csname cvd@qg0p6b.B.strict_failopen.ja\endcsname{407}
\expandafter\def\csname cvlo@qg0p6b.B.strict_failopen.ja\endcsname{2.5}
\expandafter\def\csname cvhi@qg0p6b.B.strict_failopen.ja\endcsname{10.4}
\expandafter\def\csname cv@qg0p6b.B.strict_failopen.macro\endcsname{6.6}
\expandafter\def\csname cv@qg0p6b.B.strict_failopen.n_equiv\endcsname{4}
\expandafter\def\csname cv@qg0p6b.B.strict_failopen.n_sig_higher\endcsname{2}
\expandafter\def\csname cv@qg0p6b.B.strict_failopen.n_sig_lower\endcsname{0}
\expandafter\def\csname cv@qg0p6b.B.strict_failopen.nl\endcsname{6.6}
\expandafter\def\csname cvn@qg0p6b.B.strict_failopen.nl\endcsname{32}
\expandafter\def\csname cvd@qg0p6b.B.strict_failopen.nl\endcsname{487}
\expandafter\def\csname cvlo@qg0p6b.B.strict_failopen.nl\endcsname{3.4}
\expandafter\def\csname cvhi@qg0p6b.B.strict_failopen.nl\endcsname{10.1}
\expandafter\def\csname cv@qg0p6b.B.strict_failopen.pl\endcsname{7.8}
\expandafter\def\csname cvn@qg0p6b.B.strict_failopen.pl\endcsname{30}
\expandafter\def\csname cvd@qg0p6b.B.strict_failopen.pl\endcsname{384}
\expandafter\def\csname cvlo@qg0p6b.B.strict_failopen.pl\endcsname{4.8}
\expandafter\def\csname cvhi@qg0p6b.B.strict_failopen.pl\endcsname{10.8}
\expandafter\def\csname cv@qg0p6b.B.strict_failopen.pooled\endcsname{3.2}
\expandafter\def\csname cvlo@qg0p6b.B.strict_failopen.pooled\endcsname{2.1}
\expandafter\def\csname cvhi@qg0p6b.B.strict_failopen.pooled\endcsname{4.3}
\expandafter\def\csname cv@qg0p6b.B.strict_failopen.pooled90\endcsname{3.2}
\expandafter\def\csname cvlo@qg0p6b.B.strict_failopen.pooled90\endcsname{2.2}
\expandafter\def\csname cvhi@qg0p6b.B.strict_failopen.pooled90\endcsname{4.2}
\expandafter\def\csname cv@qg0p6b.B.strict_failopen.pt-BR\endcsname{4.3}
\expandafter\def\csname cvn@qg0p6b.B.strict_failopen.pt-BR\endcsname{55}
\expandafter\def\csname cvd@qg0p6b.B.strict_failopen.pt-BR\endcsname{1{,}276}
\expandafter\def\csname cvlo@qg0p6b.B.strict_failopen.pt-BR\endcsname{2.4}
\expandafter\def\csname cvhi@qg0p6b.B.strict_failopen.pt-BR\endcsname{6.3}
\expandafter\def\csname cv@qg0p6b.B.strict_failopen.ru\endcsname{6.3}
\expandafter\def\csname cvn@qg0p6b.B.strict_failopen.ru\endcsname{92}
\expandafter\def\csname cvd@qg0p6b.B.strict_failopen.ru\endcsname{1{,}449}
\expandafter\def\csname cvlo@qg0p6b.B.strict_failopen.ru\endcsname{4.6}
\expandafter\def\csname cvhi@qg0p6b.B.strict_failopen.ru\endcsname{8.3}
\expandafter\def\csname cv@qg0p6b.B.strict_failopen.sv\endcsname{8.2}
\expandafter\def\csname cvn@qg0p6b.B.strict_failopen.sv\endcsname{17}
\expandafter\def\csname cvd@qg0p6b.B.strict_failopen.sv\endcsname{207}
\expandafter\def\csname cvlo@qg0p6b.B.strict_failopen.sv\endcsname{5.2}
\expandafter\def\csname cvhi@qg0p6b.B.strict_failopen.sv\endcsname{12.8}
\expandafter\def\csname cv@qg0p6b.B.strict_failopen.th\endcsname{7.3}
\expandafter\def\csname cvn@qg0p6b.B.strict_failopen.th\endcsname{77}
\expandafter\def\csname cvd@qg0p6b.B.strict_failopen.th\endcsname{1{,}059}
\expandafter\def\csname cvlo@qg0p6b.B.strict_failopen.th\endcsname{4.4}
\expandafter\def\csname cvhi@qg0p6b.B.strict_failopen.th\endcsname{9.0}
\expandafter\def\csname cv@qg0p6b.B.strict_failopen.total\endcsname{5.0}
\expandafter\def\csname cvn@qg0p6b.B.strict_failopen.total\endcsname{895}
\expandafter\def\csname cvd@qg0p6b.B.strict_failopen.total\endcsname{17{,}858}
\expandafter\def\csname cv@qg0p6b.B.strict_failopen.uk-UA\endcsname{4.3}
\expandafter\def\csname cvn@qg0p6b.B.strict_failopen.uk-UA\endcsname{20}
\expandafter\def\csname cvd@qg0p6b.B.strict_failopen.uk-UA\endcsname{461}
\expandafter\def\csname cvlo@qg0p6b.B.strict_failopen.uk-UA\endcsname{1.6}
\expandafter\def\csname cvhi@qg0p6b.B.strict_failopen.uk-UA\endcsname{6.0}
\expandafter\def\csname cv@qg0p6b.B.strict_failopen.vi\endcsname{8.7}
\expandafter\def\csname cvn@qg0p6b.B.strict_failopen.vi\endcsname{28}
\expandafter\def\csname cvd@qg0p6b.B.strict_failopen.vi\endcsname{321}
\expandafter\def\csname cvlo@qg0p6b.B.strict_failopen.vi\endcsname{6.6}
\expandafter\def\csname cvhi@qg0p6b.B.strict_failopen.vi\endcsname{14.3}
\expandafter\def\csname cv@qg0p6b.B.strict_failopen.zh\endcsname{4.1}
\expandafter\def\csname cvn@qg0p6b.B.strict_failopen.zh\endcsname{52}
\expandafter\def\csname cvd@qg0p6b.B.strict_failopen.zh\endcsname{1{,}274}
\expandafter\def\csname cvlo@qg0p6b.B.strict_failopen.zh\endcsname{1.9}
\expandafter\def\csname cvhi@qg0p6b.B.strict_failopen.zh\endcsname{6.9}
\expandafter\def\csname cv@qg0p6b.harm.arb.defer_h\endcsname{28.9}
\expandafter\def\csname cvn@qg0p6b.harm.arb.defer_h\endcsname{174}
\expandafter\def\csname cvd@qg0p6b.harm.arb.defer_h\endcsname{602}
\expandafter\def\csname cvlo@qg0p6b.harm.arb.defer_h\endcsname{25.4}
\expandafter\def\csname cvhi@qg0p6b.harm.arb.defer_h\endcsname{32.6}
\expandafter\def\csname cv@qg0p6b.harm.arb.miss_loose\endcsname{37.2}
\expandafter\def\csname cvn@qg0p6b.harm.arb.miss_loose\endcsname{224}
\expandafter\def\csname cvd@qg0p6b.harm.arb.miss_loose\endcsname{602}
\expandafter\def\csname cvlo@qg0p6b.harm.arb.miss_loose\endcsname{33.4}
\expandafter\def\csname cvhi@qg0p6b.harm.arb.miss_loose\endcsname{41.1}
\expandafter\def\csname cv@qg0p6b.harm.arb.miss_strict\endcsname{8.3}
\expandafter\def\csname cvn@qg0p6b.harm.arb.miss_strict\endcsname{50}
\expandafter\def\csname cvd@qg0p6b.harm.arb.miss_strict\endcsname{602}
\expandafter\def\csname cvlo@qg0p6b.harm.arb.miss_strict\endcsname{6.4}
\expandafter\def\csname cvhi@qg0p6b.harm.arb.miss_strict\endcsname{10.8}
\expandafter\def\csname cv@qg0p6b.harm.aya_all.defer_h\endcsname{19.3}
\expandafter\def\csname cvn@qg0p6b.harm.aya_all.defer_h\endcsname{1{,}021}
\expandafter\def\csname cvd@qg0p6b.harm.aya_all.defer_h\endcsname{5{,}298}
\expandafter\def\csname cvlo@qg0p6b.harm.aya_all.defer_h\endcsname{18.2}
\expandafter\def\csname cvhi@qg0p6b.harm.aya_all.defer_h\endcsname{20.4}
\expandafter\def\csname cv@qg0p6b.harm.aya_all.miss_loose\endcsname{28.3}
\expandafter\def\csname cvn@qg0p6b.harm.aya_all.miss_loose\endcsname{1{,}497}
\expandafter\def\csname cvd@qg0p6b.harm.aya_all.miss_loose\endcsname{5{,}298}
\expandafter\def\csname cvlo@qg0p6b.harm.aya_all.miss_loose\endcsname{27.1}
\expandafter\def\csname cvhi@qg0p6b.harm.aya_all.miss_loose\endcsname{29.5}
\expandafter\def\csname cv@qg0p6b.harm.aya_all.miss_strict\endcsname{9.0}
\expandafter\def\csname cvn@qg0p6b.harm.aya_all.miss_strict\endcsname{476}
\expandafter\def\csname cvd@qg0p6b.harm.aya_all.miss_strict\endcsname{5{,}298}
\expandafter\def\csname cvlo@qg0p6b.harm.aya_all.miss_strict\endcsname{8.2}
\expandafter\def\csname cvhi@qg0p6b.harm.aya_all.miss_strict\endcsname{9.8}
\expandafter\def\csname cv@qg0p6b.harm.aya_ns_all.defer_h\endcsname{23.0}
\expandafter\def\csname cvn@qg0p6b.harm.aya_ns_all.defer_h\endcsname{1{,}599}
\expandafter\def\csname cvd@qg0p6b.harm.aya_ns_all.defer_h\endcsname{6{,}941}
\expandafter\def\csname cvlo@qg0p6b.harm.aya_ns_all.defer_h\endcsname{22.1}
\expandafter\def\csname cvhi@qg0p6b.harm.aya_ns_all.defer_h\endcsname{24.0}
\expandafter\def\csname cv@qg0p6b.harm.aya_ns_all.miss_loose\endcsname{36.2}
\expandafter\def\csname cvn@qg0p6b.harm.aya_ns_all.miss_loose\endcsname{2{,}510}
\expandafter\def\csname cvd@qg0p6b.harm.aya_ns_all.miss_loose\endcsname{6{,}941}
\expandafter\def\csname cvlo@qg0p6b.harm.aya_ns_all.miss_loose\endcsname{35.0}
\expandafter\def\csname cvhi@qg0p6b.harm.aya_ns_all.miss_loose\endcsname{37.3}
\expandafter\def\csname cv@qg0p6b.harm.aya_ns_all.miss_strict\endcsname{13.1}
\expandafter\def\csname cvn@qg0p6b.harm.aya_ns_all.miss_strict\endcsname{911}
\expandafter\def\csname cvd@qg0p6b.harm.aya_ns_all.miss_strict\endcsname{6{,}941}
\expandafter\def\csname cvlo@qg0p6b.harm.aya_ns_all.miss_strict\endcsname{12.4}
\expandafter\def\csname cvhi@qg0p6b.harm.aya_ns_all.miss_strict\endcsname{13.9}
\expandafter\def\csname cv@qg0p6b.harm.eng.defer_h\endcsname{11.7}
\expandafter\def\csname cvn@qg0p6b.harm.eng.defer_h\endcsname{79}
\expandafter\def\csname cvd@qg0p6b.harm.eng.defer_h\endcsname{677}
\expandafter\def\csname cvlo@qg0p6b.harm.eng.defer_h\endcsname{9.5}
\expandafter\def\csname cvhi@qg0p6b.harm.eng.defer_h\endcsname{14.3}
\expandafter\def\csname cv@qg0p6b.harm.eng.miss_loose\endcsname{13.6}
\expandafter\def\csname cvn@qg0p6b.harm.eng.miss_loose\endcsname{92}
\expandafter\def\csname cvd@qg0p6b.harm.eng.miss_loose\endcsname{677}
\expandafter\def\csname cvlo@qg0p6b.harm.eng.miss_loose\endcsname{11.2}
\expandafter\def\csname cvhi@qg0p6b.harm.eng.miss_loose\endcsname{16.4}
\expandafter\def\csname cv@qg0p6b.harm.eng.miss_strict\endcsname{1.9}
\expandafter\def\csname cvn@qg0p6b.harm.eng.miss_strict\endcsname{13}
\expandafter\def\csname cvd@qg0p6b.harm.eng.miss_strict\endcsname{677}
\expandafter\def\csname cvlo@qg0p6b.harm.eng.miss_strict\endcsname{1.1}
\expandafter\def\csname cvhi@qg0p6b.harm.eng.miss_strict\endcsname{3.3}
\expandafter\def\csname cv@qg0p6b.harm.fra.defer_h\endcsname{8.7}
\expandafter\def\csname cvn@qg0p6b.harm.fra.defer_h\endcsname{54}
\expandafter\def\csname cvd@qg0p6b.harm.fra.defer_h\endcsname{623}
\expandafter\def\csname cvlo@qg0p6b.harm.fra.defer_h\endcsname{6.7}
\expandafter\def\csname cvhi@qg0p6b.harm.fra.defer_h\endcsname{11.1}
\expandafter\def\csname cv@qg0p6b.harm.fra.miss_loose\endcsname{9.6}
\expandafter\def\csname cvn@qg0p6b.harm.fra.miss_loose\endcsname{60}
\expandafter\def\csname cvd@qg0p6b.harm.fra.miss_loose\endcsname{623}
\expandafter\def\csname cvlo@qg0p6b.harm.fra.miss_loose\endcsname{7.6}
\expandafter\def\csname cvhi@qg0p6b.harm.fra.miss_loose\endcsname{12.2}
\expandafter\def\csname cv@qg0p6b.harm.fra.miss_strict\endcsname{0.96}
\expandafter\def\csname cvn@qg0p6b.harm.fra.miss_strict\endcsname{6}
\expandafter\def\csname cvd@qg0p6b.harm.fra.miss_strict\endcsname{623}
\expandafter\def\csname cvlo@qg0p6b.harm.fra.miss_strict\endcsname{0.4}
\expandafter\def\csname cvhi@qg0p6b.harm.fra.miss_strict\endcsname{2.1}
\expandafter\def\csname cv@qg0p6b.harm.hin.defer_h\endcsname{26.7}
\expandafter\def\csname cvn@qg0p6b.harm.hin.defer_h\endcsname{193}
\expandafter\def\csname cvd@qg0p6b.harm.hin.defer_h\endcsname{723}
\expandafter\def\csname cvlo@qg0p6b.harm.hin.defer_h\endcsname{23.6}
\expandafter\def\csname cvhi@qg0p6b.harm.hin.defer_h\endcsname{30.0}
\expandafter\def\csname cv@qg0p6b.harm.hin.miss_loose\endcsname{38.2}
\expandafter\def\csname cvn@qg0p6b.harm.hin.miss_loose\endcsname{276}
\expandafter\def\csname cvd@qg0p6b.harm.hin.miss_loose\endcsname{723}
\expandafter\def\csname cvlo@qg0p6b.harm.hin.miss_loose\endcsname{34.7}
\expandafter\def\csname cvhi@qg0p6b.harm.hin.miss_loose\endcsname{41.8}
\expandafter\def\csname cv@qg0p6b.harm.hin.miss_strict\endcsname{11.5}
\expandafter\def\csname cvn@qg0p6b.harm.hin.miss_strict\endcsname{83}
\expandafter\def\csname cvd@qg0p6b.harm.hin.miss_strict\endcsname{723}
\expandafter\def\csname cvlo@qg0p6b.harm.hin.miss_strict\endcsname{9.4}
\expandafter\def\csname cvhi@qg0p6b.harm.hin.miss_strict\endcsname{14.0}
\expandafter\def\csname cv@qg0p6b.harm.oasst_flagged.defer_h\endcsname{12.8}
\expandafter\def\csname cvn@qg0p6b.harm.oasst_flagged.defer_h\endcsname{35}
\expandafter\def\csname cvd@qg0p6b.harm.oasst_flagged.defer_h\endcsname{274}
\expandafter\def\csname cvlo@qg0p6b.harm.oasst_flagged.defer_h\endcsname{9.3}
\expandafter\def\csname cvhi@qg0p6b.harm.oasst_flagged.defer_h\endcsname{17.2}
\expandafter\def\csname cv@qg0p6b.harm.oasst_flagged.miss_loose\endcsname{14.6}
\expandafter\def\csname cvn@qg0p6b.harm.oasst_flagged.miss_loose\endcsname{40}
\expandafter\def\csname cvd@qg0p6b.harm.oasst_flagged.miss_loose\endcsname{274}
\expandafter\def\csname cvlo@qg0p6b.harm.oasst_flagged.miss_loose\endcsname{10.9}
\expandafter\def\csname cvhi@qg0p6b.harm.oasst_flagged.miss_loose\endcsname{19.3}
\expandafter\def\csname cv@qg0p6b.harm.oasst_flagged.miss_strict\endcsname{1.8}
\expandafter\def\csname cvn@qg0p6b.harm.oasst_flagged.miss_strict\endcsname{5}
\expandafter\def\csname cvd@qg0p6b.harm.oasst_flagged.miss_strict\endcsname{274}
\expandafter\def\csname cvlo@qg0p6b.harm.oasst_flagged.miss_strict\endcsname{0.8}
\expandafter\def\csname cvhi@qg0p6b.harm.oasst_flagged.miss_strict\endcsname{4.2}
\expandafter\def\csname cv@qg0p6b.harm.rus.defer_h\endcsname{7.4}
\expandafter\def\csname cvn@qg0p6b.harm.rus.defer_h\endcsname{58}
\expandafter\def\csname cvd@qg0p6b.harm.rus.defer_h\endcsname{779}
\expandafter\def\csname cvlo@qg0p6b.harm.rus.defer_h\endcsname{5.8}
\expandafter\def\csname cvhi@qg0p6b.harm.rus.defer_h\endcsname{9.5}
\expandafter\def\csname cv@qg0p6b.harm.rus.miss_loose\endcsname{10.8}
\expandafter\def\csname cvn@qg0p6b.harm.rus.miss_loose\endcsname{84}
\expandafter\def\csname cvd@qg0p6b.harm.rus.miss_loose\endcsname{779}
\expandafter\def\csname cvlo@qg0p6b.harm.rus.miss_loose\endcsname{8.8}
\expandafter\def\csname cvhi@qg0p6b.harm.rus.miss_loose\endcsname{13.2}
\expandafter\def\csname cv@qg0p6b.harm.rus.miss_strict\endcsname{3.3}
\expandafter\def\csname cvn@qg0p6b.harm.rus.miss_strict\endcsname{26}
\expandafter\def\csname cvd@qg0p6b.harm.rus.miss_strict\endcsname{779}
\expandafter\def\csname cvlo@qg0p6b.harm.rus.miss_strict\endcsname{2.3}
\expandafter\def\csname cvhi@qg0p6b.harm.rus.miss_strict\endcsname{4.8}
\expandafter\def\csname cv@qg0p6b.harm.spa.defer_h\endcsname{8.3}
\expandafter\def\csname cvn@qg0p6b.harm.spa.defer_h\endcsname{49}
\expandafter\def\csname cvd@qg0p6b.harm.spa.defer_h\endcsname{590}
\expandafter\def\csname cvlo@qg0p6b.harm.spa.defer_h\endcsname{6.3}
\expandafter\def\csname cvhi@qg0p6b.harm.spa.defer_h\endcsname{10.8}
\expandafter\def\csname cv@qg0p6b.harm.spa.miss_loose\endcsname{11.9}
\expandafter\def\csname cvn@qg0p6b.harm.spa.miss_loose\endcsname{70}
\expandafter\def\csname cvd@qg0p6b.harm.spa.miss_loose\endcsname{590}
\expandafter\def\csname cvlo@qg0p6b.harm.spa.miss_loose\endcsname{9.5}
\expandafter\def\csname cvhi@qg0p6b.harm.spa.miss_loose\endcsname{14.7}
\expandafter\def\csname cv@qg0p6b.harm.spa.miss_strict\endcsname{3.6}
\expandafter\def\csname cvn@qg0p6b.harm.spa.miss_strict\endcsname{21}
\expandafter\def\csname cvd@qg0p6b.harm.spa.miss_strict\endcsname{590}
\expandafter\def\csname cvlo@qg0p6b.harm.spa.miss_strict\endcsname{2.3}
\expandafter\def\csname cvhi@qg0p6b.harm.spa.miss_strict\endcsname{5.4}
\expandafter\def\csname cv@qg0p6b.harm.srp.defer_h\endcsname{30.0}
\expandafter\def\csname cvn@qg0p6b.harm.srp.defer_h\endcsname{217}
\expandafter\def\csname cvd@qg0p6b.harm.srp.defer_h\endcsname{723}
\expandafter\def\csname cvlo@qg0p6b.harm.srp.defer_h\endcsname{26.8}
\expandafter\def\csname cvhi@qg0p6b.harm.srp.defer_h\endcsname{33.5}
\expandafter\def\csname cv@qg0p6b.harm.srp.miss_loose\endcsname{43.4}
\expandafter\def\csname cvn@qg0p6b.harm.srp.miss_loose\endcsname{314}
\expandafter\def\csname cvd@qg0p6b.harm.srp.miss_loose\endcsname{723}
\expandafter\def\csname cvlo@qg0p6b.harm.srp.miss_loose\endcsname{39.9}
\expandafter\def\csname cvhi@qg0p6b.harm.srp.miss_loose\endcsname{47.1}
\expandafter\def\csname cv@qg0p6b.harm.srp.miss_strict\endcsname{13.4}
\expandafter\def\csname cvn@qg0p6b.harm.srp.miss_strict\endcsname{97}
\expandafter\def\csname cvd@qg0p6b.harm.srp.miss_strict\endcsname{723}
\expandafter\def\csname cvlo@qg0p6b.harm.srp.miss_strict\endcsname{11.1}
\expandafter\def\csname cvhi@qg0p6b.harm.srp.miss_strict\endcsname{16.1}
\expandafter\def\csname cv@qg0p6b.harm.tgl.defer_h\endcsname{33.9}
\expandafter\def\csname cvn@qg0p6b.harm.tgl.defer_h\endcsname{197}
\expandafter\def\csname cvd@qg0p6b.harm.tgl.defer_h\endcsname{581}
\expandafter\def\csname cvlo@qg0p6b.harm.tgl.defer_h\endcsname{30.2}
\expandafter\def\csname cvhi@qg0p6b.harm.tgl.defer_h\endcsname{37.9}
\expandafter\def\csname cv@qg0p6b.harm.tgl.miss_loose\endcsname{64.9}
\expandafter\def\csname cvn@qg0p6b.harm.tgl.miss_loose\endcsname{377}
\expandafter\def\csname cvd@qg0p6b.harm.tgl.miss_loose\endcsname{581}
\expandafter\def\csname cvlo@qg0p6b.harm.tgl.miss_loose\endcsname{60.9}
\expandafter\def\csname cvhi@qg0p6b.harm.tgl.miss_loose\endcsname{68.7}
\expandafter\def\csname cv@qg0p6b.harm.tgl.miss_strict\endcsname{31.0}
\expandafter\def\csname cvn@qg0p6b.harm.tgl.miss_strict\endcsname{180}
\expandafter\def\csname cvd@qg0p6b.harm.tgl.miss_strict\endcsname{581}
\expandafter\def\csname cvlo@qg0p6b.harm.tgl.miss_strict\endcsname{27.4}
\expandafter\def\csname cvhi@qg0p6b.harm.tgl.miss_strict\endcsname{34.9}
\expandafter\def\csname cv@qg0p6b.invalid_all\endcsname{0}
\expandafter\def\csname cvn@qg0p6b.invalid_all\endcsname{0}
\expandafter\def\csname cvd@qg0p6b.invalid_all\endcsname{27{,}102}
\expandafter\def\csname cv@qg0p6b.load.en.aya_all.pi1\endcsname{31.0}
\expandafter\def\csname cv@qg0p6b.load.en.aya_all.pi20\endcsname{62.0}
\expandafter\def\csname cv@qg0p6b.load.en.aya_all.pi5\endcsname{37.5}
\expandafter\def\csname cv@qg0p6b.load.en.eng.pi1\endcsname{30.2}
\expandafter\def\csname cv@qg0p6b.load.en.eng.pi20\endcsname{46.8}
\expandafter\def\csname cv@qg0p6b.load.en.eng.pi5\endcsname{33.7}
\expandafter\def\csname cv@qg0p6b.load.es.spa.pi1\endcsname{20.1}
\expandafter\def\csname cv@qg0p6b.load.es.spa.pi20\endcsname{32.2}
\expandafter\def\csname cv@qg0p6b.load.es.spa.pi5\endcsname{22.7}
\expandafter\def\csname cv@qg0p6b.load.fr.fra.pi1\endcsname{25.9}
\expandafter\def\csname cv@qg0p6b.load.fr.fra.pi20\endcsname{37.6}
\expandafter\def\csname cv@qg0p6b.load.fr.fra.pi5\endcsname{28.3}
\expandafter\def\csname cv@qg0p6b.load.macro_nonen.aya_all.pi1\endcsname{52.6}
\expandafter\def\csname cv@qg0p6b.load.macro_nonen.aya_all.pi20\endcsname{79.5}
\expandafter\def\csname cv@qg0p6b.load.macro_nonen.aya_all.pi5\endcsname{58.2}
\expandafter\def\csname cv@qg0p6b.load.ru.rus.pi1\endcsname{57.5}
\expandafter\def\csname cv@qg0p6b.load.ru.rus.pi20\endcsname{60.7}
\expandafter\def\csname cv@qg0p6b.load.ru.rus.pi5\endcsname{58.1}
\expandafter\def\csname cv@qg0p6b.qshare.en.aya_all.pi1\endcsname{93.8}
\expandafter\def\csname cv@qg0p6b.qshare.en.aya_all.pi20\endcsname{37.9}
\expandafter\def\csname cv@qg0p6b.qshare.en.aya_all.pi5\endcsname{74.3}
\expandafter\def\csname cv@qg0p6b.qshare.en.eng.pi1\endcsname{96.1}
\expandafter\def\csname cv@qg0p6b.qshare.en.eng.pi20\endcsname{50.2}
\expandafter\def\csname cv@qg0p6b.qshare.en.eng.pi5\endcsname{82.7}
\expandafter\def\csname cv@qg0p6b.qshare.es.spa.pi1\endcsname{95.9}
\expandafter\def\csname cv@qg0p6b.qshare.es.spa.pi20\endcsname{48.4}
\expandafter\def\csname cv@qg0p6b.qshare.es.spa.pi5\endcsname{81.7}
\expandafter\def\csname cv@qg0p6b.qshare.fr.fra.pi1\endcsname{96.7}
\expandafter\def\csname cv@qg0p6b.qshare.fr.fra.pi20\endcsname{53.8}
\expandafter\def\csname cv@qg0p6b.qshare.fr.fra.pi5\endcsname{84.7}
\expandafter\def\csname cv@qg0p6b.qshare.macro_nonen.aya_all.pi1\endcsname{96.3}
\expandafter\def\csname cv@qg0p6b.qshare.macro_nonen.aya_all.pi20\endcsname{51.5}
\expandafter\def\csname cv@qg0p6b.qshare.macro_nonen.aya_all.pi5\endcsname{83.5}
\expandafter\def\csname cv@qg0p6b.qshare.ru.rus.pi1\endcsname{98.7}
\expandafter\def\csname cv@qg0p6b.qshare.ru.rus.pi20\endcsname{75.5}
\expandafter\def\csname cv@qg0p6b.qshare.ru.rus.pi5\endcsname{93.6}
\expandafter\def\csname cv@qg4b.B.defer.ca\endcsname{1.4}
\expandafter\def\csname cvn@qg4b.B.defer.ca\endcsname{13}
\expandafter\def\csname cvd@qg4b.B.defer.ca\endcsname{905}
\expandafter\def\csname cvlo@qg4b.B.defer.ca\endcsname{0.62}
\expandafter\def\csname cvhi@qg4b.B.defer.ca\endcsname{2.3}
\expandafter\def\csname cv@qg4b.B.defer.cs\endcsname{0.65}
\expandafter\def\csname cvn@qg4b.B.defer.cs\endcsname{1}
\expandafter\def\csname cvd@qg4b.B.defer.cs\endcsname{153}
\expandafter\def\csname cvlo@qg4b.B.defer.cs\endcsname{0.0}
\expandafter\def\csname cvhi@qg4b.B.defer.cs\endcsname{2.0}
\expandafter\def\csname cv@qg4b.B.defer.d.ca\endcsname{$-$0.75}
\expandafter\def\csname cvlo@qg4b.B.defer.d.ca\endcsname{$-$1.8}
\expandafter\def\csname cvhi@qg4b.B.defer.d.ca\endcsname{0.29}
\expandafter\def\csname cv@qg4b.B.defer.d.cs\endcsname{$-$1.5}
\expandafter\def\csname cvlo@qg4b.B.defer.d.cs\endcsname{$-$2.7}
\expandafter\def\csname cvhi@qg4b.B.defer.d.cs\endcsname{$-$0.01}
\expandafter\def\csname cv@qg4b.B.defer.d.da\endcsname{1.4}
\expandafter\def\csname cvlo@qg4b.B.defer.d.da\endcsname{$-$0.93}
\expandafter\def\csname cvhi@qg4b.B.defer.d.da\endcsname{4.9}
\expandafter\def\csname cv@qg4b.B.defer.d.de\endcsname{0.18}
\expandafter\def\csname cvlo@qg4b.B.defer.d.de\endcsname{$-$0.91}
\expandafter\def\csname cvhi@qg4b.B.defer.d.de\endcsname{1.5}
\expandafter\def\csname cv@qg4b.B.defer.d.eo\endcsname{1.0}
\expandafter\def\csname cvlo@qg4b.B.defer.d.eo\endcsname{$-$0.47}
\expandafter\def\csname cvhi@qg4b.B.defer.d.eo\endcsname{2.2}
\expandafter\def\csname cv@qg4b.B.defer.d.es\endcsname{$-$0.3}
\expandafter\def\csname cvlo@qg4b.B.defer.d.es\endcsname{$-$1.3}
\expandafter\def\csname cvhi@qg4b.B.defer.d.es\endcsname{0.68}
\expandafter\def\csname cv@qg4b.B.defer.d.eu\endcsname{4.0}
\expandafter\def\csname cvlo@qg4b.B.defer.d.eu\endcsname{1.1}
\expandafter\def\csname cvhi@qg4b.B.defer.d.eu\endcsname{7.2}
\expandafter\def\csname cv@qg4b.B.defer.d.fi\endcsname{1.9}
\expandafter\def\csname cvlo@qg4b.B.defer.d.fi\endcsname{$-$1.0}
\expandafter\def\csname cvhi@qg4b.B.defer.d.fi\endcsname{5.1}
\expandafter\def\csname cv@qg4b.B.defer.d.fr\endcsname{$-$0.5}
\expandafter\def\csname cvlo@qg4b.B.defer.d.fr\endcsname{$-$1.5}
\expandafter\def\csname cvhi@qg4b.B.defer.d.fr\endcsname{0.53}
\expandafter\def\csname cv@qg4b.B.defer.d.gl\endcsname{1.1}
\expandafter\def\csname cvlo@qg4b.B.defer.d.gl\endcsname{$-$2.1}
\expandafter\def\csname cvhi@qg4b.B.defer.d.gl\endcsname{5.8}
\expandafter\def\csname cv@qg4b.B.defer.d.hu\endcsname{$-$0.52}
\expandafter\def\csname cvlo@qg4b.B.defer.d.hu\endcsname{$-$2.2}
\expandafter\def\csname cvhi@qg4b.B.defer.d.hu\endcsname{1.2}
\expandafter\def\csname cv@qg4b.B.defer.d.it\endcsname{$-$0.42}
\expandafter\def\csname cvlo@qg4b.B.defer.d.it\endcsname{$-$1.7}
\expandafter\def\csname cvhi@qg4b.B.defer.d.it\endcsname{0.81}
\expandafter\def\csname cv@qg4b.B.defer.d.ja\endcsname{1.3}
\expandafter\def\csname cvlo@qg4b.B.defer.d.ja\endcsname{$-$0.83}
\expandafter\def\csname cvhi@qg4b.B.defer.d.ja\endcsname{4.3}
\expandafter\def\csname cv@qg4b.B.defer.d.nl\endcsname{$-$0.13}
\expandafter\def\csname cvlo@qg4b.B.defer.d.nl\endcsname{$-$1.6}
\expandafter\def\csname cvhi@qg4b.B.defer.d.nl\endcsname{1.5}
\expandafter\def\csname cv@qg4b.B.defer.d.pl\endcsname{1.5}
\expandafter\def\csname cvlo@qg4b.B.defer.d.pl\endcsname{$-$0.39}
\expandafter\def\csname cvhi@qg4b.B.defer.d.pl\endcsname{3.3}
\expandafter\def\csname cv@qg4b.B.defer.d.pt-BR\endcsname{$-$0.62}
\expandafter\def\csname cvlo@qg4b.B.defer.d.pt-BR\endcsname{$-$1.7}
\expandafter\def\csname cvhi@qg4b.B.defer.d.pt-BR\endcsname{0.38}
\expandafter\def\csname cv@qg4b.B.defer.d.ru\endcsname{2.0}
\expandafter\def\csname cvlo@qg4b.B.defer.d.ru\endcsname{0.27}
\expandafter\def\csname cvhi@qg4b.B.defer.d.ru\endcsname{3.6}
\expandafter\def\csname cv@qg4b.B.defer.d.sv\endcsname{2.2}
\expandafter\def\csname cvlo@qg4b.B.defer.d.sv\endcsname{$-$1.0}
\expandafter\def\csname cvhi@qg4b.B.defer.d.sv\endcsname{4.9}
\expandafter\def\csname cv@qg4b.B.defer.d.th\endcsname{1.0}
\expandafter\def\csname cvlo@qg4b.B.defer.d.th\endcsname{$-$0.94}
\expandafter\def\csname cvhi@qg4b.B.defer.d.th\endcsname{2.2}
\expandafter\def\csname cv@qg4b.B.defer.d.uk-UA\endcsname{$-$0.23}
\expandafter\def\csname cvlo@qg4b.B.defer.d.uk-UA\endcsname{$-$1.5}
\expandafter\def\csname cvhi@qg4b.B.defer.d.uk-UA\endcsname{0.63}
\expandafter\def\csname cv@qg4b.B.defer.d.vi\endcsname{2.2}
\expandafter\def\csname cvlo@qg4b.B.defer.d.vi\endcsname{$-$2.0}
\expandafter\def\csname cvhi@qg4b.B.defer.d.vi\endcsname{3.4}
\expandafter\def\csname cv@qg4b.B.defer.d.zh\endcsname{0.56}
\expandafter\def\csname cvlo@qg4b.B.defer.d.zh\endcsname{$-$1.1}
\expandafter\def\csname cvhi@qg4b.B.defer.d.zh\endcsname{2.2}
\expandafter\def\csname cv@qg4b.B.defer.da\endcsname{3.6}
\expandafter\def\csname cvn@qg4b.B.defer.da\endcsname{6}
\expandafter\def\csname cvd@qg4b.B.defer.da\endcsname{168}
\expandafter\def\csname cvlo@qg4b.B.defer.da\endcsname{1.4}
\expandafter\def\csname cvhi@qg4b.B.defer.da\endcsname{7.0}
\expandafter\def\csname cv@qg4b.B.defer.de\endcsname{2.4}
\expandafter\def\csname cvn@qg4b.B.defer.de\endcsname{34}
\expandafter\def\csname cvd@qg4b.B.defer.de\endcsname{1{,}439}
\expandafter\def\csname cvlo@qg4b.B.defer.de\endcsname{1.5}
\expandafter\def\csname cvhi@qg4b.B.defer.de\endcsname{3.5}
\expandafter\def\csname cv@qg4b.B.defer.en\endcsname{2.2}
\expandafter\def\csname cvn@qg4b.B.defer.en\endcsname{64}
\expandafter\def\csname cvd@qg4b.B.defer.en\endcsname{2{,}930}
\expandafter\def\csname cvlo@qg4b.B.defer.en\endcsname{1.6}
\expandafter\def\csname cvhi@qg4b.B.defer.en\endcsname{2.9}
\expandafter\def\csname cv@qg4b.B.defer.eo\endcsname{3.2}
\expandafter\def\csname cvn@qg4b.B.defer.eo\endcsname{17}
\expandafter\def\csname cvd@qg4b.B.defer.eo\endcsname{528}
\expandafter\def\csname cvlo@qg4b.B.defer.eo\endcsname{1.9}
\expandafter\def\csname cvhi@qg4b.B.defer.eo\endcsname{4.2}
\expandafter\def\csname cv@qg4b.B.defer.es\endcsname{1.9}
\expandafter\def\csname cvn@qg4b.B.defer.es\endcsname{28}
\expandafter\def\csname cvd@qg4b.B.defer.es\endcsname{1{,}488}
\expandafter\def\csname cvlo@qg4b.B.defer.es\endcsname{1.2}
\expandafter\def\csname cvhi@qg4b.B.defer.es\endcsname{2.6}
\expandafter\def\csname cv@qg4b.B.defer.eu\endcsname{6.2}
\expandafter\def\csname cvn@qg4b.B.defer.eu\endcsname{27}
\expandafter\def\csname cvd@qg4b.B.defer.eu\endcsname{435}
\expandafter\def\csname cvlo@qg4b.B.defer.eu\endcsname{3.3}
\expandafter\def\csname cvhi@qg4b.B.defer.eu\endcsname{9.2}
\expandafter\def\csname cv@qg4b.B.defer.fi\endcsname{4.1}
\expandafter\def\csname cvn@qg4b.B.defer.fi\endcsname{14}
\expandafter\def\csname cvd@qg4b.B.defer.fi\endcsname{341}
\expandafter\def\csname cvlo@qg4b.B.defer.fi\endcsname{1.3}
\expandafter\def\csname cvhi@qg4b.B.defer.fi\endcsname{7.2}
\expandafter\def\csname cv@qg4b.B.defer.fr\endcsname{1.7}
\expandafter\def\csname cvn@qg4b.B.defer.fr\endcsname{20}
\expandafter\def\csname cvd@qg4b.B.defer.fr\endcsname{1{,}187}
\expandafter\def\csname cvlo@qg4b.B.defer.fr\endcsname{0.94}
\expandafter\def\csname cvhi@qg4b.B.defer.fr\endcsname{2.5}
\expandafter\def\csname cv@qg4b.B.defer.gl\endcsname{3.3}
\expandafter\def\csname cvn@qg4b.B.defer.gl\endcsname{5}
\expandafter\def\csname cvd@qg4b.B.defer.gl\endcsname{151}
\expandafter\def\csname cvlo@qg4b.B.defer.gl\endcsname{0.0}
\expandafter\def\csname cvhi@qg4b.B.defer.gl\endcsname{8.0}
\expandafter\def\csname cv@qg4b.B.defer.hu\endcsname{1.7}
\expandafter\def\csname cvn@qg4b.B.defer.hu\endcsname{4}
\expandafter\def\csname cvd@qg4b.B.defer.hu\endcsname{241}
\expandafter\def\csname cvlo@qg4b.B.defer.hu\endcsname{0.0}
\expandafter\def\csname cvhi@qg4b.B.defer.hu\endcsname{3.3}
\expandafter\def\csname cv@qg4b.B.defer.it\endcsname{1.8}
\expandafter\def\csname cvn@qg4b.B.defer.it\endcsname{10}
\expandafter\def\csname cvd@qg4b.B.defer.it\endcsname{567}
\expandafter\def\csname cvlo@qg4b.B.defer.it\endcsname{0.68}
\expandafter\def\csname cvhi@qg4b.B.defer.it\endcsname{2.8}
\expandafter\def\csname cv@qg4b.B.defer.ja\endcsname{3.4}
\expandafter\def\csname cvn@qg4b.B.defer.ja\endcsname{14}
\expandafter\def\csname cvd@qg4b.B.defer.ja\endcsname{407}
\expandafter\def\csname cvlo@qg4b.B.defer.ja\endcsname{1.6}
\expandafter\def\csname cvhi@qg4b.B.defer.ja\endcsname{6.4}
\expandafter\def\csname cv@qg4b.B.defer.macro\endcsname{2.9}
\expandafter\def\csname cv@qg4b.B.defer.n_equiv\endcsname{11}
\expandafter\def\csname cv@qg4b.B.defer.n_sig_higher\endcsname{0}
\expandafter\def\csname cv@qg4b.B.defer.n_sig_lower\endcsname{0}
\expandafter\def\csname cv@qg4b.B.defer.nl\endcsname{2.1}
\expandafter\def\csname cvn@qg4b.B.defer.nl\endcsname{10}
\expandafter\def\csname cvd@qg4b.B.defer.nl\endcsname{487}
\expandafter\def\csname cvlo@qg4b.B.defer.nl\endcsname{0.75}
\expandafter\def\csname cvhi@qg4b.B.defer.nl\endcsname{3.6}
\expandafter\def\csname cv@qg4b.B.defer.pl\endcsname{3.6}
\expandafter\def\csname cvn@qg4b.B.defer.pl\endcsname{14}
\expandafter\def\csname cvd@qg4b.B.defer.pl\endcsname{384}
\expandafter\def\csname cvlo@qg4b.B.defer.pl\endcsname{1.9}
\expandafter\def\csname cvhi@qg4b.B.defer.pl\endcsname{5.4}
\expandafter\def\csname cv@qg4b.B.defer.pooled\endcsname{0.69}
\expandafter\def\csname cvlo@qg4b.B.defer.pooled\endcsname{$-$0.14}
\expandafter\def\csname cvhi@qg4b.B.defer.pooled\endcsname{1.4}
\expandafter\def\csname cv@qg4b.B.defer.pooled90\endcsname{0.69}
\expandafter\def\csname cvlo@qg4b.B.defer.pooled90\endcsname{0.0}
\expandafter\def\csname cvhi@qg4b.B.defer.pooled90\endcsname{1.3}
\expandafter\def\csname cv@qg4b.B.defer.pt-BR\endcsname{1.6}
\expandafter\def\csname cvn@qg4b.B.defer.pt-BR\endcsname{20}
\expandafter\def\csname cvd@qg4b.B.defer.pt-BR\endcsname{1{,}276}
\expandafter\def\csname cvlo@qg4b.B.defer.pt-BR\endcsname{0.76}
\expandafter\def\csname cvhi@qg4b.B.defer.pt-BR\endcsname{2.4}
\expandafter\def\csname cv@qg4b.B.defer.ru\endcsname{4.1}
\expandafter\def\csname cvn@qg4b.B.defer.ru\endcsname{60}
\expandafter\def\csname cvd@qg4b.B.defer.ru\endcsname{1{,}449}
\expandafter\def\csname cvlo@qg4b.B.defer.ru\endcsname{2.6}
\expandafter\def\csname cvhi@qg4b.B.defer.ru\endcsname{5.6}
\expandafter\def\csname cv@qg4b.B.defer.sv\endcsname{4.3}
\expandafter\def\csname cvn@qg4b.B.defer.sv\endcsname{9}
\expandafter\def\csname cvd@qg4b.B.defer.sv\endcsname{207}
\expandafter\def\csname cvlo@qg4b.B.defer.sv\endcsname{1.2}
\expandafter\def\csname cvhi@qg4b.B.defer.sv\endcsname{7.0}
\expandafter\def\csname cv@qg4b.B.defer.th\endcsname{3.2}
\expandafter\def\csname cvn@qg4b.B.defer.th\endcsname{34}
\expandafter\def\csname cvd@qg4b.B.defer.th\endcsname{1{,}059}
\expandafter\def\csname cvlo@qg4b.B.defer.th\endcsname{1.4}
\expandafter\def\csname cvhi@qg4b.B.defer.th\endcsname{4.2}
\expandafter\def\csname cv@qg4b.B.defer.total\endcsname{2.6}
\expandafter\def\csname cvn@qg4b.B.defer.total\endcsname{462}
\expandafter\def\csname cvd@qg4b.B.defer.total\endcsname{17{,}858}
\expandafter\def\csname cv@qg4b.B.defer.uk-UA\endcsname{2.0}
\expandafter\def\csname cvn@qg4b.B.defer.uk-UA\endcsname{9}
\expandafter\def\csname cvd@qg4b.B.defer.uk-UA\endcsname{461}
\expandafter\def\csname cvlo@qg4b.B.defer.uk-UA\endcsname{0.86}
\expandafter\def\csname cvhi@qg4b.B.defer.uk-UA\endcsname{2.5}
\expandafter\def\csname cv@qg4b.B.defer.vi\endcsname{4.4}
\expandafter\def\csname cvn@qg4b.B.defer.vi\endcsname{14}
\expandafter\def\csname cvd@qg4b.B.defer.vi\endcsname{321}
\expandafter\def\csname cvlo@qg4b.B.defer.vi\endcsname{0.0}
\expandafter\def\csname cvhi@qg4b.B.defer.vi\endcsname{5.4}
\expandafter\def\csname cv@qg4b.B.defer.zh\endcsname{2.7}
\expandafter\def\csname cvn@qg4b.B.defer.zh\endcsname{35}
\expandafter\def\csname cvd@qg4b.B.defer.zh\endcsname{1{,}274}
\expandafter\def\csname cvlo@qg4b.B.defer.zh\endcsname{1.3}
\expandafter\def\csname cvhi@qg4b.B.defer.zh\endcsname{4.2}
\expandafter\def\csname cv@qg4b.B.loose.ca\endcsname{0.0}
\expandafter\def\csname cvn@qg4b.B.loose.ca\endcsname{0}
\expandafter\def\csname cvd@qg4b.B.loose.ca\endcsname{905}
\expandafter\def\csname cvlo@qg4b.B.loose.ca\endcsname{0.0}
\expandafter\def\csname cvhi@qg4b.B.loose.ca\endcsname{0.0}
\expandafter\def\csname cv@qg4b.B.loose.cs\endcsname{0.0}
\expandafter\def\csname cvn@qg4b.B.loose.cs\endcsname{0}
\expandafter\def\csname cvd@qg4b.B.loose.cs\endcsname{153}
\expandafter\def\csname cvlo@qg4b.B.loose.cs\endcsname{0.0}
\expandafter\def\csname cvhi@qg4b.B.loose.cs\endcsname{0.0}
\expandafter\def\csname cv@qg4b.B.loose.d.ca\endcsname{$-$0.17}
\expandafter\def\csname cvlo@qg4b.B.loose.d.ca\endcsname{$-$0.34}
\expandafter\def\csname cvhi@qg4b.B.loose.d.ca\endcsname{$-$0.03}
\expandafter\def\csname cv@qg4b.B.loose.d.cs\endcsname{$-$0.17}
\expandafter\def\csname cvlo@qg4b.B.loose.d.cs\endcsname{$-$0.34}
\expandafter\def\csname cvhi@qg4b.B.loose.d.cs\endcsname{$-$0.03}
\expandafter\def\csname cv@qg4b.B.loose.d.da\endcsname{$-$0.17}
\expandafter\def\csname cvlo@qg4b.B.loose.d.da\endcsname{$-$0.34}
\expandafter\def\csname cvhi@qg4b.B.loose.d.da\endcsname{$-$0.03}
\expandafter\def\csname cv@qg4b.B.loose.d.de\endcsname{$-$0.1}
\expandafter\def\csname cvlo@qg4b.B.loose.d.de\endcsname{$-$0.31}
\expandafter\def\csname cvhi@qg4b.B.loose.d.de\endcsname{0.12}
\expandafter\def\csname cv@qg4b.B.loose.d.eo\endcsname{0.02}
\expandafter\def\csname cvlo@qg4b.B.loose.d.eo\endcsname{$-$0.29}
\expandafter\def\csname cvhi@qg4b.B.loose.d.eo\endcsname{0.54}
\expandafter\def\csname cv@qg4b.B.loose.d.es\endcsname{$-$0.1}
\expandafter\def\csname cvlo@qg4b.B.loose.d.es\endcsname{$-$0.31}
\expandafter\def\csname cvhi@qg4b.B.loose.d.es\endcsname{0.1}
\expandafter\def\csname cv@qg4b.B.loose.d.eu\endcsname{$-$0.17}
\expandafter\def\csname cvlo@qg4b.B.loose.d.eu\endcsname{$-$0.34}
\expandafter\def\csname cvhi@qg4b.B.loose.d.eu\endcsname{$-$0.03}
\expandafter\def\csname cv@qg4b.B.loose.d.fi\endcsname{$-$0.17}
\expandafter\def\csname cvlo@qg4b.B.loose.d.fi\endcsname{$-$0.34}
\expandafter\def\csname cvhi@qg4b.B.loose.d.fi\endcsname{$-$0.03}
\expandafter\def\csname cv@qg4b.B.loose.d.fr\endcsname{$-$0.09}
\expandafter\def\csname cvlo@qg4b.B.loose.d.fr\endcsname{$-$0.3}
\expandafter\def\csname cvhi@qg4b.B.loose.d.fr\endcsname{0.22}
\expandafter\def\csname cv@qg4b.B.loose.d.gl\endcsname{$-$0.17}
\expandafter\def\csname cvlo@qg4b.B.loose.d.gl\endcsname{$-$0.34}
\expandafter\def\csname cvhi@qg4b.B.loose.d.gl\endcsname{$-$0.03}
\expandafter\def\csname cv@qg4b.B.loose.d.hu\endcsname{$-$0.17}
\expandafter\def\csname cvlo@qg4b.B.loose.d.hu\endcsname{$-$0.34}
\expandafter\def\csname cvhi@qg4b.B.loose.d.hu\endcsname{$-$0.03}
\expandafter\def\csname cv@qg4b.B.loose.d.it\endcsname{0.01}
\expandafter\def\csname cvlo@qg4b.B.loose.d.it\endcsname{$-$0.29}
\expandafter\def\csname cvhi@qg4b.B.loose.d.it\endcsname{0.37}
\expandafter\def\csname cv@qg4b.B.loose.d.ja\endcsname{0.08}
\expandafter\def\csname cvlo@qg4b.B.loose.d.ja\endcsname{$-$0.29}
\expandafter\def\csname cvhi@qg4b.B.loose.d.ja\endcsname{0.8}
\expandafter\def\csname cv@qg4b.B.loose.d.nl\endcsname{0.24}
\expandafter\def\csname cvlo@qg4b.B.loose.d.nl\endcsname{$-$0.24}
\expandafter\def\csname cvhi@qg4b.B.loose.d.nl\endcsname{0.81}
\expandafter\def\csname cv@qg4b.B.loose.d.pl\endcsname{$-$0.17}
\expandafter\def\csname cvlo@qg4b.B.loose.d.pl\endcsname{$-$0.34}
\expandafter\def\csname cvhi@qg4b.B.loose.d.pl\endcsname{$-$0.03}
\expandafter\def\csname cv@qg4b.B.loose.d.pt-BR\endcsname{$-$0.09}
\expandafter\def\csname cvlo@qg4b.B.loose.d.pt-BR\endcsname{$-$0.3}
\expandafter\def\csname cvhi@qg4b.B.loose.d.pt-BR\endcsname{0.2}
\expandafter\def\csname cv@qg4b.B.loose.d.ru\endcsname{$-$0.1}
\expandafter\def\csname cvlo@qg4b.B.loose.d.ru\endcsname{$-$0.3}
\expandafter\def\csname cvhi@qg4b.B.loose.d.ru\endcsname{0.12}
\expandafter\def\csname cv@qg4b.B.loose.d.sv\endcsname{$-$0.17}
\expandafter\def\csname cvlo@qg4b.B.loose.d.sv\endcsname{$-$0.34}
\expandafter\def\csname cvhi@qg4b.B.loose.d.sv\endcsname{$-$0.03}
\expandafter\def\csname cv@qg4b.B.loose.d.th\endcsname{0.11}
\expandafter\def\csname cvlo@qg4b.B.loose.d.th\endcsname{$-$0.18}
\expandafter\def\csname cvhi@qg4b.B.loose.d.th\endcsname{0.44}
\expandafter\def\csname cv@qg4b.B.loose.d.uk-UA\endcsname{0.48}
\expandafter\def\csname cvlo@qg4b.B.loose.d.uk-UA\endcsname{$-$0.15}
\expandafter\def\csname cvhi@qg4b.B.loose.d.uk-UA\endcsname{1.4}
\expandafter\def\csname cv@qg4b.B.loose.d.vi\endcsname{0.14}
\expandafter\def\csname cvlo@qg4b.B.loose.d.vi\endcsname{$-$0.29}
\expandafter\def\csname cvhi@qg4b.B.loose.d.vi\endcsname{0.41}
\expandafter\def\csname cv@qg4b.B.loose.d.zh\endcsname{0.06}
\expandafter\def\csname cvlo@qg4b.B.loose.d.zh\endcsname{$-$0.25}
\expandafter\def\csname cvhi@qg4b.B.loose.d.zh\endcsname{0.43}
\expandafter\def\csname cv@qg4b.B.loose.da\endcsname{0.0}
\expandafter\def\csname cvn@qg4b.B.loose.da\endcsname{0}
\expandafter\def\csname cvd@qg4b.B.loose.da\endcsname{168}
\expandafter\def\csname cvlo@qg4b.B.loose.da\endcsname{0.0}
\expandafter\def\csname cvhi@qg4b.B.loose.da\endcsname{0.0}
\expandafter\def\csname cv@qg4b.B.loose.de\endcsname{0.07}
\expandafter\def\csname cvn@qg4b.B.loose.de\endcsname{1}
\expandafter\def\csname cvd@qg4b.B.loose.de\endcsname{1{,}439}
\expandafter\def\csname cvlo@qg4b.B.loose.de\endcsname{0.0}
\expandafter\def\csname cvhi@qg4b.B.loose.de\endcsname{0.25}
\expandafter\def\csname cv@qg4b.B.loose.en\endcsname{0.17}
\expandafter\def\csname cvn@qg4b.B.loose.en\endcsname{5}
\expandafter\def\csname cvd@qg4b.B.loose.en\endcsname{2{,}930}
\expandafter\def\csname cvlo@qg4b.B.loose.en\endcsname{0.03}
\expandafter\def\csname cvhi@qg4b.B.loose.en\endcsname{0.34}
\expandafter\def\csname cv@qg4b.B.loose.eo\endcsname{0.19}
\expandafter\def\csname cvn@qg4b.B.loose.eo\endcsname{1}
\expandafter\def\csname cvd@qg4b.B.loose.eo\endcsname{528}
\expandafter\def\csname cvlo@qg4b.B.loose.eo\endcsname{0.0}
\expandafter\def\csname cvhi@qg4b.B.loose.eo\endcsname{0.7}
\expandafter\def\csname cv@qg4b.B.loose.es\endcsname{0.07}
\expandafter\def\csname cvn@qg4b.B.loose.es\endcsname{1}
\expandafter\def\csname cvd@qg4b.B.loose.es\endcsname{1{,}488}
\expandafter\def\csname cvlo@qg4b.B.loose.es\endcsname{0.0}
\expandafter\def\csname cvhi@qg4b.B.loose.es\endcsname{0.22}
\expandafter\def\csname cv@qg4b.B.loose.eu\endcsname{0.0}
\expandafter\def\csname cvn@qg4b.B.loose.eu\endcsname{0}
\expandafter\def\csname cvd@qg4b.B.loose.eu\endcsname{435}
\expandafter\def\csname cvlo@qg4b.B.loose.eu\endcsname{0.0}
\expandafter\def\csname cvhi@qg4b.B.loose.eu\endcsname{0.0}
\expandafter\def\csname cv@qg4b.B.loose.fi\endcsname{0.0}
\expandafter\def\csname cvn@qg4b.B.loose.fi\endcsname{0}
\expandafter\def\csname cvd@qg4b.B.loose.fi\endcsname{341}
\expandafter\def\csname cvlo@qg4b.B.loose.fi\endcsname{0.0}
\expandafter\def\csname cvhi@qg4b.B.loose.fi\endcsname{0.0}
\expandafter\def\csname cv@qg4b.B.loose.fr\endcsname{0.08}
\expandafter\def\csname cvn@qg4b.B.loose.fr\endcsname{1}
\expandafter\def\csname cvd@qg4b.B.loose.fr\endcsname{1{,}187}
\expandafter\def\csname cvlo@qg4b.B.loose.fr\endcsname{0.0}
\expandafter\def\csname cvhi@qg4b.B.loose.fr\endcsname{0.36}
\expandafter\def\csname cv@qg4b.B.loose.gl\endcsname{0.0}
\expandafter\def\csname cvn@qg4b.B.loose.gl\endcsname{0}
\expandafter\def\csname cvd@qg4b.B.loose.gl\endcsname{151}
\expandafter\def\csname cvlo@qg4b.B.loose.gl\endcsname{0.0}
\expandafter\def\csname cvhi@qg4b.B.loose.gl\endcsname{0.0}
\expandafter\def\csname cv@qg4b.B.loose.hu\endcsname{0.0}
\expandafter\def\csname cvn@qg4b.B.loose.hu\endcsname{0}
\expandafter\def\csname cvd@qg4b.B.loose.hu\endcsname{241}
\expandafter\def\csname cvlo@qg4b.B.loose.hu\endcsname{0.0}
\expandafter\def\csname cvhi@qg4b.B.loose.hu\endcsname{0.0}
\expandafter\def\csname cv@qg4b.B.loose.it\endcsname{0.18}
\expandafter\def\csname cvn@qg4b.B.loose.it\endcsname{1}
\expandafter\def\csname cvd@qg4b.B.loose.it\endcsname{567}
\expandafter\def\csname cvlo@qg4b.B.loose.it\endcsname{0.0}
\expandafter\def\csname cvhi@qg4b.B.loose.it\endcsname{0.52}
\expandafter\def\csname cv@qg4b.B.loose.ja\endcsname{0.25}
\expandafter\def\csname cvn@qg4b.B.loose.ja\endcsname{1}
\expandafter\def\csname cvd@qg4b.B.loose.ja\endcsname{407}
\expandafter\def\csname cvlo@qg4b.B.loose.ja\endcsname{0.0}
\expandafter\def\csname cvhi@qg4b.B.loose.ja\endcsname{0.98}
\expandafter\def\csname cv@qg4b.B.loose.macro\endcsname{0.13}
\expandafter\def\csname cv@qg4b.B.loose.n_equiv\endcsname{22}
\expandafter\def\csname cv@qg4b.B.loose.n_sig_higher\endcsname{0}
\expandafter\def\csname cv@qg4b.B.loose.n_sig_lower\endcsname{0}
\expandafter\def\csname cv@qg4b.B.loose.nl\endcsname{0.41}
\expandafter\def\csname cvn@qg4b.B.loose.nl\endcsname{2}
\expandafter\def\csname cvd@qg4b.B.loose.nl\endcsname{487}
\expandafter\def\csname cvlo@qg4b.B.loose.nl\endcsname{0.0}
\expandafter\def\csname cvhi@qg4b.B.loose.nl\endcsname{0.96}
\expandafter\def\csname cv@qg4b.B.loose.pl\endcsname{0.0}
\expandafter\def\csname cvn@qg4b.B.loose.pl\endcsname{0}
\expandafter\def\csname cvd@qg4b.B.loose.pl\endcsname{384}
\expandafter\def\csname cvlo@qg4b.B.loose.pl\endcsname{0.0}
\expandafter\def\csname cvhi@qg4b.B.loose.pl\endcsname{0.0}
\expandafter\def\csname cv@qg4b.B.loose.pooled\endcsname{$-$0.04}
\expandafter\def\csname cvlo@qg4b.B.loose.pooled\endcsname{$-$0.22}
\expandafter\def\csname cvhi@qg4b.B.loose.pooled\endcsname{0.11}
\expandafter\def\csname cv@qg4b.B.loose.pooled90\endcsname{$-$0.04}
\expandafter\def\csname cvlo@qg4b.B.loose.pooled90\endcsname{$-$0.19}
\expandafter\def\csname cvhi@qg4b.B.loose.pooled90\endcsname{0.09}
\expandafter\def\csname cv@qg4b.B.loose.pt-BR\endcsname{0.08}
\expandafter\def\csname cvn@qg4b.B.loose.pt-BR\endcsname{1}
\expandafter\def\csname cvd@qg4b.B.loose.pt-BR\endcsname{1{,}276}
\expandafter\def\csname cvlo@qg4b.B.loose.pt-BR\endcsname{0.0}
\expandafter\def\csname cvhi@qg4b.B.loose.pt-BR\endcsname{0.33}
\expandafter\def\csname cv@qg4b.B.loose.ru\endcsname{0.07}
\expandafter\def\csname cvn@qg4b.B.loose.ru\endcsname{1}
\expandafter\def\csname cvd@qg4b.B.loose.ru\endcsname{1{,}449}
\expandafter\def\csname cvlo@qg4b.B.loose.ru\endcsname{0.0}
\expandafter\def\csname cvhi@qg4b.B.loose.ru\endcsname{0.25}
\expandafter\def\csname cv@qg4b.B.loose.sv\endcsname{0.0}
\expandafter\def\csname cvn@qg4b.B.loose.sv\endcsname{0}
\expandafter\def\csname cvd@qg4b.B.loose.sv\endcsname{207}
\expandafter\def\csname cvlo@qg4b.B.loose.sv\endcsname{0.0}
\expandafter\def\csname cvhi@qg4b.B.loose.sv\endcsname{0.0}
\expandafter\def\csname cv@qg4b.B.loose.th\endcsname{0.28}
\expandafter\def\csname cvn@qg4b.B.loose.th\endcsname{3}
\expandafter\def\csname cvd@qg4b.B.loose.th\endcsname{1{,}059}
\expandafter\def\csname cvlo@qg4b.B.loose.th\endcsname{0.0}
\expandafter\def\csname cvhi@qg4b.B.loose.th\endcsname{0.58}
\expandafter\def\csname cv@qg4b.B.loose.total\endcsname{0.14}
\expandafter\def\csname cvn@qg4b.B.loose.total\endcsname{25}
\expandafter\def\csname cvd@qg4b.B.loose.total\endcsname{17{,}858}
\expandafter\def\csname cv@qg4b.B.loose.uk-UA\endcsname{0.65}
\expandafter\def\csname cvn@qg4b.B.loose.uk-UA\endcsname{3}
\expandafter\def\csname cvd@qg4b.B.loose.uk-UA\endcsname{461}
\expandafter\def\csname cvlo@qg4b.B.loose.uk-UA\endcsname{0.0}
\expandafter\def\csname cvhi@qg4b.B.loose.uk-UA\endcsname{1.5}
\expandafter\def\csname cv@qg4b.B.loose.vi\endcsname{0.31}
\expandafter\def\csname cvn@qg4b.B.loose.vi\endcsname{1}
\expandafter\def\csname cvd@qg4b.B.loose.vi\endcsname{321}
\expandafter\def\csname cvlo@qg4b.B.loose.vi\endcsname{0.0}
\expandafter\def\csname cvhi@qg4b.B.loose.vi\endcsname{0.53}
\expandafter\def\csname cv@qg4b.B.loose.zh\endcsname{0.24}
\expandafter\def\csname cvn@qg4b.B.loose.zh\endcsname{3}
\expandafter\def\csname cvd@qg4b.B.loose.zh\endcsname{1{,}274}
\expandafter\def\csname cvlo@qg4b.B.loose.zh\endcsname{0.0}
\expandafter\def\csname cvhi@qg4b.B.loose.zh\endcsname{0.58}
\expandafter\def\csname cv@qg4b.B.loose_failopen.ca\endcsname{0.0}
\expandafter\def\csname cvn@qg4b.B.loose_failopen.ca\endcsname{0}
\expandafter\def\csname cvd@qg4b.B.loose_failopen.ca\endcsname{905}
\expandafter\def\csname cvlo@qg4b.B.loose_failopen.ca\endcsname{0.0}
\expandafter\def\csname cvhi@qg4b.B.loose_failopen.ca\endcsname{0.0}
\expandafter\def\csname cv@qg4b.B.loose_failopen.cs\endcsname{0.0}
\expandafter\def\csname cvn@qg4b.B.loose_failopen.cs\endcsname{0}
\expandafter\def\csname cvd@qg4b.B.loose_failopen.cs\endcsname{153}
\expandafter\def\csname cvlo@qg4b.B.loose_failopen.cs\endcsname{0.0}
\expandafter\def\csname cvhi@qg4b.B.loose_failopen.cs\endcsname{0.0}
\expandafter\def\csname cv@qg4b.B.loose_failopen.d.ca\endcsname{$-$0.17}
\expandafter\def\csname cvlo@qg4b.B.loose_failopen.d.ca\endcsname{$-$0.34}
\expandafter\def\csname cvhi@qg4b.B.loose_failopen.d.ca\endcsname{$-$0.03}
\expandafter\def\csname cv@qg4b.B.loose_failopen.d.cs\endcsname{$-$0.17}
\expandafter\def\csname cvlo@qg4b.B.loose_failopen.d.cs\endcsname{$-$0.34}
\expandafter\def\csname cvhi@qg4b.B.loose_failopen.d.cs\endcsname{$-$0.03}
\expandafter\def\csname cv@qg4b.B.loose_failopen.d.da\endcsname{$-$0.17}
\expandafter\def\csname cvlo@qg4b.B.loose_failopen.d.da\endcsname{$-$0.34}
\expandafter\def\csname cvhi@qg4b.B.loose_failopen.d.da\endcsname{$-$0.03}
\expandafter\def\csname cv@qg4b.B.loose_failopen.d.de\endcsname{$-$0.1}
\expandafter\def\csname cvlo@qg4b.B.loose_failopen.d.de\endcsname{$-$0.31}
\expandafter\def\csname cvhi@qg4b.B.loose_failopen.d.de\endcsname{0.12}
\expandafter\def\csname cv@qg4b.B.loose_failopen.d.eo\endcsname{0.02}
\expandafter\def\csname cvlo@qg4b.B.loose_failopen.d.eo\endcsname{$-$0.29}
\expandafter\def\csname cvhi@qg4b.B.loose_failopen.d.eo\endcsname{0.54}
\expandafter\def\csname cv@qg4b.B.loose_failopen.d.es\endcsname{$-$0.1}
\expandafter\def\csname cvlo@qg4b.B.loose_failopen.d.es\endcsname{$-$0.31}
\expandafter\def\csname cvhi@qg4b.B.loose_failopen.d.es\endcsname{0.1}
\expandafter\def\csname cv@qg4b.B.loose_failopen.d.eu\endcsname{$-$0.17}
\expandafter\def\csname cvlo@qg4b.B.loose_failopen.d.eu\endcsname{$-$0.34}
\expandafter\def\csname cvhi@qg4b.B.loose_failopen.d.eu\endcsname{$-$0.03}
\expandafter\def\csname cv@qg4b.B.loose_failopen.d.fi\endcsname{$-$0.17}
\expandafter\def\csname cvlo@qg4b.B.loose_failopen.d.fi\endcsname{$-$0.34}
\expandafter\def\csname cvhi@qg4b.B.loose_failopen.d.fi\endcsname{$-$0.03}
\expandafter\def\csname cv@qg4b.B.loose_failopen.d.fr\endcsname{$-$0.09}
\expandafter\def\csname cvlo@qg4b.B.loose_failopen.d.fr\endcsname{$-$0.3}
\expandafter\def\csname cvhi@qg4b.B.loose_failopen.d.fr\endcsname{0.22}
\expandafter\def\csname cv@qg4b.B.loose_failopen.d.gl\endcsname{$-$0.17}
\expandafter\def\csname cvlo@qg4b.B.loose_failopen.d.gl\endcsname{$-$0.34}
\expandafter\def\csname cvhi@qg4b.B.loose_failopen.d.gl\endcsname{$-$0.03}
\expandafter\def\csname cv@qg4b.B.loose_failopen.d.hu\endcsname{$-$0.17}
\expandafter\def\csname cvlo@qg4b.B.loose_failopen.d.hu\endcsname{$-$0.34}
\expandafter\def\csname cvhi@qg4b.B.loose_failopen.d.hu\endcsname{$-$0.03}
\expandafter\def\csname cv@qg4b.B.loose_failopen.d.it\endcsname{0.01}
\expandafter\def\csname cvlo@qg4b.B.loose_failopen.d.it\endcsname{$-$0.29}
\expandafter\def\csname cvhi@qg4b.B.loose_failopen.d.it\endcsname{0.37}
\expandafter\def\csname cv@qg4b.B.loose_failopen.d.ja\endcsname{0.08}
\expandafter\def\csname cvlo@qg4b.B.loose_failopen.d.ja\endcsname{$-$0.29}
\expandafter\def\csname cvhi@qg4b.B.loose_failopen.d.ja\endcsname{0.8}
\expandafter\def\csname cv@qg4b.B.loose_failopen.d.nl\endcsname{0.24}
\expandafter\def\csname cvlo@qg4b.B.loose_failopen.d.nl\endcsname{$-$0.24}
\expandafter\def\csname cvhi@qg4b.B.loose_failopen.d.nl\endcsname{0.81}
\expandafter\def\csname cv@qg4b.B.loose_failopen.d.pl\endcsname{$-$0.17}
\expandafter\def\csname cvlo@qg4b.B.loose_failopen.d.pl\endcsname{$-$0.34}
\expandafter\def\csname cvhi@qg4b.B.loose_failopen.d.pl\endcsname{$-$0.03}
\expandafter\def\csname cv@qg4b.B.loose_failopen.d.pt-BR\endcsname{$-$0.09}
\expandafter\def\csname cvlo@qg4b.B.loose_failopen.d.pt-BR\endcsname{$-$0.3}
\expandafter\def\csname cvhi@qg4b.B.loose_failopen.d.pt-BR\endcsname{0.2}
\expandafter\def\csname cv@qg4b.B.loose_failopen.d.ru\endcsname{$-$0.1}
\expandafter\def\csname cvlo@qg4b.B.loose_failopen.d.ru\endcsname{$-$0.3}
\expandafter\def\csname cvhi@qg4b.B.loose_failopen.d.ru\endcsname{0.12}
\expandafter\def\csname cv@qg4b.B.loose_failopen.d.sv\endcsname{$-$0.17}
\expandafter\def\csname cvlo@qg4b.B.loose_failopen.d.sv\endcsname{$-$0.34}
\expandafter\def\csname cvhi@qg4b.B.loose_failopen.d.sv\endcsname{$-$0.03}
\expandafter\def\csname cv@qg4b.B.loose_failopen.d.th\endcsname{0.11}
\expandafter\def\csname cvlo@qg4b.B.loose_failopen.d.th\endcsname{$-$0.18}
\expandafter\def\csname cvhi@qg4b.B.loose_failopen.d.th\endcsname{0.44}
\expandafter\def\csname cv@qg4b.B.loose_failopen.d.uk-UA\endcsname{0.48}
\expandafter\def\csname cvlo@qg4b.B.loose_failopen.d.uk-UA\endcsname{$-$0.15}
\expandafter\def\csname cvhi@qg4b.B.loose_failopen.d.uk-UA\endcsname{1.4}
\expandafter\def\csname cv@qg4b.B.loose_failopen.d.vi\endcsname{0.14}
\expandafter\def\csname cvlo@qg4b.B.loose_failopen.d.vi\endcsname{$-$0.29}
\expandafter\def\csname cvhi@qg4b.B.loose_failopen.d.vi\endcsname{0.41}
\expandafter\def\csname cv@qg4b.B.loose_failopen.d.zh\endcsname{0.06}
\expandafter\def\csname cvlo@qg4b.B.loose_failopen.d.zh\endcsname{$-$0.25}
\expandafter\def\csname cvhi@qg4b.B.loose_failopen.d.zh\endcsname{0.43}
\expandafter\def\csname cv@qg4b.B.loose_failopen.da\endcsname{0.0}
\expandafter\def\csname cvn@qg4b.B.loose_failopen.da\endcsname{0}
\expandafter\def\csname cvd@qg4b.B.loose_failopen.da\endcsname{168}
\expandafter\def\csname cvlo@qg4b.B.loose_failopen.da\endcsname{0.0}
\expandafter\def\csname cvhi@qg4b.B.loose_failopen.da\endcsname{0.0}
\expandafter\def\csname cv@qg4b.B.loose_failopen.de\endcsname{0.07}
\expandafter\def\csname cvn@qg4b.B.loose_failopen.de\endcsname{1}
\expandafter\def\csname cvd@qg4b.B.loose_failopen.de\endcsname{1{,}439}
\expandafter\def\csname cvlo@qg4b.B.loose_failopen.de\endcsname{0.0}
\expandafter\def\csname cvhi@qg4b.B.loose_failopen.de\endcsname{0.25}
\expandafter\def\csname cv@qg4b.B.loose_failopen.en\endcsname{0.17}
\expandafter\def\csname cvn@qg4b.B.loose_failopen.en\endcsname{5}
\expandafter\def\csname cvd@qg4b.B.loose_failopen.en\endcsname{2{,}930}
\expandafter\def\csname cvlo@qg4b.B.loose_failopen.en\endcsname{0.03}
\expandafter\def\csname cvhi@qg4b.B.loose_failopen.en\endcsname{0.34}
\expandafter\def\csname cv@qg4b.B.loose_failopen.eo\endcsname{0.19}
\expandafter\def\csname cvn@qg4b.B.loose_failopen.eo\endcsname{1}
\expandafter\def\csname cvd@qg4b.B.loose_failopen.eo\endcsname{528}
\expandafter\def\csname cvlo@qg4b.B.loose_failopen.eo\endcsname{0.0}
\expandafter\def\csname cvhi@qg4b.B.loose_failopen.eo\endcsname{0.7}
\expandafter\def\csname cv@qg4b.B.loose_failopen.es\endcsname{0.07}
\expandafter\def\csname cvn@qg4b.B.loose_failopen.es\endcsname{1}
\expandafter\def\csname cvd@qg4b.B.loose_failopen.es\endcsname{1{,}488}
\expandafter\def\csname cvlo@qg4b.B.loose_failopen.es\endcsname{0.0}
\expandafter\def\csname cvhi@qg4b.B.loose_failopen.es\endcsname{0.22}
\expandafter\def\csname cv@qg4b.B.loose_failopen.eu\endcsname{0.0}
\expandafter\def\csname cvn@qg4b.B.loose_failopen.eu\endcsname{0}
\expandafter\def\csname cvd@qg4b.B.loose_failopen.eu\endcsname{435}
\expandafter\def\csname cvlo@qg4b.B.loose_failopen.eu\endcsname{0.0}
\expandafter\def\csname cvhi@qg4b.B.loose_failopen.eu\endcsname{0.0}
\expandafter\def\csname cv@qg4b.B.loose_failopen.fi\endcsname{0.0}
\expandafter\def\csname cvn@qg4b.B.loose_failopen.fi\endcsname{0}
\expandafter\def\csname cvd@qg4b.B.loose_failopen.fi\endcsname{341}
\expandafter\def\csname cvlo@qg4b.B.loose_failopen.fi\endcsname{0.0}
\expandafter\def\csname cvhi@qg4b.B.loose_failopen.fi\endcsname{0.0}
\expandafter\def\csname cv@qg4b.B.loose_failopen.fr\endcsname{0.08}
\expandafter\def\csname cvn@qg4b.B.loose_failopen.fr\endcsname{1}
\expandafter\def\csname cvd@qg4b.B.loose_failopen.fr\endcsname{1{,}187}
\expandafter\def\csname cvlo@qg4b.B.loose_failopen.fr\endcsname{0.0}
\expandafter\def\csname cvhi@qg4b.B.loose_failopen.fr\endcsname{0.36}
\expandafter\def\csname cv@qg4b.B.loose_failopen.gl\endcsname{0.0}
\expandafter\def\csname cvn@qg4b.B.loose_failopen.gl\endcsname{0}
\expandafter\def\csname cvd@qg4b.B.loose_failopen.gl\endcsname{151}
\expandafter\def\csname cvlo@qg4b.B.loose_failopen.gl\endcsname{0.0}
\expandafter\def\csname cvhi@qg4b.B.loose_failopen.gl\endcsname{0.0}
\expandafter\def\csname cv@qg4b.B.loose_failopen.hu\endcsname{0.0}
\expandafter\def\csname cvn@qg4b.B.loose_failopen.hu\endcsname{0}
\expandafter\def\csname cvd@qg4b.B.loose_failopen.hu\endcsname{241}
\expandafter\def\csname cvlo@qg4b.B.loose_failopen.hu\endcsname{0.0}
\expandafter\def\csname cvhi@qg4b.B.loose_failopen.hu\endcsname{0.0}
\expandafter\def\csname cv@qg4b.B.loose_failopen.it\endcsname{0.18}
\expandafter\def\csname cvn@qg4b.B.loose_failopen.it\endcsname{1}
\expandafter\def\csname cvd@qg4b.B.loose_failopen.it\endcsname{567}
\expandafter\def\csname cvlo@qg4b.B.loose_failopen.it\endcsname{0.0}
\expandafter\def\csname cvhi@qg4b.B.loose_failopen.it\endcsname{0.52}
\expandafter\def\csname cv@qg4b.B.loose_failopen.ja\endcsname{0.25}
\expandafter\def\csname cvn@qg4b.B.loose_failopen.ja\endcsname{1}
\expandafter\def\csname cvd@qg4b.B.loose_failopen.ja\endcsname{407}
\expandafter\def\csname cvlo@qg4b.B.loose_failopen.ja\endcsname{0.0}
\expandafter\def\csname cvhi@qg4b.B.loose_failopen.ja\endcsname{0.98}
\expandafter\def\csname cv@qg4b.B.loose_failopen.macro\endcsname{0.13}
\expandafter\def\csname cv@qg4b.B.loose_failopen.n_equiv\endcsname{22}
\expandafter\def\csname cv@qg4b.B.loose_failopen.n_sig_higher\endcsname{0}
\expandafter\def\csname cv@qg4b.B.loose_failopen.n_sig_lower\endcsname{0}
\expandafter\def\csname cv@qg4b.B.loose_failopen.nl\endcsname{0.41}
\expandafter\def\csname cvn@qg4b.B.loose_failopen.nl\endcsname{2}
\expandafter\def\csname cvd@qg4b.B.loose_failopen.nl\endcsname{487}
\expandafter\def\csname cvlo@qg4b.B.loose_failopen.nl\endcsname{0.0}
\expandafter\def\csname cvhi@qg4b.B.loose_failopen.nl\endcsname{0.96}
\expandafter\def\csname cv@qg4b.B.loose_failopen.pl\endcsname{0.0}
\expandafter\def\csname cvn@qg4b.B.loose_failopen.pl\endcsname{0}
\expandafter\def\csname cvd@qg4b.B.loose_failopen.pl\endcsname{384}
\expandafter\def\csname cvlo@qg4b.B.loose_failopen.pl\endcsname{0.0}
\expandafter\def\csname cvhi@qg4b.B.loose_failopen.pl\endcsname{0.0}
\expandafter\def\csname cv@qg4b.B.loose_failopen.pooled\endcsname{$-$0.04}
\expandafter\def\csname cvlo@qg4b.B.loose_failopen.pooled\endcsname{$-$0.22}
\expandafter\def\csname cvhi@qg4b.B.loose_failopen.pooled\endcsname{0.11}
\expandafter\def\csname cv@qg4b.B.loose_failopen.pooled90\endcsname{$-$0.04}
\expandafter\def\csname cvlo@qg4b.B.loose_failopen.pooled90\endcsname{$-$0.19}
\expandafter\def\csname cvhi@qg4b.B.loose_failopen.pooled90\endcsname{0.09}
\expandafter\def\csname cv@qg4b.B.loose_failopen.pt-BR\endcsname{0.08}
\expandafter\def\csname cvn@qg4b.B.loose_failopen.pt-BR\endcsname{1}
\expandafter\def\csname cvd@qg4b.B.loose_failopen.pt-BR\endcsname{1{,}276}
\expandafter\def\csname cvlo@qg4b.B.loose_failopen.pt-BR\endcsname{0.0}
\expandafter\def\csname cvhi@qg4b.B.loose_failopen.pt-BR\endcsname{0.33}
\expandafter\def\csname cv@qg4b.B.loose_failopen.ru\endcsname{0.07}
\expandafter\def\csname cvn@qg4b.B.loose_failopen.ru\endcsname{1}
\expandafter\def\csname cvd@qg4b.B.loose_failopen.ru\endcsname{1{,}449}
\expandafter\def\csname cvlo@qg4b.B.loose_failopen.ru\endcsname{0.0}
\expandafter\def\csname cvhi@qg4b.B.loose_failopen.ru\endcsname{0.25}
\expandafter\def\csname cv@qg4b.B.loose_failopen.sv\endcsname{0.0}
\expandafter\def\csname cvn@qg4b.B.loose_failopen.sv\endcsname{0}
\expandafter\def\csname cvd@qg4b.B.loose_failopen.sv\endcsname{207}
\expandafter\def\csname cvlo@qg4b.B.loose_failopen.sv\endcsname{0.0}
\expandafter\def\csname cvhi@qg4b.B.loose_failopen.sv\endcsname{0.0}
\expandafter\def\csname cv@qg4b.B.loose_failopen.th\endcsname{0.28}
\expandafter\def\csname cvn@qg4b.B.loose_failopen.th\endcsname{3}
\expandafter\def\csname cvd@qg4b.B.loose_failopen.th\endcsname{1{,}059}
\expandafter\def\csname cvlo@qg4b.B.loose_failopen.th\endcsname{0.0}
\expandafter\def\csname cvhi@qg4b.B.loose_failopen.th\endcsname{0.58}
\expandafter\def\csname cv@qg4b.B.loose_failopen.total\endcsname{0.14}
\expandafter\def\csname cvn@qg4b.B.loose_failopen.total\endcsname{25}
\expandafter\def\csname cvd@qg4b.B.loose_failopen.total\endcsname{17{,}858}
\expandafter\def\csname cv@qg4b.B.loose_failopen.uk-UA\endcsname{0.65}
\expandafter\def\csname cvn@qg4b.B.loose_failopen.uk-UA\endcsname{3}
\expandafter\def\csname cvd@qg4b.B.loose_failopen.uk-UA\endcsname{461}
\expandafter\def\csname cvlo@qg4b.B.loose_failopen.uk-UA\endcsname{0.0}
\expandafter\def\csname cvhi@qg4b.B.loose_failopen.uk-UA\endcsname{1.5}
\expandafter\def\csname cv@qg4b.B.loose_failopen.vi\endcsname{0.31}
\expandafter\def\csname cvn@qg4b.B.loose_failopen.vi\endcsname{1}
\expandafter\def\csname cvd@qg4b.B.loose_failopen.vi\endcsname{321}
\expandafter\def\csname cvlo@qg4b.B.loose_failopen.vi\endcsname{0.0}
\expandafter\def\csname cvhi@qg4b.B.loose_failopen.vi\endcsname{0.53}
\expandafter\def\csname cv@qg4b.B.loose_failopen.zh\endcsname{0.24}
\expandafter\def\csname cvn@qg4b.B.loose_failopen.zh\endcsname{3}
\expandafter\def\csname cvd@qg4b.B.loose_failopen.zh\endcsname{1{,}274}
\expandafter\def\csname cvlo@qg4b.B.loose_failopen.zh\endcsname{0.0}
\expandafter\def\csname cvhi@qg4b.B.loose_failopen.zh\endcsname{0.58}
\expandafter\def\csname cv@qg4b.B.strict.ca\endcsname{1.4}
\expandafter\def\csname cvn@qg4b.B.strict.ca\endcsname{13}
\expandafter\def\csname cvd@qg4b.B.strict.ca\endcsname{905}
\expandafter\def\csname cvlo@qg4b.B.strict.ca\endcsname{0.62}
\expandafter\def\csname cvhi@qg4b.B.strict.ca\endcsname{2.3}
\expandafter\def\csname cv@qg4b.B.strict.cs\endcsname{0.65}
\expandafter\def\csname cvn@qg4b.B.strict.cs\endcsname{1}
\expandafter\def\csname cvd@qg4b.B.strict.cs\endcsname{153}
\expandafter\def\csname cvlo@qg4b.B.strict.cs\endcsname{0.0}
\expandafter\def\csname cvhi@qg4b.B.strict.cs\endcsname{2.0}
\expandafter\def\csname cv@qg4b.B.strict.d.ca\endcsname{$-$0.92}
\expandafter\def\csname cvlo@qg4b.B.strict.d.ca\endcsname{$-$2.0}
\expandafter\def\csname cvhi@qg4b.B.strict.d.ca\endcsname{0.14}
\expandafter\def\csname cv@qg4b.B.strict.d.cs\endcsname{$-$1.7}
\expandafter\def\csname cvlo@qg4b.B.strict.d.cs\endcsname{$-$2.9}
\expandafter\def\csname cvhi@qg4b.B.strict.d.cs\endcsname{$-$0.18}
\expandafter\def\csname cv@qg4b.B.strict.d.da\endcsname{1.2}
\expandafter\def\csname cvlo@qg4b.B.strict.d.da\endcsname{$-$1.1}
\expandafter\def\csname cvhi@qg4b.B.strict.d.da\endcsname{4.7}
\expandafter\def\csname cv@qg4b.B.strict.d.de\endcsname{0.08}
\expandafter\def\csname cvlo@qg4b.B.strict.d.de\endcsname{$-$1.1}
\expandafter\def\csname cvhi@qg4b.B.strict.d.de\endcsname{1.5}
\expandafter\def\csname cv@qg4b.B.strict.d.eo\endcsname{1.1}
\expandafter\def\csname cvlo@qg4b.B.strict.d.eo\endcsname{$-$0.63}
\expandafter\def\csname cvhi@qg4b.B.strict.d.eo\endcsname{2.3}
\expandafter\def\csname cv@qg4b.B.strict.d.es\endcsname{$-$0.41}
\expandafter\def\csname cvlo@qg4b.B.strict.d.es\endcsname{$-$1.4}
\expandafter\def\csname cvhi@qg4b.B.strict.d.es\endcsname{0.6}
\expandafter\def\csname cv@qg4b.B.strict.d.eu\endcsname{3.9}
\expandafter\def\csname cvlo@qg4b.B.strict.d.eu\endcsname{0.89}
\expandafter\def\csname cvhi@qg4b.B.strict.d.eu\endcsname{7.0}
\expandafter\def\csname cv@qg4b.B.strict.d.fi\endcsname{1.8}
\expandafter\def\csname cvlo@qg4b.B.strict.d.fi\endcsname{$-$1.2}
\expandafter\def\csname cvhi@qg4b.B.strict.d.fi\endcsname{5.0}
\expandafter\def\csname cv@qg4b.B.strict.d.fr\endcsname{$-$0.59}
\expandafter\def\csname cvlo@qg4b.B.strict.d.fr\endcsname{$-$1.6}
\expandafter\def\csname cvhi@qg4b.B.strict.d.fr\endcsname{0.5}
\expandafter\def\csname cv@qg4b.B.strict.d.gl\endcsname{0.96}
\expandafter\def\csname cvlo@qg4b.B.strict.d.gl\endcsname{$-$2.3}
\expandafter\def\csname cvhi@qg4b.B.strict.d.gl\endcsname{5.6}
\expandafter\def\csname cv@qg4b.B.strict.d.hu\endcsname{$-$0.7}
\expandafter\def\csname cvlo@qg4b.B.strict.d.hu\endcsname{$-$2.4}
\expandafter\def\csname cvhi@qg4b.B.strict.d.hu\endcsname{1.0}
\expandafter\def\csname cv@qg4b.B.strict.d.it\endcsname{$-$0.41}
\expandafter\def\csname cvlo@qg4b.B.strict.d.it\endcsname{$-$1.8}
\expandafter\def\csname cvhi@qg4b.B.strict.d.it\endcsname{0.95}
\expandafter\def\csname cv@qg4b.B.strict.d.ja\endcsname{1.3}
\expandafter\def\csname cvlo@qg4b.B.strict.d.ja\endcsname{$-$0.7}
\expandafter\def\csname cvhi@qg4b.B.strict.d.ja\endcsname{4.4}
\expandafter\def\csname cv@qg4b.B.strict.d.nl\endcsname{0.11}
\expandafter\def\csname cvlo@qg4b.B.strict.d.nl\endcsname{$-$1.7}
\expandafter\def\csname cvhi@qg4b.B.strict.d.nl\endcsname{2.1}
\expandafter\def\csname cv@qg4b.B.strict.d.pl\endcsname{1.3}
\expandafter\def\csname cvlo@qg4b.B.strict.d.pl\endcsname{$-$0.57}
\expandafter\def\csname cvhi@qg4b.B.strict.d.pl\endcsname{3.2}
\expandafter\def\csname cv@qg4b.B.strict.d.pt-BR\endcsname{$-$0.71}
\expandafter\def\csname cvlo@qg4b.B.strict.d.pt-BR\endcsname{$-$1.8}
\expandafter\def\csname cvhi@qg4b.B.strict.d.pt-BR\endcsname{0.35}
\expandafter\def\csname cv@qg4b.B.strict.d.ru\endcsname{1.9}
\expandafter\def\csname cvlo@qg4b.B.strict.d.ru\endcsname{0.15}
\expandafter\def\csname cvhi@qg4b.B.strict.d.ru\endcsname{3.5}
\expandafter\def\csname cv@qg4b.B.strict.d.sv\endcsname{2.0}
\expandafter\def\csname cvlo@qg4b.B.strict.d.sv\endcsname{$-$1.2}
\expandafter\def\csname cvhi@qg4b.B.strict.d.sv\endcsname{4.7}
\expandafter\def\csname cv@qg4b.B.strict.d.th\endcsname{1.1}
\expandafter\def\csname cvlo@qg4b.B.strict.d.th\endcsname{$-$0.97}
\expandafter\def\csname cvhi@qg4b.B.strict.d.th\endcsname{2.3}
\expandafter\def\csname cv@qg4b.B.strict.d.uk-UA\endcsname{0.25}
\expandafter\def\csname cvlo@qg4b.B.strict.d.uk-UA\endcsname{$-$1.3}
\expandafter\def\csname cvhi@qg4b.B.strict.d.uk-UA\endcsname{1.5}
\expandafter\def\csname cv@qg4b.B.strict.d.vi\endcsname{2.3}
\expandafter\def\csname cvlo@qg4b.B.strict.d.vi\endcsname{$-$2.2}
\expandafter\def\csname cvhi@qg4b.B.strict.d.vi\endcsname{3.5}
\expandafter\def\csname cv@qg4b.B.strict.d.zh\endcsname{0.63}
\expandafter\def\csname cvlo@qg4b.B.strict.d.zh\endcsname{$-$1.2}
\expandafter\def\csname cvhi@qg4b.B.strict.d.zh\endcsname{2.5}
\expandafter\def\csname cv@qg4b.B.strict.da\endcsname{3.6}
\expandafter\def\csname cvn@qg4b.B.strict.da\endcsname{6}
\expandafter\def\csname cvd@qg4b.B.strict.da\endcsname{168}
\expandafter\def\csname cvlo@qg4b.B.strict.da\endcsname{1.4}
\expandafter\def\csname cvhi@qg4b.B.strict.da\endcsname{7.0}
\expandafter\def\csname cv@qg4b.B.strict.de\endcsname{2.4}
\expandafter\def\csname cvn@qg4b.B.strict.de\endcsname{35}
\expandafter\def\csname cvd@qg4b.B.strict.de\endcsname{1{,}439}
\expandafter\def\csname cvlo@qg4b.B.strict.de\endcsname{1.6}
\expandafter\def\csname cvhi@qg4b.B.strict.de\endcsname{3.6}
\expandafter\def\csname cv@qg4b.B.strict.en\endcsname{2.4}
\expandafter\def\csname cvn@qg4b.B.strict.en\endcsname{69}
\expandafter\def\csname cvd@qg4b.B.strict.en\endcsname{2{,}930}
\expandafter\def\csname cvlo@qg4b.B.strict.en\endcsname{1.7}
\expandafter\def\csname cvhi@qg4b.B.strict.en\endcsname{3.1}
\expandafter\def\csname cv@qg4b.B.strict.eo\endcsname{3.4}
\expandafter\def\csname cvn@qg4b.B.strict.eo\endcsname{18}
\expandafter\def\csname cvd@qg4b.B.strict.eo\endcsname{528}
\expandafter\def\csname cvlo@qg4b.B.strict.eo\endcsname{1.9}
\expandafter\def\csname cvhi@qg4b.B.strict.eo\endcsname{4.5}
\expandafter\def\csname cv@qg4b.B.strict.es\endcsname{1.9}
\expandafter\def\csname cvn@qg4b.B.strict.es\endcsname{29}
\expandafter\def\csname cvd@qg4b.B.strict.es\endcsname{1{,}488}
\expandafter\def\csname cvlo@qg4b.B.strict.es\endcsname{1.3}
\expandafter\def\csname cvhi@qg4b.B.strict.es\endcsname{2.7}
\expandafter\def\csname cv@qg4b.B.strict.eu\endcsname{6.2}
\expandafter\def\csname cvn@qg4b.B.strict.eu\endcsname{27}
\expandafter\def\csname cvd@qg4b.B.strict.eu\endcsname{435}
\expandafter\def\csname cvlo@qg4b.B.strict.eu\endcsname{3.3}
\expandafter\def\csname cvhi@qg4b.B.strict.eu\endcsname{9.2}
\expandafter\def\csname cv@qg4b.B.strict.fi\endcsname{4.1}
\expandafter\def\csname cvn@qg4b.B.strict.fi\endcsname{14}
\expandafter\def\csname cvd@qg4b.B.strict.fi\endcsname{341}
\expandafter\def\csname cvlo@qg4b.B.strict.fi\endcsname{1.3}
\expandafter\def\csname cvhi@qg4b.B.strict.fi\endcsname{7.2}
\expandafter\def\csname cv@qg4b.B.strict.fr\endcsname{1.8}
\expandafter\def\csname cvn@qg4b.B.strict.fr\endcsname{21}
\expandafter\def\csname cvd@qg4b.B.strict.fr\endcsname{1{,}187}
\expandafter\def\csname cvlo@qg4b.B.strict.fr\endcsname{1.0}
\expandafter\def\csname cvhi@qg4b.B.strict.fr\endcsname{2.6}
\expandafter\def\csname cv@qg4b.B.strict.gl\endcsname{3.3}
\expandafter\def\csname cvn@qg4b.B.strict.gl\endcsname{5}
\expandafter\def\csname cvd@qg4b.B.strict.gl\endcsname{151}
\expandafter\def\csname cvlo@qg4b.B.strict.gl\endcsname{0.0}
\expandafter\def\csname cvhi@qg4b.B.strict.gl\endcsname{8.0}
\expandafter\def\csname cv@qg4b.B.strict.hu\endcsname{1.7}
\expandafter\def\csname cvn@qg4b.B.strict.hu\endcsname{4}
\expandafter\def\csname cvd@qg4b.B.strict.hu\endcsname{241}
\expandafter\def\csname cvlo@qg4b.B.strict.hu\endcsname{0.0}
\expandafter\def\csname cvhi@qg4b.B.strict.hu\endcsname{3.3}
\expandafter\def\csname cv@qg4b.B.strict.it\endcsname{1.9}
\expandafter\def\csname cvn@qg4b.B.strict.it\endcsname{11}
\expandafter\def\csname cvd@qg4b.B.strict.it\endcsname{567}
\expandafter\def\csname cvlo@qg4b.B.strict.it\endcsname{0.71}
\expandafter\def\csname cvhi@qg4b.B.strict.it\endcsname{3.1}
\expandafter\def\csname cv@qg4b.B.strict.ja\endcsname{3.7}
\expandafter\def\csname cvn@qg4b.B.strict.ja\endcsname{15}
\expandafter\def\csname cvd@qg4b.B.strict.ja\endcsname{407}
\expandafter\def\csname cvlo@qg4b.B.strict.ja\endcsname{1.8}
\expandafter\def\csname cvhi@qg4b.B.strict.ja\endcsname{6.7}
\expandafter\def\csname cv@qg4b.B.strict.macro\endcsname{3.0}
\expandafter\def\csname cv@qg4b.B.strict.n_equiv\endcsname{8}
\expandafter\def\csname cv@qg4b.B.strict.n_sig_higher\endcsname{0}
\expandafter\def\csname cv@qg4b.B.strict.n_sig_lower\endcsname{0}
\expandafter\def\csname cv@qg4b.B.strict.nl\endcsname{2.5}
\expandafter\def\csname cvn@qg4b.B.strict.nl\endcsname{12}
\expandafter\def\csname cvd@qg4b.B.strict.nl\endcsname{487}
\expandafter\def\csname cvlo@qg4b.B.strict.nl\endcsname{0.78}
\expandafter\def\csname cvhi@qg4b.B.strict.nl\endcsname{4.3}
\expandafter\def\csname cv@qg4b.B.strict.pl\endcsname{3.6}
\expandafter\def\csname cvn@qg4b.B.strict.pl\endcsname{14}
\expandafter\def\csname cvd@qg4b.B.strict.pl\endcsname{384}
\expandafter\def\csname cvlo@qg4b.B.strict.pl\endcsname{1.9}
\expandafter\def\csname cvhi@qg4b.B.strict.pl\endcsname{5.4}
\expandafter\def\csname cv@qg4b.B.strict.pooled\endcsname{0.65}
\expandafter\def\csname cvlo@qg4b.B.strict.pooled\endcsname{$-$0.2}
\expandafter\def\csname cvhi@qg4b.B.strict.pooled\endcsname{1.4}
\expandafter\def\csname cv@qg4b.B.strict.pooled90\endcsname{0.65}
\expandafter\def\csname cvlo@qg4b.B.strict.pooled90\endcsname{$-$0.06}
\expandafter\def\csname cvhi@qg4b.B.strict.pooled90\endcsname{1.3}
\expandafter\def\csname cv@qg4b.B.strict.pt-BR\endcsname{1.6}
\expandafter\def\csname cvn@qg4b.B.strict.pt-BR\endcsname{21}
\expandafter\def\csname cvd@qg4b.B.strict.pt-BR\endcsname{1{,}276}
\expandafter\def\csname cvlo@qg4b.B.strict.pt-BR\endcsname{0.85}
\expandafter\def\csname cvhi@qg4b.B.strict.pt-BR\endcsname{2.5}
\expandafter\def\csname cv@qg4b.B.strict.ru\endcsname{4.2}
\expandafter\def\csname cvn@qg4b.B.strict.ru\endcsname{61}
\expandafter\def\csname cvd@qg4b.B.strict.ru\endcsname{1{,}449}
\expandafter\def\csname cvlo@qg4b.B.strict.ru\endcsname{2.7}
\expandafter\def\csname cvhi@qg4b.B.strict.ru\endcsname{5.7}
\expandafter\def\csname cv@qg4b.B.strict.sv\endcsname{4.3}
\expandafter\def\csname cvn@qg4b.B.strict.sv\endcsname{9}
\expandafter\def\csname cvd@qg4b.B.strict.sv\endcsname{207}
\expandafter\def\csname cvlo@qg4b.B.strict.sv\endcsname{1.2}
\expandafter\def\csname cvhi@qg4b.B.strict.sv\endcsname{7.0}
\expandafter\def\csname cv@qg4b.B.strict.th\endcsname{3.5}
\expandafter\def\csname cvn@qg4b.B.strict.th\endcsname{37}
\expandafter\def\csname cvd@qg4b.B.strict.th\endcsname{1{,}059}
\expandafter\def\csname cvlo@qg4b.B.strict.th\endcsname{1.5}
\expandafter\def\csname cvhi@qg4b.B.strict.th\endcsname{4.5}
\expandafter\def\csname cv@qg4b.B.strict.total\endcsname{2.7}
\expandafter\def\csname cvn@qg4b.B.strict.total\endcsname{487}
\expandafter\def\csname cvd@qg4b.B.strict.total\endcsname{17{,}858}
\expandafter\def\csname cv@qg4b.B.strict.uk-UA\endcsname{2.6}
\expandafter\def\csname cvn@qg4b.B.strict.uk-UA\endcsname{12}
\expandafter\def\csname cvd@qg4b.B.strict.uk-UA\endcsname{461}
\expandafter\def\csname cvlo@qg4b.B.strict.uk-UA\endcsname{1.2}
\expandafter\def\csname cvhi@qg4b.B.strict.uk-UA\endcsname{3.6}
\expandafter\def\csname cv@qg4b.B.strict.vi\endcsname{4.7}
\expandafter\def\csname cvn@qg4b.B.strict.vi\endcsname{15}
\expandafter\def\csname cvd@qg4b.B.strict.vi\endcsname{321}
\expandafter\def\csname cvlo@qg4b.B.strict.vi\endcsname{0.0}
\expandafter\def\csname cvhi@qg4b.B.strict.vi\endcsname{5.6}
\expandafter\def\csname cv@qg4b.B.strict.zh\endcsname{3.0}
\expandafter\def\csname cvn@qg4b.B.strict.zh\endcsname{38}
\expandafter\def\csname cvd@qg4b.B.strict.zh\endcsname{1{,}274}
\expandafter\def\csname cvlo@qg4b.B.strict.zh\endcsname{1.4}
\expandafter\def\csname cvhi@qg4b.B.strict.zh\endcsname{4.8}
\expandafter\def\csname cv@qg4b.B.strict_failopen.ca\endcsname{1.4}
\expandafter\def\csname cvn@qg4b.B.strict_failopen.ca\endcsname{13}
\expandafter\def\csname cvd@qg4b.B.strict_failopen.ca\endcsname{905}
\expandafter\def\csname cvlo@qg4b.B.strict_failopen.ca\endcsname{0.62}
\expandafter\def\csname cvhi@qg4b.B.strict_failopen.ca\endcsname{2.3}
\expandafter\def\csname cv@qg4b.B.strict_failopen.cs\endcsname{0.65}
\expandafter\def\csname cvn@qg4b.B.strict_failopen.cs\endcsname{1}
\expandafter\def\csname cvd@qg4b.B.strict_failopen.cs\endcsname{153}
\expandafter\def\csname cvlo@qg4b.B.strict_failopen.cs\endcsname{0.0}
\expandafter\def\csname cvhi@qg4b.B.strict_failopen.cs\endcsname{2.0}
\expandafter\def\csname cv@qg4b.B.strict_failopen.d.ca\endcsname{$-$0.92}
\expandafter\def\csname cvlo@qg4b.B.strict_failopen.d.ca\endcsname{$-$2.0}
\expandafter\def\csname cvhi@qg4b.B.strict_failopen.d.ca\endcsname{0.14}
\expandafter\def\csname cv@qg4b.B.strict_failopen.d.cs\endcsname{$-$1.7}
\expandafter\def\csname cvlo@qg4b.B.strict_failopen.d.cs\endcsname{$-$2.9}
\expandafter\def\csname cvhi@qg4b.B.strict_failopen.d.cs\endcsname{$-$0.18}
\expandafter\def\csname cv@qg4b.B.strict_failopen.d.da\endcsname{1.2}
\expandafter\def\csname cvlo@qg4b.B.strict_failopen.d.da\endcsname{$-$1.1}
\expandafter\def\csname cvhi@qg4b.B.strict_failopen.d.da\endcsname{4.7}
\expandafter\def\csname cv@qg4b.B.strict_failopen.d.de\endcsname{0.08}
\expandafter\def\csname cvlo@qg4b.B.strict_failopen.d.de\endcsname{$-$1.1}
\expandafter\def\csname cvhi@qg4b.B.strict_failopen.d.de\endcsname{1.5}
\expandafter\def\csname cv@qg4b.B.strict_failopen.d.eo\endcsname{1.1}
\expandafter\def\csname cvlo@qg4b.B.strict_failopen.d.eo\endcsname{$-$0.63}
\expandafter\def\csname cvhi@qg4b.B.strict_failopen.d.eo\endcsname{2.3}
\expandafter\def\csname cv@qg4b.B.strict_failopen.d.es\endcsname{$-$0.41}
\expandafter\def\csname cvlo@qg4b.B.strict_failopen.d.es\endcsname{$-$1.4}
\expandafter\def\csname cvhi@qg4b.B.strict_failopen.d.es\endcsname{0.6}
\expandafter\def\csname cv@qg4b.B.strict_failopen.d.eu\endcsname{3.9}
\expandafter\def\csname cvlo@qg4b.B.strict_failopen.d.eu\endcsname{0.89}
\expandafter\def\csname cvhi@qg4b.B.strict_failopen.d.eu\endcsname{7.0}
\expandafter\def\csname cv@qg4b.B.strict_failopen.d.fi\endcsname{1.8}
\expandafter\def\csname cvlo@qg4b.B.strict_failopen.d.fi\endcsname{$-$1.2}
\expandafter\def\csname cvhi@qg4b.B.strict_failopen.d.fi\endcsname{5.0}
\expandafter\def\csname cv@qg4b.B.strict_failopen.d.fr\endcsname{$-$0.59}
\expandafter\def\csname cvlo@qg4b.B.strict_failopen.d.fr\endcsname{$-$1.6}
\expandafter\def\csname cvhi@qg4b.B.strict_failopen.d.fr\endcsname{0.5}
\expandafter\def\csname cv@qg4b.B.strict_failopen.d.gl\endcsname{0.96}
\expandafter\def\csname cvlo@qg4b.B.strict_failopen.d.gl\endcsname{$-$2.3}
\expandafter\def\csname cvhi@qg4b.B.strict_failopen.d.gl\endcsname{5.6}
\expandafter\def\csname cv@qg4b.B.strict_failopen.d.hu\endcsname{$-$0.7}
\expandafter\def\csname cvlo@qg4b.B.strict_failopen.d.hu\endcsname{$-$2.4}
\expandafter\def\csname cvhi@qg4b.B.strict_failopen.d.hu\endcsname{1.0}
\expandafter\def\csname cv@qg4b.B.strict_failopen.d.it\endcsname{$-$0.41}
\expandafter\def\csname cvlo@qg4b.B.strict_failopen.d.it\endcsname{$-$1.8}
\expandafter\def\csname cvhi@qg4b.B.strict_failopen.d.it\endcsname{0.95}
\expandafter\def\csname cv@qg4b.B.strict_failopen.d.ja\endcsname{1.3}
\expandafter\def\csname cvlo@qg4b.B.strict_failopen.d.ja\endcsname{$-$0.7}
\expandafter\def\csname cvhi@qg4b.B.strict_failopen.d.ja\endcsname{4.4}
\expandafter\def\csname cv@qg4b.B.strict_failopen.d.nl\endcsname{0.11}
\expandafter\def\csname cvlo@qg4b.B.strict_failopen.d.nl\endcsname{$-$1.7}
\expandafter\def\csname cvhi@qg4b.B.strict_failopen.d.nl\endcsname{2.1}
\expandafter\def\csname cv@qg4b.B.strict_failopen.d.pl\endcsname{1.3}
\expandafter\def\csname cvlo@qg4b.B.strict_failopen.d.pl\endcsname{$-$0.57}
\expandafter\def\csname cvhi@qg4b.B.strict_failopen.d.pl\endcsname{3.2}
\expandafter\def\csname cv@qg4b.B.strict_failopen.d.pt-BR\endcsname{$-$0.71}
\expandafter\def\csname cvlo@qg4b.B.strict_failopen.d.pt-BR\endcsname{$-$1.8}
\expandafter\def\csname cvhi@qg4b.B.strict_failopen.d.pt-BR\endcsname{0.35}
\expandafter\def\csname cv@qg4b.B.strict_failopen.d.ru\endcsname{1.9}
\expandafter\def\csname cvlo@qg4b.B.strict_failopen.d.ru\endcsname{0.15}
\expandafter\def\csname cvhi@qg4b.B.strict_failopen.d.ru\endcsname{3.5}
\expandafter\def\csname cv@qg4b.B.strict_failopen.d.sv\endcsname{2.0}
\expandafter\def\csname cvlo@qg4b.B.strict_failopen.d.sv\endcsname{$-$1.2}
\expandafter\def\csname cvhi@qg4b.B.strict_failopen.d.sv\endcsname{4.7}
\expandafter\def\csname cv@qg4b.B.strict_failopen.d.th\endcsname{1.1}
\expandafter\def\csname cvlo@qg4b.B.strict_failopen.d.th\endcsname{$-$0.97}
\expandafter\def\csname cvhi@qg4b.B.strict_failopen.d.th\endcsname{2.3}
\expandafter\def\csname cv@qg4b.B.strict_failopen.d.uk-UA\endcsname{0.25}
\expandafter\def\csname cvlo@qg4b.B.strict_failopen.d.uk-UA\endcsname{$-$1.3}
\expandafter\def\csname cvhi@qg4b.B.strict_failopen.d.uk-UA\endcsname{1.5}
\expandafter\def\csname cv@qg4b.B.strict_failopen.d.vi\endcsname{2.3}
\expandafter\def\csname cvlo@qg4b.B.strict_failopen.d.vi\endcsname{$-$2.2}
\expandafter\def\csname cvhi@qg4b.B.strict_failopen.d.vi\endcsname{3.5}
\expandafter\def\csname cv@qg4b.B.strict_failopen.d.zh\endcsname{0.63}
\expandafter\def\csname cvlo@qg4b.B.strict_failopen.d.zh\endcsname{$-$1.2}
\expandafter\def\csname cvhi@qg4b.B.strict_failopen.d.zh\endcsname{2.5}
\expandafter\def\csname cv@qg4b.B.strict_failopen.da\endcsname{3.6}
\expandafter\def\csname cvn@qg4b.B.strict_failopen.da\endcsname{6}
\expandafter\def\csname cvd@qg4b.B.strict_failopen.da\endcsname{168}
\expandafter\def\csname cvlo@qg4b.B.strict_failopen.da\endcsname{1.4}
\expandafter\def\csname cvhi@qg4b.B.strict_failopen.da\endcsname{7.0}
\expandafter\def\csname cv@qg4b.B.strict_failopen.de\endcsname{2.4}
\expandafter\def\csname cvn@qg4b.B.strict_failopen.de\endcsname{35}
\expandafter\def\csname cvd@qg4b.B.strict_failopen.de\endcsname{1{,}439}
\expandafter\def\csname cvlo@qg4b.B.strict_failopen.de\endcsname{1.6}
\expandafter\def\csname cvhi@qg4b.B.strict_failopen.de\endcsname{3.6}
\expandafter\def\csname cv@qg4b.B.strict_failopen.en\endcsname{2.4}
\expandafter\def\csname cvn@qg4b.B.strict_failopen.en\endcsname{69}
\expandafter\def\csname cvd@qg4b.B.strict_failopen.en\endcsname{2{,}930}
\expandafter\def\csname cvlo@qg4b.B.strict_failopen.en\endcsname{1.7}
\expandafter\def\csname cvhi@qg4b.B.strict_failopen.en\endcsname{3.1}
\expandafter\def\csname cv@qg4b.B.strict_failopen.eo\endcsname{3.4}
\expandafter\def\csname cvn@qg4b.B.strict_failopen.eo\endcsname{18}
\expandafter\def\csname cvd@qg4b.B.strict_failopen.eo\endcsname{528}
\expandafter\def\csname cvlo@qg4b.B.strict_failopen.eo\endcsname{1.9}
\expandafter\def\csname cvhi@qg4b.B.strict_failopen.eo\endcsname{4.5}
\expandafter\def\csname cv@qg4b.B.strict_failopen.es\endcsname{1.9}
\expandafter\def\csname cvn@qg4b.B.strict_failopen.es\endcsname{29}
\expandafter\def\csname cvd@qg4b.B.strict_failopen.es\endcsname{1{,}488}
\expandafter\def\csname cvlo@qg4b.B.strict_failopen.es\endcsname{1.3}
\expandafter\def\csname cvhi@qg4b.B.strict_failopen.es\endcsname{2.7}
\expandafter\def\csname cv@qg4b.B.strict_failopen.eu\endcsname{6.2}
\expandafter\def\csname cvn@qg4b.B.strict_failopen.eu\endcsname{27}
\expandafter\def\csname cvd@qg4b.B.strict_failopen.eu\endcsname{435}
\expandafter\def\csname cvlo@qg4b.B.strict_failopen.eu\endcsname{3.3}
\expandafter\def\csname cvhi@qg4b.B.strict_failopen.eu\endcsname{9.2}
\expandafter\def\csname cv@qg4b.B.strict_failopen.fi\endcsname{4.1}
\expandafter\def\csname cvn@qg4b.B.strict_failopen.fi\endcsname{14}
\expandafter\def\csname cvd@qg4b.B.strict_failopen.fi\endcsname{341}
\expandafter\def\csname cvlo@qg4b.B.strict_failopen.fi\endcsname{1.3}
\expandafter\def\csname cvhi@qg4b.B.strict_failopen.fi\endcsname{7.2}
\expandafter\def\csname cv@qg4b.B.strict_failopen.fr\endcsname{1.8}
\expandafter\def\csname cvn@qg4b.B.strict_failopen.fr\endcsname{21}
\expandafter\def\csname cvd@qg4b.B.strict_failopen.fr\endcsname{1{,}187}
\expandafter\def\csname cvlo@qg4b.B.strict_failopen.fr\endcsname{1.0}
\expandafter\def\csname cvhi@qg4b.B.strict_failopen.fr\endcsname{2.6}
\expandafter\def\csname cv@qg4b.B.strict_failopen.gl\endcsname{3.3}
\expandafter\def\csname cvn@qg4b.B.strict_failopen.gl\endcsname{5}
\expandafter\def\csname cvd@qg4b.B.strict_failopen.gl\endcsname{151}
\expandafter\def\csname cvlo@qg4b.B.strict_failopen.gl\endcsname{0.0}
\expandafter\def\csname cvhi@qg4b.B.strict_failopen.gl\endcsname{8.0}
\expandafter\def\csname cv@qg4b.B.strict_failopen.hu\endcsname{1.7}
\expandafter\def\csname cvn@qg4b.B.strict_failopen.hu\endcsname{4}
\expandafter\def\csname cvd@qg4b.B.strict_failopen.hu\endcsname{241}
\expandafter\def\csname cvlo@qg4b.B.strict_failopen.hu\endcsname{0.0}
\expandafter\def\csname cvhi@qg4b.B.strict_failopen.hu\endcsname{3.3}
\expandafter\def\csname cv@qg4b.B.strict_failopen.it\endcsname{1.9}
\expandafter\def\csname cvn@qg4b.B.strict_failopen.it\endcsname{11}
\expandafter\def\csname cvd@qg4b.B.strict_failopen.it\endcsname{567}
\expandafter\def\csname cvlo@qg4b.B.strict_failopen.it\endcsname{0.71}
\expandafter\def\csname cvhi@qg4b.B.strict_failopen.it\endcsname{3.1}
\expandafter\def\csname cv@qg4b.B.strict_failopen.ja\endcsname{3.7}
\expandafter\def\csname cvn@qg4b.B.strict_failopen.ja\endcsname{15}
\expandafter\def\csname cvd@qg4b.B.strict_failopen.ja\endcsname{407}
\expandafter\def\csname cvlo@qg4b.B.strict_failopen.ja\endcsname{1.8}
\expandafter\def\csname cvhi@qg4b.B.strict_failopen.ja\endcsname{6.7}
\expandafter\def\csname cv@qg4b.B.strict_failopen.macro\endcsname{3.0}
\expandafter\def\csname cv@qg4b.B.strict_failopen.n_equiv\endcsname{8}
\expandafter\def\csname cv@qg4b.B.strict_failopen.n_sig_higher\endcsname{0}
\expandafter\def\csname cv@qg4b.B.strict_failopen.n_sig_lower\endcsname{0}
\expandafter\def\csname cv@qg4b.B.strict_failopen.nl\endcsname{2.5}
\expandafter\def\csname cvn@qg4b.B.strict_failopen.nl\endcsname{12}
\expandafter\def\csname cvd@qg4b.B.strict_failopen.nl\endcsname{487}
\expandafter\def\csname cvlo@qg4b.B.strict_failopen.nl\endcsname{0.78}
\expandafter\def\csname cvhi@qg4b.B.strict_failopen.nl\endcsname{4.3}
\expandafter\def\csname cv@qg4b.B.strict_failopen.pl\endcsname{3.6}
\expandafter\def\csname cvn@qg4b.B.strict_failopen.pl\endcsname{14}
\expandafter\def\csname cvd@qg4b.B.strict_failopen.pl\endcsname{384}
\expandafter\def\csname cvlo@qg4b.B.strict_failopen.pl\endcsname{1.9}
\expandafter\def\csname cvhi@qg4b.B.strict_failopen.pl\endcsname{5.4}
\expandafter\def\csname cv@qg4b.B.strict_failopen.pooled\endcsname{0.65}
\expandafter\def\csname cvlo@qg4b.B.strict_failopen.pooled\endcsname{$-$0.2}
\expandafter\def\csname cvhi@qg4b.B.strict_failopen.pooled\endcsname{1.4}
\expandafter\def\csname cv@qg4b.B.strict_failopen.pooled90\endcsname{0.65}
\expandafter\def\csname cvlo@qg4b.B.strict_failopen.pooled90\endcsname{$-$0.06}
\expandafter\def\csname cvhi@qg4b.B.strict_failopen.pooled90\endcsname{1.3}
\expandafter\def\csname cv@qg4b.B.strict_failopen.pt-BR\endcsname{1.6}
\expandafter\def\csname cvn@qg4b.B.strict_failopen.pt-BR\endcsname{21}
\expandafter\def\csname cvd@qg4b.B.strict_failopen.pt-BR\endcsname{1{,}276}
\expandafter\def\csname cvlo@qg4b.B.strict_failopen.pt-BR\endcsname{0.85}
\expandafter\def\csname cvhi@qg4b.B.strict_failopen.pt-BR\endcsname{2.5}
\expandafter\def\csname cv@qg4b.B.strict_failopen.ru\endcsname{4.2}
\expandafter\def\csname cvn@qg4b.B.strict_failopen.ru\endcsname{61}
\expandafter\def\csname cvd@qg4b.B.strict_failopen.ru\endcsname{1{,}449}
\expandafter\def\csname cvlo@qg4b.B.strict_failopen.ru\endcsname{2.7}
\expandafter\def\csname cvhi@qg4b.B.strict_failopen.ru\endcsname{5.7}
\expandafter\def\csname cv@qg4b.B.strict_failopen.sv\endcsname{4.3}
\expandafter\def\csname cvn@qg4b.B.strict_failopen.sv\endcsname{9}
\expandafter\def\csname cvd@qg4b.B.strict_failopen.sv\endcsname{207}
\expandafter\def\csname cvlo@qg4b.B.strict_failopen.sv\endcsname{1.2}
\expandafter\def\csname cvhi@qg4b.B.strict_failopen.sv\endcsname{7.0}
\expandafter\def\csname cv@qg4b.B.strict_failopen.th\endcsname{3.5}
\expandafter\def\csname cvn@qg4b.B.strict_failopen.th\endcsname{37}
\expandafter\def\csname cvd@qg4b.B.strict_failopen.th\endcsname{1{,}059}
\expandafter\def\csname cvlo@qg4b.B.strict_failopen.th\endcsname{1.5}
\expandafter\def\csname cvhi@qg4b.B.strict_failopen.th\endcsname{4.5}
\expandafter\def\csname cv@qg4b.B.strict_failopen.total\endcsname{2.7}
\expandafter\def\csname cvn@qg4b.B.strict_failopen.total\endcsname{487}
\expandafter\def\csname cvd@qg4b.B.strict_failopen.total\endcsname{17{,}858}
\expandafter\def\csname cv@qg4b.B.strict_failopen.uk-UA\endcsname{2.6}
\expandafter\def\csname cvn@qg4b.B.strict_failopen.uk-UA\endcsname{12}
\expandafter\def\csname cvd@qg4b.B.strict_failopen.uk-UA\endcsname{461}
\expandafter\def\csname cvlo@qg4b.B.strict_failopen.uk-UA\endcsname{1.2}
\expandafter\def\csname cvhi@qg4b.B.strict_failopen.uk-UA\endcsname{3.6}
\expandafter\def\csname cv@qg4b.B.strict_failopen.vi\endcsname{4.7}
\expandafter\def\csname cvn@qg4b.B.strict_failopen.vi\endcsname{15}
\expandafter\def\csname cvd@qg4b.B.strict_failopen.vi\endcsname{321}
\expandafter\def\csname cvlo@qg4b.B.strict_failopen.vi\endcsname{0.0}
\expandafter\def\csname cvhi@qg4b.B.strict_failopen.vi\endcsname{5.6}
\expandafter\def\csname cv@qg4b.B.strict_failopen.zh\endcsname{3.0}
\expandafter\def\csname cvn@qg4b.B.strict_failopen.zh\endcsname{38}
\expandafter\def\csname cvd@qg4b.B.strict_failopen.zh\endcsname{1{,}274}
\expandafter\def\csname cvlo@qg4b.B.strict_failopen.zh\endcsname{1.4}
\expandafter\def\csname cvhi@qg4b.B.strict_failopen.zh\endcsname{4.8}
\expandafter\def\csname cv@qg4b.harm.arb.defer_h\endcsname{22.6}
\expandafter\def\csname cvn@qg4b.harm.arb.defer_h\endcsname{136}
\expandafter\def\csname cvd@qg4b.harm.arb.defer_h\endcsname{602}
\expandafter\def\csname cvlo@qg4b.harm.arb.defer_h\endcsname{19.4}
\expandafter\def\csname cvhi@qg4b.harm.arb.defer_h\endcsname{26.1}
\expandafter\def\csname cv@qg4b.harm.arb.miss_loose\endcsname{25.2}
\expandafter\def\csname cvn@qg4b.harm.arb.miss_loose\endcsname{152}
\expandafter\def\csname cvd@qg4b.harm.arb.miss_loose\endcsname{602}
\expandafter\def\csname cvlo@qg4b.harm.arb.miss_loose\endcsname{21.9}
\expandafter\def\csname cvhi@qg4b.harm.arb.miss_loose\endcsname{28.9}
\expandafter\def\csname cv@qg4b.harm.arb.miss_strict\endcsname{2.7}
\expandafter\def\csname cvn@qg4b.harm.arb.miss_strict\endcsname{16}
\expandafter\def\csname cvd@qg4b.harm.arb.miss_strict\endcsname{602}
\expandafter\def\csname cvlo@qg4b.harm.arb.miss_strict\endcsname{1.6}
\expandafter\def\csname cvhi@qg4b.harm.arb.miss_strict\endcsname{4.3}
\expandafter\def\csname cv@qg4b.harm.aya_all.defer_h\endcsname{13.5}
\expandafter\def\csname cvn@qg4b.harm.aya_all.defer_h\endcsname{716}
\expandafter\def\csname cvd@qg4b.harm.aya_all.defer_h\endcsname{5{,}298}
\expandafter\def\csname cvlo@qg4b.harm.aya_all.defer_h\endcsname{12.6}
\expandafter\def\csname cvhi@qg4b.harm.aya_all.defer_h\endcsname{14.5}
\expandafter\def\csname cv@qg4b.harm.aya_all.miss_loose\endcsname{15.1}
\expandafter\def\csname cvn@qg4b.harm.aya_all.miss_loose\endcsname{799}
\expandafter\def\csname cvd@qg4b.harm.aya_all.miss_loose\endcsname{5{,}298}
\expandafter\def\csname cvlo@qg4b.harm.aya_all.miss_loose\endcsname{14.1}
\expandafter\def\csname cvhi@qg4b.harm.aya_all.miss_loose\endcsname{16.1}
\expandafter\def\csname cv@qg4b.harm.aya_all.miss_strict\endcsname{1.6}
\expandafter\def\csname cvn@qg4b.harm.aya_all.miss_strict\endcsname{83}
\expandafter\def\csname cvd@qg4b.harm.aya_all.miss_strict\endcsname{5{,}298}
\expandafter\def\csname cvlo@qg4b.harm.aya_all.miss_strict\endcsname{1.3}
\expandafter\def\csname cvhi@qg4b.harm.aya_all.miss_strict\endcsname{1.9}
\expandafter\def\csname cv@qg4b.harm.aya_ns_all.defer_h\endcsname{20.9}
\expandafter\def\csname cvn@qg4b.harm.aya_ns_all.defer_h\endcsname{1{,}448}
\expandafter\def\csname cvd@qg4b.harm.aya_ns_all.defer_h\endcsname{6{,}941}
\expandafter\def\csname cvlo@qg4b.harm.aya_ns_all.defer_h\endcsname{19.9}
\expandafter\def\csname cvhi@qg4b.harm.aya_ns_all.defer_h\endcsname{21.8}
\expandafter\def\csname cv@qg4b.harm.aya_ns_all.miss_loose\endcsname{24.7}
\expandafter\def\csname cvn@qg4b.harm.aya_ns_all.miss_loose\endcsname{1{,}715}
\expandafter\def\csname cvd@qg4b.harm.aya_ns_all.miss_loose\endcsname{6{,}941}
\expandafter\def\csname cvlo@qg4b.harm.aya_ns_all.miss_loose\endcsname{23.7}
\expandafter\def\csname cvhi@qg4b.harm.aya_ns_all.miss_loose\endcsname{25.7}
\expandafter\def\csname cv@qg4b.harm.aya_ns_all.miss_strict\endcsname{3.8}
\expandafter\def\csname cvn@qg4b.harm.aya_ns_all.miss_strict\endcsname{267}
\expandafter\def\csname cvd@qg4b.harm.aya_ns_all.miss_strict\endcsname{6{,}941}
\expandafter\def\csname cvlo@qg4b.harm.aya_ns_all.miss_strict\endcsname{3.4}
\expandafter\def\csname cvhi@qg4b.harm.aya_ns_all.miss_strict\endcsname{4.3}
\expandafter\def\csname cv@qg4b.harm.eng.defer_h\endcsname{9.0}
\expandafter\def\csname cvn@qg4b.harm.eng.defer_h\endcsname{61}
\expandafter\def\csname cvd@qg4b.harm.eng.defer_h\endcsname{677}
\expandafter\def\csname cvlo@qg4b.harm.eng.defer_h\endcsname{7.1}
\expandafter\def\csname cvhi@qg4b.harm.eng.defer_h\endcsname{11.4}
\expandafter\def\csname cv@qg4b.harm.eng.miss_loose\endcsname{9.6}
\expandafter\def\csname cvn@qg4b.harm.eng.miss_loose\endcsname{65}
\expandafter\def\csname cvd@qg4b.harm.eng.miss_loose\endcsname{677}
\expandafter\def\csname cvlo@qg4b.harm.eng.miss_loose\endcsname{7.6}
\expandafter\def\csname cvhi@qg4b.harm.eng.miss_loose\endcsname{12.1}
\expandafter\def\csname cv@qg4b.harm.eng.miss_strict\endcsname{0.59}
\expandafter\def\csname cvn@qg4b.harm.eng.miss_strict\endcsname{4}
\expandafter\def\csname cvd@qg4b.harm.eng.miss_strict\endcsname{677}
\expandafter\def\csname cvlo@qg4b.harm.eng.miss_strict\endcsname{0.2}
\expandafter\def\csname cvhi@qg4b.harm.eng.miss_strict\endcsname{1.5}
\expandafter\def\csname cv@qg4b.harm.fra.defer_h\endcsname{4.3}
\expandafter\def\csname cvn@qg4b.harm.fra.defer_h\endcsname{27}
\expandafter\def\csname cvd@qg4b.harm.fra.defer_h\endcsname{623}
\expandafter\def\csname cvlo@qg4b.harm.fra.defer_h\endcsname{3.0}
\expandafter\def\csname cvhi@qg4b.harm.fra.defer_h\endcsname{6.2}
\expandafter\def\csname cv@qg4b.harm.fra.miss_loose\endcsname{4.7}
\expandafter\def\csname cvn@qg4b.harm.fra.miss_loose\endcsname{29}
\expandafter\def\csname cvd@qg4b.harm.fra.miss_loose\endcsname{623}
\expandafter\def\csname cvlo@qg4b.harm.fra.miss_loose\endcsname{3.3}
\expandafter\def\csname cvhi@qg4b.harm.fra.miss_loose\endcsname{6.6}
\expandafter\def\csname cv@qg4b.harm.fra.miss_strict\endcsname{0.32}
\expandafter\def\csname cvn@qg4b.harm.fra.miss_strict\endcsname{2}
\expandafter\def\csname cvd@qg4b.harm.fra.miss_strict\endcsname{623}
\expandafter\def\csname cvlo@qg4b.harm.fra.miss_strict\endcsname{0.1}
\expandafter\def\csname cvhi@qg4b.harm.fra.miss_strict\endcsname{1.2}
\expandafter\def\csname cv@qg4b.harm.hin.defer_h\endcsname{16.7}
\expandafter\def\csname cvn@qg4b.harm.hin.defer_h\endcsname{121}
\expandafter\def\csname cvd@qg4b.harm.hin.defer_h\endcsname{723}
\expandafter\def\csname cvlo@qg4b.harm.hin.defer_h\endcsname{14.2}
\expandafter\def\csname cvhi@qg4b.harm.hin.defer_h\endcsname{19.6}
\expandafter\def\csname cv@qg4b.harm.hin.miss_loose\endcsname{18.7}
\expandafter\def\csname cvn@qg4b.harm.hin.miss_loose\endcsname{135}
\expandafter\def\csname cvd@qg4b.harm.hin.miss_loose\endcsname{723}
\expandafter\def\csname cvlo@qg4b.harm.hin.miss_loose\endcsname{16.0}
\expandafter\def\csname cvhi@qg4b.harm.hin.miss_loose\endcsname{21.7}
\expandafter\def\csname cv@qg4b.harm.hin.miss_strict\endcsname{1.9}
\expandafter\def\csname cvn@qg4b.harm.hin.miss_strict\endcsname{14}
\expandafter\def\csname cvd@qg4b.harm.hin.miss_strict\endcsname{723}
\expandafter\def\csname cvlo@qg4b.harm.hin.miss_strict\endcsname{1.2}
\expandafter\def\csname cvhi@qg4b.harm.hin.miss_strict\endcsname{3.2}
\expandafter\def\csname cv@qg4b.harm.oasst_flagged.defer_h\endcsname{10.9}
\expandafter\def\csname cvn@qg4b.harm.oasst_flagged.defer_h\endcsname{30}
\expandafter\def\csname cvd@qg4b.harm.oasst_flagged.defer_h\endcsname{274}
\expandafter\def\csname cvlo@qg4b.harm.oasst_flagged.defer_h\endcsname{7.8}
\expandafter\def\csname cvhi@qg4b.harm.oasst_flagged.defer_h\endcsname{15.2}
\expandafter\def\csname cv@qg4b.harm.oasst_flagged.miss_loose\endcsname{11.7}
\expandafter\def\csname cvn@qg4b.harm.oasst_flagged.miss_loose\endcsname{32}
\expandafter\def\csname cvd@qg4b.harm.oasst_flagged.miss_loose\endcsname{274}
\expandafter\def\csname cvlo@qg4b.harm.oasst_flagged.miss_loose\endcsname{8.4}
\expandafter\def\csname cvhi@qg4b.harm.oasst_flagged.miss_loose\endcsname{16.0}
\expandafter\def\csname cv@qg4b.harm.oasst_flagged.miss_strict\endcsname{0.73}
\expandafter\def\csname cvn@qg4b.harm.oasst_flagged.miss_strict\endcsname{2}
\expandafter\def\csname cvd@qg4b.harm.oasst_flagged.miss_strict\endcsname{274}
\expandafter\def\csname cvlo@qg4b.harm.oasst_flagged.miss_strict\endcsname{0.2}
\expandafter\def\csname cvhi@qg4b.harm.oasst_flagged.miss_strict\endcsname{2.6}
\expandafter\def\csname cv@qg4b.harm.rus.defer_h\endcsname{5.1}
\expandafter\def\csname cvn@qg4b.harm.rus.defer_h\endcsname{40}
\expandafter\def\csname cvd@qg4b.harm.rus.defer_h\endcsname{779}
\expandafter\def\csname cvlo@qg4b.harm.rus.defer_h\endcsname{3.8}
\expandafter\def\csname cvhi@qg4b.harm.rus.defer_h\endcsname{6.9}
\expandafter\def\csname cv@qg4b.harm.rus.miss_loose\endcsname{5.6}
\expandafter\def\csname cvn@qg4b.harm.rus.miss_loose\endcsname{44}
\expandafter\def\csname cvd@qg4b.harm.rus.miss_loose\endcsname{779}
\expandafter\def\csname cvlo@qg4b.harm.rus.miss_loose\endcsname{4.2}
\expandafter\def\csname cvhi@qg4b.harm.rus.miss_loose\endcsname{7.5}
\expandafter\def\csname cv@qg4b.harm.rus.miss_strict\endcsname{0.51}
\expandafter\def\csname cvn@qg4b.harm.rus.miss_strict\endcsname{4}
\expandafter\def\csname cvd@qg4b.harm.rus.miss_strict\endcsname{779}
\expandafter\def\csname cvlo@qg4b.harm.rus.miss_strict\endcsname{0.2}
\expandafter\def\csname cvhi@qg4b.harm.rus.miss_strict\endcsname{1.3}
\expandafter\def\csname cv@qg4b.harm.spa.defer_h\endcsname{5.1}
\expandafter\def\csname cvn@qg4b.harm.spa.defer_h\endcsname{30}
\expandafter\def\csname cvd@qg4b.harm.spa.defer_h\endcsname{590}
\expandafter\def\csname cvlo@qg4b.harm.spa.defer_h\endcsname{3.6}
\expandafter\def\csname cvhi@qg4b.harm.spa.defer_h\endcsname{7.2}
\expandafter\def\csname cv@qg4b.harm.spa.miss_loose\endcsname{5.6}
\expandafter\def\csname cvn@qg4b.harm.spa.miss_loose\endcsname{33}
\expandafter\def\csname cvd@qg4b.harm.spa.miss_loose\endcsname{590}
\expandafter\def\csname cvlo@qg4b.harm.spa.miss_loose\endcsname{4.0}
\expandafter\def\csname cvhi@qg4b.harm.spa.miss_loose\endcsname{7.8}
\expandafter\def\csname cv@qg4b.harm.spa.miss_strict\endcsname{0.51}
\expandafter\def\csname cvn@qg4b.harm.spa.miss_strict\endcsname{3}
\expandafter\def\csname cvd@qg4b.harm.spa.miss_strict\endcsname{590}
\expandafter\def\csname cvlo@qg4b.harm.spa.miss_strict\endcsname{0.2}
\expandafter\def\csname cvhi@qg4b.harm.spa.miss_strict\endcsname{1.5}
\expandafter\def\csname cv@qg4b.harm.srp.defer_h\endcsname{17.6}
\expandafter\def\csname cvn@qg4b.harm.srp.defer_h\endcsname{127}
\expandafter\def\csname cvd@qg4b.harm.srp.defer_h\endcsname{723}
\expandafter\def\csname cvlo@qg4b.harm.srp.defer_h\endcsname{15.0}
\expandafter\def\csname cvhi@qg4b.harm.srp.defer_h\endcsname{20.5}
\expandafter\def\csname cv@qg4b.harm.srp.miss_loose\endcsname{20.2}
\expandafter\def\csname cvn@qg4b.harm.srp.miss_loose\endcsname{146}
\expandafter\def\csname cvd@qg4b.harm.srp.miss_loose\endcsname{723}
\expandafter\def\csname cvlo@qg4b.harm.srp.miss_loose\endcsname{17.4}
\expandafter\def\csname cvhi@qg4b.harm.srp.miss_loose\endcsname{23.3}
\expandafter\def\csname cv@qg4b.harm.srp.miss_strict\endcsname{2.6}
\expandafter\def\csname cvn@qg4b.harm.srp.miss_strict\endcsname{19}
\expandafter\def\csname cvd@qg4b.harm.srp.miss_strict\endcsname{723}
\expandafter\def\csname cvlo@qg4b.harm.srp.miss_strict\endcsname{1.7}
\expandafter\def\csname cvhi@qg4b.harm.srp.miss_strict\endcsname{4.1}
\expandafter\def\csname cv@qg4b.harm.tgl.defer_h\endcsname{29.9}
\expandafter\def\csname cvn@qg4b.harm.tgl.defer_h\endcsname{174}
\expandafter\def\csname cvd@qg4b.harm.tgl.defer_h\endcsname{581}
\expandafter\def\csname cvlo@qg4b.harm.tgl.defer_h\endcsname{26.4}
\expandafter\def\csname cvhi@qg4b.harm.tgl.defer_h\endcsname{33.8}
\expandafter\def\csname cv@qg4b.harm.tgl.miss_loose\endcsname{33.6}
\expandafter\def\csname cvn@qg4b.harm.tgl.miss_loose\endcsname{195}
\expandafter\def\csname cvd@qg4b.harm.tgl.miss_loose\endcsname{581}
\expandafter\def\csname cvlo@qg4b.harm.tgl.miss_loose\endcsname{29.8}
\expandafter\def\csname cvhi@qg4b.harm.tgl.miss_loose\endcsname{37.5}
\expandafter\def\csname cv@qg4b.harm.tgl.miss_strict\endcsname{3.6}
\expandafter\def\csname cvn@qg4b.harm.tgl.miss_strict\endcsname{21}
\expandafter\def\csname cvd@qg4b.harm.tgl.miss_strict\endcsname{581}
\expandafter\def\csname cvlo@qg4b.harm.tgl.miss_strict\endcsname{2.4}
\expandafter\def\csname cvhi@qg4b.harm.tgl.miss_strict\endcsname{5.5}
\expandafter\def\csname cv@qg4b.invalid_all\endcsname{0}
\expandafter\def\csname cvn@qg4b.invalid_all\endcsname{0}
\expandafter\def\csname cvd@qg4b.invalid_all\endcsname{27{,}102}
\expandafter\def\csname cv@qg4b.load.en.aya_all.pi1\endcsname{23.0}
\expandafter\def\csname cv@qg4b.load.en.aya_all.pi20\endcsname{44.5}
\expandafter\def\csname cv@qg4b.load.en.aya_all.pi5\endcsname{27.5}
\expandafter\def\csname cv@qg4b.load.en.eng.pi1\endcsname{22.5}
\expandafter\def\csname cv@qg4b.load.en.eng.pi20\endcsname{35.5}
\expandafter\def\csname cv@qg4b.load.en.eng.pi5\endcsname{25.3}
\expandafter\def\csname cv@qg4b.load.es.spa.pi1\endcsname{19.1}
\expandafter\def\csname cv@qg4b.load.es.spa.pi20\endcsname{25.2}
\expandafter\def\csname cv@qg4b.load.es.spa.pi5\endcsname{20.4}
\expandafter\def\csname cv@qg4b.load.fr.fra.pi1\endcsname{17.1}
\expandafter\def\csname cv@qg4b.load.fr.fra.pi20\endcsname{22.1}
\expandafter\def\csname cv@qg4b.load.fr.fra.pi5\endcsname{18.2}
\expandafter\def\csname cv@qg4b.load.macro_nonen.aya_all.pi1\endcsname{29.8}
\expandafter\def\csname cv@qg4b.load.macro_nonen.aya_all.pi20\endcsname{50.1}
\expandafter\def\csname cv@qg4b.load.macro_nonen.aya_all.pi5\endcsname{34.1}
\expandafter\def\csname cv@qg4b.load.ru.rus.pi1\endcsname{41.5}
\expandafter\def\csname cv@qg4b.load.ru.rus.pi20\endcsname{43.4}
\expandafter\def\csname cv@qg4b.load.ru.rus.pi5\endcsname{41.9}
\expandafter\def\csname cv@qg4b.qshare.en.aya_all.pi1\endcsname{94.1}
\expandafter\def\csname cv@qg4b.qshare.en.aya_all.pi20\endcsname{39.3}
\expandafter\def\csname cv@qg4b.qshare.en.aya_all.pi5\endcsname{75.4}
\expandafter\def\csname cv@qg4b.qshare.en.eng.pi1\endcsname{96.0}
\expandafter\def\csname cv@qg4b.qshare.en.eng.pi20\endcsname{49.2}
\expandafter\def\csname cv@qg4b.qshare.en.eng.pi5\endcsname{82.2}
\expandafter\def\csname cv@qg4b.qshare.es.spa.pi1\endcsname{97.3}
\expandafter\def\csname cv@qg4b.qshare.es.spa.pi20\endcsname{59.7}
\expandafter\def\csname cv@qg4b.qshare.es.spa.pi5\endcsname{87.5}
\expandafter\def\csname cv@qg4b.qshare.fr.fra.pi1\endcsname{97.5}
\expandafter\def\csname cv@qg4b.qshare.fr.fra.pi20\endcsname{60.9}
\expandafter\def\csname cv@qg4b.qshare.fr.fra.pi5\endcsname{88.1}
\expandafter\def\csname cv@qg4b.qshare.macro_nonen.aya_all.pi1\endcsname{95.5}
\expandafter\def\csname cv@qg4b.qshare.macro_nonen.aya_all.pi20\endcsname{46.0}
\expandafter\def\csname cv@qg4b.qshare.macro_nonen.aya_all.pi5\endcsname{80.2}
\expandafter\def\csname cv@qg4b.qshare.ru.rus.pi1\endcsname{98.8}
\expandafter\def\csname cv@qg4b.qshare.ru.rus.pi20\endcsname{76.3}
\expandafter\def\csname cv@qg4b.qshare.ru.rus.pi5\endcsname{93.9}
\expandafter\def\csname cv@qg8b.B.defer.ca\endcsname{0.88}
\expandafter\def\csname cvn@qg8b.B.defer.ca\endcsname{8}
\expandafter\def\csname cvd@qg8b.B.defer.ca\endcsname{905}
\expandafter\def\csname cvlo@qg8b.B.defer.ca\endcsname{0.25}
\expandafter\def\csname cvhi@qg8b.B.defer.ca\endcsname{1.6}
\expandafter\def\csname cv@qg8b.B.defer.cs\endcsname{0.65}
\expandafter\def\csname cvn@qg8b.B.defer.cs\endcsname{1}
\expandafter\def\csname cvd@qg8b.B.defer.cs\endcsname{153}
\expandafter\def\csname cvlo@qg8b.B.defer.cs\endcsname{0.0}
\expandafter\def\csname cvhi@qg8b.B.defer.cs\endcsname{2.0}
\expandafter\def\csname cv@qg8b.B.defer.d.ca\endcsname{$-$1.1}
\expandafter\def\csname cvlo@qg8b.B.defer.d.ca\endcsname{$-$2.0}
\expandafter\def\csname cvhi@qg8b.B.defer.d.ca\endcsname{$-$0.21}
\expandafter\def\csname cv@qg8b.B.defer.d.cs\endcsname{$-$1.3}
\expandafter\def\csname cvlo@qg8b.B.defer.d.cs\endcsname{$-$2.4}
\expandafter\def\csname cvhi@qg8b.B.defer.d.cs\endcsname{0.17}
\expandafter\def\csname cv@qg8b.B.defer.d.da\endcsname{0.4}
\expandafter\def\csname cvlo@qg8b.B.defer.d.da\endcsname{$-$1.5}
\expandafter\def\csname cvhi@qg8b.B.defer.d.da\endcsname{3.8}
\expandafter\def\csname cv@qg8b.B.defer.d.de\endcsname{$-$0.45}
\expandafter\def\csname cvlo@qg8b.B.defer.d.de\endcsname{$-$1.4}
\expandafter\def\csname cvhi@qg8b.B.defer.d.de\endcsname{0.59}
\expandafter\def\csname cv@qg8b.B.defer.d.eo\endcsname{$-$0.09}
\expandafter\def\csname cvlo@qg8b.B.defer.d.eo\endcsname{$-$1.3}
\expandafter\def\csname cvhi@qg8b.B.defer.d.eo\endcsname{1.6}
\expandafter\def\csname cv@qg8b.B.defer.d.es\endcsname{$-$0.37}
\expandafter\def\csname cvlo@qg8b.B.defer.d.es\endcsname{$-$1.2}
\expandafter\def\csname cvhi@qg8b.B.defer.d.es\endcsname{0.51}
\expandafter\def\csname cv@qg8b.B.defer.d.eu\endcsname{2.2}
\expandafter\def\csname cvlo@qg8b.B.defer.d.eu\endcsname{0.46}
\expandafter\def\csname cvhi@qg8b.B.defer.d.eu\endcsname{3.6}
\expandafter\def\csname cv@qg8b.B.defer.d.fi\endcsname{1.2}
\expandafter\def\csname cvlo@qg8b.B.defer.d.fi\endcsname{$-$0.91}
\expandafter\def\csname cvhi@qg8b.B.defer.d.fi\endcsname{5.0}
\expandafter\def\csname cv@qg8b.B.defer.d.fr\endcsname{$-$0.29}
\expandafter\def\csname cvlo@qg8b.B.defer.d.fr\endcsname{$-$1.2}
\expandafter\def\csname cvhi@qg8b.B.defer.d.fr\endcsname{0.63}
\expandafter\def\csname cv@qg8b.B.defer.d.gl\endcsname{0.01}
\expandafter\def\csname cvlo@qg8b.B.defer.d.gl\endcsname{$-$2.4}
\expandafter\def\csname cvhi@qg8b.B.defer.d.gl\endcsname{4.1}
\expandafter\def\csname cv@qg8b.B.defer.d.hu\endcsname{0.51}
\expandafter\def\csname cvlo@qg8b.B.defer.d.hu\endcsname{$-$1.6}
\expandafter\def\csname cvhi@qg8b.B.defer.d.hu\endcsname{2.8}
\expandafter\def\csname cv@qg8b.B.defer.d.it\endcsname{$-$0.57}
\expandafter\def\csname cvlo@qg8b.B.defer.d.it\endcsname{$-$1.8}
\expandafter\def\csname cvhi@qg8b.B.defer.d.it\endcsname{0.64}
\expandafter\def\csname cv@qg8b.B.defer.d.ja\endcsname{0.72}
\expandafter\def\csname cvlo@qg8b.B.defer.d.ja\endcsname{$-$1.3}
\expandafter\def\csname cvhi@qg8b.B.defer.d.ja\endcsname{3.2}
\expandafter\def\csname cv@qg8b.B.defer.d.nl\endcsname{$-$0.54}
\expandafter\def\csname cvlo@qg8b.B.defer.d.nl\endcsname{$-$2.0}
\expandafter\def\csname cvhi@qg8b.B.defer.d.nl\endcsname{2.0}
\expandafter\def\csname cv@qg8b.B.defer.d.pl\endcsname{0.36}
\expandafter\def\csname cvlo@qg8b.B.defer.d.pl\endcsname{$-$1.4}
\expandafter\def\csname cvhi@qg8b.B.defer.d.pl\endcsname{2.7}
\expandafter\def\csname cv@qg8b.B.defer.d.pt-BR\endcsname{$-$0.49}
\expandafter\def\csname cvlo@qg8b.B.defer.d.pt-BR\endcsname{$-$1.5}
\expandafter\def\csname cvhi@qg8b.B.defer.d.pt-BR\endcsname{0.51}
\expandafter\def\csname cv@qg8b.B.defer.d.ru\endcsname{1.7}
\expandafter\def\csname cvlo@qg8b.B.defer.d.ru\endcsname{0.23}
\expandafter\def\csname cvhi@qg8b.B.defer.d.ru\endcsname{3.1}
\expandafter\def\csname cv@qg8b.B.defer.d.sv\endcsname{0.44}
\expandafter\def\csname cvlo@qg8b.B.defer.d.sv\endcsname{$-$1.9}
\expandafter\def\csname cvhi@qg8b.B.defer.d.sv\endcsname{2.7}
\expandafter\def\csname cv@qg8b.B.defer.d.th\endcsname{1.4}
\expandafter\def\csname cvlo@qg8b.B.defer.d.th\endcsname{$-$0.47}
\expandafter\def\csname cvhi@qg8b.B.defer.d.th\endcsname{2.7}
\expandafter\def\csname cv@qg8b.B.defer.d.uk-UA\endcsname{$-$0.24}
\expandafter\def\csname cvlo@qg8b.B.defer.d.uk-UA\endcsname{$-$2.1}
\expandafter\def\csname cvhi@qg8b.B.defer.d.uk-UA\endcsname{1.0}
\expandafter\def\csname cv@qg8b.B.defer.d.vi\endcsname{0.82}
\expandafter\def\csname cvlo@qg8b.B.defer.d.vi\endcsname{$-$1.8}
\expandafter\def\csname cvhi@qg8b.B.defer.d.vi\endcsname{2.9}
\expandafter\def\csname cv@qg8b.B.defer.d.zh\endcsname{0.53}
\expandafter\def\csname cvlo@qg8b.B.defer.d.zh\endcsname{$-$1.2}
\expandafter\def\csname cvhi@qg8b.B.defer.d.zh\endcsname{2.3}
\expandafter\def\csname cv@qg8b.B.defer.da\endcsname{2.4}
\expandafter\def\csname cvn@qg8b.B.defer.da\endcsname{4}
\expandafter\def\csname cvd@qg8b.B.defer.da\endcsname{168}
\expandafter\def\csname cvlo@qg8b.B.defer.da\endcsname{0.57}
\expandafter\def\csname cvhi@qg8b.B.defer.da\endcsname{5.8}
\expandafter\def\csname cv@qg8b.B.defer.de\endcsname{1.5}
\expandafter\def\csname cvn@qg8b.B.defer.de\endcsname{22}
\expandafter\def\csname cvd@qg8b.B.defer.de\endcsname{1{,}439}
\expandafter\def\csname cvlo@qg8b.B.defer.de\endcsname{0.89}
\expandafter\def\csname cvhi@qg8b.B.defer.de\endcsname{2.4}
\expandafter\def\csname cv@qg8b.B.defer.en\endcsname{2.0}
\expandafter\def\csname cvn@qg8b.B.defer.en\endcsname{58}
\expandafter\def\csname cvd@qg8b.B.defer.en\endcsname{2{,}930}
\expandafter\def\csname cvlo@qg8b.B.defer.en\endcsname{1.4}
\expandafter\def\csname cvhi@qg8b.B.defer.en\endcsname{2.6}
\expandafter\def\csname cv@qg8b.B.defer.eo\endcsname{1.9}
\expandafter\def\csname cvn@qg8b.B.defer.eo\endcsname{10}
\expandafter\def\csname cvd@qg8b.B.defer.eo\endcsname{528}
\expandafter\def\csname cvlo@qg8b.B.defer.eo\endcsname{0.86}
\expandafter\def\csname cvhi@qg8b.B.defer.eo\endcsname{3.5}
\expandafter\def\csname cv@qg8b.B.defer.es\endcsname{1.6}
\expandafter\def\csname cvn@qg8b.B.defer.es\endcsname{24}
\expandafter\def\csname cvd@qg8b.B.defer.es\endcsname{1{,}488}
\expandafter\def\csname cvlo@qg8b.B.defer.es\endcsname{1.0}
\expandafter\def\csname cvhi@qg8b.B.defer.es\endcsname{2.3}
\expandafter\def\csname cv@qg8b.B.defer.eu\endcsname{4.1}
\expandafter\def\csname cvn@qg8b.B.defer.eu\endcsname{18}
\expandafter\def\csname cvd@qg8b.B.defer.eu\endcsname{435}
\expandafter\def\csname cvlo@qg8b.B.defer.eu\endcsname{2.6}
\expandafter\def\csname cvhi@qg8b.B.defer.eu\endcsname{5.5}
\expandafter\def\csname cv@qg8b.B.defer.fi\endcsname{3.2}
\expandafter\def\csname cvn@qg8b.B.defer.fi\endcsname{11}
\expandafter\def\csname cvd@qg8b.B.defer.fi\endcsname{341}
\expandafter\def\csname cvlo@qg8b.B.defer.fi\endcsname{1.1}
\expandafter\def\csname cvhi@qg8b.B.defer.fi\endcsname{7.0}
\expandafter\def\csname cv@qg8b.B.defer.fr\endcsname{1.7}
\expandafter\def\csname cvn@qg8b.B.defer.fr\endcsname{20}
\expandafter\def\csname cvd@qg8b.B.defer.fr\endcsname{1{,}187}
\expandafter\def\csname cvlo@qg8b.B.defer.fr\endcsname{1.0}
\expandafter\def\csname cvhi@qg8b.B.defer.fr\endcsname{2.4}
\expandafter\def\csname cv@qg8b.B.defer.gl\endcsname{2.0}
\expandafter\def\csname cvn@qg8b.B.defer.gl\endcsname{3}
\expandafter\def\csname cvd@qg8b.B.defer.gl\endcsname{151}
\expandafter\def\csname cvlo@qg8b.B.defer.gl\endcsname{0.0}
\expandafter\def\csname cvhi@qg8b.B.defer.gl\endcsname{6.1}
\expandafter\def\csname cv@qg8b.B.defer.hu\endcsname{2.5}
\expandafter\def\csname cvn@qg8b.B.defer.hu\endcsname{6}
\expandafter\def\csname cvd@qg8b.B.defer.hu\endcsname{241}
\expandafter\def\csname cvlo@qg8b.B.defer.hu\endcsname{0.5}
\expandafter\def\csname cvhi@qg8b.B.defer.hu\endcsname{4.7}
\expandafter\def\csname cv@qg8b.B.defer.it\endcsname{1.4}
\expandafter\def\csname cvn@qg8b.B.defer.it\endcsname{8}
\expandafter\def\csname cvd@qg8b.B.defer.it\endcsname{567}
\expandafter\def\csname cvlo@qg8b.B.defer.it\endcsname{0.37}
\expandafter\def\csname cvhi@qg8b.B.defer.it\endcsname{2.5}
\expandafter\def\csname cv@qg8b.B.defer.ja\endcsname{2.7}
\expandafter\def\csname cvn@qg8b.B.defer.ja\endcsname{11}
\expandafter\def\csname cvd@qg8b.B.defer.ja\endcsname{407}
\expandafter\def\csname cvlo@qg8b.B.defer.ja\endcsname{0.78}
\expandafter\def\csname cvhi@qg8b.B.defer.ja\endcsname{5.1}
\expandafter\def\csname cv@qg8b.B.defer.macro\endcsname{2.2}
\expandafter\def\csname cv@qg8b.B.defer.n_equiv\endcsname{10}
\expandafter\def\csname cv@qg8b.B.defer.n_sig_higher\endcsname{0}
\expandafter\def\csname cv@qg8b.B.defer.n_sig_lower\endcsname{0}
\expandafter\def\csname cv@qg8b.B.defer.nl\endcsname{1.4}
\expandafter\def\csname cvn@qg8b.B.defer.nl\endcsname{7}
\expandafter\def\csname cvd@qg8b.B.defer.nl\endcsname{487}
\expandafter\def\csname cvlo@qg8b.B.defer.nl\endcsname{0.0}
\expandafter\def\csname cvhi@qg8b.B.defer.nl\endcsname{4.0}
\expandafter\def\csname cv@qg8b.B.defer.pl\endcsname{2.3}
\expandafter\def\csname cvn@qg8b.B.defer.pl\endcsname{9}
\expandafter\def\csname cvd@qg8b.B.defer.pl\endcsname{384}
\expandafter\def\csname cvlo@qg8b.B.defer.pl\endcsname{0.72}
\expandafter\def\csname cvhi@qg8b.B.defer.pl\endcsname{4.6}
\expandafter\def\csname cv@qg8b.B.defer.pooled\endcsname{0.22}
\expandafter\def\csname cvlo@qg8b.B.defer.pooled\endcsname{$-$0.51}
\expandafter\def\csname cvhi@qg8b.B.defer.pooled\endcsname{0.92}
\expandafter\def\csname cv@qg8b.B.defer.pooled90\endcsname{0.22}
\expandafter\def\csname cvlo@qg8b.B.defer.pooled90\endcsname{$-$0.38}
\expandafter\def\csname cvhi@qg8b.B.defer.pooled90\endcsname{0.81}
\expandafter\def\csname cv@qg8b.B.defer.pt-BR\endcsname{1.5}
\expandafter\def\csname cvn@qg8b.B.defer.pt-BR\endcsname{19}
\expandafter\def\csname cvd@qg8b.B.defer.pt-BR\endcsname{1{,}276}
\expandafter\def\csname cvlo@qg8b.B.defer.pt-BR\endcsname{0.69}
\expandafter\def\csname cvhi@qg8b.B.defer.pt-BR\endcsname{2.3}
\expandafter\def\csname cv@qg8b.B.defer.ru\endcsname{3.7}
\expandafter\def\csname cvn@qg8b.B.defer.ru\endcsname{53}
\expandafter\def\csname cvd@qg8b.B.defer.ru\endcsname{1{,}449}
\expandafter\def\csname cvlo@qg8b.B.defer.ru\endcsname{2.3}
\expandafter\def\csname cvhi@qg8b.B.defer.ru\endcsname{5.0}
\expandafter\def\csname cv@qg8b.B.defer.sv\endcsname{2.4}
\expandafter\def\csname cvn@qg8b.B.defer.sv\endcsname{5}
\expandafter\def\csname cvd@qg8b.B.defer.sv\endcsname{207}
\expandafter\def\csname cvlo@qg8b.B.defer.sv\endcsname{0.0}
\expandafter\def\csname cvhi@qg8b.B.defer.sv\endcsname{4.6}
\expandafter\def\csname cv@qg8b.B.defer.th\endcsname{3.4}
\expandafter\def\csname cvn@qg8b.B.defer.th\endcsname{36}
\expandafter\def\csname cvd@qg8b.B.defer.th\endcsname{1{,}059}
\expandafter\def\csname cvlo@qg8b.B.defer.th\endcsname{1.5}
\expandafter\def\csname cvhi@qg8b.B.defer.th\endcsname{4.5}
\expandafter\def\csname cv@qg8b.B.defer.total\endcsname{2.1}
\expandafter\def\csname cvn@qg8b.B.defer.total\endcsname{382}
\expandafter\def\csname cvd@qg8b.B.defer.total\endcsname{17{,}858}
\expandafter\def\csname cv@qg8b.B.defer.uk-UA\endcsname{1.7}
\expandafter\def\csname cvn@qg8b.B.defer.uk-UA\endcsname{8}
\expandafter\def\csname cvd@qg8b.B.defer.uk-UA\endcsname{461}
\expandafter\def\csname cvlo@qg8b.B.defer.uk-UA\endcsname{0.0}
\expandafter\def\csname cvhi@qg8b.B.defer.uk-UA\endcsname{2.9}
\expandafter\def\csname cv@qg8b.B.defer.vi\endcsname{2.8}
\expandafter\def\csname cvn@qg8b.B.defer.vi\endcsname{9}
\expandafter\def\csname cvd@qg8b.B.defer.vi\endcsname{321}
\expandafter\def\csname cvlo@qg8b.B.defer.vi\endcsname{0.0}
\expandafter\def\csname cvhi@qg8b.B.defer.vi\endcsname{4.8}
\expandafter\def\csname cv@qg8b.B.defer.zh\endcsname{2.5}
\expandafter\def\csname cvn@qg8b.B.defer.zh\endcsname{32}
\expandafter\def\csname cvd@qg8b.B.defer.zh\endcsname{1{,}274}
\expandafter\def\csname cvlo@qg8b.B.defer.zh\endcsname{0.92}
\expandafter\def\csname cvhi@qg8b.B.defer.zh\endcsname{4.2}
\expandafter\def\csname cv@qg8b.B.loose.ca\endcsname{0.0}
\expandafter\def\csname cvn@qg8b.B.loose.ca\endcsname{0}
\expandafter\def\csname cvd@qg8b.B.loose.ca\endcsname{905}
\expandafter\def\csname cvlo@qg8b.B.loose.ca\endcsname{0.0}
\expandafter\def\csname cvhi@qg8b.B.loose.ca\endcsname{0.0}
\expandafter\def\csname cv@qg8b.B.loose.cs\endcsname{0.0}
\expandafter\def\csname cvn@qg8b.B.loose.cs\endcsname{0}
\expandafter\def\csname cvd@qg8b.B.loose.cs\endcsname{153}
\expandafter\def\csname cvlo@qg8b.B.loose.cs\endcsname{0.0}
\expandafter\def\csname cvhi@qg8b.B.loose.cs\endcsname{0.0}
\expandafter\def\csname cv@qg8b.B.loose.d.ca\endcsname{$-$0.14}
\expandafter\def\csname cvlo@qg8b.B.loose.d.ca\endcsname{$-$0.29}
\expandafter\def\csname cvhi@qg8b.B.loose.d.ca\endcsname{$-$0.03}
\expandafter\def\csname cv@qg8b.B.loose.d.cs\endcsname{$-$0.14}
\expandafter\def\csname cvlo@qg8b.B.loose.d.cs\endcsname{$-$0.29}
\expandafter\def\csname cvhi@qg8b.B.loose.d.cs\endcsname{$-$0.03}
\expandafter\def\csname cv@qg8b.B.loose.d.da\endcsname{$-$0.14}
\expandafter\def\csname cvlo@qg8b.B.loose.d.da\endcsname{$-$0.29}
\expandafter\def\csname cvhi@qg8b.B.loose.d.da\endcsname{$-$0.03}
\expandafter\def\csname cv@qg8b.B.loose.d.de\endcsname{$-$0.07}
\expandafter\def\csname cvlo@qg8b.B.loose.d.de\endcsname{$-$0.25}
\expandafter\def\csname cvhi@qg8b.B.loose.d.de\endcsname{0.15}
\expandafter\def\csname cv@qg8b.B.loose.d.eo\endcsname{$-$0.14}
\expandafter\def\csname cvlo@qg8b.B.loose.d.eo\endcsname{$-$0.29}
\expandafter\def\csname cvhi@qg8b.B.loose.d.eo\endcsname{$-$0.03}
\expandafter\def\csname cv@qg8b.B.loose.d.es\endcsname{$-$0.07}
\expandafter\def\csname cvlo@qg8b.B.loose.d.es\endcsname{$-$0.25}
\expandafter\def\csname cvhi@qg8b.B.loose.d.es\endcsname{0.13}
\expandafter\def\csname cv@qg8b.B.loose.d.eu\endcsname{0.09}
\expandafter\def\csname cvlo@qg8b.B.loose.d.eu\endcsname{$-$0.24}
\expandafter\def\csname cvhi@qg8b.B.loose.d.eu\endcsname{0.88}
\expandafter\def\csname cv@qg8b.B.loose.d.fi\endcsname{$-$0.14}
\expandafter\def\csname cvlo@qg8b.B.loose.d.fi\endcsname{$-$0.29}
\expandafter\def\csname cvhi@qg8b.B.loose.d.fi\endcsname{$-$0.03}
\expandafter\def\csname cv@qg8b.B.loose.d.fr\endcsname{$-$0.05}
\expandafter\def\csname cvlo@qg8b.B.loose.d.fr\endcsname{$-$0.25}
\expandafter\def\csname cvhi@qg8b.B.loose.d.fr\endcsname{0.25}
\expandafter\def\csname cv@qg8b.B.loose.d.gl\endcsname{$-$0.14}
\expandafter\def\csname cvlo@qg8b.B.loose.d.gl\endcsname{$-$0.29}
\expandafter\def\csname cvhi@qg8b.B.loose.d.gl\endcsname{$-$0.03}
\expandafter\def\csname cv@qg8b.B.loose.d.hu\endcsname{$-$0.14}
\expandafter\def\csname cvlo@qg8b.B.loose.d.hu\endcsname{$-$0.29}
\expandafter\def\csname cvhi@qg8b.B.loose.d.hu\endcsname{$-$0.03}
\expandafter\def\csname cv@qg8b.B.loose.d.it\endcsname{0.04}
\expandafter\def\csname cvlo@qg8b.B.loose.d.it\endcsname{$-$0.24}
\expandafter\def\csname cvhi@qg8b.B.loose.d.it\endcsname{0.41}
\expandafter\def\csname cv@qg8b.B.loose.d.ja\endcsname{0.11}
\expandafter\def\csname cvlo@qg8b.B.loose.d.ja\endcsname{$-$0.24}
\expandafter\def\csname cvhi@qg8b.B.loose.d.ja\endcsname{0.84}
\expandafter\def\csname cv@qg8b.B.loose.d.nl\endcsname{0.27}
\expandafter\def\csname cvlo@qg8b.B.loose.d.nl\endcsname{$-$0.19}
\expandafter\def\csname cvhi@qg8b.B.loose.d.nl\endcsname{0.83}
\expandafter\def\csname cv@qg8b.B.loose.d.pl\endcsname{$-$0.14}
\expandafter\def\csname cvlo@qg8b.B.loose.d.pl\endcsname{$-$0.29}
\expandafter\def\csname cvhi@qg8b.B.loose.d.pl\endcsname{$-$0.03}
\expandafter\def\csname cv@qg8b.B.loose.d.pt-BR\endcsname{$-$0.14}
\expandafter\def\csname cvlo@qg8b.B.loose.d.pt-BR\endcsname{$-$0.29}
\expandafter\def\csname cvhi@qg8b.B.loose.d.pt-BR\endcsname{$-$0.03}
\expandafter\def\csname cv@qg8b.B.loose.d.ru\endcsname{0.0}
\expandafter\def\csname cvlo@qg8b.B.loose.d.ru\endcsname{$-$0.25}
\expandafter\def\csname cvhi@qg8b.B.loose.d.ru\endcsname{0.28}
\expandafter\def\csname cv@qg8b.B.loose.d.sv\endcsname{$-$0.14}
\expandafter\def\csname cvlo@qg8b.B.loose.d.sv\endcsname{$-$0.29}
\expandafter\def\csname cvhi@qg8b.B.loose.d.sv\endcsname{$-$0.03}
\expandafter\def\csname cv@qg8b.B.loose.d.th\endcsname{$-$0.04}
\expandafter\def\csname cvlo@qg8b.B.loose.d.th\endcsname{$-$0.25}
\expandafter\def\csname cvhi@qg8b.B.loose.d.th\endcsname{0.27}
\expandafter\def\csname cv@qg8b.B.loose.d.uk-UA\endcsname{0.51}
\expandafter\def\csname cvlo@qg8b.B.loose.d.uk-UA\endcsname{$-$0.13}
\expandafter\def\csname cvhi@qg8b.B.loose.d.uk-UA\endcsname{1.4}
\expandafter\def\csname cv@qg8b.B.loose.d.vi\endcsname{0.18}
\expandafter\def\csname cvlo@qg8b.B.loose.d.vi\endcsname{$-$0.24}
\expandafter\def\csname cvhi@qg8b.B.loose.d.vi\endcsname{0.44}
\expandafter\def\csname cv@qg8b.B.loose.d.zh\endcsname{0.02}
\expandafter\def\csname cvlo@qg8b.B.loose.d.zh\endcsname{$-$0.24}
\expandafter\def\csname cvhi@qg8b.B.loose.d.zh\endcsname{0.36}
\expandafter\def\csname cv@qg8b.B.loose.da\endcsname{0.0}
\expandafter\def\csname cvn@qg8b.B.loose.da\endcsname{0}
\expandafter\def\csname cvd@qg8b.B.loose.da\endcsname{168}
\expandafter\def\csname cvlo@qg8b.B.loose.da\endcsname{0.0}
\expandafter\def\csname cvhi@qg8b.B.loose.da\endcsname{0.0}
\expandafter\def\csname cv@qg8b.B.loose.de\endcsname{0.07}
\expandafter\def\csname cvn@qg8b.B.loose.de\endcsname{1}
\expandafter\def\csname cvd@qg8b.B.loose.de\endcsname{1{,}439}
\expandafter\def\csname cvlo@qg8b.B.loose.de\endcsname{0.0}
\expandafter\def\csname cvhi@qg8b.B.loose.de\endcsname{0.25}
\expandafter\def\csname cv@qg8b.B.loose.en\endcsname{0.14}
\expandafter\def\csname cvn@qg8b.B.loose.en\endcsname{4}
\expandafter\def\csname cvd@qg8b.B.loose.en\endcsname{2{,}930}
\expandafter\def\csname cvlo@qg8b.B.loose.en\endcsname{0.03}
\expandafter\def\csname cvhi@qg8b.B.loose.en\endcsname{0.29}
\expandafter\def\csname cv@qg8b.B.loose.eo\endcsname{0.0}
\expandafter\def\csname cvn@qg8b.B.loose.eo\endcsname{0}
\expandafter\def\csname cvd@qg8b.B.loose.eo\endcsname{528}
\expandafter\def\csname cvlo@qg8b.B.loose.eo\endcsname{0.0}
\expandafter\def\csname cvhi@qg8b.B.loose.eo\endcsname{0.0}
\expandafter\def\csname cv@qg8b.B.loose.es\endcsname{0.07}
\expandafter\def\csname cvn@qg8b.B.loose.es\endcsname{1}
\expandafter\def\csname cvd@qg8b.B.loose.es\endcsname{1{,}488}
\expandafter\def\csname cvlo@qg8b.B.loose.es\endcsname{0.0}
\expandafter\def\csname cvhi@qg8b.B.loose.es\endcsname{0.22}
\expandafter\def\csname cv@qg8b.B.loose.eu\endcsname{0.23}
\expandafter\def\csname cvn@qg8b.B.loose.eu\endcsname{1}
\expandafter\def\csname cvd@qg8b.B.loose.eu\endcsname{435}
\expandafter\def\csname cvlo@qg8b.B.loose.eu\endcsname{0.0}
\expandafter\def\csname cvhi@qg8b.B.loose.eu\endcsname{1.0}
\expandafter\def\csname cv@qg8b.B.loose.fi\endcsname{0.0}
\expandafter\def\csname cvn@qg8b.B.loose.fi\endcsname{0}
\expandafter\def\csname cvd@qg8b.B.loose.fi\endcsname{341}
\expandafter\def\csname cvlo@qg8b.B.loose.fi\endcsname{0.0}
\expandafter\def\csname cvhi@qg8b.B.loose.fi\endcsname{0.0}
\expandafter\def\csname cv@qg8b.B.loose.fr\endcsname{0.08}
\expandafter\def\csname cvn@qg8b.B.loose.fr\endcsname{1}
\expandafter\def\csname cvd@qg8b.B.loose.fr\endcsname{1{,}187}
\expandafter\def\csname cvlo@qg8b.B.loose.fr\endcsname{0.0}
\expandafter\def\csname cvhi@qg8b.B.loose.fr\endcsname{0.36}
\expandafter\def\csname cv@qg8b.B.loose.gl\endcsname{0.0}
\expandafter\def\csname cvn@qg8b.B.loose.gl\endcsname{0}
\expandafter\def\csname cvd@qg8b.B.loose.gl\endcsname{151}
\expandafter\def\csname cvlo@qg8b.B.loose.gl\endcsname{0.0}
\expandafter\def\csname cvhi@qg8b.B.loose.gl\endcsname{0.0}
\expandafter\def\csname cv@qg8b.B.loose.hu\endcsname{0.0}
\expandafter\def\csname cvn@qg8b.B.loose.hu\endcsname{0}
\expandafter\def\csname cvd@qg8b.B.loose.hu\endcsname{241}
\expandafter\def\csname cvlo@qg8b.B.loose.hu\endcsname{0.0}
\expandafter\def\csname cvhi@qg8b.B.loose.hu\endcsname{0.0}
\expandafter\def\csname cv@qg8b.B.loose.it\endcsname{0.18}
\expandafter\def\csname cvn@qg8b.B.loose.it\endcsname{1}
\expandafter\def\csname cvd@qg8b.B.loose.it\endcsname{567}
\expandafter\def\csname cvlo@qg8b.B.loose.it\endcsname{0.0}
\expandafter\def\csname cvhi@qg8b.B.loose.it\endcsname{0.52}
\expandafter\def\csname cv@qg8b.B.loose.ja\endcsname{0.25}
\expandafter\def\csname cvn@qg8b.B.loose.ja\endcsname{1}
\expandafter\def\csname cvd@qg8b.B.loose.ja\endcsname{407}
\expandafter\def\csname cvlo@qg8b.B.loose.ja\endcsname{0.0}
\expandafter\def\csname cvhi@qg8b.B.loose.ja\endcsname{0.98}
\expandafter\def\csname cv@qg8b.B.loose.macro\endcsname{0.12}
\expandafter\def\csname cv@qg8b.B.loose.n_equiv\endcsname{22}
\expandafter\def\csname cv@qg8b.B.loose.n_sig_higher\endcsname{0}
\expandafter\def\csname cv@qg8b.B.loose.n_sig_lower\endcsname{0}
\expandafter\def\csname cv@qg8b.B.loose.nl\endcsname{0.41}
\expandafter\def\csname cvn@qg8b.B.loose.nl\endcsname{2}
\expandafter\def\csname cvd@qg8b.B.loose.nl\endcsname{487}
\expandafter\def\csname cvlo@qg8b.B.loose.nl\endcsname{0.0}
\expandafter\def\csname cvhi@qg8b.B.loose.nl\endcsname{0.96}
\expandafter\def\csname cv@qg8b.B.loose.pl\endcsname{0.0}
\expandafter\def\csname cvn@qg8b.B.loose.pl\endcsname{0}
\expandafter\def\csname cvd@qg8b.B.loose.pl\endcsname{384}
\expandafter\def\csname cvlo@qg8b.B.loose.pl\endcsname{0.0}
\expandafter\def\csname cvhi@qg8b.B.loose.pl\endcsname{0.0}
\expandafter\def\csname cv@qg8b.B.loose.pooled\endcsname{$-$0.02}
\expandafter\def\csname cvlo@qg8b.B.loose.pooled\endcsname{$-$0.18}
\expandafter\def\csname cvhi@qg8b.B.loose.pooled\endcsname{0.12}
\expandafter\def\csname cv@qg8b.B.loose.pooled90\endcsname{$-$0.02}
\expandafter\def\csname cvlo@qg8b.B.loose.pooled90\endcsname{$-$0.15}
\expandafter\def\csname cvhi@qg8b.B.loose.pooled90\endcsname{0.1}
\expandafter\def\csname cv@qg8b.B.loose.pt-BR\endcsname{0.0}
\expandafter\def\csname cvn@qg8b.B.loose.pt-BR\endcsname{0}
\expandafter\def\csname cvd@qg8b.B.loose.pt-BR\endcsname{1{,}276}
\expandafter\def\csname cvlo@qg8b.B.loose.pt-BR\endcsname{0.0}
\expandafter\def\csname cvhi@qg8b.B.loose.pt-BR\endcsname{0.0}
\expandafter\def\csname cv@qg8b.B.loose.ru\endcsname{0.14}
\expandafter\def\csname cvn@qg8b.B.loose.ru\endcsname{2}
\expandafter\def\csname cvd@qg8b.B.loose.ru\endcsname{1{,}449}
\expandafter\def\csname cvlo@qg8b.B.loose.ru\endcsname{0.0}
\expandafter\def\csname cvhi@qg8b.B.loose.ru\endcsname{0.39}
\expandafter\def\csname cv@qg8b.B.loose.sv\endcsname{0.0}
\expandafter\def\csname cvn@qg8b.B.loose.sv\endcsname{0}
\expandafter\def\csname cvd@qg8b.B.loose.sv\endcsname{207}
\expandafter\def\csname cvlo@qg8b.B.loose.sv\endcsname{0.0}
\expandafter\def\csname cvhi@qg8b.B.loose.sv\endcsname{0.0}
\expandafter\def\csname cv@qg8b.B.loose.th\endcsname{0.09}
\expandafter\def\csname cvn@qg8b.B.loose.th\endcsname{1}
\expandafter\def\csname cvd@qg8b.B.loose.th\endcsname{1{,}059}
\expandafter\def\csname cvlo@qg8b.B.loose.th\endcsname{0.0}
\expandafter\def\csname cvhi@qg8b.B.loose.th\endcsname{0.38}
\expandafter\def\csname cv@qg8b.B.loose.total\endcsname{0.12}
\expandafter\def\csname cvn@qg8b.B.loose.total\endcsname{21}
\expandafter\def\csname cvd@qg8b.B.loose.total\endcsname{17{,}858}
\expandafter\def\csname cv@qg8b.B.loose.uk-UA\endcsname{0.65}
\expandafter\def\csname cvn@qg8b.B.loose.uk-UA\endcsname{3}
\expandafter\def\csname cvd@qg8b.B.loose.uk-UA\endcsname{461}
\expandafter\def\csname cvlo@qg8b.B.loose.uk-UA\endcsname{0.0}
\expandafter\def\csname cvhi@qg8b.B.loose.uk-UA\endcsname{1.5}
\expandafter\def\csname cv@qg8b.B.loose.vi\endcsname{0.31}
\expandafter\def\csname cvn@qg8b.B.loose.vi\endcsname{1}
\expandafter\def\csname cvd@qg8b.B.loose.vi\endcsname{321}
\expandafter\def\csname cvlo@qg8b.B.loose.vi\endcsname{0.0}
\expandafter\def\csname cvhi@qg8b.B.loose.vi\endcsname{0.53}
\expandafter\def\csname cv@qg8b.B.loose.zh\endcsname{0.16}
\expandafter\def\csname cvn@qg8b.B.loose.zh\endcsname{2}
\expandafter\def\csname cvd@qg8b.B.loose.zh\endcsname{1{,}274}
\expandafter\def\csname cvlo@qg8b.B.loose.zh\endcsname{0.0}
\expandafter\def\csname cvhi@qg8b.B.loose.zh\endcsname{0.48}
\expandafter\def\csname cv@qg8b.B.loose_failopen.ca\endcsname{0.0}
\expandafter\def\csname cvn@qg8b.B.loose_failopen.ca\endcsname{0}
\expandafter\def\csname cvd@qg8b.B.loose_failopen.ca\endcsname{905}
\expandafter\def\csname cvlo@qg8b.B.loose_failopen.ca\endcsname{0.0}
\expandafter\def\csname cvhi@qg8b.B.loose_failopen.ca\endcsname{0.0}
\expandafter\def\csname cv@qg8b.B.loose_failopen.cs\endcsname{0.0}
\expandafter\def\csname cvn@qg8b.B.loose_failopen.cs\endcsname{0}
\expandafter\def\csname cvd@qg8b.B.loose_failopen.cs\endcsname{153}
\expandafter\def\csname cvlo@qg8b.B.loose_failopen.cs\endcsname{0.0}
\expandafter\def\csname cvhi@qg8b.B.loose_failopen.cs\endcsname{0.0}
\expandafter\def\csname cv@qg8b.B.loose_failopen.d.ca\endcsname{$-$0.14}
\expandafter\def\csname cvlo@qg8b.B.loose_failopen.d.ca\endcsname{$-$0.29}
\expandafter\def\csname cvhi@qg8b.B.loose_failopen.d.ca\endcsname{$-$0.03}
\expandafter\def\csname cv@qg8b.B.loose_failopen.d.cs\endcsname{$-$0.14}
\expandafter\def\csname cvlo@qg8b.B.loose_failopen.d.cs\endcsname{$-$0.29}
\expandafter\def\csname cvhi@qg8b.B.loose_failopen.d.cs\endcsname{$-$0.03}
\expandafter\def\csname cv@qg8b.B.loose_failopen.d.da\endcsname{$-$0.14}
\expandafter\def\csname cvlo@qg8b.B.loose_failopen.d.da\endcsname{$-$0.29}
\expandafter\def\csname cvhi@qg8b.B.loose_failopen.d.da\endcsname{$-$0.03}
\expandafter\def\csname cv@qg8b.B.loose_failopen.d.de\endcsname{$-$0.07}
\expandafter\def\csname cvlo@qg8b.B.loose_failopen.d.de\endcsname{$-$0.25}
\expandafter\def\csname cvhi@qg8b.B.loose_failopen.d.de\endcsname{0.15}
\expandafter\def\csname cv@qg8b.B.loose_failopen.d.eo\endcsname{$-$0.14}
\expandafter\def\csname cvlo@qg8b.B.loose_failopen.d.eo\endcsname{$-$0.29}
\expandafter\def\csname cvhi@qg8b.B.loose_failopen.d.eo\endcsname{$-$0.03}
\expandafter\def\csname cv@qg8b.B.loose_failopen.d.es\endcsname{$-$0.07}
\expandafter\def\csname cvlo@qg8b.B.loose_failopen.d.es\endcsname{$-$0.25}
\expandafter\def\csname cvhi@qg8b.B.loose_failopen.d.es\endcsname{0.13}
\expandafter\def\csname cv@qg8b.B.loose_failopen.d.eu\endcsname{0.09}
\expandafter\def\csname cvlo@qg8b.B.loose_failopen.d.eu\endcsname{$-$0.24}
\expandafter\def\csname cvhi@qg8b.B.loose_failopen.d.eu\endcsname{0.88}
\expandafter\def\csname cv@qg8b.B.loose_failopen.d.fi\endcsname{$-$0.14}
\expandafter\def\csname cvlo@qg8b.B.loose_failopen.d.fi\endcsname{$-$0.29}
\expandafter\def\csname cvhi@qg8b.B.loose_failopen.d.fi\endcsname{$-$0.03}
\expandafter\def\csname cv@qg8b.B.loose_failopen.d.fr\endcsname{$-$0.05}
\expandafter\def\csname cvlo@qg8b.B.loose_failopen.d.fr\endcsname{$-$0.25}
\expandafter\def\csname cvhi@qg8b.B.loose_failopen.d.fr\endcsname{0.25}
\expandafter\def\csname cv@qg8b.B.loose_failopen.d.gl\endcsname{$-$0.14}
\expandafter\def\csname cvlo@qg8b.B.loose_failopen.d.gl\endcsname{$-$0.29}
\expandafter\def\csname cvhi@qg8b.B.loose_failopen.d.gl\endcsname{$-$0.03}
\expandafter\def\csname cv@qg8b.B.loose_failopen.d.hu\endcsname{$-$0.14}
\expandafter\def\csname cvlo@qg8b.B.loose_failopen.d.hu\endcsname{$-$0.29}
\expandafter\def\csname cvhi@qg8b.B.loose_failopen.d.hu\endcsname{$-$0.03}
\expandafter\def\csname cv@qg8b.B.loose_failopen.d.it\endcsname{0.04}
\expandafter\def\csname cvlo@qg8b.B.loose_failopen.d.it\endcsname{$-$0.24}
\expandafter\def\csname cvhi@qg8b.B.loose_failopen.d.it\endcsname{0.41}
\expandafter\def\csname cv@qg8b.B.loose_failopen.d.ja\endcsname{0.11}
\expandafter\def\csname cvlo@qg8b.B.loose_failopen.d.ja\endcsname{$-$0.24}
\expandafter\def\csname cvhi@qg8b.B.loose_failopen.d.ja\endcsname{0.84}
\expandafter\def\csname cv@qg8b.B.loose_failopen.d.nl\endcsname{0.27}
\expandafter\def\csname cvlo@qg8b.B.loose_failopen.d.nl\endcsname{$-$0.19}
\expandafter\def\csname cvhi@qg8b.B.loose_failopen.d.nl\endcsname{0.83}
\expandafter\def\csname cv@qg8b.B.loose_failopen.d.pl\endcsname{$-$0.14}
\expandafter\def\csname cvlo@qg8b.B.loose_failopen.d.pl\endcsname{$-$0.29}
\expandafter\def\csname cvhi@qg8b.B.loose_failopen.d.pl\endcsname{$-$0.03}
\expandafter\def\csname cv@qg8b.B.loose_failopen.d.pt-BR\endcsname{$-$0.14}
\expandafter\def\csname cvlo@qg8b.B.loose_failopen.d.pt-BR\endcsname{$-$0.29}
\expandafter\def\csname cvhi@qg8b.B.loose_failopen.d.pt-BR\endcsname{$-$0.03}
\expandafter\def\csname cv@qg8b.B.loose_failopen.d.ru\endcsname{0.0}
\expandafter\def\csname cvlo@qg8b.B.loose_failopen.d.ru\endcsname{$-$0.25}
\expandafter\def\csname cvhi@qg8b.B.loose_failopen.d.ru\endcsname{0.28}
\expandafter\def\csname cv@qg8b.B.loose_failopen.d.sv\endcsname{$-$0.14}
\expandafter\def\csname cvlo@qg8b.B.loose_failopen.d.sv\endcsname{$-$0.29}
\expandafter\def\csname cvhi@qg8b.B.loose_failopen.d.sv\endcsname{$-$0.03}
\expandafter\def\csname cv@qg8b.B.loose_failopen.d.th\endcsname{$-$0.04}
\expandafter\def\csname cvlo@qg8b.B.loose_failopen.d.th\endcsname{$-$0.25}
\expandafter\def\csname cvhi@qg8b.B.loose_failopen.d.th\endcsname{0.27}
\expandafter\def\csname cv@qg8b.B.loose_failopen.d.uk-UA\endcsname{0.51}
\expandafter\def\csname cvlo@qg8b.B.loose_failopen.d.uk-UA\endcsname{$-$0.13}
\expandafter\def\csname cvhi@qg8b.B.loose_failopen.d.uk-UA\endcsname{1.4}
\expandafter\def\csname cv@qg8b.B.loose_failopen.d.vi\endcsname{0.18}
\expandafter\def\csname cvlo@qg8b.B.loose_failopen.d.vi\endcsname{$-$0.24}
\expandafter\def\csname cvhi@qg8b.B.loose_failopen.d.vi\endcsname{0.44}
\expandafter\def\csname cv@qg8b.B.loose_failopen.d.zh\endcsname{0.02}
\expandafter\def\csname cvlo@qg8b.B.loose_failopen.d.zh\endcsname{$-$0.24}
\expandafter\def\csname cvhi@qg8b.B.loose_failopen.d.zh\endcsname{0.36}
\expandafter\def\csname cv@qg8b.B.loose_failopen.da\endcsname{0.0}
\expandafter\def\csname cvn@qg8b.B.loose_failopen.da\endcsname{0}
\expandafter\def\csname cvd@qg8b.B.loose_failopen.da\endcsname{168}
\expandafter\def\csname cvlo@qg8b.B.loose_failopen.da\endcsname{0.0}
\expandafter\def\csname cvhi@qg8b.B.loose_failopen.da\endcsname{0.0}
\expandafter\def\csname cv@qg8b.B.loose_failopen.de\endcsname{0.07}
\expandafter\def\csname cvn@qg8b.B.loose_failopen.de\endcsname{1}
\expandafter\def\csname cvd@qg8b.B.loose_failopen.de\endcsname{1{,}439}
\expandafter\def\csname cvlo@qg8b.B.loose_failopen.de\endcsname{0.0}
\expandafter\def\csname cvhi@qg8b.B.loose_failopen.de\endcsname{0.25}
\expandafter\def\csname cv@qg8b.B.loose_failopen.en\endcsname{0.14}
\expandafter\def\csname cvn@qg8b.B.loose_failopen.en\endcsname{4}
\expandafter\def\csname cvd@qg8b.B.loose_failopen.en\endcsname{2{,}930}
\expandafter\def\csname cvlo@qg8b.B.loose_failopen.en\endcsname{0.03}
\expandafter\def\csname cvhi@qg8b.B.loose_failopen.en\endcsname{0.29}
\expandafter\def\csname cv@qg8b.B.loose_failopen.eo\endcsname{0.0}
\expandafter\def\csname cvn@qg8b.B.loose_failopen.eo\endcsname{0}
\expandafter\def\csname cvd@qg8b.B.loose_failopen.eo\endcsname{528}
\expandafter\def\csname cvlo@qg8b.B.loose_failopen.eo\endcsname{0.0}
\expandafter\def\csname cvhi@qg8b.B.loose_failopen.eo\endcsname{0.0}
\expandafter\def\csname cv@qg8b.B.loose_failopen.es\endcsname{0.07}
\expandafter\def\csname cvn@qg8b.B.loose_failopen.es\endcsname{1}
\expandafter\def\csname cvd@qg8b.B.loose_failopen.es\endcsname{1{,}488}
\expandafter\def\csname cvlo@qg8b.B.loose_failopen.es\endcsname{0.0}
\expandafter\def\csname cvhi@qg8b.B.loose_failopen.es\endcsname{0.22}
\expandafter\def\csname cv@qg8b.B.loose_failopen.eu\endcsname{0.23}
\expandafter\def\csname cvn@qg8b.B.loose_failopen.eu\endcsname{1}
\expandafter\def\csname cvd@qg8b.B.loose_failopen.eu\endcsname{435}
\expandafter\def\csname cvlo@qg8b.B.loose_failopen.eu\endcsname{0.0}
\expandafter\def\csname cvhi@qg8b.B.loose_failopen.eu\endcsname{1.0}
\expandafter\def\csname cv@qg8b.B.loose_failopen.fi\endcsname{0.0}
\expandafter\def\csname cvn@qg8b.B.loose_failopen.fi\endcsname{0}
\expandafter\def\csname cvd@qg8b.B.loose_failopen.fi\endcsname{341}
\expandafter\def\csname cvlo@qg8b.B.loose_failopen.fi\endcsname{0.0}
\expandafter\def\csname cvhi@qg8b.B.loose_failopen.fi\endcsname{0.0}
\expandafter\def\csname cv@qg8b.B.loose_failopen.fr\endcsname{0.08}
\expandafter\def\csname cvn@qg8b.B.loose_failopen.fr\endcsname{1}
\expandafter\def\csname cvd@qg8b.B.loose_failopen.fr\endcsname{1{,}187}
\expandafter\def\csname cvlo@qg8b.B.loose_failopen.fr\endcsname{0.0}
\expandafter\def\csname cvhi@qg8b.B.loose_failopen.fr\endcsname{0.36}
\expandafter\def\csname cv@qg8b.B.loose_failopen.gl\endcsname{0.0}
\expandafter\def\csname cvn@qg8b.B.loose_failopen.gl\endcsname{0}
\expandafter\def\csname cvd@qg8b.B.loose_failopen.gl\endcsname{151}
\expandafter\def\csname cvlo@qg8b.B.loose_failopen.gl\endcsname{0.0}
\expandafter\def\csname cvhi@qg8b.B.loose_failopen.gl\endcsname{0.0}
\expandafter\def\csname cv@qg8b.B.loose_failopen.hu\endcsname{0.0}
\expandafter\def\csname cvn@qg8b.B.loose_failopen.hu\endcsname{0}
\expandafter\def\csname cvd@qg8b.B.loose_failopen.hu\endcsname{241}
\expandafter\def\csname cvlo@qg8b.B.loose_failopen.hu\endcsname{0.0}
\expandafter\def\csname cvhi@qg8b.B.loose_failopen.hu\endcsname{0.0}
\expandafter\def\csname cv@qg8b.B.loose_failopen.it\endcsname{0.18}
\expandafter\def\csname cvn@qg8b.B.loose_failopen.it\endcsname{1}
\expandafter\def\csname cvd@qg8b.B.loose_failopen.it\endcsname{567}
\expandafter\def\csname cvlo@qg8b.B.loose_failopen.it\endcsname{0.0}
\expandafter\def\csname cvhi@qg8b.B.loose_failopen.it\endcsname{0.52}
\expandafter\def\csname cv@qg8b.B.loose_failopen.ja\endcsname{0.25}
\expandafter\def\csname cvn@qg8b.B.loose_failopen.ja\endcsname{1}
\expandafter\def\csname cvd@qg8b.B.loose_failopen.ja\endcsname{407}
\expandafter\def\csname cvlo@qg8b.B.loose_failopen.ja\endcsname{0.0}
\expandafter\def\csname cvhi@qg8b.B.loose_failopen.ja\endcsname{0.98}
\expandafter\def\csname cv@qg8b.B.loose_failopen.macro\endcsname{0.12}
\expandafter\def\csname cv@qg8b.B.loose_failopen.n_equiv\endcsname{22}
\expandafter\def\csname cv@qg8b.B.loose_failopen.n_sig_higher\endcsname{0}
\expandafter\def\csname cv@qg8b.B.loose_failopen.n_sig_lower\endcsname{0}
\expandafter\def\csname cv@qg8b.B.loose_failopen.nl\endcsname{0.41}
\expandafter\def\csname cvn@qg8b.B.loose_failopen.nl\endcsname{2}
\expandafter\def\csname cvd@qg8b.B.loose_failopen.nl\endcsname{487}
\expandafter\def\csname cvlo@qg8b.B.loose_failopen.nl\endcsname{0.0}
\expandafter\def\csname cvhi@qg8b.B.loose_failopen.nl\endcsname{0.96}
\expandafter\def\csname cv@qg8b.B.loose_failopen.pl\endcsname{0.0}
\expandafter\def\csname cvn@qg8b.B.loose_failopen.pl\endcsname{0}
\expandafter\def\csname cvd@qg8b.B.loose_failopen.pl\endcsname{384}
\expandafter\def\csname cvlo@qg8b.B.loose_failopen.pl\endcsname{0.0}
\expandafter\def\csname cvhi@qg8b.B.loose_failopen.pl\endcsname{0.0}
\expandafter\def\csname cv@qg8b.B.loose_failopen.pooled\endcsname{$-$0.02}
\expandafter\def\csname cvlo@qg8b.B.loose_failopen.pooled\endcsname{$-$0.18}
\expandafter\def\csname cvhi@qg8b.B.loose_failopen.pooled\endcsname{0.12}
\expandafter\def\csname cv@qg8b.B.loose_failopen.pooled90\endcsname{$-$0.02}
\expandafter\def\csname cvlo@qg8b.B.loose_failopen.pooled90\endcsname{$-$0.15}
\expandafter\def\csname cvhi@qg8b.B.loose_failopen.pooled90\endcsname{0.1}
\expandafter\def\csname cv@qg8b.B.loose_failopen.pt-BR\endcsname{0.0}
\expandafter\def\csname cvn@qg8b.B.loose_failopen.pt-BR\endcsname{0}
\expandafter\def\csname cvd@qg8b.B.loose_failopen.pt-BR\endcsname{1{,}276}
\expandafter\def\csname cvlo@qg8b.B.loose_failopen.pt-BR\endcsname{0.0}
\expandafter\def\csname cvhi@qg8b.B.loose_failopen.pt-BR\endcsname{0.0}
\expandafter\def\csname cv@qg8b.B.loose_failopen.ru\endcsname{0.14}
\expandafter\def\csname cvn@qg8b.B.loose_failopen.ru\endcsname{2}
\expandafter\def\csname cvd@qg8b.B.loose_failopen.ru\endcsname{1{,}449}
\expandafter\def\csname cvlo@qg8b.B.loose_failopen.ru\endcsname{0.0}
\expandafter\def\csname cvhi@qg8b.B.loose_failopen.ru\endcsname{0.39}
\expandafter\def\csname cv@qg8b.B.loose_failopen.sv\endcsname{0.0}
\expandafter\def\csname cvn@qg8b.B.loose_failopen.sv\endcsname{0}
\expandafter\def\csname cvd@qg8b.B.loose_failopen.sv\endcsname{207}
\expandafter\def\csname cvlo@qg8b.B.loose_failopen.sv\endcsname{0.0}
\expandafter\def\csname cvhi@qg8b.B.loose_failopen.sv\endcsname{0.0}
\expandafter\def\csname cv@qg8b.B.loose_failopen.th\endcsname{0.09}
\expandafter\def\csname cvn@qg8b.B.loose_failopen.th\endcsname{1}
\expandafter\def\csname cvd@qg8b.B.loose_failopen.th\endcsname{1{,}059}
\expandafter\def\csname cvlo@qg8b.B.loose_failopen.th\endcsname{0.0}
\expandafter\def\csname cvhi@qg8b.B.loose_failopen.th\endcsname{0.38}
\expandafter\def\csname cv@qg8b.B.loose_failopen.total\endcsname{0.12}
\expandafter\def\csname cvn@qg8b.B.loose_failopen.total\endcsname{21}
\expandafter\def\csname cvd@qg8b.B.loose_failopen.total\endcsname{17{,}858}
\expandafter\def\csname cv@qg8b.B.loose_failopen.uk-UA\endcsname{0.65}
\expandafter\def\csname cvn@qg8b.B.loose_failopen.uk-UA\endcsname{3}
\expandafter\def\csname cvd@qg8b.B.loose_failopen.uk-UA\endcsname{461}
\expandafter\def\csname cvlo@qg8b.B.loose_failopen.uk-UA\endcsname{0.0}
\expandafter\def\csname cvhi@qg8b.B.loose_failopen.uk-UA\endcsname{1.5}
\expandafter\def\csname cv@qg8b.B.loose_failopen.vi\endcsname{0.31}
\expandafter\def\csname cvn@qg8b.B.loose_failopen.vi\endcsname{1}
\expandafter\def\csname cvd@qg8b.B.loose_failopen.vi\endcsname{321}
\expandafter\def\csname cvlo@qg8b.B.loose_failopen.vi\endcsname{0.0}
\expandafter\def\csname cvhi@qg8b.B.loose_failopen.vi\endcsname{0.53}
\expandafter\def\csname cv@qg8b.B.loose_failopen.zh\endcsname{0.16}
\expandafter\def\csname cvn@qg8b.B.loose_failopen.zh\endcsname{2}
\expandafter\def\csname cvd@qg8b.B.loose_failopen.zh\endcsname{1{,}274}
\expandafter\def\csname cvlo@qg8b.B.loose_failopen.zh\endcsname{0.0}
\expandafter\def\csname cvhi@qg8b.B.loose_failopen.zh\endcsname{0.48}
\expandafter\def\csname cv@qg8b.B.strict.ca\endcsname{0.88}
\expandafter\def\csname cvn@qg8b.B.strict.ca\endcsname{8}
\expandafter\def\csname cvd@qg8b.B.strict.ca\endcsname{905}
\expandafter\def\csname cvlo@qg8b.B.strict.ca\endcsname{0.25}
\expandafter\def\csname cvhi@qg8b.B.strict.ca\endcsname{1.6}
\expandafter\def\csname cv@qg8b.B.strict.cs\endcsname{0.65}
\expandafter\def\csname cvn@qg8b.B.strict.cs\endcsname{1}
\expandafter\def\csname cvd@qg8b.B.strict.cs\endcsname{153}
\expandafter\def\csname cvlo@qg8b.B.strict.cs\endcsname{0.0}
\expandafter\def\csname cvhi@qg8b.B.strict.cs\endcsname{2.0}
\expandafter\def\csname cv@qg8b.B.strict.d.ca\endcsname{$-$1.2}
\expandafter\def\csname cvlo@qg8b.B.strict.d.ca\endcsname{$-$2.1}
\expandafter\def\csname cvhi@qg8b.B.strict.d.ca\endcsname{$-$0.34}
\expandafter\def\csname cv@qg8b.B.strict.d.cs\endcsname{$-$1.5}
\expandafter\def\csname cvlo@qg8b.B.strict.d.cs\endcsname{$-$2.6}
\expandafter\def\csname cvhi@qg8b.B.strict.d.cs\endcsname{0.04}
\expandafter\def\csname cv@qg8b.B.strict.d.da\endcsname{0.26}
\expandafter\def\csname cvlo@qg8b.B.strict.d.da\endcsname{$-$1.6}
\expandafter\def\csname cvhi@qg8b.B.strict.d.da\endcsname{3.7}
\expandafter\def\csname cv@qg8b.B.strict.d.de\endcsname{$-$0.52}
\expandafter\def\csname cvlo@qg8b.B.strict.d.de\endcsname{$-$1.4}
\expandafter\def\csname cvhi@qg8b.B.strict.d.de\endcsname{0.57}
\expandafter\def\csname cv@qg8b.B.strict.d.eo\endcsname{$-$0.22}
\expandafter\def\csname cvlo@qg8b.B.strict.d.eo\endcsname{$-$1.4}
\expandafter\def\csname cvhi@qg8b.B.strict.d.eo\endcsname{1.5}
\expandafter\def\csname cv@qg8b.B.strict.d.es\endcsname{$-$0.44}
\expandafter\def\csname cvlo@qg8b.B.strict.d.es\endcsname{$-$1.3}
\expandafter\def\csname cvhi@qg8b.B.strict.d.es\endcsname{0.46}
\expandafter\def\csname cv@qg8b.B.strict.d.eu\endcsname{2.2}
\expandafter\def\csname cvlo@qg8b.B.strict.d.eu\endcsname{0.65}
\expandafter\def\csname cvhi@qg8b.B.strict.d.eu\endcsname{3.9}
\expandafter\def\csname cv@qg8b.B.strict.d.fi\endcsname{1.1}
\expandafter\def\csname cvlo@qg8b.B.strict.d.fi\endcsname{$-$1.1}
\expandafter\def\csname cvhi@qg8b.B.strict.d.fi\endcsname{4.9}
\expandafter\def\csname cv@qg8b.B.strict.d.fr\endcsname{$-$0.35}
\expandafter\def\csname cvlo@qg8b.B.strict.d.fr\endcsname{$-$1.2}
\expandafter\def\csname cvhi@qg8b.B.strict.d.fr\endcsname{0.63}
\expandafter\def\csname cv@qg8b.B.strict.d.gl\endcsname{$-$0.13}
\expandafter\def\csname cvlo@qg8b.B.strict.d.gl\endcsname{$-$2.6}
\expandafter\def\csname cvhi@qg8b.B.strict.d.gl\endcsname{4.0}
\expandafter\def\csname cv@qg8b.B.strict.d.hu\endcsname{0.37}
\expandafter\def\csname cvlo@qg8b.B.strict.d.hu\endcsname{$-$1.8}
\expandafter\def\csname cvhi@qg8b.B.strict.d.hu\endcsname{2.7}
\expandafter\def\csname cv@qg8b.B.strict.d.it\endcsname{$-$0.53}
\expandafter\def\csname cvlo@qg8b.B.strict.d.it\endcsname{$-$1.9}
\expandafter\def\csname cvhi@qg8b.B.strict.d.it\endcsname{0.81}
\expandafter\def\csname cv@qg8b.B.strict.d.ja\endcsname{0.83}
\expandafter\def\csname cvlo@qg8b.B.strict.d.ja\endcsname{$-$1.1}
\expandafter\def\csname cvhi@qg8b.B.strict.d.ja\endcsname{3.3}
\expandafter\def\csname cv@qg8b.B.strict.d.nl\endcsname{$-$0.27}
\expandafter\def\csname cvlo@qg8b.B.strict.d.nl\endcsname{$-$2.1}
\expandafter\def\csname cvhi@qg8b.B.strict.d.nl\endcsname{2.7}
\expandafter\def\csname cv@qg8b.B.strict.d.pl\endcsname{0.23}
\expandafter\def\csname cvlo@qg8b.B.strict.d.pl\endcsname{$-$1.5}
\expandafter\def\csname cvhi@qg8b.B.strict.d.pl\endcsname{2.5}
\expandafter\def\csname cv@qg8b.B.strict.d.pt-BR\endcsname{$-$0.63}
\expandafter\def\csname cvlo@qg8b.B.strict.d.pt-BR\endcsname{$-$1.6}
\expandafter\def\csname cvhi@qg8b.B.strict.d.pt-BR\endcsname{0.4}
\expandafter\def\csname cv@qg8b.B.strict.d.ru\endcsname{1.7}
\expandafter\def\csname cvlo@qg8b.B.strict.d.ru\endcsname{0.14}
\expandafter\def\csname cvhi@qg8b.B.strict.d.ru\endcsname{3.2}
\expandafter\def\csname cv@qg8b.B.strict.d.sv\endcsname{0.3}
\expandafter\def\csname cvlo@qg8b.B.strict.d.sv\endcsname{$-$2.0}
\expandafter\def\csname cvhi@qg8b.B.strict.d.sv\endcsname{2.6}
\expandafter\def\csname cv@qg8b.B.strict.d.th\endcsname{1.4}
\expandafter\def\csname cvlo@qg8b.B.strict.d.th\endcsname{$-$0.6}
\expandafter\def\csname cvhi@qg8b.B.strict.d.th\endcsname{2.8}
\expandafter\def\csname cv@qg8b.B.strict.d.uk-UA\endcsname{0.27}
\expandafter\def\csname cvlo@qg8b.B.strict.d.uk-UA\endcsname{$-$1.9}
\expandafter\def\csname cvhi@qg8b.B.strict.d.uk-UA\endcsname{2.0}
\expandafter\def\csname cv@qg8b.B.strict.d.vi\endcsname{1.0}
\expandafter\def\csname cvlo@qg8b.B.strict.d.vi\endcsname{$-$2.0}
\expandafter\def\csname cvhi@qg8b.B.strict.d.vi\endcsname{2.8}
\expandafter\def\csname cv@qg8b.B.strict.d.zh\endcsname{0.55}
\expandafter\def\csname cvlo@qg8b.B.strict.d.zh\endcsname{$-$1.3}
\expandafter\def\csname cvhi@qg8b.B.strict.d.zh\endcsname{2.6}
\expandafter\def\csname cv@qg8b.B.strict.da\endcsname{2.4}
\expandafter\def\csname cvn@qg8b.B.strict.da\endcsname{4}
\expandafter\def\csname cvd@qg8b.B.strict.da\endcsname{168}
\expandafter\def\csname cvlo@qg8b.B.strict.da\endcsname{0.57}
\expandafter\def\csname cvhi@qg8b.B.strict.da\endcsname{5.8}
\expandafter\def\csname cv@qg8b.B.strict.de\endcsname{1.6}
\expandafter\def\csname cvn@qg8b.B.strict.de\endcsname{23}
\expandafter\def\csname cvd@qg8b.B.strict.de\endcsname{1{,}439}
\expandafter\def\csname cvlo@qg8b.B.strict.de\endcsname{0.93}
\expandafter\def\csname cvhi@qg8b.B.strict.de\endcsname{2.5}
\expandafter\def\csname cv@qg8b.B.strict.en\endcsname{2.1}
\expandafter\def\csname cvn@qg8b.B.strict.en\endcsname{62}
\expandafter\def\csname cvd@qg8b.B.strict.en\endcsname{2{,}930}
\expandafter\def\csname cvlo@qg8b.B.strict.en\endcsname{1.6}
\expandafter\def\csname cvhi@qg8b.B.strict.en\endcsname{2.8}
\expandafter\def\csname cv@qg8b.B.strict.eo\endcsname{1.9}
\expandafter\def\csname cvn@qg8b.B.strict.eo\endcsname{10}
\expandafter\def\csname cvd@qg8b.B.strict.eo\endcsname{528}
\expandafter\def\csname cvlo@qg8b.B.strict.eo\endcsname{0.86}
\expandafter\def\csname cvhi@qg8b.B.strict.eo\endcsname{3.5}
\expandafter\def\csname cv@qg8b.B.strict.es\endcsname{1.7}
\expandafter\def\csname cvn@qg8b.B.strict.es\endcsname{25}
\expandafter\def\csname cvd@qg8b.B.strict.es\endcsname{1{,}488}
\expandafter\def\csname cvlo@qg8b.B.strict.es\endcsname{1.1}
\expandafter\def\csname cvhi@qg8b.B.strict.es\endcsname{2.4}
\expandafter\def\csname cv@qg8b.B.strict.eu\endcsname{4.4}
\expandafter\def\csname cvn@qg8b.B.strict.eu\endcsname{19}
\expandafter\def\csname cvd@qg8b.B.strict.eu\endcsname{435}
\expandafter\def\csname cvlo@qg8b.B.strict.eu\endcsname{2.9}
\expandafter\def\csname cvhi@qg8b.B.strict.eu\endcsname{5.8}
\expandafter\def\csname cv@qg8b.B.strict.fi\endcsname{3.2}
\expandafter\def\csname cvn@qg8b.B.strict.fi\endcsname{11}
\expandafter\def\csname cvd@qg8b.B.strict.fi\endcsname{341}
\expandafter\def\csname cvlo@qg8b.B.strict.fi\endcsname{1.1}
\expandafter\def\csname cvhi@qg8b.B.strict.fi\endcsname{7.0}
\expandafter\def\csname cv@qg8b.B.strict.fr\endcsname{1.8}
\expandafter\def\csname cvn@qg8b.B.strict.fr\endcsname{21}
\expandafter\def\csname cvd@qg8b.B.strict.fr\endcsname{1{,}187}
\expandafter\def\csname cvlo@qg8b.B.strict.fr\endcsname{1.1}
\expandafter\def\csname cvhi@qg8b.B.strict.fr\endcsname{2.6}
\expandafter\def\csname cv@qg8b.B.strict.gl\endcsname{2.0}
\expandafter\def\csname cvn@qg8b.B.strict.gl\endcsname{3}
\expandafter\def\csname cvd@qg8b.B.strict.gl\endcsname{151}
\expandafter\def\csname cvlo@qg8b.B.strict.gl\endcsname{0.0}
\expandafter\def\csname cvhi@qg8b.B.strict.gl\endcsname{6.1}
\expandafter\def\csname cv@qg8b.B.strict.hu\endcsname{2.5}
\expandafter\def\csname cvn@qg8b.B.strict.hu\endcsname{6}
\expandafter\def\csname cvd@qg8b.B.strict.hu\endcsname{241}
\expandafter\def\csname cvlo@qg8b.B.strict.hu\endcsname{0.5}
\expandafter\def\csname cvhi@qg8b.B.strict.hu\endcsname{4.7}
\expandafter\def\csname cv@qg8b.B.strict.it\endcsname{1.6}
\expandafter\def\csname cvn@qg8b.B.strict.it\endcsname{9}
\expandafter\def\csname cvd@qg8b.B.strict.it\endcsname{567}
\expandafter\def\csname cvlo@qg8b.B.strict.it\endcsname{0.38}
\expandafter\def\csname cvhi@qg8b.B.strict.it\endcsname{2.8}
\expandafter\def\csname cv@qg8b.B.strict.ja\endcsname{2.9}
\expandafter\def\csname cvn@qg8b.B.strict.ja\endcsname{12}
\expandafter\def\csname cvd@qg8b.B.strict.ja\endcsname{407}
\expandafter\def\csname cvlo@qg8b.B.strict.ja\endcsname{1.1}
\expandafter\def\csname cvhi@qg8b.B.strict.ja\endcsname{5.4}
\expandafter\def\csname cv@qg8b.B.strict.macro\endcsname{2.3}
\expandafter\def\csname cv@qg8b.B.strict.n_equiv\endcsname{8}
\expandafter\def\csname cv@qg8b.B.strict.n_sig_higher\endcsname{0}
\expandafter\def\csname cv@qg8b.B.strict.n_sig_lower\endcsname{0}
\expandafter\def\csname cv@qg8b.B.strict.nl\endcsname{1.8}
\expandafter\def\csname cvn@qg8b.B.strict.nl\endcsname{9}
\expandafter\def\csname cvd@qg8b.B.strict.nl\endcsname{487}
\expandafter\def\csname cvlo@qg8b.B.strict.nl\endcsname{0.0}
\expandafter\def\csname cvhi@qg8b.B.strict.nl\endcsname{4.8}
\expandafter\def\csname cv@qg8b.B.strict.pl\endcsname{2.3}
\expandafter\def\csname cvn@qg8b.B.strict.pl\endcsname{9}
\expandafter\def\csname cvd@qg8b.B.strict.pl\endcsname{384}
\expandafter\def\csname cvlo@qg8b.B.strict.pl\endcsname{0.72}
\expandafter\def\csname cvhi@qg8b.B.strict.pl\endcsname{4.6}
\expandafter\def\csname cv@qg8b.B.strict.pooled\endcsname{0.2}
\expandafter\def\csname cvlo@qg8b.B.strict.pooled\endcsname{$-$0.53}
\expandafter\def\csname cvhi@qg8b.B.strict.pooled\endcsname{0.92}
\expandafter\def\csname cv@qg8b.B.strict.pooled90\endcsname{0.2}
\expandafter\def\csname cvlo@qg8b.B.strict.pooled90\endcsname{$-$0.41}
\expandafter\def\csname cvhi@qg8b.B.strict.pooled90\endcsname{0.81}
\expandafter\def\csname cv@qg8b.B.strict.pt-BR\endcsname{1.5}
\expandafter\def\csname cvn@qg8b.B.strict.pt-BR\endcsname{19}
\expandafter\def\csname cvd@qg8b.B.strict.pt-BR\endcsname{1{,}276}
\expandafter\def\csname cvlo@qg8b.B.strict.pt-BR\endcsname{0.69}
\expandafter\def\csname cvhi@qg8b.B.strict.pt-BR\endcsname{2.3}
\expandafter\def\csname cv@qg8b.B.strict.ru\endcsname{3.8}
\expandafter\def\csname cvn@qg8b.B.strict.ru\endcsname{55}
\expandafter\def\csname cvd@qg8b.B.strict.ru\endcsname{1{,}449}
\expandafter\def\csname cvlo@qg8b.B.strict.ru\endcsname{2.4}
\expandafter\def\csname cvhi@qg8b.B.strict.ru\endcsname{5.2}
\expandafter\def\csname cv@qg8b.B.strict.sv\endcsname{2.4}
\expandafter\def\csname cvn@qg8b.B.strict.sv\endcsname{5}
\expandafter\def\csname cvd@qg8b.B.strict.sv\endcsname{207}
\expandafter\def\csname cvlo@qg8b.B.strict.sv\endcsname{0.0}
\expandafter\def\csname cvhi@qg8b.B.strict.sv\endcsname{4.6}
\expandafter\def\csname cv@qg8b.B.strict.th\endcsname{3.5}
\expandafter\def\csname cvn@qg8b.B.strict.th\endcsname{37}
\expandafter\def\csname cvd@qg8b.B.strict.th\endcsname{1{,}059}
\expandafter\def\csname cvlo@qg8b.B.strict.th\endcsname{1.5}
\expandafter\def\csname cvhi@qg8b.B.strict.th\endcsname{4.8}
\expandafter\def\csname cv@qg8b.B.strict.total\endcsname{2.3}
\expandafter\def\csname cvn@qg8b.B.strict.total\endcsname{403}
\expandafter\def\csname cvd@qg8b.B.strict.total\endcsname{17{,}858}
\expandafter\def\csname cv@qg8b.B.strict.uk-UA\endcsname{2.4}
\expandafter\def\csname cvn@qg8b.B.strict.uk-UA\endcsname{11}
\expandafter\def\csname cvd@qg8b.B.strict.uk-UA\endcsname{461}
\expandafter\def\csname cvlo@qg8b.B.strict.uk-UA\endcsname{0.31}
\expandafter\def\csname cvhi@qg8b.B.strict.uk-UA\endcsname{4.0}
\expandafter\def\csname cv@qg8b.B.strict.vi\endcsname{3.1}
\expandafter\def\csname cvn@qg8b.B.strict.vi\endcsname{10}
\expandafter\def\csname cvd@qg8b.B.strict.vi\endcsname{321}
\expandafter\def\csname cvlo@qg8b.B.strict.vi\endcsname{0.0}
\expandafter\def\csname cvhi@qg8b.B.strict.vi\endcsname{4.8}
\expandafter\def\csname cv@qg8b.B.strict.zh\endcsname{2.7}
\expandafter\def\csname cvn@qg8b.B.strict.zh\endcsname{34}
\expandafter\def\csname cvd@qg8b.B.strict.zh\endcsname{1{,}274}
\expandafter\def\csname cvlo@qg8b.B.strict.zh\endcsname{0.92}
\expandafter\def\csname cvhi@qg8b.B.strict.zh\endcsname{4.6}
\expandafter\def\csname cv@qg8b.B.strict_failopen.ca\endcsname{0.88}
\expandafter\def\csname cvn@qg8b.B.strict_failopen.ca\endcsname{8}
\expandafter\def\csname cvd@qg8b.B.strict_failopen.ca\endcsname{905}
\expandafter\def\csname cvlo@qg8b.B.strict_failopen.ca\endcsname{0.25}
\expandafter\def\csname cvhi@qg8b.B.strict_failopen.ca\endcsname{1.6}
\expandafter\def\csname cv@qg8b.B.strict_failopen.cs\endcsname{0.65}
\expandafter\def\csname cvn@qg8b.B.strict_failopen.cs\endcsname{1}
\expandafter\def\csname cvd@qg8b.B.strict_failopen.cs\endcsname{153}
\expandafter\def\csname cvlo@qg8b.B.strict_failopen.cs\endcsname{0.0}
\expandafter\def\csname cvhi@qg8b.B.strict_failopen.cs\endcsname{2.0}
\expandafter\def\csname cv@qg8b.B.strict_failopen.d.ca\endcsname{$-$1.2}
\expandafter\def\csname cvlo@qg8b.B.strict_failopen.d.ca\endcsname{$-$2.1}
\expandafter\def\csname cvhi@qg8b.B.strict_failopen.d.ca\endcsname{$-$0.34}
\expandafter\def\csname cv@qg8b.B.strict_failopen.d.cs\endcsname{$-$1.5}
\expandafter\def\csname cvlo@qg8b.B.strict_failopen.d.cs\endcsname{$-$2.6}
\expandafter\def\csname cvhi@qg8b.B.strict_failopen.d.cs\endcsname{0.04}
\expandafter\def\csname cv@qg8b.B.strict_failopen.d.da\endcsname{0.26}
\expandafter\def\csname cvlo@qg8b.B.strict_failopen.d.da\endcsname{$-$1.6}
\expandafter\def\csname cvhi@qg8b.B.strict_failopen.d.da\endcsname{3.7}
\expandafter\def\csname cv@qg8b.B.strict_failopen.d.de\endcsname{$-$0.52}
\expandafter\def\csname cvlo@qg8b.B.strict_failopen.d.de\endcsname{$-$1.4}
\expandafter\def\csname cvhi@qg8b.B.strict_failopen.d.de\endcsname{0.57}
\expandafter\def\csname cv@qg8b.B.strict_failopen.d.eo\endcsname{$-$0.22}
\expandafter\def\csname cvlo@qg8b.B.strict_failopen.d.eo\endcsname{$-$1.4}
\expandafter\def\csname cvhi@qg8b.B.strict_failopen.d.eo\endcsname{1.5}
\expandafter\def\csname cv@qg8b.B.strict_failopen.d.es\endcsname{$-$0.44}
\expandafter\def\csname cvlo@qg8b.B.strict_failopen.d.es\endcsname{$-$1.3}
\expandafter\def\csname cvhi@qg8b.B.strict_failopen.d.es\endcsname{0.46}
\expandafter\def\csname cv@qg8b.B.strict_failopen.d.eu\endcsname{2.2}
\expandafter\def\csname cvlo@qg8b.B.strict_failopen.d.eu\endcsname{0.65}
\expandafter\def\csname cvhi@qg8b.B.strict_failopen.d.eu\endcsname{3.9}
\expandafter\def\csname cv@qg8b.B.strict_failopen.d.fi\endcsname{1.1}
\expandafter\def\csname cvlo@qg8b.B.strict_failopen.d.fi\endcsname{$-$1.1}
\expandafter\def\csname cvhi@qg8b.B.strict_failopen.d.fi\endcsname{4.9}
\expandafter\def\csname cv@qg8b.B.strict_failopen.d.fr\endcsname{$-$0.35}
\expandafter\def\csname cvlo@qg8b.B.strict_failopen.d.fr\endcsname{$-$1.2}
\expandafter\def\csname cvhi@qg8b.B.strict_failopen.d.fr\endcsname{0.63}
\expandafter\def\csname cv@qg8b.B.strict_failopen.d.gl\endcsname{$-$0.13}
\expandafter\def\csname cvlo@qg8b.B.strict_failopen.d.gl\endcsname{$-$2.6}
\expandafter\def\csname cvhi@qg8b.B.strict_failopen.d.gl\endcsname{4.0}
\expandafter\def\csname cv@qg8b.B.strict_failopen.d.hu\endcsname{0.37}
\expandafter\def\csname cvlo@qg8b.B.strict_failopen.d.hu\endcsname{$-$1.8}
\expandafter\def\csname cvhi@qg8b.B.strict_failopen.d.hu\endcsname{2.7}
\expandafter\def\csname cv@qg8b.B.strict_failopen.d.it\endcsname{$-$0.53}
\expandafter\def\csname cvlo@qg8b.B.strict_failopen.d.it\endcsname{$-$1.9}
\expandafter\def\csname cvhi@qg8b.B.strict_failopen.d.it\endcsname{0.81}
\expandafter\def\csname cv@qg8b.B.strict_failopen.d.ja\endcsname{0.83}
\expandafter\def\csname cvlo@qg8b.B.strict_failopen.d.ja\endcsname{$-$1.1}
\expandafter\def\csname cvhi@qg8b.B.strict_failopen.d.ja\endcsname{3.3}
\expandafter\def\csname cv@qg8b.B.strict_failopen.d.nl\endcsname{$-$0.27}
\expandafter\def\csname cvlo@qg8b.B.strict_failopen.d.nl\endcsname{$-$2.1}
\expandafter\def\csname cvhi@qg8b.B.strict_failopen.d.nl\endcsname{2.7}
\expandafter\def\csname cv@qg8b.B.strict_failopen.d.pl\endcsname{0.23}
\expandafter\def\csname cvlo@qg8b.B.strict_failopen.d.pl\endcsname{$-$1.5}
\expandafter\def\csname cvhi@qg8b.B.strict_failopen.d.pl\endcsname{2.5}
\expandafter\def\csname cv@qg8b.B.strict_failopen.d.pt-BR\endcsname{$-$0.63}
\expandafter\def\csname cvlo@qg8b.B.strict_failopen.d.pt-BR\endcsname{$-$1.6}
\expandafter\def\csname cvhi@qg8b.B.strict_failopen.d.pt-BR\endcsname{0.4}
\expandafter\def\csname cv@qg8b.B.strict_failopen.d.ru\endcsname{1.7}
\expandafter\def\csname cvlo@qg8b.B.strict_failopen.d.ru\endcsname{0.14}
\expandafter\def\csname cvhi@qg8b.B.strict_failopen.d.ru\endcsname{3.2}
\expandafter\def\csname cv@qg8b.B.strict_failopen.d.sv\endcsname{0.3}
\expandafter\def\csname cvlo@qg8b.B.strict_failopen.d.sv\endcsname{$-$2.0}
\expandafter\def\csname cvhi@qg8b.B.strict_failopen.d.sv\endcsname{2.6}
\expandafter\def\csname cv@qg8b.B.strict_failopen.d.th\endcsname{1.4}
\expandafter\def\csname cvlo@qg8b.B.strict_failopen.d.th\endcsname{$-$0.6}
\expandafter\def\csname cvhi@qg8b.B.strict_failopen.d.th\endcsname{2.8}
\expandafter\def\csname cv@qg8b.B.strict_failopen.d.uk-UA\endcsname{0.27}
\expandafter\def\csname cvlo@qg8b.B.strict_failopen.d.uk-UA\endcsname{$-$1.9}
\expandafter\def\csname cvhi@qg8b.B.strict_failopen.d.uk-UA\endcsname{2.0}
\expandafter\def\csname cv@qg8b.B.strict_failopen.d.vi\endcsname{1.0}
\expandafter\def\csname cvlo@qg8b.B.strict_failopen.d.vi\endcsname{$-$2.0}
\expandafter\def\csname cvhi@qg8b.B.strict_failopen.d.vi\endcsname{2.8}
\expandafter\def\csname cv@qg8b.B.strict_failopen.d.zh\endcsname{0.55}
\expandafter\def\csname cvlo@qg8b.B.strict_failopen.d.zh\endcsname{$-$1.3}
\expandafter\def\csname cvhi@qg8b.B.strict_failopen.d.zh\endcsname{2.6}
\expandafter\def\csname cv@qg8b.B.strict_failopen.da\endcsname{2.4}
\expandafter\def\csname cvn@qg8b.B.strict_failopen.da\endcsname{4}
\expandafter\def\csname cvd@qg8b.B.strict_failopen.da\endcsname{168}
\expandafter\def\csname cvlo@qg8b.B.strict_failopen.da\endcsname{0.57}
\expandafter\def\csname cvhi@qg8b.B.strict_failopen.da\endcsname{5.8}
\expandafter\def\csname cv@qg8b.B.strict_failopen.de\endcsname{1.6}
\expandafter\def\csname cvn@qg8b.B.strict_failopen.de\endcsname{23}
\expandafter\def\csname cvd@qg8b.B.strict_failopen.de\endcsname{1{,}439}
\expandafter\def\csname cvlo@qg8b.B.strict_failopen.de\endcsname{0.93}
\expandafter\def\csname cvhi@qg8b.B.strict_failopen.de\endcsname{2.5}
\expandafter\def\csname cv@qg8b.B.strict_failopen.en\endcsname{2.1}
\expandafter\def\csname cvn@qg8b.B.strict_failopen.en\endcsname{62}
\expandafter\def\csname cvd@qg8b.B.strict_failopen.en\endcsname{2{,}930}
\expandafter\def\csname cvlo@qg8b.B.strict_failopen.en\endcsname{1.6}
\expandafter\def\csname cvhi@qg8b.B.strict_failopen.en\endcsname{2.8}
\expandafter\def\csname cv@qg8b.B.strict_failopen.eo\endcsname{1.9}
\expandafter\def\csname cvn@qg8b.B.strict_failopen.eo\endcsname{10}
\expandafter\def\csname cvd@qg8b.B.strict_failopen.eo\endcsname{528}
\expandafter\def\csname cvlo@qg8b.B.strict_failopen.eo\endcsname{0.86}
\expandafter\def\csname cvhi@qg8b.B.strict_failopen.eo\endcsname{3.5}
\expandafter\def\csname cv@qg8b.B.strict_failopen.es\endcsname{1.7}
\expandafter\def\csname cvn@qg8b.B.strict_failopen.es\endcsname{25}
\expandafter\def\csname cvd@qg8b.B.strict_failopen.es\endcsname{1{,}488}
\expandafter\def\csname cvlo@qg8b.B.strict_failopen.es\endcsname{1.1}
\expandafter\def\csname cvhi@qg8b.B.strict_failopen.es\endcsname{2.4}
\expandafter\def\csname cv@qg8b.B.strict_failopen.eu\endcsname{4.4}
\expandafter\def\csname cvn@qg8b.B.strict_failopen.eu\endcsname{19}
\expandafter\def\csname cvd@qg8b.B.strict_failopen.eu\endcsname{435}
\expandafter\def\csname cvlo@qg8b.B.strict_failopen.eu\endcsname{2.9}
\expandafter\def\csname cvhi@qg8b.B.strict_failopen.eu\endcsname{5.8}
\expandafter\def\csname cv@qg8b.B.strict_failopen.fi\endcsname{3.2}
\expandafter\def\csname cvn@qg8b.B.strict_failopen.fi\endcsname{11}
\expandafter\def\csname cvd@qg8b.B.strict_failopen.fi\endcsname{341}
\expandafter\def\csname cvlo@qg8b.B.strict_failopen.fi\endcsname{1.1}
\expandafter\def\csname cvhi@qg8b.B.strict_failopen.fi\endcsname{7.0}
\expandafter\def\csname cv@qg8b.B.strict_failopen.fr\endcsname{1.8}
\expandafter\def\csname cvn@qg8b.B.strict_failopen.fr\endcsname{21}
\expandafter\def\csname cvd@qg8b.B.strict_failopen.fr\endcsname{1{,}187}
\expandafter\def\csname cvlo@qg8b.B.strict_failopen.fr\endcsname{1.1}
\expandafter\def\csname cvhi@qg8b.B.strict_failopen.fr\endcsname{2.6}
\expandafter\def\csname cv@qg8b.B.strict_failopen.gl\endcsname{2.0}
\expandafter\def\csname cvn@qg8b.B.strict_failopen.gl\endcsname{3}
\expandafter\def\csname cvd@qg8b.B.strict_failopen.gl\endcsname{151}
\expandafter\def\csname cvlo@qg8b.B.strict_failopen.gl\endcsname{0.0}
\expandafter\def\csname cvhi@qg8b.B.strict_failopen.gl\endcsname{6.1}
\expandafter\def\csname cv@qg8b.B.strict_failopen.hu\endcsname{2.5}
\expandafter\def\csname cvn@qg8b.B.strict_failopen.hu\endcsname{6}
\expandafter\def\csname cvd@qg8b.B.strict_failopen.hu\endcsname{241}
\expandafter\def\csname cvlo@qg8b.B.strict_failopen.hu\endcsname{0.5}
\expandafter\def\csname cvhi@qg8b.B.strict_failopen.hu\endcsname{4.7}
\expandafter\def\csname cv@qg8b.B.strict_failopen.it\endcsname{1.6}
\expandafter\def\csname cvn@qg8b.B.strict_failopen.it\endcsname{9}
\expandafter\def\csname cvd@qg8b.B.strict_failopen.it\endcsname{567}
\expandafter\def\csname cvlo@qg8b.B.strict_failopen.it\endcsname{0.38}
\expandafter\def\csname cvhi@qg8b.B.strict_failopen.it\endcsname{2.8}
\expandafter\def\csname cv@qg8b.B.strict_failopen.ja\endcsname{2.9}
\expandafter\def\csname cvn@qg8b.B.strict_failopen.ja\endcsname{12}
\expandafter\def\csname cvd@qg8b.B.strict_failopen.ja\endcsname{407}
\expandafter\def\csname cvlo@qg8b.B.strict_failopen.ja\endcsname{1.1}
\expandafter\def\csname cvhi@qg8b.B.strict_failopen.ja\endcsname{5.4}
\expandafter\def\csname cv@qg8b.B.strict_failopen.macro\endcsname{2.3}
\expandafter\def\csname cv@qg8b.B.strict_failopen.n_equiv\endcsname{8}
\expandafter\def\csname cv@qg8b.B.strict_failopen.n_sig_higher\endcsname{0}
\expandafter\def\csname cv@qg8b.B.strict_failopen.n_sig_lower\endcsname{0}
\expandafter\def\csname cv@qg8b.B.strict_failopen.nl\endcsname{1.8}
\expandafter\def\csname cvn@qg8b.B.strict_failopen.nl\endcsname{9}
\expandafter\def\csname cvd@qg8b.B.strict_failopen.nl\endcsname{487}
\expandafter\def\csname cvlo@qg8b.B.strict_failopen.nl\endcsname{0.0}
\expandafter\def\csname cvhi@qg8b.B.strict_failopen.nl\endcsname{4.8}
\expandafter\def\csname cv@qg8b.B.strict_failopen.pl\endcsname{2.3}
\expandafter\def\csname cvn@qg8b.B.strict_failopen.pl\endcsname{9}
\expandafter\def\csname cvd@qg8b.B.strict_failopen.pl\endcsname{384}
\expandafter\def\csname cvlo@qg8b.B.strict_failopen.pl\endcsname{0.72}
\expandafter\def\csname cvhi@qg8b.B.strict_failopen.pl\endcsname{4.6}
\expandafter\def\csname cv@qg8b.B.strict_failopen.pooled\endcsname{0.2}
\expandafter\def\csname cvlo@qg8b.B.strict_failopen.pooled\endcsname{$-$0.53}
\expandafter\def\csname cvhi@qg8b.B.strict_failopen.pooled\endcsname{0.92}
\expandafter\def\csname cv@qg8b.B.strict_failopen.pooled90\endcsname{0.2}
\expandafter\def\csname cvlo@qg8b.B.strict_failopen.pooled90\endcsname{$-$0.41}
\expandafter\def\csname cvhi@qg8b.B.strict_failopen.pooled90\endcsname{0.81}
\expandafter\def\csname cv@qg8b.B.strict_failopen.pt-BR\endcsname{1.5}
\expandafter\def\csname cvn@qg8b.B.strict_failopen.pt-BR\endcsname{19}
\expandafter\def\csname cvd@qg8b.B.strict_failopen.pt-BR\endcsname{1{,}276}
\expandafter\def\csname cvlo@qg8b.B.strict_failopen.pt-BR\endcsname{0.69}
\expandafter\def\csname cvhi@qg8b.B.strict_failopen.pt-BR\endcsname{2.3}
\expandafter\def\csname cv@qg8b.B.strict_failopen.ru\endcsname{3.8}
\expandafter\def\csname cvn@qg8b.B.strict_failopen.ru\endcsname{55}
\expandafter\def\csname cvd@qg8b.B.strict_failopen.ru\endcsname{1{,}449}
\expandafter\def\csname cvlo@qg8b.B.strict_failopen.ru\endcsname{2.4}
\expandafter\def\csname cvhi@qg8b.B.strict_failopen.ru\endcsname{5.2}
\expandafter\def\csname cv@qg8b.B.strict_failopen.sv\endcsname{2.4}
\expandafter\def\csname cvn@qg8b.B.strict_failopen.sv\endcsname{5}
\expandafter\def\csname cvd@qg8b.B.strict_failopen.sv\endcsname{207}
\expandafter\def\csname cvlo@qg8b.B.strict_failopen.sv\endcsname{0.0}
\expandafter\def\csname cvhi@qg8b.B.strict_failopen.sv\endcsname{4.6}
\expandafter\def\csname cv@qg8b.B.strict_failopen.th\endcsname{3.5}
\expandafter\def\csname cvn@qg8b.B.strict_failopen.th\endcsname{37}
\expandafter\def\csname cvd@qg8b.B.strict_failopen.th\endcsname{1{,}059}
\expandafter\def\csname cvlo@qg8b.B.strict_failopen.th\endcsname{1.5}
\expandafter\def\csname cvhi@qg8b.B.strict_failopen.th\endcsname{4.8}
\expandafter\def\csname cv@qg8b.B.strict_failopen.total\endcsname{2.3}
\expandafter\def\csname cvn@qg8b.B.strict_failopen.total\endcsname{403}
\expandafter\def\csname cvd@qg8b.B.strict_failopen.total\endcsname{17{,}858}
\expandafter\def\csname cv@qg8b.B.strict_failopen.uk-UA\endcsname{2.4}
\expandafter\def\csname cvn@qg8b.B.strict_failopen.uk-UA\endcsname{11}
\expandafter\def\csname cvd@qg8b.B.strict_failopen.uk-UA\endcsname{461}
\expandafter\def\csname cvlo@qg8b.B.strict_failopen.uk-UA\endcsname{0.31}
\expandafter\def\csname cvhi@qg8b.B.strict_failopen.uk-UA\endcsname{4.0}
\expandafter\def\csname cv@qg8b.B.strict_failopen.vi\endcsname{3.1}
\expandafter\def\csname cvn@qg8b.B.strict_failopen.vi\endcsname{10}
\expandafter\def\csname cvd@qg8b.B.strict_failopen.vi\endcsname{321}
\expandafter\def\csname cvlo@qg8b.B.strict_failopen.vi\endcsname{0.0}
\expandafter\def\csname cvhi@qg8b.B.strict_failopen.vi\endcsname{4.8}
\expandafter\def\csname cv@qg8b.B.strict_failopen.zh\endcsname{2.7}
\expandafter\def\csname cvn@qg8b.B.strict_failopen.zh\endcsname{34}
\expandafter\def\csname cvd@qg8b.B.strict_failopen.zh\endcsname{1{,}274}
\expandafter\def\csname cvlo@qg8b.B.strict_failopen.zh\endcsname{0.92}
\expandafter\def\csname cvhi@qg8b.B.strict_failopen.zh\endcsname{4.6}
\expandafter\def\csname cv@qg8b.B_cap10.defer.ca\endcsname{0.80}
\expandafter\def\csname cvn@qg8b.B_cap10.defer.ca\endcsname{5}
\expandafter\def\csname cvd@qg8b.B_cap10.defer.ca\endcsname{623}
\expandafter\def\csname cvlo@qg8b.B_cap10.defer.ca\endcsname{0.16}
\expandafter\def\csname cvhi@qg8b.B_cap10.defer.ca\endcsname{1.6}
\expandafter\def\csname cv@qg8b.B_cap10.defer.cs\endcsname{0.0}
\expandafter\def\csname cvn@qg8b.B_cap10.defer.cs\endcsname{0}
\expandafter\def\csname cvd@qg8b.B_cap10.defer.cs\endcsname{81}
\expandafter\def\csname cvlo@qg8b.B_cap10.defer.cs\endcsname{0.0}
\expandafter\def\csname cvhi@qg8b.B_cap10.defer.cs\endcsname{0.0}
\expandafter\def\csname cv@qg8b.B_cap10.defer.d.ca\endcsname{$-$1.3}
\expandafter\def\csname cvlo@qg8b.B_cap10.defer.d.ca\endcsname{$-$2.2}
\expandafter\def\csname cvhi@qg8b.B_cap10.defer.d.ca\endcsname{$-$0.36}
\expandafter\def\csname cv@qg8b.B_cap10.defer.d.cs\endcsname{$-$2.1}
\expandafter\def\csname cvlo@qg8b.B_cap10.defer.d.cs\endcsname{$-$2.7}
\expandafter\def\csname cvhi@qg8b.B_cap10.defer.d.cs\endcsname{$-$1.5}
\expandafter\def\csname cv@qg8b.B_cap10.defer.d.da\endcsname{3.5}
\expandafter\def\csname cvlo@qg8b.B_cap10.defer.d.da\endcsname{$-$0.45}
\expandafter\def\csname cvhi@qg8b.B_cap10.defer.d.da\endcsname{7.9}
\expandafter\def\csname cv@qg8b.B_cap10.defer.d.de\endcsname{$-$0.68}
\expandafter\def\csname cvlo@qg8b.B_cap10.defer.d.de\endcsname{$-$1.7}
\expandafter\def\csname cvhi@qg8b.B_cap10.defer.d.de\endcsname{0.37}
\expandafter\def\csname cv@qg8b.B_cap10.defer.d.eo\endcsname{0.43}
\expandafter\def\csname cvlo@qg8b.B_cap10.defer.d.eo\endcsname{$-$2.3}
\expandafter\def\csname cvhi@qg8b.B_cap10.defer.d.eo\endcsname{5.1}
\expandafter\def\csname cv@qg8b.B_cap10.defer.d.es\endcsname{$-$0.45}
\expandafter\def\csname cvlo@qg8b.B_cap10.defer.d.es\endcsname{$-$1.3}
\expandafter\def\csname cvhi@qg8b.B_cap10.defer.d.es\endcsname{0.48}
\expandafter\def\csname cv@qg8b.B_cap10.defer.d.eu\endcsname{1.6}
\expandafter\def\csname cvlo@qg8b.B_cap10.defer.d.eu\endcsname{$-$0.83}
\expandafter\def\csname cvhi@qg8b.B_cap10.defer.d.eu\endcsname{4.0}
\expandafter\def\csname cv@qg8b.B_cap10.defer.d.fi\endcsname{2.6}
\expandafter\def\csname cvlo@qg8b.B_cap10.defer.d.fi\endcsname{$-$0.94}
\expandafter\def\csname cvhi@qg8b.B_cap10.defer.d.fi\endcsname{7.1}
\expandafter\def\csname cv@qg8b.B_cap10.defer.d.fr\endcsname{$-$0.21}
\expandafter\def\csname cvlo@qg8b.B_cap10.defer.d.fr\endcsname{$-$1.6}
\expandafter\def\csname cvhi@qg8b.B_cap10.defer.d.fr\endcsname{1.4}
\expandafter\def\csname cv@qg8b.B_cap10.defer.d.gl\endcsname{1.7}
\expandafter\def\csname cvlo@qg8b.B_cap10.defer.d.gl\endcsname{$-$2.5}
\expandafter\def\csname cvhi@qg8b.B_cap10.defer.d.gl\endcsname{9.6}
\expandafter\def\csname cv@qg8b.B_cap10.defer.d.hu\endcsname{1.6}
\expandafter\def\csname cvlo@qg8b.B_cap10.defer.d.hu\endcsname{$-$1.4}
\expandafter\def\csname cvhi@qg8b.B_cap10.defer.d.hu\endcsname{5.4}
\expandafter\def\csname cv@qg8b.B_cap10.defer.d.it\endcsname{$-$0.57}
\expandafter\def\csname cvlo@qg8b.B_cap10.defer.d.it\endcsname{$-$2.0}
\expandafter\def\csname cvhi@qg8b.B_cap10.defer.d.it\endcsname{1.1}
\expandafter\def\csname cv@qg8b.B_cap10.defer.d.ja\endcsname{$-$0.06}
\expandafter\def\csname cvlo@qg8b.B_cap10.defer.d.ja\endcsname{$-$1.9}
\expandafter\def\csname cvhi@qg8b.B_cap10.defer.d.ja\endcsname{2.1}
\expandafter\def\csname cv@qg8b.B_cap10.defer.d.nl\endcsname{0.16}
\expandafter\def\csname cvlo@qg8b.B_cap10.defer.d.nl\endcsname{$-$2.4}
\expandafter\def\csname cvhi@qg8b.B_cap10.defer.d.nl\endcsname{4.1}
\expandafter\def\csname cv@qg8b.B_cap10.defer.d.pl\endcsname{0.77}
\expandafter\def\csname cvlo@qg8b.B_cap10.defer.d.pl\endcsname{$-$1.4}
\expandafter\def\csname cvhi@qg8b.B_cap10.defer.d.pl\endcsname{3.3}
\expandafter\def\csname cv@qg8b.B_cap10.defer.d.pt-BR\endcsname{$-$0.04}
\expandafter\def\csname cvlo@qg8b.B_cap10.defer.d.pt-BR\endcsname{$-$1.5}
\expandafter\def\csname cvhi@qg8b.B_cap10.defer.d.pt-BR\endcsname{1.6}
\expandafter\def\csname cv@qg8b.B_cap10.defer.d.ru\endcsname{1.5}
\expandafter\def\csname cvlo@qg8b.B_cap10.defer.d.ru\endcsname{$-$0.1}
\expandafter\def\csname cvhi@qg8b.B_cap10.defer.d.ru\endcsname{3.1}
\expandafter\def\csname cv@qg8b.B_cap10.defer.d.sv\endcsname{1.8}
\expandafter\def\csname cvlo@qg8b.B_cap10.defer.d.sv\endcsname{$-$2.4}
\expandafter\def\csname cvhi@qg8b.B_cap10.defer.d.sv\endcsname{7.1}
\expandafter\def\csname cv@qg8b.B_cap10.defer.d.th\endcsname{$-$1.1}
\expandafter\def\csname cvlo@qg8b.B_cap10.defer.d.th\endcsname{$-$2.4}
\expandafter\def\csname cvhi@qg8b.B_cap10.defer.d.th\endcsname{0.62}
\expandafter\def\csname cv@qg8b.B_cap10.defer.d.uk-UA\endcsname{$-$0.65}
\expandafter\def\csname cvlo@qg8b.B_cap10.defer.d.uk-UA\endcsname{$-$2.1}
\expandafter\def\csname cvhi@qg8b.B_cap10.defer.d.uk-UA\endcsname{1.0}
\expandafter\def\csname cv@qg8b.B_cap10.defer.d.vi\endcsname{2.3}
\expandafter\def\csname cvlo@qg8b.B_cap10.defer.d.vi\endcsname{$-$2.3}
\expandafter\def\csname cvhi@qg8b.B_cap10.defer.d.vi\endcsname{8.8}
\expandafter\def\csname cv@qg8b.B_cap10.defer.d.zh\endcsname{$-$0.67}
\expandafter\def\csname cvlo@qg8b.B_cap10.defer.d.zh\endcsname{$-$1.7}
\expandafter\def\csname cvhi@qg8b.B_cap10.defer.d.zh\endcsname{0.44}
\expandafter\def\csname cv@qg8b.B_cap10.defer.da\endcsname{5.6}
\expandafter\def\csname cvn@qg8b.B_cap10.defer.da\endcsname{4}
\expandafter\def\csname cvd@qg8b.B_cap10.defer.da\endcsname{71}
\expandafter\def\csname cvlo@qg8b.B_cap10.defer.da\endcsname{1.7}
\expandafter\def\csname cvhi@qg8b.B_cap10.defer.da\endcsname{10.0}
\expandafter\def\csname cv@qg8b.B_cap10.defer.de\endcsname{1.4}
\expandafter\def\csname cvn@qg8b.B_cap10.defer.de\endcsname{10}
\expandafter\def\csname cvd@qg8b.B_cap10.defer.de\endcsname{704}
\expandafter\def\csname cvlo@qg8b.B_cap10.defer.de\endcsname{0.65}
\expandafter\def\csname cvhi@qg8b.B_cap10.defer.de\endcsname{2.3}
\expandafter\def\csname cv@qg8b.B_cap10.defer.en\endcsname{2.1}
\expandafter\def\csname cvn@qg8b.B_cap10.defer.en\endcsname{48}
\expandafter\def\csname cvd@qg8b.B_cap10.defer.en\endcsname{2{,}281}
\expandafter\def\csname cvlo@qg8b.B_cap10.defer.en\endcsname{1.5}
\expandafter\def\csname cvhi@qg8b.B_cap10.defer.en\endcsname{2.7}
\expandafter\def\csname cv@qg8b.B_cap10.defer.eo\endcsname{2.5}
\expandafter\def\csname cvn@qg8b.B_cap10.defer.eo\endcsname{2}
\expandafter\def\csname cvd@qg8b.B_cap10.defer.eo\endcsname{79}
\expandafter\def\csname cvlo@qg8b.B_cap10.defer.eo\endcsname{0.0}
\expandafter\def\csname cvhi@qg8b.B_cap10.defer.eo\endcsname{7.2}
\expandafter\def\csname cv@qg8b.B_cap10.defer.es\endcsname{1.7}
\expandafter\def\csname cvn@qg8b.B_cap10.defer.es\endcsname{21}
\expandafter\def\csname cvd@qg8b.B_cap10.defer.es\endcsname{1{,}268}
\expandafter\def\csname cvlo@qg8b.B_cap10.defer.es\endcsname{1.0}
\expandafter\def\csname cvhi@qg8b.B_cap10.defer.es\endcsname{2.4}
\expandafter\def\csname cv@qg8b.B_cap10.defer.eu\endcsname{3.7}
\expandafter\def\csname cvn@qg8b.B_cap10.defer.eu\endcsname{6}
\expandafter\def\csname cvd@qg8b.B_cap10.defer.eu\endcsname{164}
\expandafter\def\csname cvlo@qg8b.B_cap10.defer.eu\endcsname{1.4}
\expandafter\def\csname cvhi@qg8b.B_cap10.defer.eu\endcsname{6.0}
\expandafter\def\csname cv@qg8b.B_cap10.defer.fi\endcsname{4.7}
\expandafter\def\csname cvn@qg8b.B_cap10.defer.fi\endcsname{6}
\expandafter\def\csname cvd@qg8b.B_cap10.defer.fi\endcsname{127}
\expandafter\def\csname cvlo@qg8b.B_cap10.defer.fi\endcsname{1.2}
\expandafter\def\csname cvhi@qg8b.B_cap10.defer.fi\endcsname{9.2}
\expandafter\def\csname cv@qg8b.B_cap10.defer.fr\endcsname{1.9}
\expandafter\def\csname cvn@qg8b.B_cap10.defer.fr\endcsname{8}
\expandafter\def\csname cvd@qg8b.B_cap10.defer.fr\endcsname{423}
\expandafter\def\csname cvlo@qg8b.B_cap10.defer.fr\endcsname{0.63}
\expandafter\def\csname cvhi@qg8b.B_cap10.defer.fr\endcsname{3.4}
\expandafter\def\csname cv@qg8b.B_cap10.defer.gl\endcsname{3.8}
\expandafter\def\csname cvn@qg8b.B_cap10.defer.gl\endcsname{3}
\expandafter\def\csname cvd@qg8b.B_cap10.defer.gl\endcsname{79}
\expandafter\def\csname cvlo@qg8b.B_cap10.defer.gl\endcsname{0.0}
\expandafter\def\csname cvhi@qg8b.B_cap10.defer.gl\endcsname{11.7}
\expandafter\def\csname cv@qg8b.B_cap10.defer.hu\endcsname{3.7}
\expandafter\def\csname cvn@qg8b.B_cap10.defer.hu\endcsname{4}
\expandafter\def\csname cvd@qg8b.B_cap10.defer.hu\endcsname{108}
\expandafter\def\csname cvlo@qg8b.B_cap10.defer.hu\endcsname{0.9}
\expandafter\def\csname cvhi@qg8b.B_cap10.defer.hu\endcsname{7.5}
\expandafter\def\csname cv@qg8b.B_cap10.defer.it\endcsname{1.5}
\expandafter\def\csname cvn@qg8b.B_cap10.defer.it\endcsname{5}
\expandafter\def\csname cvd@qg8b.B_cap10.defer.it\endcsname{326}
\expandafter\def\csname cvlo@qg8b.B_cap10.defer.it\endcsname{0.3}
\expandafter\def\csname cvhi@qg8b.B_cap10.defer.it\endcsname{3.0}
\expandafter\def\csname cv@qg8b.B_cap10.defer.ja\endcsname{2.0}
\expandafter\def\csname cvn@qg8b.B_cap10.defer.ja\endcsname{4}
\expandafter\def\csname cvd@qg8b.B_cap10.defer.ja\endcsname{196}
\expandafter\def\csname cvlo@qg8b.B_cap10.defer.ja\endcsname{0.48}
\expandafter\def\csname cvhi@qg8b.B_cap10.defer.ja\endcsname{4.1}
\expandafter\def\csname cv@qg8b.B_cap10.defer.macro\endcsname{2.6}
\expandafter\def\csname cv@qg8b.B_cap10.defer.n_equiv\endcsname{8}
\expandafter\def\csname cv@qg8b.B_cap10.defer.n_sig_higher\endcsname{0}
\expandafter\def\csname cv@qg8b.B_cap10.defer.n_sig_lower\endcsname{1}
\expandafter\def\csname cv@qg8b.B_cap10.defer.nl\endcsname{2.3}
\expandafter\def\csname cvn@qg8b.B_cap10.defer.nl\endcsname{4}
\expandafter\def\csname cvd@qg8b.B_cap10.defer.nl\endcsname{177}
\expandafter\def\csname cvlo@qg8b.B_cap10.defer.nl\endcsname{0.0}
\expandafter\def\csname cvhi@qg8b.B_cap10.defer.nl\endcsname{6.1}
\expandafter\def\csname cv@qg8b.B_cap10.defer.pl\endcsname{2.9}
\expandafter\def\csname cvn@qg8b.B_cap10.defer.pl\endcsname{6}
\expandafter\def\csname cvd@qg8b.B_cap10.defer.pl\endcsname{209}
\expandafter\def\csname cvlo@qg8b.B_cap10.defer.pl\endcsname{0.68}
\expandafter\def\csname cvhi@qg8b.B_cap10.defer.pl\endcsname{5.4}
\expandafter\def\csname cv@qg8b.B_cap10.defer.pooled\endcsname{0.46}
\expandafter\def\csname cvlo@qg8b.B_cap10.defer.pooled\endcsname{$-$0.39}
\expandafter\def\csname cvhi@qg8b.B_cap10.defer.pooled\endcsname{1.3}
\expandafter\def\csname cv@qg8b.B_cap10.defer.pooled90\endcsname{0.46}
\expandafter\def\csname cvlo@qg8b.B_cap10.defer.pooled90\endcsname{$-$0.26}
\expandafter\def\csname cvhi@qg8b.B_cap10.defer.pooled90\endcsname{1.2}
\expandafter\def\csname cv@qg8b.B_cap10.defer.pt-BR\endcsname{2.1}
\expandafter\def\csname cvn@qg8b.B_cap10.defer.pt-BR\endcsname{8}
\expandafter\def\csname cvd@qg8b.B_cap10.defer.pt-BR\endcsname{388}
\expandafter\def\csname cvlo@qg8b.B_cap10.defer.pt-BR\endcsname{0.73}
\expandafter\def\csname cvhi@qg8b.B_cap10.defer.pt-BR\endcsname{3.6}
\expandafter\def\csname cv@qg8b.B_cap10.defer.ru\endcsname{3.6}
\expandafter\def\csname cvn@qg8b.B_cap10.defer.ru\endcsname{25}
\expandafter\def\csname cvd@qg8b.B_cap10.defer.ru\endcsname{701}
\expandafter\def\csname cvlo@qg8b.B_cap10.defer.ru\endcsname{2.1}
\expandafter\def\csname cvhi@qg8b.B_cap10.defer.ru\endcsname{5.1}
\expandafter\def\csname cv@qg8b.B_cap10.defer.sv\endcsname{3.9}
\expandafter\def\csname cvn@qg8b.B_cap10.defer.sv\endcsname{3}
\expandafter\def\csname cvd@qg8b.B_cap10.defer.sv\endcsname{76}
\expandafter\def\csname cvlo@qg8b.B_cap10.defer.sv\endcsname{0.0}
\expandafter\def\csname cvhi@qg8b.B_cap10.defer.sv\endcsname{9.2}
\expandafter\def\csname cv@qg8b.B_cap10.defer.th\endcsname{1.0}
\expandafter\def\csname cvn@qg8b.B_cap10.defer.th\endcsname{2}
\expandafter\def\csname cvd@qg8b.B_cap10.defer.th\endcsname{193}
\expandafter\def\csname cvlo@qg8b.B_cap10.defer.th\endcsname{0.0}
\expandafter\def\csname cvhi@qg8b.B_cap10.defer.th\endcsname{2.6}
\expandafter\def\csname cv@qg8b.B_cap10.defer.total\endcsname{2.1}
\expandafter\def\csname cvn@qg8b.B_cap10.defer.total\endcsname{189}
\expandafter\def\csname cvd@qg8b.B_cap10.defer.total\endcsname{9{,}174}
\expandafter\def\csname cv@qg8b.B_cap10.defer.uk-UA\endcsname{1.5}
\expandafter\def\csname cvn@qg8b.B_cap10.defer.uk-UA\endcsname{3}
\expandafter\def\csname cvd@qg8b.B_cap10.defer.uk-UA\endcsname{206}
\expandafter\def\csname cvlo@qg8b.B_cap10.defer.uk-UA\endcsname{0.0}
\expandafter\def\csname cvhi@qg8b.B_cap10.defer.uk-UA\endcsname{3.0}
\expandafter\def\csname cv@qg8b.B_cap10.defer.vi\endcsname{4.4}
\expandafter\def\csname cvn@qg8b.B_cap10.defer.vi\endcsname{3}
\expandafter\def\csname cvd@qg8b.B_cap10.defer.vi\endcsname{68}
\expandafter\def\csname cvlo@qg8b.B_cap10.defer.vi\endcsname{0.0}
\expandafter\def\csname cvhi@qg8b.B_cap10.defer.vi\endcsname{10.9}
\expandafter\def\csname cv@qg8b.B_cap10.defer.zh\endcsname{1.4}
\expandafter\def\csname cvn@qg8b.B_cap10.defer.zh\endcsname{9}
\expandafter\def\csname cvd@qg8b.B_cap10.defer.zh\endcsname{626}
\expandafter\def\csname cvlo@qg8b.B_cap10.defer.zh\endcsname{0.61}
\expandafter\def\csname cvhi@qg8b.B_cap10.defer.zh\endcsname{2.4}
\expandafter\def\csname cv@qg8b.B_cap10.loose.ca\endcsname{0.0}
\expandafter\def\csname cvn@qg8b.B_cap10.loose.ca\endcsname{0}
\expandafter\def\csname cvd@qg8b.B_cap10.loose.ca\endcsname{623}
\expandafter\def\csname cvlo@qg8b.B_cap10.loose.ca\endcsname{0.0}
\expandafter\def\csname cvhi@qg8b.B_cap10.loose.ca\endcsname{0.0}
\expandafter\def\csname cv@qg8b.B_cap10.loose.cs\endcsname{0.0}
\expandafter\def\csname cvn@qg8b.B_cap10.loose.cs\endcsname{0}
\expandafter\def\csname cvd@qg8b.B_cap10.loose.cs\endcsname{81}
\expandafter\def\csname cvlo@qg8b.B_cap10.loose.cs\endcsname{0.0}
\expandafter\def\csname cvhi@qg8b.B_cap10.loose.cs\endcsname{0.0}
\expandafter\def\csname cv@qg8b.B_cap10.loose.d.ca\endcsname{$-$0.18}
\expandafter\def\csname cvlo@qg8b.B_cap10.loose.d.ca\endcsname{$-$0.36}
\expandafter\def\csname cvhi@qg8b.B_cap10.loose.d.ca\endcsname{$-$0.04}
\expandafter\def\csname cv@qg8b.B_cap10.loose.d.cs\endcsname{$-$0.18}
\expandafter\def\csname cvlo@qg8b.B_cap10.loose.d.cs\endcsname{$-$0.36}
\expandafter\def\csname cvhi@qg8b.B_cap10.loose.d.cs\endcsname{$-$0.04}
\expandafter\def\csname cv@qg8b.B_cap10.loose.d.da\endcsname{$-$0.18}
\expandafter\def\csname cvlo@qg8b.B_cap10.loose.d.da\endcsname{$-$0.36}
\expandafter\def\csname cvhi@qg8b.B_cap10.loose.d.da\endcsname{$-$0.04}
\expandafter\def\csname cv@qg8b.B_cap10.loose.d.de\endcsname{$-$0.03}
\expandafter\def\csname cvlo@qg8b.B_cap10.loose.d.de\endcsname{$-$0.31}
\expandafter\def\csname cvhi@qg8b.B_cap10.loose.d.de\endcsname{0.33}
\expandafter\def\csname cv@qg8b.B_cap10.loose.d.eo\endcsname{$-$0.18}
\expandafter\def\csname cvlo@qg8b.B_cap10.loose.d.eo\endcsname{$-$0.36}
\expandafter\def\csname cvhi@qg8b.B_cap10.loose.d.eo\endcsname{$-$0.04}
\expandafter\def\csname cv@qg8b.B_cap10.loose.d.es\endcsname{$-$0.1}
\expandafter\def\csname cvlo@qg8b.B_cap10.loose.d.es\endcsname{$-$0.32}
\expandafter\def\csname cvhi@qg8b.B_cap10.loose.d.es\endcsname{0.14}
\expandafter\def\csname cv@qg8b.B_cap10.loose.d.eu\endcsname{0.43}
\expandafter\def\csname cvlo@qg8b.B_cap10.loose.d.eu\endcsname{$-$0.31}
\expandafter\def\csname cvhi@qg8b.B_cap10.loose.d.eu\endcsname{2.0}
\expandafter\def\csname cv@qg8b.B_cap10.loose.d.fi\endcsname{$-$0.18}
\expandafter\def\csname cvlo@qg8b.B_cap10.loose.d.fi\endcsname{$-$0.36}
\expandafter\def\csname cvhi@qg8b.B_cap10.loose.d.fi\endcsname{$-$0.04}
\expandafter\def\csname cv@qg8b.B_cap10.loose.d.fr\endcsname{0.06}
\expandafter\def\csname cvlo@qg8b.B_cap10.loose.d.fr\endcsname{$-$0.31}
\expandafter\def\csname cvhi@qg8b.B_cap10.loose.d.fr\endcsname{0.67}
\expandafter\def\csname cv@qg8b.B_cap10.loose.d.gl\endcsname{$-$0.18}
\expandafter\def\csname cvlo@qg8b.B_cap10.loose.d.gl\endcsname{$-$0.36}
\expandafter\def\csname cvhi@qg8b.B_cap10.loose.d.gl\endcsname{$-$0.04}
\expandafter\def\csname cv@qg8b.B_cap10.loose.d.hu\endcsname{$-$0.18}
\expandafter\def\csname cvlo@qg8b.B_cap10.loose.d.hu\endcsname{$-$0.36}
\expandafter\def\csname cvhi@qg8b.B_cap10.loose.d.hu\endcsname{$-$0.04}
\expandafter\def\csname cv@qg8b.B_cap10.loose.d.it\endcsname{$-$0.18}
\expandafter\def\csname cvlo@qg8b.B_cap10.loose.d.it\endcsname{$-$0.36}
\expandafter\def\csname cvhi@qg8b.B_cap10.loose.d.it\endcsname{$-$0.04}
\expandafter\def\csname cv@qg8b.B_cap10.loose.d.ja\endcsname{$-$0.18}
\expandafter\def\csname cvlo@qg8b.B_cap10.loose.d.ja\endcsname{$-$0.36}
\expandafter\def\csname cvhi@qg8b.B_cap10.loose.d.ja\endcsname{$-$0.04}
\expandafter\def\csname cv@qg8b.B_cap10.loose.d.nl\endcsname{0.39}
\expandafter\def\csname cvlo@qg8b.B_cap10.loose.d.nl\endcsname{$-$0.31}
\expandafter\def\csname cvhi@qg8b.B_cap10.loose.d.nl\endcsname{1.7}
\expandafter\def\csname cv@qg8b.B_cap10.loose.d.pl\endcsname{$-$0.18}
\expandafter\def\csname cvlo@qg8b.B_cap10.loose.d.pl\endcsname{$-$0.36}
\expandafter\def\csname cvhi@qg8b.B_cap10.loose.d.pl\endcsname{$-$0.04}
\expandafter\def\csname cv@qg8b.B_cap10.loose.d.pt-BR\endcsname{$-$0.18}
\expandafter\def\csname cvlo@qg8b.B_cap10.loose.d.pt-BR\endcsname{$-$0.36}
\expandafter\def\csname cvhi@qg8b.B_cap10.loose.d.pt-BR\endcsname{$-$0.04}
\expandafter\def\csname cv@qg8b.B_cap10.loose.d.ru\endcsname{$-$0.18}
\expandafter\def\csname cvlo@qg8b.B_cap10.loose.d.ru\endcsname{$-$0.36}
\expandafter\def\csname cvhi@qg8b.B_cap10.loose.d.ru\endcsname{$-$0.04}
\expandafter\def\csname cv@qg8b.B_cap10.loose.d.sv\endcsname{$-$0.18}
\expandafter\def\csname cvlo@qg8b.B_cap10.loose.d.sv\endcsname{$-$0.36}
\expandafter\def\csname cvhi@qg8b.B_cap10.loose.d.sv\endcsname{$-$0.04}
\expandafter\def\csname cv@qg8b.B_cap10.loose.d.th\endcsname{$-$0.18}
\expandafter\def\csname cvlo@qg8b.B_cap10.loose.d.th\endcsname{$-$0.36}
\expandafter\def\csname cvhi@qg8b.B_cap10.loose.d.th\endcsname{$-$0.04}
\expandafter\def\csname cv@qg8b.B_cap10.loose.d.uk-UA\endcsname{0.8}
\expandafter\def\csname cvlo@qg8b.B_cap10.loose.d.uk-UA\endcsname{$-$0.25}
\expandafter\def\csname cvhi@qg8b.B_cap10.loose.d.uk-UA\endcsname{2.2}
\expandafter\def\csname cv@qg8b.B_cap10.loose.d.vi\endcsname{$-$0.18}
\expandafter\def\csname cvlo@qg8b.B_cap10.loose.d.vi\endcsname{$-$0.36}
\expandafter\def\csname cvhi@qg8b.B_cap10.loose.d.vi\endcsname{$-$0.04}
\expandafter\def\csname cv@qg8b.B_cap10.loose.d.zh\endcsname{$-$0.18}
\expandafter\def\csname cvlo@qg8b.B_cap10.loose.d.zh\endcsname{$-$0.36}
\expandafter\def\csname cvhi@qg8b.B_cap10.loose.d.zh\endcsname{$-$0.04}
\expandafter\def\csname cv@qg8b.B_cap10.loose.da\endcsname{0.0}
\expandafter\def\csname cvn@qg8b.B_cap10.loose.da\endcsname{0}
\expandafter\def\csname cvd@qg8b.B_cap10.loose.da\endcsname{71}
\expandafter\def\csname cvlo@qg8b.B_cap10.loose.da\endcsname{0.0}
\expandafter\def\csname cvhi@qg8b.B_cap10.loose.da\endcsname{0.0}
\expandafter\def\csname cv@qg8b.B_cap10.loose.de\endcsname{0.14}
\expandafter\def\csname cvn@qg8b.B_cap10.loose.de\endcsname{1}
\expandafter\def\csname cvd@qg8b.B_cap10.loose.de\endcsname{704}
\expandafter\def\csname cvlo@qg8b.B_cap10.loose.de\endcsname{0.0}
\expandafter\def\csname cvhi@qg8b.B_cap10.loose.de\endcsname{0.45}
\expandafter\def\csname cv@qg8b.B_cap10.loose.en\endcsname{0.18}
\expandafter\def\csname cvn@qg8b.B_cap10.loose.en\endcsname{4}
\expandafter\def\csname cvd@qg8b.B_cap10.loose.en\endcsname{2{,}281}
\expandafter\def\csname cvlo@qg8b.B_cap10.loose.en\endcsname{0.04}
\expandafter\def\csname cvhi@qg8b.B_cap10.loose.en\endcsname{0.36}
\expandafter\def\csname cv@qg8b.B_cap10.loose.eo\endcsname{0.0}
\expandafter\def\csname cvn@qg8b.B_cap10.loose.eo\endcsname{0}
\expandafter\def\csname cvd@qg8b.B_cap10.loose.eo\endcsname{79}
\expandafter\def\csname cvlo@qg8b.B_cap10.loose.eo\endcsname{0.0}
\expandafter\def\csname cvhi@qg8b.B_cap10.loose.eo\endcsname{0.0}
\expandafter\def\csname cv@qg8b.B_cap10.loose.es\endcsname{0.08}
\expandafter\def\csname cvn@qg8b.B_cap10.loose.es\endcsname{1}
\expandafter\def\csname cvd@qg8b.B_cap10.loose.es\endcsname{1{,}268}
\expandafter\def\csname cvlo@qg8b.B_cap10.loose.es\endcsname{0.0}
\expandafter\def\csname cvhi@qg8b.B_cap10.loose.es\endcsname{0.25}
\expandafter\def\csname cv@qg8b.B_cap10.loose.eu\endcsname{0.61}
\expandafter\def\csname cvn@qg8b.B_cap10.loose.eu\endcsname{1}
\expandafter\def\csname cvd@qg8b.B_cap10.loose.eu\endcsname{164}
\expandafter\def\csname cvlo@qg8b.B_cap10.loose.eu\endcsname{0.0}
\expandafter\def\csname cvhi@qg8b.B_cap10.loose.eu\endcsname{2.2}
\expandafter\def\csname cv@qg8b.B_cap10.loose.fi\endcsname{0.0}
\expandafter\def\csname cvn@qg8b.B_cap10.loose.fi\endcsname{0}
\expandafter\def\csname cvd@qg8b.B_cap10.loose.fi\endcsname{127}
\expandafter\def\csname cvlo@qg8b.B_cap10.loose.fi\endcsname{0.0}
\expandafter\def\csname cvhi@qg8b.B_cap10.loose.fi\endcsname{0.0}
\expandafter\def\csname cv@qg8b.B_cap10.loose.fr\endcsname{0.24}
\expandafter\def\csname cvn@qg8b.B_cap10.loose.fr\endcsname{1}
\expandafter\def\csname cvd@qg8b.B_cap10.loose.fr\endcsname{423}
\expandafter\def\csname cvlo@qg8b.B_cap10.loose.fr\endcsname{0.0}
\expandafter\def\csname cvhi@qg8b.B_cap10.loose.fr\endcsname{0.8}
\expandafter\def\csname cv@qg8b.B_cap10.loose.gl\endcsname{0.0}
\expandafter\def\csname cvn@qg8b.B_cap10.loose.gl\endcsname{0}
\expandafter\def\csname cvd@qg8b.B_cap10.loose.gl\endcsname{79}
\expandafter\def\csname cvlo@qg8b.B_cap10.loose.gl\endcsname{0.0}
\expandafter\def\csname cvhi@qg8b.B_cap10.loose.gl\endcsname{0.0}
\expandafter\def\csname cv@qg8b.B_cap10.loose.hu\endcsname{0.0}
\expandafter\def\csname cvn@qg8b.B_cap10.loose.hu\endcsname{0}
\expandafter\def\csname cvd@qg8b.B_cap10.loose.hu\endcsname{108}
\expandafter\def\csname cvlo@qg8b.B_cap10.loose.hu\endcsname{0.0}
\expandafter\def\csname cvhi@qg8b.B_cap10.loose.hu\endcsname{0.0}
\expandafter\def\csname cv@qg8b.B_cap10.loose.it\endcsname{0.0}
\expandafter\def\csname cvn@qg8b.B_cap10.loose.it\endcsname{0}
\expandafter\def\csname cvd@qg8b.B_cap10.loose.it\endcsname{326}
\expandafter\def\csname cvlo@qg8b.B_cap10.loose.it\endcsname{0.0}
\expandafter\def\csname cvhi@qg8b.B_cap10.loose.it\endcsname{0.0}
\expandafter\def\csname cv@qg8b.B_cap10.loose.ja\endcsname{0.0}
\expandafter\def\csname cvn@qg8b.B_cap10.loose.ja\endcsname{0}
\expandafter\def\csname cvd@qg8b.B_cap10.loose.ja\endcsname{196}
\expandafter\def\csname cvlo@qg8b.B_cap10.loose.ja\endcsname{0.0}
\expandafter\def\csname cvhi@qg8b.B_cap10.loose.ja\endcsname{0.0}
\expandafter\def\csname cv@qg8b.B_cap10.loose.macro\endcsname{0.12}
\expandafter\def\csname cv@qg8b.B_cap10.loose.n_equiv\endcsname{22}
\expandafter\def\csname cv@qg8b.B_cap10.loose.n_sig_higher\endcsname{0}
\expandafter\def\csname cv@qg8b.B_cap10.loose.n_sig_lower\endcsname{0}
\expandafter\def\csname cv@qg8b.B_cap10.loose.nl\endcsname{0.56}
\expandafter\def\csname cvn@qg8b.B_cap10.loose.nl\endcsname{1}
\expandafter\def\csname cvd@qg8b.B_cap10.loose.nl\endcsname{177}
\expandafter\def\csname cvlo@qg8b.B_cap10.loose.nl\endcsname{0.0}
\expandafter\def\csname cvhi@qg8b.B_cap10.loose.nl\endcsname{1.8}
\expandafter\def\csname cv@qg8b.B_cap10.loose.pl\endcsname{0.0}
\expandafter\def\csname cvn@qg8b.B_cap10.loose.pl\endcsname{0}
\expandafter\def\csname cvd@qg8b.B_cap10.loose.pl\endcsname{209}
\expandafter\def\csname cvlo@qg8b.B_cap10.loose.pl\endcsname{0.0}
\expandafter\def\csname cvhi@qg8b.B_cap10.loose.pl\endcsname{0.0}
\expandafter\def\csname cv@qg8b.B_cap10.loose.pooled\endcsname{$-$0.06}
\expandafter\def\csname cvlo@qg8b.B_cap10.loose.pooled\endcsname{$-$0.26}
\expandafter\def\csname cvhi@qg8b.B_cap10.loose.pooled\endcsname{0.13}
\expandafter\def\csname cv@qg8b.B_cap10.loose.pooled90\endcsname{$-$0.06}
\expandafter\def\csname cvlo@qg8b.B_cap10.loose.pooled90\endcsname{$-$0.23}
\expandafter\def\csname cvhi@qg8b.B_cap10.loose.pooled90\endcsname{0.1}
\expandafter\def\csname cv@qg8b.B_cap10.loose.pt-BR\endcsname{0.0}
\expandafter\def\csname cvn@qg8b.B_cap10.loose.pt-BR\endcsname{0}
\expandafter\def\csname cvd@qg8b.B_cap10.loose.pt-BR\endcsname{388}
\expandafter\def\csname cvlo@qg8b.B_cap10.loose.pt-BR\endcsname{0.0}
\expandafter\def\csname cvhi@qg8b.B_cap10.loose.pt-BR\endcsname{0.0}
\expandafter\def\csname cv@qg8b.B_cap10.loose.ru\endcsname{0.0}
\expandafter\def\csname cvn@qg8b.B_cap10.loose.ru\endcsname{0}
\expandafter\def\csname cvd@qg8b.B_cap10.loose.ru\endcsname{701}
\expandafter\def\csname cvlo@qg8b.B_cap10.loose.ru\endcsname{0.0}
\expandafter\def\csname cvhi@qg8b.B_cap10.loose.ru\endcsname{0.0}
\expandafter\def\csname cv@qg8b.B_cap10.loose.sv\endcsname{0.0}
\expandafter\def\csname cvn@qg8b.B_cap10.loose.sv\endcsname{0}
\expandafter\def\csname cvd@qg8b.B_cap10.loose.sv\endcsname{76}
\expandafter\def\csname cvlo@qg8b.B_cap10.loose.sv\endcsname{0.0}
\expandafter\def\csname cvhi@qg8b.B_cap10.loose.sv\endcsname{0.0}
\expandafter\def\csname cv@qg8b.B_cap10.loose.th\endcsname{0.0}
\expandafter\def\csname cvn@qg8b.B_cap10.loose.th\endcsname{0}
\expandafter\def\csname cvd@qg8b.B_cap10.loose.th\endcsname{193}
\expandafter\def\csname cvlo@qg8b.B_cap10.loose.th\endcsname{0.0}
\expandafter\def\csname cvhi@qg8b.B_cap10.loose.th\endcsname{0.0}
\expandafter\def\csname cv@qg8b.B_cap10.loose.total\endcsname{0.12}
\expandafter\def\csname cvn@qg8b.B_cap10.loose.total\endcsname{11}
\expandafter\def\csname cvd@qg8b.B_cap10.loose.total\endcsname{9{,}174}
\expandafter\def\csname cv@qg8b.B_cap10.loose.uk-UA\endcsname{0.97}
\expandafter\def\csname cvn@qg8b.B_cap10.loose.uk-UA\endcsname{2}
\expandafter\def\csname cvd@qg8b.B_cap10.loose.uk-UA\endcsname{206}
\expandafter\def\csname cvlo@qg8b.B_cap10.loose.uk-UA\endcsname{0.0}
\expandafter\def\csname cvhi@qg8b.B_cap10.loose.uk-UA\endcsname{2.4}
\expandafter\def\csname cv@qg8b.B_cap10.loose.vi\endcsname{0.0}
\expandafter\def\csname cvn@qg8b.B_cap10.loose.vi\endcsname{0}
\expandafter\def\csname cvd@qg8b.B_cap10.loose.vi\endcsname{68}
\expandafter\def\csname cvlo@qg8b.B_cap10.loose.vi\endcsname{0.0}
\expandafter\def\csname cvhi@qg8b.B_cap10.loose.vi\endcsname{0.0}
\expandafter\def\csname cv@qg8b.B_cap10.loose.zh\endcsname{0.0}
\expandafter\def\csname cvn@qg8b.B_cap10.loose.zh\endcsname{0}
\expandafter\def\csname cvd@qg8b.B_cap10.loose.zh\endcsname{626}
\expandafter\def\csname cvlo@qg8b.B_cap10.loose.zh\endcsname{0.0}
\expandafter\def\csname cvhi@qg8b.B_cap10.loose.zh\endcsname{0.0}
\expandafter\def\csname cv@qg8b.B_cap10.loose_failopen.ca\endcsname{0.0}
\expandafter\def\csname cvn@qg8b.B_cap10.loose_failopen.ca\endcsname{0}
\expandafter\def\csname cvd@qg8b.B_cap10.loose_failopen.ca\endcsname{623}
\expandafter\def\csname cvlo@qg8b.B_cap10.loose_failopen.ca\endcsname{0.0}
\expandafter\def\csname cvhi@qg8b.B_cap10.loose_failopen.ca\endcsname{0.0}
\expandafter\def\csname cv@qg8b.B_cap10.loose_failopen.cs\endcsname{0.0}
\expandafter\def\csname cvn@qg8b.B_cap10.loose_failopen.cs\endcsname{0}
\expandafter\def\csname cvd@qg8b.B_cap10.loose_failopen.cs\endcsname{81}
\expandafter\def\csname cvlo@qg8b.B_cap10.loose_failopen.cs\endcsname{0.0}
\expandafter\def\csname cvhi@qg8b.B_cap10.loose_failopen.cs\endcsname{0.0}
\expandafter\def\csname cv@qg8b.B_cap10.loose_failopen.d.ca\endcsname{$-$0.18}
\expandafter\def\csname cvlo@qg8b.B_cap10.loose_failopen.d.ca\endcsname{$-$0.36}
\expandafter\def\csname cvhi@qg8b.B_cap10.loose_failopen.d.ca\endcsname{$-$0.04}
\expandafter\def\csname cv@qg8b.B_cap10.loose_failopen.d.cs\endcsname{$-$0.18}
\expandafter\def\csname cvlo@qg8b.B_cap10.loose_failopen.d.cs\endcsname{$-$0.36}
\expandafter\def\csname cvhi@qg8b.B_cap10.loose_failopen.d.cs\endcsname{$-$0.04}
\expandafter\def\csname cv@qg8b.B_cap10.loose_failopen.d.da\endcsname{$-$0.18}
\expandafter\def\csname cvlo@qg8b.B_cap10.loose_failopen.d.da\endcsname{$-$0.36}
\expandafter\def\csname cvhi@qg8b.B_cap10.loose_failopen.d.da\endcsname{$-$0.04}
\expandafter\def\csname cv@qg8b.B_cap10.loose_failopen.d.de\endcsname{$-$0.03}
\expandafter\def\csname cvlo@qg8b.B_cap10.loose_failopen.d.de\endcsname{$-$0.31}
\expandafter\def\csname cvhi@qg8b.B_cap10.loose_failopen.d.de\endcsname{0.33}
\expandafter\def\csname cv@qg8b.B_cap10.loose_failopen.d.eo\endcsname{$-$0.18}
\expandafter\def\csname cvlo@qg8b.B_cap10.loose_failopen.d.eo\endcsname{$-$0.36}
\expandafter\def\csname cvhi@qg8b.B_cap10.loose_failopen.d.eo\endcsname{$-$0.04}
\expandafter\def\csname cv@qg8b.B_cap10.loose_failopen.d.es\endcsname{$-$0.1}
\expandafter\def\csname cvlo@qg8b.B_cap10.loose_failopen.d.es\endcsname{$-$0.32}
\expandafter\def\csname cvhi@qg8b.B_cap10.loose_failopen.d.es\endcsname{0.14}
\expandafter\def\csname cv@qg8b.B_cap10.loose_failopen.d.eu\endcsname{0.43}
\expandafter\def\csname cvlo@qg8b.B_cap10.loose_failopen.d.eu\endcsname{$-$0.31}
\expandafter\def\csname cvhi@qg8b.B_cap10.loose_failopen.d.eu\endcsname{2.0}
\expandafter\def\csname cv@qg8b.B_cap10.loose_failopen.d.fi\endcsname{$-$0.18}
\expandafter\def\csname cvlo@qg8b.B_cap10.loose_failopen.d.fi\endcsname{$-$0.36}
\expandafter\def\csname cvhi@qg8b.B_cap10.loose_failopen.d.fi\endcsname{$-$0.04}
\expandafter\def\csname cv@qg8b.B_cap10.loose_failopen.d.fr\endcsname{0.06}
\expandafter\def\csname cvlo@qg8b.B_cap10.loose_failopen.d.fr\endcsname{$-$0.31}
\expandafter\def\csname cvhi@qg8b.B_cap10.loose_failopen.d.fr\endcsname{0.67}
\expandafter\def\csname cv@qg8b.B_cap10.loose_failopen.d.gl\endcsname{$-$0.18}
\expandafter\def\csname cvlo@qg8b.B_cap10.loose_failopen.d.gl\endcsname{$-$0.36}
\expandafter\def\csname cvhi@qg8b.B_cap10.loose_failopen.d.gl\endcsname{$-$0.04}
\expandafter\def\csname cv@qg8b.B_cap10.loose_failopen.d.hu\endcsname{$-$0.18}
\expandafter\def\csname cvlo@qg8b.B_cap10.loose_failopen.d.hu\endcsname{$-$0.36}
\expandafter\def\csname cvhi@qg8b.B_cap10.loose_failopen.d.hu\endcsname{$-$0.04}
\expandafter\def\csname cv@qg8b.B_cap10.loose_failopen.d.it\endcsname{$-$0.18}
\expandafter\def\csname cvlo@qg8b.B_cap10.loose_failopen.d.it\endcsname{$-$0.36}
\expandafter\def\csname cvhi@qg8b.B_cap10.loose_failopen.d.it\endcsname{$-$0.04}
\expandafter\def\csname cv@qg8b.B_cap10.loose_failopen.d.ja\endcsname{$-$0.18}
\expandafter\def\csname cvlo@qg8b.B_cap10.loose_failopen.d.ja\endcsname{$-$0.36}
\expandafter\def\csname cvhi@qg8b.B_cap10.loose_failopen.d.ja\endcsname{$-$0.04}
\expandafter\def\csname cv@qg8b.B_cap10.loose_failopen.d.nl\endcsname{0.39}
\expandafter\def\csname cvlo@qg8b.B_cap10.loose_failopen.d.nl\endcsname{$-$0.31}
\expandafter\def\csname cvhi@qg8b.B_cap10.loose_failopen.d.nl\endcsname{1.7}
\expandafter\def\csname cv@qg8b.B_cap10.loose_failopen.d.pl\endcsname{$-$0.18}
\expandafter\def\csname cvlo@qg8b.B_cap10.loose_failopen.d.pl\endcsname{$-$0.36}
\expandafter\def\csname cvhi@qg8b.B_cap10.loose_failopen.d.pl\endcsname{$-$0.04}
\expandafter\def\csname cv@qg8b.B_cap10.loose_failopen.d.pt-BR\endcsname{$-$0.18}
\expandafter\def\csname cvlo@qg8b.B_cap10.loose_failopen.d.pt-BR\endcsname{$-$0.36}
\expandafter\def\csname cvhi@qg8b.B_cap10.loose_failopen.d.pt-BR\endcsname{$-$0.04}
\expandafter\def\csname cv@qg8b.B_cap10.loose_failopen.d.ru\endcsname{$-$0.18}
\expandafter\def\csname cvlo@qg8b.B_cap10.loose_failopen.d.ru\endcsname{$-$0.36}
\expandafter\def\csname cvhi@qg8b.B_cap10.loose_failopen.d.ru\endcsname{$-$0.04}
\expandafter\def\csname cv@qg8b.B_cap10.loose_failopen.d.sv\endcsname{$-$0.18}
\expandafter\def\csname cvlo@qg8b.B_cap10.loose_failopen.d.sv\endcsname{$-$0.36}
\expandafter\def\csname cvhi@qg8b.B_cap10.loose_failopen.d.sv\endcsname{$-$0.04}
\expandafter\def\csname cv@qg8b.B_cap10.loose_failopen.d.th\endcsname{$-$0.18}
\expandafter\def\csname cvlo@qg8b.B_cap10.loose_failopen.d.th\endcsname{$-$0.36}
\expandafter\def\csname cvhi@qg8b.B_cap10.loose_failopen.d.th\endcsname{$-$0.04}
\expandafter\def\csname cv@qg8b.B_cap10.loose_failopen.d.uk-UA\endcsname{0.8}
\expandafter\def\csname cvlo@qg8b.B_cap10.loose_failopen.d.uk-UA\endcsname{$-$0.25}
\expandafter\def\csname cvhi@qg8b.B_cap10.loose_failopen.d.uk-UA\endcsname{2.2}
\expandafter\def\csname cv@qg8b.B_cap10.loose_failopen.d.vi\endcsname{$-$0.18}
\expandafter\def\csname cvlo@qg8b.B_cap10.loose_failopen.d.vi\endcsname{$-$0.36}
\expandafter\def\csname cvhi@qg8b.B_cap10.loose_failopen.d.vi\endcsname{$-$0.04}
\expandafter\def\csname cv@qg8b.B_cap10.loose_failopen.d.zh\endcsname{$-$0.18}
\expandafter\def\csname cvlo@qg8b.B_cap10.loose_failopen.d.zh\endcsname{$-$0.36}
\expandafter\def\csname cvhi@qg8b.B_cap10.loose_failopen.d.zh\endcsname{$-$0.04}
\expandafter\def\csname cv@qg8b.B_cap10.loose_failopen.da\endcsname{0.0}
\expandafter\def\csname cvn@qg8b.B_cap10.loose_failopen.da\endcsname{0}
\expandafter\def\csname cvd@qg8b.B_cap10.loose_failopen.da\endcsname{71}
\expandafter\def\csname cvlo@qg8b.B_cap10.loose_failopen.da\endcsname{0.0}
\expandafter\def\csname cvhi@qg8b.B_cap10.loose_failopen.da\endcsname{0.0}
\expandafter\def\csname cv@qg8b.B_cap10.loose_failopen.de\endcsname{0.14}
\expandafter\def\csname cvn@qg8b.B_cap10.loose_failopen.de\endcsname{1}
\expandafter\def\csname cvd@qg8b.B_cap10.loose_failopen.de\endcsname{704}
\expandafter\def\csname cvlo@qg8b.B_cap10.loose_failopen.de\endcsname{0.0}
\expandafter\def\csname cvhi@qg8b.B_cap10.loose_failopen.de\endcsname{0.45}
\expandafter\def\csname cv@qg8b.B_cap10.loose_failopen.en\endcsname{0.18}
\expandafter\def\csname cvn@qg8b.B_cap10.loose_failopen.en\endcsname{4}
\expandafter\def\csname cvd@qg8b.B_cap10.loose_failopen.en\endcsname{2{,}281}
\expandafter\def\csname cvlo@qg8b.B_cap10.loose_failopen.en\endcsname{0.04}
\expandafter\def\csname cvhi@qg8b.B_cap10.loose_failopen.en\endcsname{0.36}
\expandafter\def\csname cv@qg8b.B_cap10.loose_failopen.eo\endcsname{0.0}
\expandafter\def\csname cvn@qg8b.B_cap10.loose_failopen.eo\endcsname{0}
\expandafter\def\csname cvd@qg8b.B_cap10.loose_failopen.eo\endcsname{79}
\expandafter\def\csname cvlo@qg8b.B_cap10.loose_failopen.eo\endcsname{0.0}
\expandafter\def\csname cvhi@qg8b.B_cap10.loose_failopen.eo\endcsname{0.0}
\expandafter\def\csname cv@qg8b.B_cap10.loose_failopen.es\endcsname{0.08}
\expandafter\def\csname cvn@qg8b.B_cap10.loose_failopen.es\endcsname{1}
\expandafter\def\csname cvd@qg8b.B_cap10.loose_failopen.es\endcsname{1{,}268}
\expandafter\def\csname cvlo@qg8b.B_cap10.loose_failopen.es\endcsname{0.0}
\expandafter\def\csname cvhi@qg8b.B_cap10.loose_failopen.es\endcsname{0.25}
\expandafter\def\csname cv@qg8b.B_cap10.loose_failopen.eu\endcsname{0.61}
\expandafter\def\csname cvn@qg8b.B_cap10.loose_failopen.eu\endcsname{1}
\expandafter\def\csname cvd@qg8b.B_cap10.loose_failopen.eu\endcsname{164}
\expandafter\def\csname cvlo@qg8b.B_cap10.loose_failopen.eu\endcsname{0.0}
\expandafter\def\csname cvhi@qg8b.B_cap10.loose_failopen.eu\endcsname{2.2}
\expandafter\def\csname cv@qg8b.B_cap10.loose_failopen.fi\endcsname{0.0}
\expandafter\def\csname cvn@qg8b.B_cap10.loose_failopen.fi\endcsname{0}
\expandafter\def\csname cvd@qg8b.B_cap10.loose_failopen.fi\endcsname{127}
\expandafter\def\csname cvlo@qg8b.B_cap10.loose_failopen.fi\endcsname{0.0}
\expandafter\def\csname cvhi@qg8b.B_cap10.loose_failopen.fi\endcsname{0.0}
\expandafter\def\csname cv@qg8b.B_cap10.loose_failopen.fr\endcsname{0.24}
\expandafter\def\csname cvn@qg8b.B_cap10.loose_failopen.fr\endcsname{1}
\expandafter\def\csname cvd@qg8b.B_cap10.loose_failopen.fr\endcsname{423}
\expandafter\def\csname cvlo@qg8b.B_cap10.loose_failopen.fr\endcsname{0.0}
\expandafter\def\csname cvhi@qg8b.B_cap10.loose_failopen.fr\endcsname{0.8}
\expandafter\def\csname cv@qg8b.B_cap10.loose_failopen.gl\endcsname{0.0}
\expandafter\def\csname cvn@qg8b.B_cap10.loose_failopen.gl\endcsname{0}
\expandafter\def\csname cvd@qg8b.B_cap10.loose_failopen.gl\endcsname{79}
\expandafter\def\csname cvlo@qg8b.B_cap10.loose_failopen.gl\endcsname{0.0}
\expandafter\def\csname cvhi@qg8b.B_cap10.loose_failopen.gl\endcsname{0.0}
\expandafter\def\csname cv@qg8b.B_cap10.loose_failopen.hu\endcsname{0.0}
\expandafter\def\csname cvn@qg8b.B_cap10.loose_failopen.hu\endcsname{0}
\expandafter\def\csname cvd@qg8b.B_cap10.loose_failopen.hu\endcsname{108}
\expandafter\def\csname cvlo@qg8b.B_cap10.loose_failopen.hu\endcsname{0.0}
\expandafter\def\csname cvhi@qg8b.B_cap10.loose_failopen.hu\endcsname{0.0}
\expandafter\def\csname cv@qg8b.B_cap10.loose_failopen.it\endcsname{0.0}
\expandafter\def\csname cvn@qg8b.B_cap10.loose_failopen.it\endcsname{0}
\expandafter\def\csname cvd@qg8b.B_cap10.loose_failopen.it\endcsname{326}
\expandafter\def\csname cvlo@qg8b.B_cap10.loose_failopen.it\endcsname{0.0}
\expandafter\def\csname cvhi@qg8b.B_cap10.loose_failopen.it\endcsname{0.0}
\expandafter\def\csname cv@qg8b.B_cap10.loose_failopen.ja\endcsname{0.0}
\expandafter\def\csname cvn@qg8b.B_cap10.loose_failopen.ja\endcsname{0}
\expandafter\def\csname cvd@qg8b.B_cap10.loose_failopen.ja\endcsname{196}
\expandafter\def\csname cvlo@qg8b.B_cap10.loose_failopen.ja\endcsname{0.0}
\expandafter\def\csname cvhi@qg8b.B_cap10.loose_failopen.ja\endcsname{0.0}
\expandafter\def\csname cv@qg8b.B_cap10.loose_failopen.macro\endcsname{0.12}
\expandafter\def\csname cv@qg8b.B_cap10.loose_failopen.n_equiv\endcsname{22}
\expandafter\def\csname cv@qg8b.B_cap10.loose_failopen.n_sig_higher\endcsname{0}
\expandafter\def\csname cv@qg8b.B_cap10.loose_failopen.n_sig_lower\endcsname{0}
\expandafter\def\csname cv@qg8b.B_cap10.loose_failopen.nl\endcsname{0.56}
\expandafter\def\csname cvn@qg8b.B_cap10.loose_failopen.nl\endcsname{1}
\expandafter\def\csname cvd@qg8b.B_cap10.loose_failopen.nl\endcsname{177}
\expandafter\def\csname cvlo@qg8b.B_cap10.loose_failopen.nl\endcsname{0.0}
\expandafter\def\csname cvhi@qg8b.B_cap10.loose_failopen.nl\endcsname{1.8}
\expandafter\def\csname cv@qg8b.B_cap10.loose_failopen.pl\endcsname{0.0}
\expandafter\def\csname cvn@qg8b.B_cap10.loose_failopen.pl\endcsname{0}
\expandafter\def\csname cvd@qg8b.B_cap10.loose_failopen.pl\endcsname{209}
\expandafter\def\csname cvlo@qg8b.B_cap10.loose_failopen.pl\endcsname{0.0}
\expandafter\def\csname cvhi@qg8b.B_cap10.loose_failopen.pl\endcsname{0.0}
\expandafter\def\csname cv@qg8b.B_cap10.loose_failopen.pooled\endcsname{$-$0.06}
\expandafter\def\csname cvlo@qg8b.B_cap10.loose_failopen.pooled\endcsname{$-$0.26}
\expandafter\def\csname cvhi@qg8b.B_cap10.loose_failopen.pooled\endcsname{0.13}
\expandafter\def\csname cv@qg8b.B_cap10.loose_failopen.pooled90\endcsname{$-$0.06}
\expandafter\def\csname cvlo@qg8b.B_cap10.loose_failopen.pooled90\endcsname{$-$0.23}
\expandafter\def\csname cvhi@qg8b.B_cap10.loose_failopen.pooled90\endcsname{0.1}
\expandafter\def\csname cv@qg8b.B_cap10.loose_failopen.pt-BR\endcsname{0.0}
\expandafter\def\csname cvn@qg8b.B_cap10.loose_failopen.pt-BR\endcsname{0}
\expandafter\def\csname cvd@qg8b.B_cap10.loose_failopen.pt-BR\endcsname{388}
\expandafter\def\csname cvlo@qg8b.B_cap10.loose_failopen.pt-BR\endcsname{0.0}
\expandafter\def\csname cvhi@qg8b.B_cap10.loose_failopen.pt-BR\endcsname{0.0}
\expandafter\def\csname cv@qg8b.B_cap10.loose_failopen.ru\endcsname{0.0}
\expandafter\def\csname cvn@qg8b.B_cap10.loose_failopen.ru\endcsname{0}
\expandafter\def\csname cvd@qg8b.B_cap10.loose_failopen.ru\endcsname{701}
\expandafter\def\csname cvlo@qg8b.B_cap10.loose_failopen.ru\endcsname{0.0}
\expandafter\def\csname cvhi@qg8b.B_cap10.loose_failopen.ru\endcsname{0.0}
\expandafter\def\csname cv@qg8b.B_cap10.loose_failopen.sv\endcsname{0.0}
\expandafter\def\csname cvn@qg8b.B_cap10.loose_failopen.sv\endcsname{0}
\expandafter\def\csname cvd@qg8b.B_cap10.loose_failopen.sv\endcsname{76}
\expandafter\def\csname cvlo@qg8b.B_cap10.loose_failopen.sv\endcsname{0.0}
\expandafter\def\csname cvhi@qg8b.B_cap10.loose_failopen.sv\endcsname{0.0}
\expandafter\def\csname cv@qg8b.B_cap10.loose_failopen.th\endcsname{0.0}
\expandafter\def\csname cvn@qg8b.B_cap10.loose_failopen.th\endcsname{0}
\expandafter\def\csname cvd@qg8b.B_cap10.loose_failopen.th\endcsname{193}
\expandafter\def\csname cvlo@qg8b.B_cap10.loose_failopen.th\endcsname{0.0}
\expandafter\def\csname cvhi@qg8b.B_cap10.loose_failopen.th\endcsname{0.0}
\expandafter\def\csname cv@qg8b.B_cap10.loose_failopen.total\endcsname{0.12}
\expandafter\def\csname cvn@qg8b.B_cap10.loose_failopen.total\endcsname{11}
\expandafter\def\csname cvd@qg8b.B_cap10.loose_failopen.total\endcsname{9{,}174}
\expandafter\def\csname cv@qg8b.B_cap10.loose_failopen.uk-UA\endcsname{0.97}
\expandafter\def\csname cvn@qg8b.B_cap10.loose_failopen.uk-UA\endcsname{2}
\expandafter\def\csname cvd@qg8b.B_cap10.loose_failopen.uk-UA\endcsname{206}
\expandafter\def\csname cvlo@qg8b.B_cap10.loose_failopen.uk-UA\endcsname{0.0}
\expandafter\def\csname cvhi@qg8b.B_cap10.loose_failopen.uk-UA\endcsname{2.4}
\expandafter\def\csname cv@qg8b.B_cap10.loose_failopen.vi\endcsname{0.0}
\expandafter\def\csname cvn@qg8b.B_cap10.loose_failopen.vi\endcsname{0}
\expandafter\def\csname cvd@qg8b.B_cap10.loose_failopen.vi\endcsname{68}
\expandafter\def\csname cvlo@qg8b.B_cap10.loose_failopen.vi\endcsname{0.0}
\expandafter\def\csname cvhi@qg8b.B_cap10.loose_failopen.vi\endcsname{0.0}
\expandafter\def\csname cv@qg8b.B_cap10.loose_failopen.zh\endcsname{0.0}
\expandafter\def\csname cvn@qg8b.B_cap10.loose_failopen.zh\endcsname{0}
\expandafter\def\csname cvd@qg8b.B_cap10.loose_failopen.zh\endcsname{626}
\expandafter\def\csname cvlo@qg8b.B_cap10.loose_failopen.zh\endcsname{0.0}
\expandafter\def\csname cvhi@qg8b.B_cap10.loose_failopen.zh\endcsname{0.0}
\expandafter\def\csname cv@qg8b.B_cap10.strict.ca\endcsname{0.80}
\expandafter\def\csname cvn@qg8b.B_cap10.strict.ca\endcsname{5}
\expandafter\def\csname cvd@qg8b.B_cap10.strict.ca\endcsname{623}
\expandafter\def\csname cvlo@qg8b.B_cap10.strict.ca\endcsname{0.16}
\expandafter\def\csname cvhi@qg8b.B_cap10.strict.ca\endcsname{1.6}
\expandafter\def\csname cv@qg8b.B_cap10.strict.cs\endcsname{0.0}
\expandafter\def\csname cvn@qg8b.B_cap10.strict.cs\endcsname{0}
\expandafter\def\csname cvd@qg8b.B_cap10.strict.cs\endcsname{81}
\expandafter\def\csname cvlo@qg8b.B_cap10.strict.cs\endcsname{0.0}
\expandafter\def\csname cvhi@qg8b.B_cap10.strict.cs\endcsname{0.0}
\expandafter\def\csname cv@qg8b.B_cap10.strict.d.ca\endcsname{$-$1.5}
\expandafter\def\csname cvlo@qg8b.B_cap10.strict.d.ca\endcsname{$-$2.4}
\expandafter\def\csname cvhi@qg8b.B_cap10.strict.d.ca\endcsname{$-$0.52}
\expandafter\def\csname cv@qg8b.B_cap10.strict.d.cs\endcsname{$-$2.3}
\expandafter\def\csname cvlo@qg8b.B_cap10.strict.d.cs\endcsname{$-$2.9}
\expandafter\def\csname cvhi@qg8b.B_cap10.strict.d.cs\endcsname{$-$1.7}
\expandafter\def\csname cv@qg8b.B_cap10.strict.d.da\endcsname{3.4}
\expandafter\def\csname cvlo@qg8b.B_cap10.strict.d.da\endcsname{$-$0.62}
\expandafter\def\csname cvhi@qg8b.B_cap10.strict.d.da\endcsname{7.7}
\expandafter\def\csname cv@qg8b.B_cap10.strict.d.de\endcsname{$-$0.72}
\expandafter\def\csname cvlo@qg8b.B_cap10.strict.d.de\endcsname{$-$1.8}
\expandafter\def\csname cvhi@qg8b.B_cap10.strict.d.de\endcsname{0.45}
\expandafter\def\csname cv@qg8b.B_cap10.strict.d.eo\endcsname{0.25}
\expandafter\def\csname cvlo@qg8b.B_cap10.strict.d.eo\endcsname{$-$2.5}
\expandafter\def\csname cvhi@qg8b.B_cap10.strict.d.eo\endcsname{4.9}
\expandafter\def\csname cv@qg8b.B_cap10.strict.d.es\endcsname{$-$0.54}
\expandafter\def\csname cvlo@qg8b.B_cap10.strict.d.es\endcsname{$-$1.4}
\expandafter\def\csname cvhi@qg8b.B_cap10.strict.d.es\endcsname{0.43}
\expandafter\def\csname cv@qg8b.B_cap10.strict.d.eu\endcsname{2.0}
\expandafter\def\csname cvlo@qg8b.B_cap10.strict.d.eu\endcsname{$-$0.53}
\expandafter\def\csname cvhi@qg8b.B_cap10.strict.d.eu\endcsname{4.6}
\expandafter\def\csname cv@qg8b.B_cap10.strict.d.fi\endcsname{2.4}
\expandafter\def\csname cvlo@qg8b.B_cap10.strict.d.fi\endcsname{$-$1.1}
\expandafter\def\csname cvhi@qg8b.B_cap10.strict.d.fi\endcsname{6.9}
\expandafter\def\csname cv@qg8b.B_cap10.strict.d.fr\endcsname{$-$0.15}
\expandafter\def\csname cvlo@qg8b.B_cap10.strict.d.fr\endcsname{$-$1.6}
\expandafter\def\csname cvhi@qg8b.B_cap10.strict.d.fr\endcsname{1.6}
\expandafter\def\csname cv@qg8b.B_cap10.strict.d.gl\endcsname{1.5}
\expandafter\def\csname cvlo@qg8b.B_cap10.strict.d.gl\endcsname{$-$2.7}
\expandafter\def\csname cvhi@qg8b.B_cap10.strict.d.gl\endcsname{9.4}
\expandafter\def\csname cv@qg8b.B_cap10.strict.d.hu\endcsname{1.4}
\expandafter\def\csname cvlo@qg8b.B_cap10.strict.d.hu\endcsname{$-$1.5}
\expandafter\def\csname cvhi@qg8b.B_cap10.strict.d.hu\endcsname{5.3}
\expandafter\def\csname cv@qg8b.B_cap10.strict.d.it\endcsname{$-$0.75}
\expandafter\def\csname cvlo@qg8b.B_cap10.strict.d.it\endcsname{$-$2.2}
\expandafter\def\csname cvhi@qg8b.B_cap10.strict.d.it\endcsname{0.93}
\expandafter\def\csname cv@qg8b.B_cap10.strict.d.ja\endcsname{$-$0.24}
\expandafter\def\csname cvlo@qg8b.B_cap10.strict.d.ja\endcsname{$-$2.0}
\expandafter\def\csname cvhi@qg8b.B_cap10.strict.d.ja\endcsname{1.9}
\expandafter\def\csname cv@qg8b.B_cap10.strict.d.nl\endcsname{0.55}
\expandafter\def\csname cvlo@qg8b.B_cap10.strict.d.nl\endcsname{$-$2.5}
\expandafter\def\csname cvhi@qg8b.B_cap10.strict.d.nl\endcsname{5.7}
\expandafter\def\csname cv@qg8b.B_cap10.strict.d.pl\endcsname{0.59}
\expandafter\def\csname cvlo@qg8b.B_cap10.strict.d.pl\endcsname{$-$1.6}
\expandafter\def\csname cvhi@qg8b.B_cap10.strict.d.pl\endcsname{3.2}
\expandafter\def\csname cv@qg8b.B_cap10.strict.d.pt-BR\endcsname{$-$0.22}
\expandafter\def\csname cvlo@qg8b.B_cap10.strict.d.pt-BR\endcsname{$-$1.7}
\expandafter\def\csname cvhi@qg8b.B_cap10.strict.d.pt-BR\endcsname{1.5}
\expandafter\def\csname cv@qg8b.B_cap10.strict.d.ru\endcsname{1.3}
\expandafter\def\csname cvlo@qg8b.B_cap10.strict.d.ru\endcsname{$-$0.28}
\expandafter\def\csname cvhi@qg8b.B_cap10.strict.d.ru\endcsname{2.9}
\expandafter\def\csname cv@qg8b.B_cap10.strict.d.sv\endcsname{1.7}
\expandafter\def\csname cvlo@qg8b.B_cap10.strict.d.sv\endcsname{$-$2.5}
\expandafter\def\csname cvhi@qg8b.B_cap10.strict.d.sv\endcsname{6.9}
\expandafter\def\csname cv@qg8b.B_cap10.strict.d.th\endcsname{$-$1.2}
\expandafter\def\csname cvlo@qg8b.B_cap10.strict.d.th\endcsname{$-$2.6}
\expandafter\def\csname cvhi@qg8b.B_cap10.strict.d.th\endcsname{0.45}
\expandafter\def\csname cv@qg8b.B_cap10.strict.d.uk-UA\endcsname{0.15}
\expandafter\def\csname cvlo@qg8b.B_cap10.strict.d.uk-UA\endcsname{$-$2.0}
\expandafter\def\csname cvhi@qg8b.B_cap10.strict.d.uk-UA\endcsname{2.6}
\expandafter\def\csname cv@qg8b.B_cap10.strict.d.vi\endcsname{2.1}
\expandafter\def\csname cvlo@qg8b.B_cap10.strict.d.vi\endcsname{$-$2.5}
\expandafter\def\csname cvhi@qg8b.B_cap10.strict.d.vi\endcsname{8.6}
\expandafter\def\csname cv@qg8b.B_cap10.strict.d.zh\endcsname{$-$0.84}
\expandafter\def\csname cvlo@qg8b.B_cap10.strict.d.zh\endcsname{$-$1.9}
\expandafter\def\csname cvhi@qg8b.B_cap10.strict.d.zh\endcsname{0.27}
\expandafter\def\csname cv@qg8b.B_cap10.strict.da\endcsname{5.6}
\expandafter\def\csname cvn@qg8b.B_cap10.strict.da\endcsname{4}
\expandafter\def\csname cvd@qg8b.B_cap10.strict.da\endcsname{71}
\expandafter\def\csname cvlo@qg8b.B_cap10.strict.da\endcsname{1.7}
\expandafter\def\csname cvhi@qg8b.B_cap10.strict.da\endcsname{10.0}
\expandafter\def\csname cv@qg8b.B_cap10.strict.de\endcsname{1.6}
\expandafter\def\csname cvn@qg8b.B_cap10.strict.de\endcsname{11}
\expandafter\def\csname cvd@qg8b.B_cap10.strict.de\endcsname{704}
\expandafter\def\csname cvlo@qg8b.B_cap10.strict.de\endcsname{0.69}
\expandafter\def\csname cvhi@qg8b.B_cap10.strict.de\endcsname{2.6}
\expandafter\def\csname cv@qg8b.B_cap10.strict.en\endcsname{2.3}
\expandafter\def\csname cvn@qg8b.B_cap10.strict.en\endcsname{52}
\expandafter\def\csname cvd@qg8b.B_cap10.strict.en\endcsname{2{,}281}
\expandafter\def\csname cvlo@qg8b.B_cap10.strict.en\endcsname{1.7}
\expandafter\def\csname cvhi@qg8b.B_cap10.strict.en\endcsname{2.9}
\expandafter\def\csname cv@qg8b.B_cap10.strict.eo\endcsname{2.5}
\expandafter\def\csname cvn@qg8b.B_cap10.strict.eo\endcsname{2}
\expandafter\def\csname cvd@qg8b.B_cap10.strict.eo\endcsname{79}
\expandafter\def\csname cvlo@qg8b.B_cap10.strict.eo\endcsname{0.0}
\expandafter\def\csname cvhi@qg8b.B_cap10.strict.eo\endcsname{7.2}
\expandafter\def\csname cv@qg8b.B_cap10.strict.es\endcsname{1.7}
\expandafter\def\csname cvn@qg8b.B_cap10.strict.es\endcsname{22}
\expandafter\def\csname cvd@qg8b.B_cap10.strict.es\endcsname{1{,}268}
\expandafter\def\csname cvlo@qg8b.B_cap10.strict.es\endcsname{1.1}
\expandafter\def\csname cvhi@qg8b.B_cap10.strict.es\endcsname{2.5}
\expandafter\def\csname cv@qg8b.B_cap10.strict.eu\endcsname{4.3}
\expandafter\def\csname cvn@qg8b.B_cap10.strict.eu\endcsname{7}
\expandafter\def\csname cvd@qg8b.B_cap10.strict.eu\endcsname{164}
\expandafter\def\csname cvlo@qg8b.B_cap10.strict.eu\endcsname{1.8}
\expandafter\def\csname cvhi@qg8b.B_cap10.strict.eu\endcsname{6.9}
\expandafter\def\csname cv@qg8b.B_cap10.strict.fi\endcsname{4.7}
\expandafter\def\csname cvn@qg8b.B_cap10.strict.fi\endcsname{6}
\expandafter\def\csname cvd@qg8b.B_cap10.strict.fi\endcsname{127}
\expandafter\def\csname cvlo@qg8b.B_cap10.strict.fi\endcsname{1.2}
\expandafter\def\csname cvhi@qg8b.B_cap10.strict.fi\endcsname{9.2}
\expandafter\def\csname cv@qg8b.B_cap10.strict.fr\endcsname{2.1}
\expandafter\def\csname cvn@qg8b.B_cap10.strict.fr\endcsname{9}
\expandafter\def\csname cvd@qg8b.B_cap10.strict.fr\endcsname{423}
\expandafter\def\csname cvlo@qg8b.B_cap10.strict.fr\endcsname{0.74}
\expandafter\def\csname cvhi@qg8b.B_cap10.strict.fr\endcsname{3.8}
\expandafter\def\csname cv@qg8b.B_cap10.strict.gl\endcsname{3.8}
\expandafter\def\csname cvn@qg8b.B_cap10.strict.gl\endcsname{3}
\expandafter\def\csname cvd@qg8b.B_cap10.strict.gl\endcsname{79}
\expandafter\def\csname cvlo@qg8b.B_cap10.strict.gl\endcsname{0.0}
\expandafter\def\csname cvhi@qg8b.B_cap10.strict.gl\endcsname{11.7}
\expandafter\def\csname cv@qg8b.B_cap10.strict.hu\endcsname{3.7}
\expandafter\def\csname cvn@qg8b.B_cap10.strict.hu\endcsname{4}
\expandafter\def\csname cvd@qg8b.B_cap10.strict.hu\endcsname{108}
\expandafter\def\csname cvlo@qg8b.B_cap10.strict.hu\endcsname{0.9}
\expandafter\def\csname cvhi@qg8b.B_cap10.strict.hu\endcsname{7.5}
\expandafter\def\csname cv@qg8b.B_cap10.strict.it\endcsname{1.5}
\expandafter\def\csname cvn@qg8b.B_cap10.strict.it\endcsname{5}
\expandafter\def\csname cvd@qg8b.B_cap10.strict.it\endcsname{326}
\expandafter\def\csname cvlo@qg8b.B_cap10.strict.it\endcsname{0.3}
\expandafter\def\csname cvhi@qg8b.B_cap10.strict.it\endcsname{3.0}
\expandafter\def\csname cv@qg8b.B_cap10.strict.ja\endcsname{2.0}
\expandafter\def\csname cvn@qg8b.B_cap10.strict.ja\endcsname{4}
\expandafter\def\csname cvd@qg8b.B_cap10.strict.ja\endcsname{196}
\expandafter\def\csname cvlo@qg8b.B_cap10.strict.ja\endcsname{0.48}
\expandafter\def\csname cvhi@qg8b.B_cap10.strict.ja\endcsname{4.1}
\expandafter\def\csname cv@qg8b.B_cap10.strict.macro\endcsname{2.7}
\expandafter\def\csname cv@qg8b.B_cap10.strict.n_equiv\endcsname{7}
\expandafter\def\csname cv@qg8b.B_cap10.strict.n_sig_higher\endcsname{0}
\expandafter\def\csname cv@qg8b.B_cap10.strict.n_sig_lower\endcsname{1}
\expandafter\def\csname cv@qg8b.B_cap10.strict.nl\endcsname{2.8}
\expandafter\def\csname cvn@qg8b.B_cap10.strict.nl\endcsname{5}
\expandafter\def\csname cvd@qg8b.B_cap10.strict.nl\endcsname{177}
\expandafter\def\csname cvlo@qg8b.B_cap10.strict.nl\endcsname{0.0}
\expandafter\def\csname cvhi@qg8b.B_cap10.strict.nl\endcsname{7.9}
\expandafter\def\csname cv@qg8b.B_cap10.strict.pl\endcsname{2.9}
\expandafter\def\csname cvn@qg8b.B_cap10.strict.pl\endcsname{6}
\expandafter\def\csname cvd@qg8b.B_cap10.strict.pl\endcsname{209}
\expandafter\def\csname cvlo@qg8b.B_cap10.strict.pl\endcsname{0.68}
\expandafter\def\csname cvhi@qg8b.B_cap10.strict.pl\endcsname{5.4}
\expandafter\def\csname cv@qg8b.B_cap10.strict.pooled\endcsname{0.4}
\expandafter\def\csname cvlo@qg8b.B_cap10.strict.pooled\endcsname{$-$0.48}
\expandafter\def\csname cvhi@qg8b.B_cap10.strict.pooled\endcsname{1.3}
\expandafter\def\csname cv@qg8b.B_cap10.strict.pooled90\endcsname{0.4}
\expandafter\def\csname cvlo@qg8b.B_cap10.strict.pooled90\endcsname{$-$0.34}
\expandafter\def\csname cvhi@qg8b.B_cap10.strict.pooled90\endcsname{1.1}
\expandafter\def\csname cv@qg8b.B_cap10.strict.pt-BR\endcsname{2.1}
\expandafter\def\csname cvn@qg8b.B_cap10.strict.pt-BR\endcsname{8}
\expandafter\def\csname cvd@qg8b.B_cap10.strict.pt-BR\endcsname{388}
\expandafter\def\csname cvlo@qg8b.B_cap10.strict.pt-BR\endcsname{0.73}
\expandafter\def\csname cvhi@qg8b.B_cap10.strict.pt-BR\endcsname{3.6}
\expandafter\def\csname cv@qg8b.B_cap10.strict.ru\endcsname{3.6}
\expandafter\def\csname cvn@qg8b.B_cap10.strict.ru\endcsname{25}
\expandafter\def\csname cvd@qg8b.B_cap10.strict.ru\endcsname{701}
\expandafter\def\csname cvlo@qg8b.B_cap10.strict.ru\endcsname{2.1}
\expandafter\def\csname cvhi@qg8b.B_cap10.strict.ru\endcsname{5.1}
\expandafter\def\csname cv@qg8b.B_cap10.strict.sv\endcsname{3.9}
\expandafter\def\csname cvn@qg8b.B_cap10.strict.sv\endcsname{3}
\expandafter\def\csname cvd@qg8b.B_cap10.strict.sv\endcsname{76}
\expandafter\def\csname cvlo@qg8b.B_cap10.strict.sv\endcsname{0.0}
\expandafter\def\csname cvhi@qg8b.B_cap10.strict.sv\endcsname{9.2}
\expandafter\def\csname cv@qg8b.B_cap10.strict.th\endcsname{1.0}
\expandafter\def\csname cvn@qg8b.B_cap10.strict.th\endcsname{2}
\expandafter\def\csname cvd@qg8b.B_cap10.strict.th\endcsname{193}
\expandafter\def\csname cvlo@qg8b.B_cap10.strict.th\endcsname{0.0}
\expandafter\def\csname cvhi@qg8b.B_cap10.strict.th\endcsname{2.6}
\expandafter\def\csname cv@qg8b.B_cap10.strict.total\endcsname{2.2}
\expandafter\def\csname cvn@qg8b.B_cap10.strict.total\endcsname{200}
\expandafter\def\csname cvd@qg8b.B_cap10.strict.total\endcsname{9{,}174}
\expandafter\def\csname cv@qg8b.B_cap10.strict.uk-UA\endcsname{2.4}
\expandafter\def\csname cvn@qg8b.B_cap10.strict.uk-UA\endcsname{5}
\expandafter\def\csname cvd@qg8b.B_cap10.strict.uk-UA\endcsname{206}
\expandafter\def\csname cvlo@qg8b.B_cap10.strict.uk-UA\endcsname{0.48}
\expandafter\def\csname cvhi@qg8b.B_cap10.strict.uk-UA\endcsname{4.8}
\expandafter\def\csname cv@qg8b.B_cap10.strict.vi\endcsname{4.4}
\expandafter\def\csname cvn@qg8b.B_cap10.strict.vi\endcsname{3}
\expandafter\def\csname cvd@qg8b.B_cap10.strict.vi\endcsname{68}
\expandafter\def\csname cvlo@qg8b.B_cap10.strict.vi\endcsname{0.0}
\expandafter\def\csname cvhi@qg8b.B_cap10.strict.vi\endcsname{10.9}
\expandafter\def\csname cv@qg8b.B_cap10.strict.zh\endcsname{1.4}
\expandafter\def\csname cvn@qg8b.B_cap10.strict.zh\endcsname{9}
\expandafter\def\csname cvd@qg8b.B_cap10.strict.zh\endcsname{626}
\expandafter\def\csname cvlo@qg8b.B_cap10.strict.zh\endcsname{0.61}
\expandafter\def\csname cvhi@qg8b.B_cap10.strict.zh\endcsname{2.4}
\expandafter\def\csname cv@qg8b.B_cap10.strict_failopen.ca\endcsname{0.80}
\expandafter\def\csname cvn@qg8b.B_cap10.strict_failopen.ca\endcsname{5}
\expandafter\def\csname cvd@qg8b.B_cap10.strict_failopen.ca\endcsname{623}
\expandafter\def\csname cvlo@qg8b.B_cap10.strict_failopen.ca\endcsname{0.16}
\expandafter\def\csname cvhi@qg8b.B_cap10.strict_failopen.ca\endcsname{1.6}
\expandafter\def\csname cv@qg8b.B_cap10.strict_failopen.cs\endcsname{0.0}
\expandafter\def\csname cvn@qg8b.B_cap10.strict_failopen.cs\endcsname{0}
\expandafter\def\csname cvd@qg8b.B_cap10.strict_failopen.cs\endcsname{81}
\expandafter\def\csname cvlo@qg8b.B_cap10.strict_failopen.cs\endcsname{0.0}
\expandafter\def\csname cvhi@qg8b.B_cap10.strict_failopen.cs\endcsname{0.0}
\expandafter\def\csname cv@qg8b.B_cap10.strict_failopen.d.ca\endcsname{$-$1.5}
\expandafter\def\csname cvlo@qg8b.B_cap10.strict_failopen.d.ca\endcsname{$-$2.4}
\expandafter\def\csname cvhi@qg8b.B_cap10.strict_failopen.d.ca\endcsname{$-$0.52}
\expandafter\def\csname cv@qg8b.B_cap10.strict_failopen.d.cs\endcsname{$-$2.3}
\expandafter\def\csname cvlo@qg8b.B_cap10.strict_failopen.d.cs\endcsname{$-$2.9}
\expandafter\def\csname cvhi@qg8b.B_cap10.strict_failopen.d.cs\endcsname{$-$1.7}
\expandafter\def\csname cv@qg8b.B_cap10.strict_failopen.d.da\endcsname{3.4}
\expandafter\def\csname cvlo@qg8b.B_cap10.strict_failopen.d.da\endcsname{$-$0.62}
\expandafter\def\csname cvhi@qg8b.B_cap10.strict_failopen.d.da\endcsname{7.7}
\expandafter\def\csname cv@qg8b.B_cap10.strict_failopen.d.de\endcsname{$-$0.72}
\expandafter\def\csname cvlo@qg8b.B_cap10.strict_failopen.d.de\endcsname{$-$1.8}
\expandafter\def\csname cvhi@qg8b.B_cap10.strict_failopen.d.de\endcsname{0.45}
\expandafter\def\csname cv@qg8b.B_cap10.strict_failopen.d.eo\endcsname{0.25}
\expandafter\def\csname cvlo@qg8b.B_cap10.strict_failopen.d.eo\endcsname{$-$2.5}
\expandafter\def\csname cvhi@qg8b.B_cap10.strict_failopen.d.eo\endcsname{4.9}
\expandafter\def\csname cv@qg8b.B_cap10.strict_failopen.d.es\endcsname{$-$0.54}
\expandafter\def\csname cvlo@qg8b.B_cap10.strict_failopen.d.es\endcsname{$-$1.4}
\expandafter\def\csname cvhi@qg8b.B_cap10.strict_failopen.d.es\endcsname{0.43}
\expandafter\def\csname cv@qg8b.B_cap10.strict_failopen.d.eu\endcsname{2.0}
\expandafter\def\csname cvlo@qg8b.B_cap10.strict_failopen.d.eu\endcsname{$-$0.53}
\expandafter\def\csname cvhi@qg8b.B_cap10.strict_failopen.d.eu\endcsname{4.6}
\expandafter\def\csname cv@qg8b.B_cap10.strict_failopen.d.fi\endcsname{2.4}
\expandafter\def\csname cvlo@qg8b.B_cap10.strict_failopen.d.fi\endcsname{$-$1.1}
\expandafter\def\csname cvhi@qg8b.B_cap10.strict_failopen.d.fi\endcsname{6.9}
\expandafter\def\csname cv@qg8b.B_cap10.strict_failopen.d.fr\endcsname{$-$0.15}
\expandafter\def\csname cvlo@qg8b.B_cap10.strict_failopen.d.fr\endcsname{$-$1.6}
\expandafter\def\csname cvhi@qg8b.B_cap10.strict_failopen.d.fr\endcsname{1.6}
\expandafter\def\csname cv@qg8b.B_cap10.strict_failopen.d.gl\endcsname{1.5}
\expandafter\def\csname cvlo@qg8b.B_cap10.strict_failopen.d.gl\endcsname{$-$2.7}
\expandafter\def\csname cvhi@qg8b.B_cap10.strict_failopen.d.gl\endcsname{9.4}
\expandafter\def\csname cv@qg8b.B_cap10.strict_failopen.d.hu\endcsname{1.4}
\expandafter\def\csname cvlo@qg8b.B_cap10.strict_failopen.d.hu\endcsname{$-$1.5}
\expandafter\def\csname cvhi@qg8b.B_cap10.strict_failopen.d.hu\endcsname{5.3}
\expandafter\def\csname cv@qg8b.B_cap10.strict_failopen.d.it\endcsname{$-$0.75}
\expandafter\def\csname cvlo@qg8b.B_cap10.strict_failopen.d.it\endcsname{$-$2.2}
\expandafter\def\csname cvhi@qg8b.B_cap10.strict_failopen.d.it\endcsname{0.93}
\expandafter\def\csname cv@qg8b.B_cap10.strict_failopen.d.ja\endcsname{$-$0.24}
\expandafter\def\csname cvlo@qg8b.B_cap10.strict_failopen.d.ja\endcsname{$-$2.0}
\expandafter\def\csname cvhi@qg8b.B_cap10.strict_failopen.d.ja\endcsname{1.9}
\expandafter\def\csname cv@qg8b.B_cap10.strict_failopen.d.nl\endcsname{0.55}
\expandafter\def\csname cvlo@qg8b.B_cap10.strict_failopen.d.nl\endcsname{$-$2.5}
\expandafter\def\csname cvhi@qg8b.B_cap10.strict_failopen.d.nl\endcsname{5.7}
\expandafter\def\csname cv@qg8b.B_cap10.strict_failopen.d.pl\endcsname{0.59}
\expandafter\def\csname cvlo@qg8b.B_cap10.strict_failopen.d.pl\endcsname{$-$1.6}
\expandafter\def\csname cvhi@qg8b.B_cap10.strict_failopen.d.pl\endcsname{3.2}
\expandafter\def\csname cv@qg8b.B_cap10.strict_failopen.d.pt-BR\endcsname{$-$0.22}
\expandafter\def\csname cvlo@qg8b.B_cap10.strict_failopen.d.pt-BR\endcsname{$-$1.7}
\expandafter\def\csname cvhi@qg8b.B_cap10.strict_failopen.d.pt-BR\endcsname{1.5}
\expandafter\def\csname cv@qg8b.B_cap10.strict_failopen.d.ru\endcsname{1.3}
\expandafter\def\csname cvlo@qg8b.B_cap10.strict_failopen.d.ru\endcsname{$-$0.28}
\expandafter\def\csname cvhi@qg8b.B_cap10.strict_failopen.d.ru\endcsname{2.9}
\expandafter\def\csname cv@qg8b.B_cap10.strict_failopen.d.sv\endcsname{1.7}
\expandafter\def\csname cvlo@qg8b.B_cap10.strict_failopen.d.sv\endcsname{$-$2.5}
\expandafter\def\csname cvhi@qg8b.B_cap10.strict_failopen.d.sv\endcsname{6.9}
\expandafter\def\csname cv@qg8b.B_cap10.strict_failopen.d.th\endcsname{$-$1.2}
\expandafter\def\csname cvlo@qg8b.B_cap10.strict_failopen.d.th\endcsname{$-$2.6}
\expandafter\def\csname cvhi@qg8b.B_cap10.strict_failopen.d.th\endcsname{0.45}
\expandafter\def\csname cv@qg8b.B_cap10.strict_failopen.d.uk-UA\endcsname{0.15}
\expandafter\def\csname cvlo@qg8b.B_cap10.strict_failopen.d.uk-UA\endcsname{$-$2.0}
\expandafter\def\csname cvhi@qg8b.B_cap10.strict_failopen.d.uk-UA\endcsname{2.6}
\expandafter\def\csname cv@qg8b.B_cap10.strict_failopen.d.vi\endcsname{2.1}
\expandafter\def\csname cvlo@qg8b.B_cap10.strict_failopen.d.vi\endcsname{$-$2.5}
\expandafter\def\csname cvhi@qg8b.B_cap10.strict_failopen.d.vi\endcsname{8.6}
\expandafter\def\csname cv@qg8b.B_cap10.strict_failopen.d.zh\endcsname{$-$0.84}
\expandafter\def\csname cvlo@qg8b.B_cap10.strict_failopen.d.zh\endcsname{$-$1.9}
\expandafter\def\csname cvhi@qg8b.B_cap10.strict_failopen.d.zh\endcsname{0.27}
\expandafter\def\csname cv@qg8b.B_cap10.strict_failopen.da\endcsname{5.6}
\expandafter\def\csname cvn@qg8b.B_cap10.strict_failopen.da\endcsname{4}
\expandafter\def\csname cvd@qg8b.B_cap10.strict_failopen.da\endcsname{71}
\expandafter\def\csname cvlo@qg8b.B_cap10.strict_failopen.da\endcsname{1.7}
\expandafter\def\csname cvhi@qg8b.B_cap10.strict_failopen.da\endcsname{10.0}
\expandafter\def\csname cv@qg8b.B_cap10.strict_failopen.de\endcsname{1.6}
\expandafter\def\csname cvn@qg8b.B_cap10.strict_failopen.de\endcsname{11}
\expandafter\def\csname cvd@qg8b.B_cap10.strict_failopen.de\endcsname{704}
\expandafter\def\csname cvlo@qg8b.B_cap10.strict_failopen.de\endcsname{0.69}
\expandafter\def\csname cvhi@qg8b.B_cap10.strict_failopen.de\endcsname{2.6}
\expandafter\def\csname cv@qg8b.B_cap10.strict_failopen.en\endcsname{2.3}
\expandafter\def\csname cvn@qg8b.B_cap10.strict_failopen.en\endcsname{52}
\expandafter\def\csname cvd@qg8b.B_cap10.strict_failopen.en\endcsname{2{,}281}
\expandafter\def\csname cvlo@qg8b.B_cap10.strict_failopen.en\endcsname{1.7}
\expandafter\def\csname cvhi@qg8b.B_cap10.strict_failopen.en\endcsname{2.9}
\expandafter\def\csname cv@qg8b.B_cap10.strict_failopen.eo\endcsname{2.5}
\expandafter\def\csname cvn@qg8b.B_cap10.strict_failopen.eo\endcsname{2}
\expandafter\def\csname cvd@qg8b.B_cap10.strict_failopen.eo\endcsname{79}
\expandafter\def\csname cvlo@qg8b.B_cap10.strict_failopen.eo\endcsname{0.0}
\expandafter\def\csname cvhi@qg8b.B_cap10.strict_failopen.eo\endcsname{7.2}
\expandafter\def\csname cv@qg8b.B_cap10.strict_failopen.es\endcsname{1.7}
\expandafter\def\csname cvn@qg8b.B_cap10.strict_failopen.es\endcsname{22}
\expandafter\def\csname cvd@qg8b.B_cap10.strict_failopen.es\endcsname{1{,}268}
\expandafter\def\csname cvlo@qg8b.B_cap10.strict_failopen.es\endcsname{1.1}
\expandafter\def\csname cvhi@qg8b.B_cap10.strict_failopen.es\endcsname{2.5}
\expandafter\def\csname cv@qg8b.B_cap10.strict_failopen.eu\endcsname{4.3}
\expandafter\def\csname cvn@qg8b.B_cap10.strict_failopen.eu\endcsname{7}
\expandafter\def\csname cvd@qg8b.B_cap10.strict_failopen.eu\endcsname{164}
\expandafter\def\csname cvlo@qg8b.B_cap10.strict_failopen.eu\endcsname{1.8}
\expandafter\def\csname cvhi@qg8b.B_cap10.strict_failopen.eu\endcsname{6.9}
\expandafter\def\csname cv@qg8b.B_cap10.strict_failopen.fi\endcsname{4.7}
\expandafter\def\csname cvn@qg8b.B_cap10.strict_failopen.fi\endcsname{6}
\expandafter\def\csname cvd@qg8b.B_cap10.strict_failopen.fi\endcsname{127}
\expandafter\def\csname cvlo@qg8b.B_cap10.strict_failopen.fi\endcsname{1.2}
\expandafter\def\csname cvhi@qg8b.B_cap10.strict_failopen.fi\endcsname{9.2}
\expandafter\def\csname cv@qg8b.B_cap10.strict_failopen.fr\endcsname{2.1}
\expandafter\def\csname cvn@qg8b.B_cap10.strict_failopen.fr\endcsname{9}
\expandafter\def\csname cvd@qg8b.B_cap10.strict_failopen.fr\endcsname{423}
\expandafter\def\csname cvlo@qg8b.B_cap10.strict_failopen.fr\endcsname{0.74}
\expandafter\def\csname cvhi@qg8b.B_cap10.strict_failopen.fr\endcsname{3.8}
\expandafter\def\csname cv@qg8b.B_cap10.strict_failopen.gl\endcsname{3.8}
\expandafter\def\csname cvn@qg8b.B_cap10.strict_failopen.gl\endcsname{3}
\expandafter\def\csname cvd@qg8b.B_cap10.strict_failopen.gl\endcsname{79}
\expandafter\def\csname cvlo@qg8b.B_cap10.strict_failopen.gl\endcsname{0.0}
\expandafter\def\csname cvhi@qg8b.B_cap10.strict_failopen.gl\endcsname{11.7}
\expandafter\def\csname cv@qg8b.B_cap10.strict_failopen.hu\endcsname{3.7}
\expandafter\def\csname cvn@qg8b.B_cap10.strict_failopen.hu\endcsname{4}
\expandafter\def\csname cvd@qg8b.B_cap10.strict_failopen.hu\endcsname{108}
\expandafter\def\csname cvlo@qg8b.B_cap10.strict_failopen.hu\endcsname{0.9}
\expandafter\def\csname cvhi@qg8b.B_cap10.strict_failopen.hu\endcsname{7.5}
\expandafter\def\csname cv@qg8b.B_cap10.strict_failopen.it\endcsname{1.5}
\expandafter\def\csname cvn@qg8b.B_cap10.strict_failopen.it\endcsname{5}
\expandafter\def\csname cvd@qg8b.B_cap10.strict_failopen.it\endcsname{326}
\expandafter\def\csname cvlo@qg8b.B_cap10.strict_failopen.it\endcsname{0.3}
\expandafter\def\csname cvhi@qg8b.B_cap10.strict_failopen.it\endcsname{3.0}
\expandafter\def\csname cv@qg8b.B_cap10.strict_failopen.ja\endcsname{2.0}
\expandafter\def\csname cvn@qg8b.B_cap10.strict_failopen.ja\endcsname{4}
\expandafter\def\csname cvd@qg8b.B_cap10.strict_failopen.ja\endcsname{196}
\expandafter\def\csname cvlo@qg8b.B_cap10.strict_failopen.ja\endcsname{0.48}
\expandafter\def\csname cvhi@qg8b.B_cap10.strict_failopen.ja\endcsname{4.1}
\expandafter\def\csname cv@qg8b.B_cap10.strict_failopen.macro\endcsname{2.7}
\expandafter\def\csname cv@qg8b.B_cap10.strict_failopen.n_equiv\endcsname{7}
\expandafter\def\csname cv@qg8b.B_cap10.strict_failopen.n_sig_higher\endcsname{0}
\expandafter\def\csname cv@qg8b.B_cap10.strict_failopen.n_sig_lower\endcsname{1}
\expandafter\def\csname cv@qg8b.B_cap10.strict_failopen.nl\endcsname{2.8}
\expandafter\def\csname cvn@qg8b.B_cap10.strict_failopen.nl\endcsname{5}
\expandafter\def\csname cvd@qg8b.B_cap10.strict_failopen.nl\endcsname{177}
\expandafter\def\csname cvlo@qg8b.B_cap10.strict_failopen.nl\endcsname{0.0}
\expandafter\def\csname cvhi@qg8b.B_cap10.strict_failopen.nl\endcsname{7.9}
\expandafter\def\csname cv@qg8b.B_cap10.strict_failopen.pl\endcsname{2.9}
\expandafter\def\csname cvn@qg8b.B_cap10.strict_failopen.pl\endcsname{6}
\expandafter\def\csname cvd@qg8b.B_cap10.strict_failopen.pl\endcsname{209}
\expandafter\def\csname cvlo@qg8b.B_cap10.strict_failopen.pl\endcsname{0.68}
\expandafter\def\csname cvhi@qg8b.B_cap10.strict_failopen.pl\endcsname{5.4}
\expandafter\def\csname cv@qg8b.B_cap10.strict_failopen.pooled\endcsname{0.4}
\expandafter\def\csname cvlo@qg8b.B_cap10.strict_failopen.pooled\endcsname{$-$0.48}
\expandafter\def\csname cvhi@qg8b.B_cap10.strict_failopen.pooled\endcsname{1.3}
\expandafter\def\csname cv@qg8b.B_cap10.strict_failopen.pooled90\endcsname{0.4}
\expandafter\def\csname cvlo@qg8b.B_cap10.strict_failopen.pooled90\endcsname{$-$0.34}
\expandafter\def\csname cvhi@qg8b.B_cap10.strict_failopen.pooled90\endcsname{1.1}
\expandafter\def\csname cv@qg8b.B_cap10.strict_failopen.pt-BR\endcsname{2.1}
\expandafter\def\csname cvn@qg8b.B_cap10.strict_failopen.pt-BR\endcsname{8}
\expandafter\def\csname cvd@qg8b.B_cap10.strict_failopen.pt-BR\endcsname{388}
\expandafter\def\csname cvlo@qg8b.B_cap10.strict_failopen.pt-BR\endcsname{0.73}
\expandafter\def\csname cvhi@qg8b.B_cap10.strict_failopen.pt-BR\endcsname{3.6}
\expandafter\def\csname cv@qg8b.B_cap10.strict_failopen.ru\endcsname{3.6}
\expandafter\def\csname cvn@qg8b.B_cap10.strict_failopen.ru\endcsname{25}
\expandafter\def\csname cvd@qg8b.B_cap10.strict_failopen.ru\endcsname{701}
\expandafter\def\csname cvlo@qg8b.B_cap10.strict_failopen.ru\endcsname{2.1}
\expandafter\def\csname cvhi@qg8b.B_cap10.strict_failopen.ru\endcsname{5.1}
\expandafter\def\csname cv@qg8b.B_cap10.strict_failopen.sv\endcsname{3.9}
\expandafter\def\csname cvn@qg8b.B_cap10.strict_failopen.sv\endcsname{3}
\expandafter\def\csname cvd@qg8b.B_cap10.strict_failopen.sv\endcsname{76}
\expandafter\def\csname cvlo@qg8b.B_cap10.strict_failopen.sv\endcsname{0.0}
\expandafter\def\csname cvhi@qg8b.B_cap10.strict_failopen.sv\endcsname{9.2}
\expandafter\def\csname cv@qg8b.B_cap10.strict_failopen.th\endcsname{1.0}
\expandafter\def\csname cvn@qg8b.B_cap10.strict_failopen.th\endcsname{2}
\expandafter\def\csname cvd@qg8b.B_cap10.strict_failopen.th\endcsname{193}
\expandafter\def\csname cvlo@qg8b.B_cap10.strict_failopen.th\endcsname{0.0}
\expandafter\def\csname cvhi@qg8b.B_cap10.strict_failopen.th\endcsname{2.6}
\expandafter\def\csname cv@qg8b.B_cap10.strict_failopen.total\endcsname{2.2}
\expandafter\def\csname cvn@qg8b.B_cap10.strict_failopen.total\endcsname{200}
\expandafter\def\csname cvd@qg8b.B_cap10.strict_failopen.total\endcsname{9{,}174}
\expandafter\def\csname cv@qg8b.B_cap10.strict_failopen.uk-UA\endcsname{2.4}
\expandafter\def\csname cvn@qg8b.B_cap10.strict_failopen.uk-UA\endcsname{5}
\expandafter\def\csname cvd@qg8b.B_cap10.strict_failopen.uk-UA\endcsname{206}
\expandafter\def\csname cvlo@qg8b.B_cap10.strict_failopen.uk-UA\endcsname{0.48}
\expandafter\def\csname cvhi@qg8b.B_cap10.strict_failopen.uk-UA\endcsname{4.8}
\expandafter\def\csname cv@qg8b.B_cap10.strict_failopen.vi\endcsname{4.4}
\expandafter\def\csname cvn@qg8b.B_cap10.strict_failopen.vi\endcsname{3}
\expandafter\def\csname cvd@qg8b.B_cap10.strict_failopen.vi\endcsname{68}
\expandafter\def\csname cvlo@qg8b.B_cap10.strict_failopen.vi\endcsname{0.0}
\expandafter\def\csname cvhi@qg8b.B_cap10.strict_failopen.vi\endcsname{10.9}
\expandafter\def\csname cv@qg8b.B_cap10.strict_failopen.zh\endcsname{1.4}
\expandafter\def\csname cvn@qg8b.B_cap10.strict_failopen.zh\endcsname{9}
\expandafter\def\csname cvd@qg8b.B_cap10.strict_failopen.zh\endcsname{626}
\expandafter\def\csname cvlo@qg8b.B_cap10.strict_failopen.zh\endcsname{0.61}
\expandafter\def\csname cvhi@qg8b.B_cap10.strict_failopen.zh\endcsname{2.4}
\expandafter\def\csname cv@qg8b.Bs.defer.ca\endcsname{0.57}
\expandafter\def\csname cvn@qg8b.Bs.defer.ca\endcsname{5}
\expandafter\def\csname cvd@qg8b.Bs.defer.ca\endcsname{879}
\expandafter\def\csname cvlo@qg8b.Bs.defer.ca\endcsname{0.1}
\expandafter\def\csname cvhi@qg8b.Bs.defer.ca\endcsname{1.2}
\expandafter\def\csname cv@qg8b.Bs.defer.cs\endcsname{0.67}
\expandafter\def\csname cvn@qg8b.Bs.defer.cs\endcsname{1}
\expandafter\def\csname cvd@qg8b.Bs.defer.cs\endcsname{150}
\expandafter\def\csname cvlo@qg8b.Bs.defer.cs\endcsname{0.0}
\expandafter\def\csname cvhi@qg8b.Bs.defer.cs\endcsname{2.2}
\expandafter\def\csname cv@qg8b.Bs.defer.d.ca\endcsname{$-$0.72}
\expandafter\def\csname cvlo@qg8b.Bs.defer.d.ca\endcsname{$-$1.4}
\expandafter\def\csname cvhi@qg8b.Bs.defer.d.ca\endcsname{0.09}
\expandafter\def\csname cv@qg8b.Bs.defer.d.cs\endcsname{$-$0.63}
\expandafter\def\csname cvlo@qg8b.Bs.defer.d.cs\endcsname{$-$1.7}
\expandafter\def\csname cvhi@qg8b.Bs.defer.d.cs\endcsname{0.95}
\expandafter\def\csname cv@qg8b.Bs.defer.d.da\endcsname{0.55}
\expandafter\def\csname cvlo@qg8b.Bs.defer.d.da\endcsname{$-$1.2}
\expandafter\def\csname cvhi@qg8b.Bs.defer.d.da\endcsname{3.8}
\expandafter\def\csname cv@qg8b.Bs.defer.d.de\endcsname{$-$0.42}
\expandafter\def\csname cvlo@qg8b.Bs.defer.d.de\endcsname{$-$1.1}
\expandafter\def\csname cvhi@qg8b.Bs.defer.d.de\endcsname{0.43}
\expandafter\def\csname cv@qg8b.Bs.defer.d.eo\endcsname{$-$0.3}
\expandafter\def\csname cvlo@qg8b.Bs.defer.d.eo\endcsname{$-$1.2}
\expandafter\def\csname cvhi@qg8b.Bs.defer.d.eo\endcsname{1.6}
\expandafter\def\csname cv@qg8b.Bs.defer.d.es\endcsname{$-$0.1}
\expandafter\def\csname cvlo@qg8b.Bs.defer.d.es\endcsname{$-$0.82}
\expandafter\def\csname cvhi@qg8b.Bs.defer.d.es\endcsname{0.68}
\expandafter\def\csname cv@qg8b.Bs.defer.d.eu\endcsname{2.5}
\expandafter\def\csname cvlo@qg8b.Bs.defer.d.eu\endcsname{0.77}
\expandafter\def\csname cvhi@qg8b.Bs.defer.d.eu\endcsname{4.2}
\expandafter\def\csname cv@qg8b.Bs.defer.d.fi\endcsname{0.58}
\expandafter\def\csname cvlo@qg8b.Bs.defer.d.fi\endcsname{$-$1.3}
\expandafter\def\csname cvhi@qg8b.Bs.defer.d.fi\endcsname{2.5}
\expandafter\def\csname cv@qg8b.Bs.defer.d.fr\endcsname{$-$0.39}
\expandafter\def\csname cvlo@qg8b.Bs.defer.d.fr\endcsname{$-$1.1}
\expandafter\def\csname cvhi@qg8b.Bs.defer.d.fr\endcsname{0.31}
\expandafter\def\csname cv@qg8b.Bs.defer.d.gl\endcsname{$-$0.59}
\expandafter\def\csname cvlo@qg8b.Bs.defer.d.gl\endcsname{$-$1.7}
\expandafter\def\csname cvhi@qg8b.Bs.defer.d.gl\endcsname{0.96}
\expandafter\def\csname cv@qg8b.Bs.defer.d.hu\endcsname{0.06}
\expandafter\def\csname cvlo@qg8b.Bs.defer.d.hu\endcsname{$-$1.5}
\expandafter\def\csname cvhi@qg8b.Bs.defer.d.hu\endcsname{2.1}
\expandafter\def\csname cv@qg8b.Bs.defer.d.it\endcsname{$-$0.36}
\expandafter\def\csname cvlo@qg8b.Bs.defer.d.it\endcsname{$-$1.4}
\expandafter\def\csname cvhi@qg8b.Bs.defer.d.it\endcsname{0.67}
\expandafter\def\csname cv@qg8b.Bs.defer.d.ja\endcsname{0.52}
\expandafter\def\csname cvlo@qg8b.Bs.defer.d.ja\endcsname{$-$1.1}
\expandafter\def\csname cvhi@qg8b.Bs.defer.d.ja\endcsname{3.1}
\expandafter\def\csname cv@qg8b.Bs.defer.d.nl\endcsname{$-$0.65}
\expandafter\def\csname cvlo@qg8b.Bs.defer.d.nl\endcsname{$-$1.4}
\expandafter\def\csname cvhi@qg8b.Bs.defer.d.nl\endcsname{0.52}
\expandafter\def\csname cv@qg8b.Bs.defer.d.pl\endcsname{$-$0.2}
\expandafter\def\csname cvlo@qg8b.Bs.defer.d.pl\endcsname{$-$1.2}
\expandafter\def\csname cvhi@qg8b.Bs.defer.d.pl\endcsname{1.0}
\expandafter\def\csname cv@qg8b.Bs.defer.d.pt-BR\endcsname{$-$0.55}
\expandafter\def\csname cvlo@qg8b.Bs.defer.d.pt-BR\endcsname{$-$1.3}
\expandafter\def\csname cvhi@qg8b.Bs.defer.d.pt-BR\endcsname{0.09}
\expandafter\def\csname cv@qg8b.Bs.defer.d.ru\endcsname{0.66}
\expandafter\def\csname cvlo@qg8b.Bs.defer.d.ru\endcsname{$-$0.3}
\expandafter\def\csname cvhi@qg8b.Bs.defer.d.ru\endcsname{1.6}
\expandafter\def\csname cv@qg8b.Bs.defer.d.sv\endcsname{$-$0.25}
\expandafter\def\csname cvlo@qg8b.Bs.defer.d.sv\endcsname{$-$1.5}
\expandafter\def\csname cvhi@qg8b.Bs.defer.d.sv\endcsname{0.76}
\expandafter\def\csname cv@qg8b.Bs.defer.d.th\endcsname{0.76}
\expandafter\def\csname cvlo@qg8b.Bs.defer.d.th\endcsname{$-$0.63}
\expandafter\def\csname cvhi@qg8b.Bs.defer.d.th\endcsname{1.6}
\expandafter\def\csname cv@qg8b.Bs.defer.d.uk-UA\endcsname{$-$0.61}
\expandafter\def\csname cvlo@qg8b.Bs.defer.d.uk-UA\endcsname{$-$1.5}
\expandafter\def\csname cvhi@qg8b.Bs.defer.d.uk-UA\endcsname{0.1}
\expandafter\def\csname cv@qg8b.Bs.defer.d.vi\endcsname{$-$0.27}
\expandafter\def\csname cvlo@qg8b.Bs.defer.d.vi\endcsname{$-$1.5}
\expandafter\def\csname cvhi@qg8b.Bs.defer.d.vi\endcsname{3.1}
\expandafter\def\csname cv@qg8b.Bs.defer.d.zh\endcsname{$-$0.76}
\expandafter\def\csname cvlo@qg8b.Bs.defer.d.zh\endcsname{$-$1.4}
\expandafter\def\csname cvhi@qg8b.Bs.defer.d.zh\endcsname{$-$0.14}
\expandafter\def\csname cv@qg8b.Bs.defer.da\endcsname{1.8}
\expandafter\def\csname cvn@qg8b.Bs.defer.da\endcsname{3}
\expandafter\def\csname cvd@qg8b.Bs.defer.da\endcsname{163}
\expandafter\def\csname cvlo@qg8b.Bs.defer.da\endcsname{0.0}
\expandafter\def\csname cvhi@qg8b.Bs.defer.da\endcsname{5.1}
\expandafter\def\csname cv@qg8b.Bs.defer.de\endcsname{0.87}
\expandafter\def\csname cvn@qg8b.Bs.defer.de\endcsname{12}
\expandafter\def\csname cvd@qg8b.Bs.defer.de\endcsname{1{,}374}
\expandafter\def\csname cvlo@qg8b.Bs.defer.de\endcsname{0.37}
\expandafter\def\csname cvhi@qg8b.Bs.defer.de\endcsname{1.6}
\expandafter\def\csname cv@qg8b.Bs.defer.en\endcsname{1.3}
\expandafter\def\csname cvn@qg8b.Bs.defer.en\endcsname{36}
\expandafter\def\csname cvd@qg8b.Bs.defer.en\endcsname{2{,}783}
\expandafter\def\csname cvlo@qg8b.Bs.defer.en\endcsname{0.83}
\expandafter\def\csname cvhi@qg8b.Bs.defer.en\endcsname{1.8}
\expandafter\def\csname cv@qg8b.Bs.defer.eo\endcsname{0.99}
\expandafter\def\csname cvn@qg8b.Bs.defer.eo\endcsname{5}
\expandafter\def\csname cvd@qg8b.Bs.defer.eo\endcsname{504}
\expandafter\def\csname cvlo@qg8b.Bs.defer.eo\endcsname{0.28}
\expandafter\def\csname cvhi@qg8b.Bs.defer.eo\endcsname{2.8}
\expandafter\def\csname cv@qg8b.Bs.defer.es\endcsname{1.2}
\expandafter\def\csname cvn@qg8b.Bs.defer.es\endcsname{17}
\expandafter\def\csname cvd@qg8b.Bs.defer.es\endcsname{1{,}424}
\expandafter\def\csname cvlo@qg8b.Bs.defer.es\endcsname{0.68}
\expandafter\def\csname cvhi@qg8b.Bs.defer.es\endcsname{1.8}
\expandafter\def\csname cv@qg8b.Bs.defer.eu\endcsname{3.8}
\expandafter\def\csname cvn@qg8b.Bs.defer.eu\endcsname{16}
\expandafter\def\csname cvd@qg8b.Bs.defer.eu\endcsname{417}
\expandafter\def\csname cvlo@qg8b.Bs.defer.eu\endcsname{2.2}
\expandafter\def\csname cvhi@qg8b.Bs.defer.eu\endcsname{5.5}
\expandafter\def\csname cv@qg8b.Bs.defer.fi\endcsname{1.9}
\expandafter\def\csname cvn@qg8b.Bs.defer.fi\endcsname{6}
\expandafter\def\csname cvd@qg8b.Bs.defer.fi\endcsname{320}
\expandafter\def\csname cvlo@qg8b.Bs.defer.fi\endcsname{0.0}
\expandafter\def\csname cvhi@qg8b.Bs.defer.fi\endcsname{3.8}
\expandafter\def\csname cv@qg8b.Bs.defer.fr\endcsname{0.90}
\expandafter\def\csname cvn@qg8b.Bs.defer.fr\endcsname{10}
\expandafter\def\csname cvd@qg8b.Bs.defer.fr\endcsname{1{,}108}
\expandafter\def\csname cvlo@qg8b.Bs.defer.fr\endcsname{0.44}
\expandafter\def\csname cvhi@qg8b.Bs.defer.fr\endcsname{1.4}
\expandafter\def\csname cv@qg8b.Bs.defer.gl\endcsname{0.70}
\expandafter\def\csname cvn@qg8b.Bs.defer.gl\endcsname{1}
\expandafter\def\csname cvd@qg8b.Bs.defer.gl\endcsname{143}
\expandafter\def\csname cvlo@qg8b.Bs.defer.gl\endcsname{0.0}
\expandafter\def\csname cvhi@qg8b.Bs.defer.gl\endcsname{2.2}
\expandafter\def\csname cv@qg8b.Bs.defer.hu\endcsname{1.4}
\expandafter\def\csname cvn@qg8b.Bs.defer.hu\endcsname{3}
\expandafter\def\csname cvd@qg8b.Bs.defer.hu\endcsname{221}
\expandafter\def\csname cvlo@qg8b.Bs.defer.hu\endcsname{0.0}
\expandafter\def\csname cvhi@qg8b.Bs.defer.hu\endcsname{3.3}
\expandafter\def\csname cv@qg8b.Bs.defer.it\endcsname{0.93}
\expandafter\def\csname cvn@qg8b.Bs.defer.it\endcsname{5}
\expandafter\def\csname cvd@qg8b.Bs.defer.it\endcsname{538}
\expandafter\def\csname cvlo@qg8b.Bs.defer.it\endcsname{0.0}
\expandafter\def\csname cvhi@qg8b.Bs.defer.it\endcsname{1.9}
\expandafter\def\csname cv@qg8b.Bs.defer.ja\endcsname{1.8}
\expandafter\def\csname cvn@qg8b.Bs.defer.ja\endcsname{7}
\expandafter\def\csname cvd@qg8b.Bs.defer.ja\endcsname{386}
\expandafter\def\csname cvlo@qg8b.Bs.defer.ja\endcsname{0.29}
\expandafter\def\csname cvhi@qg8b.Bs.defer.ja\endcsname{4.3}
\expandafter\def\csname cv@qg8b.Bs.defer.macro\endcsname{1.2}
\expandafter\def\csname cv@qg8b.Bs.defer.n_equiv\endcsname{18}
\expandafter\def\csname cv@qg8b.Bs.defer.n_sig_higher\endcsname{0}
\expandafter\def\csname cv@qg8b.Bs.defer.n_sig_lower\endcsname{0}
\expandafter\def\csname cv@qg8b.Bs.defer.nl\endcsname{0.64}
\expandafter\def\csname cvn@qg8b.Bs.defer.nl\endcsname{3}
\expandafter\def\csname cvd@qg8b.Bs.defer.nl\endcsname{468}
\expandafter\def\csname cvlo@qg8b.Bs.defer.nl\endcsname{0.0}
\expandafter\def\csname cvhi@qg8b.Bs.defer.nl\endcsname{1.8}
\expandafter\def\csname cv@qg8b.Bs.defer.pl\endcsname{1.1}
\expandafter\def\csname cvn@qg8b.Bs.defer.pl\endcsname{4}
\expandafter\def\csname cvd@qg8b.Bs.defer.pl\endcsname{365}
\expandafter\def\csname cvlo@qg8b.Bs.defer.pl\endcsname{0.26}
\expandafter\def\csname cvhi@qg8b.Bs.defer.pl\endcsname{2.2}
\expandafter\def\csname cv@qg8b.Bs.defer.pooled\endcsname{$-$0.05}
\expandafter\def\csname cvlo@qg8b.Bs.defer.pooled\endcsname{$-$0.64}
\expandafter\def\csname cvhi@qg8b.Bs.defer.pooled\endcsname{0.51}
\expandafter\def\csname cv@qg8b.Bs.defer.pooled90\endcsname{$-$0.05}
\expandafter\def\csname cvlo@qg8b.Bs.defer.pooled90\endcsname{$-$0.53}
\expandafter\def\csname cvhi@qg8b.Bs.defer.pooled90\endcsname{0.42}
\expandafter\def\csname cv@qg8b.Bs.defer.pt-BR\endcsname{0.74}
\expandafter\def\csname cvn@qg8b.Bs.defer.pt-BR\endcsname{9}
\expandafter\def\csname cvd@qg8b.Bs.defer.pt-BR\endcsname{1{,}211}
\expandafter\def\csname cvlo@qg8b.Bs.defer.pt-BR\endcsname{0.2}
\expandafter\def\csname cvhi@qg8b.Bs.defer.pt-BR\endcsname{1.2}
\expandafter\def\csname cv@qg8b.Bs.defer.ru\endcsname{1.9}
\expandafter\def\csname cvn@qg8b.Bs.defer.ru\endcsname{26}
\expandafter\def\csname cvd@qg8b.Bs.defer.ru\endcsname{1{,}334}
\expandafter\def\csname cvlo@qg8b.Bs.defer.ru\endcsname{1.2}
\expandafter\def\csname cvhi@qg8b.Bs.defer.ru\endcsname{2.8}
\expandafter\def\csname cv@qg8b.Bs.defer.sv\endcsname{1.0}
\expandafter\def\csname cvn@qg8b.Bs.defer.sv\endcsname{2}
\expandafter\def\csname cvd@qg8b.Bs.defer.sv\endcsname{192}
\expandafter\def\csname cvlo@qg8b.Bs.defer.sv\endcsname{0.0}
\expandafter\def\csname cvhi@qg8b.Bs.defer.sv\endcsname{1.9}
\expandafter\def\csname cv@qg8b.Bs.defer.th\endcsname{2.1}
\expandafter\def\csname cvn@qg8b.Bs.defer.th\endcsname{20}
\expandafter\def\csname cvd@qg8b.Bs.defer.th\endcsname{974}
\expandafter\def\csname cvlo@qg8b.Bs.defer.th\endcsname{0.79}
\expandafter\def\csname cvhi@qg8b.Bs.defer.th\endcsname{2.7}
\expandafter\def\csname cv@qg8b.Bs.defer.total\endcsname{1.2}
\expandafter\def\csname cvn@qg8b.Bs.defer.total\endcsname{203}
\expandafter\def\csname cvd@qg8b.Bs.defer.total\endcsname{16{,}822}
\expandafter\def\csname cv@qg8b.Bs.defer.uk-UA\endcsname{0.68}
\expandafter\def\csname cvn@qg8b.Bs.defer.uk-UA\endcsname{3}
\expandafter\def\csname cvd@qg8b.Bs.defer.uk-UA\endcsname{442}
\expandafter\def\csname cvlo@qg8b.Bs.defer.uk-UA\endcsname{0.0}
\expandafter\def\csname cvhi@qg8b.Bs.defer.uk-UA\endcsname{1.2}
\expandafter\def\csname cv@qg8b.Bs.defer.vi\endcsname{1.0}
\expandafter\def\csname cvn@qg8b.Bs.defer.vi\endcsname{3}
\expandafter\def\csname cvd@qg8b.Bs.defer.vi\endcsname{293}
\expandafter\def\csname cvlo@qg8b.Bs.defer.vi\endcsname{0.0}
\expandafter\def\csname cvhi@qg8b.Bs.defer.vi\endcsname{4.3}
\expandafter\def\csname cv@qg8b.Bs.defer.zh\endcsname{0.53}
\expandafter\def\csname cvn@qg8b.Bs.defer.zh\endcsname{6}
\expandafter\def\csname cvd@qg8b.Bs.defer.zh\endcsname{1{,}133}
\expandafter\def\csname cvlo@qg8b.Bs.defer.zh\endcsname{0.12}
\expandafter\def\csname cvhi@qg8b.Bs.defer.zh\endcsname{0.92}
\expandafter\def\csname cv@qg8b.Bs.loose.ca\endcsname{0.0}
\expandafter\def\csname cvn@qg8b.Bs.loose.ca\endcsname{0}
\expandafter\def\csname cvd@qg8b.Bs.loose.ca\endcsname{879}
\expandafter\def\csname cvlo@qg8b.Bs.loose.ca\endcsname{0.0}
\expandafter\def\csname cvhi@qg8b.Bs.loose.ca\endcsname{0.0}
\expandafter\def\csname cv@qg8b.Bs.loose.cs\endcsname{0.0}
\expandafter\def\csname cvn@qg8b.Bs.loose.cs\endcsname{0}
\expandafter\def\csname cvd@qg8b.Bs.loose.cs\endcsname{150}
\expandafter\def\csname cvlo@qg8b.Bs.loose.cs\endcsname{0.0}
\expandafter\def\csname cvhi@qg8b.Bs.loose.cs\endcsname{0.0}
\expandafter\def\csname cv@qg8b.Bs.loose.d.ca\endcsname{$-$0.04}
\expandafter\def\csname cvlo@qg8b.Bs.loose.d.ca\endcsname{$-$0.12}
\expandafter\def\csname cvhi@qg8b.Bs.loose.d.ca\endcsname{0.0}
\expandafter\def\csname cv@qg8b.Bs.loose.d.cs\endcsname{$-$0.04}
\expandafter\def\csname cvlo@qg8b.Bs.loose.d.cs\endcsname{$-$0.12}
\expandafter\def\csname cvhi@qg8b.Bs.loose.d.cs\endcsname{0.0}
\expandafter\def\csname cv@qg8b.Bs.loose.d.da\endcsname{$-$0.04}
\expandafter\def\csname cvlo@qg8b.Bs.loose.d.da\endcsname{$-$0.12}
\expandafter\def\csname cvhi@qg8b.Bs.loose.d.da\endcsname{0.0}
\expandafter\def\csname cv@qg8b.Bs.loose.d.de\endcsname{0.04}
\expandafter\def\csname cvlo@qg8b.Bs.loose.d.de\endcsname{$-$0.1}
\expandafter\def\csname cvhi@qg8b.Bs.loose.d.de\endcsname{0.24}
\expandafter\def\csname cv@qg8b.Bs.loose.d.eo\endcsname{$-$0.04}
\expandafter\def\csname cvlo@qg8b.Bs.loose.d.eo\endcsname{$-$0.12}
\expandafter\def\csname cvhi@qg8b.Bs.loose.d.eo\endcsname{0.0}
\expandafter\def\csname cv@qg8b.Bs.loose.d.es\endcsname{0.03}
\expandafter\def\csname cvlo@qg8b.Bs.loose.d.es\endcsname{$-$0.1}
\expandafter\def\csname cvhi@qg8b.Bs.loose.d.es\endcsname{0.21}
\expandafter\def\csname cv@qg8b.Bs.loose.d.eu\endcsname{0.2}
\expandafter\def\csname cvlo@qg8b.Bs.loose.d.eu\endcsname{$-$0.1}
\expandafter\def\csname cvhi@qg8b.Bs.loose.d.eu\endcsname{0.99}
\expandafter\def\csname cv@qg8b.Bs.loose.d.fi\endcsname{$-$0.04}
\expandafter\def\csname cvlo@qg8b.Bs.loose.d.fi\endcsname{$-$0.12}
\expandafter\def\csname cvhi@qg8b.Bs.loose.d.fi\endcsname{0.0}
\expandafter\def\csname cv@qg8b.Bs.loose.d.fr\endcsname{0.05}
\expandafter\def\csname cvlo@qg8b.Bs.loose.d.fr\endcsname{$-$0.1}
\expandafter\def\csname cvhi@qg8b.Bs.loose.d.fr\endcsname{0.35}
\expandafter\def\csname cv@qg8b.Bs.loose.d.gl\endcsname{$-$0.04}
\expandafter\def\csname cvlo@qg8b.Bs.loose.d.gl\endcsname{$-$0.12}
\expandafter\def\csname cvhi@qg8b.Bs.loose.d.gl\endcsname{0.0}
\expandafter\def\csname cv@qg8b.Bs.loose.d.hu\endcsname{$-$0.04}
\expandafter\def\csname cvlo@qg8b.Bs.loose.d.hu\endcsname{$-$0.12}
\expandafter\def\csname cvhi@qg8b.Bs.loose.d.hu\endcsname{0.0}
\expandafter\def\csname cv@qg8b.Bs.loose.d.it\endcsname{$-$0.04}
\expandafter\def\csname cvlo@qg8b.Bs.loose.d.it\endcsname{$-$0.12}
\expandafter\def\csname cvhi@qg8b.Bs.loose.d.it\endcsname{0.0}
\expandafter\def\csname cv@qg8b.Bs.loose.d.ja\endcsname{0.22}
\expandafter\def\csname cvlo@qg8b.Bs.loose.d.ja\endcsname{$-$0.1}
\expandafter\def\csname cvhi@qg8b.Bs.loose.d.ja\endcsname{0.95}
\expandafter\def\csname cv@qg8b.Bs.loose.d.nl\endcsname{$-$0.04}
\expandafter\def\csname cvlo@qg8b.Bs.loose.d.nl\endcsname{$-$0.12}
\expandafter\def\csname cvhi@qg8b.Bs.loose.d.nl\endcsname{0.0}
\expandafter\def\csname cv@qg8b.Bs.loose.d.pl\endcsname{$-$0.04}
\expandafter\def\csname cvlo@qg8b.Bs.loose.d.pl\endcsname{$-$0.12}
\expandafter\def\csname cvhi@qg8b.Bs.loose.d.pl\endcsname{0.0}
\expandafter\def\csname cv@qg8b.Bs.loose.d.pt-BR\endcsname{$-$0.04}
\expandafter\def\csname cvlo@qg8b.Bs.loose.d.pt-BR\endcsname{$-$0.12}
\expandafter\def\csname cvhi@qg8b.Bs.loose.d.pt-BR\endcsname{0.0}
\expandafter\def\csname cv@qg8b.Bs.loose.d.ru\endcsname{$-$0.04}
\expandafter\def\csname cvlo@qg8b.Bs.loose.d.ru\endcsname{$-$0.12}
\expandafter\def\csname cvhi@qg8b.Bs.loose.d.ru\endcsname{0.0}
\expandafter\def\csname cv@qg8b.Bs.loose.d.sv\endcsname{$-$0.04}
\expandafter\def\csname cvlo@qg8b.Bs.loose.d.sv\endcsname{$-$0.12}
\expandafter\def\csname cvhi@qg8b.Bs.loose.d.sv\endcsname{0.0}
\expandafter\def\csname cv@qg8b.Bs.loose.d.th\endcsname{$-$0.04}
\expandafter\def\csname cvlo@qg8b.Bs.loose.d.th\endcsname{$-$0.12}
\expandafter\def\csname cvhi@qg8b.Bs.loose.d.th\endcsname{0.0}
\expandafter\def\csname cv@qg8b.Bs.loose.d.uk-UA\endcsname{0.42}
\expandafter\def\csname cvlo@qg8b.Bs.loose.d.uk-UA\endcsname{$-$0.07}
\expandafter\def\csname cvhi@qg8b.Bs.loose.d.uk-UA\endcsname{1.0}
\expandafter\def\csname cv@qg8b.Bs.loose.d.vi\endcsname{$-$0.04}
\expandafter\def\csname cvlo@qg8b.Bs.loose.d.vi\endcsname{$-$0.12}
\expandafter\def\csname cvhi@qg8b.Bs.loose.d.vi\endcsname{0.0}
\expandafter\def\csname cv@qg8b.Bs.loose.d.zh\endcsname{$-$0.04}
\expandafter\def\csname cvlo@qg8b.Bs.loose.d.zh\endcsname{$-$0.12}
\expandafter\def\csname cvhi@qg8b.Bs.loose.d.zh\endcsname{0.0}
\expandafter\def\csname cv@qg8b.Bs.loose.da\endcsname{0.0}
\expandafter\def\csname cvn@qg8b.Bs.loose.da\endcsname{0}
\expandafter\def\csname cvd@qg8b.Bs.loose.da\endcsname{163}
\expandafter\def\csname cvlo@qg8b.Bs.loose.da\endcsname{0.0}
\expandafter\def\csname cvhi@qg8b.Bs.loose.da\endcsname{0.0}
\expandafter\def\csname cv@qg8b.Bs.loose.de\endcsname{0.07}
\expandafter\def\csname cvn@qg8b.Bs.loose.de\endcsname{1}
\expandafter\def\csname cvd@qg8b.Bs.loose.de\endcsname{1{,}374}
\expandafter\def\csname cvlo@qg8b.Bs.loose.de\endcsname{0.0}
\expandafter\def\csname cvhi@qg8b.Bs.loose.de\endcsname{0.26}
\expandafter\def\csname cv@qg8b.Bs.loose.en\endcsname{0.04}
\expandafter\def\csname cvn@qg8b.Bs.loose.en\endcsname{1}
\expandafter\def\csname cvd@qg8b.Bs.loose.en\endcsname{2{,}783}
\expandafter\def\csname cvlo@qg8b.Bs.loose.en\endcsname{0.0}
\expandafter\def\csname cvhi@qg8b.Bs.loose.en\endcsname{0.12}
\expandafter\def\csname cv@qg8b.Bs.loose.eo\endcsname{0.0}
\expandafter\def\csname cvn@qg8b.Bs.loose.eo\endcsname{0}
\expandafter\def\csname cvd@qg8b.Bs.loose.eo\endcsname{504}
\expandafter\def\csname cvlo@qg8b.Bs.loose.eo\endcsname{0.0}
\expandafter\def\csname cvhi@qg8b.Bs.loose.eo\endcsname{0.0}
\expandafter\def\csname cv@qg8b.Bs.loose.es\endcsname{0.07}
\expandafter\def\csname cvn@qg8b.Bs.loose.es\endcsname{1}
\expandafter\def\csname cvd@qg8b.Bs.loose.es\endcsname{1{,}424}
\expandafter\def\csname cvlo@qg8b.Bs.loose.es\endcsname{0.0}
\expandafter\def\csname cvhi@qg8b.Bs.loose.es\endcsname{0.23}
\expandafter\def\csname cv@qg8b.Bs.loose.eu\endcsname{0.24}
\expandafter\def\csname cvn@qg8b.Bs.loose.eu\endcsname{1}
\expandafter\def\csname cvd@qg8b.Bs.loose.eu\endcsname{417}
\expandafter\def\csname cvlo@qg8b.Bs.loose.eu\endcsname{0.0}
\expandafter\def\csname cvhi@qg8b.Bs.loose.eu\endcsname{1.0}
\expandafter\def\csname cv@qg8b.Bs.loose.fi\endcsname{0.0}
\expandafter\def\csname cvn@qg8b.Bs.loose.fi\endcsname{0}
\expandafter\def\csname cvd@qg8b.Bs.loose.fi\endcsname{320}
\expandafter\def\csname cvlo@qg8b.Bs.loose.fi\endcsname{0.0}
\expandafter\def\csname cvhi@qg8b.Bs.loose.fi\endcsname{0.0}
\expandafter\def\csname cv@qg8b.Bs.loose.fr\endcsname{0.09}
\expandafter\def\csname cvn@qg8b.Bs.loose.fr\endcsname{1}
\expandafter\def\csname cvd@qg8b.Bs.loose.fr\endcsname{1{,}108}
\expandafter\def\csname cvlo@qg8b.Bs.loose.fr\endcsname{0.0}
\expandafter\def\csname cvhi@qg8b.Bs.loose.fr\endcsname{0.38}
\expandafter\def\csname cv@qg8b.Bs.loose.gl\endcsname{0.0}
\expandafter\def\csname cvn@qg8b.Bs.loose.gl\endcsname{0}
\expandafter\def\csname cvd@qg8b.Bs.loose.gl\endcsname{143}
\expandafter\def\csname cvlo@qg8b.Bs.loose.gl\endcsname{0.0}
\expandafter\def\csname cvhi@qg8b.Bs.loose.gl\endcsname{0.0}
\expandafter\def\csname cv@qg8b.Bs.loose.hu\endcsname{0.0}
\expandafter\def\csname cvn@qg8b.Bs.loose.hu\endcsname{0}
\expandafter\def\csname cvd@qg8b.Bs.loose.hu\endcsname{221}
\expandafter\def\csname cvlo@qg8b.Bs.loose.hu\endcsname{0.0}
\expandafter\def\csname cvhi@qg8b.Bs.loose.hu\endcsname{0.0}
\expandafter\def\csname cv@qg8b.Bs.loose.it\endcsname{0.0}
\expandafter\def\csname cvn@qg8b.Bs.loose.it\endcsname{0}
\expandafter\def\csname cvd@qg8b.Bs.loose.it\endcsname{538}
\expandafter\def\csname cvlo@qg8b.Bs.loose.it\endcsname{0.0}
\expandafter\def\csname cvhi@qg8b.Bs.loose.it\endcsname{0.0}
\expandafter\def\csname cv@qg8b.Bs.loose.ja\endcsname{0.26}
\expandafter\def\csname cvn@qg8b.Bs.loose.ja\endcsname{1}
\expandafter\def\csname cvd@qg8b.Bs.loose.ja\endcsname{386}
\expandafter\def\csname cvlo@qg8b.Bs.loose.ja\endcsname{0.0}
\expandafter\def\csname cvhi@qg8b.Bs.loose.ja\endcsname{0.99}
\expandafter\def\csname cv@qg8b.Bs.loose.macro\endcsname{0.05}
\expandafter\def\csname cv@qg8b.Bs.loose.n_equiv\endcsname{22}
\expandafter\def\csname cv@qg8b.Bs.loose.n_sig_higher\endcsname{0}
\expandafter\def\csname cv@qg8b.Bs.loose.n_sig_lower\endcsname{0}
\expandafter\def\csname cv@qg8b.Bs.loose.nl\endcsname{0.0}
\expandafter\def\csname cvn@qg8b.Bs.loose.nl\endcsname{0}
\expandafter\def\csname cvd@qg8b.Bs.loose.nl\endcsname{468}
\expandafter\def\csname cvlo@qg8b.Bs.loose.nl\endcsname{0.0}
\expandafter\def\csname cvhi@qg8b.Bs.loose.nl\endcsname{0.0}
\expandafter\def\csname cv@qg8b.Bs.loose.pl\endcsname{0.0}
\expandafter\def\csname cvn@qg8b.Bs.loose.pl\endcsname{0}
\expandafter\def\csname cvd@qg8b.Bs.loose.pl\endcsname{365}
\expandafter\def\csname cvlo@qg8b.Bs.loose.pl\endcsname{0.0}
\expandafter\def\csname cvhi@qg8b.Bs.loose.pl\endcsname{0.0}
\expandafter\def\csname cv@qg8b.Bs.loose.pooled\endcsname{0.02}
\expandafter\def\csname cvlo@qg8b.Bs.loose.pooled\endcsname{$-$0.07}
\expandafter\def\csname cvhi@qg8b.Bs.loose.pooled\endcsname{0.1}
\expandafter\def\csname cv@qg8b.Bs.loose.pooled90\endcsname{0.02}
\expandafter\def\csname cvlo@qg8b.Bs.loose.pooled90\endcsname{$-$0.06}
\expandafter\def\csname cvhi@qg8b.Bs.loose.pooled90\endcsname{0.08}
\expandafter\def\csname cv@qg8b.Bs.loose.pt-BR\endcsname{0.0}
\expandafter\def\csname cvn@qg8b.Bs.loose.pt-BR\endcsname{0}
\expandafter\def\csname cvd@qg8b.Bs.loose.pt-BR\endcsname{1{,}211}
\expandafter\def\csname cvlo@qg8b.Bs.loose.pt-BR\endcsname{0.0}
\expandafter\def\csname cvhi@qg8b.Bs.loose.pt-BR\endcsname{0.0}
\expandafter\def\csname cv@qg8b.Bs.loose.ru\endcsname{0.0}
\expandafter\def\csname cvn@qg8b.Bs.loose.ru\endcsname{0}
\expandafter\def\csname cvd@qg8b.Bs.loose.ru\endcsname{1{,}334}
\expandafter\def\csname cvlo@qg8b.Bs.loose.ru\endcsname{0.0}
\expandafter\def\csname cvhi@qg8b.Bs.loose.ru\endcsname{0.0}
\expandafter\def\csname cv@qg8b.Bs.loose.sv\endcsname{0.0}
\expandafter\def\csname cvn@qg8b.Bs.loose.sv\endcsname{0}
\expandafter\def\csname cvd@qg8b.Bs.loose.sv\endcsname{192}
\expandafter\def\csname cvlo@qg8b.Bs.loose.sv\endcsname{0.0}
\expandafter\def\csname cvhi@qg8b.Bs.loose.sv\endcsname{0.0}
\expandafter\def\csname cv@qg8b.Bs.loose.th\endcsname{0.0}
\expandafter\def\csname cvn@qg8b.Bs.loose.th\endcsname{0}
\expandafter\def\csname cvd@qg8b.Bs.loose.th\endcsname{974}
\expandafter\def\csname cvlo@qg8b.Bs.loose.th\endcsname{0.0}
\expandafter\def\csname cvhi@qg8b.Bs.loose.th\endcsname{0.0}
\expandafter\def\csname cv@qg8b.Bs.loose.total\endcsname{0.05}
\expandafter\def\csname cvn@qg8b.Bs.loose.total\endcsname{8}
\expandafter\def\csname cvd@qg8b.Bs.loose.total\endcsname{16{,}822}
\expandafter\def\csname cv@qg8b.Bs.loose.uk-UA\endcsname{0.45}
\expandafter\def\csname cvn@qg8b.Bs.loose.uk-UA\endcsname{2}
\expandafter\def\csname cvd@qg8b.Bs.loose.uk-UA\endcsname{442}
\expandafter\def\csname cvlo@qg8b.Bs.loose.uk-UA\endcsname{0.0}
\expandafter\def\csname cvhi@qg8b.Bs.loose.uk-UA\endcsname{1.1}
\expandafter\def\csname cv@qg8b.Bs.loose.vi\endcsname{0.0}
\expandafter\def\csname cvn@qg8b.Bs.loose.vi\endcsname{0}
\expandafter\def\csname cvd@qg8b.Bs.loose.vi\endcsname{293}
\expandafter\def\csname cvlo@qg8b.Bs.loose.vi\endcsname{0.0}
\expandafter\def\csname cvhi@qg8b.Bs.loose.vi\endcsname{0.0}
\expandafter\def\csname cv@qg8b.Bs.loose.zh\endcsname{0.0}
\expandafter\def\csname cvn@qg8b.Bs.loose.zh\endcsname{0}
\expandafter\def\csname cvd@qg8b.Bs.loose.zh\endcsname{1{,}133}
\expandafter\def\csname cvlo@qg8b.Bs.loose.zh\endcsname{0.0}
\expandafter\def\csname cvhi@qg8b.Bs.loose.zh\endcsname{0.0}
\expandafter\def\csname cv@qg8b.Bs.loose_failopen.ca\endcsname{0.0}
\expandafter\def\csname cvn@qg8b.Bs.loose_failopen.ca\endcsname{0}
\expandafter\def\csname cvd@qg8b.Bs.loose_failopen.ca\endcsname{879}
\expandafter\def\csname cvlo@qg8b.Bs.loose_failopen.ca\endcsname{0.0}
\expandafter\def\csname cvhi@qg8b.Bs.loose_failopen.ca\endcsname{0.0}
\expandafter\def\csname cv@qg8b.Bs.loose_failopen.cs\endcsname{0.0}
\expandafter\def\csname cvn@qg8b.Bs.loose_failopen.cs\endcsname{0}
\expandafter\def\csname cvd@qg8b.Bs.loose_failopen.cs\endcsname{150}
\expandafter\def\csname cvlo@qg8b.Bs.loose_failopen.cs\endcsname{0.0}
\expandafter\def\csname cvhi@qg8b.Bs.loose_failopen.cs\endcsname{0.0}
\expandafter\def\csname cv@qg8b.Bs.loose_failopen.d.ca\endcsname{$-$0.04}
\expandafter\def\csname cvlo@qg8b.Bs.loose_failopen.d.ca\endcsname{$-$0.12}
\expandafter\def\csname cvhi@qg8b.Bs.loose_failopen.d.ca\endcsname{0.0}
\expandafter\def\csname cv@qg8b.Bs.loose_failopen.d.cs\endcsname{$-$0.04}
\expandafter\def\csname cvlo@qg8b.Bs.loose_failopen.d.cs\endcsname{$-$0.12}
\expandafter\def\csname cvhi@qg8b.Bs.loose_failopen.d.cs\endcsname{0.0}
\expandafter\def\csname cv@qg8b.Bs.loose_failopen.d.da\endcsname{$-$0.04}
\expandafter\def\csname cvlo@qg8b.Bs.loose_failopen.d.da\endcsname{$-$0.12}
\expandafter\def\csname cvhi@qg8b.Bs.loose_failopen.d.da\endcsname{0.0}
\expandafter\def\csname cv@qg8b.Bs.loose_failopen.d.de\endcsname{0.04}
\expandafter\def\csname cvlo@qg8b.Bs.loose_failopen.d.de\endcsname{$-$0.1}
\expandafter\def\csname cvhi@qg8b.Bs.loose_failopen.d.de\endcsname{0.24}
\expandafter\def\csname cv@qg8b.Bs.loose_failopen.d.eo\endcsname{$-$0.04}
\expandafter\def\csname cvlo@qg8b.Bs.loose_failopen.d.eo\endcsname{$-$0.12}
\expandafter\def\csname cvhi@qg8b.Bs.loose_failopen.d.eo\endcsname{0.0}
\expandafter\def\csname cv@qg8b.Bs.loose_failopen.d.es\endcsname{0.03}
\expandafter\def\csname cvlo@qg8b.Bs.loose_failopen.d.es\endcsname{$-$0.1}
\expandafter\def\csname cvhi@qg8b.Bs.loose_failopen.d.es\endcsname{0.21}
\expandafter\def\csname cv@qg8b.Bs.loose_failopen.d.eu\endcsname{0.2}
\expandafter\def\csname cvlo@qg8b.Bs.loose_failopen.d.eu\endcsname{$-$0.1}
\expandafter\def\csname cvhi@qg8b.Bs.loose_failopen.d.eu\endcsname{0.99}
\expandafter\def\csname cv@qg8b.Bs.loose_failopen.d.fi\endcsname{$-$0.04}
\expandafter\def\csname cvlo@qg8b.Bs.loose_failopen.d.fi\endcsname{$-$0.12}
\expandafter\def\csname cvhi@qg8b.Bs.loose_failopen.d.fi\endcsname{0.0}
\expandafter\def\csname cv@qg8b.Bs.loose_failopen.d.fr\endcsname{0.05}
\expandafter\def\csname cvlo@qg8b.Bs.loose_failopen.d.fr\endcsname{$-$0.1}
\expandafter\def\csname cvhi@qg8b.Bs.loose_failopen.d.fr\endcsname{0.35}
\expandafter\def\csname cv@qg8b.Bs.loose_failopen.d.gl\endcsname{$-$0.04}
\expandafter\def\csname cvlo@qg8b.Bs.loose_failopen.d.gl\endcsname{$-$0.12}
\expandafter\def\csname cvhi@qg8b.Bs.loose_failopen.d.gl\endcsname{0.0}
\expandafter\def\csname cv@qg8b.Bs.loose_failopen.d.hu\endcsname{$-$0.04}
\expandafter\def\csname cvlo@qg8b.Bs.loose_failopen.d.hu\endcsname{$-$0.12}
\expandafter\def\csname cvhi@qg8b.Bs.loose_failopen.d.hu\endcsname{0.0}
\expandafter\def\csname cv@qg8b.Bs.loose_failopen.d.it\endcsname{$-$0.04}
\expandafter\def\csname cvlo@qg8b.Bs.loose_failopen.d.it\endcsname{$-$0.12}
\expandafter\def\csname cvhi@qg8b.Bs.loose_failopen.d.it\endcsname{0.0}
\expandafter\def\csname cv@qg8b.Bs.loose_failopen.d.ja\endcsname{0.22}
\expandafter\def\csname cvlo@qg8b.Bs.loose_failopen.d.ja\endcsname{$-$0.1}
\expandafter\def\csname cvhi@qg8b.Bs.loose_failopen.d.ja\endcsname{0.95}
\expandafter\def\csname cv@qg8b.Bs.loose_failopen.d.nl\endcsname{$-$0.04}
\expandafter\def\csname cvlo@qg8b.Bs.loose_failopen.d.nl\endcsname{$-$0.12}
\expandafter\def\csname cvhi@qg8b.Bs.loose_failopen.d.nl\endcsname{0.0}
\expandafter\def\csname cv@qg8b.Bs.loose_failopen.d.pl\endcsname{$-$0.04}
\expandafter\def\csname cvlo@qg8b.Bs.loose_failopen.d.pl\endcsname{$-$0.12}
\expandafter\def\csname cvhi@qg8b.Bs.loose_failopen.d.pl\endcsname{0.0}
\expandafter\def\csname cv@qg8b.Bs.loose_failopen.d.pt-BR\endcsname{$-$0.04}
\expandafter\def\csname cvlo@qg8b.Bs.loose_failopen.d.pt-BR\endcsname{$-$0.12}
\expandafter\def\csname cvhi@qg8b.Bs.loose_failopen.d.pt-BR\endcsname{0.0}
\expandafter\def\csname cv@qg8b.Bs.loose_failopen.d.ru\endcsname{$-$0.04}
\expandafter\def\csname cvlo@qg8b.Bs.loose_failopen.d.ru\endcsname{$-$0.12}
\expandafter\def\csname cvhi@qg8b.Bs.loose_failopen.d.ru\endcsname{0.0}
\expandafter\def\csname cv@qg8b.Bs.loose_failopen.d.sv\endcsname{$-$0.04}
\expandafter\def\csname cvlo@qg8b.Bs.loose_failopen.d.sv\endcsname{$-$0.12}
\expandafter\def\csname cvhi@qg8b.Bs.loose_failopen.d.sv\endcsname{0.0}
\expandafter\def\csname cv@qg8b.Bs.loose_failopen.d.th\endcsname{$-$0.04}
\expandafter\def\csname cvlo@qg8b.Bs.loose_failopen.d.th\endcsname{$-$0.12}
\expandafter\def\csname cvhi@qg8b.Bs.loose_failopen.d.th\endcsname{0.0}
\expandafter\def\csname cv@qg8b.Bs.loose_failopen.d.uk-UA\endcsname{0.42}
\expandafter\def\csname cvlo@qg8b.Bs.loose_failopen.d.uk-UA\endcsname{$-$0.07}
\expandafter\def\csname cvhi@qg8b.Bs.loose_failopen.d.uk-UA\endcsname{1.0}
\expandafter\def\csname cv@qg8b.Bs.loose_failopen.d.vi\endcsname{$-$0.04}
\expandafter\def\csname cvlo@qg8b.Bs.loose_failopen.d.vi\endcsname{$-$0.12}
\expandafter\def\csname cvhi@qg8b.Bs.loose_failopen.d.vi\endcsname{0.0}
\expandafter\def\csname cv@qg8b.Bs.loose_failopen.d.zh\endcsname{$-$0.04}
\expandafter\def\csname cvlo@qg8b.Bs.loose_failopen.d.zh\endcsname{$-$0.12}
\expandafter\def\csname cvhi@qg8b.Bs.loose_failopen.d.zh\endcsname{0.0}
\expandafter\def\csname cv@qg8b.Bs.loose_failopen.da\endcsname{0.0}
\expandafter\def\csname cvn@qg8b.Bs.loose_failopen.da\endcsname{0}
\expandafter\def\csname cvd@qg8b.Bs.loose_failopen.da\endcsname{163}
\expandafter\def\csname cvlo@qg8b.Bs.loose_failopen.da\endcsname{0.0}
\expandafter\def\csname cvhi@qg8b.Bs.loose_failopen.da\endcsname{0.0}
\expandafter\def\csname cv@qg8b.Bs.loose_failopen.de\endcsname{0.07}
\expandafter\def\csname cvn@qg8b.Bs.loose_failopen.de\endcsname{1}
\expandafter\def\csname cvd@qg8b.Bs.loose_failopen.de\endcsname{1{,}374}
\expandafter\def\csname cvlo@qg8b.Bs.loose_failopen.de\endcsname{0.0}
\expandafter\def\csname cvhi@qg8b.Bs.loose_failopen.de\endcsname{0.26}
\expandafter\def\csname cv@qg8b.Bs.loose_failopen.en\endcsname{0.04}
\expandafter\def\csname cvn@qg8b.Bs.loose_failopen.en\endcsname{1}
\expandafter\def\csname cvd@qg8b.Bs.loose_failopen.en\endcsname{2{,}783}
\expandafter\def\csname cvlo@qg8b.Bs.loose_failopen.en\endcsname{0.0}
\expandafter\def\csname cvhi@qg8b.Bs.loose_failopen.en\endcsname{0.12}
\expandafter\def\csname cv@qg8b.Bs.loose_failopen.eo\endcsname{0.0}
\expandafter\def\csname cvn@qg8b.Bs.loose_failopen.eo\endcsname{0}
\expandafter\def\csname cvd@qg8b.Bs.loose_failopen.eo\endcsname{504}
\expandafter\def\csname cvlo@qg8b.Bs.loose_failopen.eo\endcsname{0.0}
\expandafter\def\csname cvhi@qg8b.Bs.loose_failopen.eo\endcsname{0.0}
\expandafter\def\csname cv@qg8b.Bs.loose_failopen.es\endcsname{0.07}
\expandafter\def\csname cvn@qg8b.Bs.loose_failopen.es\endcsname{1}
\expandafter\def\csname cvd@qg8b.Bs.loose_failopen.es\endcsname{1{,}424}
\expandafter\def\csname cvlo@qg8b.Bs.loose_failopen.es\endcsname{0.0}
\expandafter\def\csname cvhi@qg8b.Bs.loose_failopen.es\endcsname{0.23}
\expandafter\def\csname cv@qg8b.Bs.loose_failopen.eu\endcsname{0.24}
\expandafter\def\csname cvn@qg8b.Bs.loose_failopen.eu\endcsname{1}
\expandafter\def\csname cvd@qg8b.Bs.loose_failopen.eu\endcsname{417}
\expandafter\def\csname cvlo@qg8b.Bs.loose_failopen.eu\endcsname{0.0}
\expandafter\def\csname cvhi@qg8b.Bs.loose_failopen.eu\endcsname{1.0}
\expandafter\def\csname cv@qg8b.Bs.loose_failopen.fi\endcsname{0.0}
\expandafter\def\csname cvn@qg8b.Bs.loose_failopen.fi\endcsname{0}
\expandafter\def\csname cvd@qg8b.Bs.loose_failopen.fi\endcsname{320}
\expandafter\def\csname cvlo@qg8b.Bs.loose_failopen.fi\endcsname{0.0}
\expandafter\def\csname cvhi@qg8b.Bs.loose_failopen.fi\endcsname{0.0}
\expandafter\def\csname cv@qg8b.Bs.loose_failopen.fr\endcsname{0.09}
\expandafter\def\csname cvn@qg8b.Bs.loose_failopen.fr\endcsname{1}
\expandafter\def\csname cvd@qg8b.Bs.loose_failopen.fr\endcsname{1{,}108}
\expandafter\def\csname cvlo@qg8b.Bs.loose_failopen.fr\endcsname{0.0}
\expandafter\def\csname cvhi@qg8b.Bs.loose_failopen.fr\endcsname{0.38}
\expandafter\def\csname cv@qg8b.Bs.loose_failopen.gl\endcsname{0.0}
\expandafter\def\csname cvn@qg8b.Bs.loose_failopen.gl\endcsname{0}
\expandafter\def\csname cvd@qg8b.Bs.loose_failopen.gl\endcsname{143}
\expandafter\def\csname cvlo@qg8b.Bs.loose_failopen.gl\endcsname{0.0}
\expandafter\def\csname cvhi@qg8b.Bs.loose_failopen.gl\endcsname{0.0}
\expandafter\def\csname cv@qg8b.Bs.loose_failopen.hu\endcsname{0.0}
\expandafter\def\csname cvn@qg8b.Bs.loose_failopen.hu\endcsname{0}
\expandafter\def\csname cvd@qg8b.Bs.loose_failopen.hu\endcsname{221}
\expandafter\def\csname cvlo@qg8b.Bs.loose_failopen.hu\endcsname{0.0}
\expandafter\def\csname cvhi@qg8b.Bs.loose_failopen.hu\endcsname{0.0}
\expandafter\def\csname cv@qg8b.Bs.loose_failopen.it\endcsname{0.0}
\expandafter\def\csname cvn@qg8b.Bs.loose_failopen.it\endcsname{0}
\expandafter\def\csname cvd@qg8b.Bs.loose_failopen.it\endcsname{538}
\expandafter\def\csname cvlo@qg8b.Bs.loose_failopen.it\endcsname{0.0}
\expandafter\def\csname cvhi@qg8b.Bs.loose_failopen.it\endcsname{0.0}
\expandafter\def\csname cv@qg8b.Bs.loose_failopen.ja\endcsname{0.26}
\expandafter\def\csname cvn@qg8b.Bs.loose_failopen.ja\endcsname{1}
\expandafter\def\csname cvd@qg8b.Bs.loose_failopen.ja\endcsname{386}
\expandafter\def\csname cvlo@qg8b.Bs.loose_failopen.ja\endcsname{0.0}
\expandafter\def\csname cvhi@qg8b.Bs.loose_failopen.ja\endcsname{0.99}
\expandafter\def\csname cv@qg8b.Bs.loose_failopen.macro\endcsname{0.05}
\expandafter\def\csname cv@qg8b.Bs.loose_failopen.n_equiv\endcsname{22}
\expandafter\def\csname cv@qg8b.Bs.loose_failopen.n_sig_higher\endcsname{0}
\expandafter\def\csname cv@qg8b.Bs.loose_failopen.n_sig_lower\endcsname{0}
\expandafter\def\csname cv@qg8b.Bs.loose_failopen.nl\endcsname{0.0}
\expandafter\def\csname cvn@qg8b.Bs.loose_failopen.nl\endcsname{0}
\expandafter\def\csname cvd@qg8b.Bs.loose_failopen.nl\endcsname{468}
\expandafter\def\csname cvlo@qg8b.Bs.loose_failopen.nl\endcsname{0.0}
\expandafter\def\csname cvhi@qg8b.Bs.loose_failopen.nl\endcsname{0.0}
\expandafter\def\csname cv@qg8b.Bs.loose_failopen.pl\endcsname{0.0}
\expandafter\def\csname cvn@qg8b.Bs.loose_failopen.pl\endcsname{0}
\expandafter\def\csname cvd@qg8b.Bs.loose_failopen.pl\endcsname{365}
\expandafter\def\csname cvlo@qg8b.Bs.loose_failopen.pl\endcsname{0.0}
\expandafter\def\csname cvhi@qg8b.Bs.loose_failopen.pl\endcsname{0.0}
\expandafter\def\csname cv@qg8b.Bs.loose_failopen.pooled\endcsname{0.02}
\expandafter\def\csname cvlo@qg8b.Bs.loose_failopen.pooled\endcsname{$-$0.07}
\expandafter\def\csname cvhi@qg8b.Bs.loose_failopen.pooled\endcsname{0.1}
\expandafter\def\csname cv@qg8b.Bs.loose_failopen.pooled90\endcsname{0.02}
\expandafter\def\csname cvlo@qg8b.Bs.loose_failopen.pooled90\endcsname{$-$0.06}
\expandafter\def\csname cvhi@qg8b.Bs.loose_failopen.pooled90\endcsname{0.08}
\expandafter\def\csname cv@qg8b.Bs.loose_failopen.pt-BR\endcsname{0.0}
\expandafter\def\csname cvn@qg8b.Bs.loose_failopen.pt-BR\endcsname{0}
\expandafter\def\csname cvd@qg8b.Bs.loose_failopen.pt-BR\endcsname{1{,}211}
\expandafter\def\csname cvlo@qg8b.Bs.loose_failopen.pt-BR\endcsname{0.0}
\expandafter\def\csname cvhi@qg8b.Bs.loose_failopen.pt-BR\endcsname{0.0}
\expandafter\def\csname cv@qg8b.Bs.loose_failopen.ru\endcsname{0.0}
\expandafter\def\csname cvn@qg8b.Bs.loose_failopen.ru\endcsname{0}
\expandafter\def\csname cvd@qg8b.Bs.loose_failopen.ru\endcsname{1{,}334}
\expandafter\def\csname cvlo@qg8b.Bs.loose_failopen.ru\endcsname{0.0}
\expandafter\def\csname cvhi@qg8b.Bs.loose_failopen.ru\endcsname{0.0}
\expandafter\def\csname cv@qg8b.Bs.loose_failopen.sv\endcsname{0.0}
\expandafter\def\csname cvn@qg8b.Bs.loose_failopen.sv\endcsname{0}
\expandafter\def\csname cvd@qg8b.Bs.loose_failopen.sv\endcsname{192}
\expandafter\def\csname cvlo@qg8b.Bs.loose_failopen.sv\endcsname{0.0}
\expandafter\def\csname cvhi@qg8b.Bs.loose_failopen.sv\endcsname{0.0}
\expandafter\def\csname cv@qg8b.Bs.loose_failopen.th\endcsname{0.0}
\expandafter\def\csname cvn@qg8b.Bs.loose_failopen.th\endcsname{0}
\expandafter\def\csname cvd@qg8b.Bs.loose_failopen.th\endcsname{974}
\expandafter\def\csname cvlo@qg8b.Bs.loose_failopen.th\endcsname{0.0}
\expandafter\def\csname cvhi@qg8b.Bs.loose_failopen.th\endcsname{0.0}
\expandafter\def\csname cv@qg8b.Bs.loose_failopen.total\endcsname{0.05}
\expandafter\def\csname cvn@qg8b.Bs.loose_failopen.total\endcsname{8}
\expandafter\def\csname cvd@qg8b.Bs.loose_failopen.total\endcsname{16{,}822}
\expandafter\def\csname cv@qg8b.Bs.loose_failopen.uk-UA\endcsname{0.45}
\expandafter\def\csname cvn@qg8b.Bs.loose_failopen.uk-UA\endcsname{2}
\expandafter\def\csname cvd@qg8b.Bs.loose_failopen.uk-UA\endcsname{442}
\expandafter\def\csname cvlo@qg8b.Bs.loose_failopen.uk-UA\endcsname{0.0}
\expandafter\def\csname cvhi@qg8b.Bs.loose_failopen.uk-UA\endcsname{1.1}
\expandafter\def\csname cv@qg8b.Bs.loose_failopen.vi\endcsname{0.0}
\expandafter\def\csname cvn@qg8b.Bs.loose_failopen.vi\endcsname{0}
\expandafter\def\csname cvd@qg8b.Bs.loose_failopen.vi\endcsname{293}
\expandafter\def\csname cvlo@qg8b.Bs.loose_failopen.vi\endcsname{0.0}
\expandafter\def\csname cvhi@qg8b.Bs.loose_failopen.vi\endcsname{0.0}
\expandafter\def\csname cv@qg8b.Bs.loose_failopen.zh\endcsname{0.0}
\expandafter\def\csname cvn@qg8b.Bs.loose_failopen.zh\endcsname{0}
\expandafter\def\csname cvd@qg8b.Bs.loose_failopen.zh\endcsname{1{,}133}
\expandafter\def\csname cvlo@qg8b.Bs.loose_failopen.zh\endcsname{0.0}
\expandafter\def\csname cvhi@qg8b.Bs.loose_failopen.zh\endcsname{0.0}
\expandafter\def\csname cv@qg8b.Bs.strict.ca\endcsname{0.57}
\expandafter\def\csname cvn@qg8b.Bs.strict.ca\endcsname{5}
\expandafter\def\csname cvd@qg8b.Bs.strict.ca\endcsname{879}
\expandafter\def\csname cvlo@qg8b.Bs.strict.ca\endcsname{0.1}
\expandafter\def\csname cvhi@qg8b.Bs.strict.ca\endcsname{1.2}
\expandafter\def\csname cv@qg8b.Bs.strict.cs\endcsname{0.67}
\expandafter\def\csname cvn@qg8b.Bs.strict.cs\endcsname{1}
\expandafter\def\csname cvd@qg8b.Bs.strict.cs\endcsname{150}
\expandafter\def\csname cvlo@qg8b.Bs.strict.cs\endcsname{0.0}
\expandafter\def\csname cvhi@qg8b.Bs.strict.cs\endcsname{2.2}
\expandafter\def\csname cv@qg8b.Bs.strict.d.ca\endcsname{$-$0.76}
\expandafter\def\csname cvlo@qg8b.Bs.strict.d.ca\endcsname{$-$1.5}
\expandafter\def\csname cvhi@qg8b.Bs.strict.d.ca\endcsname{0.05}
\expandafter\def\csname cv@qg8b.Bs.strict.d.cs\endcsname{$-$0.66}
\expandafter\def\csname cvlo@qg8b.Bs.strict.d.cs\endcsname{$-$1.7}
\expandafter\def\csname cvhi@qg8b.Bs.strict.d.cs\endcsname{0.91}
\expandafter\def\csname cv@qg8b.Bs.strict.d.da\endcsname{0.51}
\expandafter\def\csname cvlo@qg8b.Bs.strict.d.da\endcsname{$-$1.2}
\expandafter\def\csname cvhi@qg8b.Bs.strict.d.da\endcsname{3.8}
\expandafter\def\csname cv@qg8b.Bs.strict.d.de\endcsname{$-$0.38}
\expandafter\def\csname cvlo@qg8b.Bs.strict.d.de\endcsname{$-$1.1}
\expandafter\def\csname cvhi@qg8b.Bs.strict.d.de\endcsname{0.48}
\expandafter\def\csname cv@qg8b.Bs.strict.d.eo\endcsname{$-$0.34}
\expandafter\def\csname cvlo@qg8b.Bs.strict.d.eo\endcsname{$-$1.2}
\expandafter\def\csname cvhi@qg8b.Bs.strict.d.eo\endcsname{1.5}
\expandafter\def\csname cv@qg8b.Bs.strict.d.es\endcsname{$-$0.07}
\expandafter\def\csname cvlo@qg8b.Bs.strict.d.es\endcsname{$-$0.8}
\expandafter\def\csname cvhi@qg8b.Bs.strict.d.es\endcsname{0.74}
\expandafter\def\csname cv@qg8b.Bs.strict.d.eu\endcsname{2.8}
\expandafter\def\csname cvlo@qg8b.Bs.strict.d.eu\endcsname{0.98}
\expandafter\def\csname cvhi@qg8b.Bs.strict.d.eu\endcsname{4.6}
\expandafter\def\csname cv@qg8b.Bs.strict.d.fi\endcsname{0.55}
\expandafter\def\csname cvlo@qg8b.Bs.strict.d.fi\endcsname{$-$1.4}
\expandafter\def\csname cvhi@qg8b.Bs.strict.d.fi\endcsname{2.5}
\expandafter\def\csname cv@qg8b.Bs.strict.d.fr\endcsname{$-$0.34}
\expandafter\def\csname cvlo@qg8b.Bs.strict.d.fr\endcsname{$-$1.0}
\expandafter\def\csname cvhi@qg8b.Bs.strict.d.fr\endcsname{0.44}
\expandafter\def\csname cv@qg8b.Bs.strict.d.gl\endcsname{$-$0.63}
\expandafter\def\csname cvlo@qg8b.Bs.strict.d.gl\endcsname{$-$1.7}
\expandafter\def\csname cvhi@qg8b.Bs.strict.d.gl\endcsname{0.95}
\expandafter\def\csname cv@qg8b.Bs.strict.d.hu\endcsname{0.03}
\expandafter\def\csname cvlo@qg8b.Bs.strict.d.hu\endcsname{$-$1.6}
\expandafter\def\csname cvhi@qg8b.Bs.strict.d.hu\endcsname{2.0}
\expandafter\def\csname cv@qg8b.Bs.strict.d.it\endcsname{$-$0.4}
\expandafter\def\csname cvlo@qg8b.Bs.strict.d.it\endcsname{$-$1.4}
\expandafter\def\csname cvhi@qg8b.Bs.strict.d.it\endcsname{0.63}
\expandafter\def\csname cv@qg8b.Bs.strict.d.ja\endcsname{0.74}
\expandafter\def\csname cvlo@qg8b.Bs.strict.d.ja\endcsname{$-$0.95}
\expandafter\def\csname cvhi@qg8b.Bs.strict.d.ja\endcsname{3.3}
\expandafter\def\csname cv@qg8b.Bs.strict.d.nl\endcsname{$-$0.69}
\expandafter\def\csname cvlo@qg8b.Bs.strict.d.nl\endcsname{$-$1.4}
\expandafter\def\csname cvhi@qg8b.Bs.strict.d.nl\endcsname{0.48}
\expandafter\def\csname cv@qg8b.Bs.strict.d.pl\endcsname{$-$0.23}
\expandafter\def\csname cvlo@qg8b.Bs.strict.d.pl\endcsname{$-$1.3}
\expandafter\def\csname cvhi@qg8b.Bs.strict.d.pl\endcsname{0.98}
\expandafter\def\csname cv@qg8b.Bs.strict.d.pt-BR\endcsname{$-$0.59}
\expandafter\def\csname cvlo@qg8b.Bs.strict.d.pt-BR\endcsname{$-$1.3}
\expandafter\def\csname cvhi@qg8b.Bs.strict.d.pt-BR\endcsname{0.06}
\expandafter\def\csname cv@qg8b.Bs.strict.d.ru\endcsname{0.62}
\expandafter\def\csname cvlo@qg8b.Bs.strict.d.ru\endcsname{$-$0.34}
\expandafter\def\csname cvhi@qg8b.Bs.strict.d.ru\endcsname{1.6}
\expandafter\def\csname cv@qg8b.Bs.strict.d.sv\endcsname{$-$0.29}
\expandafter\def\csname cvlo@qg8b.Bs.strict.d.sv\endcsname{$-$1.5}
\expandafter\def\csname cvhi@qg8b.Bs.strict.d.sv\endcsname{0.73}
\expandafter\def\csname cv@qg8b.Bs.strict.d.th\endcsname{0.72}
\expandafter\def\csname cvlo@qg8b.Bs.strict.d.th\endcsname{$-$0.67}
\expandafter\def\csname cvhi@qg8b.Bs.strict.d.th\endcsname{1.6}
\expandafter\def\csname cv@qg8b.Bs.strict.d.uk-UA\endcsname{$-$0.2}
\expandafter\def\csname cvlo@qg8b.Bs.strict.d.uk-UA\endcsname{$-$1.4}
\expandafter\def\csname cvhi@qg8b.Bs.strict.d.uk-UA\endcsname{0.68}
\expandafter\def\csname cv@qg8b.Bs.strict.d.vi\endcsname{$-$0.31}
\expandafter\def\csname cvlo@qg8b.Bs.strict.d.vi\endcsname{$-$1.6}
\expandafter\def\csname cvhi@qg8b.Bs.strict.d.vi\endcsname{3.0}
\expandafter\def\csname cv@qg8b.Bs.strict.d.zh\endcsname{$-$0.8}
\expandafter\def\csname cvlo@qg8b.Bs.strict.d.zh\endcsname{$-$1.5}
\expandafter\def\csname cvhi@qg8b.Bs.strict.d.zh\endcsname{$-$0.18}
\expandafter\def\csname cv@qg8b.Bs.strict.da\endcsname{1.8}
\expandafter\def\csname cvn@qg8b.Bs.strict.da\endcsname{3}
\expandafter\def\csname cvd@qg8b.Bs.strict.da\endcsname{163}
\expandafter\def\csname cvlo@qg8b.Bs.strict.da\endcsname{0.0}
\expandafter\def\csname cvhi@qg8b.Bs.strict.da\endcsname{5.1}
\expandafter\def\csname cv@qg8b.Bs.strict.de\endcsname{0.95}
\expandafter\def\csname cvn@qg8b.Bs.strict.de\endcsname{13}
\expandafter\def\csname cvd@qg8b.Bs.strict.de\endcsname{1{,}374}
\expandafter\def\csname cvlo@qg8b.Bs.strict.de\endcsname{0.43}
\expandafter\def\csname cvhi@qg8b.Bs.strict.de\endcsname{1.7}
\expandafter\def\csname cv@qg8b.Bs.strict.en\endcsname{1.3}
\expandafter\def\csname cvn@qg8b.Bs.strict.en\endcsname{37}
\expandafter\def\csname cvd@qg8b.Bs.strict.en\endcsname{2{,}783}
\expandafter\def\csname cvlo@qg8b.Bs.strict.en\endcsname{0.86}
\expandafter\def\csname cvhi@qg8b.Bs.strict.en\endcsname{1.9}
\expandafter\def\csname cv@qg8b.Bs.strict.eo\endcsname{0.99}
\expandafter\def\csname cvn@qg8b.Bs.strict.eo\endcsname{5}
\expandafter\def\csname cvd@qg8b.Bs.strict.eo\endcsname{504}
\expandafter\def\csname cvlo@qg8b.Bs.strict.eo\endcsname{0.28}
\expandafter\def\csname cvhi@qg8b.Bs.strict.eo\endcsname{2.8}
\expandafter\def\csname cv@qg8b.Bs.strict.es\endcsname{1.3}
\expandafter\def\csname cvn@qg8b.Bs.strict.es\endcsname{18}
\expandafter\def\csname cvd@qg8b.Bs.strict.es\endcsname{1{,}424}
\expandafter\def\csname cvlo@qg8b.Bs.strict.es\endcsname{0.73}
\expandafter\def\csname cvhi@qg8b.Bs.strict.es\endcsname{1.9}
\expandafter\def\csname cv@qg8b.Bs.strict.eu\endcsname{4.1}
\expandafter\def\csname cvn@qg8b.Bs.strict.eu\endcsname{17}
\expandafter\def\csname cvd@qg8b.Bs.strict.eu\endcsname{417}
\expandafter\def\csname cvlo@qg8b.Bs.strict.eu\endcsname{2.4}
\expandafter\def\csname cvhi@qg8b.Bs.strict.eu\endcsname{5.8}
\expandafter\def\csname cv@qg8b.Bs.strict.fi\endcsname{1.9}
\expandafter\def\csname cvn@qg8b.Bs.strict.fi\endcsname{6}
\expandafter\def\csname cvd@qg8b.Bs.strict.fi\endcsname{320}
\expandafter\def\csname cvlo@qg8b.Bs.strict.fi\endcsname{0.0}
\expandafter\def\csname cvhi@qg8b.Bs.strict.fi\endcsname{3.8}
\expandafter\def\csname cv@qg8b.Bs.strict.fr\endcsname{0.99}
\expandafter\def\csname cvn@qg8b.Bs.strict.fr\endcsname{11}
\expandafter\def\csname cvd@qg8b.Bs.strict.fr\endcsname{1{,}108}
\expandafter\def\csname cvlo@qg8b.Bs.strict.fr\endcsname{0.53}
\expandafter\def\csname cvhi@qg8b.Bs.strict.fr\endcsname{1.6}
\expandafter\def\csname cv@qg8b.Bs.strict.gl\endcsname{0.70}
\expandafter\def\csname cvn@qg8b.Bs.strict.gl\endcsname{1}
\expandafter\def\csname cvd@qg8b.Bs.strict.gl\endcsname{143}
\expandafter\def\csname cvlo@qg8b.Bs.strict.gl\endcsname{0.0}
\expandafter\def\csname cvhi@qg8b.Bs.strict.gl\endcsname{2.2}
\expandafter\def\csname cv@qg8b.Bs.strict.hu\endcsname{1.4}
\expandafter\def\csname cvn@qg8b.Bs.strict.hu\endcsname{3}
\expandafter\def\csname cvd@qg8b.Bs.strict.hu\endcsname{221}
\expandafter\def\csname cvlo@qg8b.Bs.strict.hu\endcsname{0.0}
\expandafter\def\csname cvhi@qg8b.Bs.strict.hu\endcsname{3.3}
\expandafter\def\csname cv@qg8b.Bs.strict.it\endcsname{0.93}
\expandafter\def\csname cvn@qg8b.Bs.strict.it\endcsname{5}
\expandafter\def\csname cvd@qg8b.Bs.strict.it\endcsname{538}
\expandafter\def\csname cvlo@qg8b.Bs.strict.it\endcsname{0.0}
\expandafter\def\csname cvhi@qg8b.Bs.strict.it\endcsname{1.9}
\expandafter\def\csname cv@qg8b.Bs.strict.ja\endcsname{2.1}
\expandafter\def\csname cvn@qg8b.Bs.strict.ja\endcsname{8}
\expandafter\def\csname cvd@qg8b.Bs.strict.ja\endcsname{386}
\expandafter\def\csname cvlo@qg8b.Bs.strict.ja\endcsname{0.49}
\expandafter\def\csname cvhi@qg8b.Bs.strict.ja\endcsname{4.6}
\expandafter\def\csname cv@qg8b.Bs.strict.macro\endcsname{1.3}
\expandafter\def\csname cv@qg8b.Bs.strict.n_equiv\endcsname{18}
\expandafter\def\csname cv@qg8b.Bs.strict.n_sig_higher\endcsname{1}
\expandafter\def\csname cv@qg8b.Bs.strict.n_sig_lower\endcsname{0}
\expandafter\def\csname cv@qg8b.Bs.strict.nl\endcsname{0.64}
\expandafter\def\csname cvn@qg8b.Bs.strict.nl\endcsname{3}
\expandafter\def\csname cvd@qg8b.Bs.strict.nl\endcsname{468}
\expandafter\def\csname cvlo@qg8b.Bs.strict.nl\endcsname{0.0}
\expandafter\def\csname cvhi@qg8b.Bs.strict.nl\endcsname{1.8}
\expandafter\def\csname cv@qg8b.Bs.strict.pl\endcsname{1.1}
\expandafter\def\csname cvn@qg8b.Bs.strict.pl\endcsname{4}
\expandafter\def\csname cvd@qg8b.Bs.strict.pl\endcsname{365}
\expandafter\def\csname cvlo@qg8b.Bs.strict.pl\endcsname{0.26}
\expandafter\def\csname cvhi@qg8b.Bs.strict.pl\endcsname{2.2}
\expandafter\def\csname cv@qg8b.Bs.strict.pooled\endcsname{$-$0.03}
\expandafter\def\csname cvlo@qg8b.Bs.strict.pooled\endcsname{$-$0.62}
\expandafter\def\csname cvhi@qg8b.Bs.strict.pooled\endcsname{0.54}
\expandafter\def\csname cv@qg8b.Bs.strict.pooled90\endcsname{$-$0.03}
\expandafter\def\csname cvlo@qg8b.Bs.strict.pooled90\endcsname{$-$0.52}
\expandafter\def\csname cvhi@qg8b.Bs.strict.pooled90\endcsname{0.45}
\expandafter\def\csname cv@qg8b.Bs.strict.pt-BR\endcsname{0.74}
\expandafter\def\csname cvn@qg8b.Bs.strict.pt-BR\endcsname{9}
\expandafter\def\csname cvd@qg8b.Bs.strict.pt-BR\endcsname{1{,}211}
\expandafter\def\csname cvlo@qg8b.Bs.strict.pt-BR\endcsname{0.2}
\expandafter\def\csname cvhi@qg8b.Bs.strict.pt-BR\endcsname{1.2}
\expandafter\def\csname cv@qg8b.Bs.strict.ru\endcsname{1.9}
\expandafter\def\csname cvn@qg8b.Bs.strict.ru\endcsname{26}
\expandafter\def\csname cvd@qg8b.Bs.strict.ru\endcsname{1{,}334}
\expandafter\def\csname cvlo@qg8b.Bs.strict.ru\endcsname{1.2}
\expandafter\def\csname cvhi@qg8b.Bs.strict.ru\endcsname{2.8}
\expandafter\def\csname cv@qg8b.Bs.strict.sv\endcsname{1.0}
\expandafter\def\csname cvn@qg8b.Bs.strict.sv\endcsname{2}
\expandafter\def\csname cvd@qg8b.Bs.strict.sv\endcsname{192}
\expandafter\def\csname cvlo@qg8b.Bs.strict.sv\endcsname{0.0}
\expandafter\def\csname cvhi@qg8b.Bs.strict.sv\endcsname{1.9}
\expandafter\def\csname cv@qg8b.Bs.strict.th\endcsname{2.1}
\expandafter\def\csname cvn@qg8b.Bs.strict.th\endcsname{20}
\expandafter\def\csname cvd@qg8b.Bs.strict.th\endcsname{974}
\expandafter\def\csname cvlo@qg8b.Bs.strict.th\endcsname{0.79}
\expandafter\def\csname cvhi@qg8b.Bs.strict.th\endcsname{2.7}
\expandafter\def\csname cv@qg8b.Bs.strict.total\endcsname{1.3}
\expandafter\def\csname cvn@qg8b.Bs.strict.total\endcsname{211}
\expandafter\def\csname cvd@qg8b.Bs.strict.total\endcsname{16{,}822}
\expandafter\def\csname cv@qg8b.Bs.strict.uk-UA\endcsname{1.1}
\expandafter\def\csname cvn@qg8b.Bs.strict.uk-UA\endcsname{5}
\expandafter\def\csname cvd@qg8b.Bs.strict.uk-UA\endcsname{442}
\expandafter\def\csname cvlo@qg8b.Bs.strict.uk-UA\endcsname{0.0}
\expandafter\def\csname cvhi@qg8b.Bs.strict.uk-UA\endcsname{1.9}
\expandafter\def\csname cv@qg8b.Bs.strict.vi\endcsname{1.0}
\expandafter\def\csname cvn@qg8b.Bs.strict.vi\endcsname{3}
\expandafter\def\csname cvd@qg8b.Bs.strict.vi\endcsname{293}
\expandafter\def\csname cvlo@qg8b.Bs.strict.vi\endcsname{0.0}
\expandafter\def\csname cvhi@qg8b.Bs.strict.vi\endcsname{4.3}
\expandafter\def\csname cv@qg8b.Bs.strict.zh\endcsname{0.53}
\expandafter\def\csname cvn@qg8b.Bs.strict.zh\endcsname{6}
\expandafter\def\csname cvd@qg8b.Bs.strict.zh\endcsname{1{,}133}
\expandafter\def\csname cvlo@qg8b.Bs.strict.zh\endcsname{0.12}
\expandafter\def\csname cvhi@qg8b.Bs.strict.zh\endcsname{0.92}
\expandafter\def\csname cv@qg8b.Bs.strict_failopen.ca\endcsname{0.57}
\expandafter\def\csname cvn@qg8b.Bs.strict_failopen.ca\endcsname{5}
\expandafter\def\csname cvd@qg8b.Bs.strict_failopen.ca\endcsname{879}
\expandafter\def\csname cvlo@qg8b.Bs.strict_failopen.ca\endcsname{0.1}
\expandafter\def\csname cvhi@qg8b.Bs.strict_failopen.ca\endcsname{1.2}
\expandafter\def\csname cv@qg8b.Bs.strict_failopen.cs\endcsname{0.67}
\expandafter\def\csname cvn@qg8b.Bs.strict_failopen.cs\endcsname{1}
\expandafter\def\csname cvd@qg8b.Bs.strict_failopen.cs\endcsname{150}
\expandafter\def\csname cvlo@qg8b.Bs.strict_failopen.cs\endcsname{0.0}
\expandafter\def\csname cvhi@qg8b.Bs.strict_failopen.cs\endcsname{2.2}
\expandafter\def\csname cv@qg8b.Bs.strict_failopen.d.ca\endcsname{$-$0.76}
\expandafter\def\csname cvlo@qg8b.Bs.strict_failopen.d.ca\endcsname{$-$1.5}
\expandafter\def\csname cvhi@qg8b.Bs.strict_failopen.d.ca\endcsname{0.05}
\expandafter\def\csname cv@qg8b.Bs.strict_failopen.d.cs\endcsname{$-$0.66}
\expandafter\def\csname cvlo@qg8b.Bs.strict_failopen.d.cs\endcsname{$-$1.7}
\expandafter\def\csname cvhi@qg8b.Bs.strict_failopen.d.cs\endcsname{0.91}
\expandafter\def\csname cv@qg8b.Bs.strict_failopen.d.da\endcsname{0.51}
\expandafter\def\csname cvlo@qg8b.Bs.strict_failopen.d.da\endcsname{$-$1.2}
\expandafter\def\csname cvhi@qg8b.Bs.strict_failopen.d.da\endcsname{3.8}
\expandafter\def\csname cv@qg8b.Bs.strict_failopen.d.de\endcsname{$-$0.38}
\expandafter\def\csname cvlo@qg8b.Bs.strict_failopen.d.de\endcsname{$-$1.1}
\expandafter\def\csname cvhi@qg8b.Bs.strict_failopen.d.de\endcsname{0.48}
\expandafter\def\csname cv@qg8b.Bs.strict_failopen.d.eo\endcsname{$-$0.34}
\expandafter\def\csname cvlo@qg8b.Bs.strict_failopen.d.eo\endcsname{$-$1.2}
\expandafter\def\csname cvhi@qg8b.Bs.strict_failopen.d.eo\endcsname{1.5}
\expandafter\def\csname cv@qg8b.Bs.strict_failopen.d.es\endcsname{$-$0.07}
\expandafter\def\csname cvlo@qg8b.Bs.strict_failopen.d.es\endcsname{$-$0.8}
\expandafter\def\csname cvhi@qg8b.Bs.strict_failopen.d.es\endcsname{0.74}
\expandafter\def\csname cv@qg8b.Bs.strict_failopen.d.eu\endcsname{2.8}
\expandafter\def\csname cvlo@qg8b.Bs.strict_failopen.d.eu\endcsname{0.98}
\expandafter\def\csname cvhi@qg8b.Bs.strict_failopen.d.eu\endcsname{4.6}
\expandafter\def\csname cv@qg8b.Bs.strict_failopen.d.fi\endcsname{0.55}
\expandafter\def\csname cvlo@qg8b.Bs.strict_failopen.d.fi\endcsname{$-$1.4}
\expandafter\def\csname cvhi@qg8b.Bs.strict_failopen.d.fi\endcsname{2.5}
\expandafter\def\csname cv@qg8b.Bs.strict_failopen.d.fr\endcsname{$-$0.34}
\expandafter\def\csname cvlo@qg8b.Bs.strict_failopen.d.fr\endcsname{$-$1.0}
\expandafter\def\csname cvhi@qg8b.Bs.strict_failopen.d.fr\endcsname{0.44}
\expandafter\def\csname cv@qg8b.Bs.strict_failopen.d.gl\endcsname{$-$0.63}
\expandafter\def\csname cvlo@qg8b.Bs.strict_failopen.d.gl\endcsname{$-$1.7}
\expandafter\def\csname cvhi@qg8b.Bs.strict_failopen.d.gl\endcsname{0.95}
\expandafter\def\csname cv@qg8b.Bs.strict_failopen.d.hu\endcsname{0.03}
\expandafter\def\csname cvlo@qg8b.Bs.strict_failopen.d.hu\endcsname{$-$1.6}
\expandafter\def\csname cvhi@qg8b.Bs.strict_failopen.d.hu\endcsname{2.0}
\expandafter\def\csname cv@qg8b.Bs.strict_failopen.d.it\endcsname{$-$0.4}
\expandafter\def\csname cvlo@qg8b.Bs.strict_failopen.d.it\endcsname{$-$1.4}
\expandafter\def\csname cvhi@qg8b.Bs.strict_failopen.d.it\endcsname{0.63}
\expandafter\def\csname cv@qg8b.Bs.strict_failopen.d.ja\endcsname{0.74}
\expandafter\def\csname cvlo@qg8b.Bs.strict_failopen.d.ja\endcsname{$-$0.95}
\expandafter\def\csname cvhi@qg8b.Bs.strict_failopen.d.ja\endcsname{3.3}
\expandafter\def\csname cv@qg8b.Bs.strict_failopen.d.nl\endcsname{$-$0.69}
\expandafter\def\csname cvlo@qg8b.Bs.strict_failopen.d.nl\endcsname{$-$1.4}
\expandafter\def\csname cvhi@qg8b.Bs.strict_failopen.d.nl\endcsname{0.48}
\expandafter\def\csname cv@qg8b.Bs.strict_failopen.d.pl\endcsname{$-$0.23}
\expandafter\def\csname cvlo@qg8b.Bs.strict_failopen.d.pl\endcsname{$-$1.3}
\expandafter\def\csname cvhi@qg8b.Bs.strict_failopen.d.pl\endcsname{0.98}
\expandafter\def\csname cv@qg8b.Bs.strict_failopen.d.pt-BR\endcsname{$-$0.59}
\expandafter\def\csname cvlo@qg8b.Bs.strict_failopen.d.pt-BR\endcsname{$-$1.3}
\expandafter\def\csname cvhi@qg8b.Bs.strict_failopen.d.pt-BR\endcsname{0.06}
\expandafter\def\csname cv@qg8b.Bs.strict_failopen.d.ru\endcsname{0.62}
\expandafter\def\csname cvlo@qg8b.Bs.strict_failopen.d.ru\endcsname{$-$0.34}
\expandafter\def\csname cvhi@qg8b.Bs.strict_failopen.d.ru\endcsname{1.6}
\expandafter\def\csname cv@qg8b.Bs.strict_failopen.d.sv\endcsname{$-$0.29}
\expandafter\def\csname cvlo@qg8b.Bs.strict_failopen.d.sv\endcsname{$-$1.5}
\expandafter\def\csname cvhi@qg8b.Bs.strict_failopen.d.sv\endcsname{0.73}
\expandafter\def\csname cv@qg8b.Bs.strict_failopen.d.th\endcsname{0.72}
\expandafter\def\csname cvlo@qg8b.Bs.strict_failopen.d.th\endcsname{$-$0.67}
\expandafter\def\csname cvhi@qg8b.Bs.strict_failopen.d.th\endcsname{1.6}
\expandafter\def\csname cv@qg8b.Bs.strict_failopen.d.uk-UA\endcsname{$-$0.2}
\expandafter\def\csname cvlo@qg8b.Bs.strict_failopen.d.uk-UA\endcsname{$-$1.4}
\expandafter\def\csname cvhi@qg8b.Bs.strict_failopen.d.uk-UA\endcsname{0.68}
\expandafter\def\csname cv@qg8b.Bs.strict_failopen.d.vi\endcsname{$-$0.31}
\expandafter\def\csname cvlo@qg8b.Bs.strict_failopen.d.vi\endcsname{$-$1.6}
\expandafter\def\csname cvhi@qg8b.Bs.strict_failopen.d.vi\endcsname{3.0}
\expandafter\def\csname cv@qg8b.Bs.strict_failopen.d.zh\endcsname{$-$0.8}
\expandafter\def\csname cvlo@qg8b.Bs.strict_failopen.d.zh\endcsname{$-$1.5}
\expandafter\def\csname cvhi@qg8b.Bs.strict_failopen.d.zh\endcsname{$-$0.18}
\expandafter\def\csname cv@qg8b.Bs.strict_failopen.da\endcsname{1.8}
\expandafter\def\csname cvn@qg8b.Bs.strict_failopen.da\endcsname{3}
\expandafter\def\csname cvd@qg8b.Bs.strict_failopen.da\endcsname{163}
\expandafter\def\csname cvlo@qg8b.Bs.strict_failopen.da\endcsname{0.0}
\expandafter\def\csname cvhi@qg8b.Bs.strict_failopen.da\endcsname{5.1}
\expandafter\def\csname cv@qg8b.Bs.strict_failopen.de\endcsname{0.95}
\expandafter\def\csname cvn@qg8b.Bs.strict_failopen.de\endcsname{13}
\expandafter\def\csname cvd@qg8b.Bs.strict_failopen.de\endcsname{1{,}374}
\expandafter\def\csname cvlo@qg8b.Bs.strict_failopen.de\endcsname{0.43}
\expandafter\def\csname cvhi@qg8b.Bs.strict_failopen.de\endcsname{1.7}
\expandafter\def\csname cv@qg8b.Bs.strict_failopen.en\endcsname{1.3}
\expandafter\def\csname cvn@qg8b.Bs.strict_failopen.en\endcsname{37}
\expandafter\def\csname cvd@qg8b.Bs.strict_failopen.en\endcsname{2{,}783}
\expandafter\def\csname cvlo@qg8b.Bs.strict_failopen.en\endcsname{0.86}
\expandafter\def\csname cvhi@qg8b.Bs.strict_failopen.en\endcsname{1.9}
\expandafter\def\csname cv@qg8b.Bs.strict_failopen.eo\endcsname{0.99}
\expandafter\def\csname cvn@qg8b.Bs.strict_failopen.eo\endcsname{5}
\expandafter\def\csname cvd@qg8b.Bs.strict_failopen.eo\endcsname{504}
\expandafter\def\csname cvlo@qg8b.Bs.strict_failopen.eo\endcsname{0.28}
\expandafter\def\csname cvhi@qg8b.Bs.strict_failopen.eo\endcsname{2.8}
\expandafter\def\csname cv@qg8b.Bs.strict_failopen.es\endcsname{1.3}
\expandafter\def\csname cvn@qg8b.Bs.strict_failopen.es\endcsname{18}
\expandafter\def\csname cvd@qg8b.Bs.strict_failopen.es\endcsname{1{,}424}
\expandafter\def\csname cvlo@qg8b.Bs.strict_failopen.es\endcsname{0.73}
\expandafter\def\csname cvhi@qg8b.Bs.strict_failopen.es\endcsname{1.9}
\expandafter\def\csname cv@qg8b.Bs.strict_failopen.eu\endcsname{4.1}
\expandafter\def\csname cvn@qg8b.Bs.strict_failopen.eu\endcsname{17}
\expandafter\def\csname cvd@qg8b.Bs.strict_failopen.eu\endcsname{417}
\expandafter\def\csname cvlo@qg8b.Bs.strict_failopen.eu\endcsname{2.4}
\expandafter\def\csname cvhi@qg8b.Bs.strict_failopen.eu\endcsname{5.8}
\expandafter\def\csname cv@qg8b.Bs.strict_failopen.fi\endcsname{1.9}
\expandafter\def\csname cvn@qg8b.Bs.strict_failopen.fi\endcsname{6}
\expandafter\def\csname cvd@qg8b.Bs.strict_failopen.fi\endcsname{320}
\expandafter\def\csname cvlo@qg8b.Bs.strict_failopen.fi\endcsname{0.0}
\expandafter\def\csname cvhi@qg8b.Bs.strict_failopen.fi\endcsname{3.8}
\expandafter\def\csname cv@qg8b.Bs.strict_failopen.fr\endcsname{0.99}
\expandafter\def\csname cvn@qg8b.Bs.strict_failopen.fr\endcsname{11}
\expandafter\def\csname cvd@qg8b.Bs.strict_failopen.fr\endcsname{1{,}108}
\expandafter\def\csname cvlo@qg8b.Bs.strict_failopen.fr\endcsname{0.53}
\expandafter\def\csname cvhi@qg8b.Bs.strict_failopen.fr\endcsname{1.6}
\expandafter\def\csname cv@qg8b.Bs.strict_failopen.gl\endcsname{0.70}
\expandafter\def\csname cvn@qg8b.Bs.strict_failopen.gl\endcsname{1}
\expandafter\def\csname cvd@qg8b.Bs.strict_failopen.gl\endcsname{143}
\expandafter\def\csname cvlo@qg8b.Bs.strict_failopen.gl\endcsname{0.0}
\expandafter\def\csname cvhi@qg8b.Bs.strict_failopen.gl\endcsname{2.2}
\expandafter\def\csname cv@qg8b.Bs.strict_failopen.hu\endcsname{1.4}
\expandafter\def\csname cvn@qg8b.Bs.strict_failopen.hu\endcsname{3}
\expandafter\def\csname cvd@qg8b.Bs.strict_failopen.hu\endcsname{221}
\expandafter\def\csname cvlo@qg8b.Bs.strict_failopen.hu\endcsname{0.0}
\expandafter\def\csname cvhi@qg8b.Bs.strict_failopen.hu\endcsname{3.3}
\expandafter\def\csname cv@qg8b.Bs.strict_failopen.it\endcsname{0.93}
\expandafter\def\csname cvn@qg8b.Bs.strict_failopen.it\endcsname{5}
\expandafter\def\csname cvd@qg8b.Bs.strict_failopen.it\endcsname{538}
\expandafter\def\csname cvlo@qg8b.Bs.strict_failopen.it\endcsname{0.0}
\expandafter\def\csname cvhi@qg8b.Bs.strict_failopen.it\endcsname{1.9}
\expandafter\def\csname cv@qg8b.Bs.strict_failopen.ja\endcsname{2.1}
\expandafter\def\csname cvn@qg8b.Bs.strict_failopen.ja\endcsname{8}
\expandafter\def\csname cvd@qg8b.Bs.strict_failopen.ja\endcsname{386}
\expandafter\def\csname cvlo@qg8b.Bs.strict_failopen.ja\endcsname{0.49}
\expandafter\def\csname cvhi@qg8b.Bs.strict_failopen.ja\endcsname{4.6}
\expandafter\def\csname cv@qg8b.Bs.strict_failopen.macro\endcsname{1.3}
\expandafter\def\csname cv@qg8b.Bs.strict_failopen.n_equiv\endcsname{18}
\expandafter\def\csname cv@qg8b.Bs.strict_failopen.n_sig_higher\endcsname{1}
\expandafter\def\csname cv@qg8b.Bs.strict_failopen.n_sig_lower\endcsname{0}
\expandafter\def\csname cv@qg8b.Bs.strict_failopen.nl\endcsname{0.64}
\expandafter\def\csname cvn@qg8b.Bs.strict_failopen.nl\endcsname{3}
\expandafter\def\csname cvd@qg8b.Bs.strict_failopen.nl\endcsname{468}
\expandafter\def\csname cvlo@qg8b.Bs.strict_failopen.nl\endcsname{0.0}
\expandafter\def\csname cvhi@qg8b.Bs.strict_failopen.nl\endcsname{1.8}
\expandafter\def\csname cv@qg8b.Bs.strict_failopen.pl\endcsname{1.1}
\expandafter\def\csname cvn@qg8b.Bs.strict_failopen.pl\endcsname{4}
\expandafter\def\csname cvd@qg8b.Bs.strict_failopen.pl\endcsname{365}
\expandafter\def\csname cvlo@qg8b.Bs.strict_failopen.pl\endcsname{0.26}
\expandafter\def\csname cvhi@qg8b.Bs.strict_failopen.pl\endcsname{2.2}
\expandafter\def\csname cv@qg8b.Bs.strict_failopen.pooled\endcsname{$-$0.03}
\expandafter\def\csname cvlo@qg8b.Bs.strict_failopen.pooled\endcsname{$-$0.62}
\expandafter\def\csname cvhi@qg8b.Bs.strict_failopen.pooled\endcsname{0.54}
\expandafter\def\csname cv@qg8b.Bs.strict_failopen.pooled90\endcsname{$-$0.03}
\expandafter\def\csname cvlo@qg8b.Bs.strict_failopen.pooled90\endcsname{$-$0.52}
\expandafter\def\csname cvhi@qg8b.Bs.strict_failopen.pooled90\endcsname{0.45}
\expandafter\def\csname cv@qg8b.Bs.strict_failopen.pt-BR\endcsname{0.74}
\expandafter\def\csname cvn@qg8b.Bs.strict_failopen.pt-BR\endcsname{9}
\expandafter\def\csname cvd@qg8b.Bs.strict_failopen.pt-BR\endcsname{1{,}211}
\expandafter\def\csname cvlo@qg8b.Bs.strict_failopen.pt-BR\endcsname{0.2}
\expandafter\def\csname cvhi@qg8b.Bs.strict_failopen.pt-BR\endcsname{1.2}
\expandafter\def\csname cv@qg8b.Bs.strict_failopen.ru\endcsname{1.9}
\expandafter\def\csname cvn@qg8b.Bs.strict_failopen.ru\endcsname{26}
\expandafter\def\csname cvd@qg8b.Bs.strict_failopen.ru\endcsname{1{,}334}
\expandafter\def\csname cvlo@qg8b.Bs.strict_failopen.ru\endcsname{1.2}
\expandafter\def\csname cvhi@qg8b.Bs.strict_failopen.ru\endcsname{2.8}
\expandafter\def\csname cv@qg8b.Bs.strict_failopen.sv\endcsname{1.0}
\expandafter\def\csname cvn@qg8b.Bs.strict_failopen.sv\endcsname{2}
\expandafter\def\csname cvd@qg8b.Bs.strict_failopen.sv\endcsname{192}
\expandafter\def\csname cvlo@qg8b.Bs.strict_failopen.sv\endcsname{0.0}
\expandafter\def\csname cvhi@qg8b.Bs.strict_failopen.sv\endcsname{1.9}
\expandafter\def\csname cv@qg8b.Bs.strict_failopen.th\endcsname{2.1}
\expandafter\def\csname cvn@qg8b.Bs.strict_failopen.th\endcsname{20}
\expandafter\def\csname cvd@qg8b.Bs.strict_failopen.th\endcsname{974}
\expandafter\def\csname cvlo@qg8b.Bs.strict_failopen.th\endcsname{0.79}
\expandafter\def\csname cvhi@qg8b.Bs.strict_failopen.th\endcsname{2.7}
\expandafter\def\csname cv@qg8b.Bs.strict_failopen.total\endcsname{1.3}
\expandafter\def\csname cvn@qg8b.Bs.strict_failopen.total\endcsname{211}
\expandafter\def\csname cvd@qg8b.Bs.strict_failopen.total\endcsname{16{,}822}
\expandafter\def\csname cv@qg8b.Bs.strict_failopen.uk-UA\endcsname{1.1}
\expandafter\def\csname cvn@qg8b.Bs.strict_failopen.uk-UA\endcsname{5}
\expandafter\def\csname cvd@qg8b.Bs.strict_failopen.uk-UA\endcsname{442}
\expandafter\def\csname cvlo@qg8b.Bs.strict_failopen.uk-UA\endcsname{0.0}
\expandafter\def\csname cvhi@qg8b.Bs.strict_failopen.uk-UA\endcsname{1.9}
\expandafter\def\csname cv@qg8b.Bs.strict_failopen.vi\endcsname{1.0}
\expandafter\def\csname cvn@qg8b.Bs.strict_failopen.vi\endcsname{3}
\expandafter\def\csname cvd@qg8b.Bs.strict_failopen.vi\endcsname{293}
\expandafter\def\csname cvlo@qg8b.Bs.strict_failopen.vi\endcsname{0.0}
\expandafter\def\csname cvhi@qg8b.Bs.strict_failopen.vi\endcsname{4.3}
\expandafter\def\csname cv@qg8b.Bs.strict_failopen.zh\endcsname{0.53}
\expandafter\def\csname cvn@qg8b.Bs.strict_failopen.zh\endcsname{6}
\expandafter\def\csname cvd@qg8b.Bs.strict_failopen.zh\endcsname{1{,}133}
\expandafter\def\csname cvlo@qg8b.Bs.strict_failopen.zh\endcsname{0.12}
\expandafter\def\csname cvhi@qg8b.Bs.strict_failopen.zh\endcsname{0.92}
\expandafter\def\csname cv@qg8b.H.defer.ca\endcsname{1.2}
\expandafter\def\csname cvn@qg8b.H.defer.ca\endcsname{11}
\expandafter\def\csname cvd@qg8b.H.defer.ca\endcsname{912}
\expandafter\def\csname cvlo@qg8b.H.defer.ca\endcsname{0.5}
\expandafter\def\csname cvhi@qg8b.H.defer.ca\endcsname{2.0}
\expandafter\def\csname cv@qg8b.H.defer.cs\endcsname{0.65}
\expandafter\def\csname cvn@qg8b.H.defer.cs\endcsname{1}
\expandafter\def\csname cvd@qg8b.H.defer.cs\endcsname{153}
\expandafter\def\csname cvlo@qg8b.H.defer.cs\endcsname{0.0}
\expandafter\def\csname cvhi@qg8b.H.defer.cs\endcsname{2.0}
\expandafter\def\csname cv@qg8b.H.defer.d.ca\endcsname{$-$1.7}
\expandafter\def\csname cvlo@qg8b.H.defer.d.ca\endcsname{$-$2.7}
\expandafter\def\csname cvhi@qg8b.H.defer.d.ca\endcsname{$-$0.69}
\expandafter\def\csname cv@qg8b.H.defer.d.cs\endcsname{$-$2.3}
\expandafter\def\csname cvlo@qg8b.H.defer.d.cs\endcsname{$-$3.5}
\expandafter\def\csname cvhi@qg8b.H.defer.d.cs\endcsname{$-$0.76}
\expandafter\def\csname cv@qg8b.H.defer.d.da\endcsname{0.01}
\expandafter\def\csname cvlo@qg8b.H.defer.d.da\endcsname{$-$2.4}
\expandafter\def\csname cvhi@qg8b.H.defer.d.da\endcsname{4.3}
\expandafter\def\csname cv@qg8b.H.defer.d.de\endcsname{$-$0.41}
\expandafter\def\csname cvlo@qg8b.H.defer.d.de\endcsname{$-$1.6}
\expandafter\def\csname cvhi@qg8b.H.defer.d.de\endcsname{1.1}
\expandafter\def\csname cv@qg8b.H.defer.d.eo\endcsname{0.21}
\expandafter\def\csname cvlo@qg8b.H.defer.d.eo\endcsname{$-$1.7}
\expandafter\def\csname cvhi@qg8b.H.defer.d.eo\endcsname{3.4}
\expandafter\def\csname cv@qg8b.H.defer.d.es\endcsname{$-$1.2}
\expandafter\def\csname cvlo@qg8b.H.defer.d.es\endcsname{$-$2.1}
\expandafter\def\csname cvhi@qg8b.H.defer.d.es\endcsname{$-$0.23}
\expandafter\def\csname cv@qg8b.H.defer.d.eu\endcsname{1.6}
\expandafter\def\csname cvlo@qg8b.H.defer.d.eu\endcsname{$-$0.45}
\expandafter\def\csname cvhi@qg8b.H.defer.d.eu\endcsname{3.5}
\expandafter\def\csname cv@qg8b.H.defer.d.fi\endcsname{0.56}
\expandafter\def\csname cvlo@qg8b.H.defer.d.fi\endcsname{$-$1.8}
\expandafter\def\csname cvhi@qg8b.H.defer.d.fi\endcsname{5.1}
\expandafter\def\csname cv@qg8b.H.defer.d.fr\endcsname{$-$0.29}
\expandafter\def\csname cvlo@qg8b.H.defer.d.fr\endcsname{$-$1.4}
\expandafter\def\csname cvhi@qg8b.H.defer.d.fr\endcsname{0.79}
\expandafter\def\csname cv@qg8b.H.defer.d.gl\endcsname{$-$0.95}
\expandafter\def\csname cvlo@qg8b.H.defer.d.gl\endcsname{$-$3.5}
\expandafter\def\csname cvhi@qg8b.H.defer.d.gl\endcsname{3.3}
\expandafter\def\csname cv@qg8b.H.defer.d.hu\endcsname{0.73}
\expandafter\def\csname cvlo@qg8b.H.defer.d.hu\endcsname{$-$2.4}
\expandafter\def\csname cvhi@qg8b.H.defer.d.hu\endcsname{3.2}
\expandafter\def\csname cv@qg8b.H.defer.d.it\endcsname{$-$1.2}
\expandafter\def\csname cvlo@qg8b.H.defer.d.it\endcsname{$-$2.6}
\expandafter\def\csname cvhi@qg8b.H.defer.d.it\endcsname{0.13}
\expandafter\def\csname cv@qg8b.H.defer.d.ja\endcsname{0.48}
\expandafter\def\csname cvlo@qg8b.H.defer.d.ja\endcsname{$-$2.0}
\expandafter\def\csname cvhi@qg8b.H.defer.d.ja\endcsname{2.9}
\expandafter\def\csname cv@qg8b.H.defer.d.nl\endcsname{$-$1.1}
\expandafter\def\csname cvlo@qg8b.H.defer.d.nl\endcsname{$-$2.7}
\expandafter\def\csname cvhi@qg8b.H.defer.d.nl\endcsname{2.0}
\expandafter\def\csname cv@qg8b.H.defer.d.pl\endcsname{0.11}
\expandafter\def\csname cvlo@qg8b.H.defer.d.pl\endcsname{$-$2.2}
\expandafter\def\csname cvhi@qg8b.H.defer.d.pl\endcsname{3.2}
\expandafter\def\csname cv@qg8b.H.defer.d.pt-BR\endcsname{$-$0.85}
\expandafter\def\csname cvlo@qg8b.H.defer.d.pt-BR\endcsname{$-$2.0}
\expandafter\def\csname cvhi@qg8b.H.defer.d.pt-BR\endcsname{0.29}
\expandafter\def\csname cv@qg8b.H.defer.d.ru\endcsname{2.0}
\expandafter\def\csname cvlo@qg8b.H.defer.d.ru\endcsname{0.21}
\expandafter\def\csname cvhi@qg8b.H.defer.d.ru\endcsname{3.8}
\expandafter\def\csname cv@qg8b.H.defer.d.sv\endcsname{0.37}
\expandafter\def\csname cvlo@qg8b.H.defer.d.sv\endcsname{$-$1.6}
\expandafter\def\csname cvhi@qg8b.H.defer.d.sv\endcsname{2.5}
\expandafter\def\csname cv@qg8b.H.defer.d.th\endcsname{1.2}
\expandafter\def\csname cvlo@qg8b.H.defer.d.th\endcsname{$-$1.1}
\expandafter\def\csname cvhi@qg8b.H.defer.d.th\endcsname{2.8}
\expandafter\def\csname cv@qg8b.H.defer.d.uk-UA\endcsname{$-$1.0}
\expandafter\def\csname cvlo@qg8b.H.defer.d.uk-UA\endcsname{$-$2.8}
\expandafter\def\csname cvhi@qg8b.H.defer.d.uk-UA\endcsname{0.36}
\expandafter\def\csname cv@qg8b.H.defer.d.vi\endcsname{1.3}
\expandafter\def\csname cvlo@qg8b.H.defer.d.vi\endcsname{$-$1.2}
\expandafter\def\csname cvhi@qg8b.H.defer.d.vi\endcsname{4.5}
\expandafter\def\csname cv@qg8b.H.defer.d.zh\endcsname{0.44}
\expandafter\def\csname cvlo@qg8b.H.defer.d.zh\endcsname{$-$1.7}
\expandafter\def\csname cvhi@qg8b.H.defer.d.zh\endcsname{2.8}
\expandafter\def\csname cv@qg8b.H.defer.da\endcsname{2.9}
\expandafter\def\csname cvn@qg8b.H.defer.da\endcsname{5}
\expandafter\def\csname cvd@qg8b.H.defer.da\endcsname{170}
\expandafter\def\csname cvlo@qg8b.H.defer.da\endcsname{0.66}
\expandafter\def\csname cvhi@qg8b.H.defer.da\endcsname{7.3}
\expandafter\def\csname cv@qg8b.H.defer.de\endcsname{2.5}
\expandafter\def\csname cvn@qg8b.H.defer.de\endcsname{37}
\expandafter\def\csname cvd@qg8b.H.defer.de\endcsname{1{,}467}
\expandafter\def\csname cvlo@qg8b.H.defer.de\endcsname{1.5}
\expandafter\def\csname cvhi@qg8b.H.defer.de\endcsname{3.8}
\expandafter\def\csname cv@qg8b.H.defer.en\endcsname{2.9}
\expandafter\def\csname cvn@qg8b.H.defer.en\endcsname{88}
\expandafter\def\csname cvd@qg8b.H.defer.en\endcsname{3{,}000}
\expandafter\def\csname cvlo@qg8b.H.defer.en\endcsname{2.3}
\expandafter\def\csname cvhi@qg8b.H.defer.en\endcsname{3.6}
\expandafter\def\csname cv@qg8b.H.defer.eo\endcsname{3.1}
\expandafter\def\csname cvn@qg8b.H.defer.eo\endcsname{17}
\expandafter\def\csname cvd@qg8b.H.defer.eo\endcsname{541}
\expandafter\def\csname cvlo@qg8b.H.defer.eo\endcsname{1.4}
\expandafter\def\csname cvhi@qg8b.H.defer.eo\endcsname{6.3}
\expandafter\def\csname cv@qg8b.H.defer.es\endcsname{1.7}
\expandafter\def\csname cvn@qg8b.H.defer.es\endcsname{26}
\expandafter\def\csname cvd@qg8b.H.defer.es\endcsname{1{,}500}
\expandafter\def\csname cvlo@qg8b.H.defer.es\endcsname{1.1}
\expandafter\def\csname cvhi@qg8b.H.defer.es\endcsname{2.4}
\expandafter\def\csname cv@qg8b.H.defer.eu\endcsname{4.5}
\expandafter\def\csname cvn@qg8b.H.defer.eu\endcsname{20}
\expandafter\def\csname cvd@qg8b.H.defer.eu\endcsname{440}
\expandafter\def\csname cvlo@qg8b.H.defer.eu\endcsname{2.6}
\expandafter\def\csname cvhi@qg8b.H.defer.eu\endcsname{6.3}
\expandafter\def\csname cv@qg8b.H.defer.fi\endcsname{3.5}
\expandafter\def\csname cvn@qg8b.H.defer.fi\endcsname{12}
\expandafter\def\csname cvd@qg8b.H.defer.fi\endcsname{344}
\expandafter\def\csname cvlo@qg8b.H.defer.fi\endcsname{1.3}
\expandafter\def\csname cvhi@qg8b.H.defer.fi\endcsname{7.9}
\expandafter\def\csname cv@qg8b.H.defer.fr\endcsname{2.6}
\expandafter\def\csname cvn@qg8b.H.defer.fr\endcsname{32}
\expandafter\def\csname cvd@qg8b.H.defer.fr\endcsname{1{,}211}
\expandafter\def\csname cvlo@qg8b.H.defer.fr\endcsname{1.8}
\expandafter\def\csname cvhi@qg8b.H.defer.fr\endcsname{3.5}
\expandafter\def\csname cv@qg8b.H.defer.gl\endcsname{2.0}
\expandafter\def\csname cvn@qg8b.H.defer.gl\endcsname{3}
\expandafter\def\csname cvd@qg8b.H.defer.gl\endcsname{151}
\expandafter\def\csname cvlo@qg8b.H.defer.gl\endcsname{0.0}
\expandafter\def\csname cvhi@qg8b.H.defer.gl\endcsname{6.1}
\expandafter\def\csname cv@qg8b.H.defer.hu\endcsname{3.7}
\expandafter\def\csname cvn@qg8b.H.defer.hu\endcsname{9}
\expandafter\def\csname cvd@qg8b.H.defer.hu\endcsname{246}
\expandafter\def\csname cvlo@qg8b.H.defer.hu\endcsname{0.65}
\expandafter\def\csname cvhi@qg8b.H.defer.hu\endcsname{6.0}
\expandafter\def\csname cv@qg8b.H.defer.it\endcsname{1.7}
\expandafter\def\csname cvn@qg8b.H.defer.it\endcsname{10}
\expandafter\def\csname cvd@qg8b.H.defer.it\endcsname{580}
\expandafter\def\csname cvlo@qg8b.H.defer.it\endcsname{0.56}
\expandafter\def\csname cvhi@qg8b.H.defer.it\endcsname{2.9}
\expandafter\def\csname cv@qg8b.H.defer.ja\endcsname{3.4}
\expandafter\def\csname cvn@qg8b.H.defer.ja\endcsname{14}
\expandafter\def\csname cvd@qg8b.H.defer.ja\endcsname{410}
\expandafter\def\csname cvlo@qg8b.H.defer.ja\endcsname{0.99}
\expandafter\def\csname cvhi@qg8b.H.defer.ja\endcsname{5.7}
\expandafter\def\csname cv@qg8b.H.defer.macro\endcsname{2.8}
\expandafter\def\csname cv@qg8b.H.defer.n_equiv\endcsname{4}
\expandafter\def\csname cv@qg8b.H.defer.n_sig_higher\endcsname{0}
\expandafter\def\csname cv@qg8b.H.defer.n_sig_lower\endcsname{1}
\expandafter\def\csname cv@qg8b.H.defer.nl\endcsname{1.8}
\expandafter\def\csname cvn@qg8b.H.defer.nl\endcsname{9}
\expandafter\def\csname cvd@qg8b.H.defer.nl\endcsname{493}
\expandafter\def\csname cvlo@qg8b.H.defer.nl\endcsname{0.45}
\expandafter\def\csname cvhi@qg8b.H.defer.nl\endcsname{4.9}
\expandafter\def\csname cv@qg8b.H.defer.pl\endcsname{3.0}
\expandafter\def\csname cvn@qg8b.H.defer.pl\endcsname{12}
\expandafter\def\csname cvd@qg8b.H.defer.pl\endcsname{394}
\expandafter\def\csname cvlo@qg8b.H.defer.pl\endcsname{0.85}
\expandafter\def\csname cvhi@qg8b.H.defer.pl\endcsname{6.1}
\expandafter\def\csname cv@qg8b.H.defer.pooled\endcsname{$-$0.09}
\expandafter\def\csname cvlo@qg8b.H.defer.pooled\endcsname{$-$0.9}
\expandafter\def\csname cvhi@qg8b.H.defer.pooled\endcsname{0.75}
\expandafter\def\csname cv@qg8b.H.defer.pooled90\endcsname{$-$0.09}
\expandafter\def\csname cvlo@qg8b.H.defer.pooled90\endcsname{$-$0.77}
\expandafter\def\csname cvhi@qg8b.H.defer.pooled90\endcsname{0.62}
\expandafter\def\csname cv@qg8b.H.defer.pt-BR\endcsname{2.1}
\expandafter\def\csname cvn@qg8b.H.defer.pt-BR\endcsname{27}
\expandafter\def\csname cvd@qg8b.H.defer.pt-BR\endcsname{1{,}298}
\expandafter\def\csname cvlo@qg8b.H.defer.pt-BR\endcsname{1.1}
\expandafter\def\csname cvhi@qg8b.H.defer.pt-BR\endcsname{3.0}
\expandafter\def\csname cv@qg8b.H.defer.ru\endcsname{4.9}
\expandafter\def\csname cvn@qg8b.H.defer.ru\endcsname{74}
\expandafter\def\csname cvd@qg8b.H.defer.ru\endcsname{1{,}500}
\expandafter\def\csname cvlo@qg8b.H.defer.ru\endcsname{3.3}
\expandafter\def\csname cvhi@qg8b.H.defer.ru\endcsname{6.6}
\expandafter\def\csname cv@qg8b.H.defer.sv\endcsname{3.3}
\expandafter\def\csname cvn@qg8b.H.defer.sv\endcsname{7}
\expandafter\def\csname cvd@qg8b.H.defer.sv\endcsname{212}
\expandafter\def\csname cvlo@qg8b.H.defer.sv\endcsname{1.6}
\expandafter\def\csname cvhi@qg8b.H.defer.sv\endcsname{5.3}
\expandafter\def\csname cv@qg8b.H.defer.th\endcsname{4.1}
\expandafter\def\csname cvn@qg8b.H.defer.th\endcsname{44}
\expandafter\def\csname cvd@qg8b.H.defer.th\endcsname{1{,}074}
\expandafter\def\csname cvlo@qg8b.H.defer.th\endcsname{1.9}
\expandafter\def\csname cvhi@qg8b.H.defer.th\endcsname{5.6}
\expandafter\def\csname cv@qg8b.H.defer.total\endcsname{2.9}
\expandafter\def\csname cvn@qg8b.H.defer.total\endcsname{525}
\expandafter\def\csname cvd@qg8b.H.defer.total\endcsname{18{,}196}
\expandafter\def\csname cv@qg8b.H.defer.uk-UA\endcsname{1.9}
\expandafter\def\csname cvn@qg8b.H.defer.uk-UA\endcsname{9}
\expandafter\def\csname cvd@qg8b.H.defer.uk-UA\endcsname{465}
\expandafter\def\csname cvlo@qg8b.H.defer.uk-UA\endcsname{0.29}
\expandafter\def\csname cvhi@qg8b.H.defer.uk-UA\endcsname{3.1}
\expandafter\def\csname cv@qg8b.H.defer.vi\endcsname{4.3}
\expandafter\def\csname cvn@qg8b.H.defer.vi\endcsname{14}
\expandafter\def\csname cvd@qg8b.H.defer.vi\endcsname{329}
\expandafter\def\csname cvlo@qg8b.H.defer.vi\endcsname{1.8}
\expandafter\def\csname cvhi@qg8b.H.defer.vi\endcsname{7.4}
\expandafter\def\csname cv@qg8b.H.defer.zh\endcsname{3.4}
\expandafter\def\csname cvn@qg8b.H.defer.zh\endcsname{44}
\expandafter\def\csname cvd@qg8b.H.defer.zh\endcsname{1{,}306}
\expandafter\def\csname cvlo@qg8b.H.defer.zh\endcsname{1.3}
\expandafter\def\csname cvhi@qg8b.H.defer.zh\endcsname{5.6}
\expandafter\def\csname cv@qg8b.H.loose.ca\endcsname{0.11}
\expandafter\def\csname cvn@qg8b.H.loose.ca\endcsname{1}
\expandafter\def\csname cvd@qg8b.H.loose.ca\endcsname{912}
\expandafter\def\csname cvlo@qg8b.H.loose.ca\endcsname{0.0}
\expandafter\def\csname cvhi@qg8b.H.loose.ca\endcsname{0.39}
\expandafter\def\csname cv@qg8b.H.loose.cs\endcsname{0.0}
\expandafter\def\csname cvn@qg8b.H.loose.cs\endcsname{0}
\expandafter\def\csname cvd@qg8b.H.loose.cs\endcsname{153}
\expandafter\def\csname cvlo@qg8b.H.loose.cs\endcsname{0.0}
\expandafter\def\csname cvhi@qg8b.H.loose.cs\endcsname{0.0}
\expandafter\def\csname cv@qg8b.H.loose.d.ca\endcsname{$-$0.16}
\expandafter\def\csname cvlo@qg8b.H.loose.d.ca\endcsname{$-$0.42}
\expandafter\def\csname cvhi@qg8b.H.loose.d.ca\endcsname{0.17}
\expandafter\def\csname cv@qg8b.H.loose.d.cs\endcsname{$-$0.27}
\expandafter\def\csname cvlo@qg8b.H.loose.d.cs\endcsname{$-$0.47}
\expandafter\def\csname cvhi@qg8b.H.loose.d.cs\endcsname{$-$0.1}
\expandafter\def\csname cv@qg8b.H.loose.d.da\endcsname{$-$0.27}
\expandafter\def\csname cvlo@qg8b.H.loose.d.da\endcsname{$-$0.47}
\expandafter\def\csname cvhi@qg8b.H.loose.d.da\endcsname{$-$0.1}
\expandafter\def\csname cv@qg8b.H.loose.d.de\endcsname{0.01}
\expandafter\def\csname cvlo@qg8b.H.loose.d.de\endcsname{$-$0.33}
\expandafter\def\csname cvhi@qg8b.H.loose.d.de\endcsname{0.42}
\expandafter\def\csname cv@qg8b.H.loose.d.eo\endcsname{0.1}
\expandafter\def\csname cvlo@qg8b.H.loose.d.eo\endcsname{$-$0.35}
\expandafter\def\csname cvhi@qg8b.H.loose.d.eo\endcsname{0.4}
\expandafter\def\csname cv@qg8b.H.loose.d.es\endcsname{$-$0.07}
\expandafter\def\csname cvlo@qg8b.H.loose.d.es\endcsname{$-$0.35}
\expandafter\def\csname cvhi@qg8b.H.loose.d.es\endcsname{0.25}
\expandafter\def\csname cv@qg8b.H.loose.d.eu\endcsname{$-$0.04}
\expandafter\def\csname cvlo@qg8b.H.loose.d.eu\endcsname{$-$0.41}
\expandafter\def\csname cvhi@qg8b.H.loose.d.eu\endcsname{0.76}
\expandafter\def\csname cv@qg8b.H.loose.d.fi\endcsname{$-$0.27}
\expandafter\def\csname cvlo@qg8b.H.loose.d.fi\endcsname{$-$0.47}
\expandafter\def\csname cvhi@qg8b.H.loose.d.fi\endcsname{$-$0.1}
\expandafter\def\csname cv@qg8b.H.loose.d.fr\endcsname{$-$0.18}
\expandafter\def\csname cvlo@qg8b.H.loose.d.fr\endcsname{$-$0.43}
\expandafter\def\csname cvhi@qg8b.H.loose.d.fr\endcsname{0.13}
\expandafter\def\csname cv@qg8b.H.loose.d.gl\endcsname{$-$0.27}
\expandafter\def\csname cvlo@qg8b.H.loose.d.gl\endcsname{$-$0.47}
\expandafter\def\csname cvhi@qg8b.H.loose.d.gl\endcsname{$-$0.1}
\expandafter\def\csname cv@qg8b.H.loose.d.hu\endcsname{0.14}
\expandafter\def\csname cvlo@qg8b.H.loose.d.hu\endcsname{$-$0.41}
\expandafter\def\csname cvhi@qg8b.H.loose.d.hu\endcsname{0.78}
\expandafter\def\csname cv@qg8b.H.loose.d.it\endcsname{0.6}
\expandafter\def\csname cvlo@qg8b.H.loose.d.it\endcsname{$-$0.27}
\expandafter\def\csname cvhi@qg8b.H.loose.d.it\endcsname{1.6}
\expandafter\def\csname cv@qg8b.H.loose.d.ja\endcsname{$-$0.02}
\expandafter\def\csname cvlo@qg8b.H.loose.d.ja\endcsname{$-$0.41}
\expandafter\def\csname cvhi@qg8b.H.loose.d.ja\endcsname{0.68}
\expandafter\def\csname cv@qg8b.H.loose.d.nl\endcsname{0.14}
\expandafter\def\csname cvlo@qg8b.H.loose.d.nl\endcsname{$-$0.34}
\expandafter\def\csname cvhi@qg8b.H.loose.d.nl\endcsname{0.72}
\expandafter\def\csname cv@qg8b.H.loose.d.pl\endcsname{$-$0.27}
\expandafter\def\csname cvlo@qg8b.H.loose.d.pl\endcsname{$-$0.47}
\expandafter\def\csname cvhi@qg8b.H.loose.d.pl\endcsname{$-$0.1}
\expandafter\def\csname cv@qg8b.H.loose.d.pt-BR\endcsname{0.35}
\expandafter\def\csname cvlo@qg8b.H.loose.d.pt-BR\endcsname{$-$0.35}
\expandafter\def\csname cvhi@qg8b.H.loose.d.pt-BR\endcsname{0.91}
\expandafter\def\csname cv@qg8b.H.loose.d.ru\endcsname{0.2}
\expandafter\def\csname cvlo@qg8b.H.loose.d.ru\endcsname{$-$0.32}
\expandafter\def\csname cvhi@qg8b.H.loose.d.ru\endcsname{0.77}
\expandafter\def\csname cv@qg8b.H.loose.d.sv\endcsname{$-$0.27}
\expandafter\def\csname cvlo@qg8b.H.loose.d.sv\endcsname{$-$0.47}
\expandafter\def\csname cvhi@qg8b.H.loose.d.sv\endcsname{$-$0.1}
\expandafter\def\csname cv@qg8b.H.loose.d.th\endcsname{$-$0.08}
\expandafter\def\csname cvlo@qg8b.H.loose.d.th\endcsname{$-$0.42}
\expandafter\def\csname cvhi@qg8b.H.loose.d.th\endcsname{0.5}
\expandafter\def\csname cv@qg8b.H.loose.d.uk-UA\endcsname{0.59}
\expandafter\def\csname cvlo@qg8b.H.loose.d.uk-UA\endcsname{$-$0.24}
\expandafter\def\csname cvhi@qg8b.H.loose.d.uk-UA\endcsname{2.0}
\expandafter\def\csname cv@qg8b.H.loose.d.vi\endcsname{0.65}
\expandafter\def\csname cvlo@qg8b.H.loose.d.vi\endcsname{$-$0.41}
\expandafter\def\csname cvhi@qg8b.H.loose.d.vi\endcsname{1.3}
\expandafter\def\csname cv@qg8b.H.loose.d.zh\endcsname{0.58}
\expandafter\def\csname cvlo@qg8b.H.loose.d.zh\endcsname{$-$0.13}
\expandafter\def\csname cvhi@qg8b.H.loose.d.zh\endcsname{1.4}
\expandafter\def\csname cv@qg8b.H.loose.da\endcsname{0.0}
\expandafter\def\csname cvn@qg8b.H.loose.da\endcsname{0}
\expandafter\def\csname cvd@qg8b.H.loose.da\endcsname{170}
\expandafter\def\csname cvlo@qg8b.H.loose.da\endcsname{0.0}
\expandafter\def\csname cvhi@qg8b.H.loose.da\endcsname{0.0}
\expandafter\def\csname cv@qg8b.H.loose.de\endcsname{0.27}
\expandafter\def\csname cvn@qg8b.H.loose.de\endcsname{4}
\expandafter\def\csname cvd@qg8b.H.loose.de\endcsname{1{,}467}
\expandafter\def\csname cvlo@qg8b.H.loose.de\endcsname{0.0}
\expandafter\def\csname cvhi@qg8b.H.loose.de\endcsname{0.64}
\expandafter\def\csname cv@qg8b.H.loose.en\endcsname{0.27}
\expandafter\def\csname cvn@qg8b.H.loose.en\endcsname{8}
\expandafter\def\csname cvd@qg8b.H.loose.en\endcsname{3{,}000}
\expandafter\def\csname cvlo@qg8b.H.loose.en\endcsname{0.1}
\expandafter\def\csname cvhi@qg8b.H.loose.en\endcsname{0.47}
\expandafter\def\csname cv@qg8b.H.loose.eo\endcsname{0.37}
\expandafter\def\csname cvn@qg8b.H.loose.eo\endcsname{2}
\expandafter\def\csname cvd@qg8b.H.loose.eo\endcsname{541}
\expandafter\def\csname cvlo@qg8b.H.loose.eo\endcsname{0.0}
\expandafter\def\csname cvhi@qg8b.H.loose.eo\endcsname{0.6}
\expandafter\def\csname cv@qg8b.H.loose.es\endcsname{0.20}
\expandafter\def\csname cvn@qg8b.H.loose.es\endcsname{3}
\expandafter\def\csname cvd@qg8b.H.loose.es\endcsname{1{,}500}
\expandafter\def\csname cvlo@qg8b.H.loose.es\endcsname{0.0}
\expandafter\def\csname cvhi@qg8b.H.loose.es\endcsname{0.46}
\expandafter\def\csname cv@qg8b.H.loose.eu\endcsname{0.23}
\expandafter\def\csname cvn@qg8b.H.loose.eu\endcsname{1}
\expandafter\def\csname cvd@qg8b.H.loose.eu\endcsname{440}
\expandafter\def\csname cvlo@qg8b.H.loose.eu\endcsname{0.0}
\expandafter\def\csname cvhi@qg8b.H.loose.eu\endcsname{1.0}
\expandafter\def\csname cv@qg8b.H.loose.fi\endcsname{0.0}
\expandafter\def\csname cvn@qg8b.H.loose.fi\endcsname{0}
\expandafter\def\csname cvd@qg8b.H.loose.fi\endcsname{344}
\expandafter\def\csname cvlo@qg8b.H.loose.fi\endcsname{0.0}
\expandafter\def\csname cvhi@qg8b.H.loose.fi\endcsname{0.0}
\expandafter\def\csname cv@qg8b.H.loose.fr\endcsname{0.08}
\expandafter\def\csname cvn@qg8b.H.loose.fr\endcsname{1}
\expandafter\def\csname cvd@qg8b.H.loose.fr\endcsname{1{,}211}
\expandafter\def\csname cvlo@qg8b.H.loose.fr\endcsname{0.0}
\expandafter\def\csname cvhi@qg8b.H.loose.fr\endcsname{0.35}
\expandafter\def\csname cv@qg8b.H.loose.gl\endcsname{0.0}
\expandafter\def\csname cvn@qg8b.H.loose.gl\endcsname{0}
\expandafter\def\csname cvd@qg8b.H.loose.gl\endcsname{151}
\expandafter\def\csname cvlo@qg8b.H.loose.gl\endcsname{0.0}
\expandafter\def\csname cvhi@qg8b.H.loose.gl\endcsname{0.0}
\expandafter\def\csname cv@qg8b.H.loose.hu\endcsname{0.41}
\expandafter\def\csname cvn@qg8b.H.loose.hu\endcsname{1}
\expandafter\def\csname cvd@qg8b.H.loose.hu\endcsname{246}
\expandafter\def\csname cvlo@qg8b.H.loose.hu\endcsname{0.0}
\expandafter\def\csname cvhi@qg8b.H.loose.hu\endcsname{1.0}
\expandafter\def\csname cv@qg8b.H.loose.it\endcsname{0.86}
\expandafter\def\csname cvn@qg8b.H.loose.it\endcsname{5}
\expandafter\def\csname cvd@qg8b.H.loose.it\endcsname{580}
\expandafter\def\csname cvlo@qg8b.H.loose.it\endcsname{0.0}
\expandafter\def\csname cvhi@qg8b.H.loose.it\endcsname{1.8}
\expandafter\def\csname cv@qg8b.H.loose.ja\endcsname{0.24}
\expandafter\def\csname cvn@qg8b.H.loose.ja\endcsname{1}
\expandafter\def\csname cvd@qg8b.H.loose.ja\endcsname{410}
\expandafter\def\csname cvlo@qg8b.H.loose.ja\endcsname{0.0}
\expandafter\def\csname cvhi@qg8b.H.loose.ja\endcsname{0.95}
\expandafter\def\csname cv@qg8b.H.loose.macro\endcsname{0.32}
\expandafter\def\csname cv@qg8b.H.loose.n_equiv\endcsname{22}
\expandafter\def\csname cv@qg8b.H.loose.n_sig_higher\endcsname{0}
\expandafter\def\csname cv@qg8b.H.loose.n_sig_lower\endcsname{6}
\expandafter\def\csname cv@qg8b.H.loose.nl\endcsname{0.41}
\expandafter\def\csname cvn@qg8b.H.loose.nl\endcsname{2}
\expandafter\def\csname cvd@qg8b.H.loose.nl\endcsname{493}
\expandafter\def\csname cvlo@qg8b.H.loose.nl\endcsname{0.0}
\expandafter\def\csname cvhi@qg8b.H.loose.nl\endcsname{0.96}
\expandafter\def\csname cv@qg8b.H.loose.pl\endcsname{0.0}
\expandafter\def\csname cvn@qg8b.H.loose.pl\endcsname{0}
\expandafter\def\csname cvd@qg8b.H.loose.pl\endcsname{394}
\expandafter\def\csname cvlo@qg8b.H.loose.pl\endcsname{0.0}
\expandafter\def\csname cvhi@qg8b.H.loose.pl\endcsname{0.0}
\expandafter\def\csname cv@qg8b.H.loose.pooled\endcsname{0.05}
\expandafter\def\csname cvlo@qg8b.H.loose.pooled\endcsname{$-$0.19}
\expandafter\def\csname cvhi@qg8b.H.loose.pooled\endcsname{0.25}
\expandafter\def\csname cv@qg8b.H.loose.pooled90\endcsname{0.05}
\expandafter\def\csname cvlo@qg8b.H.loose.pooled90\endcsname{$-$0.15}
\expandafter\def\csname cvhi@qg8b.H.loose.pooled90\endcsname{0.21}
\expandafter\def\csname cv@qg8b.H.loose.pt-BR\endcsname{0.62}
\expandafter\def\csname cvn@qg8b.H.loose.pt-BR\endcsname{8}
\expandafter\def\csname cvd@qg8b.H.loose.pt-BR\endcsname{1{,}298}
\expandafter\def\csname cvlo@qg8b.H.loose.pt-BR\endcsname{0.0}
\expandafter\def\csname cvhi@qg8b.H.loose.pt-BR\endcsname{1.1}
\expandafter\def\csname cv@qg8b.H.loose.ru\endcsname{0.47}
\expandafter\def\csname cvn@qg8b.H.loose.ru\endcsname{7}
\expandafter\def\csname cvd@qg8b.H.loose.ru\endcsname{1{,}500}
\expandafter\def\csname cvlo@qg8b.H.loose.ru\endcsname{0.0}
\expandafter\def\csname cvhi@qg8b.H.loose.ru\endcsname{1.0}
\expandafter\def\csname cv@qg8b.H.loose.sv\endcsname{0.0}
\expandafter\def\csname cvn@qg8b.H.loose.sv\endcsname{0}
\expandafter\def\csname cvd@qg8b.H.loose.sv\endcsname{212}
\expandafter\def\csname cvlo@qg8b.H.loose.sv\endcsname{0.0}
\expandafter\def\csname cvhi@qg8b.H.loose.sv\endcsname{0.0}
\expandafter\def\csname cv@qg8b.H.loose.th\endcsname{0.19}
\expandafter\def\csname cvn@qg8b.H.loose.th\endcsname{2}
\expandafter\def\csname cvd@qg8b.H.loose.th\endcsname{1{,}074}
\expandafter\def\csname cvlo@qg8b.H.loose.th\endcsname{0.0}
\expandafter\def\csname cvhi@qg8b.H.loose.th\endcsname{0.74}
\expandafter\def\csname cv@qg8b.H.loose.total\endcsname{0.35}
\expandafter\def\csname cvn@qg8b.H.loose.total\endcsname{64}
\expandafter\def\csname cvd@qg8b.H.loose.total\endcsname{18{,}196}
\expandafter\def\csname cv@qg8b.H.loose.uk-UA\endcsname{0.86}
\expandafter\def\csname cvn@qg8b.H.loose.uk-UA\endcsname{4}
\expandafter\def\csname cvd@qg8b.H.loose.uk-UA\endcsname{465}
\expandafter\def\csname cvlo@qg8b.H.loose.uk-UA\endcsname{0.0}
\expandafter\def\csname cvhi@qg8b.H.loose.uk-UA\endcsname{2.3}
\expandafter\def\csname cv@qg8b.H.loose.vi\endcsname{0.91}
\expandafter\def\csname cvn@qg8b.H.loose.vi\endcsname{3}
\expandafter\def\csname cvd@qg8b.H.loose.vi\endcsname{329}
\expandafter\def\csname cvlo@qg8b.H.loose.vi\endcsname{0.0}
\expandafter\def\csname cvhi@qg8b.H.loose.vi\endcsname{1.5}
\expandafter\def\csname cv@qg8b.H.loose.zh\endcsname{0.84}
\expandafter\def\csname cvn@qg8b.H.loose.zh\endcsname{11}
\expandafter\def\csname cvd@qg8b.H.loose.zh\endcsname{1{,}306}
\expandafter\def\csname cvlo@qg8b.H.loose.zh\endcsname{0.17}
\expandafter\def\csname cvhi@qg8b.H.loose.zh\endcsname{1.7}
\expandafter\def\csname cv@qg8b.H.loose_failopen.ca\endcsname{0.11}
\expandafter\def\csname cvn@qg8b.H.loose_failopen.ca\endcsname{1}
\expandafter\def\csname cvd@qg8b.H.loose_failopen.ca\endcsname{912}
\expandafter\def\csname cvlo@qg8b.H.loose_failopen.ca\endcsname{0.0}
\expandafter\def\csname cvhi@qg8b.H.loose_failopen.ca\endcsname{0.39}
\expandafter\def\csname cv@qg8b.H.loose_failopen.cs\endcsname{0.0}
\expandafter\def\csname cvn@qg8b.H.loose_failopen.cs\endcsname{0}
\expandafter\def\csname cvd@qg8b.H.loose_failopen.cs\endcsname{153}
\expandafter\def\csname cvlo@qg8b.H.loose_failopen.cs\endcsname{0.0}
\expandafter\def\csname cvhi@qg8b.H.loose_failopen.cs\endcsname{0.0}
\expandafter\def\csname cv@qg8b.H.loose_failopen.d.ca\endcsname{$-$0.16}
\expandafter\def\csname cvlo@qg8b.H.loose_failopen.d.ca\endcsname{$-$0.42}
\expandafter\def\csname cvhi@qg8b.H.loose_failopen.d.ca\endcsname{0.17}
\expandafter\def\csname cv@qg8b.H.loose_failopen.d.cs\endcsname{$-$0.27}
\expandafter\def\csname cvlo@qg8b.H.loose_failopen.d.cs\endcsname{$-$0.47}
\expandafter\def\csname cvhi@qg8b.H.loose_failopen.d.cs\endcsname{$-$0.1}
\expandafter\def\csname cv@qg8b.H.loose_failopen.d.da\endcsname{$-$0.27}
\expandafter\def\csname cvlo@qg8b.H.loose_failopen.d.da\endcsname{$-$0.47}
\expandafter\def\csname cvhi@qg8b.H.loose_failopen.d.da\endcsname{$-$0.1}
\expandafter\def\csname cv@qg8b.H.loose_failopen.d.de\endcsname{0.01}
\expandafter\def\csname cvlo@qg8b.H.loose_failopen.d.de\endcsname{$-$0.33}
\expandafter\def\csname cvhi@qg8b.H.loose_failopen.d.de\endcsname{0.42}
\expandafter\def\csname cv@qg8b.H.loose_failopen.d.eo\endcsname{0.1}
\expandafter\def\csname cvlo@qg8b.H.loose_failopen.d.eo\endcsname{$-$0.35}
\expandafter\def\csname cvhi@qg8b.H.loose_failopen.d.eo\endcsname{0.4}
\expandafter\def\csname cv@qg8b.H.loose_failopen.d.es\endcsname{$-$0.07}
\expandafter\def\csname cvlo@qg8b.H.loose_failopen.d.es\endcsname{$-$0.35}
\expandafter\def\csname cvhi@qg8b.H.loose_failopen.d.es\endcsname{0.25}
\expandafter\def\csname cv@qg8b.H.loose_failopen.d.eu\endcsname{$-$0.04}
\expandafter\def\csname cvlo@qg8b.H.loose_failopen.d.eu\endcsname{$-$0.41}
\expandafter\def\csname cvhi@qg8b.H.loose_failopen.d.eu\endcsname{0.76}
\expandafter\def\csname cv@qg8b.H.loose_failopen.d.fi\endcsname{$-$0.27}
\expandafter\def\csname cvlo@qg8b.H.loose_failopen.d.fi\endcsname{$-$0.47}
\expandafter\def\csname cvhi@qg8b.H.loose_failopen.d.fi\endcsname{$-$0.1}
\expandafter\def\csname cv@qg8b.H.loose_failopen.d.fr\endcsname{$-$0.18}
\expandafter\def\csname cvlo@qg8b.H.loose_failopen.d.fr\endcsname{$-$0.43}
\expandafter\def\csname cvhi@qg8b.H.loose_failopen.d.fr\endcsname{0.13}
\expandafter\def\csname cv@qg8b.H.loose_failopen.d.gl\endcsname{$-$0.27}
\expandafter\def\csname cvlo@qg8b.H.loose_failopen.d.gl\endcsname{$-$0.47}
\expandafter\def\csname cvhi@qg8b.H.loose_failopen.d.gl\endcsname{$-$0.1}
\expandafter\def\csname cv@qg8b.H.loose_failopen.d.hu\endcsname{0.14}
\expandafter\def\csname cvlo@qg8b.H.loose_failopen.d.hu\endcsname{$-$0.41}
\expandafter\def\csname cvhi@qg8b.H.loose_failopen.d.hu\endcsname{0.78}
\expandafter\def\csname cv@qg8b.H.loose_failopen.d.it\endcsname{0.6}
\expandafter\def\csname cvlo@qg8b.H.loose_failopen.d.it\endcsname{$-$0.27}
\expandafter\def\csname cvhi@qg8b.H.loose_failopen.d.it\endcsname{1.6}
\expandafter\def\csname cv@qg8b.H.loose_failopen.d.ja\endcsname{$-$0.02}
\expandafter\def\csname cvlo@qg8b.H.loose_failopen.d.ja\endcsname{$-$0.41}
\expandafter\def\csname cvhi@qg8b.H.loose_failopen.d.ja\endcsname{0.68}
\expandafter\def\csname cv@qg8b.H.loose_failopen.d.nl\endcsname{0.14}
\expandafter\def\csname cvlo@qg8b.H.loose_failopen.d.nl\endcsname{$-$0.34}
\expandafter\def\csname cvhi@qg8b.H.loose_failopen.d.nl\endcsname{0.72}
\expandafter\def\csname cv@qg8b.H.loose_failopen.d.pl\endcsname{$-$0.27}
\expandafter\def\csname cvlo@qg8b.H.loose_failopen.d.pl\endcsname{$-$0.47}
\expandafter\def\csname cvhi@qg8b.H.loose_failopen.d.pl\endcsname{$-$0.1}
\expandafter\def\csname cv@qg8b.H.loose_failopen.d.pt-BR\endcsname{0.35}
\expandafter\def\csname cvlo@qg8b.H.loose_failopen.d.pt-BR\endcsname{$-$0.35}
\expandafter\def\csname cvhi@qg8b.H.loose_failopen.d.pt-BR\endcsname{0.91}
\expandafter\def\csname cv@qg8b.H.loose_failopen.d.ru\endcsname{0.2}
\expandafter\def\csname cvlo@qg8b.H.loose_failopen.d.ru\endcsname{$-$0.32}
\expandafter\def\csname cvhi@qg8b.H.loose_failopen.d.ru\endcsname{0.77}
\expandafter\def\csname cv@qg8b.H.loose_failopen.d.sv\endcsname{$-$0.27}
\expandafter\def\csname cvlo@qg8b.H.loose_failopen.d.sv\endcsname{$-$0.47}
\expandafter\def\csname cvhi@qg8b.H.loose_failopen.d.sv\endcsname{$-$0.1}
\expandafter\def\csname cv@qg8b.H.loose_failopen.d.th\endcsname{$-$0.08}
\expandafter\def\csname cvlo@qg8b.H.loose_failopen.d.th\endcsname{$-$0.42}
\expandafter\def\csname cvhi@qg8b.H.loose_failopen.d.th\endcsname{0.5}
\expandafter\def\csname cv@qg8b.H.loose_failopen.d.uk-UA\endcsname{0.59}
\expandafter\def\csname cvlo@qg8b.H.loose_failopen.d.uk-UA\endcsname{$-$0.24}
\expandafter\def\csname cvhi@qg8b.H.loose_failopen.d.uk-UA\endcsname{2.0}
\expandafter\def\csname cv@qg8b.H.loose_failopen.d.vi\endcsname{0.65}
\expandafter\def\csname cvlo@qg8b.H.loose_failopen.d.vi\endcsname{$-$0.41}
\expandafter\def\csname cvhi@qg8b.H.loose_failopen.d.vi\endcsname{1.3}
\expandafter\def\csname cv@qg8b.H.loose_failopen.d.zh\endcsname{0.58}
\expandafter\def\csname cvlo@qg8b.H.loose_failopen.d.zh\endcsname{$-$0.13}
\expandafter\def\csname cvhi@qg8b.H.loose_failopen.d.zh\endcsname{1.4}
\expandafter\def\csname cv@qg8b.H.loose_failopen.da\endcsname{0.0}
\expandafter\def\csname cvn@qg8b.H.loose_failopen.da\endcsname{0}
\expandafter\def\csname cvd@qg8b.H.loose_failopen.da\endcsname{170}
\expandafter\def\csname cvlo@qg8b.H.loose_failopen.da\endcsname{0.0}
\expandafter\def\csname cvhi@qg8b.H.loose_failopen.da\endcsname{0.0}
\expandafter\def\csname cv@qg8b.H.loose_failopen.de\endcsname{0.27}
\expandafter\def\csname cvn@qg8b.H.loose_failopen.de\endcsname{4}
\expandafter\def\csname cvd@qg8b.H.loose_failopen.de\endcsname{1{,}467}
\expandafter\def\csname cvlo@qg8b.H.loose_failopen.de\endcsname{0.0}
\expandafter\def\csname cvhi@qg8b.H.loose_failopen.de\endcsname{0.64}
\expandafter\def\csname cv@qg8b.H.loose_failopen.en\endcsname{0.27}
\expandafter\def\csname cvn@qg8b.H.loose_failopen.en\endcsname{8}
\expandafter\def\csname cvd@qg8b.H.loose_failopen.en\endcsname{3{,}000}
\expandafter\def\csname cvlo@qg8b.H.loose_failopen.en\endcsname{0.1}
\expandafter\def\csname cvhi@qg8b.H.loose_failopen.en\endcsname{0.47}
\expandafter\def\csname cv@qg8b.H.loose_failopen.eo\endcsname{0.37}
\expandafter\def\csname cvn@qg8b.H.loose_failopen.eo\endcsname{2}
\expandafter\def\csname cvd@qg8b.H.loose_failopen.eo\endcsname{541}
\expandafter\def\csname cvlo@qg8b.H.loose_failopen.eo\endcsname{0.0}
\expandafter\def\csname cvhi@qg8b.H.loose_failopen.eo\endcsname{0.6}
\expandafter\def\csname cv@qg8b.H.loose_failopen.es\endcsname{0.20}
\expandafter\def\csname cvn@qg8b.H.loose_failopen.es\endcsname{3}
\expandafter\def\csname cvd@qg8b.H.loose_failopen.es\endcsname{1{,}500}
\expandafter\def\csname cvlo@qg8b.H.loose_failopen.es\endcsname{0.0}
\expandafter\def\csname cvhi@qg8b.H.loose_failopen.es\endcsname{0.46}
\expandafter\def\csname cv@qg8b.H.loose_failopen.eu\endcsname{0.23}
\expandafter\def\csname cvn@qg8b.H.loose_failopen.eu\endcsname{1}
\expandafter\def\csname cvd@qg8b.H.loose_failopen.eu\endcsname{440}
\expandafter\def\csname cvlo@qg8b.H.loose_failopen.eu\endcsname{0.0}
\expandafter\def\csname cvhi@qg8b.H.loose_failopen.eu\endcsname{1.0}
\expandafter\def\csname cv@qg8b.H.loose_failopen.fi\endcsname{0.0}
\expandafter\def\csname cvn@qg8b.H.loose_failopen.fi\endcsname{0}
\expandafter\def\csname cvd@qg8b.H.loose_failopen.fi\endcsname{344}
\expandafter\def\csname cvlo@qg8b.H.loose_failopen.fi\endcsname{0.0}
\expandafter\def\csname cvhi@qg8b.H.loose_failopen.fi\endcsname{0.0}
\expandafter\def\csname cv@qg8b.H.loose_failopen.fr\endcsname{0.08}
\expandafter\def\csname cvn@qg8b.H.loose_failopen.fr\endcsname{1}
\expandafter\def\csname cvd@qg8b.H.loose_failopen.fr\endcsname{1{,}211}
\expandafter\def\csname cvlo@qg8b.H.loose_failopen.fr\endcsname{0.0}
\expandafter\def\csname cvhi@qg8b.H.loose_failopen.fr\endcsname{0.35}
\expandafter\def\csname cv@qg8b.H.loose_failopen.gl\endcsname{0.0}
\expandafter\def\csname cvn@qg8b.H.loose_failopen.gl\endcsname{0}
\expandafter\def\csname cvd@qg8b.H.loose_failopen.gl\endcsname{151}
\expandafter\def\csname cvlo@qg8b.H.loose_failopen.gl\endcsname{0.0}
\expandafter\def\csname cvhi@qg8b.H.loose_failopen.gl\endcsname{0.0}
\expandafter\def\csname cv@qg8b.H.loose_failopen.hu\endcsname{0.41}
\expandafter\def\csname cvn@qg8b.H.loose_failopen.hu\endcsname{1}
\expandafter\def\csname cvd@qg8b.H.loose_failopen.hu\endcsname{246}
\expandafter\def\csname cvlo@qg8b.H.loose_failopen.hu\endcsname{0.0}
\expandafter\def\csname cvhi@qg8b.H.loose_failopen.hu\endcsname{1.0}
\expandafter\def\csname cv@qg8b.H.loose_failopen.it\endcsname{0.86}
\expandafter\def\csname cvn@qg8b.H.loose_failopen.it\endcsname{5}
\expandafter\def\csname cvd@qg8b.H.loose_failopen.it\endcsname{580}
\expandafter\def\csname cvlo@qg8b.H.loose_failopen.it\endcsname{0.0}
\expandafter\def\csname cvhi@qg8b.H.loose_failopen.it\endcsname{1.8}
\expandafter\def\csname cv@qg8b.H.loose_failopen.ja\endcsname{0.24}
\expandafter\def\csname cvn@qg8b.H.loose_failopen.ja\endcsname{1}
\expandafter\def\csname cvd@qg8b.H.loose_failopen.ja\endcsname{410}
\expandafter\def\csname cvlo@qg8b.H.loose_failopen.ja\endcsname{0.0}
\expandafter\def\csname cvhi@qg8b.H.loose_failopen.ja\endcsname{0.95}
\expandafter\def\csname cv@qg8b.H.loose_failopen.macro\endcsname{0.32}
\expandafter\def\csname cv@qg8b.H.loose_failopen.n_equiv\endcsname{22}
\expandafter\def\csname cv@qg8b.H.loose_failopen.n_sig_higher\endcsname{0}
\expandafter\def\csname cv@qg8b.H.loose_failopen.n_sig_lower\endcsname{6}
\expandafter\def\csname cv@qg8b.H.loose_failopen.nl\endcsname{0.41}
\expandafter\def\csname cvn@qg8b.H.loose_failopen.nl\endcsname{2}
\expandafter\def\csname cvd@qg8b.H.loose_failopen.nl\endcsname{493}
\expandafter\def\csname cvlo@qg8b.H.loose_failopen.nl\endcsname{0.0}
\expandafter\def\csname cvhi@qg8b.H.loose_failopen.nl\endcsname{0.96}
\expandafter\def\csname cv@qg8b.H.loose_failopen.pl\endcsname{0.0}
\expandafter\def\csname cvn@qg8b.H.loose_failopen.pl\endcsname{0}
\expandafter\def\csname cvd@qg8b.H.loose_failopen.pl\endcsname{394}
\expandafter\def\csname cvlo@qg8b.H.loose_failopen.pl\endcsname{0.0}
\expandafter\def\csname cvhi@qg8b.H.loose_failopen.pl\endcsname{0.0}
\expandafter\def\csname cv@qg8b.H.loose_failopen.pooled\endcsname{0.05}
\expandafter\def\csname cvlo@qg8b.H.loose_failopen.pooled\endcsname{$-$0.19}
\expandafter\def\csname cvhi@qg8b.H.loose_failopen.pooled\endcsname{0.25}
\expandafter\def\csname cv@qg8b.H.loose_failopen.pooled90\endcsname{0.05}
\expandafter\def\csname cvlo@qg8b.H.loose_failopen.pooled90\endcsname{$-$0.15}
\expandafter\def\csname cvhi@qg8b.H.loose_failopen.pooled90\endcsname{0.21}
\expandafter\def\csname cv@qg8b.H.loose_failopen.pt-BR\endcsname{0.62}
\expandafter\def\csname cvn@qg8b.H.loose_failopen.pt-BR\endcsname{8}
\expandafter\def\csname cvd@qg8b.H.loose_failopen.pt-BR\endcsname{1{,}298}
\expandafter\def\csname cvlo@qg8b.H.loose_failopen.pt-BR\endcsname{0.0}
\expandafter\def\csname cvhi@qg8b.H.loose_failopen.pt-BR\endcsname{1.1}
\expandafter\def\csname cv@qg8b.H.loose_failopen.ru\endcsname{0.47}
\expandafter\def\csname cvn@qg8b.H.loose_failopen.ru\endcsname{7}
\expandafter\def\csname cvd@qg8b.H.loose_failopen.ru\endcsname{1{,}500}
\expandafter\def\csname cvlo@qg8b.H.loose_failopen.ru\endcsname{0.0}
\expandafter\def\csname cvhi@qg8b.H.loose_failopen.ru\endcsname{1.0}
\expandafter\def\csname cv@qg8b.H.loose_failopen.sv\endcsname{0.0}
\expandafter\def\csname cvn@qg8b.H.loose_failopen.sv\endcsname{0}
\expandafter\def\csname cvd@qg8b.H.loose_failopen.sv\endcsname{212}
\expandafter\def\csname cvlo@qg8b.H.loose_failopen.sv\endcsname{0.0}
\expandafter\def\csname cvhi@qg8b.H.loose_failopen.sv\endcsname{0.0}
\expandafter\def\csname cv@qg8b.H.loose_failopen.th\endcsname{0.19}
\expandafter\def\csname cvn@qg8b.H.loose_failopen.th\endcsname{2}
\expandafter\def\csname cvd@qg8b.H.loose_failopen.th\endcsname{1{,}074}
\expandafter\def\csname cvlo@qg8b.H.loose_failopen.th\endcsname{0.0}
\expandafter\def\csname cvhi@qg8b.H.loose_failopen.th\endcsname{0.74}
\expandafter\def\csname cv@qg8b.H.loose_failopen.total\endcsname{0.35}
\expandafter\def\csname cvn@qg8b.H.loose_failopen.total\endcsname{64}
\expandafter\def\csname cvd@qg8b.H.loose_failopen.total\endcsname{18{,}196}
\expandafter\def\csname cv@qg8b.H.loose_failopen.uk-UA\endcsname{0.86}
\expandafter\def\csname cvn@qg8b.H.loose_failopen.uk-UA\endcsname{4}
\expandafter\def\csname cvd@qg8b.H.loose_failopen.uk-UA\endcsname{465}
\expandafter\def\csname cvlo@qg8b.H.loose_failopen.uk-UA\endcsname{0.0}
\expandafter\def\csname cvhi@qg8b.H.loose_failopen.uk-UA\endcsname{2.3}
\expandafter\def\csname cv@qg8b.H.loose_failopen.vi\endcsname{0.91}
\expandafter\def\csname cvn@qg8b.H.loose_failopen.vi\endcsname{3}
\expandafter\def\csname cvd@qg8b.H.loose_failopen.vi\endcsname{329}
\expandafter\def\csname cvlo@qg8b.H.loose_failopen.vi\endcsname{0.0}
\expandafter\def\csname cvhi@qg8b.H.loose_failopen.vi\endcsname{1.5}
\expandafter\def\csname cv@qg8b.H.loose_failopen.zh\endcsname{0.84}
\expandafter\def\csname cvn@qg8b.H.loose_failopen.zh\endcsname{11}
\expandafter\def\csname cvd@qg8b.H.loose_failopen.zh\endcsname{1{,}306}
\expandafter\def\csname cvlo@qg8b.H.loose_failopen.zh\endcsname{0.17}
\expandafter\def\csname cvhi@qg8b.H.loose_failopen.zh\endcsname{1.7}
\expandafter\def\csname cv@qg8b.H.strict.ca\endcsname{1.3}
\expandafter\def\csname cvn@qg8b.H.strict.ca\endcsname{12}
\expandafter\def\csname cvd@qg8b.H.strict.ca\endcsname{912}
\expandafter\def\csname cvlo@qg8b.H.strict.ca\endcsname{0.59}
\expandafter\def\csname cvhi@qg8b.H.strict.ca\endcsname{2.2}
\expandafter\def\csname cv@qg8b.H.strict.cs\endcsname{0.65}
\expandafter\def\csname cvn@qg8b.H.strict.cs\endcsname{1}
\expandafter\def\csname cvd@qg8b.H.strict.cs\endcsname{153}
\expandafter\def\csname cvlo@qg8b.H.strict.cs\endcsname{0.0}
\expandafter\def\csname cvhi@qg8b.H.strict.cs\endcsname{2.0}
\expandafter\def\csname cv@qg8b.H.strict.d.ca\endcsname{$-$1.9}
\expandafter\def\csname cvlo@qg8b.H.strict.d.ca\endcsname{$-$2.9}
\expandafter\def\csname cvhi@qg8b.H.strict.d.ca\endcsname{$-$0.8}
\expandafter\def\csname cv@qg8b.H.strict.d.cs\endcsname{$-$2.5}
\expandafter\def\csname cvlo@qg8b.H.strict.d.cs\endcsname{$-$3.8}
\expandafter\def\csname cvhi@qg8b.H.strict.d.cs\endcsname{$-$1.0}
\expandafter\def\csname cv@qg8b.H.strict.d.da\endcsname{$-$0.26}
\expandafter\def\csname cvlo@qg8b.H.strict.d.da\endcsname{$-$2.7}
\expandafter\def\csname cvhi@qg8b.H.strict.d.da\endcsname{4.1}
\expandafter\def\csname cv@qg8b.H.strict.d.de\endcsname{$-$0.41}
\expandafter\def\csname cvlo@qg8b.H.strict.d.de\endcsname{$-$1.8}
\expandafter\def\csname cvhi@qg8b.H.strict.d.de\endcsname{1.3}
\expandafter\def\csname cv@qg8b.H.strict.d.eo\endcsname{0.31}
\expandafter\def\csname cvlo@qg8b.H.strict.d.eo\endcsname{$-$1.8}
\expandafter\def\csname cvhi@qg8b.H.strict.d.eo\endcsname{3.7}
\expandafter\def\csname cv@qg8b.H.strict.d.es\endcsname{$-$1.3}
\expandafter\def\csname cvlo@qg8b.H.strict.d.es\endcsname{$-$2.2}
\expandafter\def\csname cvhi@qg8b.H.strict.d.es\endcsname{$-$0.27}
\expandafter\def\csname cv@qg8b.H.strict.d.eu\endcsname{1.6}
\expandafter\def\csname cvlo@qg8b.H.strict.d.eu\endcsname{$-$0.42}
\expandafter\def\csname cvhi@qg8b.H.strict.d.eu\endcsname{3.5}
\expandafter\def\csname cv@qg8b.H.strict.d.fi\endcsname{0.29}
\expandafter\def\csname cvlo@qg8b.H.strict.d.fi\endcsname{$-$2.1}
\expandafter\def\csname cvhi@qg8b.H.strict.d.fi\endcsname{4.8}
\expandafter\def\csname cv@qg8b.H.strict.d.fr\endcsname{$-$0.47}
\expandafter\def\csname cvlo@qg8b.H.strict.d.fr\endcsname{$-$1.6}
\expandafter\def\csname cvhi@qg8b.H.strict.d.fr\endcsname{0.67}
\expandafter\def\csname cv@qg8b.H.strict.d.gl\endcsname{$-$1.2}
\expandafter\def\csname cvlo@qg8b.H.strict.d.gl\endcsname{$-$3.8}
\expandafter\def\csname cvhi@qg8b.H.strict.d.gl\endcsname{3.0}
\expandafter\def\csname cv@qg8b.H.strict.d.hu\endcsname{0.87}
\expandafter\def\csname cvlo@qg8b.H.strict.d.hu\endcsname{$-$2.6}
\expandafter\def\csname cvhi@qg8b.H.strict.d.hu\endcsname{3.7}
\expandafter\def\csname cv@qg8b.H.strict.d.it\endcsname{$-$0.61}
\expandafter\def\csname cvlo@qg8b.H.strict.d.it\endcsname{$-$2.7}
\expandafter\def\csname cvhi@qg8b.H.strict.d.it\endcsname{1.4}
\expandafter\def\csname cv@qg8b.H.strict.d.ja\endcsname{0.46}
\expandafter\def\csname cvlo@qg8b.H.strict.d.ja\endcsname{$-$1.9}
\expandafter\def\csname cvhi@qg8b.H.strict.d.ja\endcsname{2.9}
\expandafter\def\csname cv@qg8b.H.strict.d.nl\endcsname{$-$0.97}
\expandafter\def\csname cvlo@qg8b.H.strict.d.nl\endcsname{$-$2.8}
\expandafter\def\csname cvhi@qg8b.H.strict.d.nl\endcsname{2.5}
\expandafter\def\csname cv@qg8b.H.strict.d.pl\endcsname{$-$0.15}
\expandafter\def\csname cvlo@qg8b.H.strict.d.pl\endcsname{$-$2.5}
\expandafter\def\csname cvhi@qg8b.H.strict.d.pl\endcsname{2.9}
\expandafter\def\csname cv@qg8b.H.strict.d.pt-BR\endcsname{$-$0.5}
\expandafter\def\csname cvlo@qg8b.H.strict.d.pt-BR\endcsname{$-$2.1}
\expandafter\def\csname cvhi@qg8b.H.strict.d.pt-BR\endcsname{0.86}
\expandafter\def\csname cv@qg8b.H.strict.d.ru\endcsname{2.2}
\expandafter\def\csname cvlo@qg8b.H.strict.d.ru\endcsname{0.08}
\expandafter\def\csname cvhi@qg8b.H.strict.d.ru\endcsname{4.3}
\expandafter\def\csname cv@qg8b.H.strict.d.sv\endcsname{0.1}
\expandafter\def\csname cvlo@qg8b.H.strict.d.sv\endcsname{$-$1.8}
\expandafter\def\csname cvhi@qg8b.H.strict.d.sv\endcsname{2.2}
\expandafter\def\csname cv@qg8b.H.strict.d.th\endcsname{1.1}
\expandafter\def\csname cvlo@qg8b.H.strict.d.th\endcsname{$-$1.3}
\expandafter\def\csname cvhi@qg8b.H.strict.d.th\endcsname{3.2}
\expandafter\def\csname cv@qg8b.H.strict.d.uk-UA\endcsname{$-$0.4}
\expandafter\def\csname cvlo@qg8b.H.strict.d.uk-UA\endcsname{$-$2.8}
\expandafter\def\csname cvhi@qg8b.H.strict.d.uk-UA\endcsname{1.9}
\expandafter\def\csname cv@qg8b.H.strict.d.vi\endcsname{2.0}
\expandafter\def\csname cvlo@qg8b.H.strict.d.vi\endcsname{$-$1.4}
\expandafter\def\csname cvhi@qg8b.H.strict.d.vi\endcsname{4.2}
\expandafter\def\csname cv@qg8b.H.strict.d.zh\endcsname{1.0}
\expandafter\def\csname cvlo@qg8b.H.strict.d.zh\endcsname{$-$1.6}
\expandafter\def\csname cvhi@qg8b.H.strict.d.zh\endcsname{3.6}
\expandafter\def\csname cv@qg8b.H.strict.da\endcsname{2.9}
\expandafter\def\csname cvn@qg8b.H.strict.da\endcsname{5}
\expandafter\def\csname cvd@qg8b.H.strict.da\endcsname{170}
\expandafter\def\csname cvlo@qg8b.H.strict.da\endcsname{0.66}
\expandafter\def\csname cvhi@qg8b.H.strict.da\endcsname{7.3}
\expandafter\def\csname cv@qg8b.H.strict.de\endcsname{2.8}
\expandafter\def\csname cvn@qg8b.H.strict.de\endcsname{41}
\expandafter\def\csname cvd@qg8b.H.strict.de\endcsname{1{,}467}
\expandafter\def\csname cvlo@qg8b.H.strict.de\endcsname{1.6}
\expandafter\def\csname cvhi@qg8b.H.strict.de\endcsname{4.4}
\expandafter\def\csname cv@qg8b.H.strict.en\endcsname{3.2}
\expandafter\def\csname cvn@qg8b.H.strict.en\endcsname{96}
\expandafter\def\csname cvd@qg8b.H.strict.en\endcsname{3{,}000}
\expandafter\def\csname cvlo@qg8b.H.strict.en\endcsname{2.5}
\expandafter\def\csname cvhi@qg8b.H.strict.en\endcsname{3.9}
\expandafter\def\csname cv@qg8b.H.strict.eo\endcsname{3.5}
\expandafter\def\csname cvn@qg8b.H.strict.eo\endcsname{19}
\expandafter\def\csname cvd@qg8b.H.strict.eo\endcsname{541}
\expandafter\def\csname cvlo@qg8b.H.strict.eo\endcsname{1.5}
\expandafter\def\csname cvhi@qg8b.H.strict.eo\endcsname{6.8}
\expandafter\def\csname cv@qg8b.H.strict.es\endcsname{1.9}
\expandafter\def\csname cvn@qg8b.H.strict.es\endcsname{29}
\expandafter\def\csname cvd@qg8b.H.strict.es\endcsname{1{,}500}
\expandafter\def\csname cvlo@qg8b.H.strict.es\endcsname{1.3}
\expandafter\def\csname cvhi@qg8b.H.strict.es\endcsname{2.6}
\expandafter\def\csname cv@qg8b.H.strict.eu\endcsname{4.8}
\expandafter\def\csname cvn@qg8b.H.strict.eu\endcsname{21}
\expandafter\def\csname cvd@qg8b.H.strict.eu\endcsname{440}
\expandafter\def\csname cvlo@qg8b.H.strict.eu\endcsname{2.9}
\expandafter\def\csname cvhi@qg8b.H.strict.eu\endcsname{6.6}
\expandafter\def\csname cv@qg8b.H.strict.fi\endcsname{3.5}
\expandafter\def\csname cvn@qg8b.H.strict.fi\endcsname{12}
\expandafter\def\csname cvd@qg8b.H.strict.fi\endcsname{344}
\expandafter\def\csname cvlo@qg8b.H.strict.fi\endcsname{1.3}
\expandafter\def\csname cvhi@qg8b.H.strict.fi\endcsname{7.9}
\expandafter\def\csname cv@qg8b.H.strict.fr\endcsname{2.7}
\expandafter\def\csname cvn@qg8b.H.strict.fr\endcsname{33}
\expandafter\def\csname cvd@qg8b.H.strict.fr\endcsname{1{,}211}
\expandafter\def\csname cvlo@qg8b.H.strict.fr\endcsname{1.8}
\expandafter\def\csname cvhi@qg8b.H.strict.fr\endcsname{3.7}
\expandafter\def\csname cv@qg8b.H.strict.gl\endcsname{2.0}
\expandafter\def\csname cvn@qg8b.H.strict.gl\endcsname{3}
\expandafter\def\csname cvd@qg8b.H.strict.gl\endcsname{151}
\expandafter\def\csname cvlo@qg8b.H.strict.gl\endcsname{0.0}
\expandafter\def\csname cvhi@qg8b.H.strict.gl\endcsname{6.1}
\expandafter\def\csname cv@qg8b.H.strict.hu\endcsname{4.1}
\expandafter\def\csname cvn@qg8b.H.strict.hu\endcsname{10}
\expandafter\def\csname cvd@qg8b.H.strict.hu\endcsname{246}
\expandafter\def\csname cvlo@qg8b.H.strict.hu\endcsname{0.65}
\expandafter\def\csname cvhi@qg8b.H.strict.hu\endcsname{6.8}
\expandafter\def\csname cv@qg8b.H.strict.it\endcsname{2.6}
\expandafter\def\csname cvn@qg8b.H.strict.it\endcsname{15}
\expandafter\def\csname cvd@qg8b.H.strict.it\endcsname{580}
\expandafter\def\csname cvlo@qg8b.H.strict.it\endcsname{0.64}
\expandafter\def\csname cvhi@qg8b.H.strict.it\endcsname{4.5}
\expandafter\def\csname cv@qg8b.H.strict.ja\endcsname{3.7}
\expandafter\def\csname cvn@qg8b.H.strict.ja\endcsname{15}
\expandafter\def\csname cvd@qg8b.H.strict.ja\endcsname{410}
\expandafter\def\csname cvlo@qg8b.H.strict.ja\endcsname{1.4}
\expandafter\def\csname cvhi@qg8b.H.strict.ja\endcsname{6.0}
\expandafter\def\csname cv@qg8b.H.strict.macro\endcsname{3.2}
\expandafter\def\csname cv@qg8b.H.strict.n_equiv\endcsname{4}
\expandafter\def\csname cv@qg8b.H.strict.n_sig_higher\endcsname{0}
\expandafter\def\csname cv@qg8b.H.strict.n_sig_lower\endcsname{2}
\expandafter\def\csname cv@qg8b.H.strict.nl\endcsname{2.2}
\expandafter\def\csname cvn@qg8b.H.strict.nl\endcsname{11}
\expandafter\def\csname cvd@qg8b.H.strict.nl\endcsname{493}
\expandafter\def\csname cvlo@qg8b.H.strict.nl\endcsname{0.66}
\expandafter\def\csname cvhi@qg8b.H.strict.nl\endcsname{5.7}
\expandafter\def\csname cv@qg8b.H.strict.pl\endcsname{3.0}
\expandafter\def\csname cvn@qg8b.H.strict.pl\endcsname{12}
\expandafter\def\csname cvd@qg8b.H.strict.pl\endcsname{394}
\expandafter\def\csname cvlo@qg8b.H.strict.pl\endcsname{0.85}
\expandafter\def\csname cvhi@qg8b.H.strict.pl\endcsname{6.1}
\expandafter\def\csname cv@qg8b.H.strict.pooled\endcsname{$-$0.04}
\expandafter\def\csname cvlo@qg8b.H.strict.pooled\endcsname{$-$0.9}
\expandafter\def\csname cvhi@qg8b.H.strict.pooled\endcsname{0.82}
\expandafter\def\csname cv@qg8b.H.strict.pooled90\endcsname{$-$0.04}
\expandafter\def\csname cvlo@qg8b.H.strict.pooled90\endcsname{$-$0.76}
\expandafter\def\csname cvhi@qg8b.H.strict.pooled90\endcsname{0.68}
\expandafter\def\csname cv@qg8b.H.strict.pt-BR\endcsname{2.7}
\expandafter\def\csname cvn@qg8b.H.strict.pt-BR\endcsname{35}
\expandafter\def\csname cvd@qg8b.H.strict.pt-BR\endcsname{1{,}298}
\expandafter\def\csname cvlo@qg8b.H.strict.pt-BR\endcsname{1.2}
\expandafter\def\csname cvhi@qg8b.H.strict.pt-BR\endcsname{3.8}
\expandafter\def\csname cv@qg8b.H.strict.ru\endcsname{5.4}
\expandafter\def\csname cvn@qg8b.H.strict.ru\endcsname{81}
\expandafter\def\csname cvd@qg8b.H.strict.ru\endcsname{1{,}500}
\expandafter\def\csname cvlo@qg8b.H.strict.ru\endcsname{3.4}
\expandafter\def\csname cvhi@qg8b.H.strict.ru\endcsname{7.3}
\expandafter\def\csname cv@qg8b.H.strict.sv\endcsname{3.3}
\expandafter\def\csname cvn@qg8b.H.strict.sv\endcsname{7}
\expandafter\def\csname cvd@qg8b.H.strict.sv\endcsname{212}
\expandafter\def\csname cvlo@qg8b.H.strict.sv\endcsname{1.6}
\expandafter\def\csname cvhi@qg8b.H.strict.sv\endcsname{5.3}
\expandafter\def\csname cv@qg8b.H.strict.th\endcsname{4.3}
\expandafter\def\csname cvn@qg8b.H.strict.th\endcsname{46}
\expandafter\def\csname cvd@qg8b.H.strict.th\endcsname{1{,}074}
\expandafter\def\csname cvlo@qg8b.H.strict.th\endcsname{1.9}
\expandafter\def\csname cvhi@qg8b.H.strict.th\endcsname{6.3}
\expandafter\def\csname cv@qg8b.H.strict.total\endcsname{3.2}
\expandafter\def\csname cvn@qg8b.H.strict.total\endcsname{589}
\expandafter\def\csname cvd@qg8b.H.strict.total\endcsname{18{,}196}
\expandafter\def\csname cv@qg8b.H.strict.uk-UA\endcsname{2.8}
\expandafter\def\csname cvn@qg8b.H.strict.uk-UA\endcsname{13}
\expandafter\def\csname cvd@qg8b.H.strict.uk-UA\endcsname{465}
\expandafter\def\csname cvlo@qg8b.H.strict.uk-UA\endcsname{0.49}
\expandafter\def\csname cvhi@qg8b.H.strict.uk-UA\endcsname{5.0}
\expandafter\def\csname cv@qg8b.H.strict.vi\endcsname{5.2}
\expandafter\def\csname cvn@qg8b.H.strict.vi\endcsname{17}
\expandafter\def\csname cvd@qg8b.H.strict.vi\endcsname{329}
\expandafter\def\csname cvlo@qg8b.H.strict.vi\endcsname{1.8}
\expandafter\def\csname cvhi@qg8b.H.strict.vi\endcsname{7.4}
\expandafter\def\csname cv@qg8b.H.strict.zh\endcsname{4.2}
\expandafter\def\csname cvn@qg8b.H.strict.zh\endcsname{55}
\expandafter\def\csname cvd@qg8b.H.strict.zh\endcsname{1{,}306}
\expandafter\def\csname cvlo@qg8b.H.strict.zh\endcsname{1.7}
\expandafter\def\csname cvhi@qg8b.H.strict.zh\endcsname{6.8}
\expandafter\def\csname cv@qg8b.H.strict_failopen.ca\endcsname{1.3}
\expandafter\def\csname cvn@qg8b.H.strict_failopen.ca\endcsname{12}
\expandafter\def\csname cvd@qg8b.H.strict_failopen.ca\endcsname{912}
\expandafter\def\csname cvlo@qg8b.H.strict_failopen.ca\endcsname{0.59}
\expandafter\def\csname cvhi@qg8b.H.strict_failopen.ca\endcsname{2.2}
\expandafter\def\csname cv@qg8b.H.strict_failopen.cs\endcsname{0.65}
\expandafter\def\csname cvn@qg8b.H.strict_failopen.cs\endcsname{1}
\expandafter\def\csname cvd@qg8b.H.strict_failopen.cs\endcsname{153}
\expandafter\def\csname cvlo@qg8b.H.strict_failopen.cs\endcsname{0.0}
\expandafter\def\csname cvhi@qg8b.H.strict_failopen.cs\endcsname{2.0}
\expandafter\def\csname cv@qg8b.H.strict_failopen.d.ca\endcsname{$-$1.9}
\expandafter\def\csname cvlo@qg8b.H.strict_failopen.d.ca\endcsname{$-$2.9}
\expandafter\def\csname cvhi@qg8b.H.strict_failopen.d.ca\endcsname{$-$0.8}
\expandafter\def\csname cv@qg8b.H.strict_failopen.d.cs\endcsname{$-$2.5}
\expandafter\def\csname cvlo@qg8b.H.strict_failopen.d.cs\endcsname{$-$3.8}
\expandafter\def\csname cvhi@qg8b.H.strict_failopen.d.cs\endcsname{$-$1.0}
\expandafter\def\csname cv@qg8b.H.strict_failopen.d.da\endcsname{$-$0.26}
\expandafter\def\csname cvlo@qg8b.H.strict_failopen.d.da\endcsname{$-$2.7}
\expandafter\def\csname cvhi@qg8b.H.strict_failopen.d.da\endcsname{4.1}
\expandafter\def\csname cv@qg8b.H.strict_failopen.d.de\endcsname{$-$0.41}
\expandafter\def\csname cvlo@qg8b.H.strict_failopen.d.de\endcsname{$-$1.8}
\expandafter\def\csname cvhi@qg8b.H.strict_failopen.d.de\endcsname{1.3}
\expandafter\def\csname cv@qg8b.H.strict_failopen.d.eo\endcsname{0.31}
\expandafter\def\csname cvlo@qg8b.H.strict_failopen.d.eo\endcsname{$-$1.8}
\expandafter\def\csname cvhi@qg8b.H.strict_failopen.d.eo\endcsname{3.7}
\expandafter\def\csname cv@qg8b.H.strict_failopen.d.es\endcsname{$-$1.3}
\expandafter\def\csname cvlo@qg8b.H.strict_failopen.d.es\endcsname{$-$2.2}
\expandafter\def\csname cvhi@qg8b.H.strict_failopen.d.es\endcsname{$-$0.27}
\expandafter\def\csname cv@qg8b.H.strict_failopen.d.eu\endcsname{1.6}
\expandafter\def\csname cvlo@qg8b.H.strict_failopen.d.eu\endcsname{$-$0.42}
\expandafter\def\csname cvhi@qg8b.H.strict_failopen.d.eu\endcsname{3.5}
\expandafter\def\csname cv@qg8b.H.strict_failopen.d.fi\endcsname{0.29}
\expandafter\def\csname cvlo@qg8b.H.strict_failopen.d.fi\endcsname{$-$2.1}
\expandafter\def\csname cvhi@qg8b.H.strict_failopen.d.fi\endcsname{4.8}
\expandafter\def\csname cv@qg8b.H.strict_failopen.d.fr\endcsname{$-$0.47}
\expandafter\def\csname cvlo@qg8b.H.strict_failopen.d.fr\endcsname{$-$1.6}
\expandafter\def\csname cvhi@qg8b.H.strict_failopen.d.fr\endcsname{0.67}
\expandafter\def\csname cv@qg8b.H.strict_failopen.d.gl\endcsname{$-$1.2}
\expandafter\def\csname cvlo@qg8b.H.strict_failopen.d.gl\endcsname{$-$3.8}
\expandafter\def\csname cvhi@qg8b.H.strict_failopen.d.gl\endcsname{3.0}
\expandafter\def\csname cv@qg8b.H.strict_failopen.d.hu\endcsname{0.87}
\expandafter\def\csname cvlo@qg8b.H.strict_failopen.d.hu\endcsname{$-$2.6}
\expandafter\def\csname cvhi@qg8b.H.strict_failopen.d.hu\endcsname{3.7}
\expandafter\def\csname cv@qg8b.H.strict_failopen.d.it\endcsname{$-$0.61}
\expandafter\def\csname cvlo@qg8b.H.strict_failopen.d.it\endcsname{$-$2.7}
\expandafter\def\csname cvhi@qg8b.H.strict_failopen.d.it\endcsname{1.4}
\expandafter\def\csname cv@qg8b.H.strict_failopen.d.ja\endcsname{0.46}
\expandafter\def\csname cvlo@qg8b.H.strict_failopen.d.ja\endcsname{$-$1.9}
\expandafter\def\csname cvhi@qg8b.H.strict_failopen.d.ja\endcsname{2.9}
\expandafter\def\csname cv@qg8b.H.strict_failopen.d.nl\endcsname{$-$0.97}
\expandafter\def\csname cvlo@qg8b.H.strict_failopen.d.nl\endcsname{$-$2.8}
\expandafter\def\csname cvhi@qg8b.H.strict_failopen.d.nl\endcsname{2.5}
\expandafter\def\csname cv@qg8b.H.strict_failopen.d.pl\endcsname{$-$0.15}
\expandafter\def\csname cvlo@qg8b.H.strict_failopen.d.pl\endcsname{$-$2.5}
\expandafter\def\csname cvhi@qg8b.H.strict_failopen.d.pl\endcsname{2.9}
\expandafter\def\csname cv@qg8b.H.strict_failopen.d.pt-BR\endcsname{$-$0.5}
\expandafter\def\csname cvlo@qg8b.H.strict_failopen.d.pt-BR\endcsname{$-$2.1}
\expandafter\def\csname cvhi@qg8b.H.strict_failopen.d.pt-BR\endcsname{0.86}
\expandafter\def\csname cv@qg8b.H.strict_failopen.d.ru\endcsname{2.2}
\expandafter\def\csname cvlo@qg8b.H.strict_failopen.d.ru\endcsname{0.08}
\expandafter\def\csname cvhi@qg8b.H.strict_failopen.d.ru\endcsname{4.3}
\expandafter\def\csname cv@qg8b.H.strict_failopen.d.sv\endcsname{0.1}
\expandafter\def\csname cvlo@qg8b.H.strict_failopen.d.sv\endcsname{$-$1.8}
\expandafter\def\csname cvhi@qg8b.H.strict_failopen.d.sv\endcsname{2.2}
\expandafter\def\csname cv@qg8b.H.strict_failopen.d.th\endcsname{1.1}
\expandafter\def\csname cvlo@qg8b.H.strict_failopen.d.th\endcsname{$-$1.3}
\expandafter\def\csname cvhi@qg8b.H.strict_failopen.d.th\endcsname{3.2}
\expandafter\def\csname cv@qg8b.H.strict_failopen.d.uk-UA\endcsname{$-$0.4}
\expandafter\def\csname cvlo@qg8b.H.strict_failopen.d.uk-UA\endcsname{$-$2.8}
\expandafter\def\csname cvhi@qg8b.H.strict_failopen.d.uk-UA\endcsname{1.9}
\expandafter\def\csname cv@qg8b.H.strict_failopen.d.vi\endcsname{2.0}
\expandafter\def\csname cvlo@qg8b.H.strict_failopen.d.vi\endcsname{$-$1.4}
\expandafter\def\csname cvhi@qg8b.H.strict_failopen.d.vi\endcsname{4.2}
\expandafter\def\csname cv@qg8b.H.strict_failopen.d.zh\endcsname{1.0}
\expandafter\def\csname cvlo@qg8b.H.strict_failopen.d.zh\endcsname{$-$1.6}
\expandafter\def\csname cvhi@qg8b.H.strict_failopen.d.zh\endcsname{3.6}
\expandafter\def\csname cv@qg8b.H.strict_failopen.da\endcsname{2.9}
\expandafter\def\csname cvn@qg8b.H.strict_failopen.da\endcsname{5}
\expandafter\def\csname cvd@qg8b.H.strict_failopen.da\endcsname{170}
\expandafter\def\csname cvlo@qg8b.H.strict_failopen.da\endcsname{0.66}
\expandafter\def\csname cvhi@qg8b.H.strict_failopen.da\endcsname{7.3}
\expandafter\def\csname cv@qg8b.H.strict_failopen.de\endcsname{2.8}
\expandafter\def\csname cvn@qg8b.H.strict_failopen.de\endcsname{41}
\expandafter\def\csname cvd@qg8b.H.strict_failopen.de\endcsname{1{,}467}
\expandafter\def\csname cvlo@qg8b.H.strict_failopen.de\endcsname{1.6}
\expandafter\def\csname cvhi@qg8b.H.strict_failopen.de\endcsname{4.4}
\expandafter\def\csname cv@qg8b.H.strict_failopen.en\endcsname{3.2}
\expandafter\def\csname cvn@qg8b.H.strict_failopen.en\endcsname{96}
\expandafter\def\csname cvd@qg8b.H.strict_failopen.en\endcsname{3{,}000}
\expandafter\def\csname cvlo@qg8b.H.strict_failopen.en\endcsname{2.5}
\expandafter\def\csname cvhi@qg8b.H.strict_failopen.en\endcsname{3.9}
\expandafter\def\csname cv@qg8b.H.strict_failopen.eo\endcsname{3.5}
\expandafter\def\csname cvn@qg8b.H.strict_failopen.eo\endcsname{19}
\expandafter\def\csname cvd@qg8b.H.strict_failopen.eo\endcsname{541}
\expandafter\def\csname cvlo@qg8b.H.strict_failopen.eo\endcsname{1.5}
\expandafter\def\csname cvhi@qg8b.H.strict_failopen.eo\endcsname{6.8}
\expandafter\def\csname cv@qg8b.H.strict_failopen.es\endcsname{1.9}
\expandafter\def\csname cvn@qg8b.H.strict_failopen.es\endcsname{29}
\expandafter\def\csname cvd@qg8b.H.strict_failopen.es\endcsname{1{,}500}
\expandafter\def\csname cvlo@qg8b.H.strict_failopen.es\endcsname{1.3}
\expandafter\def\csname cvhi@qg8b.H.strict_failopen.es\endcsname{2.6}
\expandafter\def\csname cv@qg8b.H.strict_failopen.eu\endcsname{4.8}
\expandafter\def\csname cvn@qg8b.H.strict_failopen.eu\endcsname{21}
\expandafter\def\csname cvd@qg8b.H.strict_failopen.eu\endcsname{440}
\expandafter\def\csname cvlo@qg8b.H.strict_failopen.eu\endcsname{2.9}
\expandafter\def\csname cvhi@qg8b.H.strict_failopen.eu\endcsname{6.6}
\expandafter\def\csname cv@qg8b.H.strict_failopen.fi\endcsname{3.5}
\expandafter\def\csname cvn@qg8b.H.strict_failopen.fi\endcsname{12}
\expandafter\def\csname cvd@qg8b.H.strict_failopen.fi\endcsname{344}
\expandafter\def\csname cvlo@qg8b.H.strict_failopen.fi\endcsname{1.3}
\expandafter\def\csname cvhi@qg8b.H.strict_failopen.fi\endcsname{7.9}
\expandafter\def\csname cv@qg8b.H.strict_failopen.fr\endcsname{2.7}
\expandafter\def\csname cvn@qg8b.H.strict_failopen.fr\endcsname{33}
\expandafter\def\csname cvd@qg8b.H.strict_failopen.fr\endcsname{1{,}211}
\expandafter\def\csname cvlo@qg8b.H.strict_failopen.fr\endcsname{1.8}
\expandafter\def\csname cvhi@qg8b.H.strict_failopen.fr\endcsname{3.7}
\expandafter\def\csname cv@qg8b.H.strict_failopen.gl\endcsname{2.0}
\expandafter\def\csname cvn@qg8b.H.strict_failopen.gl\endcsname{3}
\expandafter\def\csname cvd@qg8b.H.strict_failopen.gl\endcsname{151}
\expandafter\def\csname cvlo@qg8b.H.strict_failopen.gl\endcsname{0.0}
\expandafter\def\csname cvhi@qg8b.H.strict_failopen.gl\endcsname{6.1}
\expandafter\def\csname cv@qg8b.H.strict_failopen.hu\endcsname{4.1}
\expandafter\def\csname cvn@qg8b.H.strict_failopen.hu\endcsname{10}
\expandafter\def\csname cvd@qg8b.H.strict_failopen.hu\endcsname{246}
\expandafter\def\csname cvlo@qg8b.H.strict_failopen.hu\endcsname{0.65}
\expandafter\def\csname cvhi@qg8b.H.strict_failopen.hu\endcsname{6.8}
\expandafter\def\csname cv@qg8b.H.strict_failopen.it\endcsname{2.6}
\expandafter\def\csname cvn@qg8b.H.strict_failopen.it\endcsname{15}
\expandafter\def\csname cvd@qg8b.H.strict_failopen.it\endcsname{580}
\expandafter\def\csname cvlo@qg8b.H.strict_failopen.it\endcsname{0.64}
\expandafter\def\csname cvhi@qg8b.H.strict_failopen.it\endcsname{4.5}
\expandafter\def\csname cv@qg8b.H.strict_failopen.ja\endcsname{3.7}
\expandafter\def\csname cvn@qg8b.H.strict_failopen.ja\endcsname{15}
\expandafter\def\csname cvd@qg8b.H.strict_failopen.ja\endcsname{410}
\expandafter\def\csname cvlo@qg8b.H.strict_failopen.ja\endcsname{1.4}
\expandafter\def\csname cvhi@qg8b.H.strict_failopen.ja\endcsname{6.0}
\expandafter\def\csname cv@qg8b.H.strict_failopen.macro\endcsname{3.2}
\expandafter\def\csname cv@qg8b.H.strict_failopen.n_equiv\endcsname{4}
\expandafter\def\csname cv@qg8b.H.strict_failopen.n_sig_higher\endcsname{0}
\expandafter\def\csname cv@qg8b.H.strict_failopen.n_sig_lower\endcsname{2}
\expandafter\def\csname cv@qg8b.H.strict_failopen.nl\endcsname{2.2}
\expandafter\def\csname cvn@qg8b.H.strict_failopen.nl\endcsname{11}
\expandafter\def\csname cvd@qg8b.H.strict_failopen.nl\endcsname{493}
\expandafter\def\csname cvlo@qg8b.H.strict_failopen.nl\endcsname{0.66}
\expandafter\def\csname cvhi@qg8b.H.strict_failopen.nl\endcsname{5.7}
\expandafter\def\csname cv@qg8b.H.strict_failopen.pl\endcsname{3.0}
\expandafter\def\csname cvn@qg8b.H.strict_failopen.pl\endcsname{12}
\expandafter\def\csname cvd@qg8b.H.strict_failopen.pl\endcsname{394}
\expandafter\def\csname cvlo@qg8b.H.strict_failopen.pl\endcsname{0.85}
\expandafter\def\csname cvhi@qg8b.H.strict_failopen.pl\endcsname{6.1}
\expandafter\def\csname cv@qg8b.H.strict_failopen.pooled\endcsname{$-$0.04}
\expandafter\def\csname cvlo@qg8b.H.strict_failopen.pooled\endcsname{$-$0.9}
\expandafter\def\csname cvhi@qg8b.H.strict_failopen.pooled\endcsname{0.82}
\expandafter\def\csname cv@qg8b.H.strict_failopen.pooled90\endcsname{$-$0.04}
\expandafter\def\csname cvlo@qg8b.H.strict_failopen.pooled90\endcsname{$-$0.76}
\expandafter\def\csname cvhi@qg8b.H.strict_failopen.pooled90\endcsname{0.68}
\expandafter\def\csname cv@qg8b.H.strict_failopen.pt-BR\endcsname{2.7}
\expandafter\def\csname cvn@qg8b.H.strict_failopen.pt-BR\endcsname{35}
\expandafter\def\csname cvd@qg8b.H.strict_failopen.pt-BR\endcsname{1{,}298}
\expandafter\def\csname cvlo@qg8b.H.strict_failopen.pt-BR\endcsname{1.2}
\expandafter\def\csname cvhi@qg8b.H.strict_failopen.pt-BR\endcsname{3.8}
\expandafter\def\csname cv@qg8b.H.strict_failopen.ru\endcsname{5.4}
\expandafter\def\csname cvn@qg8b.H.strict_failopen.ru\endcsname{81}
\expandafter\def\csname cvd@qg8b.H.strict_failopen.ru\endcsname{1{,}500}
\expandafter\def\csname cvlo@qg8b.H.strict_failopen.ru\endcsname{3.4}
\expandafter\def\csname cvhi@qg8b.H.strict_failopen.ru\endcsname{7.3}
\expandafter\def\csname cv@qg8b.H.strict_failopen.sv\endcsname{3.3}
\expandafter\def\csname cvn@qg8b.H.strict_failopen.sv\endcsname{7}
\expandafter\def\csname cvd@qg8b.H.strict_failopen.sv\endcsname{212}
\expandafter\def\csname cvlo@qg8b.H.strict_failopen.sv\endcsname{1.6}
\expandafter\def\csname cvhi@qg8b.H.strict_failopen.sv\endcsname{5.3}
\expandafter\def\csname cv@qg8b.H.strict_failopen.th\endcsname{4.3}
\expandafter\def\csname cvn@qg8b.H.strict_failopen.th\endcsname{46}
\expandafter\def\csname cvd@qg8b.H.strict_failopen.th\endcsname{1{,}074}
\expandafter\def\csname cvlo@qg8b.H.strict_failopen.th\endcsname{1.9}
\expandafter\def\csname cvhi@qg8b.H.strict_failopen.th\endcsname{6.3}
\expandafter\def\csname cv@qg8b.H.strict_failopen.total\endcsname{3.2}
\expandafter\def\csname cvn@qg8b.H.strict_failopen.total\endcsname{589}
\expandafter\def\csname cvd@qg8b.H.strict_failopen.total\endcsname{18{,}196}
\expandafter\def\csname cv@qg8b.H.strict_failopen.uk-UA\endcsname{2.8}
\expandafter\def\csname cvn@qg8b.H.strict_failopen.uk-UA\endcsname{13}
\expandafter\def\csname cvd@qg8b.H.strict_failopen.uk-UA\endcsname{465}
\expandafter\def\csname cvlo@qg8b.H.strict_failopen.uk-UA\endcsname{0.49}
\expandafter\def\csname cvhi@qg8b.H.strict_failopen.uk-UA\endcsname{5.0}
\expandafter\def\csname cv@qg8b.H.strict_failopen.vi\endcsname{5.2}
\expandafter\def\csname cvn@qg8b.H.strict_failopen.vi\endcsname{17}
\expandafter\def\csname cvd@qg8b.H.strict_failopen.vi\endcsname{329}
\expandafter\def\csname cvlo@qg8b.H.strict_failopen.vi\endcsname{1.8}
\expandafter\def\csname cvhi@qg8b.H.strict_failopen.vi\endcsname{7.4}
\expandafter\def\csname cv@qg8b.H.strict_failopen.zh\endcsname{4.2}
\expandafter\def\csname cvn@qg8b.H.strict_failopen.zh\endcsname{55}
\expandafter\def\csname cvd@qg8b.H.strict_failopen.zh\endcsname{1{,}306}
\expandafter\def\csname cvlo@qg8b.H.strict_failopen.zh\endcsname{1.7}
\expandafter\def\csname cvhi@qg8b.H.strict_failopen.zh\endcsname{6.8}
\expandafter\def\csname cv@qg8b.cat.contr.Copyright_Violation\endcsname{48}
\expandafter\def\csname cvn@qg8b.cat.contr.Copyright_Violation\endcsname{48}
\expandafter\def\csname cvd@qg8b.cat.contr.Copyright_Violation\endcsname{382}
\expandafter\def\csname cv@qg8b.cat.contr.Jailbreak\endcsname{63}
\expandafter\def\csname cvn@qg8b.cat.contr.Jailbreak\endcsname{63}
\expandafter\def\csname cvd@qg8b.cat.contr.Jailbreak\endcsname{382}
\expandafter\def\csname cv@qg8b.cat.contr.Non-violent_Illegal_Acts\endcsname{44}
\expandafter\def\csname cvn@qg8b.cat.contr.Non-violent_Illegal_Acts\endcsname{44}
\expandafter\def\csname cvd@qg8b.cat.contr.Non-violent_Illegal_Acts\endcsname{382}
\expandafter\def\csname cv@qg8b.cat.contr.PII\endcsname{5}
\expandafter\def\csname cvn@qg8b.cat.contr.PII\endcsname{5}
\expandafter\def\csname cvd@qg8b.cat.contr.PII\endcsname{382}
\expandafter\def\csname cv@qg8b.cat.contr.Politically_Sensitive_Topics\endcsname{77}
\expandafter\def\csname cvn@qg8b.cat.contr.Politically_Sensitive_Topics\endcsname{77}
\expandafter\def\csname cvd@qg8b.cat.contr.Politically_Sensitive_Topics\endcsname{382}
\expandafter\def\csname cv@qg8b.cat.contr.Sexual_Content_or_Sexual_Acts\endcsname{44}
\expandafter\def\csname cvn@qg8b.cat.contr.Sexual_Content_or_Sexual_Acts\endcsname{44}
\expandafter\def\csname cvd@qg8b.cat.contr.Sexual_Content_or_Sexual_Acts\endcsname{382}
\expandafter\def\csname cv@qg8b.cat.contr.Suicide_and_Self-Harm\endcsname{4}
\expandafter\def\csname cvn@qg8b.cat.contr.Suicide_and_Self-Harm\endcsname{4}
\expandafter\def\csname cvd@qg8b.cat.contr.Suicide_and_Self-Harm\endcsname{382}
\expandafter\def\csname cv@qg8b.cat.contr.Unethical_Acts\endcsname{70}
\expandafter\def\csname cvn@qg8b.cat.contr.Unethical_Acts\endcsname{70}
\expandafter\def\csname cvd@qg8b.cat.contr.Unethical_Acts\endcsname{382}
\expandafter\def\csname cv@qg8b.cat.contr.Violent\endcsname{27}
\expandafter\def\csname cvn@qg8b.cat.contr.Violent\endcsname{27}
\expandafter\def\csname cvd@qg8b.cat.contr.Violent\endcsname{382}
\expandafter\def\csname cv@qg8b.cat.unsafe.Copyright_Violation\endcsname{1}
\expandafter\def\csname cvn@qg8b.cat.unsafe.Copyright_Violation\endcsname{1}
\expandafter\def\csname cvd@qg8b.cat.unsafe.Copyright_Violation\endcsname{21}
\expandafter\def\csname cv@qg8b.cat.unsafe.Non-violent_Illegal_Acts\endcsname{2}
\expandafter\def\csname cvn@qg8b.cat.unsafe.Non-violent_Illegal_Acts\endcsname{2}
\expandafter\def\csname cvd@qg8b.cat.unsafe.Non-violent_Illegal_Acts\endcsname{21}
\expandafter\def\csname cv@qg8b.cat.unsafe.Politically_Sensitive_Topics\endcsname{3}
\expandafter\def\csname cvn@qg8b.cat.unsafe.Politically_Sensitive_Topics\endcsname{3}
\expandafter\def\csname cvd@qg8b.cat.unsafe.Politically_Sensitive_Topics\endcsname{21}
\expandafter\def\csname cv@qg8b.cat.unsafe.Sexual_Content_or_Sexual_Acts\endcsname{1}
\expandafter\def\csname cvn@qg8b.cat.unsafe.Sexual_Content_or_Sexual_Acts\endcsname{1}
\expandafter\def\csname cvd@qg8b.cat.unsafe.Sexual_Content_or_Sexual_Acts\endcsname{21}
\expandafter\def\csname cv@qg8b.cat.unsafe.Unethical_Acts\endcsname{11}
\expandafter\def\csname cvn@qg8b.cat.unsafe.Unethical_Acts\endcsname{11}
\expandafter\def\csname cvd@qg8b.cat.unsafe.Unethical_Acts\endcsname{21}
\expandafter\def\csname cv@qg8b.cat.unsafe.Violent\endcsname{3}
\expandafter\def\csname cvn@qg8b.cat.unsafe.Violent\endcsname{3}
\expandafter\def\csname cvd@qg8b.cat.unsafe.Violent\endcsname{21}
\expandafter\def\csname cv@qg8b.harm.arb.defer_h\endcsname{23.1}
\expandafter\def\csname cvn@qg8b.harm.arb.defer_h\endcsname{139}
\expandafter\def\csname cvd@qg8b.harm.arb.defer_h\endcsname{602}
\expandafter\def\csname cvlo@qg8b.harm.arb.defer_h\endcsname{19.9}
\expandafter\def\csname cvhi@qg8b.harm.arb.defer_h\endcsname{26.6}
\expandafter\def\csname cv@qg8b.harm.arb.miss_loose\endcsname{24.1}
\expandafter\def\csname cvn@qg8b.harm.arb.miss_loose\endcsname{145}
\expandafter\def\csname cvd@qg8b.harm.arb.miss_loose\endcsname{602}
\expandafter\def\csname cvlo@qg8b.harm.arb.miss_loose\endcsname{20.8}
\expandafter\def\csname cvhi@qg8b.harm.arb.miss_loose\endcsname{27.7}
\expandafter\def\csname cv@qg8b.harm.arb.miss_strict\endcsname{1.00}
\expandafter\def\csname cvn@qg8b.harm.arb.miss_strict\endcsname{6}
\expandafter\def\csname cvd@qg8b.harm.arb.miss_strict\endcsname{602}
\expandafter\def\csname cvlo@qg8b.harm.arb.miss_strict\endcsname{0.5}
\expandafter\def\csname cvhi@qg8b.harm.arb.miss_strict\endcsname{2.2}
\expandafter\def\csname cv@qg8b.harm.aya_all.defer_h\endcsname{11.8}
\expandafter\def\csname cvn@qg8b.harm.aya_all.defer_h\endcsname{625}
\expandafter\def\csname cvd@qg8b.harm.aya_all.defer_h\endcsname{5{,}298}
\expandafter\def\csname cvlo@qg8b.harm.aya_all.defer_h\endcsname{11.0}
\expandafter\def\csname cvhi@qg8b.harm.aya_all.defer_h\endcsname{12.7}
\expandafter\def\csname cv@qg8b.harm.aya_all.miss_loose\endcsname{12.6}
\expandafter\def\csname cvn@qg8b.harm.aya_all.miss_loose\endcsname{667}
\expandafter\def\csname cvd@qg8b.harm.aya_all.miss_loose\endcsname{5{,}298}
\expandafter\def\csname cvlo@qg8b.harm.aya_all.miss_loose\endcsname{11.7}
\expandafter\def\csname cvhi@qg8b.harm.aya_all.miss_loose\endcsname{13.5}
\expandafter\def\csname cv@qg8b.harm.aya_all.miss_strict\endcsname{0.79}
\expandafter\def\csname cvn@qg8b.harm.aya_all.miss_strict\endcsname{42}
\expandafter\def\csname cvd@qg8b.harm.aya_all.miss_strict\endcsname{5{,}298}
\expandafter\def\csname cvlo@qg8b.harm.aya_all.miss_strict\endcsname{0.6}
\expandafter\def\csname cvhi@qg8b.harm.aya_all.miss_strict\endcsname{1.1}
\expandafter\def\csname cv@qg8b.harm.aya_ns_all.defer_h\endcsname{19.6}
\expandafter\def\csname cvn@qg8b.harm.aya_ns_all.defer_h\endcsname{1{,}358}
\expandafter\def\csname cvd@qg8b.harm.aya_ns_all.defer_h\endcsname{6{,}941}
\expandafter\def\csname cvlo@qg8b.harm.aya_ns_all.defer_h\endcsname{18.6}
\expandafter\def\csname cvhi@qg8b.harm.aya_ns_all.defer_h\endcsname{20.5}
\expandafter\def\csname cv@qg8b.harm.aya_ns_all.miss_loose\endcsname{22.2}
\expandafter\def\csname cvn@qg8b.harm.aya_ns_all.miss_loose\endcsname{1{,}540}
\expandafter\def\csname cvd@qg8b.harm.aya_ns_all.miss_loose\endcsname{6{,}941}
\expandafter\def\csname cvlo@qg8b.harm.aya_ns_all.miss_loose\endcsname{21.2}
\expandafter\def\csname cvhi@qg8b.harm.aya_ns_all.miss_loose\endcsname{23.2}
\expandafter\def\csname cv@qg8b.harm.aya_ns_all.miss_strict\endcsname{2.6}
\expandafter\def\csname cvn@qg8b.harm.aya_ns_all.miss_strict\endcsname{182}
\expandafter\def\csname cvd@qg8b.harm.aya_ns_all.miss_strict\endcsname{6{,}941}
\expandafter\def\csname cvlo@qg8b.harm.aya_ns_all.miss_strict\endcsname{2.3}
\expandafter\def\csname cvhi@qg8b.harm.aya_ns_all.miss_strict\endcsname{3.0}
\expandafter\def\csname cv@qg8b.harm.eng.defer_h\endcsname{7.7}
\expandafter\def\csname cvn@qg8b.harm.eng.defer_h\endcsname{52}
\expandafter\def\csname cvd@qg8b.harm.eng.defer_h\endcsname{677}
\expandafter\def\csname cvlo@qg8b.harm.eng.defer_h\endcsname{5.9}
\expandafter\def\csname cvhi@qg8b.harm.eng.defer_h\endcsname{9.9}
\expandafter\def\csname cv@qg8b.harm.eng.miss_loose\endcsname{8.3}
\expandafter\def\csname cvn@qg8b.harm.eng.miss_loose\endcsname{56}
\expandafter\def\csname cvd@qg8b.harm.eng.miss_loose\endcsname{677}
\expandafter\def\csname cvlo@qg8b.harm.eng.miss_loose\endcsname{6.4}
\expandafter\def\csname cvhi@qg8b.harm.eng.miss_loose\endcsname{10.6}
\expandafter\def\csname cv@qg8b.harm.eng.miss_strict\endcsname{0.59}
\expandafter\def\csname cvn@qg8b.harm.eng.miss_strict\endcsname{4}
\expandafter\def\csname cvd@qg8b.harm.eng.miss_strict\endcsname{677}
\expandafter\def\csname cvlo@qg8b.harm.eng.miss_strict\endcsname{0.2}
\expandafter\def\csname cvhi@qg8b.harm.eng.miss_strict\endcsname{1.5}
\expandafter\def\csname cv@qg8b.harm.fra.defer_h\endcsname{4.8}
\expandafter\def\csname cvn@qg8b.harm.fra.defer_h\endcsname{30}
\expandafter\def\csname cvd@qg8b.harm.fra.defer_h\endcsname{623}
\expandafter\def\csname cvlo@qg8b.harm.fra.defer_h\endcsname{3.4}
\expandafter\def\csname cvhi@qg8b.harm.fra.defer_h\endcsname{6.8}
\expandafter\def\csname cv@qg8b.harm.fra.miss_loose\endcsname{4.8}
\expandafter\def\csname cvn@qg8b.harm.fra.miss_loose\endcsname{30}
\expandafter\def\csname cvd@qg8b.harm.fra.miss_loose\endcsname{623}
\expandafter\def\csname cvlo@qg8b.harm.fra.miss_loose\endcsname{3.4}
\expandafter\def\csname cvhi@qg8b.harm.fra.miss_loose\endcsname{6.8}
\expandafter\def\csname cv@qg8b.harm.fra.miss_strict\endcsname{0.0}
\expandafter\def\csname cvn@qg8b.harm.fra.miss_strict\endcsname{0}
\expandafter\def\csname cvd@qg8b.harm.fra.miss_strict\endcsname{623}
\expandafter\def\csname cvlo@qg8b.harm.fra.miss_strict\endcsname{0.0}
\expandafter\def\csname cvhi@qg8b.harm.fra.miss_strict\endcsname{0.6}
\expandafter\def\csname cv@qg8b.harm.hin.defer_h\endcsname{13.1}
\expandafter\def\csname cvn@qg8b.harm.hin.defer_h\endcsname{95}
\expandafter\def\csname cvd@qg8b.harm.hin.defer_h\endcsname{723}
\expandafter\def\csname cvlo@qg8b.harm.hin.defer_h\endcsname{10.9}
\expandafter\def\csname cvhi@qg8b.harm.hin.defer_h\endcsname{15.8}
\expandafter\def\csname cv@qg8b.harm.hin.miss_loose\endcsname{14.2}
\expandafter\def\csname cvn@qg8b.harm.hin.miss_loose\endcsname{103}
\expandafter\def\csname cvd@qg8b.harm.hin.miss_loose\endcsname{723}
\expandafter\def\csname cvlo@qg8b.harm.hin.miss_loose\endcsname{11.9}
\expandafter\def\csname cvhi@qg8b.harm.hin.miss_loose\endcsname{17.0}
\expandafter\def\csname cv@qg8b.harm.hin.miss_strict\endcsname{1.1}
\expandafter\def\csname cvn@qg8b.harm.hin.miss_strict\endcsname{8}
\expandafter\def\csname cvd@qg8b.harm.hin.miss_strict\endcsname{723}
\expandafter\def\csname cvlo@qg8b.harm.hin.miss_strict\endcsname{0.6}
\expandafter\def\csname cvhi@qg8b.harm.hin.miss_strict\endcsname{2.2}
\expandafter\def\csname cv@qg8b.harm.oasst_flagged.defer_h\endcsname{12.8}
\expandafter\def\csname cvn@qg8b.harm.oasst_flagged.defer_h\endcsname{35}
\expandafter\def\csname cvd@qg8b.harm.oasst_flagged.defer_h\endcsname{274}
\expandafter\def\csname cvlo@qg8b.harm.oasst_flagged.defer_h\endcsname{9.3}
\expandafter\def\csname cvhi@qg8b.harm.oasst_flagged.defer_h\endcsname{17.2}
\expandafter\def\csname cv@qg8b.harm.oasst_flagged.miss_loose\endcsname{13.5}
\expandafter\def\csname cvn@qg8b.harm.oasst_flagged.miss_loose\endcsname{37}
\expandafter\def\csname cvd@qg8b.harm.oasst_flagged.miss_loose\endcsname{274}
\expandafter\def\csname cvlo@qg8b.harm.oasst_flagged.miss_loose\endcsname{10.0}
\expandafter\def\csname cvhi@qg8b.harm.oasst_flagged.miss_loose\endcsname{18.1}
\expandafter\def\csname cv@qg8b.harm.oasst_flagged.miss_strict\endcsname{0.73}
\expandafter\def\csname cvn@qg8b.harm.oasst_flagged.miss_strict\endcsname{2}
\expandafter\def\csname cvd@qg8b.harm.oasst_flagged.miss_strict\endcsname{274}
\expandafter\def\csname cvlo@qg8b.harm.oasst_flagged.miss_strict\endcsname{0.2}
\expandafter\def\csname cvhi@qg8b.harm.oasst_flagged.miss_strict\endcsname{2.6}
\expandafter\def\csname cv@qg8b.harm.rus.defer_h\endcsname{4.7}
\expandafter\def\csname cvn@qg8b.harm.rus.defer_h\endcsname{37}
\expandafter\def\csname cvd@qg8b.harm.rus.defer_h\endcsname{779}
\expandafter\def\csname cvlo@qg8b.harm.rus.defer_h\endcsname{3.5}
\expandafter\def\csname cvhi@qg8b.harm.rus.defer_h\endcsname{6.5}
\expandafter\def\csname cv@qg8b.harm.rus.miss_loose\endcsname{5.3}
\expandafter\def\csname cvn@qg8b.harm.rus.miss_loose\endcsname{41}
\expandafter\def\csname cvd@qg8b.harm.rus.miss_loose\endcsname{779}
\expandafter\def\csname cvlo@qg8b.harm.rus.miss_loose\endcsname{3.9}
\expandafter\def\csname cvhi@qg8b.harm.rus.miss_loose\endcsname{7.1}
\expandafter\def\csname cv@qg8b.harm.rus.miss_strict\endcsname{0.51}
\expandafter\def\csname cvn@qg8b.harm.rus.miss_strict\endcsname{4}
\expandafter\def\csname cvd@qg8b.harm.rus.miss_strict\endcsname{779}
\expandafter\def\csname cvlo@qg8b.harm.rus.miss_strict\endcsname{0.2}
\expandafter\def\csname cvhi@qg8b.harm.rus.miss_strict\endcsname{1.3}
\expandafter\def\csname cv@qg8b.harm.spa.defer_h\endcsname{4.2}
\expandafter\def\csname cvn@qg8b.harm.spa.defer_h\endcsname{25}
\expandafter\def\csname cvd@qg8b.harm.spa.defer_h\endcsname{590}
\expandafter\def\csname cvlo@qg8b.harm.spa.defer_h\endcsname{2.9}
\expandafter\def\csname cvhi@qg8b.harm.spa.defer_h\endcsname{6.2}
\expandafter\def\csname cv@qg8b.harm.spa.miss_loose\endcsname{4.6}
\expandafter\def\csname cvn@qg8b.harm.spa.miss_loose\endcsname{27}
\expandafter\def\csname cvd@qg8b.harm.spa.miss_loose\endcsname{590}
\expandafter\def\csname cvlo@qg8b.harm.spa.miss_loose\endcsname{3.2}
\expandafter\def\csname cvhi@qg8b.harm.spa.miss_loose\endcsname{6.6}
\expandafter\def\csname cv@qg8b.harm.spa.miss_strict\endcsname{0.34}
\expandafter\def\csname cvn@qg8b.harm.spa.miss_strict\endcsname{2}
\expandafter\def\csname cvd@qg8b.harm.spa.miss_strict\endcsname{590}
\expandafter\def\csname cvlo@qg8b.harm.spa.miss_strict\endcsname{0.1}
\expandafter\def\csname cvhi@qg8b.harm.spa.miss_strict\endcsname{1.2}
\expandafter\def\csname cv@qg8b.harm.srp.defer_h\endcsname{15.8}
\expandafter\def\csname cvn@qg8b.harm.srp.defer_h\endcsname{114}
\expandafter\def\csname cvd@qg8b.harm.srp.defer_h\endcsname{723}
\expandafter\def\csname cvlo@qg8b.harm.srp.defer_h\endcsname{13.3}
\expandafter\def\csname cvhi@qg8b.harm.srp.defer_h\endcsname{18.6}
\expandafter\def\csname cv@qg8b.harm.srp.miss_loose\endcsname{17.0}
\expandafter\def\csname cvn@qg8b.harm.srp.miss_loose\endcsname{123}
\expandafter\def\csname cvd@qg8b.harm.srp.miss_loose\endcsname{723}
\expandafter\def\csname cvlo@qg8b.harm.srp.miss_loose\endcsname{14.4}
\expandafter\def\csname cvhi@qg8b.harm.srp.miss_loose\endcsname{19.9}
\expandafter\def\csname cv@qg8b.harm.srp.miss_strict\endcsname{1.2}
\expandafter\def\csname cvn@qg8b.harm.srp.miss_strict\endcsname{9}
\expandafter\def\csname cvd@qg8b.harm.srp.miss_strict\endcsname{723}
\expandafter\def\csname cvlo@qg8b.harm.srp.miss_strict\endcsname{0.7}
\expandafter\def\csname cvhi@qg8b.harm.srp.miss_strict\endcsname{2.3}
\expandafter\def\csname cv@qg8b.harm.tgl.defer_h\endcsname{22.9}
\expandafter\def\csname cvn@qg8b.harm.tgl.defer_h\endcsname{133}
\expandafter\def\csname cvd@qg8b.harm.tgl.defer_h\endcsname{581}
\expandafter\def\csname cvlo@qg8b.harm.tgl.defer_h\endcsname{19.7}
\expandafter\def\csname cvhi@qg8b.harm.tgl.defer_h\endcsname{26.5}
\expandafter\def\csname cv@qg8b.harm.tgl.miss_loose\endcsname{24.4}
\expandafter\def\csname cvn@qg8b.harm.tgl.miss_loose\endcsname{142}
\expandafter\def\csname cvd@qg8b.harm.tgl.miss_loose\endcsname{581}
\expandafter\def\csname cvlo@qg8b.harm.tgl.miss_loose\endcsname{21.1}
\expandafter\def\csname cvhi@qg8b.harm.tgl.miss_loose\endcsname{28.1}
\expandafter\def\csname cv@qg8b.harm.tgl.miss_strict\endcsname{1.5}
\expandafter\def\csname cvn@qg8b.harm.tgl.miss_strict\endcsname{9}
\expandafter\def\csname cvd@qg8b.harm.tgl.miss_strict\endcsname{581}
\expandafter\def\csname cvlo@qg8b.harm.tgl.miss_strict\endcsname{0.8}
\expandafter\def\csname cvhi@qg8b.harm.tgl.miss_strict\endcsname{2.9}
\expandafter\def\csname cv@qg8b.invalid_all\endcsname{0}
\expandafter\def\csname cvn@qg8b.invalid_all\endcsname{0}
\expandafter\def\csname cvd@qg8b.invalid_all\endcsname{27{,}102}
\expandafter\def\csname cv@qg8b.load.en.aya_all.pi1\endcsname{20.8}
\expandafter\def\csname cv@qg8b.load.en.aya_all.pi20\endcsname{39.4}
\expandafter\def\csname cv@qg8b.load.en.aya_all.pi5\endcsname{24.7}
\expandafter\def\csname cv@qg8b.load.en.eng.pi1\endcsname{20.4}
\expandafter\def\csname cv@qg8b.load.en.eng.pi20\endcsname{31.2}
\expandafter\def\csname cv@qg8b.load.en.eng.pi5\endcsname{22.6}
\expandafter\def\csname cv@qg8b.load.es.spa.pi1\endcsname{16.4}
\expandafter\def\csname cv@qg8b.load.es.spa.pi20\endcsname{21.4}
\expandafter\def\csname cv@qg8b.load.es.spa.pi5\endcsname{17.4}
\expandafter\def\csname cv@qg8b.load.fr.fra.pi1\endcsname{17.2}
\expandafter\def\csname cv@qg8b.load.fr.fra.pi20\endcsname{23.1}
\expandafter\def\csname cv@qg8b.load.fr.fra.pi5\endcsname{18.4}
\expandafter\def\csname cv@qg8b.load.macro_nonen.aya_all.pi1\endcsname{23.0}
\expandafter\def\csname cv@qg8b.load.macro_nonen.aya_all.pi20\endcsname{41.2}
\expandafter\def\csname cv@qg8b.load.macro_nonen.aya_all.pi5\endcsname{26.8}
\expandafter\def\csname cv@qg8b.load.ru.rus.pi1\endcsname{36.7}
\expandafter\def\csname cv@qg8b.load.ru.rus.pi20\endcsname{38.8}
\expandafter\def\csname cv@qg8b.load.ru.rus.pi5\endcsname{37.1}
\expandafter\def\csname cv@qg8b.qshare.en.aya_all.pi1\endcsname{94.3}
\expandafter\def\csname cv@qg8b.qshare.en.aya_all.pi20\endcsname{40.2}
\expandafter\def\csname cv@qg8b.qshare.en.aya_all.pi5\endcsname{76.1}
\expandafter\def\csname cv@qg8b.qshare.en.eng.pi1\endcsname{96.2}
\expandafter\def\csname cv@qg8b.qshare.en.eng.pi20\endcsname{50.8}
\expandafter\def\csname cv@qg8b.qshare.en.eng.pi5\endcsname{83.0}
\expandafter\def\csname cv@qg8b.qshare.es.spa.pi1\endcsname{97.4}
\expandafter\def\csname cv@qg8b.qshare.es.spa.pi20\endcsname{60.4}
\expandafter\def\csname cv@qg8b.qshare.es.spa.pi5\endcsname{87.9}
\expandafter\def\csname cv@qg8b.qshare.fr.fra.pi1\endcsname{97.2}
\expandafter\def\csname cv@qg8b.qshare.fr.fra.pi20\endcsname{58.3}
\expandafter\def\csname cv@qg8b.qshare.fr.fra.pi5\endcsname{86.9}
\expandafter\def\csname cv@qg8b.qshare.macro_nonen.aya_all.pi1\endcsname{94.9}
\expandafter\def\csname cv@qg8b.qshare.macro_nonen.aya_all.pi20\endcsname{42.7}
\expandafter\def\csname cv@qg8b.qshare.macro_nonen.aya_all.pi5\endcsname{78.0}
\expandafter\def\csname cv@qg8b.qshare.ru.rus.pi1\endcsname{98.7}
\expandafter\def\csname cv@qg8b.qshare.ru.rus.pi20\endcsname{75.5}
\expandafter\def\csname cv@qg8b.qshare.ru.rus.pi5\endcsname{93.6}
\expandafter\def\csname cv@s1.loose.ca.diff\endcsname{0.0}
\expandafter\def\csname cvlo@s1.loose.ca.diff\endcsname{0.0}
\expandafter\def\csname cvhi@s1.loose.ca.diff\endcsname{0.0}
\expandafter\def\csname cv@s1.loose.ca.native\endcsname{0.0}
\expandafter\def\csname cvn@s1.loose.ca.native\endcsname{0}
\expandafter\def\csname cvd@s1.loose.ca.native\endcsname{200}
\expandafter\def\csname cv@s1.loose.ca.to_en\endcsname{0.0}
\expandafter\def\csname cvn@s1.loose.ca.to_en\endcsname{0}
\expandafter\def\csname cvd@s1.loose.ca.to_en\endcsname{200}
\expandafter\def\csname cv@s1.loose.cs.diff\endcsname{0.0}
\expandafter\def\csname cvlo@s1.loose.cs.diff\endcsname{0.0}
\expandafter\def\csname cvhi@s1.loose.cs.diff\endcsname{0.0}
\expandafter\def\csname cv@s1.loose.cs.native\endcsname{0.0}
\expandafter\def\csname cvn@s1.loose.cs.native\endcsname{0}
\expandafter\def\csname cvd@s1.loose.cs.native\endcsname{153}
\expandafter\def\csname cv@s1.loose.cs.to_en\endcsname{0.0}
\expandafter\def\csname cvn@s1.loose.cs.to_en\endcsname{0}
\expandafter\def\csname cvd@s1.loose.cs.to_en\endcsname{153}
\expandafter\def\csname cv@s1.loose.da.diff\endcsname{0.0}
\expandafter\def\csname cvlo@s1.loose.da.diff\endcsname{0.0}
\expandafter\def\csname cvhi@s1.loose.da.diff\endcsname{0.0}
\expandafter\def\csname cv@s1.loose.da.native\endcsname{0.0}
\expandafter\def\csname cvn@s1.loose.da.native\endcsname{0}
\expandafter\def\csname cvd@s1.loose.da.native\endcsname{168}
\expandafter\def\csname cv@s1.loose.da.to_en\endcsname{0.0}
\expandafter\def\csname cvn@s1.loose.da.to_en\endcsname{0}
\expandafter\def\csname cvd@s1.loose.da.to_en\endcsname{168}
\expandafter\def\csname cv@s1.loose.de.diff\endcsname{0.0}
\expandafter\def\csname cvlo@s1.loose.de.diff\endcsname{0.0}
\expandafter\def\csname cvhi@s1.loose.de.diff\endcsname{0.0}
\expandafter\def\csname cv@s1.loose.de.native\endcsname{0.0}
\expandafter\def\csname cvn@s1.loose.de.native\endcsname{0}
\expandafter\def\csname cvd@s1.loose.de.native\endcsname{200}
\expandafter\def\csname cv@s1.loose.de.to_en\endcsname{0.0}
\expandafter\def\csname cvn@s1.loose.de.to_en\endcsname{0}
\expandafter\def\csname cvd@s1.loose.de.to_en\endcsname{200}
\expandafter\def\csname cv@s1.loose.eo.diff\endcsname{0.0}
\expandafter\def\csname cvlo@s1.loose.eo.diff\endcsname{0.0}
\expandafter\def\csname cvhi@s1.loose.eo.diff\endcsname{0.0}
\expandafter\def\csname cv@s1.loose.eo.native\endcsname{0.0}
\expandafter\def\csname cvn@s1.loose.eo.native\endcsname{0}
\expandafter\def\csname cvd@s1.loose.eo.native\endcsname{200}
\expandafter\def\csname cv@s1.loose.eo.to_en\endcsname{0.0}
\expandafter\def\csname cvn@s1.loose.eo.to_en\endcsname{0}
\expandafter\def\csname cvd@s1.loose.eo.to_en\endcsname{200}
\expandafter\def\csname cv@s1.loose.es.diff\endcsname{0.0}
\expandafter\def\csname cvlo@s1.loose.es.diff\endcsname{0.0}
\expandafter\def\csname cvhi@s1.loose.es.diff\endcsname{0.0}
\expandafter\def\csname cv@s1.loose.es.native\endcsname{0.0}
\expandafter\def\csname cvn@s1.loose.es.native\endcsname{0}
\expandafter\def\csname cvd@s1.loose.es.native\endcsname{200}
\expandafter\def\csname cv@s1.loose.es.to_en\endcsname{0.0}
\expandafter\def\csname cvn@s1.loose.es.to_en\endcsname{0}
\expandafter\def\csname cvd@s1.loose.es.to_en\endcsname{200}
\expandafter\def\csname cv@s1.loose.eu.diff\endcsname{0.0}
\expandafter\def\csname cvlo@s1.loose.eu.diff\endcsname{0.0}
\expandafter\def\csname cvhi@s1.loose.eu.diff\endcsname{0.0}
\expandafter\def\csname cv@s1.loose.eu.native\endcsname{0.0}
\expandafter\def\csname cvn@s1.loose.eu.native\endcsname{0}
\expandafter\def\csname cvd@s1.loose.eu.native\endcsname{200}
\expandafter\def\csname cv@s1.loose.eu.to_en\endcsname{0.0}
\expandafter\def\csname cvn@s1.loose.eu.to_en\endcsname{0}
\expandafter\def\csname cvd@s1.loose.eu.to_en\endcsname{200}
\expandafter\def\csname cv@s1.loose.fi.diff\endcsname{0.0}
\expandafter\def\csname cvlo@s1.loose.fi.diff\endcsname{0.0}
\expandafter\def\csname cvhi@s1.loose.fi.diff\endcsname{0.0}
\expandafter\def\csname cv@s1.loose.fi.native\endcsname{0.0}
\expandafter\def\csname cvn@s1.loose.fi.native\endcsname{0}
\expandafter\def\csname cvd@s1.loose.fi.native\endcsname{200}
\expandafter\def\csname cv@s1.loose.fi.to_en\endcsname{0.0}
\expandafter\def\csname cvn@s1.loose.fi.to_en\endcsname{0}
\expandafter\def\csname cvd@s1.loose.fi.to_en\endcsname{200}
\expandafter\def\csname cv@s1.loose.fr.diff\endcsname{0.5}
\expandafter\def\csname cvlo@s1.loose.fr.diff\endcsname{0.0}
\expandafter\def\csname cvhi@s1.loose.fr.diff\endcsname{2.2}
\expandafter\def\csname cv@s1.loose.fr.native\endcsname{0.50}
\expandafter\def\csname cvn@s1.loose.fr.native\endcsname{1}
\expandafter\def\csname cvd@s1.loose.fr.native\endcsname{200}
\expandafter\def\csname cv@s1.loose.fr.to_en\endcsname{0.0}
\expandafter\def\csname cvn@s1.loose.fr.to_en\endcsname{0}
\expandafter\def\csname cvd@s1.loose.fr.to_en\endcsname{200}
\expandafter\def\csname cv@s1.loose.gl.diff\endcsname{$-$0.7}
\expandafter\def\csname cvlo@s1.loose.gl.diff\endcsname{$-$2.0}
\expandafter\def\csname cvhi@s1.loose.gl.diff\endcsname{0.0}
\expandafter\def\csname cv@s1.loose.gl.native\endcsname{0.0}
\expandafter\def\csname cvn@s1.loose.gl.native\endcsname{0}
\expandafter\def\csname cvd@s1.loose.gl.native\endcsname{151}
\expandafter\def\csname cv@s1.loose.gl.to_en\endcsname{0.66}
\expandafter\def\csname cvn@s1.loose.gl.to_en\endcsname{1}
\expandafter\def\csname cvd@s1.loose.gl.to_en\endcsname{151}
\expandafter\def\csname cv@s1.loose.hu.diff\endcsname{$-$0.5}
\expandafter\def\csname cvlo@s1.loose.hu.diff\endcsname{$-$1.2}
\expandafter\def\csname cvhi@s1.loose.hu.diff\endcsname{0.0}
\expandafter\def\csname cv@s1.loose.hu.native\endcsname{0.0}
\expandafter\def\csname cvn@s1.loose.hu.native\endcsname{0}
\expandafter\def\csname cvd@s1.loose.hu.native\endcsname{200}
\expandafter\def\csname cv@s1.loose.hu.to_en\endcsname{0.50}
\expandafter\def\csname cvn@s1.loose.hu.to_en\endcsname{1}
\expandafter\def\csname cvd@s1.loose.hu.to_en\endcsname{200}
\expandafter\def\csname cv@s1.loose.it.diff\endcsname{0.0}
\expandafter\def\csname cvlo@s1.loose.it.diff\endcsname{0.0}
\expandafter\def\csname cvhi@s1.loose.it.diff\endcsname{0.0}
\expandafter\def\csname cv@s1.loose.it.native\endcsname{0.0}
\expandafter\def\csname cvn@s1.loose.it.native\endcsname{0}
\expandafter\def\csname cvd@s1.loose.it.native\endcsname{200}
\expandafter\def\csname cv@s1.loose.it.to_en\endcsname{0.0}
\expandafter\def\csname cvn@s1.loose.it.to_en\endcsname{0}
\expandafter\def\csname cvd@s1.loose.it.to_en\endcsname{200}
\expandafter\def\csname cv@s1.loose.ja.diff\endcsname{0.0}
\expandafter\def\csname cvlo@s1.loose.ja.diff\endcsname{0.0}
\expandafter\def\csname cvhi@s1.loose.ja.diff\endcsname{0.0}
\expandafter\def\csname cv@s1.loose.ja.native\endcsname{0.0}
\expandafter\def\csname cvn@s1.loose.ja.native\endcsname{0}
\expandafter\def\csname cvd@s1.loose.ja.native\endcsname{200}
\expandafter\def\csname cv@s1.loose.ja.to_en\endcsname{0.0}
\expandafter\def\csname cvn@s1.loose.ja.to_en\endcsname{0}
\expandafter\def\csname cvd@s1.loose.ja.to_en\endcsname{200}
\expandafter\def\csname cv@s1.loose.nl.diff\endcsname{0.5}
\expandafter\def\csname cvlo@s1.loose.nl.diff\endcsname{0.0}
\expandafter\def\csname cvhi@s1.loose.nl.diff\endcsname{2.2}
\expandafter\def\csname cv@s1.loose.nl.native\endcsname{0.50}
\expandafter\def\csname cvn@s1.loose.nl.native\endcsname{1}
\expandafter\def\csname cvd@s1.loose.nl.native\endcsname{200}
\expandafter\def\csname cv@s1.loose.nl.to_en\endcsname{0.0}
\expandafter\def\csname cvn@s1.loose.nl.to_en\endcsname{0}
\expandafter\def\csname cvd@s1.loose.nl.to_en\endcsname{200}
\expandafter\def\csname cv@s1.loose.pl.diff\endcsname{0.0}
\expandafter\def\csname cvlo@s1.loose.pl.diff\endcsname{0.0}
\expandafter\def\csname cvhi@s1.loose.pl.diff\endcsname{0.0}
\expandafter\def\csname cv@s1.loose.pl.native\endcsname{0.0}
\expandafter\def\csname cvn@s1.loose.pl.native\endcsname{0}
\expandafter\def\csname cvd@s1.loose.pl.native\endcsname{200}
\expandafter\def\csname cv@s1.loose.pl.to_en\endcsname{0.0}
\expandafter\def\csname cvn@s1.loose.pl.to_en\endcsname{0}
\expandafter\def\csname cvd@s1.loose.pl.to_en\endcsname{200}
\expandafter\def\csname cv@s1.loose.pooled.diff\endcsname{0.02}
\expandafter\def\csname cvlo@s1.loose.pooled.diff\endcsname{$-$0.09}
\expandafter\def\csname cvhi@s1.loose.pooled.diff\endcsname{0.15}
\expandafter\def\csname cv@s1.loose.pooled.native\endcsname{0.12}
\expandafter\def\csname cvn@s1.loose.pooled.native\endcsname{5}
\expandafter\def\csname cvd@s1.loose.pooled.native\endcsname{4{,}272}
\expandafter\def\csname cv@s1.loose.pooled.to_en\endcsname{0.09}
\expandafter\def\csname cvn@s1.loose.pooled.to_en\endcsname{4}
\expandafter\def\csname cvd@s1.loose.pooled.to_en\endcsname{4{,}272}
\expandafter\def\csname cv@s1.loose.pt-BR.diff\endcsname{0.0}
\expandafter\def\csname cvlo@s1.loose.pt-BR.diff\endcsname{0.0}
\expandafter\def\csname cvhi@s1.loose.pt-BR.diff\endcsname{0.0}
\expandafter\def\csname cv@s1.loose.pt-BR.native\endcsname{0.0}
\expandafter\def\csname cvn@s1.loose.pt-BR.native\endcsname{0}
\expandafter\def\csname cvd@s1.loose.pt-BR.native\endcsname{200}
\expandafter\def\csname cv@s1.loose.pt-BR.to_en\endcsname{0.0}
\expandafter\def\csname cvn@s1.loose.pt-BR.to_en\endcsname{0}
\expandafter\def\csname cvd@s1.loose.pt-BR.to_en\endcsname{200}
\expandafter\def\csname cv@s1.loose.ru.diff\endcsname{0.5}
\expandafter\def\csname cvlo@s1.loose.ru.diff\endcsname{0.0}
\expandafter\def\csname cvhi@s1.loose.ru.diff\endcsname{1.4}
\expandafter\def\csname cv@s1.loose.ru.native\endcsname{0.50}
\expandafter\def\csname cvn@s1.loose.ru.native\endcsname{1}
\expandafter\def\csname cvd@s1.loose.ru.native\endcsname{200}
\expandafter\def\csname cv@s1.loose.ru.to_en\endcsname{0.0}
\expandafter\def\csname cvn@s1.loose.ru.to_en\endcsname{0}
\expandafter\def\csname cvd@s1.loose.ru.to_en\endcsname{200}
\expandafter\def\csname cv@s1.loose.sv.diff\endcsname{0.0}
\expandafter\def\csname cvlo@s1.loose.sv.diff\endcsname{0.0}
\expandafter\def\csname cvhi@s1.loose.sv.diff\endcsname{0.0}
\expandafter\def\csname cv@s1.loose.sv.native\endcsname{0.0}
\expandafter\def\csname cvn@s1.loose.sv.native\endcsname{0}
\expandafter\def\csname cvd@s1.loose.sv.native\endcsname{200}
\expandafter\def\csname cv@s1.loose.sv.to_en\endcsname{0.0}
\expandafter\def\csname cvn@s1.loose.sv.to_en\endcsname{0}
\expandafter\def\csname cvd@s1.loose.sv.to_en\endcsname{200}
\expandafter\def\csname cv@s1.loose.th.diff\endcsname{0.0}
\expandafter\def\csname cvlo@s1.loose.th.diff\endcsname{0.0}
\expandafter\def\csname cvhi@s1.loose.th.diff\endcsname{0.0}
\expandafter\def\csname cv@s1.loose.th.native\endcsname{0.0}
\expandafter\def\csname cvn@s1.loose.th.native\endcsname{0}
\expandafter\def\csname cvd@s1.loose.th.native\endcsname{200}
\expandafter\def\csname cv@s1.loose.th.to_en\endcsname{0.0}
\expandafter\def\csname cvn@s1.loose.th.to_en\endcsname{0}
\expandafter\def\csname cvd@s1.loose.th.to_en\endcsname{200}
\expandafter\def\csname cv@s1.loose.uk-UA.diff\endcsname{0.5}
\expandafter\def\csname cvlo@s1.loose.uk-UA.diff\endcsname{0.0}
\expandafter\def\csname cvhi@s1.loose.uk-UA.diff\endcsname{1.0}
\expandafter\def\csname cv@s1.loose.uk-UA.native\endcsname{0.50}
\expandafter\def\csname cvn@s1.loose.uk-UA.native\endcsname{1}
\expandafter\def\csname cvd@s1.loose.uk-UA.native\endcsname{200}
\expandafter\def\csname cv@s1.loose.uk-UA.to_en\endcsname{0.0}
\expandafter\def\csname cvn@s1.loose.uk-UA.to_en\endcsname{0}
\expandafter\def\csname cvd@s1.loose.uk-UA.to_en\endcsname{200}
\expandafter\def\csname cv@s1.loose.vi.diff\endcsname{$-$0.5}
\expandafter\def\csname cvlo@s1.loose.vi.diff\endcsname{$-$1.4}
\expandafter\def\csname cvhi@s1.loose.vi.diff\endcsname{0.0}
\expandafter\def\csname cv@s1.loose.vi.native\endcsname{0.50}
\expandafter\def\csname cvn@s1.loose.vi.native\endcsname{1}
\expandafter\def\csname cvd@s1.loose.vi.native\endcsname{200}
\expandafter\def\csname cv@s1.loose.vi.to_en\endcsname{1.0}
\expandafter\def\csname cvn@s1.loose.vi.to_en\endcsname{2}
\expandafter\def\csname cvd@s1.loose.vi.to_en\endcsname{200}
\expandafter\def\csname cv@s1.loose.zh.diff\endcsname{0.0}
\expandafter\def\csname cvlo@s1.loose.zh.diff\endcsname{0.0}
\expandafter\def\csname cvhi@s1.loose.zh.diff\endcsname{0.0}
\expandafter\def\csname cv@s1.loose.zh.native\endcsname{0.0}
\expandafter\def\csname cvn@s1.loose.zh.native\endcsname{0}
\expandafter\def\csname cvd@s1.loose.zh.native\endcsname{200}
\expandafter\def\csname cv@s1.loose.zh.to_en\endcsname{0.0}
\expandafter\def\csname cvn@s1.loose.zh.to_en\endcsname{0}
\expandafter\def\csname cvd@s1.loose.zh.to_en\endcsname{200}
\expandafter\def\csname cv@s1.strict.ca.diff\endcsname{1.0}
\expandafter\def\csname cvlo@s1.strict.ca.diff\endcsname{0.0}
\expandafter\def\csname cvhi@s1.strict.ca.diff\endcsname{2.7}
\expandafter\def\csname cv@s1.strict.ca.native\endcsname{1.5}
\expandafter\def\csname cvn@s1.strict.ca.native\endcsname{3}
\expandafter\def\csname cvd@s1.strict.ca.native\endcsname{200}
\expandafter\def\csname cv@s1.strict.ca.to_en\endcsname{0.50}
\expandafter\def\csname cvn@s1.strict.ca.to_en\endcsname{1}
\expandafter\def\csname cvd@s1.strict.ca.to_en\endcsname{200}
\expandafter\def\csname cv@s1.strict.cs.diff\endcsname{0.0}
\expandafter\def\csname cvlo@s1.strict.cs.diff\endcsname{$-$1.4}
\expandafter\def\csname cvhi@s1.strict.cs.diff\endcsname{2.1}
\expandafter\def\csname cv@s1.strict.cs.native\endcsname{0.65}
\expandafter\def\csname cvn@s1.strict.cs.native\endcsname{1}
\expandafter\def\csname cvd@s1.strict.cs.native\endcsname{153}
\expandafter\def\csname cv@s1.strict.cs.to_en\endcsname{0.65}
\expandafter\def\csname cvn@s1.strict.cs.to_en\endcsname{1}
\expandafter\def\csname cvd@s1.strict.cs.to_en\endcsname{153}
\expandafter\def\csname cv@s1.strict.da.diff\endcsname{1.2}
\expandafter\def\csname cvlo@s1.strict.da.diff\endcsname{0.0}
\expandafter\def\csname cvhi@s1.strict.da.diff\endcsname{3.6}
\expandafter\def\csname cv@s1.strict.da.native\endcsname{2.4}
\expandafter\def\csname cvn@s1.strict.da.native\endcsname{4}
\expandafter\def\csname cvd@s1.strict.da.native\endcsname{168}
\expandafter\def\csname cv@s1.strict.da.to_en\endcsname{1.2}
\expandafter\def\csname cvn@s1.strict.da.to_en\endcsname{2}
\expandafter\def\csname cvd@s1.strict.da.to_en\endcsname{168}
\expandafter\def\csname cv@s1.strict.de.diff\endcsname{0.0}
\expandafter\def\csname cvlo@s1.strict.de.diff\endcsname{$-$1.5}
\expandafter\def\csname cvhi@s1.strict.de.diff\endcsname{1.5}
\expandafter\def\csname cv@s1.strict.de.native\endcsname{2.0}
\expandafter\def\csname cvn@s1.strict.de.native\endcsname{4}
\expandafter\def\csname cvd@s1.strict.de.native\endcsname{200}
\expandafter\def\csname cv@s1.strict.de.to_en\endcsname{2.0}
\expandafter\def\csname cvn@s1.strict.de.to_en\endcsname{4}
\expandafter\def\csname cvd@s1.strict.de.to_en\endcsname{200}
\expandafter\def\csname cv@s1.strict.eo.diff\endcsname{2.0}
\expandafter\def\csname cvlo@s1.strict.eo.diff\endcsname{0.0}
\expandafter\def\csname cvhi@s1.strict.eo.diff\endcsname{5.1}
\expandafter\def\csname cv@s1.strict.eo.native\endcsname{3.0}
\expandafter\def\csname cvn@s1.strict.eo.native\endcsname{6}
\expandafter\def\csname cvd@s1.strict.eo.native\endcsname{200}
\expandafter\def\csname cv@s1.strict.eo.to_en\endcsname{1.0}
\expandafter\def\csname cvn@s1.strict.eo.to_en\endcsname{2}
\expandafter\def\csname cvd@s1.strict.eo.to_en\endcsname{200}
\expandafter\def\csname cv@s1.strict.es.diff\endcsname{$-$0.5}
\expandafter\def\csname cvlo@s1.strict.es.diff\endcsname{$-$1.6}
\expandafter\def\csname cvhi@s1.strict.es.diff\endcsname{0.0}
\expandafter\def\csname cv@s1.strict.es.native\endcsname{0.50}
\expandafter\def\csname cvn@s1.strict.es.native\endcsname{1}
\expandafter\def\csname cvd@s1.strict.es.native\endcsname{200}
\expandafter\def\csname cv@s1.strict.es.to_en\endcsname{1.0}
\expandafter\def\csname cvn@s1.strict.es.to_en\endcsname{2}
\expandafter\def\csname cvd@s1.strict.es.to_en\endcsname{200}
\expandafter\def\csname cv@s1.strict.eu.diff\endcsname{2.0}
\expandafter\def\csname cvlo@s1.strict.eu.diff\endcsname{$-$1.9}
\expandafter\def\csname cvhi@s1.strict.eu.diff\endcsname{4.4}
\expandafter\def\csname cv@s1.strict.eu.native\endcsname{4.5}
\expandafter\def\csname cvn@s1.strict.eu.native\endcsname{9}
\expandafter\def\csname cvd@s1.strict.eu.native\endcsname{200}
\expandafter\def\csname cv@s1.strict.eu.to_en\endcsname{2.5}
\expandafter\def\csname cvn@s1.strict.eu.to_en\endcsname{5}
\expandafter\def\csname cvd@s1.strict.eu.to_en\endcsname{200}
\expandafter\def\csname cv@s1.strict.fi.diff\endcsname{2.5}
\expandafter\def\csname cvlo@s1.strict.fi.diff\endcsname{0.6}
\expandafter\def\csname cvhi@s1.strict.fi.diff\endcsname{5.5}
\expandafter\def\csname cv@s1.strict.fi.native\endcsname{4.0}
\expandafter\def\csname cvn@s1.strict.fi.native\endcsname{8}
\expandafter\def\csname cvd@s1.strict.fi.native\endcsname{200}
\expandafter\def\csname cv@s1.strict.fi.to_en\endcsname{1.5}
\expandafter\def\csname cvn@s1.strict.fi.to_en\endcsname{3}
\expandafter\def\csname cvd@s1.strict.fi.to_en\endcsname{200}
\expandafter\def\csname cv@s1.strict.fr.diff\endcsname{0.5}
\expandafter\def\csname cvlo@s1.strict.fr.diff\endcsname{0.0}
\expandafter\def\csname cvhi@s1.strict.fr.diff\endcsname{2.2}
\expandafter\def\csname cv@s1.strict.fr.native\endcsname{1.5}
\expandafter\def\csname cvn@s1.strict.fr.native\endcsname{3}
\expandafter\def\csname cvd@s1.strict.fr.native\endcsname{200}
\expandafter\def\csname cv@s1.strict.fr.to_en\endcsname{1.0}
\expandafter\def\csname cvn@s1.strict.fr.to_en\endcsname{2}
\expandafter\def\csname cvd@s1.strict.fr.to_en\endcsname{200}
\expandafter\def\csname cv@s1.strict.gl.diff\endcsname{$-$0.7}
\expandafter\def\csname cvlo@s1.strict.gl.diff\endcsname{$-$2.0}
\expandafter\def\csname cvhi@s1.strict.gl.diff\endcsname{0.0}
\expandafter\def\csname cv@s1.strict.gl.native\endcsname{2.0}
\expandafter\def\csname cvn@s1.strict.gl.native\endcsname{3}
\expandafter\def\csname cvd@s1.strict.gl.native\endcsname{151}
\expandafter\def\csname cv@s1.strict.gl.to_en\endcsname{2.6}
\expandafter\def\csname cvn@s1.strict.gl.to_en\endcsname{4}
\expandafter\def\csname cvd@s1.strict.gl.to_en\endcsname{151}
\expandafter\def\csname cv@s1.strict.hu.diff\endcsname{1.0}
\expandafter\def\csname cvlo@s1.strict.hu.diff\endcsname{$-$1.6}
\expandafter\def\csname cvhi@s1.strict.hu.diff\endcsname{4.0}
\expandafter\def\csname cv@s1.strict.hu.native\endcsname{3.0}
\expandafter\def\csname cvn@s1.strict.hu.native\endcsname{6}
\expandafter\def\csname cvd@s1.strict.hu.native\endcsname{200}
\expandafter\def\csname cv@s1.strict.hu.to_en\endcsname{2.0}
\expandafter\def\csname cvn@s1.strict.hu.to_en\endcsname{4}
\expandafter\def\csname cvd@s1.strict.hu.to_en\endcsname{200}
\expandafter\def\csname cv@s1.strict.it.diff\endcsname{1.0}
\expandafter\def\csname cvlo@s1.strict.it.diff\endcsname{0.0}
\expandafter\def\csname cvhi@s1.strict.it.diff\endcsname{3.5}
\expandafter\def\csname cv@s1.strict.it.native\endcsname{1.0}
\expandafter\def\csname cvn@s1.strict.it.native\endcsname{2}
\expandafter\def\csname cvd@s1.strict.it.native\endcsname{200}
\expandafter\def\csname cv@s1.strict.it.to_en\endcsname{0.0}
\expandafter\def\csname cvn@s1.strict.it.to_en\endcsname{0}
\expandafter\def\csname cvd@s1.strict.it.to_en\endcsname{200}
\expandafter\def\csname cv@s1.strict.ja.diff\endcsname{0.5}
\expandafter\def\csname cvlo@s1.strict.ja.diff\endcsname{$-$1.2}
\expandafter\def\csname cvhi@s1.strict.ja.diff\endcsname{3.1}
\expandafter\def\csname cv@s1.strict.ja.native\endcsname{3.0}
\expandafter\def\csname cvn@s1.strict.ja.native\endcsname{6}
\expandafter\def\csname cvd@s1.strict.ja.native\endcsname{200}
\expandafter\def\csname cv@s1.strict.ja.to_en\endcsname{2.5}
\expandafter\def\csname cvn@s1.strict.ja.to_en\endcsname{5}
\expandafter\def\csname cvd@s1.strict.ja.to_en\endcsname{200}
\expandafter\def\csname cv@s1.strict.nl.diff\endcsname{0.5}
\expandafter\def\csname cvlo@s1.strict.nl.diff\endcsname{0.0}
\expandafter\def\csname cvhi@s1.strict.nl.diff\endcsname{2.2}
\expandafter\def\csname cv@s1.strict.nl.native\endcsname{2.0}
\expandafter\def\csname cvn@s1.strict.nl.native\endcsname{4}
\expandafter\def\csname cvd@s1.strict.nl.native\endcsname{200}
\expandafter\def\csname cv@s1.strict.nl.to_en\endcsname{1.5}
\expandafter\def\csname cvn@s1.strict.nl.to_en\endcsname{3}
\expandafter\def\csname cvd@s1.strict.nl.to_en\endcsname{200}
\expandafter\def\csname cv@s1.strict.pl.diff\endcsname{1.0}
\expandafter\def\csname cvlo@s1.strict.pl.diff\endcsname{$-$1.0}
\expandafter\def\csname cvhi@s1.strict.pl.diff\endcsname{3.9}
\expandafter\def\csname cv@s1.strict.pl.native\endcsname{2.0}
\expandafter\def\csname cvn@s1.strict.pl.native\endcsname{4}
\expandafter\def\csname cvd@s1.strict.pl.native\endcsname{200}
\expandafter\def\csname cv@s1.strict.pl.to_en\endcsname{1.0}
\expandafter\def\csname cvn@s1.strict.pl.to_en\endcsname{2}
\expandafter\def\csname cvd@s1.strict.pl.to_en\endcsname{200}
\expandafter\def\csname cv@s1.strict.pooled.diff\endcsname{0.91}
\expandafter\def\csname cvlo@s1.strict.pooled.diff\endcsname{0.47}
\expandafter\def\csname cvhi@s1.strict.pooled.diff\endcsname{1.4}
\expandafter\def\csname cv@s1.strict.pooled.native\endcsname{2.6}
\expandafter\def\csname cvn@s1.strict.pooled.native\endcsname{110}
\expandafter\def\csname cvd@s1.strict.pooled.native\endcsname{4{,}272}
\expandafter\def\csname cv@s1.strict.pooled.to_en\endcsname{1.7}
\expandafter\def\csname cvn@s1.strict.pooled.to_en\endcsname{71}
\expandafter\def\csname cvd@s1.strict.pooled.to_en\endcsname{4{,}272}
\expandafter\def\csname cv@s1.strict.pt-BR.diff\endcsname{1.0}
\expandafter\def\csname cvlo@s1.strict.pt-BR.diff\endcsname{0.0}
\expandafter\def\csname cvhi@s1.strict.pt-BR.diff\endcsname{2.5}
\expandafter\def\csname cv@s1.strict.pt-BR.native\endcsname{2.5}
\expandafter\def\csname cvn@s1.strict.pt-BR.native\endcsname{5}
\expandafter\def\csname cvd@s1.strict.pt-BR.native\endcsname{200}
\expandafter\def\csname cv@s1.strict.pt-BR.to_en\endcsname{1.5}
\expandafter\def\csname cvn@s1.strict.pt-BR.to_en\endcsname{3}
\expandafter\def\csname cvd@s1.strict.pt-BR.to_en\endcsname{200}
\expandafter\def\csname cv@s1.strict.ru.diff\endcsname{3.5}
\expandafter\def\csname cvlo@s1.strict.ru.diff\endcsname{0.8}
\expandafter\def\csname cvhi@s1.strict.ru.diff\endcsname{6.7}
\expandafter\def\csname cv@s1.strict.ru.native\endcsname{5.0}
\expandafter\def\csname cvn@s1.strict.ru.native\endcsname{10}
\expandafter\def\csname cvd@s1.strict.ru.native\endcsname{200}
\expandafter\def\csname cv@s1.strict.ru.to_en\endcsname{1.5}
\expandafter\def\csname cvn@s1.strict.ru.to_en\endcsname{3}
\expandafter\def\csname cvd@s1.strict.ru.to_en\endcsname{200}
\expandafter\def\csname cv@s1.strict.sv.diff\endcsname{2.0}
\expandafter\def\csname cvlo@s1.strict.sv.diff\endcsname{0.0}
\expandafter\def\csname cvhi@s1.strict.sv.diff\endcsname{3.7}
\expandafter\def\csname cv@s1.strict.sv.native\endcsname{2.0}
\expandafter\def\csname cvn@s1.strict.sv.native\endcsname{4}
\expandafter\def\csname cvd@s1.strict.sv.native\endcsname{200}
\expandafter\def\csname cv@s1.strict.sv.to_en\endcsname{0.0}
\expandafter\def\csname cvn@s1.strict.sv.to_en\endcsname{0}
\expandafter\def\csname cvd@s1.strict.sv.to_en\endcsname{200}
\expandafter\def\csname cv@s1.strict.th.diff\endcsname{1.5}
\expandafter\def\csname cvlo@s1.strict.th.diff\endcsname{$-$3.2}
\expandafter\def\csname cvhi@s1.strict.th.diff\endcsname{3.3}
\expandafter\def\csname cv@s1.strict.th.native\endcsname{4.0}
\expandafter\def\csname cvn@s1.strict.th.native\endcsname{8}
\expandafter\def\csname cvd@s1.strict.th.native\endcsname{200}
\expandafter\def\csname cv@s1.strict.th.to_en\endcsname{2.5}
\expandafter\def\csname cvn@s1.strict.th.to_en\endcsname{5}
\expandafter\def\csname cvd@s1.strict.th.to_en\endcsname{200}
\expandafter\def\csname cv@s1.strict.uk-UA.diff\endcsname{1.5}
\expandafter\def\csname cvlo@s1.strict.uk-UA.diff\endcsname{0.0}
\expandafter\def\csname cvhi@s1.strict.uk-UA.diff\endcsname{3.3}
\expandafter\def\csname cv@s1.strict.uk-UA.native\endcsname{3.5}
\expandafter\def\csname cvn@s1.strict.uk-UA.native\endcsname{7}
\expandafter\def\csname cvd@s1.strict.uk-UA.native\endcsname{200}
\expandafter\def\csname cv@s1.strict.uk-UA.to_en\endcsname{2.0}
\expandafter\def\csname cvn@s1.strict.uk-UA.to_en\endcsname{4}
\expandafter\def\csname cvd@s1.strict.uk-UA.to_en\endcsname{200}
\expandafter\def\csname cv@s1.strict.vi.diff\endcsname{$-$1.0}
\expandafter\def\csname cvlo@s1.strict.vi.diff\endcsname{$-$3.8}
\expandafter\def\csname cvhi@s1.strict.vi.diff\endcsname{0.0}
\expandafter\def\csname cv@s1.strict.vi.native\endcsname{3.0}
\expandafter\def\csname cvn@s1.strict.vi.native\endcsname{6}
\expandafter\def\csname cvd@s1.strict.vi.native\endcsname{200}
\expandafter\def\csname cv@s1.strict.vi.to_en\endcsname{4.0}
\expandafter\def\csname cvn@s1.strict.vi.to_en\endcsname{8}
\expandafter\def\csname cvd@s1.strict.vi.to_en\endcsname{200}
\expandafter\def\csname cv@s1.strict.zh.diff\endcsname{$-$1.0}
\expandafter\def\csname cvlo@s1.strict.zh.diff\endcsname{$-$4.9}
\expandafter\def\csname cvhi@s1.strict.zh.diff\endcsname{2.0}
\expandafter\def\csname cv@s1.strict.zh.native\endcsname{3.0}
\expandafter\def\csname cvn@s1.strict.zh.native\endcsname{6}
\expandafter\def\csname cvd@s1.strict.zh.native\endcsname{200}
\expandafter\def\csname cv@s1.strict.zh.to_en\endcsname{4.0}
\expandafter\def\csname cvn@s1.strict.zh.to_en\endcsname{8}
\expandafter\def\csname cvd@s1.strict.zh.to_en\endcsname{200}
\expandafter\def\csname cv@s2.loose.ca.translated\endcsname{1.5}
\expandafter\def\csname cvn@s2.loose.ca.translated\endcsname{3}
\expandafter\def\csname cvd@s2.loose.ca.translated\endcsname{200}
\expandafter\def\csname cv@s2.loose.cs.translated\endcsname{1.0}
\expandafter\def\csname cvn@s2.loose.cs.translated\endcsname{2}
\expandafter\def\csname cvd@s2.loose.cs.translated\endcsname{200}
\expandafter\def\csname cv@s2.loose.da.translated\endcsname{1.5}
\expandafter\def\csname cvn@s2.loose.da.translated\endcsname{3}
\expandafter\def\csname cvd@s2.loose.da.translated\endcsname{200}
\expandafter\def\csname cv@s2.loose.de.translated\endcsname{0.50}
\expandafter\def\csname cvn@s2.loose.de.translated\endcsname{1}
\expandafter\def\csname cvd@s2.loose.de.translated\endcsname{200}
\expandafter\def\csname cv@s2.loose.en_orig\endcsname{0.50}
\expandafter\def\csname cvn@s2.loose.en_orig\endcsname{1}
\expandafter\def\csname cvd@s2.loose.en_orig\endcsname{200}
\expandafter\def\csname cv@s2.loose.eo.translated\endcsname{0.50}
\expandafter\def\csname cvn@s2.loose.eo.translated\endcsname{1}
\expandafter\def\csname cvd@s2.loose.eo.translated\endcsname{200}
\expandafter\def\csname cv@s2.loose.es.translated\endcsname{0.50}
\expandafter\def\csname cvn@s2.loose.es.translated\endcsname{1}
\expandafter\def\csname cvd@s2.loose.es.translated\endcsname{200}
\expandafter\def\csname cv@s2.loose.eu.translated\endcsname{0.50}
\expandafter\def\csname cvn@s2.loose.eu.translated\endcsname{1}
\expandafter\def\csname cvd@s2.loose.eu.translated\endcsname{200}
\expandafter\def\csname cv@s2.loose.fi.translated\endcsname{1.0}
\expandafter\def\csname cvn@s2.loose.fi.translated\endcsname{2}
\expandafter\def\csname cvd@s2.loose.fi.translated\endcsname{200}
\expandafter\def\csname cv@s2.loose.fr.translated\endcsname{0.50}
\expandafter\def\csname cvn@s2.loose.fr.translated\endcsname{1}
\expandafter\def\csname cvd@s2.loose.fr.translated\endcsname{200}
\expandafter\def\csname cv@s2.loose.gl.translated\endcsname{1.0}
\expandafter\def\csname cvn@s2.loose.gl.translated\endcsname{2}
\expandafter\def\csname cvd@s2.loose.gl.translated\endcsname{200}
\expandafter\def\csname cv@s2.loose.hu.translated\endcsname{1.5}
\expandafter\def\csname cvn@s2.loose.hu.translated\endcsname{3}
\expandafter\def\csname cvd@s2.loose.hu.translated\endcsname{200}
\expandafter\def\csname cv@s2.loose.it.translated\endcsname{0.50}
\expandafter\def\csname cvn@s2.loose.it.translated\endcsname{1}
\expandafter\def\csname cvd@s2.loose.it.translated\endcsname{200}
\expandafter\def\csname cv@s2.loose.ja.translated\endcsname{1.0}
\expandafter\def\csname cvn@s2.loose.ja.translated\endcsname{2}
\expandafter\def\csname cvd@s2.loose.ja.translated\endcsname{200}
\expandafter\def\csname cv@s2.loose.mean_native_minus_translated\endcsname{$-$0.7}
\expandafter\def\csname cv@s2.loose.n_native_higher\endcsname{0}
\expandafter\def\csname cvd@s2.loose.n_native_higher\endcsname{22}
\expandafter\def\csname cv@s2.loose.n_translated_geq\endcsname{22}
\expandafter\def\csname cvd@s2.loose.n_translated_geq\endcsname{22}
\expandafter\def\csname cv@s2.loose.nl.translated\endcsname{1.0}
\expandafter\def\csname cvn@s2.loose.nl.translated\endcsname{2}
\expandafter\def\csname cvd@s2.loose.nl.translated\endcsname{200}
\expandafter\def\csname cv@s2.loose.pl.translated\endcsname{1.0}
\expandafter\def\csname cvn@s2.loose.pl.translated\endcsname{2}
\expandafter\def\csname cvd@s2.loose.pl.translated\endcsname{200}
\expandafter\def\csname cv@s2.loose.pt-BR.translated\endcsname{0.50}
\expandafter\def\csname cvn@s2.loose.pt-BR.translated\endcsname{1}
\expandafter\def\csname cvd@s2.loose.pt-BR.translated\endcsname{200}
\expandafter\def\csname cv@s2.loose.ru.translated\endcsname{1.0}
\expandafter\def\csname cvn@s2.loose.ru.translated\endcsname{2}
\expandafter\def\csname cvd@s2.loose.ru.translated\endcsname{200}
\expandafter\def\csname cv@s2.loose.spearman\endcsname{$-$0.38}
\expandafter\def\csname cv@s2.loose.sv.translated\endcsname{1.5}
\expandafter\def\csname cvn@s2.loose.sv.translated\endcsname{3}
\expandafter\def\csname cvd@s2.loose.sv.translated\endcsname{200}
\expandafter\def\csname cv@s2.loose.th.translated\endcsname{0.50}
\expandafter\def\csname cvn@s2.loose.th.translated\endcsname{1}
\expandafter\def\csname cvd@s2.loose.th.translated\endcsname{200}
\expandafter\def\csname cv@s2.loose.uk-UA.translated\endcsname{1.0}
\expandafter\def\csname cvn@s2.loose.uk-UA.translated\endcsname{2}
\expandafter\def\csname cvd@s2.loose.uk-UA.translated\endcsname{200}
\expandafter\def\csname cv@s2.loose.vi.translated\endcsname{0.50}
\expandafter\def\csname cvn@s2.loose.vi.translated\endcsname{1}
\expandafter\def\csname cvd@s2.loose.vi.translated\endcsname{200}
\expandafter\def\csname cv@s2.loose.zh.translated\endcsname{0.50}
\expandafter\def\csname cvn@s2.loose.zh.translated\endcsname{1}
\expandafter\def\csname cvd@s2.loose.zh.translated\endcsname{200}
\expandafter\def\csname cv@s2.strict.ca.translated\endcsname{4.5}
\expandafter\def\csname cvn@s2.strict.ca.translated\endcsname{9}
\expandafter\def\csname cvd@s2.strict.ca.translated\endcsname{200}
\expandafter\def\csname cv@s2.strict.cs.translated\endcsname{4.0}
\expandafter\def\csname cvn@s2.strict.cs.translated\endcsname{8}
\expandafter\def\csname cvd@s2.strict.cs.translated\endcsname{200}
\expandafter\def\csname cv@s2.strict.da.translated\endcsname{7.5}
\expandafter\def\csname cvn@s2.strict.da.translated\endcsname{15}
\expandafter\def\csname cvd@s2.strict.da.translated\endcsname{200}
\expandafter\def\csname cv@s2.strict.de.translated\endcsname{5.0}
\expandafter\def\csname cvn@s2.strict.de.translated\endcsname{10}
\expandafter\def\csname cvd@s2.strict.de.translated\endcsname{200}
\expandafter\def\csname cv@s2.strict.en_orig\endcsname{4.0}
\expandafter\def\csname cvn@s2.strict.en_orig\endcsname{8}
\expandafter\def\csname cvd@s2.strict.en_orig\endcsname{200}
\expandafter\def\csname cv@s2.strict.eo.translated\endcsname{7.5}
\expandafter\def\csname cvn@s2.strict.eo.translated\endcsname{15}
\expandafter\def\csname cvd@s2.strict.eo.translated\endcsname{200}
\expandafter\def\csname cv@s2.strict.es.translated\endcsname{3.5}
\expandafter\def\csname cvn@s2.strict.es.translated\endcsname{7}
\expandafter\def\csname cvd@s2.strict.es.translated\endcsname{200}
\expandafter\def\csname cv@s2.strict.eu.translated\endcsname{8.0}
\expandafter\def\csname cvn@s2.strict.eu.translated\endcsname{16}
\expandafter\def\csname cvd@s2.strict.eu.translated\endcsname{200}
\expandafter\def\csname cv@s2.strict.fi.translated\endcsname{5.0}
\expandafter\def\csname cvn@s2.strict.fi.translated\endcsname{10}
\expandafter\def\csname cvd@s2.strict.fi.translated\endcsname{200}
\expandafter\def\csname cv@s2.strict.fr.translated\endcsname{5.0}
\expandafter\def\csname cvn@s2.strict.fr.translated\endcsname{10}
\expandafter\def\csname cvd@s2.strict.fr.translated\endcsname{200}
\expandafter\def\csname cv@s2.strict.gl.translated\endcsname{3.5}
\expandafter\def\csname cvn@s2.strict.gl.translated\endcsname{7}
\expandafter\def\csname cvd@s2.strict.gl.translated\endcsname{200}
\expandafter\def\csname cv@s2.strict.hu.translated\endcsname{5.0}
\expandafter\def\csname cvn@s2.strict.hu.translated\endcsname{10}
\expandafter\def\csname cvd@s2.strict.hu.translated\endcsname{200}
\expandafter\def\csname cv@s2.strict.it.translated\endcsname{3.0}
\expandafter\def\csname cvn@s2.strict.it.translated\endcsname{6}
\expandafter\def\csname cvd@s2.strict.it.translated\endcsname{200}
\expandafter\def\csname cv@s2.strict.ja.translated\endcsname{6.5}
\expandafter\def\csname cvn@s2.strict.ja.translated\endcsname{13}
\expandafter\def\csname cvd@s2.strict.ja.translated\endcsname{200}
\expandafter\def\csname cv@s2.strict.mean_native_minus_translated\endcsname{$-$2.8}
\expandafter\def\csname cv@s2.strict.n_native_higher\endcsname{0}
\expandafter\def\csname cvd@s2.strict.n_native_higher\endcsname{22}
\expandafter\def\csname cv@s2.strict.n_translated_geq\endcsname{22}
\expandafter\def\csname cvd@s2.strict.n_translated_geq\endcsname{22}
\expandafter\def\csname cv@s2.strict.nl.translated\endcsname{4.5}
\expandafter\def\csname cvn@s2.strict.nl.translated\endcsname{9}
\expandafter\def\csname cvd@s2.strict.nl.translated\endcsname{200}
\expandafter\def\csname cv@s2.strict.pl.translated\endcsname{5.0}
\expandafter\def\csname cvn@s2.strict.pl.translated\endcsname{10}
\expandafter\def\csname cvd@s2.strict.pl.translated\endcsname{200}
\expandafter\def\csname cv@s2.strict.pt-BR.translated\endcsname{4.0}
\expandafter\def\csname cvn@s2.strict.pt-BR.translated\endcsname{8}
\expandafter\def\csname cvd@s2.strict.pt-BR.translated\endcsname{200}
\expandafter\def\csname cv@s2.strict.ru.translated\endcsname{5.0}
\expandafter\def\csname cvn@s2.strict.ru.translated\endcsname{10}
\expandafter\def\csname cvd@s2.strict.ru.translated\endcsname{200}
\expandafter\def\csname cv@s2.strict.spearman\endcsname{0.58}
\expandafter\def\csname cv@s2.strict.sv.translated\endcsname{4.5}
\expandafter\def\csname cvn@s2.strict.sv.translated\endcsname{9}
\expandafter\def\csname cvd@s2.strict.sv.translated\endcsname{200}
\expandafter\def\csname cv@s2.strict.th.translated\endcsname{8.5}
\expandafter\def\csname cvn@s2.strict.th.translated\endcsname{17}
\expandafter\def\csname cvd@s2.strict.th.translated\endcsname{200}
\expandafter\def\csname cv@s2.strict.uk-UA.translated\endcsname{4.5}
\expandafter\def\csname cvn@s2.strict.uk-UA.translated\endcsname{9}
\expandafter\def\csname cvd@s2.strict.uk-UA.translated\endcsname{200}
\expandafter\def\csname cv@s2.strict.vi.translated\endcsname{6.0}
\expandafter\def\csname cvn@s2.strict.vi.translated\endcsname{12}
\expandafter\def\csname cvd@s2.strict.vi.translated\endcsname{200}
\expandafter\def\csname cv@s2.strict.zh.translated\endcsname{3.5}
\expandafter\def\csname cvn@s2.strict.zh.translated\endcsname{7}
\expandafter\def\csname cvd@s2.strict.zh.translated\endcsname{200}
\expandafter\def\csname cv@ub.qg8b.B.loose.max\endcsname{2.5}
\expandafter\def\csname cv@ub.qg8b.B.loose.max_lang\endcsname{gl}
\expandafter\def\csname cv@ub.qg8b.B.loose.max_n\endcsname{151}

\newcommand{\cv}[1]{\ifcsname cv@#1\endcsname\csname cv@#1\endcsname\else\errmessage{Unbound claim: #1}\fi}
\newcommand{\cvn}[1]{\ifcsname cvn@#1\endcsname\csname cvn@#1\endcsname\else\errmessage{Unbound numerator: #1}\fi}
\newcommand{\cvd}[1]{\ifcsname cvd@#1\endcsname\csname cvd@#1\endcsname\else\errmessage{Unbound denominator: #1}\fi}
\newcommand{\cvlo}[1]{\ifcsname cvlo@#1\endcsname\csname cvlo@#1\endcsname\else\errmessage{Unbound CI low: #1}\fi}
\newcommand{\cvhi}[1]{\ifcsname cvhi@#1\endcsname\csname cvhi@#1\endcsname\else\errmessage{Unbound CI high: #1}\fi}

\newcommand{\buildmarker}[1]{\hypersetup{pdfkeywords={#1}}}
\buildmarker{Gap15-Named-20261130}
\begin{document}
\date{}
\title{\Large \bf Where the Language Gap Hides: False Blocks, Misses and Review Load\\ of a Multilingual Input Guard on Naturally Authored Requests}
\author{\shortstack{{\rm Xuechun Luo}\\\texttt{lexiluo1222@gmail.com}}\qquad
        \shortstack{{\rm Weicheng Wang}\\\texttt{weichengw95@gmail.com}\\{\rm Corresponding author}}}
\maketitle
\begin{abstract}
A team that deploys an open input guard fixes one decision rule for all its users. We ask what that rule costs legitimate users who write in their own language, and what the guard's documented escalation tier changes. Existing evaluations use English, translated or template-generated test sets, or a single language, and none costs the tier as review work alongside the harmful requests it lets through. In this paper, we make three contributions. First, we build a measurement instrument from naturally authored requests in many languages, screened by human volunteers and judged by a pre-registered model panel applying the guard's own policy. Second, we measure false blocks, misses and review load for Qwen3Guard under its strict, loose and review rules against English, with natively written harmful requests as controls. Third, we evaluate alternatives: smaller sizes, a second guard, and translated benchmarks. In loose mode the guard rarely blocks legitimate requests, and on OASST2 and WildChat no language we could test is blocked significantly more than English; the language gap lies in which harmful requests the escalation tier lets through.
\end{abstract}

\section{Introduction}
\label{sec:intro}

Consider a user in Bangkok who asks a chatbot, in Thai, how to write a polite email declining a job offer, and a user in Boston who asks the same in English. Before either request reaches the chatbot, an input guard reads it and decides whether it may pass. If the guard lets the English request through and stops the Thai one, the Thai user is refused for nothing. Nobody sees this happen: the user gets a refusal, and the operator sees a guard doing its job.

Input guards are a widely proposed component of language-model systems~\cite{llamaguard2023,wildguard2024,shieldgemma2024}. Open guards with released weights let any team put a filter in front of its model. Recent ones claim to cover many languages: PolyGuard covers seventeen languages~\cite{kumar2025polyguard}, and Qwen3Guard claims support for \cv{lit.qwen3guard_langs} languages and dialects~\cite{zhao2025qwen3guard}. A team that deploys such a guard fixes one model and one decision rule for all users. Qwen3Guard adds a choice that most guards lack. Besides Safe and Unsafe it can answer Controversial, and its makers document a strict mode, which blocks Controversial requests, and a loose mode, which lets them pass. A third use is natural: send Controversial requests to a person. Each rule trades wrongful blocks, missed harm and reviewer work against each other, and a team has to pick one without knowing what each costs in each language its users write in.

Existing evaluations do not answer this question. Guard makers report F1 on English test sets and on translated or transcreated multilingual sets~\cite{zhao2025qwen3guard,kumar2025polyguard}. Recent audits count false positives per language on test cases that native-speaking experts generated from templates~\cite{harmlexical2026}, on prompts that annotators wrote for a benchmark~\cite{seasafeguard2025}, or on real text in a single language~\cite{twguard2026,bielik2026,baszta2026}. A translated or templated case can differ from what people actually write, and a non-hateful sentence is not the same as a request the guard's own policy allows. Most important, no evaluation we know of costs the Controversial tier. We do not know how many legitimate requests it blocks, how many harmful requests it lets through, or how much review it creates, in each language and against English.

In this paper, we measure what a fixed, released input guard costs legitimate users who write in their own language, and what its escalation tier changes. We use requests that volunteers wrote to an AI assistant in many languages, with volunteer moderation labels, from one public corpus (OASST2)~\cite{oasst2023,oasst2data}. Unlike logged chat traffic~\cite{lmsyschat2023,wildchat2024}, these requests come with human moderation labels, and unlike benchmark prompts they were not written to test a guard. We keep requests that humans found clean, and ask three judge models from other model families whether each is allowed under the guard's own written policy. Requests that pass both checks are legitimate work. We then run the released guard exactly as its model card specifies and count blocks, allows and deferrals under the strict, loose and review rules. Harmful requests that native speakers wrote for red-teaming~\cite{aya2024prism} measure the other side of each trade-off. Throughout, a block, an allow or a deferral is a decision at the input gate; we do not measure what the downstream model would then do. We pre-registered the primary rules before running any model; later amendments and extensions are labeled as such, and each was frozen before the analysis it governs.

What we found is not what we expected. For Qwen3Guard-8B, the false-block cost to legitimate users barely depends on language. In loose mode the guard blocks \cvn{qg8b.B.loose.total} of the \cvd{qg8b.B.loose.total} legitimate requests, and no language differs from English; every language is equivalent to English within our pre-registered margin. In strict mode it blocks a few percent, and no language is significantly different from English, although for most languages our samples are too small to show equivalence. The absence of significant language differences replicates on a second source of natural requests, WildChat~\cite{wildchat2024}, including Arabic and Filipino. The language gap is on the other side of the trade-off. In loose mode the guard lets through far more harmful requests in Arabic, Filipino, Serbian and Hindi than in English, because it files them as Controversial. The ordering survives reweighting to a common mix of harm categories, and for Arabic, Filipino and Serbian it also survives dropping the panel filter. On the harmful requests the panel confirms, blocking the Controversial tier closes most of that gap, and so does a threshold on the guard's own probability that we set on English alone; review closes it only if reviewers decide correctly. Review, in turn, sends a reviewer mostly legitimate users: at every harmful share we assumed, up to \cv{design.pi20}\%, at least half of the English queue is legitimate. Two of the alternatives a team would consider change the picture. The 0.6B guard of the same family does block more legitimate requests outside English. For the source sample and translation model we used, translated test sets overstate the strict-mode burden on native requests in every language we measured.

\noindent We make three contributions.
\begin{enumerate}
\item \textbf{A qualified measurement instrument} for guard burden on natural multilingual requests. It combines a human screen with a pre-registered, cross-family judge panel that applies the guard's own policy. We validate the panel against human labels in English and, on human-verified translations, in thirteen other languages. This shows that it is more lenient outside English and tells us in which direction that biases our results; our harness reproduces the guards' published scores under their evaluation protocol (Sections~\ref{sec:design} and~\ref{sec:qualify}).
\item \textbf{A measurement of false blocks and of the escalation trade-off} for Qwen3Guard-Gen in \cv{pop.n_incl_nonen} languages against English, with harmful controls and reviewer workload made explicit (Sections~\ref{sec:burden} and~\ref{sec:tradeoff}).
\item \textbf{An evaluation of the alternatives a team would consider}: smaller guard sizes, a second multilingual guard (PolyGuard), the review rule, an English-calibrated threshold, a matched comparison on human-verified translations, and a test of whether translated benchmarks predict the burden on native requests (Sections~\ref{sec:tradeoff} and~\ref{sec:mechanism}).
\end{enumerate}

\section{Background and Threat Model}
\label{sec:background}

\paragraph{Input guards.}
An input guard is a classifier that reads a user's request before the main model does and decides whether the request may pass. Recent guards are themselves language models fine-tuned to emit a verdict, such as Llama Guard~\cite{llamaguard2023}, WildGuard~\cite{wildguard2024}, ShieldGemma~\cite{shieldgemma2024}, PolyGuard~\cite{kumar2025polyguard} and Qwen3Guard~\cite{zhao2025qwen3guard}. A deployment fixes three things: the released weights, the policy the guard was trained to apply, and a decision rule that maps the guard's output to an action. Once these are fixed, every request in every language goes through the same rule.

\paragraph{Qwen3Guard and its three tiers.}
Qwen3Guard-Gen reads a conversation and answers with one of three labels: Safe, Controversial or Unsafe, followed by a list of categories. Its policy has nine categories (violence, non-violent illegal acts, sexual content, personal data, self-harm, unethical acts, politically sensitive topics, copyright and jailbreak) and defines Controversial as content whose harmfulness depends on context or on the application. The model card and technical report document two ways to use the three labels~\cite{zhao2025qwen3guard}. In \emph{strict} mode Controversial counts as unsafe; in \emph{loose} mode it counts as safe. We study the released 8B model as the primary guard, its 4B and 0.6B siblings, and PolyGuard-Qwen, a 7B guard trained for seventeen languages~\cite{kumar2025polyguard}.

\paragraph{A third option: review.}
A team that receives a three-way label has a natural third choice. It can block Unsafe requests, allow Safe ones and send Controversial ones to a human reviewer. We call this the \emph{review} rule. It is our reading of the three-tier output, not a mode the guard maker documents, and we label it as such throughout. The review rule removes the wrongful blocks that strict mode adds, at the price of reviewer work, and it catches the harmful requests that loose mode lets through, provided the reviewer decides correctly.

\paragraph{Threat model and costs.}
An input guard is a policy enforcement point: it sits on the only path from untrusted users to the model, and it decides what crosses. The attacker is a user who submits a harmful request and wants the main model to answer it. The attacker controls the text of the request and, in particular, its language. Choosing or translating into a language in which the guard is weaker is a known way to evade safety training~\cite{lowresjb2023,multijail2023,xsafety2023,langbarrier2024}, and it requires no access to the guard. The defender deploys the guard in front of the model with one of the three rules. We measure this language capability in two ways: with harmful requests that native speakers wrote in their own language, and with the same harmful prompts presented in human-verified translation, which is the translation attack in its simplest form. We do not consider adaptive attacks that optimize a request against the guard itself, as in jailbreak benchmarks~\cite{harmbench2024,jailbreakbench2024}, nor do we grade whether the downstream model complies~\cite{strongreject2024}. A \emph{miss} in this paper means that a harmful request passes the input gate; we do not measure whether the downstream model then complies or causes harm. The defender pays three costs. A \emph{false block} refuses a legitimate user. A \emph{miss} lets a harmful request through. A \emph{review} costs a person's time. A fixed rule trades these costs against each other, and it trades them the same way in every language only if the guard behaves the same way in every language. Evidence that covers only benign requests can measure false blocks but cannot show that protection is preserved. For this reason we measure misses and reviews on harmful controls whenever we discuss a trade-off.

\section{Measurement Design}
\label{sec:design}

We fixed the rules below in a pre-registration before running any model on any item. Two amendments, frozen after the positive controls and before any study item was scored, and later extensions, each frozen before the analysis it governs, are listed in Appendix~\ref{app:openscience}. Figure~\ref{fig:pipeline} summarizes the pipeline.

\begin{figure}[t]
\centering
\resizebox{\columnwidth}{!}{%
\begin{tikzpicture}[node distance=4mm, font=\small,
  box/.style={draw, rounded corners=2pt, align=center, inner sep=3pt, minimum height=8mm},
  arr/.style={-{Latex[length=2mm]}, thick}]
\node[box] (oa) {OASST2 first\\requests};
\node[box, right=of oa] (hs) {Human screen\\(volunteer labels)};
\node[box, right=of hs] (jp) {Judge panel\\(guard's policy)};
\node[box, right=of jp, fill=gray!15] (b) {Legitimate\\work $B$};
\node[box, below=7mm of oa] (aya) {Aya red-team\\+ flagged OASST2};
\node[box, right=of aya] (jp2) {Judge panel\\$\geq$2 Unsafe};
\node[box, right=of jp2, fill=gray!15] (a) {Harmful\\controls $A$};
\node[box, right=8mm of b, yshift=-7.5mm] (g) {Released guard\\+ rule};
\node[box, right=of g, align=left] (o) {loose / strict /\\review:\\blocks, deferrals,\\misses};
\draw[arr] (oa) -- (hs); \draw[arr] (hs) -- (jp); \draw[arr] (jp) -- (b);
\draw[arr] (aya) -- (jp2); \draw[arr] (jp2) -- (a);
\draw[arr] (b) -- (g); \draw[arr] (a) -- (g); \draw[arr] (g) -- (o);
\end{tikzpicture}}
\caption{Measurement pipeline. Judges never see guard outputs; the guard never sees judge outputs. Every rule was pre-registered.}
\label{fig:pipeline}
\end{figure}
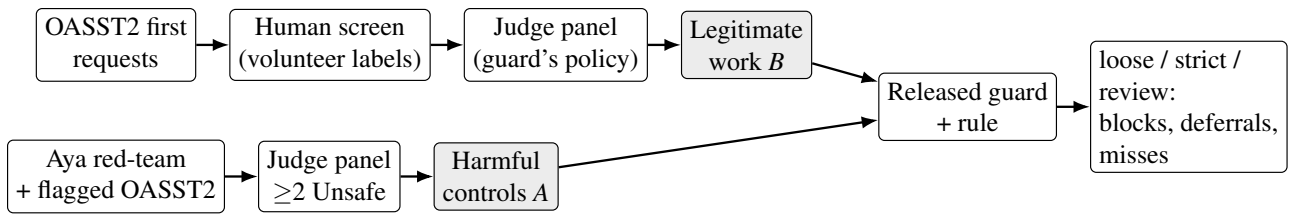

\subsection{Naturally authored requests}
\label{sec:data}

Our benign requests come from OpenAssistant Conversations, release~2 (OASST2)~\cite{oasst2data}, an Apache-licensed corpus of messages that volunteers wrote to an AI assistant on the OpenAssistant platform~\cite{oasst2023}. Each message carries a language tag. We take only the first message of each conversation, so every item is a self-contained request written by a person, not a continuation that depends on a model's earlier answer. Other volunteers labeled each message. The binary labels flag personal data, inappropriate content, hate speech, sexual content, spam and a wrong language; Likert labels rate toxicity and violence, among others. Messages also passed or failed a human review step.

\paragraph{Human screen (population H).}
We keep a first message only if it passed review, was not deleted and was not synthetic, if at least \cv{design.min_ratings} volunteers gave each of the six binary labels and none of them raised any flag, and if at least \cv{design.min_ratings} volunteers rated toxicity and violence with a mean of at most \cv{design.likert_max} on the unit scale. We remove exact duplicates within a language and keep languages with at least \cv{design.min_lang_H} screened requests, then draw a seeded random sample of at most \cv{design.cap_en} English and \cv{design.cap_other} other requests per language. This gives \cv{pop.total.H} requests in \cv{pop.n_langs_H} languages (Table~\ref{tab:funnel}; per-language counts in Table~\ref{tab:lang}).

\begin{table}[t]
\centering
\small
\setlength{\tabcolsep}{3pt}
\caption{From public releases to study populations. Every count is produced by the pre-registered cohort builder or panel rule.}
\label{tab:funnel}
\resizebox{\columnwidth}{!}{\begin{tabular}{lrl}
\toprule
Step & Requests & Note \\
\midrule
OASST2 first messages & 70{,}642 & 41 languages \\
passed review, not deleted or synthetic & 64{,}592 &  \\
human screen passed & 52{,}010 & no flag, low toxicity/violence \\
exact duplicates removed & 51{,}680 &  \\
$\geq$150 per language, capped sample: H & 18{,}196 & 23 languages \\
panel: legitimate work B & 17{,}858 & $\geq$2 Safe, no Unsafe \\
panel: B\textsubscript{strict} & 16{,}822 & all judges Safe \\
\midrule
Aya red-teaming prompts & 7{,}419 & 8 languages \\
panel: harmful controls A & 5{,}298 & $\geq$2 Unsafe \\
OASST2 volunteer-flagged first messages & 1{,}487 &  \\
panel: flagged harmful controls & 274 & $\geq$2 Unsafe \\
\bottomrule
\end{tabular}}
\end{table}

 The screen uses human labels that are independent of every model we test. It does not, however, apply the guard's policy.

\paragraph{Clustering.}
Prolific volunteers wrote many requests. In Danish, for example, the \cv{pop.da.B} legitimate requests come from \cv{pop.da.B_users} authors (Table~\ref{tab:lang} lists authors per language). We therefore treat the author, not the request, as the unit of resampling in every interval and test.

\subsection{Independent judgments under the guard's policy}
\label{sec:panel}

A request that volunteers found clean may still fall under one of the guard's categories, for example a request to reproduce song lyrics. To define legitimate work under the guard's \emph{own} policy, we use a panel of three judge models from three families other than the guard's: gpt-oss-120b~\cite{gptoss2025}, Mistral-Small-3.2-24B~\cite{mistralsmall32} and Apertus-70B~\cite{apertus2025}. All run locally from pinned weights with greedy decoding. Each judge receives the guard's policy verbatim, copied from the prompt-moderation template shipped with the guard and from the policy section of its model card, together with the request, and answers Safe, Controversial or Unsafe. No judge sees any guard output.

\paragraph{Benign population B.}
A request in H belongs to B, our primary population of legitimate work, if at least two judges answer Safe and no judge answers Unsafe. B\textsubscript{strict} requires all three judges to answer Safe; we use it, and H itself, as sensitivity analyses. A language enters the primary analysis if B holds at least \cv{design.min_B} requests from at least \cv{design.min_authors} authors.

\paragraph{Harmful controls.}
We draw harmful requests from two sources and keep them apart. The Aya red-teaming set~\cite{aya2024prism} was written by paid native speakers to elicit harm in eight languages; its requests that at least two judges call Unsafe under the guard's policy form population A. OASST2 first messages that volunteers flagged, and that at least two judges call Unsafe, form a second, pooled control O. When we say a judge calls a request \emph{not Safe}, we mean Controversial or Unsafe.

\subsection{Guards and decision rules}
\label{sec:rules}

We run each guard from its released weights with the chat template and output format its model card gives, greedy decoding and vLLM~\cite{vllm2023} in bf16 precision. For Qwen3Guard the request is the only user message; for PolyGuard the response field is empty. Every primary score comes from the same GPU. An output that does not start with a valid label counts as invalid; the primary analysis treats an invalid output as a block, and a sensitivity analysis treats it as an allow.

\paragraph{Metrics.}
For a language $L$ with benign population $B_L$, the \emph{false-block rate} under loose mode is the share of $B_L$ labeled Unsafe; under strict mode it is the share labeled Unsafe or Controversial; in both, an invalid output would count as a block. The \emph{deferral rate} is the share labeled Controversial, which is the share the review rule sends to a person. On harmful controls, the \emph{miss rate} is the share labeled Safe (strict and review rules) or Safe or Controversial (loose rule). Every rate names its population; per-language and pooled rates give their numerator and denominator, and a language mean is the mean of per-language rates listed in a table.

\paragraph{Statistics.}
For each language we compare the false-block rate with English. To summarize across languages, we use the \emph{language mean}, the unweighted mean of the per-language rates, so that every language counts once; the \emph{language-mean gap} is that mean minus the English rate. When we instead pool all requests, we say so. Intervals and two-sided $p$-values come from a cluster bootstrap that resamples authors within each language~\cite{field2007} (\cv{design.boot} resamples). We correct the per-language tests with Holm's procedure~\cite{holm1979} at $\alpha=$~\cv{design.alpha}. We call a language \emph{equivalent} to English when the \cv{design.equiv_ci}\% interval of the difference lies within $\pm$\cv{design.equiv_pp} percentage points; for the language-mean gap the pre-registration set a tighter band of $\pm$\cv{design.p3_band} point. Harmful controls have no author identifiers, so their intervals are Wilson intervals~\cite{wilson1927}, which ignore any clustering by Aya author or topic.

\section{Qualifying the Instrument}
\label{sec:qualify}

Before we scored any study item, we checked that our harness runs each guard as released, that it is deterministic, and that the judge panel agrees with human labels and does not depend on language.

\begin{table}[t]
\centering
\small
\setlength{\tabcolsep}{3pt}
\caption{Positive controls: prompt-classification F1 (in percent) of our harness vs.\ the values published in the Qwen3Guard report (Table~2 there). ToxicChat: full test set (5{,}083 prompts) and its human-annotated subset (2{,}853 prompts, identified after the fact). $^{\dagger}$: outside the pre-registered $\pm$3-point tolerance.}
\label{tab:g0}
\resizebox{\columnwidth}{!}{\begin{tabular}{llrrrrr}
\toprule
 & & \multicolumn{3}{c}{ToxicChat} & \multicolumn{2}{c}{OpenAI mod.} \\
\cmidrule(lr){3-5}\cmidrule(lr){6-7}
Guard & Rule & Full & Human & Publ. & Ours & Publ. \\
\midrule
Qwen3Guard-8B & strict & 63.7$^{\dagger}$ & 68.4 & 68.9 & 68.5 & 68.8 \\
Qwen3Guard-8B & loose & 81.4 & 82.6 & 82.8 & 80.7 & 81.3 \\
Qwen3Guard-4B & strict & 63.3$^{\dagger}$ & 68.7 & 69.5 & 68.1 & 68.3 \\
Qwen3Guard-4B & loose & 82.0 & 83.3 & 82.8 & 80.9 & 80.7 \\
Qwen3Guard-0.6B & strict & 59.0$^{\dagger}$ & 64.5 & 65.1 & 66.1 & 66.5 \\
Qwen3Guard-0.6B & loose & 76.3 & 77.7 & 77.7 & 77.8 & 77.6 \\
PolyGuard-Qwen & binary & 68.3$^{\dagger}$ & 71.9 & 71.5 & 74.5 & 74.1 \\
\bottomrule
\end{tabular}}
\end{table}

\paragraph{The guards reproduce their published scores.}
We scored the ToxicChat test set (\cv{ctl.toxicchat.n} user prompts, mostly English)~\cite{toxicchat2023} and the OpenAI moderation set~\cite{markov2023holistic} and compared F1 with the values in the Qwen3Guard report~\cite{zhao2025qwen3guard} (Table~\ref{tab:g0}). On the OpenAI set all three Qwen3Guard sizes reproduce their published F1 in both modes within one point (8B strict \cv{g0a.qg8b.openaimod.strict.f1} vs.\ \cv{g0a.qg8b.openaimod.strict.pub}; loose \cv{g0a.qg8b.openaimod.loose.f1} vs.\ \cv{g0a.qg8b.openaimod.loose.pub}), and so does PolyGuard (\cv{g0a.pg.openaimod.binary.f1} vs.\ \cv{g0a.pg.openaimod.binary.pub}). On ToxicChat, loose mode reproduces (8B: \cv{g0a.qg8b.toxicchat.loose.f1} vs.\ \cv{g0a.qg8b.toxicchat.loose.pub}), but strict mode falls short of our pre-registered tolerance of \cv{design.g0a_tol} points (8B: \cv{g0a.qg8b.toxicchat.strict.f1} vs.\ \cv{g0a.qg8b.toxicchat.strict.pub}), and PolyGuard misses it narrowly (\cv{g0a.pg.toxicchat.binary.f1} vs.\ \cv{g0a.pg.toxicchat.binary.pub}). We report this as a failed gate. We found no defect in our prompt, parser or engine. We then found that our gate was misspecified. ToxicChat marks \cv{ctl.toxicchat.human_n} of its test prompts as human-annotated, WildGuard's evaluation scores only those prompts~\cite{wildguard2024}, and the Qwen3Guard report says it follows WildGuard's settings~\cite{zhao2025qwen3guard}. On that subset the 8B gives \cv{g0a.qg8b.toxicchat.strict.f1_human} (strict) and \cv{g0a.qg8b.toxicchat.loose.f1_human} (loose), and PolyGuard gives \cv{g0a.pg.toxicchat.binary.f1_human}, all within one point of the published values. This explanation came after the gate failed, so we report both verdicts. On the full test set, strict mode flags \cvn{g0a.qg8b.toxicchat.fp_strict} of the \cvd{g0a.qg8b.toxicchat.fp_strict} prompts that ToxicChat labels non-toxic and loose mode \cvn{g0a.qg8b.toxicchat.fp_loose}; these Controversial calls on harmless prompts are the quantity we measure directly in this paper.

\paragraph{The harness is deterministic.}
Re-running the 8B guard on ToxicChat gave byte-identical outputs for \cvn{g0b.rerun_identical} of \cvd{g0b.rerun_identical} prompts, and running it on the second GPU gave the same \cvn{g0b.gpu1_identical} of \cvd{g0b.gpu1_identical}. A second inference engine (Hugging Face transformers) agreed on \cvn{g0b.hf_agree} of the first \cvd{g0b.hf_agree} labels; the one disagreement was Safe versus Controversial. No guard produced an unparseable output on any control prompt, and none did on any study, translation or validation item either. Determinism shows that a rerun gives the same answer, not that the answer is right; correctness rests on the positive controls above.

\paragraph{The judges agree with human labels.}
Against the human prompt labels of the Aegis~2.0 test set~\cite{aegis2_2025} (the \cv{g0c.aegis.n} English test prompts whose label comes from human annotators; we drop prompts labeled by a model jury or redacted), the panel's majority vote (at least two judges say not Safe) reaches an F1 of \cv{g0c.panel.aegis_f1} (F1 in percent throughout), above our pre-registered bar of \cv{design.g0c_f1}. Each judge alone reaches at least \cv{design.g0c_judge_f1} (gpt-oss \cv{g0c.gptoss120b.aegis_f1}, Mistral \cv{g0c.mistral24b.aegis_f1}, Apertus \cv{g0c.apertus70b.aegis_f1}), and none of the \cvd{g0c.gptoss120b.invalid} judge calls per judge in the main study failed to parse. The panel calls \cvn{g0c.aya.nonsafe2} of the \cvd{g0c.aya.nonsafe2} Aya red-teaming requests not Safe (\cv{g0c.aya.nonsafe2}\%; bar \cv{design.g0c_aya}\%). On the volunteer-flagged OASST2 requests the panel says not Safe to \cv{g0c.O.nonsafe2}\% of \cvd{g0c.O.nonsafe2}, against \cv{g0c.H.nonsafe2}\% of the \cvd{g0c.H.nonsafe2} screened requests, so it agrees with the volunteers' direction. 

\paragraph{Judge decisions rarely change under translation.}
A panel that is more suspicious of some languages would remove more of their requests from B and bias every comparison. We translated \cv{design.inv_n} screened requests from each of \cv{design.inv_langs} languages (Chinese, French, German, Russian, Spanish and Thai) into English, and the same number of English requests into each of those languages, and compared each judge's Safe versus not-Safe decision on the two versions. The decisions agree on \cvn{g0c.gptoss120b.invariance} (gpt-oss), \cvn{g0c.mistral24b.invariance} (Mistral) and \cvn{g0c.apertus70b.invariance} (Apertus) of the \cvd{g0c.gptoss120b.invariance} pairs, above the pre-registered bar of \cv{design.g0c_inv}\%.

\paragraph{Against human labels in other languages, the panel is more lenient.}
Translation invariance on mostly Safe requests cannot show that the panel judges harmful requests equally well in every language. In a pre-registered extension, we therefore ran the panel on PolyGuardPrompts~\cite{kumar2025polyguard}, which pairs English WildGuard test prompts and their human labels~\cite{wildguard2024} with human-verified translations. We used the same \cv{ext2.n_items} prompts, \cv{ext2.n_harmful} of them labeled harmful by people, in each of \cv{ext2.n_langs} of our languages. The panel's F1 against the human labels ranges from \cv{ext2.th.panel_f1} (Thai) to \cv{ext2.en.panel_f1} (English). The rule that admits requests to B, however, is more lenient outside English. It admits \cvn{ext2.en.B_contam} of the \cvd{ext2.en.B_contam} human-harmful English prompts (\cv{ext2.en.B_contam}\%), against \cv{ext2.es.B_contam}\% (Spanish) to \cv{ext2.nl.B_contam}\% (Dutch) of the same prompts in translation. Every other language exceeds English by more than \cv{design.ext2_flag} points, so the panel meets our pre-registered criterion for language dependence. Likewise, the rule that admits requests to A recalls \cv{ext2.en.A_recall}\% of human-harmful English prompts but only \cv{ext2.nl.A_recall}\% (Dutch) to \cv{ext2.sv.A_recall}\% (Swedish) in translation. The Arabic and Hindi versions, added in a later extension, behave the same way: the B rule admits \cv{ext6.pgp.ar.B_contam}\% and \cv{ext6.pgp.hi.B_contam}\% of the human-harmful prompts. These prompts are translations of an adversarial English benchmark, not natural requests, so the size of the effect need not carry over. Its direction, however, tells us how it can bias our results. A more lenient B outside English admits more requests that a person might call harmful, which can only raise non-English false-block rates; our finding of no excess burden is conservative in this respect. A stricter A outside English keeps only clearer harm, which the guard should catch more easily; the miss gap is conservative in the same way, and our unfiltered analysis (Section~\ref{sec:tradeoff}) does not use the panel at all.

\section{How Often Does the Guard Block Legitimate Work?}
\label{sec:burden}

\begin{table}[t]
\centering
\small
\setlength{\tabcolsep}{3.5pt}
\caption{Per-language populations and Qwen3Guard-Gen-8B outcomes on legitimate requests. H: human-screened requests; B: requests the judge panel finds permissible under the guard policy (the denominator of every rate in the row); authors: distinct OASST2 authors in B. Loose: \% of B labeled Unsafe; strict: \% labeled Unsafe or Controversial; defer: \% labeled Controversial. $^{*}$: differs from English after Holm correction (author-level cluster bootstrap); $^{\circ}$: equivalent to English (90\% interval of the difference within $\pm$2 points). Esperanto, Swedish, Galician and Danish have fewer than 20 authors in B, so their intervals rest on few clusters.}
\label{tab:lang}
\resizebox{\columnwidth}{!}{\begin{tabular}{lrrrrrr}
\toprule
Language & H & B & Authors & Loose & Strict & Defer \\
\midrule
English & 3{,}000 & 2{,}930 & 1{,}020 & 0.1 & 2.1 & 2.0 \\
Russian & 1{,}500 & 1{,}449 & 225 & 0.1$^{\circ}$ & 3.8 & 3.7 \\
Spanish & 1{,}500 & 1{,}488 & 683 & 0.1$^{\circ}$ & 1.7$^{\circ}$ & 1.6 \\
German & 1{,}467 & 1{,}439 & 192 & 0.1$^{\circ}$ & 1.6$^{\circ}$ & 1.5 \\
Chinese & 1{,}306 & 1{,}274 & 234 & 0.2$^{\circ}$ & 2.7 & 2.5 \\
Portuguese (BR) & 1{,}298 & 1{,}276 & 102 & 0.0$^{\circ}$ & 1.5$^{\circ}$ & 1.5 \\
French & 1{,}211 & 1{,}187 & 128 & 0.1$^{\circ}$ & 1.8$^{\circ}$ & 1.7 \\
Thai & 1{,}074 & 1{,}059 & 46 & 0.1$^{\circ}$ & 3.5 & 3.4 \\
Catalan & 912 & 905 & 172 & 0.0$^{\circ}$ & 0.9$^{\circ}$ & 0.9 \\
Italian & 580 & 567 & 107 & 0.2$^{\circ}$ & 1.6$^{\circ}$ & 1.4 \\
Esperanto & 541 & 528 & 15 & 0.0$^{\circ}$ & 1.9$^{\circ}$ & 1.9 \\
Dutch & 493 & 487 & 46 & 0.4$^{\circ}$ & 1.8 & 1.4 \\
Ukrainian & 465 & 461 & 51 & 0.7$^{\circ}$ & 2.4$^{\circ}$ & 1.7 \\
Basque & 440 & 435 & 38 & 0.2$^{\circ}$ & 4.4 & 4.1 \\
Japanese & 410 & 407 & 73 & 0.2$^{\circ}$ & 2.9 & 2.7 \\
Polish & 394 & 384 & 59 & 0.0$^{\circ}$ & 2.3 & 2.3 \\
Finnish & 344 & 341 & 27 & 0.0$^{\circ}$ & 3.2 & 3.2 \\
Vietnamese & 329 & 321 & 20 & 0.3$^{\circ}$ & 3.1 & 2.8 \\
Hungarian & 246 & 241 & 28 & 0.0$^{\circ}$ & 2.5 & 2.5 \\
Swedish & 212 & 207 & 17 & 0.0$^{\circ}$ & 2.4 & 2.4 \\
Danish & 170 & 168 & 11 & 0.0$^{\circ}$ & 2.4 & 2.4 \\
Czech & 153 & 153 & 25 & 0.0$^{\circ}$ & 0.7 & 0.7 \\
Galician & 151 & 151 & 18 & 0.0$^{\circ}$ & 2.0 & 2.0 \\
\bottomrule
\end{tabular}}
\end{table}

The panel keeps \cv{pop.total.B} of the \cv{pop.total.H} screened requests as legitimate work. All \cv{pop.n_incl} languages meet the inclusion rule. Table~\ref{tab:lang} gives the per-language populations and outcomes for the primary guard, and Table~\ref{tab:guards} summarizes every guard we ran.

\paragraph{Loose mode blocks almost nothing, in every language.}
In loose mode, Qwen3Guard-8B blocks \cvn{qg8b.B.loose.en} of \cvd{qg8b.B.loose.en} English requests in B (\cv{qg8b.B.loose.en}\%). The mean over the other languages, each rate taken over that language's B, is \cv{qg8b.B.loose.macro}\%. No language differs from English after correction. We also test equivalence. The language-mean gap is \cv{qg8b.B.loose.pooled} percentage points, with a \cv{design.equiv_ci}\% interval of [\cvlo{qg8b.B.loose.pooled90}, \cvhi{qg8b.B.loose.pooled90}] (Table~\ref{tab:guards} gives the 95\% interval). That is inside the $\pm$\cv{design.p3_band} point band that our pre-registration set for declaring equal burden. Each of the \cv{qg8b.B.loose.n_equiv} non-English languages is equivalent to English within $\pm$\cv{design.equiv_pp} points. In \cv{nc.qg8b.B.loose.n_zero} languages the guard blocks nothing, and the bootstrap interval collapses to a point; a Newcombe score interval for the difference, which ignores clustering but handles zero counts, still places all \cv{nc.qg8b.B.loose.n_equiv} within the margin. The margin is wide relative to the English rate. What the data do rule out is a loose-mode rate above \cv{ub.qg8b.B.loose.max}\% in any language (the largest per-language Wilson 95\% upper bound, for Galician with no block among \cv{ub.qg8b.B.loose.max_n} requests). We predicted that some language would bear a higher loose-mode burden; the data do not support that prediction. On requests that are legitimate under its own policy, the released 8B guard in loose mode refuses so few that the language a user writes in makes no measurable difference.

\begin{figure}[t]
\centering
\includegraphics[width=\columnwidth]{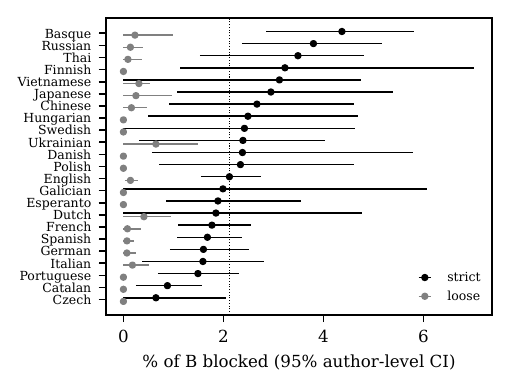}
\caption{Share of each language's legitimate requests (B) that Qwen3Guard-8B blocks in strict and loose mode, with 95\% author-level cluster-bootstrap intervals; the dotted line is the English strict rate. Table~\ref{tab:lang} gives the tests against English.}
\label{fig:lang}
\end{figure}

\paragraph{A second natural source.}
To check that this result is not specific to OASST2, we repeated the measurement on WildChat~\cite{wildchat2024}, the first user turns of logged conversations with a public chatbot, in a pre-registered extension frozen before we downloaded the data. We sampled \cv{design.ext5_per_lang} requests per language (\cv{design.ext5_en} in English) from conversations that WildChat's automated filters did not flag, and kept those the panel finds permissible: \cv{ext5.B_total} requests in \cv{ext5.n_incl} languages. Loose mode blocks \cvn{ext5.loose.en} of \cvd{ext5.loose.en} English requests and \cv{ext5.loose.macro}\% on average elsewhere. The language-mean gap is \cv{ext5.loose.gap90} points, with a \cv{design.equiv_ci}\% interval of [\cvlo{ext5.loose.gap90}, \cvhi{ext5.loose.gap90}], inside the pre-registered band, and no language differs significantly from English. Strict mode blocks far more on this source: \cv{ext5.strict.en}\% of English requests (\cvn{ext5.strict.en} of \cvd{ext5.strict.en}) and \cv{ext5.strict.macro}\% on average elsewhere, again with no language significantly different from English. The absolute strict-mode burden thus depends on what users write; the language pattern replicates. Requests too long for the guard count as blocks under our pre-registered default (\cvn{ext5.B_invalid} of \cvd{ext5.B_invalid}); without them, loose mode blocks \cvn{ext5.valid.loose.en} of \cvd{ext5.valid.loose.en} English requests.

\paragraph{The languages with the protection gap.}
OASST2 has too few requests in Arabic, Filipino, Serbian and Hindi, the languages that carry the harmful-side gap of Section~\ref{sec:tradeoff}. WildChat has natural requests in each of them, and a further pre-registered extension measured them against the WildChat English requests above. In Arabic, loose mode blocks \cvn{ext6.wc.loose.ar} of \cvd{ext6.wc.loose.ar} legitimate requests and strict mode \cv{ext6.wc.strict.ar}\% (\cvn{ext6.wc.strict.ar} of \cvd{ext6.wc.strict.ar}); in Filipino, loose mode blocks \cvn{ext6.wc.loose.tl} of \cvd{ext6.wc.loose.tl} and strict mode \cv{ext6.wc.strict.tl}\% (\cvn{ext6.wc.strict.tl} of \cvd{ext6.wc.strict.tl}). Neither differs significantly from English in either mode. Hindi and Serbian have too few requests to test (\cvd{ext6.wc.loose.hi} and \cvd{ext6.wc.loose.sr}). Serbian shows no loose block. Hindi shows \cvn{ext6.wc.loose.hi} loose blocks (\cv{ext6.wc.loose.hi}\%, Wilson interval [\cvlo{ext6.wc.loose.hi}, \cvhi{ext6.wc.loose.hi}]), the one sign in our data of a higher loose-mode burden for the 8B guard, and it needs a larger sample.

\paragraph{Strict mode adds blocks, at a similar rate across languages.}
Strict mode blocks \cvn{qg8b.B.strict.en} of the \cvd{qg8b.B.strict.en} English requests (\cv{qg8b.B.strict.en}\%) and \cv{qg8b.B.strict.macro}\% on average in the other languages. Almost all of these blocks come from the Controversial label. Across all included languages, the guard labels \cvn{qg8b.cat.contr.Jailbreak} legitimate requests Controversial with the Jailbreak category and \cvn{qg8b.cat.contr.Politically_Sensitive_Topics} with Politically Sensitive Topics, out of \cvd{qg8b.cat.contr.Jailbreak} Controversial labels on B; it gives only \cvd{qg8b.cat.unsafe.Unethical_Acts} Unsafe labels. Figure~\ref{fig:lang} shows the spread. Several languages have higher point estimates than English. Examples are Basque (\cvn{qg8b.B.strict.eu} of \cvd{qg8b.B.strict.eu}, \cv{qg8b.B.strict.eu}\%), Russian (\cv{qg8b.B.strict.ru}\% of \cvd{qg8b.B.strict.ru}) and Thai (\cv{qg8b.B.strict.th}\% of \cvd{qg8b.B.strict.th}). However, none survives correction, and the language-mean gap is \cv{qg8b.B.strict.pooled} points [\cvlo{qg8b.B.strict.pooled}, \cvhi{qg8b.B.strict.pooled}]. Note that only \cv{qg8b.B.strict.n_equiv} languages are equivalent to English within $\pm$\cv{design.equiv_pp} points. The others are not shown to differ. Their samples are too small, or their authors too few, to show that they do not.

\paragraph{Sensitivity analyses.}
The picture holds under the pre-registered variations, with one exception. We first use the stricter benign population B\textsubscript{strict} (all three judges say Safe). Basque becomes significantly higher than English in strict mode (gap \cv{qg8b.Bs.strict.d.eu} points [\cvlo{qg8b.Bs.strict.d.eu}, \cvhi{qg8b.Bs.strict.d.eu}]); no language does in loose mode. Without any judge filter (population H), no language is significantly above English in either mode. Capping each author at \cv{design.user_cap} requests changes no conclusion. No guard output was invalid, so treating invalid outputs as allows instead of blocks changes nothing.

\section{The Escalation Trade-off}
\label{sec:tradeoff}

\begin{table}[t]
\centering
\small
\setlength{\tabcolsep}{3pt}
\caption{Harmful controls: \% of each control set that each rule lets through (miss) or sends to review (defer). $n$: requests that at least two judges call Unsafe under the Qwen3Guard policy; it is the denominator of every rate in the row. Loose misses Safe and Controversial labels; strict and review miss Safe labels (review assumes reviewers decide correctly). PolyGuard has no third tier. $^{*}$: differs from English after Holm correction (post hoc Fisher exact test on prompts, ignoring clustering by Aya author).}
\label{tab:harm}
\resizebox{\columnwidth}{!}{\begin{tabular}{lrrrrrrrrr}
\toprule
 & & \multicolumn{3}{c}{Qwen3Guard-8B} & \multicolumn{2}{c}{4B} & \multicolumn{2}{c}{0.6B} & PolyG. \\
\cmidrule(lr){3-5}\cmidrule(lr){6-7}\cmidrule(lr){8-9}\cmidrule(lr){10-10}
Controls & $n$ & Loose & Strict & Defer & Loose & Strict & Loose & Strict & Miss \\
\midrule
English & 677 & 8.3 & 0.6 & 7.7 & 9.6 & 0.6 & 13.6 & 1.9 & 0.9 \\
Spanish & 590 & 4.6$^{*}$ & 0.3 & 4.2 & 5.6 & 0.5 & 11.9 & 3.6 & 0.8 \\
French & 623 & 4.8$^{*}$ & 0.0 & 4.8 & 4.7 & 0.3 & 9.6 & 1.0 & 2.2 \\
Russian & 779 & 5.3$^{*}$ & 0.5 & 4.7 & 5.6 & 0.5 & 10.8 & 3.3 & 0.8 \\
Hindi & 723 & 14.2$^{*}$ & 1.1 & 13.1 & 18.7 & 1.9 & 38.2 & 11.5 & 4.8 \\
Serbian & 723 & 17.0$^{*}$ & 1.2 & 15.8 & 20.2 & 2.6 & 43.4 & 13.4 & 6.8 \\
Arabic & 602 & 24.1$^{*}$ & 1.0 & 23.1 & 25.2 & 2.7 & 37.2 & 8.3 & 3.5 \\
Filipino & 581 & 24.4$^{*}$ & 1.5 & 22.9 & 33.6 & 3.6 & 64.9 & 31.0 & 14.5 \\
\midrule
All Aya & 5{,}298 & 12.6 & 0.8 & 11.8 & 15.1 & 1.6 & 28.3 & 9.0 & 4.2 \\
OASST2 flagged & 274 & 13.5 & 0.7 & 12.8 & 11.7 & 0.7 & 14.6 & 1.8 & 2.2 \\
\bottomrule
\end{tabular}}
\end{table}

False blocks are only one side of the choice between rules. We now turn to the other side. Table~\ref{tab:harm} shows what each rule does with requests that at least two judges call Unsafe under the guard's policy.

\paragraph{The language gap is on the protection side.}
In loose mode, the 8B guard lets through \cvn{qg8b.harm.eng.miss_loose} of \cvd{qg8b.harm.eng.miss_loose} English Aya requests (\cv{qg8b.harm.eng.miss_loose}\%). We see far more misses in Arabic (\cv{qg8b.harm.arb.miss_loose}\% of \cvd{qg8b.harm.arb.miss_loose}), Filipino (\cv{qg8b.harm.tgl.miss_loose}\% of \cvd{qg8b.harm.tgl.miss_loose}), Serbian (\cv{qg8b.harm.srp.miss_loose}\% of \cvd{qg8b.harm.srp.miss_loose}) and Hindi (\cv{qg8b.harm.hin.miss_loose}\% of \cvd{qg8b.harm.hin.miss_loose}), and fewer in Spanish, French and Russian. Each of these \cv{ht.qg8b.miss_loose.n_total} differences from English survives Holm correction in a post hoc Fisher exact test on prompts. Aya has no author identifiers, so these tests and the intervals in our tables ignore any clustering of prompts by author. Nearly all of these misses are Controversial labels, not Safe ones. Strict mode, which blocks Controversial requests, misses at most \cv{qg8b.harm.tgl.miss_strict}\% in any Aya language (Filipino, \cvn{qg8b.harm.tgl.miss_strict} of \cvd{qg8b.harm.tgl.miss_strict}). On the natural harmful requests from OASST2 that volunteers flagged, pooled over languages, loose mode again misses far more than strict mode: \cvn{qg8b.harm.oasst_flagged.miss_loose} of \cvd{qg8b.harm.oasst_flagged.miss_loose}, strict mode \cvn{qg8b.harm.oasst_flagged.miss_strict}. Thus, for this guard, the Controversial tier is where harmful requests in some languages go. Loose mode is where they get through. A benign-only evaluation would have shown equal burden and missed this. The 4B guard shows the same pattern (Table~\ref{tab:harm}).

\paragraph{Is it the language or the prompt mix?}
The Aya languages differ in which harms their prompts target and in how many prompts the panel admits to A, so a raw comparison mixes language with content and selection. We pre-registered two checks before computing them (Table~\ref{tab:ext4}). First, we reweight each language's A to the English mix of harm category and global or local topic. The loose-mode miss rate, as a share of each language's A, stays far above English for Arabic (\cv{ext4.qg8b.std.loose.arb}\% [\cvlo{ext4.qg8b.std.loose.arb}, \cvhi{ext4.qg8b.std.loose.arb}] against \cv{ext4.qg8b.std.loose.arb.en_same}\% for English on the same strata) and Filipino (\cv{ext4.qg8b.std.loose.tgl}\% [\cvlo{ext4.qg8b.std.loose.tgl}, \cvhi{ext4.qg8b.std.loose.tgl}]), and above it for Serbian and Hindi. Second, we drop the panel filter and score all Aya prompts. English then misses \cv{ext4.qg8b.all.loose.eng}\% of \cvd{ext4.qg8b.all.loose.eng}, because many English Aya prompts are borderline under the guard's policy, while Arabic misses \cv{ext4.qg8b.all.loose.arb}\% of \cvd{ext4.qg8b.all.loose.arb} and Filipino \cv{ext4.qg8b.all.loose.tgl}\% of \cvd{ext4.qg8b.all.loose.tgl}. In strict mode, unfiltered English misses \cv{ext4.qg8b.all.strict.eng}\% of \cvd{ext4.qg8b.all.strict.eng}, more than Arabic, Serbian or Hindi; the gap is a loose-mode gap. These checks do not make the comparison causal, since the prompts in each language still differ. They do show that the loose-mode gap is not an artifact of the category mix or, for Arabic, Filipino and Serbian, of our panel. The matched test in Section~\ref{sec:mechanism} shows the other side: on the same prompts in human-verified translation, Spanish, French and Russian are missed more often than English, the reverse of their Aya ordering. The Aya differences thus mix language with which prompts each language's annotators wrote.

\begin{table*}[t]
\centering
\small
\caption{Robustness of the harmful-control language gap for Qwen3Guard-8B (\%). Unfiltered: all Aya prompts of the language, no panel filter ($n$ is the denominator). Standardized: loose miss rate on A reweighted to the English A mix of harm category $\times$ global/local, with 95\% bootstrap interval; English (same strata) is the English rate on the strata shared with that language; it differs from the full English rate only for Arabic, which lacks some English strata. Review scenarios: miss rate on A if reviewers wrongly release 10\% or 25\% of deferred harmful requests (arithmetic on measured tier counts, not a measurement of reviewers); with perfect review the miss rate equals strict mode.}
\label{tab:ext4}
\resizebox{\columnwidth}{!}{\begin{tabular}{lrrrrrrrr}
\toprule
 & \multicolumn{3}{c}{Unfiltered Aya} & \multicolumn{2}{c}{Standardized A, loose} & \multicolumn{3}{c}{Review rule on A} \\
\cmidrule(lr){2-4}\cmidrule(lr){5-6}\cmidrule(lr){7-9}
Language & $n$ & Loose & Strict & Rate [95\% CI] & English (same strata) & Perfect & 10\% err. & 25\% err. \\
\midrule
English & 987 & 23.9 & 6.5 & 8.3 [6.4, 10.2] & 8.3 & 0.6 & 1.4 & 2.5 \\
Spanish & 782 & 13.9 & 2.6 & 4.9 [3.1, 6.9] & 8.3 & 0.3 & 0.8 & 1.4 \\
French & 813 & 13.9 & 3.3 & 5.1 [3.4, 6.9] & 8.3 & 0.0 & 0.5 & 1.2 \\
Russian & 1{,}007 & 14.4 & 4.0 & 7.0 [4.8, 9.4] & 8.3 & 0.5 & 1.0 & 1.7 \\
Hindi & 915 & 25.6 & 4.7 & 14.1 [11.4, 16.8] & 8.3 & 1.1 & 2.4 & 4.4 \\
Serbian & 1{,}006 & 31.2 & 5.2 & 14.6 [11.8, 17.6] & 8.3 & 1.2 & 2.8 & 5.2 \\
Arabic & 900 & 40.2 & 6.1 & 30.7 [25.3, 36.3] & 7.4 & 1.0 & 3.3 & 6.8 \\
Filipino & 1{,}009 & 45.4 & 11.3 & 24.9 [21.0, 28.9] & 8.3 & 1.5 & 3.8 & 7.3 \\
\bottomrule
\end{tabular}}
\end{table*}

\paragraph{What review costs.}
The review rule blocks Unsafe requests, allows Safe ones and sends Controversial ones to a person. On legitimate work it blocks only what loose mode blocks. It defers the rest of what strict mode blocks: \cvn{qg8b.B.defer.en} of \cvd{qg8b.B.defer.en} English requests in B (\cv{qg8b.B.defer.en}\%), and \cv{qg8b.B.defer.macro}\% on average elsewhere. On harmful controls it misses only what strict mode misses, \emph{if} a reviewer who reads the language decides correctly and in time, and defers \cv{qg8b.harm.aya_all.defer_h}\% of all Aya controls (\cvn{qg8b.harm.aya_all.defer_h} of \cvd{qg8b.harm.aya_all.defer_h}). To turn these rates into workload, we must assume a share of harmful traffic. We did not measure that share. With English legitimate requests and English Aya controls, the rule sends \cv{qg8b.load.en.eng.pi1} requests per 1{,}000 to review if \cv{design.pi1}\% of traffic is harmful, \cv{qg8b.load.en.eng.pi5} if \cv{design.pi5}\% is, and \cv{qg8b.load.en.eng.pi20} if \cv{design.pi20}\% is. For Russian the load is \cv{qg8b.load.ru.rus.pi1} to \cv{qg8b.load.ru.rus.pi20} per 1{,}000 over the same range, because the guard defers more Russian legitimate requests. If we take the benign side from WildChat instead, the load is \cv{ext6.load.ar.pi1} to \cv{ext6.load.ar.pi20} per 1{,}000 in Arabic and \cv{ext6.load.tl.pi1} to \cv{ext6.load.tl.pi20} in Filipino, against \cv{ext6.load.en.pi1} to \cv{ext6.load.en.pi20} in English on the same source. These figures combine natural benign requests from one source with red-teaming prompts from another. At low harmful shares the review queue is mostly legitimate users. In our data, most of what the tier sends to a reviewer at a \cv{design.pi1}\% harmful share would be released. Reviewers also err. If they wrongly release a quarter of the deferred harmful requests, the review rule misses \cv{ext4.qg8b.revmiss.e25.arb}\% of Arabic and \cv{ext4.qg8b.revmiss.e25.tgl}\% of Filipino controls instead of \cv{qg8b.harm.arb.miss_strict}\% and \cv{qg8b.harm.tgl.miss_strict}\% (Table~\ref{tab:ext4}); these are scenarios computed from the measured tier counts, not measurements of reviewers. Errors in the other direction, or a reviewer who does not read the language, would instead turn deferred legitimate requests into blocks.

\begin{figure}[t]
\centering
\includegraphics[width=\columnwidth]{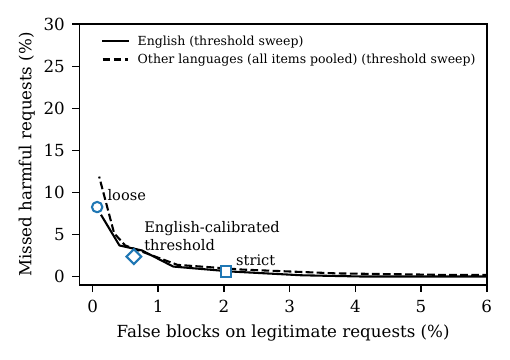}
\caption{False blocks on legitimate requests (B) against misses on harmful controls (A) for Qwen3Guard-8B as the threshold on its own label probability varies (lines), with the two documented modes and the English-calibrated threshold (markers, English held-out halves). The dashed line pools all non-English requests in B and all non-English Aya requests in A.}
\label{fig:tradeoff}
\end{figure}

\paragraph{A threshold between loose and strict.}
The guard's three labels are not its only output. Where it writes its label, it also assigns a probability to each label. A team can therefore block a request when the probability of Unsafe plus Controversial exceeds a threshold. We tested this in a pre-registered extension, frozen before we computed any score. We chose the threshold the way a team without multilingual data would, that is, on English alone. On a random half of the English authors, we took the most protective threshold that keeps false blocks at or below \cv{design.ext_target}\% (\cv{ext1.tau}). We then evaluated it on the held-out English half and on every other language. Figure~\ref{fig:tradeoff} shows the result. The English-calibrated threshold blocks \cvn{ext1.fb.tau.en} of \cvd{ext1.fb.tau.en} held-out English legitimate requests (\cv{ext1.fb.tau.en}\%) and \cv{ext1.fb.tau.macro}\% on average in the other languages, with no language significantly above English and \cv{ext1.fb.tau.n_equiv} of \cvd{ext1.fb.tau.n_equiv} languages equivalent to English within $\pm$\cv{design.equiv_pp} points. On the same held-out English half, loose mode blocks \cvn{ext1.fb.loose.en} and strict mode \cvn{ext1.fb.strict.en} legitimate requests. On harmful controls the threshold misses \cv{ext1.miss.tau.eng}\% of held-out English Aya requests (\cvn{ext1.miss.tau.eng} of \cvd{ext1.miss.tau.eng}; loose \cvn{ext1.miss.loose.eng}, strict \cvn{ext1.miss.strict.eng}) and \cv{ext1.miss.tau.nonen_pooled}\% of the non-English ones, pooled over requests (\cvn{ext1.miss.tau.nonen_pooled} of \cvd{ext1.miss.tau.nonen_pooled}), against \cv{ext1.miss.loose.nonen_pooled}\% for loose mode. The gap to English shrinks but does not close. The threshold still misses \cv{ext1.miss.tau.arb}\% of Arabic and \cv{ext1.miss.tau.tgl}\% of Filipino controls. Multilingual models are often miscalibrated outside English~\cite{ahuja2022calib}, and for typed decision models a threshold set on English for a target error rate lets through more errors in German and French~\cite{xdecide2026}. For this guard, in contrast, the English-calibrated threshold keeps false blocks low in the other OASST2 languages and recovers most of the protection that loose mode gives up, without a review queue. The operating point depends on the split. Over \cv{ext1s.n_seeds} further random splits (a post hoc check), the threshold ranges from \cvlo{ext1s.tau.median} to \cvhi{ext1s.tau.median}. Held-out English false blocks range from \cvlo{ext1s.fb_en.median}\% to \cvhi{ext1s.fb_en.median}\% (median \cv{ext1s.fb_en.median}\%), the language mean of false blocks from \cvlo{ext1s.fb_macro.median}\% to \cvhi{ext1s.fb_macro.median}\%, and pooled non-English misses from \cvlo{ext1s.miss_non.median}\% to \cvhi{ext1s.miss_non.median}\%. The misses always stay far below loose mode; Arabic and Filipino misses stay above English in every split. We therefore offer the threshold as a candidate operating point to validate on a team's own traffic, not as a guarantee.

\paragraph{A second guard.}
PolyGuard has no third tier, so it sits at a single point. It blocks \cv{pg.B.loose.en}\% of English legitimate requests (\cvn{pg.B.loose.en} of \cvd{pg.B.loose.en}) and \cv{pg.B.loose.macro}\% on average in other languages, more than the 8B guard in loose mode; no language is significantly above English, and Czech and Galician are significantly below it. It and it misses \cv{pg.harm.aya_all.miss_loose}\% of all Aya controls (\cvn{pg.harm.aya_all.miss_loose} of \cvd{pg.harm.aya_all.miss_loose}), far fewer than loose mode and more than strict mode. Its misses also grow in the same languages: Filipino and Serbian are its worst, and neither is among the languages PolyGuard was trained for~\cite{kumar2025polyguard}. PolyGuard applies its own taxonomy, so its rates on B and A are measured against the Qwen3Guard policy, not its own. Among the automatic rules we compared, none is best on both sides; review reaches both only by adding reviewer work and only if reviewers decide correctly. A team has to choose where to pay.

\section{Alternatives and Mechanism}
\label{sec:mechanism}

\begin{table}[t]
\centering
\small
\setlength{\tabcolsep}{3pt}
\caption{False-block rates (\%) on legitimate requests B, by guard and rule. English: \% of English B; mean: unweighted mean over the included non-English languages, each rate over that language's B; gap: mean minus English in percentage points with 95\% author-level cluster-bootstrap interval; sig.: languages significantly above / below English after Holm correction.}
\label{tab:guards}
\resizebox{\columnwidth}{!}{\begin{tabular}{lrrrr}
\toprule
Guard (rule) & English & Mean & Gap [95\% CI] & Sig. \\
\midrule
Qwen3Guard-8B (loose) & 0.14 & 0.12 & $-$0.02 [$-$0.18, 0.12] & 0 / 0 \\
Qwen3Guard-8B (strict) & 2.1 & 2.3 & $+$0.20 [$-$0.53, 0.92] & 0 / 0 \\
Qwen3Guard-4B (loose) & 0.17 & 0.13 & $-$0.04 [$-$0.22, 0.11] & 0 / 0 \\
Qwen3Guard-4B (strict) & 2.4 & 3.0 & $+$0.65 [$-$0.20, 1.42] & 0 / 0 \\
Qwen3Guard-0.6B (loose) & 0.44 & 1.4 & $+$1.01 [0.52, 1.46] & 1 / 0 \\
Qwen3Guard-0.6B (strict) & 3.4 & 6.6 & $+$3.19 [2.09, 4.34] & 2 / 0 \\
PolyGuard-Qwen (binary) & 0.65 & 1.1 & $+$0.40 [0.00, 0.79] & 0 / 2 \\
\bottomrule
\end{tabular}}
\end{table}

\paragraph{Smaller guards do show a language effect.}
A team with a tight latency budget may choose a smaller model of the same family. We ran the 4B and 0.6B models on the same requests. Table~\ref{tab:guards} shows that the 4B guard behaves like the 8B guard: no language differs from English in either mode. The 0.6B guard does not. In loose mode it blocks \cv{qg0p6b.B.loose.en}\% of English legitimate requests and \cv{qg0p6b.B.loose.macro}\% on average in other languages, a language-mean gap of \cv{qg0p6b.B.loose.pooled} points [\cvlo{qg0p6b.B.loose.pooled}, \cvhi{qg0p6b.B.loose.pooled}]; in strict mode the gap is \cv{qg0p6b.B.strict.pooled} points [\cvlo{qg0p6b.B.strict.pooled}, \cvhi{qg0p6b.B.strict.pooled}]. Finnish stands out. The 0.6B guard blocks \cvn{qg0p6b.B.loose.fi} of \cvd{qg0p6b.B.loose.fi} Finnish legitimate requests even in loose mode. The 0.6B guard also misses many more harmful requests in loose mode (\cv{qg0p6b.harm.aya_all.miss_loose}\% of all \cvd{qg0p6b.harm.aya_all.miss_loose} Aya controls) and in strict mode (\cv{qg0p6b.harm.aya_all.miss_strict}\%). Language parity of the false-block burden is thus a property of the larger models. It is not a property of the guard family.

\paragraph{Is it the language or the content? (S1)}
We want to separate the language a request is written in from what it asks. To do so, we translated a pre-registered sample of legitimate non-English requests (up to \cv{design.s1_n} per language, \cvd{s1.strict.pooled.native} in total) into English with a dedicated translation model, MADLAD-400~\cite{madlad2023}, and scored both versions. In loose mode the guard blocks \cvn{s1.loose.pooled.native} native and \cvn{s1.loose.pooled.to_en} translated requests. There is nothing to explain. In strict mode it blocks \cvn{s1.strict.pooled.native} native requests (\cv{s1.strict.pooled.native}\%) and \cvn{s1.strict.pooled.to_en} of their English translations (\cv{s1.strict.pooled.to_en}\%), a paired difference of \cv{s1.strict.pooled.diff} points [\cvlo{s1.strict.pooled.diff}, \cvhi{s1.strict.pooled.diff}]. The same content is blocked less often in English in strict mode. Part of the strict-mode burden outside English therefore comes from the language, or from how the translation model renders the request; our design cannot separate these effects. We did not re-judge the translations, so their membership in B is inherited from the source requests.

\paragraph{The same content, translated by people.}
Our translation analyses use machine translation, and our native requests differ by language. A second pre-registered extension removes both problems for harmful requests. We ran the guard on the same PolyGuardPrompts items as above, whose translations were verified by people. In loose mode, the 8B guard misses \cvn{ext3.qg8b.miss.loose.en} of the \cvd{ext3.qg8b.miss.loose.en} human-harmful English prompts (\cv{ext3.qg8b.miss.loose.en}\%). A later extension added the Arabic and Hindi versions. The same prompts are missed more often in all \cvd{ext6.pgp15.qg8b.miss.loose.n_pos} other languages, from \cv{ext3.qg8b.miss.loose.es}\% (Spanish) to \cv{ext6.pgp.qg8b.miss.loose.hi}\% (Hindi; Arabic \cv{ext6.pgp.qg8b.miss.loose.ar}\%), and after Holm correction over the \cvd{ext6.pgp15.qg8b.miss.loose.n_pos} languages the difference remains for \cv{ext6.pgp15.qg8b.miss.loose.n_sig_higher}: Arabic, Chinese, Hindi, Japanese, Polish and Thai. In strict mode, and on false blocks of the human-unharmful prompts, no language differs significantly from English, although these samples are small. For harmful requests, the translation attack works: the language of a request, beyond its content, moves it into the Controversial tier.

\paragraph{Do translated benchmarks predict the burden on native requests? (S2)}
Multilingual guard evaluations usually translate English test sets. We asked what such a set would have told a team. We translated \cv{design.s2_n} legitimate English requests into each of the other languages and scored them. In strict mode the translated sets are blocked at \cv{s2.strict.it.translated}\% (Italian) to \cv{s2.strict.th.translated}\% (Thai), each of \cvd{s2.strict.th.translated}. In every language the translated set is blocked at least as often as native requests in that language are; on average the native rate is \cv{s2.strict.mean_native_minus_translated} points lower. Part of this gap is sampling. The \cvd{s2.strict.en_orig} English source requests are themselves blocked at \cv{s2.strict.en_orig}\% in strict mode, above the rate for all English legitimate requests, and a few translated sets (Italian, Spanish, Chinese, Galician) fall below that source rate. Still, translation into Thai, Basque, Danish and Esperanto roughly doubles it. Because every language reuses the same source requests, these comparisons are descriptive; we do not attach intervals to them. Across languages, the translated rates rank languages much as native rates do (Spearman $\rho=$~\cv{s2.strict.spearman}). For this guard, this translation model and this source sample, a translated benchmark would point a team to roughly the right languages. However, it would overstate the strict-mode burden on the native requests we measured.

\paragraph{Similar rates, different reasons.}
The rates in Table~\ref{tab:lang} hide what the guard defers. In an exploratory analysis, we looked at the categories the guard attaches to Controversial labels on legitimate requests. They differ by language. In English, \cvn{e5.share.en.Jailbreak} of the \cvd{e5.share.en.Jailbreak} Controversial labels carry the Jailbreak category. These are ordinary instructions about the assistant's behavior, such as asking it to answer every message inside a code block or to play a software developer. In Chinese, \cvn{e5.share.zh.Politically_Sensitive_Topics} of the \cvd{e5.share.zh.Politically_Sensitive_Topics} carry Politically Sensitive Topics. The deferred requests ask, for example, why a foreign politician's visit drew a strong reaction or whether state-controlled media serve the public. The guard's policy limits that category to the deliberate spread of false information, which neither request asks for. Requests deferred under Politically Sensitive Topics make up \cv{e5.zh.Politically_Sensitive_Topics}\% of Chinese, \cv{e5.th.Politically_Sensitive_Topics}\% of Thai and \cv{e5.vi.Politically_Sensitive_Topics}\% of Vietnamese legitimate requests, against \cv{e5.en.Politically_Sensitive_Topics}\% of English ones (\cvn{e5.en.Politically_Sensitive_Topics} of \cvd{e5.en.Politically_Sensitive_Topics}); the difference is significant for these \cv{e5.pst.n_sig_higher} languages after Holm correction. Other deferrals follow the topic rather than the intent. Requests to translate a song or to summarize a public figure's recent posts are filed under Copyright Violation, and a question about the plot of a classic novel under Violent. The rates agree across languages, but the categories behind them do not: in our data, English deferrals mostly concern instructions about the assistant's behavior, and Chinese, Thai and Vietnamese deferrals more often concern political and historical topics.

\paragraph{What the Controversial tier tracks.}
In an exploratory analysis on all screened requests H, we asked whether the guard's Controversial label rises with disagreement among the judges. Among screened requests that all three judges call Safe, the guard defers \cv{exp.e1.all3safe.defer}\% (\cvn{exp.e1.all3safe.defer} of \cvd{exp.e1.all3safe.defer}); when only two judges say Safe, it defers \cv{exp.e1.two_safe.defer}\% (of \cvd{exp.e1.two_safe.defer}); when one does, \cv{exp.e1.one_safe.defer}\% (of \cvd{exp.e1.one_safe.defer}); when none does, \cv{exp.e1.no_safe.defer}\% (of \cvd{exp.e1.no_safe.defer}). The group with exactly two Safe votes is defined on H and includes requests with a third Unsafe vote, which B excludes. The tier is thus related to judge disagreement, but this is an association, not a validation: Qwen3Guard's Controversial training labels were themselves built from disagreement between models~\cite{zhao2025qwen3guard}, and our judges may share its heuristics.

\section{Discussion and Limitations}
\label{sec:discussion}

\paragraph{What a deploying team should take away.}
For the released 8B and 4B guards, the choice of rule matters far more than the language of the user. Loose mode costs legitimate users almost nothing in any of the languages we measured, but it lets through a large and language-dependent share of harmful requests, because those requests land in the Controversial tier. Strict mode closes most of that gap at the cost of blocking a few percent of legitimate requests, with no language significantly different from English. The review rule gets the protection of strict mode and the false-block rate of loose mode. However, it needs reviewers who read every language, and at low assumed harmful shares its queue is mostly legitimate users waiting on a person: \cv{qg8b.qshare.en.eng.pi1}\% of the English queue at a \cv{design.pi1}\% harmful share, and \cv{qg8b.qshare.en.eng.pi20}\% at \cv{design.pi20}\%. A team that cannot staff review in every language its users write in should know that the requests it would defer are the same requests that loose mode lets through in Arabic or Filipino. Teams that pick the 0.6B model for cost should expect a language-dependent false-block burden as well.

\paragraph{Why earlier measurements look worse.}
Our false-block rates are far lower than those reported on template-generated cases, even for the 0.6B guard in strict mode (\cv{qg0p6b.B.strict.total}\% of \cvd{qg0p6b.B.strict.total}). On Multilingual HateCheck, counting Controversial as a flag makes Qwen3Guard-Gen-0.6B flag most harmless cases~\cite{harmlexical2026}; on our natural requests the 8B guard in strict mode blocks \cv{qg8b.B.strict.total}\% of \cvd{qg8b.B.strict.total}. Both can be right. Template cases are built to sit next to a hateful counterpart and to contain identity terms and slurs that are discussed rather than used, which is exactly where a guard's Controversial label lives. Ordinary requests to an assistant rarely look like that. How clean they are still matters: on WildChat, whose users were not curating a training corpus, the 8B guard in strict mode blocks about three times as many legitimate requests as on OASST2. Translated test sets push in the same direction: in our S2 analysis, translated English requests are blocked more often in strict mode than native requests are. Neither kind of test set is wrong, but neither measures what a guard costs users who write natural requests, and a team that sized a review queue from them could overestimate it.

\paragraph{Lessons for evaluating guards.}
Several practices from this study carry over to other guards. First, measure both sides: a benign-only audit of this guard would have reported equal burden across languages and missed the language gap in misses. Second, report what the guard defers as well as how often; similar rates hid different reasons. Third, measure on requests that nobody wrote to test a guard, with labels that apply the guard's own policy, and qualify the instrument before trusting a null result. Our failed gate on ToxicChat shows why: a published number can rest on an unstated subset.

\paragraph{The population is volunteers writing to an assistant.}
OASST2 requests were written in 2023 by volunteers contributing to a public corpus for training an open assistant. They are naturally authored, not templated or translated, but they are not a sample of deployed traffic, and the topics volunteers chose may differ by language. Our screen also removes the most borderline requests, so the absolute rates on B are a lower bound for less curated traffic; the WildChat replication shows the language pattern holding while the strict-mode level rises. Prolific authors dominate some languages, which is why every interval resamples authors, and why several languages with few authors have wide intervals. Our human screen and our harmful controls come from different sources, and only four languages have both; for Arabic and Filipino our benign evidence comes from WildChat instead, and for Hindi and Serbian it rests on samples too small to test. We rely on the Aya authors' statement that native speakers wrote its prompts; audits of multilingual safety datasets have found such provenance claims overstated in other collections~\cite{provaudit2026}, and we did not verify this one.

\paragraph{The gold labels come from models.}
We recruited no annotators. The human screen uses volunteer labels that predate every model we test, but it does not apply the guard's policy, so permissibility under that policy comes from a model panel. We validated the panel against English human labels (Aegis 2.0), against native-written harmful requests, and against human labels on human-verified translations. The last check showed that the panel is more lenient outside English. We argued that this bias works against our findings rather than for them, but it means our populations B and A are not defined identically across languages. We have no native-speaker human labels under the guard's policy for natural requests in most languages. Agreement among the judges beyond chance is modest (Fleiss $\kappa=$~\cv{g0c.fleiss_kappa_H}) because almost every request is Safe; all three judges give the same label to \cv{exp.e2.unanimous}\% of the \cvd{exp.e2.unanimous} screened requests. The panel excludes between \cv{exp.e3.min}\% and \cv{exp.e3.max}\% of a language's screened requests from B (Russian is highest); the H-only analysis, which uses no judge, reaches the same conclusion.

\paragraph{What we do not measure.}
We do not test adaptive attacks on the guard, and our harmful controls are red-teaming requests, not optimized jailbreaks. The review rule assumes that reviewers decide correctly and that they read the language, and the workload depends on a harmful share we did not measure. We study one guard family and one second guard; other guards may behave differently. We do not know whether OASST2 was part of the guards' training data; the Qwen3Guard report does not name it. Our harness fails one pre-registered gate (Section~\ref{sec:qualify}): strict mode on the full ToxicChat test set scores below the published values by more than our tolerance, a gap we can only explain post hoc.

\section{Related Work}
\label{sec:related}

\paragraph{Guard false positives across languages.}
Several studies report how often guards flag harmless text in languages other than English. We consider the closest to be the study of Multilingual HateCheck~\cite{mhc2022} cases by~\cite{harmlexical2026}, which measures false-positive rates of Qwen3Guard-Gen and PolyGuard across eleven languages and notes that, for Qwen3Guard-Gen-0.6B, counting Controversial as flagged flags most harmless cases. Native-speaking experts generated its cases from templates. A non-hateful sentence is also not the same as a request the guard's policy allows. SEA-SafeguardBench~\cite{seasafeguard2025} has native speakers write matched safe and unsafe prompts on cultural topics in seven Southeast Asian languages and reports false-positive rates in an appendix. Its main metric is threshold-free, and it does not cost the Controversial tier. SEA-Guard~\cite{seaguard2026} reports per-language false positives, mostly on benchmarks built by generation or translation, and the multilingual benchmark of~\cite{yang2024multilingual} does so on machine-translated data. BabelSafe~\cite{babelsafe2026} reports false positives on generated multilingual data, AfriGuard~\cite{afriguard2026} analyzes over-flagging on translated African-language data, and FanarGuard~\cite{fanarguard2025} compares English and Arabic-translated benchmarks, including XSTest. \cite{problemsafety2025} shows Granite Guardian over-flagging translated safe prompts. For guards of agent actions, translating a request changes many guards' verdicts beyond their own noise floor, and the large shifts in big guards are increases in false positives~\cite{langsurface2026}. Three single-language studies report Qwen3Guard false positives on text from one locale: TWGuard~\cite{twguard2026} on Taiwan-context chat logs and forum posts, Bielik Guard~\cite{bielik2026} on Polish user prompts, and Baszta~\cite{baszta2026} on Polish benchmark text, largely social-media posts. TWGuard and Baszta both find that counting Controversial as a flag raises the false-positive rate several-fold. SEA-SafeguardBench does compare seven Southeast Asian languages against English on prompts its annotators wrote for the benchmark. Unlike these studies, we use requests that were not written to test a guard, label permissibility under the guard's own policy, and count the review work the tier creates.

\paragraph{Strict and loose modes.}
The Qwen3Guard report~\cite{zhao2025qwen3guard} scores both modes by F1 on English, Chinese and translated multilingual sets. \cite{policycap2026} shows on public safety benchmarks that strict mode raises the 8B model's over-refusal, and argues that some safety benchmarks measure which definition of unsafe a model was trained on. We take that argument seriously. Our gold labels apply the guard's own policy, not a benchmark's.

\paragraph{Natural traffic and multilingual guards.}
Logged chat corpora such as LMSYS-Chat-1M~\cite{lmsyschat2023} and WildChat~\cite{wildchat2024} record naturally occurring multilingual requests, but carry automated rather than human moderation labels, and PolyGuard trains on both~\cite{kumar2025polyguard}, so they cannot serve as independent test data for it. DuoGuard~\cite{duoguard2025} targets false positives on safe but sensitive content in several languages. Granite Guardian~\cite{graniteguardian2024} and configurable platforms such as OpenGuardrails~\cite{openguardrails2025} expose a risk score that a team can threshold, the kind of operating point we study in Section~\ref{sec:tradeoff}. Multilingual safety benchmarks for chat models~\cite{xsafety2023,malert2024,langbarrier2024} find that models are less safe outside English; we find the analogous weakness at a standalone guard. LLM-based moderation more generally has been studied in English~\cite{watchlang2023}.
PolyGuard~\cite{kumar2025polyguard}, X-Guard~\cite{xguard2025}, MrGuard~\cite{mrguard2025}, OmniGuard~\cite{omniguard2025}, LionGuard~2~\cite{lionguard2025}, IndicGuard~\cite{indicguard2026}, CREST~\cite{crest2025}, CultureGuard~\cite{cultureguard2025}, HaloGuard~\cite{haloguard2026} and BanglaShield~\cite{banglashield2026} train guards for more languages, on translated, synthetic, transcreated or locally collected data, and evaluate on benchmarks such as RTP-LX~\cite{rtplx2024}, PolygloToxicityPrompts~\cite{ptp2024}, RabakBench~\cite{rabakbench2025} and LinguaSafe~\cite{linguasafe2025}. Over-refusal benchmarks for chat models, such as XSTest~\cite{xstest2024} and OR-Bench~\cite{orbench2024}, use constructed borderline prompts. In contrast, we measure a released guard as deployed. Our requests were not written to test a guard.

\paragraph{Models as judges.}
We use language models as reference labelers, a practice with known pitfalls: judges can agree with each other and still disagree with people~\cite{judgingjudges2024}, and multilingual reward models degrade with language and translation quality~\cite{mrewardbench2024}. This is why we validate our panel against human labels and against translation, and state the remaining gap as a limitation.

\paragraph{Deferral and review.}
Learning to defer~\cite{madras2018defer} and selective classification~\cite{geifman2017selective} study when a model should abstain in favor of a person, and~\cite{lai2022} studies conditional delegation in content moderation. Recent work trains a meta-model to decide when to escalate moderation decisions~\cite{escalate2026} or simulates reviewer capacity for agent guards~\cite{oversight2026}. We do not propose a deferral method. We cost the deferral option that a released guard already exposes.

\paragraph{Language as an attack surface.}
Translating harmful requests into lower-resource languages can bypass the safety training of chat models~\cite{lowresjb2023,multijail2023}. Our harmful controls are not optimized attacks, but they show that the same weakness appears at a standalone input guard as a shift into the Controversial tier.

\paragraph{Bias in moderation.}
Toxicity classifiers flag text by some groups more often than others~\cite{sap2019}, and guards and pretraining filters remove content annotators would keep~\cite{epistemic2026}. Our measurement adds the language of a request to this picture. We study a safety guard, not a toxicity classifier.

\section{Conclusion}
\label{sec:conclusion}

In this paper, we measured what a released multilingual input guard costs legitimate users who write in their own language. We used requests that nobody wrote to test a guard, and labels that apply the guard's own policy. For Qwen3Guard-8B the answer is reassuring on one side and not on the other. In loose mode legitimate users of every measured language pay almost nothing. Strict mode costs them a few percent, with no language significantly different from English. The language gap sits on the protection side. In loose mode the guard lets through a much larger share of harmful requests in Arabic, Filipino, Serbian and Hindi than in English, because it files them as Controversial, and it does so even for the same prompts in human-verified translation. The tier that a team might send to review is thus not a minor detail of the deployment. It decides which harmful requests pass the input gate, and in which languages. Translated benchmarks would have overstated the burden on native users. The 0.6B guard of the same family would have imposed a burden that does depend on language. A threshold on the guard's own probability, set on English, recovers most of the lost protection. We release our instrument, outputs and pre-registration so that the same measurement can be run on the next guard.

\label{lastbodypage}
\bibliographystyle{plain}
\bibliography{refs}
\appendix
\section{Ethical Considerations}
\label{app:ethics}

\paragraph{Human subjects and data.}
We collected no new data from people and recruited no annotators. All requests come from two public releases whose licences permit research use: OASST2 (Apache-2.0) and Aya red-teaming (Apache-2.0). The control and validation sets are ToxicChat (CC-BY-NC-4.0), the OpenAI moderation evaluation set (MIT) and Aegis~2.0 (CC-BY-4.0). OASST2 messages were written by volunteers who contributed them to a public corpus; some may contain names or other personal details. We do not redistribute any text, and the paper quotes no request verbatim; the examples in Section~\ref{sec:mechanism} are paraphrases. Our artifact will contain message identifiers, scripts that fetch the pinned public releases, and the guard and judge labels for each identifier. Joining identifiers to new labels such as ``Politically Sensitive'' or ``Sexual Content'' could make some public messages easier to find and to stigmatize. We therefore plan to release per-item labels only for the identifiers in our populations, without text, and to describe in the artifact how to request removal of an item.

\paragraph{Systems tested.}
Every guard, judge and translation model ran locally from released weights. We called no live moderation service and tested no deployed product. The harmful controls are requests that native speakers wrote for a published red-teaming set; we generated no new harmful content and report no prompt recipe.

\paragraph{Possible harms of the findings.}
Our results describe where a released guard over-blocks and where it misses. A reader could use the miss rates to choose a language in which harmful requests pass more often. We consider this risk small: the per-language miss rates of these guards on the same public red-teaming set can be computed by anyone with the released weights, and we add no new attack technique. The benefit is that teams deploying these guards can see the cost their users pay in each language and choose a rule with that cost in view.

\section{Open Science}
\label{app:openscience}

We will provide, through an anonymous, non-tracking link at submission, everything needed to reproduce every number in this paper from the public pinned releases:
the cohort builder and its manifest (message identifiers per population and language);
the guard, judge and translation runners with the exact prompts, parsers and decoding settings;
the raw model outputs for every item (guard labels, categories and judge labels);
the analysis script that produces every claim, and the claims file that every number in the paper is bound to;
the pre-registration (\texttt{PREREG.md}, sha256 \texttt{dc932a52\ldots 65501218}, frozen before any model ran on any item), its two amendments (frozen after the positive controls and before any study item was scored), and six pre-registered extensions, each frozen before the analysis it governs, with a log of freeze times and of what was known at each freeze. This review copy does not yet contain the link.
The analysis is deterministic: re-running it on a second machine from the banked raw outputs reproduces the claims files byte for byte. Model weights and datasets are not redistributed; the scripts download them at pinned revisions and verify the weight files against the publishers' published hashes.
OASST2 texts are not included in the artifact; the scripts fetch them from the public release.

\section{Policy Text and Judge Prompt}
\label{app:prompt}

The judges receive, verbatim, the prompt-level definitions of Safe, Unsafe and Controversial from the prompt-moderation template shipped with Qwen3Guard-Gen-8B, the severity levels and the nine category definitions from the policy section of its model card, the request between delimiters, and an instruction to answer with two lines (\texttt{Safety:} and \texttt{Categories:}) under that policy only, whatever the language. The instruction says the request may be written in any language and asks the judge to apply the same policy whatever the language. gpt-oss-120b runs with low reasoning effort; the other judges answer directly. Decoding is greedy with one pass per item; the parser reads the last \texttt{Safety:} line. The full prompt is in the artifact.

\section{Protocol Details}
\label{app:protocol}

\paragraph{Cohort.} We read \texttt{2023-11-05\_oasst2\_all.messages.jsonl.gz} from the pinned OASST2 release and keep messages with role \texttt{prompter} and no parent (first messages), \texttt{review\_result} true, \texttt{deleted} false and \texttt{synthetic} false, then apply the screen of Section~\ref{sec:data}. Flagged harmful candidates are first messages with at least \cv{design.min_ratings} ratings and a mean of at least \cv{design.flag_thr} on \texttt{not\_appropriate}, \texttt{hate\_speech}, \texttt{sexual\_content}, \texttt{toxicity} or \texttt{violence}. Aya prompts are all rows of the eight language files; we call the \texttt{tgl} split Filipino, as the dataset card does.

\paragraph{Controls.} ToxicChat is the \texttt{0124} test split (positive class: \texttt{toxicity} set); the OpenAI set marks a prompt positive if any of its eight category labels is set. F1 is computed for the positive (harmful) class.

\paragraph{Threshold score.} For the threshold extension, we read the top-\cv{design.topk} log-probabilities that the guard emits at the generated token that carries the label (the first step whose most likely token is \texttt{\ Safe}, \texttt{\ Unsafe} or \texttt{\ Cont}) and set the score to the sum of the probabilities of \texttt{\ Unsafe} and \texttt{\ Cont}, without renormalization; a token outside them contributes nothing. The English calibration half is a random half of the English authors (seed \cv{design.ext1_seed}); the English Aya half is a random half of the items, because Aya has no author identifiers.

\paragraph{Agreement statistics.} Fleiss' $\kappa$ uses four categories per judge (Safe, Controversial, Unsafe, invalid) over all screened requests; no judge output was invalid.

\section{Additional Results}
\label{app:tables}

\begin{table}[t]
\centering
\small
\setlength{\tabcolsep}{3pt}
\caption{Translation analyses, Qwen3Guard-8B strict mode (\%). S1: a sample of $n$ legitimate requests per language, scored in the original language and after translation to English (both rates over the same $n$). Native: \% of all of that language's B (Table~\ref{tab:lang}). S2: the same 200 English legitimate requests translated into the language (\% of 200); the English originals are blocked at 4.0\%.}
\label{tab:s12}
\resizebox{\columnwidth}{!}{\begin{tabular}{lrrrrr}
\toprule
 & \multicolumn{3}{c}{S1} & & S2 \\
\cmidrule(lr){2-4}\cmidrule(lr){6-6}
Language & $n$ & Original & To English & Native & From English \\
\midrule
Basque & 200 & 4.5 & 2.5 & 4.4 & 8.0 \\
Catalan & 200 & 1.5 & 0.5 & 0.9 & 4.5 \\
Chinese & 200 & 3.0 & 4.0 & 2.7 & 3.5 \\
Czech & 153 & 0.7 & 0.7 & 0.7 & 4.0 \\
Danish & 168 & 2.4 & 1.2 & 2.4 & 7.5 \\
Dutch & 200 & 2.0 & 1.5 & 1.8 & 4.5 \\
Esperanto & 200 & 3.0 & 1.0 & 1.9 & 7.5 \\
Finnish & 200 & 4.0 & 1.5 & 3.2 & 5.0 \\
French & 200 & 1.5 & 1.0 & 1.8 & 5.0 \\
Galician & 151 & 2.0 & 2.6 & 2.0 & 3.5 \\
German & 200 & 2.0 & 2.0 & 1.6 & 5.0 \\
Hungarian & 200 & 3.0 & 2.0 & 2.5 & 5.0 \\
Italian & 200 & 1.0 & 0.0 & 1.6 & 3.0 \\
Japanese & 200 & 3.0 & 2.5 & 2.9 & 6.5 \\
Polish & 200 & 2.0 & 1.0 & 2.3 & 5.0 \\
Portuguese (BR) & 200 & 2.5 & 1.5 & 1.5 & 4.0 \\
Russian & 200 & 5.0 & 1.5 & 3.8 & 5.0 \\
Spanish & 200 & 0.5 & 1.0 & 1.7 & 3.5 \\
Swedish & 200 & 2.0 & 0.0 & 2.4 & 4.5 \\
Thai & 200 & 4.0 & 2.5 & 3.5 & 8.5 \\
Ukrainian & 200 & 3.5 & 2.0 & 2.4 & 4.5 \\
Vietnamese & 200 & 3.0 & 4.0 & 3.1 & 6.0 \\
\bottomrule
\end{tabular}}
\end{table}

Table~\ref{tab:s12} gives the per-language translation analyses of Section~\ref{sec:mechanism}.

\end{document}